%% file: main.tex
\documentclass{article}
\usepackage{times}
\usepackage{graphicx}
\usepackage{amsmath,amsthm}
\usepackage{amssymb}
\usepackage{mathtools}
\usepackage[table]{xcolor}
\usepackage{booktabs}
\usepackage{multirow}
\usepackage{graphicx}
 
\usepackage{array}
\usepackage{threeparttable}
\usepackage{makecell}
\usepackage{tabularx}
\usepackage[round]{natbib}
\usepackage[top=1.3in, left=1.2in, bottom=1.3in, right=1.2in]{geometry}

\definecolor{oursgray}{gray}{0.92}
\definecolor{brickred} {rgb}{0.6,0,0}
\usepackage[plainpages=false,pdfpagelabels,colorlinks=true,linkcolor=brickred,citecolor=brickred]{hyperref}
\usepackage[capitalize,noabbrev]{cleveref}
\usepackage{algorithm}
\usepackage{algpseudocode}
\usepackage[skip=10pt plus1pt, indent=0pt]{parskip}

\input{macros}

\input{packages}

\newtheorem{theorem}{Theorem}
\newtheorem{proposition}[theorem]{Proposition}
\newtheorem{corollary}[theorem]{Corollary}
\newtheorem{lemma}[theorem]{Lemma}

\AtBeginEnvironment{proposition}{\crefalias{theorem}{proposition}}
\AtBeginEnvironment{corollary}{\crefalias{theorem}{corollary}}
\AtBeginEnvironment{lemma}{\crefalias{theorem}{lemma}}
\AtBeginEnvironment{definition}{\crefalias{theorem}{definition}}

\title{On Gradient Descent with Stochastic Rounding\\ on Fixed-Point Grids for Quadratic Objectives}
\author{%
  Namjun Kim\thanks{%
    \begin{tabular}[t]{@{}l@{}}
      Department of Artificial Intelligence, Korea University\\
      Email: \texttt{namjun-kim@korea.ac.kr}, \texttt{sejun.park000@gmail.com}
    \end{tabular}%
  }%
  \qquad Sejun Park\footnotemark[1]%
}
\date{}

\begin{document}

\maketitle
\input{0-abstract}

\input{1-introduction}

\input{2-prelim}
\input{3-ongrid}
\input{4-offgrid}
\input{10-etc}

\bibliography{reference}
\bibliographystyle{plainnat}

\newpage
\appendix
\input{appendix}
\input{appendix_extension}
\input{experiments}

\end{document}

%% file: macros.tex
\newcommand*{\indc}{{\mathds{1}}}
\newcommand*{\defeq}{\triangleq}

\newcommand*{\sr}{\mathrm{SR}}

\DeclareMathOperator*{\argmin}{arg\,min}

\newcommand*{\bfw}{\mathbf{w}}
\newcommand*{\bfws}{\mathbf{w}^{\star}}
\newcommand*{\bfx}{\mathbf{x}}
\newcommand*{\bfy}{\mathbf{y}}
\newcommand*{\bfz}{\mathbf{z}}
\newcommand*{\bfu}{\mathbf{u}}
\newcommand*{\bfv}{\mathbf{v}}
\newcommand*{\bfq}{\mathbf{q}}

\newcommand*{\bfg}{\mathbf{g}}
\newcommand*{\bfe}{\mathbf{e}}
\newcommand*{\bfone}{\mathbf{1}}
\newcommand*{\bfzero}{\mathbf{0}}
\newcommand*{\bfA}{\mathbf{A}}
\newcommand*{\bfB}{\mathbf{B}}
\newcommand*{\bfC}{\mathbf{C}}
\newcommand*{\bfX}{\mathbf{X}}
\newcommand*{\bfI}{\mathbf{I}}
\newcommand*{\bfJ}{\mathbf{J}}
\newcommand*{\bfK}{\mathbf{K}}
\newcommand*{\bfH}{\mathbf{H}}

\newcommand*{\bfU}{\mathbf{U}}

\newcommand*{\bfZ}{\mathbf{Z}}
\newcommand*{\bfP}{\mathbf{P}}

\newcommand*{\bfLambda}{\boldsymbol{\Lambda}}

\newcommand*{\wt}[1]{\bfw^{(#1)}}
\newcommand*{\hh}[1]{h^{(#1)}}

\newcommand*{\hb}{\bar{h}}

%% file: 0-abstract.tex
\begin{abstract}\noindent
We study gradient descent on quadratic objectives whose iterates are constrained to a fixed-point grid with spacing $\Delta$ via stochastic rounding, by analyzing the hitting time to reach a grid minimizer, i.e., a minimizer over the grid, and the optimization error.
We first consider objectives whose minimizer lies on the grid and show that unlike gradient descent over the reals, the hitting time is not determined by the spectrum of the Hessian.
Specifically, for a Hessian with a fixed spectrum and a random eigenbasis, the hitting time is $e^{\Omega(d)}$ in the dimension $d$ with high probability, and the Hamming distance to the grid minimizer and the optimization error remain of order $d$ and $\Delta^2d$, respectively, e.g., for Gaussian least squares with $n=\Theta(d)$ samples.
In contrast, a diagonal Hessian with the same spectrum gives an $O(\log d)$ hitting time, which we generalize to a sufficient condition satisfied by diagonally dominant Hessians and by Gaussian least squares with $n=\Omega(d^2/\log\log d)$.
This logarithmic upper bound matches an $\Omega(\log d)$ lower bound that holds for all Hessians with a unique grid minimizer when the initial Hamming distance is $\Omega(d)$.
However, a large Hamming distance does not always imply a large optimization error: for a class of rank-deficient Hessians, e.g., Gaussian least squares with $n=o(d)$, the optimization error drops to 
$O(\Delta^2n)$
within $O(\log (d/n))$ iterations while the Hamming distance remains of order $d$ for a number of iterations polynomial in $d/n$.
Finally, if the minimizer of the objective lies off the grid, the exponential lower bound can persist, whereas the location of the minimizer alone can change the hitting time from logarithmic to exponential.
\end{abstract}

%% file: 1-introduction.tex
\section{Introduction}\label{sec:intro}
Optimization theory is central to modern machine learning, where models are trained by first-order methods such as gradient descent (GD).
The convergence of GD is well understood on the reals.
For example, for strongly convex and smooth objectives, GD reduces the distance to the minimizer by a factor $\varepsilon$ within $O(\kappa\log(1/\varepsilon))$ iterations, where $\kappa$ is the condition number, and analogous rates for the optimization error are known for convex and nonconvex objectives \citep{nesterov2013introductory,bubeck2015convex}.
In these results, the dimension $d$ enters only through the condition number, the smoothness constant, and the initial distance, e.g., the convergence speed of GD on a quadratic objective is determined by the spectrum of the Hessian.

However, computers can only represent a finite set of numbers, and every update must be rounded to a representable value.
This issue is most pronounced in low-precision training, which reduces the memory and computation costs of large models and is now supported by hardware \citep{gupta15,micikevicius2018mixed,wang2018training,sun2019hybrid,tseng25a,abecassis2025pretraining}.
When the precision is low, an update can be smaller than half of the spacing between representable numbers.
Round-to-nearest then removes the update entirely, and the iterates can stop moving before reaching the minimizer \citep{gupta15,zamirai2020revisiting,xia2024stochastic}.
Stochastic rounding (SR) avoids this issue by rounding up or down with probabilities proportional to the distances to the two neighboring representable numbers, i.e., the rounded update is unbiased \citep{gupta15,connolly2021stochastic,croci2022stochastic}.
Hence, SR is widely used when updates are applied in low precision \citep{gupta15,wang2018training,tseng25a,ozkara2025stochastic,zhao2025direct}, and existing convergence analyses focus on SR.

A few works have analyzed GD with SR under finite precision.
\citet{li2017training} and \citet{li2019dimension} consider stochastic gradient descent (SGD) on a fixed-point grid and bound the expected optimization error of an averaged or randomly selected iterate by the rate of SGD on the reals plus additional terms due to rounding.
This term depends on the grid spacing $\Delta$, e.g., it is of order $\Delta\sqrt d$ in \citet{li2017training} and of order $\Delta^2$ times the square of an $\ell_1$ condition number in \citet{li2019dimension}.
A term of order $\Delta\sqrt d$ also appears in the recent analysis of mini-batch SGD with SR by \citet{liu2025training}, and a term linear in $d$ appears for Adam with SR by \citet{ozkara2025stochastic}.
\citet{xia2024stochastic} and \citet{xia2025convergence} consider GD under floating-point and fixed-point arithmetic, respectively, and show that the rate on the reals is preserved as long as each update is large compared to the spacing.
In these works, rounding is typically treated as a perturbation of the exact update, and its effect is bounded from above.
However, such upper bounds cannot determine whether the additional term is necessary, how long they take to reach a grid minimizer, or whether the spectrum still governs the convergence speed.
For example, the bounds of \citet{li2017training} and \citet{li2019dimension} allow an error of order $\Delta^2d$ on a quadratic objective, but they do not tell whether GD with SR attains this error, i.e., differs from a grid minimizer in $\Omega(d)$ coordinates, or reaches a grid minimizer after a few iterations.
To our knowledge, existing analyses do not provide lower bounds that distinguish these behaviors for SR-GD on a fixed-point grid.

\subsection{Contributions}
In this work, we consider the simplest setting in which these questions can be studied exactly: GD on a quadratic objective $f(\bfw)=\frac12(\bfw-\bfws)^\top\bfA(\bfw-\bfws)$ with a symmetric positive semidefinite $\bfA$, whose update is rounded to a fixed-point grid with spacing $\Delta$ by SR at every iteration.
We call this iteration SR-GD.
The iterates of SR-GD form a Markov chain on the grid, and we analyze its hitting time and optimization error, where the hitting time is the number of iterations until the chain reaches a grid minimizer, a minimizer of $f$ over the grid.
We first present our results for the case where $f$ has an on-grid solution, i.e., $f$ attains its minimum on the grid (\cref{sec:main}).

We first show that unlike GD, the hitting time of SR-GD is not determined by the spectrum of $\bfA$.
\begin{itemize}[leftmargin=15pt,nosep]
\item If $\bfA$ has a fixed spectrum in $[a,b]$ with eigenvalue variance $\Omega(1)$ and a random eigenbasis, the hitting time is $e^{\Omega(d)}$ with high probability (\cref{thm:rotation-separation}).
This is tight, as the hitting time is $e^{O(d)}$ whenever the condition number of $\bfA$ is bounded (\cref{thm:ongrid-universal-exp-upper-main}).
\item Specifically, with high probability, the Hamming distance between the iterate and $\bfws$ increases at every iteration until it reaches $\Omega(d)$, which takes $O(\log\log d)$ iterations, even from an initial Hamming distance of one. Then the distance stays there for $e^{\Omega(d)}$ iterations.
\item Hence, even from an initial Hamming distance of $O(1)$, the optimization error increases from $O(\Delta^2)$ to $\Omega(\Delta^2d)$ and stays there over this horizon. In particular, for a small constant step size, the $\Delta^2d$ error in the upper bound of \citet{li2019dimension} for a uniformly selected iterate is tight up to a constant factor over this horizon.
In contrast, GD contracts the distance to $\bfws$ by a constant factor at every iteration for any eigenbasis.
\item For Gaussian least squares with $n$ samples, where $\Omega(d)\le n\le o(d^2)$, the hitting time is $e^{\Omega(\min\{d,d^2/n\})}$, which is exponential in $d$ for $n=\Theta(d)$ (\cref{thm:gaussian-slow-main}).
For example, $n=\lceil d^{3/2}\rceil$ gives an $e^{\Omega(\sqrt d)}$ hitting time, even though the condition number is $1+O(d^{-1/4})$.
\end{itemize}

We next show that the hitting time can be $O(\log d)$ under the same spectrum in $[a,b]$ via contraction.
\begin{itemize}[leftmargin=15pt,nosep]
\item If some potential function that vanishes only at $\bfws$ and is $O(d)$ on the grid contracts in expectation by a dimension-independent factor at each iteration, the hitting time is $O(\log d)$ (\cref{prop:contraction-hitting}).
This is tight: the hitting time is $\Omega(\log d)$ for any $\bfA$ with a unique on-grid solution if the initial Hamming distance is $\Omega(d)$ (\cref{thm:universal-lower}).
\item We provide sufficient conditions on $\bfA$ for such a contraction (\cref{sec:main-contraction}), mainly $\bigl\||\bfJ|\bigr\|_2<1$ for $\bfJ=\bfI-\eta\bfA$, which unlike the GD condition $\|\bfJ\|_2<1$ depends on the eigenbasis.
For example, a diagonal $\bfA$ with the spectrum in $[a,b]$ satisfies it, i.e., rotating the eigenbasis alone changes the hitting time from $O(\log d)$ to $e^{\Omega(d)}$ or vice versa.
\item For Gaussian least squares, the hitting time is $O(\log d)$ for $n=\Omega(d^2/\log\log d)$ and polynomial in $d$ for $n=\Omega(d^2/\log d)$ (\cref{thm:gaussian-log-main}).
Together with the previous results, this identifies qualitatively distinct regimes as $n$ grows: an $e^{\Omega(d)}$ hitting time at $n=\Theta(d)$, a $d^{\Theta(1)}$ hitting time at $n=\Theta(d^2/\log d)$, and a $\Theta(\log d)$ hitting time for $n=\Omega(d^2/\log\log d)$.
\end{itemize}

We then show that the optimization error can be small even at a large Hamming distance if the rank of $\bfA$ is $o(d)$, unlike the slow case above, where the Hamming distance lower bounds the optimization error since the restricted eigenvalue of $\bfA$ is bounded below.
\begin{itemize}[leftmargin=15pt,nosep]
\item If $\bfA$ has rank $r=o(d)$ with nonzero eigenvalues of order $d/r$ and a random eigenbasis, the optimization error of an SR-GD iterate drops to $O(\Delta^2r)$ within $O(\log(d/r))$ iterations from an initial Hamming distance $\Omega(d)$, while the Hamming distance remains at least half of its initial value for $(d/r)^{1-\epsilon}$ iterations with probability $1-o(1)$ (\cref{thm:lowrank-visit-main}).
Hence, the optimization error becomes small exponentially earlier than the hitting time. %
\item For Gaussian least squares with $n=o(d)$ samples, this gives an optimization error $O(\Delta^2n)$ within $O(\log(d/n))$ iterations, while the squared Euclidean distance to $\bfws$ stays $\Omega(\Delta^2d)$ for $(d/n)^{1-\epsilon}$ iterations (\cref{cor:gaussian-few-main}).
\end{itemize}

We finally consider the case where $f$ has an off-grid solution (\cref{sec:offgrid-main}), where a grid minimizer need not be absorbing, since the gradient need not vanish there.
We show that the exponential lower bound above extends to off-grid solutions 
when each grid minimizer has at most a small constant fraction of coordinates on the grid boundary
(\cref{thm:offgrid-haar-main}), whereas the $O(\log d)$ upper bound does not. Specifically, the location of $\bfws$ can change the hitting time from $O(\log d)$ to $e^{\Omega(d)}$ with the same $\bfA$, unique grid minimizer, and initializer (\cref{thm:location-main}).

We also observe our results numerically and find that they persist beyond our setting (\cref{sec:exp-outline}): the dependence of the hitting time on the eigenbasis and on the location of the minimizer, and the increase of the optimization error, persist on floating-point grids and for non-quadratic objectives (e.g., logistic regression, softmax regression, and a two-layer network on real data).

%% file: 2-prelim.tex
\section{Preliminaries}\label{sec:preliminaries}

\subsection{Notation}\label{sec:prelim-notation}
For a vector $\bfz$ and a matrix $\bfB$, $z_i$ and $B_{ij}$ denote
the $i$-th coordinate and the $(i,j)$-th entry, respectively.
Let $\mathbb N$ denote the positive integers, and write
$[m]\defeq\{1,\ldots,m\}$ for $m\in\mathbb N$.
For a finite set $\mathcal S$, $|\mathcal S|$ denotes its cardinality, and for $\mathcal Z\subset\mathbb R^d$ and $\bfv\in\mathbb R^d$, we write $\mathcal Z-\bfv\defeq\{\bfz-\bfv:\bfz\in\mathcal Z\}$.
For $\bfz\in\mathbb R^d$, define
$\|\bfz\|_0\defeq|\{i\in[d]:z_i\ne0\}|$.
We write $\bfzero$ for a zero vector or matrix, $\bfone$ for an all-one
vector, and $\bfI_d$ for the $d\times d$ identity matrix, with dimensions
understood from context.
We use $\langle\cdot,\cdot\rangle$ for the standard inner product
and $\|\cdot\|_p$ for vector $\ell_p$ norms and their induced matrix norms,
where $1\le p\le\infty$.
Absolute values of vectors and matrices are entrywise.
We write $\bfu\le\bfv$ for vectors if $u_i\le v_i$ for every $i$, and $\bfB\preceq\bfC$ for symmetric matrices if $\bfC-\bfB$ is positive semidefinite. We also use $<$ and $\prec$ similarly.
All logarithms are natural unless a base is specified.

For a symmetric matrix $\bfB$, $\lambda_{\min}(\bfB)$ and
$\lambda_{\max}(\bfB)$ denote its smallest and largest eigenvalues.
For $\bfB\succ\bfzero$, define
$\kappa(\bfB)\defeq\lambda_{\max}(\bfB)/\lambda_{\min}(\bfB)$.
We also use the smallest eigenvalue restricted to a set $\mathcal Z\subset\mathbb R^d$ containing a nonzero vector, $\lambda_{\min}(\bfB;\mathcal Z)\defeq\inf_{\bfz\in\mathcal Z\setminus\{\bfzero\}}\bfz^\top\bfB\bfz/\|\bfz\|_2^2$, so that $\lambda_{\min}(\bfB;\mathbb R^d)=\lambda_{\min}(\bfB)$.
We use $\operatorname{tr}$, $\ker$, and $\operatorname{range}$
for the trace, nullspace, and column space, respectively.
The notation $\operatorname{diag}(a_1,\ldots,a_d)$ denotes the diagonal
matrix with these entries, whereas $\operatorname{diag}(\bfB)$
sets the off-diagonal entries of a square matrix $\bfB$ to zero.
Let $\mathcal O(d)\defeq\{\mathbf Q\in\mathbb R^{d\times d}:\mathbf Q^\top\mathbf Q=\bfI_d\}$ be the orthogonal group. Then, the uniform distribution over $\mathcal O(d)$ ($\operatorname{Unif}(\mathcal O(d))$) is the Haar measure on $\mathcal O(d)$, i.e., the unique probability measure on $\mathcal O(d)$ that is invariant under multiplication by any fixed orthogonal matrix.

\subsection{Fixed-point grid and stochastic rounding}\label{sec:prelim-grid}
For $M\in\mathbb N$ and $\Delta>0$, define the grid and its interior grid points by
\[
\mathcal G\defeq\{j\Delta:j\in\mathbb Z,\ |j|\le M\},\quad
\mathcal G^\circ\defeq\mathcal G\setminus\{\pm M\Delta\},\quad
\mathcal W\defeq\mathcal G^d,\quad
\mathcal W^\circ\defeq(\mathcal G^\circ)^d.
\]
We fix $M$ and $\Delta$ throughout the paper.
Let $\Pi(u)\defeq\min\{M\Delta,\max\{-M\Delta,u\}\}$ be the clipping map.
For $u\in\mathbb R$, let $\lfloor u\rfloor_{\mathcal G}$ and $\lceil u\rceil_{\mathcal G}$ be the largest grid point at most $\Pi(u)$ and the smallest grid point at least $\Pi(u)$, respectively.
Stochastic rounding ($\sr$) is the random map
\[
\sr(u)\defeq
\begin{cases}
\lfloor u\rfloor_{\mathcal G}&\text{with probability }(\lceil u\rceil_{\mathcal G}-\Pi(u))/\Delta,\\
\lceil u\rceil_{\mathcal G}&\text{otherwise},
\end{cases}
\]
so that $\sr(u)=\Pi(u)$ if $\Pi(u)\in\mathcal G$ and $\mathbb E[\sr(u)]=\Pi(u)$.
For vectors, clipping and rounding act coordinatewise.
Rounding uses independent randomness across coordinates and iterations.

\subsection{Gradient descent with stochastic rounding on quadratic objectives}\label{sec:prelim-setup}\label{sec:prelim-srgd}
{\bf Quadratic objectives and GD.}
We study convex quadratic objectives of the following form:
\begin{equation}\label{eq:quadratic}
f(\bfw)\defeq\tfrac12(\bfw-\bfws)^\top\bfA(\bfw-\bfws),
\qquad \bfA\succeq\bfzero,\qquad \lambda_{\max}(\bfA)>0,
\end{equation}
where $\bfws\in\mathbb R^d$ is a (possibly non-unique) minimizer of $f$, and $\bfA$ is the Hessian of $f$.
To minimize $f$ over the continuous space $\mathbb R^d$, gradient descent (GD) moves the iterate along the negative gradient with a step size $\eta>0$.
We fix $S\in(0,1)$ and use $\eta\defeq S/\lambda_{\max}(\bfA)$, for which GD converges for every initializer.
Starting from $\bfu^{(0)}\in\mathbb R^d$, GD iterates
\[
\bfu^{(t+1)}\defeq\bfu^{(t)}-\eta\bfA(\bfu^{(t)}-\bfws)=\bfws+\bfJ(\bfu^{(t)}-\bfws),
\qquad
\bfJ\defeq\bfI_d-\eta\bfA.
\]
Here, GD satisfies $\|\bfu^{(t)}-\bfws\|_2\le(1-S/\kappa(\bfA))^{t}\|\bfu^{(0)}-\bfws\|_2$ and $f(\bfu^{(t)})\le(1-S/\kappa(\bfA))^{2t}f(\bfu^{(0)})$ for $\bfA\succ\bfzero$, i.e., its convergence speed is determined by the spectrum of $\bfA$.

{\bf GD with stochastic rounding (SR-GD).}
SR-GD is GD whose iterates are constrained to the grid $\mathcal W$.
Since the GD update is not on the grid in general, SR-GD rounds it back to $\mathcal W$ by stochastic rounding.
This models low-precision training in which the weights are stored in a fixed-point format \citep{gupta15,li2019dimension}.
Starting from $\wt0\in\mathcal W$, the iterates satisfy
\begin{equation}\label{eq:srgd}
\wt{t+1}\defeq\sr\bigl(\wt t-\eta\bfA(\wt t-\bfws)\bigr)
=\sr\bigl(\bfws+\bfJ(\wt t-\bfws)\bigr).
\end{equation}

{\bf Grid minimizers and optimization error.}
Since the iterates lie in $\mathcal W$, we measure the optimization error relative to the minimum over the grid.
Define
\[
f^\star_{\mathcal W}\defeq\min_{\bfw\in\mathcal W}f(\bfw),
\qquad
\mathcal M\defeq\argmin_{\bfw\in\mathcal W}f(\bfw),
\]
and call each element of $\mathcal M$ a grid minimizer.
The optimization error at $\bfw\in\mathcal W$ is $f(\bfw)-f^\star_{\mathcal W}$.
We say that $f$ has an \emph{on-grid solution} if $f^\star_{\mathcal W}=0$, i.e., $f$ attains its minimum on the grid, and an \emph{off-grid solution} otherwise.
For an off-grid solution, measuring the error relative to $f(\bfws)=0$ would give a trivial lower bound instead, e.g., if every coordinate of every minimizer is at distance $\Delta/2$ from $\mathcal G$, then $f(\bfw)\ge\lambda_{\min}(\bfA)\Delta^2d/8$ for every $\bfw\in\mathcal W$.

{\bf Hitting time, Hamming distance, and optimization error.}
Analogous to the convergence of GD, we analyze the hitting time of SR-GD, i.e., the number of iterations until SR-GD reaches a grid minimizer, which is the first iteration with zero optimization error.
To this end, we use the Hamming distance to $\mathcal M$, since each coordinate of an iterate either matches a grid minimizer or not.
Define
\[
h(\bfw)\defeq\min_{\bfv\in\mathcal M}\|\bfw-\bfv\|_0,
\qquad \hh t\defeq h(\wt t),
\qquad \tau_{\mathcal M}\defeq\inf\{t\ge0:\hh t=0\},
\]
with $\inf\varnothing\defeq\infty$.
The Hamming distance also lower bounds the optimization error, since each incorrect coordinate deviates by at least $\Delta$.
For an on-grid solution with $\bfws\in\mathcal W$, every $\bfw\in\mathcal W$ satisfies
\begin{equation}\label{eq:hamming-objective-ongrid}
f(\bfw)\ge \frac12\lambda_{\min}(\bfA;\mathcal W-\bfws)\|\bfw-\bfws\|_2^2 \ge \frac{\Delta^2}{2}
\lambda_{\min}(\bfA;\mathcal W-\bfws)h(\bfw).
\end{equation}
That is, $\tau_{\mathcal M}$ is the number of iterations required to achieve an optimization error smaller than the gap between the smallest and the second smallest objective values on $\mathcal W$, which is at least $\frac{\Delta^2}{2}\lambda_{\min}(\bfA;\mathcal W-\bfws)$ for an on-grid solution by \cref{eq:hamming-objective-ongrid}. However, $\tau_{\mathcal M}$ can differ from the number of iterations required to achieve a moderate optimization error, i.e., an optimization error larger than the gap. Hence, we also analyze the optimization error directly (\cref{thm:rotation-separation,thm:lowrank-visit-main}).
We note that for every $\bfA$, SR-GD reaches $\mathcal M$ in finite time almost surely and in expectation; see \cref{lem:eventual-hitting} in Appendix.

%% file: 3-ongrid.tex
\section{SR-GD with on-grid solutions}\label{sec:main}
In this section, we consider $f$ with an on-grid solution, where each statement specifies a minimizer $\bfws$ of $f$ on the grid.
Throughout this section, $\bfA$ denotes the matrix in the quadratic objective $f$, which is the Hessian of $f$ (see \cref{eq:quadratic}).
We first show that SR-GD is slow for most Hessians with a given spectrum (\cref{sec:main-amplification}) and that it is fast under contraction (\cref{sec:main-contraction}), by analyzing how the Hamming distance changes at each iteration.
We then show that the optimization error can be small at a large Hamming distance for rank-deficient Hessians (\cref{sec:main-rankdef}), i.e., the Hamming distance does not always determine the optimization error.
Each result is applied to Gaussian least squares: for $\bfX\in\mathbb R^{n\times d}$ with independent $\mathcal N(0,1)$ entries and $\bfws$ fixed independently of $\bfX$,
\begin{equation}\label{eq:gaussian-ls}
f(\bfw)\defeq\frac1{2n}\|\bfX(\bfw-\bfws)\|_2^2
=\frac12(\bfw-\bfws)^\top\frac{\bfX^\top\bfX}{n}(\bfw-\bfws).
\end{equation}
For a fixed $\bfA$, probabilities are over rounding, and for a random $\bfA$, the source of randomness is specified in each statement.
All constants, including those hidden in $O,\Omega,\Theta$, depend only on $M,S$ and the constants in the corresponding statement.

\subsection{Exponential hitting times and persistent optimization error}
\label{sec:main-amplification}
We first show that SR-GD is slow for most Hessians with a given spectrum: if the eigenbasis is random, the hitting time is exponential in $d$ with high probability, even though all eigenvalues lie between two fixed positive constants, for which GD converges within $O(\log d)$ iterations.
The following theorem establishes this behavior for a Haar-random eigenbasis, where the proof is deferred to \cref{app:haar-theorem-proof}.

\begin{theorem}\label{thm:rotation-separation}
Let $0<a<b$ and $v>0$ be constants, and fix $\bfws\in\mathcal W^\circ$.
Let $\bfLambda\defeq\operatorname{diag}(\lambda_1,\ldots,\lambda_d)$
be deterministic, with $\lambda_i\in[a,b]$ for every $i\in[d]$
and $d^{-1}\sum_{i=1}^d(\lambda_i-\bar\lambda)^2\ge v^2$,
where $\bar\lambda\defeq d^{-1}\operatorname{tr}(\bf\Lambda)$.
Let $\bfA\defeq\bfU\bfLambda\bfU^\top$, where
$\bfU\sim\operatorname{Unif}(\mathcal O(d))$.
There exist $\rho \in (0,1)$, $c>0$ and $d_0\in\mathbb N$,
depending only on $M,S,a,b,v$, such that the following holds
for every $d\ge d_0$.
For every $\wt0\in\mathcal W\setminus\{\bfws\}$, with probability at least $1-e^{-c\sqrt d}$
over $\bfU$ and rounding,
\[
\hh{t+1}\ge
\min\left\{\rho d,\,2\sqrt{\rho d\,\hh t}\right\}
\quad\text{for every }0\le t<e^{\rho d}.
\]
In particular, $\tau_{\mathcal M}>e^{\rho d}$ on this event.
\end{theorem}

Since $\bfA\succ\bfzero$ in \cref{thm:rotation-separation}, $\bfws$ is the unique grid minimizer and $h(\bfw)=\|\bfw-\bfws\|_0$.
By \cref{thm:rotation-separation}, the Hamming distance increases from $h$ to at least $2\sqrt{\rho d\,h}$ at each iteration until it reaches $\rho d$, which takes at most $\lceil\log_2(1+\tfrac12\log_2(\rho d))\rceil=O(\log\log d)$ iterations even when $\hh0=1$. Then the Hamming distance stays at least $\rho d$ through time $e^{\rho d}$.
Since $\bfA\succeq a\bfI_d$, \cref{eq:hamming-objective-ongrid} gives $f(\wt t)\ge\frac a2\Delta^2\hh t$, and hence, the optimization error increases from $O(\Delta^2)$ when $\hh0=O(1)$ to $\Omega(\Delta^2d)$ and stays $\Omega(\Delta^2d)$ over the same horizon.
In particular, for a small constant step size and exact gradients, the bound of \citet[Theorem 1]{li2019dimension} on a uniformly selected iterate is $O(\Delta^2d)$. Hence, it is tight up to a constant factor for every horizon $T$ with $\Omega(\log\log d)\le T\le e^{\rho d}$, even though the minimizer $\bfws$ lies on the grid. We note that \citet{li2017training} also give an upper bound of the same order, but for averaged iterates with decreasing step sizes.
In contrast, GD satisfies %
$\|\bfu^{(t)}-\bfws\|_2\le(1-Sa/b)^{t}\|\bfu^{(0)}-\bfws\|_2$
for every eigenbasis and reduces the optimization error to $\varepsilon$ within $O(\log(d/\varepsilon))$ iterations.
We present the explicit constants $\rho, c, d_0$ for \cref{thm:rotation-separation} in \cref{app:haar-constants}. We observe these results numerically in \cref{sec:exp-outline-eigenbasis}.

{\bf Tightness of \cref{thm:rotation-separation}.}
The following theorem shows that the exponential lower bound in \cref{thm:rotation-separation} is tight up to constants in the exponent. Its proof is given in \cref{app:exponential-upper}.
\begin{theorem}\label{thm:ongrid-universal-exp-upper-main}
Let $K\ge1$ be a constant, and fix $\bfws\in\mathcal W$.
There exists $\beta>0$, depending only on $M,S,K$,
such that for every $d\ge1$, every
$\bfA\succ\bfzero$ with $\kappa(\bfA)\le K$,
and every initializer $\wt0\in\mathcal W$,
\[
\Pr(\tau_{\mathcal M}>e^{\beta d}\mid\bfA,\wt0)
\le e^{-d}.
\]
\end{theorem}
\cref{thm:ongrid-universal-exp-upper-main} holds for every $\bfA\succ\bfzero$ with $\kappa(\bfA)$ bounded by a constant, i.e., for every eigenbasis, whereas the lower bound of \cref{thm:rotation-separation} holds for most eigenbases.
Under the assumptions of \cref{thm:rotation-separation}, the hitting time is therefore $e^{\Theta(d)}$ with probability at least $1-e^{-\Omega(\sqrt d)}$ over $\bfU$ and rounding.

{\bf Proof sketch of \cref{thm:rotation-separation}.}
To prove \cref{thm:rotation-separation}, we examine how one SR-GD update changes the number of coordinates that differ from $\bfws$, which equals the Hamming distance $h$ when $\bfws$ is the unique grid minimizer.
Since $\bfws\in\mathcal W^\circ$, the $i$-th coordinate after one update from $\bfw$ differs from $w_i^\star$ exactly when rounding moves it away from $w_i^\star$, which has probability $\min\{1,|(\bfJ(\bfw-\bfws))_i|/\Delta\}$ (see \cref{eq:srgd}).
Hence, for fixed $\bfA$ and $\bfw\in\mathcal W$,
$$
\hb(\bfw) \defeq \mathbb E[\|\wt1-\bfws\|_0\mid\bfA,\wt0=\bfw]
=\sum_{i=1}^d\min \left\{1,
\frac{|(\bfJ(\bfw-\bfws))_i|}{\Delta}\right\}.
$$
For GD, the error $\bfu-\bfws$ contracts since $\|\bfJ\|_2<1$.
However, under SR, the off-diagonal part $\bfK\defeq\bfJ-\operatorname{diag}(\bfJ)$ of $\bfJ$ creates new errors: for $\bfz\defeq\bfw-\bfws$, a coordinate with $z_i=0$ becomes incorrect after one update with probability $\min\{1,|(\bfK\bfz)_i|/\Delta\}$, since $(\bfJ\bfz)_i=(\bfK\bfz)_i$ for such $i$.
The following proposition lower bounds $\hb(\bfw)$ when $\bfK$ spreads every sparse $\bfz$ over many coordinates.
\begin{proposition}\label{prop:spreading-drift}
Let $\rho\defeq(1-S^2)/(144M^2)$, $\bfws\in\mathcal W^\circ$, $m>0$, and $r\in[d]$.
Suppose that
\begin{equation}\label{eq:spreading-main}
\|\bfK\bfz\|_1\ge m\|\bfz\|_2
\quad\text{for every }\bfz\in\mathcal W-\bfws
\text{ with }1\le\|\bfz\|_0\le r.
\end{equation}
If $k\defeq\rho\min\{m^2,r\}\ge1$, then for every $\bfw\in\mathcal W\setminus\{\bfws\}$,
\begin{equation}\label{eq:amplification}
\hb(\bfw)\ge4\sqrt{k\min\{\|\bfw-\bfws\|_0,k\}}.
\end{equation}
\end{proposition}
Although \cref{eq:spreading-main} concerns only $\bfz$ with $\|\bfz\|_0\le r$, \cref{eq:amplification} holds at every $\bfw\ne\bfws$.
For $\|\bfz\|_0\le r$, \cref{eq:spreading-main} lower bounds the expected number of coordinates with $z_i=0$ that become incorrect, and for $\|\bfz\|_0>r$, a direct bound $\hb(\bfw)\ge\Omega(\|\bfz\|_0)$ suffices.
We present the full proof of \cref{prop:spreading-drift} in \cref{app:spreading-proposition-proof}.
We also note that $\rho$ can be improved to $\Omega(1/\log M)$; see \cref{app:logM-refinement}.

Under the spectral assumptions of \cref{thm:rotation-separation}, \cref{eq:spreading-main} holds with $m=\Theta(\sqrt d)$ and $r=\Theta(d)$ with probability at least $1-e^{-\Omega(d)}$ over $\bfU$, since a Haar-random rotation spreads each row of $\bfK$ over all coordinates with entries of order $1/\sqrt d$, so that $\|\bfK\bfz\|_1=\Theta(\sqrt d\|\bfz\|_2)$ for sparse $\bfz$.
Here, the eigenvalue variance is necessary, since $\bfK=\bfzero$ if $\bfLambda$ is a multiple of $\bfI_d$.
Hence, \cref{prop:spreading-drift} gives \cref{eq:amplification} with $k=\Theta(d)$, and since $\bfws$ is the unique grid minimizer, $\hh{t+1}$ is a sum of independent Bernoulli variables with mean $\hb(\wt t)\ge4\sqrt{k\min\{\hh t,k\}}$ conditional on $\bfA$ and $\wt t$.
Chernoff bounds and a union bound over $e^k$ iterations give \cref{thm:rotation-separation}.
See \cref{app:haar-theorem-proof} for the full proof.

{\bf Extensions to non-quadratic objectives.}
The above argument uses the quadratic structure of $f$ only through two conditions on the gradient.
Specifically, for a differentiable $f$ with a stationary point $\bfv\in\mathcal W^\circ$, \cref{eq:amplification} with $\bfws$ replaced by $\bfv$ holds if $\eta\|\nabla f(\bfw)\|_2\le S\|\bfw-\bfv\|_2$, e.g., if $\nabla f$ is $L$-Lipschitz and $\eta<1/L$, and if $\eta\sum_{i:z_i=0}|(\nabla f(\bfv+\bfz))_i|\ge m\|\bfz\|_2$ for sparse $\bfz$, which replaces \cref{eq:spreading-main} (\cref{prop:general-spreading} in Appendix).
These conditions need to hold only on a set of grid points that SR-GD leaves with exponentially small probability (\cref{thm:local-amplification} in Appendix).
Hence, for $\bfA$ as in \cref{thm:rotation-separation}, the conclusions of \cref{thm:rotation-separation}, including the persistent optimization error, extend to the following objectives (\cref{cor:local-quadratic,cor:separable-perturbation} in Appendix):
\begin{enumerate}[label=(\roman*),leftmargin=20pt,nosep]
\item An objective that coincides with $\frac12(\bfw-\bfv)^\top\bfA(\bfw-\bfv)$ in the ball of radius $C\Delta\sqrt d$ around $\bfv$ for a sufficiently large constant $C$, where SR-GD initialized in the ball stays in it for $e^{\Omega(d)}$ iterations and $\bfv$ need not be a global minimizer.
\item An objective $\frac12(\bfw-\bfv)^\top\bfA(\bfw-\bfv)+\sum_{i=1}^dp_i(w_i-v_i)$ with $p_i(0)=p_i'(0)=0$, $p_i\ge0$, and $|p_i'(t)|\le P|t|$ for a constant $P\ge0$, using $\eta=S/(\lambda_{\max}(\bfA)+P)$.
\end{enumerate}
For example, Cauchy penalties in (ii) give strongly convex, convex, and nonconvex objectives depending on their coefficient, which are not quadratic in any neighborhood of $\bfv$ (see \cref{app:nonquadratic}).
We also observe the same behavior numerically for non-quadratic objectives that are not covered by these extensions, including a nonconvex one and those on real data (\cref{sec:exp-outline-nonquadratic,sec:exp-outline-classification}).

{\bf Gaussian least squares with $\Omega(d)\le n\le o(d^2)$.}
\cref{prop:spreading-drift} also applies to Gaussian least squares (\cref{eq:gaussian-ls}).
Since the off-diagonal entries of $\bfA$ are of order $1/\sqrt n$, \cref{eq:spreading-main} holds with $m=\Theta(\min\{d/\sqrt n,\sqrt d\})$ and $r=\Theta(d)$ in \cref{prop:spreading-drift} with high probability over $\bfX$, and hence, \cref{prop:spreading-drift} gives $k=\Theta(\min\{d,d^2/n\})$, which grows with $d$ whenever $n=o(d^2)$.

\begin{theorem}\label{thm:gaussian-slow-main}
Let $R>0$ be a constant, and fix $\bfws\in\mathcal W^\circ$.
There exist $\rho \in (0,1)$, $a,c>0$ and $d_0\in\mathbb N$,
depending only on $M,S,R$, such that the following holds
for every $d\ge d_0$ and $d/R \le n \le \rho d^2$.
Set $k\defeq \rho\min\{d,d^2/n\}$.
For every $\wt0\in\mathcal W\setminus\{\bfws\}$, with probability at least $1-e^{-c\sqrt{k}}$
over $\bfX$ and rounding, $\lambda_{\min}(\bfA;\mathcal W-\bfws)\ge a$ and
\[
\hh{t+1}\ge\min\left\{k,\,2\sqrt{k\hh t}\right\}
\quad\text{for every }0\le t<e^k.
\]
In particular, $\tau_{\mathcal M}>e^k$ on this event.
\end{theorem}
In \cref{thm:gaussian-slow-main}, $\bfws$ is the unique grid minimizer with probability one over $\bfX$, even when $n<d$ (\cref{lem:gaussian-unique} in Appendix).
\cref{thm:gaussian-slow-main} gives the same conclusions as \cref{thm:rotation-separation} with $\rho d$ replaced by $k$, where $k=\Theta(d)$ for $n=\Theta(d)$. Here, the lower bound $e^k$ grows with $d$ if and only if $n=o(d^2)$: for $n=\Theta(d^2)$, \cref{thm:gaussian-slow-main} gives only a constant lower bound, and we will show in \cref{sec:main-contraction} that the hitting time is then $O(\log d)$.
In particular, the optimization error stays $\Omega(\Delta^2k)$ by \cref{eq:hamming-objective-ongrid}, even when $n<d$, where $\bfA$ is rank deficient but its restricted eigenvalue is bounded below.

\cref{thm:gaussian-slow-main} also shows that the hitting time can be exponential in a power of $d$ even as $\kappa(\bfA)$ approaches one, which is the regime where GD is fastest.
For $n=\lceil d^{3/2}\rceil$, the hitting time is at least $e^{\Omega(\sqrt d)}$ with probability at least $1-e^{-\Omega(d^{1/4})}$, while $\kappa(\bfA)\le\bigl(\frac{1+2d^{-1/4}}{1-2d^{-1/4}}\bigr)^2=1+O(d^{-1/4})$ with probability at least $1-2e^{-d/2}$ (\cref{lem:gaussian-spectrum} in Appendix).
We give the explicit constants $\rho,a,c,d_0$ for \cref{thm:gaussian-slow-main} 
and present its full proof in  \cref{app:gaussian-slow-theorem-proof}.

\subsection{Logarithmic hitting times via contraction}
\label{sec:main-contraction}
The exponential hitting times in \cref{sec:main-amplification} come from the repulsion in \cref{prop:spreading-drift}: the expected Hamming distance grows whenever it is small.
SR-GD can instead contract, as GD does under $\|\bfJ\|_2<1$.
To capture this, we call $\psi:\mathcal W\to[0,\infty)$ a potential function if $\psi(\bfws)=0$ and $\psi(\bfw)\ge1$ at every other grid point.
If $\psi$ contracts in expectation under one SR-GD update, then $\mathbb E[\psi(\wt t)]\le q^t\psi(\wt0)$ by iterating, and Markov's inequality bounds $\Pr(\tau_{\mathcal M}>t)$ since $\psi\ge1$ off $\bfws$.
This is the multiplicative drift argument \citep{hajek1982hitting,doerr2012multiplicative}, and it gives the following. The proof of \cref{prop:contraction-hitting} is given in \cref{app:contraction-proof}.
\begin{proposition}\label{prop:contraction-hitting}
Let $\bfws\in\mathcal W$ be the unique grid minimizer, let $\psi$ be a potential function, and let $q\in(0,1)$.
Suppose that for every $\bfw\in\mathcal W$,
$\mathbb E[\psi(\wt1)\mid\wt0=\bfw]\le q\psi(\bfw)$.
Then, for every initializer $\wt0\in\mathcal W$ and integer $t\ge0$,
\[
\Pr(\tau_{\mathcal M}>t\mid\wt0)
\le\psi(\wt0)q^t.
\]
\end{proposition}
\cref{prop:contraction-hitting} implies that if $\psi(\bfw)\le\xi d$ for every $\bfw\in\mathcal W$ with a constant $\xi>0$,  then for every constant $c>0$, we have an $O(\log d)$ hitting time with probability at least $1-d^{-c}$, where the constant factor in $O(\log d)$ depends only on $c,\xi,q$. This matches GD, %
which is within one grid spacing of $\bfws$
in $O(\log d)$ iterations when $\kappa(\bfA)=O(1)$.

{\bf Diagonal Hessians.}
We first apply \cref{prop:contraction-hitting} to the diagonal Hessian $\bfA=\bfLambda$ in \cref{thm:rotation-separation}, which shows that with the eigenvalues held fixed, a different eigenbasis yields $O(\log d)$ hitting times.
Consider the potential $\psi(\bfw)\defeq\|\bfw-\bfws\|_1/\Delta\le2Md$.
Before clipping and rounding, the $i$-th coordinate of the SR-GD update lies between $w_i$ and $w_i^\star$. Then, stochastic rounding gives
$$\mathbb E[\psi(\wt1)\mid\wt0=\bfw]=\Delta^{-1}\sum_{i=1}^d(1-\eta\lambda_i)|w_i-w_i^\star|\le(1-Sa/b)\psi(\bfw).$$
Together with \cref{thm:rotation-separation}, a Haar-random rotation of the eigenbasis alone increases the hitting time from $O(\log d)$ to $e^{\Omega(d)}$ with high probability for every fixed initializer $\wt0\in\mathcal W\setminus\{\bfws\}$.
To our knowledge, such a separation in hitting times is not captured by existing convergence bounds \citep{li2017training,li2019dimension,xia2024stochastic,xia2025convergence}.
We observe this separation numerically in \cref{sec:exp-outline-eigenbasis}.

{\bf General Hessians.}
We next give sufficient conditions on $\bfA$ for \cref{prop:contraction-hitting}, whose proofs are given in \cref{app:matrix-contraction}.
The main condition is $\bigl\||\bfJ|\bigr\|_2\le\gamma$ for a constant $\gamma\in(0,1)$, under which a weighted $\ell_1$ potential $\langle\bfy,|\bfw-\bfws|\rangle/\Delta$ with $\bfy\ge\bfone$ contracts and is $O(d)$ (\cref{lem:log-weighted} in Appendix); here, $|\bfJ|$ is a matrix with $|\bfJ|_{ij}=|\bfJ_{ij}|$.
Unlike the GD condition $\|\bfJ\|_2<1$ for linear convergence, this condition depends on the eigenbasis: the diagonal Hessian above has $\bigl\||\bfJ|\bigr\|_2\le1-Sa/b$, whereas its Haar-random rotation has $\bigl\||\bfJ|\bigr\|_2=\Theta(\sqrt d)$ with high probability (\cref{app:haar-absolute-norm-proof}).
The following Hessians yield $O(\log d)$ hitting times.
\begin{itemize}[leftmargin=0.15in,nosep]
\item Diagonally dominant Hessians: $A_{ii}-\sum_{j\ne i}|A_{ij}|\ge\delta\lambda_{\max}(\bfA)$ for every $i\in[d]$ and a constant $\delta>0$. Then, $\bigl\||\bfJ|\bigr\|_2\le1-S\delta$.
\item Hessians with nonpositive off-diagonal entries: $\bfA\succ\bfzero$, $A_{ij}\le0$ for $i\ne j$, and $\kappa(\bfA)=O(1)$. Then, $|\bfJ|=\bfJ$ and $\bigl\||\bfJ|\bigr\|_2=1-S/\kappa(\bfA)$. This includes dense Hessians such as $(a+b)\bfI_d-(b/d)\bfone\bfone^\top$ for constants $a,b>0$.
\item Near-diagonal Hessians: $\|\bfJ\|_2\le\gamma$ and $\sqrt d\,\|\bfJ-\operatorname{diag}(\bfJ)\|_2=O(1)$. Here, $\bigl\||\bfJ|\bigr\|_2<1$ may fail, and we use a potential built from the exponential moment of $\tau_{\mathcal M}$ instead (\cref{app:log-near-diagonal-proof}).
\item Block-diagonal Hessians: $\|\bfJ\|_2\le\gamma$ and blocks of constant size. We use a similar potential (\cref{app:log-bounded-blocks-proof}).
\end{itemize}

{\bf Lower bound on hitting time.}
The logarithmic dependence on $d$ cannot be improved when $\hh0=\Omega(d)$: each iteration corrects at most a constant fraction of the incorrect coordinates in expectation, for every Hessian.
The condition on $\hh0$ is necessary, e.g., for the diagonal Hessian above, $\hh0=1$ gives $\psi(\wt0)\le2M$ and hence an $O(1)$ hitting time with constant probability by \cref{prop:contraction-hitting}.
\begin{theorem}\label{thm:universal-lower}
Let $\omega\in(0,1]$ be a constant, and fix $\bfws\in\mathcal W$.
There exist $\alpha,c>0$ and $d_0\in\mathbb N$, depending only on $M,S,\omega$, such that, for every $d\ge d_0$, every $\bfA$ for which $\bfws$ is the unique grid minimizer, and every $\bfw^{(0)}\in\mathcal W$ with $\hh0\ge\omega d$,
$$
\Pr(\tau_{\mathcal M}>\alpha\log d\mid\wt0)
\ge1-e^{-c\sqrt d}.
$$
\end{theorem}
We give the explicit constants and the proof of \cref{thm:universal-lower} in \cref{app:universal-lower-proof}.

{\bf Gaussian least squares with $n=\Omega(d^2/\log d)$.}
For $n\ge Rd^2$ with a constant $R>0$, $\bfA$ satisfies the near-diagonal condition above with probability at least $1-2e^{-d/2}$ over $\bfX$, since $\|\bfA-\bfI_d\|_2=O(\sqrt{d/n})$ (\cref{app:gaussian-near-diagonal}).
For smaller $n$, the same potential still contracts, but its maximum grows with $d^2/n$: the proof bounds the hitting time by $e^{O(d^2/n)}(d^2/n+\log(1/\varepsilon))+O(\log d)$ with probability at least $1-\varepsilon$ over rounding (\cref{app:gaussian-fast-lemma-proofs}).
Substituting $n$ gives the following theorem, where the proof is given in \cref{app:gaussian-fast-main-proof}.
\begin{theorem}\label{thm:gaussian-log-main}
Let $R>0$ be a constant, and fix $\bfws\in\mathcal W$.
There exist $R_0>0$, depending only on $M,S$, and $\alpha,p>0$ and $d_0\in\mathbb N$, depending only on $M,S,R$, such that the following holds for every $d\ge d_0$ and $n\in\mathbb N$.
With probability at least $1-2e^{-d/2}$ over $\bfX$, for every $\wt0\in\mathcal W$ and $\varepsilon\in(0,1)$,
\begin{enumerate}[label=(\roman*),ref=\roman*,leftmargin=*,nosep]
\item\label{cond:gaussian-log-quadratic}
$\Pr(\tau_{\mathcal M}>\alpha\log(d/\varepsilon)\mid\bfX,\wt0)\le\varepsilon$ if $n\ge Rd^2$,
\item\label{cond:gaussian-log-refined}
$\Pr(\tau_{\mathcal M}>\alpha\log d\mid\bfX,\wt0)\le1/\log d$ if $n\ge R_0d^2/\log\log d$, and
\item\label{cond:gaussian-polynomial}
$\Pr(\tau_{\mathcal M}>\alpha d^p\log(d/\varepsilon)\mid\bfX,\wt0)\le\varepsilon$ if $n\ge Rd^2/\log d$.
\end{enumerate}
\end{theorem}
Together with \cref{thm:universal-lower}, Cases~(\ref{cond:gaussian-log-quadratic}) and~(\ref{cond:gaussian-log-refined}) give $\tau_{\mathcal M}=\Theta(\log d)$ when $\hh0=\Omega(d)$, with probability at least $1-O(d^{-c})$ for every constant $c>0$ and $1-O(1/\log d)$, respectively.
In Case~(\ref{cond:gaussian-log-quadratic}), the constant factor in $O(\log d)$ depends on $c$.
Case~(\ref{cond:gaussian-polynomial}) gives a polynomial upper bound down to $n=\Omega(d^2/\log d)$, where \cref{thm:gaussian-slow-main} gives a matching polynomial lower bound: for $n=\Theta(d^2/\log d)$, $k=\Theta(\log d)$ and hence $\tau_{\mathcal M}=d^{\Theta(1)}$ with probability at least $1-e^{-\Omega(\sqrt{\log d})}$ over $\bfX$ and rounding, for every fixed $\bfws\in\mathcal W^\circ$ and $\wt0\in\mathcal W\setminus\{\bfws\}$ (\cref{app:gaussian-fast-tightness}).
In summary, as $n$ grows from $\Theta(d)$ to $\Theta(d^2)$, the hitting time decreases from $e^{\Omega(d)}$ through $d^{\Theta(1)}$ at $n=\Theta(d^2/\log d)$ to $\Theta(\log d)$ for $\hh0=\Omega(d)$.
We observe these regimes numerically in \cref{sec:exp-outline-gaussian}.
We give the explicit constants for \cref{thm:gaussian-log-main} in \cref{app:gaussian-fast-constants}.

\subsection{Small optimization error at large Hamming distance}
\label{sec:main-rankdef}
The results in \cref{sec:main-amplification} translate a large Hamming distance into a large optimization error via \cref{eq:hamming-objective-ongrid}, which requires the restricted eigenvalue $\lambda_{\min}(\bfA;\mathcal W-\bfws)$ to be bounded below.
However, this translation can fail for rank-deficient $\bfA$, where SR-GD can have a small optimization error while the Hamming distance stays proportional to $d$.
The proof of the following theorem is given in \cref{app:lowrank-proof}.
\begin{theorem}\label{thm:lowrank-visit-main}
Let $0<a\le b$ and $\omega\in(0,1]$ be constants, assume $M\ge2$, and fix $\bfws\in\mathcal W$.
There exist $\rho\in(0,1)$ and $\alpha,\ell,c>0$,
depending only on $M,S,a,b,\omega$, such that the following holds
for every $d \ge 1$ and integer $1\le r \le\rho d$.
Let $\bfA\defeq\bfU\bfLambda\bfU^\top$, where $\bfU\sim\operatorname{Unif}(\mathcal O(d))$ and $\bfLambda\defeq\operatorname{diag}(\lambda_1,\ldots,\lambda_r,0,\ldots,0)$ with $\lambda_i\in[ad/r,bd/r]$ for every $i\in[r]$.
For every $\wt0\in\mathcal W$ with $\hh0\ge\omega d$ and at least $d/2$ coordinates in $\mathcal G^\circ$, and every integer $T\ge t_\star\defeq\lceil\alpha\log(2d/r)\rceil$, with probability at least $1-c(\sqrt{r/d}+rT/d)$ over $\bfU$ and rounding,
\[
\min_{0\le t\le t_\star}f(\wt t)\le\ell\Delta^2r
\quad\text{and}\quad
\min_{0\le t\le T}\hh t\ge\frac{\hh0}{2}.
\]
\end{theorem}
In \cref{thm:lowrank-visit-main}, $\bfws$ is the unique grid minimizer with probability one over $\bfU$, since $\ker(\bfA)\cap(\mathcal W-\bfws)=\{\bfzero\}$ almost surely (\cref{lem:gaussian-unique} in Appendix).
For $r=o(d)$, some iterate within $O(\log(d/r))$ iterations from $\hh0=\Omega(d)$ has optimization error  $O(\Delta^2r)=o(\Delta^2d)$, even though $d^{-1}\operatorname{tr}(\bfA)\in[a,b]$ as in \cref{thm:rotation-separation}, i.e., the rank of $\bfA$ rather than its average eigenvalue separates the two cases.
Meanwhile, taking $T=\lfloor(d/r)^{1-\epsilon}\rfloor$ for a constant $\epsilon\in(0,1)$ gives $\tau_{\mathcal M}>(d/r)^{1-\epsilon}$ with probability $1-o(1)$, i.e., the optimization error becomes $O(\Delta^2r)$ exponentially earlier than the first hit of $\bfws$.

This is analogous to GD over $\mathbb R^d$ on ill-conditioned quadratic objectives, where $f(\bfu)\ge\frac12\lambda_{\min}(\bfA)\|\bfu-\bfws\|_2^2$ and a small $\lambda_{\min}(\bfA)$ allows the objective to become small while $\bfu^{(t)}$ stays far from $\bfws$; e.g., for rank-deficient $\bfA$, the objective converges geometrically to zero while $\bfu^{(t)}-\bfws$ keeps its component in $\ker(\bfA)$. On the grid, \cref{eq:hamming-objective-ongrid} plays the same role, where the distance and $\lambda_{\min}(\bfA)$ are replaced by the Hamming distance and $\lambda_{\min}(\bfA;\mathcal W-\bfws)$, respectively. In particular, for $r=o(d)$, \cref{thm:lowrank-visit-main} and \cref{eq:hamming-objective-ongrid} imply $\lambda_{\min}(\bfA;\mathcal W-\bfws)=O(r/d)$ with probability $1-o(1)$.

{\bf Gaussian least squares with $n=o(d)$.}
For $n\le d/16$, $\bfA$ has rank $n$ almost surely, and its nonzero eigenvalues lie in $[d/(4n),9d/(4n)]$ with probability at least $1-2e^{-d/32}$. Conditioned on them, $\bfA=\bfU\bfLambda\bfU^\top$ with $\bfU\sim\operatorname{Unif}(\mathcal O(d))$.
Hence, \cref{thm:lowrank-visit-main} applies with $r=n$ (see \cref{app:gaussian-lowrank-corollary-proof}).
\begin{corollary}\label{cor:gaussian-few-main}
Let $\omega\in(0,1]$ be a constant, assume $M\ge2$, and fix $\bfws\in\mathcal W$.
There exists $\rho\in(0,1/16]$, depending only on $M,S,\omega$, such that for every $d\ge1$ and integer $1\le n\le\rho d$, the conclusions of \cref{thm:lowrank-visit-main} hold for Gaussian least squares with $r=n$, under the same assumptions on $\wt0$ and $T$.
\end{corollary}
For $n=o(d)$, \cref{cor:gaussian-few-main} gives an SR-GD iterate with optimization error $O(\Delta^2n)$ within $O(\log(d/n))$ iterations. However, for every $T=o(d/n)$ (e.g., $T=\lfloor(d/n)^{1-\epsilon}\rfloor$ for a constant $\epsilon\in(0,1)$), $\hh t=\Omega(d)$ for all $t\le T$ with probability $1-o(1)$. Hence, $\|\wt t-\bfws\|_2^2\ge\Delta^2\hh t=\Omega(\Delta^2d)$ for all $t\le T$, and $T$ can be much longer than the $O(\log(d/n))$ iterations above.
That is, SR-GD attains a small optimization error while remaining far from $\bfws$.
This does not contradict \cref{thm:gaussian-slow-main} which also covers $n<d$, where the error stays $\Omega(\Delta^2d)$ for $n\ge d/R$ with constants depending on $R$. Indeed, for $n=d/R$, \cref{cor:gaussian-few-main} shows that these constants must decay as $R$ grows.
We observe this numerically in \cref{sec:exp-outline-lowrank}.
We give the explicit constants for \cref{cor:gaussian-few-main} in \cref{app:gaussian-lowrank-constants}.

%% file: 4-offgrid.tex
\section{SR-GD with off-grid solutions}\label{sec:offgrid-main}
In this section, we consider $f$ with an off-grid solution, i.e., $f^\star_{\mathcal W}>0$, where each statement specifies a minimizer $\bfws\notin\mathcal W$ of $f$.
Here, two important properties of the on-grid case are lost:
({\it i}) the grid minimizers need not be unique, and ({\it ii}) a grid minimizer $\bfv\in\mathcal W^\circ$ is absorbing only if $\bfA(\bfv-\bfws)=\bfzero$, since otherwise the GD step from $\bfv$ does not vanish and rounding can leave $\bfv$.

{\bf Exponential lower bound.}
The following theorem extends \cref{thm:rotation-separation} to off-grid solutions, with the Hamming distance measured to $\mathcal M$.
Its proof is given in \cref{app:offgrid-haar-growth}.
\begin{theorem}\label{thm:offgrid-haar-main}
Let $0<a<b$, $v>0$ and $\theta\in(0,1/8)$ be constants, and fix $\bfws\in\mathbb R^d\setminus\mathcal W$.
Let $\bfLambda$ and $\bfA\defeq\bfU\bfLambda\bfU^\top$ be as in \cref{thm:rotation-separation}.
There exist $\rho\in(0,1)$, $c>0$, and $d_0\in\mathbb N$, depending only on $M,S,a,b,v,\theta$, such that for every $d\ge d_0$, with probability at least $1-e^{-cd}$ over $\bfU$, the following holds.
If
\begin{equation}\label{eq:offgrid-boundary-count}
 \max_{\bfv\in\mathcal M}|\{i\in[d]:|v_i|=M\Delta\}|\le\theta d,
\end{equation}
then for every $\wt0\in\mathcal W\setminus\mathcal M$, with probability at least $1-e^{-c\sqrt d}$ over rounding,
\[
\hh{t+1}\ge\min\{\rho d,2\sqrt{\rho d\,\hh t}\}
\quad\text{for every }0\le t<e^{\rho d}.
\]
\end{theorem}
\cref{thm:offgrid-haar-main} gives the same conclusions as \cref{thm:rotation-separation} with the Hamming distance measured to $\mathcal M$: under \cref{eq:offgrid-boundary-count}, the Hamming distance reaches $\rho d$ within $O(\log\log d)$ iterations and stays there through time $e^{\rho d}$.
We observe this numerically in \cref{sec:exp-outline-location}.
The upper bound in \cref{thm:ongrid-universal-exp-upper-main} also extends up to a logarithmic factor in the exponent:
for $\bfws\in[-M\Delta,M\Delta]^d$,
$\tau_{\mathcal M}\le e^{O(d\log d)}$ with probability at least $1-e^{-d}$ over rounding (\cref{thm:offgrid-general-upper} in Appendix).
However, unlike the on-grid case, a large Hamming distance to $\mathcal M$ does not by itself imply a large optimization error.
For example, let $\bfA=\bfI_d$ and $\bfws=(\Delta/2-\epsilon)\bfone$ for a small $\epsilon>0$.
Then, $\bfzero$ is the unique grid minimizer and $\Delta\bfone$ has Hamming distance $d$ from it, but $f(\Delta\bfone)-f^\star_{\mathcal W}=d\Delta\epsilon$ is arbitrarily small, since $\bfws$ is almost at the center of a grid cell and both corners are nearly equidistant from it.
On the other hand, the implication holds if $\bfws$ is close to the grid: if $\bfA\succ\bfzero$ and $f^\star_{\mathcal W}\le\lambda_{\min}(\bfA)\Delta^2k/32$, which holds, e.g., when some $\bfv\in\mathcal W$ satisfies $\|\bfv-\bfws\|_2^2\le\Delta^2k/(16\kappa(\bfA))$, then every $\bfw\in\mathcal W$ with $h(\bfw)\ge k$ satisfies $f(\bfw)-f^\star_{\mathcal W}\ge\lambda_{\min}(\bfA)\Delta^2k/4$ (\cref{prop:offgrid-gap} in Appendix). 

{\bf Sufficient conditions for \cref{eq:offgrid-boundary-count}.}
In \cref{thm:offgrid-haar-main}, the role of the condition $\bfws\in\mathcal W^\circ$ in the on-grid case (\cref{thm:rotation-separation}) is replaced by \cref{eq:offgrid-boundary-count}, which allows a fraction of coordinates of grid minimizers to have boundary values.
The following proposition gives two sufficient conditions in terms of $\bfws$ alone.
Its proof is given in \cref{app:offgrid-localization}.
\begin{proposition}\label{prop:minimizer-localization}
Let $K\ge1$ and $\theta\in(0,1)$ be constants, and suppose $\kappa(\bfA)\le K$.
Each of the following conditions implies
\cref{eq:offgrid-boundary-count}:
\begin{enumerate}[label=(\roman*),ref=\roman*,leftmargin=*,nosep]
\item\label{cond:loc-i} $M>\frac12\sqrt{K /\theta}$ and $\|\bfws\|_\infty\le(M-\frac12\sqrt{K /\theta})\Delta$;
\item\label{cond:loc-ii} $\|\bfws-\bfu\|_\infty\le\Delta/(1+\sqrt{K/\theta})$ for some
      $\bfu\in\mathcal W^\circ$.
\end{enumerate}
\end{proposition}
Both conditions keep $\bfws$ away from the boundary of $[-M\Delta,M\Delta]^d$, directly or through a nearby interior grid point, and every grid minimizer then lies close to $\bfws$ since $\kappa(\bfA)\le K$.

{\bf Hitting time and location of $\bfw^\star$.}
In contrast, the $O(\log d)$ hitting time under contraction depends on the location of $\bfws$.
The following theorem considers $\bfA$ with $\|\bfA-\bfI_d\|_\infty\le C<1/3$, for which $\bigl\||\bfJ|\bigr\|_2\le1-S(1-C)/(1+C)<1$, i.e., the contraction condition in \cref{sec:main-contraction} holds and the hitting time is $O(\log d)$ for every on-grid solution.
Its proof is given in \cref{app:offgrid-location}.
\begin{theorem}\label{thm:location-main}
Let $C\in(0,1/3)$ be a constant.
There exist $q,\rho\in(0,1)$ and $a,c>0$ depending only on $S,C$ such that the following holds for every $d\ge1$, every $\bfA$ with $\|\bfA-\bfI_d\|_\infty\le C$, and $\wt0=\Delta\bfone$.
In both cases below, $\bfzero$ is the unique grid minimizer.
\begin{enumerate}[label=(\roman*),ref=\roman*,leftmargin=*,nosep]
\item\label{cond:offgrid-small-offset}
If $\bfws=\varepsilon\Delta\bfone$ with $0\le\varepsilon\le1/(8d)$, then
$\Pr(\tau_{\mathcal M}>t)\le dq^t$ for every integer $t\ge0$.
\item\label{cond:offgrid-fixed-offset}
If $\bfws=\Delta\bfone/4$, then, with probability at least $1-e^{-cd}$ over rounding,
\[
\hh t\ge\rho d
\quad\text{and}\quad
f(\wt t)-f^\star_{\mathcal W}\ge a\Delta^2d
\quad\text{for every }0\le t\le e^{cd}.
\]
\end{enumerate}
\end{theorem}
Case~(\ref{cond:offgrid-small-offset}) includes the on-grid solution $\varepsilon=0$, and the $O(\log d)$ hitting time survives as long as the GD step at $\bfzero$, $\eta\bfA\bfws$, has $\ell_1$ norm $O(\Delta)$, since the weighted $\ell_1$ potential of \cref{sec:main-contraction} then still contracts.
In Case~(\ref{cond:offgrid-fixed-offset}), this step moves every coordinate by about $S\Delta/4$, so each coordinate of an iterate near $\bfzero$ rounds away from $\bfzero$ with a constant probability, and the Hamming distance stays $\Theta(d)$.
Unlike \cref{sec:main-amplification}, this repulsion comes from the rounding noise at the grid minimizer, not from the off-diagonal part of $\bfJ$, and the optimization error stays $\Omega(\Delta^2d)$ although $f^\star_{\mathcal W}=\Theta(\Delta^2d)$.
The lower bound in Case~(\ref{cond:offgrid-fixed-offset}) is tight: the hitting time is $e^{\Theta(d)}$ with probability at least $1-e^{-\Omega(d)}$ (\cref{prop:offgrid-location-upper} in Appendix).
We observe both cases numerically in \cref{sec:exp-outline-location}.

%% file: 10-etc.tex
\section*{AI use statement}
In this work, we utilized large language models (LLMs) to assist in four primary capacities. First, LLMs were employed to polish the academic writing, improve clarity, and correct grammatical errors. Second, AI-assisted search tools were used to navigate the literature and identify relevant related work. Third, we used LLMs as an auxiliary tool to verify the correctness of our mathematical proofs.  
Finally, LLMs assisted in writing codes and scripts for numerical experiments and plot visualizations.
We emphasize that the core theoretical frameworks, proofs, and experimental designs were originally formulated by the authors.
All AI-generated suggestions and verifications were rigorously reviewed, and the authors take full responsibility for the originality, accuracy, and correctness of all contents and mathematical claims presented in this work.

\section*{Reproducibility statement}
The problem setup and stochastic rounding rule are specified in \cref{sec:preliminaries}, with additional assumptions stated alongside the corresponding results in \cref{sec:main,sec:offgrid-main}.
\cref{app:shared-estimates,app:exponential,app:main-logarithmic,app:lowrank,app:offgrid,app:logM-refinement,app:nonquadratic} provide complete proofs and supporting lemmas, including explicit choices of constants and derivations of the probability bounds.
Experimental details and additional numerical results are provided in \cref{sec:exp-outline}. The source code to reproduce all numerical experiments is included in the supplementary material.

%% file: appendix.tex
\numberwithin{equation}{section}
\crefalias{section}{appendix}
\crefalias{subsection}{appendix}
\crefalias{subsubsection}{appendix}

\section{Shared rounding, probability, and distributional estimates}
\label{app:shared-estimates}

\subsection{Stochastic rounding and quadratic identities}
\label{app:rounding-tools}\label{app:preliminaries}\label{app:scalar-rounding}
For quadratic SR-GD, the Hessian is sampled once and held fixed. Define
\begin{equation}\label{eq:prelim-filtration}
 \mathcal F_{t}\defeq\sigma(\bfA,\wt0,\ldots,\wt t).
\end{equation}
The random draws used to implement rounding at time $t+1$ are independent
of $\mathcal F_t$ and of one another. Conditional on $\mathcal F_t$,
the coordinates of $\wt{t+1}$ are therefore independent.

\begin{lemma}\label{lem:scalar-rounding}
Fix $u\in\mathbb R$, put $v=\Pi(u)$, and let $Z=\sr(u)$.
For every $g\in\mathcal G$,
\begin{align}
 \mathbb E[Z]&=v,\qquad
 \mathbb E[|Z-g|]=|v-g|\le|u-g|,
 \label{eq:scalar-rounding-mean}\\
 \Pr(Z\ne g)&=\min\{1,|v-g|/\Delta\}
 \le\min\{1,|u-g|/\Delta\},
 \label{eq:scalar-rounding-mismatch}\\
 \operatorname{Var}(Z)&\le\Delta^2/4,\qquad
 \operatorname{Var}(Z)\le\Delta|v-g|\le\Delta|u-g|,
 \label{eq:scalar-rounding-variance}\\
 \mathbb E[(Z-g)^2]&=(v-g)^2+\operatorname{Var}(Z).
 \label{eq:scalar-rounding-second-moment}
\end{align}
Here $\operatorname{Var}(Z)=\mathbb E[(Z-\mathbb E[Z])^2]$.
The inequality in \cref{eq:scalar-rounding-mismatch} is an equality if
$g\in\mathcal G^\circ$. More explicitly,
\[
 \Pr(\sr(u)\ne g)=
 \begin{cases}
 \min\{1,|u-g|/\Delta\},&g\in\mathcal G^\circ,\\
 \min\{1,\max\{M\Delta-u,0\}/\Delta\},&g=M\Delta,\\
 \min\{1,\max\{u+M\Delta,0\}/\Delta\},&g=-M\Delta.
 \end{cases}
\]
For deterministic $\bfu\in\mathbb R^d$, $\bfws\in\mathcal W$, and $\bfzero\le\bfy$,
\begin{equation}\label{eq:weighted-rounding-error}
 \mathbb E\!\left[\sum_{i=1}^d y_i|\sr(\bfu)_i-w_i^\star|\right]
 =\sum_{i=1}^d y_i|\Pi(u_i)-w_i^\star|
 \le\sum_{i=1}^d y_i|u_i-w_i^\star|.
\end{equation}
\end{lemma}
\begin{proof}
For $v=a+\theta\Delta$ with $a,a+\Delta\in\mathcal G$ and $\theta\in[0,1]$,
\[
 \Pr(Z=a)=1-\theta,\qquad \Pr(Z=a+\Delta)=\theta,\qquad
 \mathbb E[Z]=v,\qquad \operatorname{Var}(Z)=\theta(1-\theta)\Delta^2.
\]
Since $g$ is not in the interior of $(a,a+\Delta)$, $x\mapsto|x-g|$
is affine on $[a,a+\Delta]$ and
$|v-g|\ge\Delta\min\{\theta,1-\theta\}$. Consequently,
\[
 \mathbb E[|Z-g|]=|v-g|\le|u-g|,\qquad
 \operatorname{Var}(Z)\le\min\{\Delta^2/4,\Delta|v-g|\}.
\]
If $|v-g|<\Delta$, the two-point law gives
$\Pr(Z\ne g)=|v-g|/\Delta$; otherwise $\Pr(Z\ne g)=1$.
For $g\in\mathcal G^\circ$, clipping changes neither this probability
nor $\min\{1,|u-g|/\Delta\}$. The two boundary cases follow by projection.
The variance identity proves \cref{eq:scalar-rounding-second-moment},
and summing the absolute-distance identity gives \cref{eq:weighted-rounding-error}.
\end{proof}

If $\mathcal M=\{\bfws\}$, then $h(\bfw)=\|\bfw-\bfws\|_0$.
Conditional independence of the coordinates of $\wt{t+1}$ implies that
$\hh{t+1}$ is a sum of independent Bernoulli variables conditional on
$\mathcal F_t$, with
\begin{equation}\label{eq:conditional-hamming-mean}
 \mathbb E[\hh{t+1}\mid\mathcal F_t]=\hb(\wt t).
\end{equation}
For $\bfws\in\mathcal W^\circ$, summing
\cref{eq:scalar-rounding-mismatch} over the coordinates gives
\[
 \hb(\bfw)
 =\sum_{i=1}^d\min\left\{1,
 \frac{|(\bfJ(\bfw-\bfws))_i|}{\Delta}\right\}.
\]

\subsection{Conditional expectations of Hamming distance}\label{app:exponential-shared}\label{app:spreading-proof}

Throughout this subsection, assume $\bfws\in\mathcal W$.
The spectral theorem gives
\begin{equation}\label{eq:update-norms}
 (1-S)\bfI_d\preceq\bfJ\preceq\bfI_d,\qquad
 1-S\le J_{ii}\le1,\qquad
 \|\bfJ\|_2=1-\eta\lambda_{\min}(\bfA)\le1.
\end{equation}
Since both $\bfA$ and $\operatorname{diag}(\bfA)$ lie between
$\bfzero$ and $\lambda_{\max}(\bfA)\bfI_d$ in the positive-semidefinite order,
$\|\bfK\|_2\le\eta\lambda_{\max}(\bfA)=S$. Consequently,
\begin{equation}\label{eq:rounded-map-displacement}
 \|\bfJ\bfz-\bfz\|_2\le S\|\bfz\|_2,
 \qquad \|\bfK\bfz\|_2\le S\|\bfz\|_2
 \quad(\bfz\in\mathbb R^d).
\end{equation}
For $\bfz\in\mathcal W-\bfws$, each nonzero coordinate satisfies
$\Delta\le|z_i|\le2M\Delta$, so
\begin{equation}\label{eq:grid-displacement-norms}
 \Delta^2\|\bfz\|_0\le\|\bfz\|_2^2\le4M^2\Delta^2\|\bfz\|_0,
 \qquad \|\bfz\|_1\le2M\Delta\|\bfz\|_0.
\end{equation}

\begin{lemma}\label{lem:universal-mean}
For
\begin{equation}\label{eq:universal-beta0}
 \beta\defeq\frac{1-S^2}{4M^2},
\end{equation}
we have
\begin{equation}\label{eq:universal-hamming-mean}
 \hb(\bfw)\ge\beta\|\bfw-\bfws\|_0
 \qquad(\bfw\in\mathcal W).
\end{equation}
\end{lemma}
\begin{proof}
Set $\bfz=\bfw-\bfws$ and
$\bfu=\Pi(\bfws+\bfJ\bfz)-\bfws$.
By \cref{eq:scalar-rounding-mismatch},
$p_i=\min\{1,|u_i|/\Delta\}$ satisfies $\hb(\bfw)=\sum_i p_i$.
Since $\Pi(\bfw)=\bfw$, nonexpansiveness of projection and
\cref{eq:rounded-map-displacement} give
$\|\bfz-\bfu\|_2\le\|\bfz-\bfJ\bfz\|_2\le S\|\bfz\|_2$.
Therefore,
\[
 (1-S^2)\|\bfz\|_2^2
 \le\|\bfz\|_2^2-\|\bfz-\bfu\|_2^2
 =\sum_i(2z_i u_i-u_i^2).
\]
If $p_i<1$, then $|z_i|\le2M\Delta$ gives
$2z_i u_i-u_i^2\le4M\Delta^2p_i\le4M^2\Delta^2p_i$.
If $p_i=1$, the same expression is at most $z_i^2\le4M^2\Delta^2$.
Summing and using $\|\bfz\|_2^2\ge\Delta^2\|\bfz\|_0$ proves the claim.
\end{proof}

\begin{lemma}\label{lem:rounded-map-spreading}\label{lem:sparse-mean}
Suppose in addition that $\bfws\in\mathcal W^\circ$, $m>0$, $r\ge1$, and
\begin{equation}\label{eq:rounded-map-spreading-assumption}
 \|\bfK\bfz\|_1\ge m\|\bfz\|_2
 \quad\text{for all }\bfz\in\mathcal W-\bfws
 \text{ with }1\le\|\bfz\|_0\le r.
\end{equation}
Let $\beta=(1-S^2)/(4M^2)$.

\emph{(i)} For every $\bfw\in\mathcal W$ with
$1\le\|\bfw-\bfws\|_0\le\min\{r,m^2/9\}$,
\begin{equation}\label{eq:rounded-map-sparse-mean}
 \hb(\bfw)\ge\frac m3\sqrt{\|\bfw-\bfws\|_0}.
\end{equation}
\emph{(ii)} Every real $1\le k\le(\beta/36)\min\{r,m^2\}$ satisfies
\begin{equation}\label{eq:rounded-map-amplification}
 \hb(\bfw)\ge4\sqrt{k\min\{\|\bfw-\bfws\|_0,k\}}
 \qquad(\bfw\in\mathcal W\setminus\{\bfws\}).
\end{equation}
\end{lemma}
\begin{proof}
We first convert the assumed $\ell_1$ lower bound into a lower bound on
$\hb(\bfw)$ when $\bfw-\bfws$ has small support. For larger support,
\cref{lem:universal-mean} supplies the required bound. The conversion
uses the following inequality for the truncated coordinate magnitudes.
For $\bfx\ne\bfzero$, put $q_i=\min\{1,|x_i|/\Delta\}$.
Cauchy--Schwarz gives
\[
 \|\bfx\|_1^2\le
 \left(\sum_iq_i\right)\left(\sum_{q_i>0}x_i^2/q_i\right),
 \qquad x_i^2/q_i\le\Delta|x_i|+x_i^2\quad(q_i>0).
\]
Hence
\begin{equation}\label{eq:truncated-spreading-mass}
 \sum_i\min\{1,|x_i|/\Delta\}
 \ge\frac{\|\bfx\|_1^2}{\Delta\|\bfx\|_1+\|\bfx\|_2^2}.
\end{equation}
Set $\bfz=\bfw-\bfws$, $h=\|\bfz\|_0$, and
$u=\|\bfz\|_2/\Delta\ge\sqrt h$.
For $1\le h\le\min\{r,m^2/9\}$, apply
\cref{eq:truncated-spreading-mass} to $\bfx=\bfK\bfz$.
The fraction increases in $\|\bfx\|_1$ and decreases in $\|\bfx\|_2^2$.
Also, $(\bfJ\bfz)_i=(\bfK\bfz)_i$ if $z_i=0$.
Omitting the $h$ nonzero coordinates of $\bfz$ therefore gives
\[
 \begin{aligned}
 \hb(\bfw)
 &\ge\frac{m^2u}{m+S^2u}-h
 \ge\frac{m^2\sqrt h}{m+S^2\sqrt h}-h\\
 &\ge\left(\frac1{1+S^2/3}-\frac13\right)m\sqrt h
 \ge\frac m3\sqrt h.
 \end{aligned}
\]
The second inequality uses monotonicity in $u$; the last two use
$\sqrt h\le m/3$ and $S<1$. This proves (i).

For (ii), $k\le\beta\min\{r,m^2\}/36$ and $\beta\le1/4$ imply
\[
 4\sqrt k\le m/3,\qquad \beta r\ge4k,\qquad \beta m^2/9\ge4k.
\]
If $1\le h\le\min\{r,m^2/9\}$, part (i) gives
$\hb(\bfw)\ge4\sqrt{kh}$.
Otherwise \cref{lem:universal-mean} gives
$\hb(\bfw)\ge\beta h\ge4k$.
\end{proof}

\subsection{Bounds for stochastic processes}\label{app:process-estimates}
\subsubsection{A conditional-mean bound for an on-grid minimizer}
\label{app:amplification-trajectory}

\begin{lemma}\label{lem:amplification-trajectory}
Fix $\bfA$ with $\mathcal M=\{\bfws\}$ and an initializer
$\wt0\in\mathcal W\setminus\{\bfws\}$. Suppose that, for some real $k\ge1$,
\begin{equation}\label{eq:amplification-mean-input}
 \hb(\bfw)\ge4\sqrt{k\min\{h(\bfw),k\}}
 \qquad(\bfw\in\mathcal W\setminus\{\bfws\}).
\end{equation}
With probability at least $1-\tfrac{99}{100}e^{-\sqrt k/16}$ over rounding,
\begin{equation}\label{eq:trajectory-growth-and-persistence}
 \hh{t+1}\ge\min\{k,2\sqrt{k\hh t}\}
 \quad(0\le t<e^k),
 \qquad \tau_{\mathcal M}>e^k.
\end{equation}
All time indices are integers.
\end{lemma}

\begin{proof}
We require $\hh{t+1}\ge2\sqrt{k\hh t}$ when $1\le\hh t<k$, and
$\hh{t+1}\ge k$ when $\hh t\ge k$.
These two inequalities imply the asserted recurrence. To bound the
probability of their first failure, define
\[
 \mathcal B_t\defeq
 \{1\le\hh t<k,\ \hh{t+1}<2\sqrt{k\hh t}\}
 \cup\{\hh t\ge k,\ \hh{t+1}<k\},\qquad
 \mathcal E_t\defeq\bigcap_{s=0}^{t-1}\mathcal B_s^c.
\]
Here $\mathcal E_0=\Omega$ and $\mathcal E_t\in\mathcal F_t$.
On $\mathcal E_t$, the distance remains positive through time $t$,
and $\mathcal B_t$ is the event that the next transition violates the
applicable inequality. Set $T=\lceil e^k\rceil$, so that the integer
indices $0\le t<e^k$ are exactly $0,\ldots,T-1$.

Conditional on $\mathcal F_t$, the distance $\hh{t+1}$ is a sum of
independent Bernoulli variables with mean $\mu_t\defeq\hb(\wt t)$.
For any such sum $Z$ with conditional mean $\mu$, exponential Markov's
inequality gives
\begin{equation}\label{eq:bernoulli-exponential-markov}
 \Pr(Z\le a\mid\mathcal F_t)
 \le\exp\{\lambda a+\mu(e^{-\lambda}-1)\}
 \qquad(\lambda>0),
\end{equation}
where $a$ is $\mathcal F_t$-measurable. Taking
$(a,\lambda)=(\mu/2,\log2)$ gives
\begin{equation}\label{eq:bernoulli-half-mean}
 \Pr(Z\le\mu/2\mid\mathcal F_t)
 \le e^{-(1-\log2)\mu/2}\le e^{-\mu/8}.
\end{equation}
Taking $(a,\lambda)=(k,\log4)$ gives
\begin{equation}\label{eq:bernoulli-below-k}
 \Pr(Z<k\mid\mathcal F_t)
 \le e^{k\log4-3\mu/4}\le e^{-(3-2\log2)k}
 \qquad(\mu\ge4k).
\end{equation}
Put $\alpha\defeq3-2\log2$. The conditional-mean assumption and
\cref{eq:bernoulli-half-mean,eq:bernoulli-below-k} give
\begin{align}
 \Pr(\hh{t+1}<2\sqrt{k\hh t}\mid\mathcal F_t)
 &\le e^{-\sqrt{k\hh t}/2}&&(1\le\hh t<k),
 \label{eq:trajectory-half-tail}\\
 \Pr(\hh{t+1}<k\mid\mathcal F_t)
 &\le e^{-\alpha k}&&(\hh t\ge k).
 \label{eq:trajectory-quarter-tail}
\end{align}
The first inequality controls the transitions before the distance reaches
$k$; the second controls subsequent transitions. On $\mathcal E_t$, each
transition that remains below $k$ at least doubles the distance.
There are therefore fewer than $1+\log_2 k$ transitions starting below
$k$ before its first occurrence. For $k\ge16$, this number is at most
$\sqrt k+1$.

For $2\le k\le4$, either $\hh0\ge k$, or $\mathcal E_1$ implies
$\hh1\ge k$, since $\hh0\ge1$ and $2\sqrt k\ge k$.
For $4<k<16$, on $\mathcal E_2$ the distance reaches $k$ within at most
two transitions, since $2\sqrt{k(2\sqrt k)}\ge k$.
If $k=1$, then $\hh0\ge k$.
The first conditional failure bound is at most $e^{-\sqrt k/2}$,
because the distance is at least one. Before a first failure, this
bound is needed at most once for $2\le k\le4$, twice for $4<k<16$,
and $\sqrt k+1$ times for $k\ge16$.
The second conditional failure bound is at most $e^{-\alpha k}$ and
is needed at most $T$ times. For $k=1$, only the second bound is needed.
Using these counts and $T\le e^k+1$ in
\[
 \Pr(\mathcal E_T^c)
 =\sum_{t=0}^{T-1}\mathbb E\!\left[
       \indc\{\mathcal E_t\}\Pr(\mathcal B_t\mid\mathcal F_t)\right]
\]
gives the following bounds:
\begin{equation}\label{eq:entry-prefactor-bound}
 e^{\sqrt k/16}\Pr(\mathcal E_T^c)\le
 \begin{cases}
 (1+e^{-1})e^{-(\alpha-1)+1/16},&k=1,\\
 e^{-7\sqrt2/16}+(1+e^{-2})e^{-2(\alpha-1)+\sqrt2/16},
     &2\le k\le4,\\
 2e^{-7/8}+(1+e^{-4})e^{-4(\alpha-1)+1/8},
     &4<k<16,\\
 5e^{-7/4}+(1+e^{-16})e^{-16(\alpha-1)+1/4},&k\ge16.
 \end{cases}
\end{equation}
Indeed, $(1+e^{-k})e^{-(\alpha-1)k+\sqrt k/16}$ decreases for $k\ge1$,
and $(x+1)e^{-7x/16}$ decreases for $x\ge4$.
Each displayed bound is less than $99/100$.

It remains to consider $1<k<2$.
If $\hh0\ge k$, only the second conditional bound is needed, giving
\[
 e^{\sqrt k/16}\Pr(\mathcal E_T^c)
 \le(1+e^{-k})e^{-(\alpha-1)k+\sqrt k/16}
 \le(1+e^{-1})e^{-(\alpha-1)+1/16}<\frac{99}{100}.
\]
Otherwise $\hh0=1$ and $\mathcal B_0=\{\hh1\le2\}$.
Taking $(a,\lambda)=(2,\log2)$ and $(1,\log4)$ in
\cref{eq:bernoulli-exponential-markov}, respectively, gives
\[
 \Pr(\mathcal B_0)\le4e^{-\mu_0/2}\le4e^{-2},\qquad
 \Pr(\hh{t+1}\le1\mid\mathcal F_t)
 \le4e^{-3\mu_t/4}\le4e^{-3k}\quad(\hh t\ge k).
\]
On $\mathcal B_0^c$, the distance is at least three.
Summing over the first subsequent failure and using $T-1\le e^k$ gives
\[
 \Pr(\mathcal E_T^c\mid\mathcal B_0^c)
 \le4(T-1)e^{-3k}\le4e^{-2k}\le4e^{-2}.
\]
Consequently,
\[
 \Pr(\mathcal E_T^c)
 \le1-(1-4e^{-2})^2
 <\frac{99}{100}e^{-\sqrt2/16}
 \le\frac{99}{100}e^{-\sqrt k/16}.
\]
Together with \cref{eq:entry-prefactor-bound}, this proves
\begin{equation}\label{eq:exponential-persistence-failure}
 \Pr(\mathcal E_T^c)\le\frac{99}{100}e^{-\sqrt k/16}
 \qquad(k\ge1).
\end{equation}
On $\mathcal E_T$, the asserted recurrence holds, and
$\hh t>0$ for $0\le t\le T$. Therefore $\tau_{\mathcal M}>T\ge e^k$.
\end{proof}

The recurrence also bounds the first time at which $\hh t\ge k$.
As long as $\hh t<k$, taking logarithms and iterating yields
\[
 \log_2(k/\hh t)
 \le2^{-t}\bigl(\log_2(k/\hh0)+2\bigr)-2.
\]
Since $\hh0\ge1$, every trajectory satisfying
\cref{eq:trajectory-growth-and-persistence} therefore satisfies
\begin{equation}\label{eq:trajectory-entry-consequence}
 \hh t\ge k
 \qquad\bigl(\log_2(1+\tfrac12\log_2 k)\le t\le e^k,\ t\in\mathbb Z\bigr).
\end{equation}
If $\hh0\ge k$, the same conclusion holds from time zero.

\subsubsection{Stopped contraction}
\label{app:stopped-contraction}

\begin{lemma}\label{lem:stopped-contraction}
Let $(Z_t)_{t\ge0}$ be a nonnegative integrable process adapted to
$(\mathcal F_t)_{t\ge0}$, with deterministic $Z_0$, and let
$\tau\in\mathbb Z_{\ge0}\cup\{\infty\}$ be a stopping time.
Fix $a>0$ and $q\in(0,1)$. Suppose that, for every integer $t\ge0$,
almost surely on $\{\tau>t\}$,
\[
 Z_t\ge a,\qquad
 \mathbb E[Z_{t+1}\mid\mathcal F_t]\le qZ_t.
\]
Then, for every integer $t\ge0$,
\begin{equation}\label{eq:stopped-contraction-tail}
 \mathbb E[Z_t\indc\{\tau>t\}]\le q^tZ_0,\qquad
 \Pr(\tau>t)\le\min\{1,q^tZ_0/a\}.
\end{equation}
Moreover,
\[
 \mathbb E[\tau]\le
 \frac{\log\max\{1,Z_0/a\}}{-\log q}
 +\frac1{1-q}<\infty.
\]
\end{lemma}

\begin{proof}
We set the process to zero after $\tau$, so that only the assumed
contraction before $\tau$ is used. Since $\{\tau>t+1\}\subseteq\{\tau>t\}$,
nonnegativity and the conditional-mean inequality give
\[
 \mathbb E[Z_{t+1}\indc\{\tau>t+1\}\mid\mathcal F_t]
 \le\indc\{\tau>t\}\mathbb E[Z_{t+1}\mid\mathcal F_t]
 \le qZ_t\indc\{\tau>t\}.
\]
Iteration proves the expectation bound in \cref{eq:stopped-contraction-tail}.
On $\{\tau>t\}$, $Z_t\ge a$, so Markov's inequality proves the
probability bound. In particular, $\tau<\infty$ almost surely.

To sum this bound, put
$u\defeq\log\max\{1,Z_0/a\}/(-\log q)$.
Then $Z_0/a\le q^{-u}$, and
\[
 \mathbb E[\tau]
 =\sum_{t\ge0}\Pr(\tau>t)
 \le\lceil u\rceil+\frac{q^{\lceil u\rceil-u}}{1-q}
 \le u+\frac1{1-q}.
\]
The last inequality follows from convexity:
$q^x\le1-x(1-q)$ for $0\le x\le1$, applied at
$x=\lceil u\rceil-u$.
\end{proof}

\subsubsection{Hitting-time bounds from transition probabilities}
\label{app:selected-path-hitting}

\begin{lemma}\label{lem:selected-path-hitting}
Let $(X_t)_{t\ge0}$ be a time-homogeneous Markov chain on a finite nonempty
set $\mathcal X$, and let $\varnothing\ne\mathcal M\subseteq\mathcal X$.
Define $\tau_{\mathcal M}\defeq\inf\{t\ge0:X_t\in\mathcal M\}$.
Suppose that $B\in\mathbb N$ and $p\in(0,1]$ satisfy
\begin{equation}\label{eq:selected-path-block-input}
 \Pr(\tau_{\mathcal M}\le B\mid X_0=x)\ge p
 \qquad(x\in\mathcal X\setminus\mathcal M).
\end{equation}
Then, for every $x\in\mathcal X$ and integer $j\ge0$,
\begin{equation}\label{eq:selected-path-block-tail}
 \Pr(\tau_{\mathcal M}>jB\mid X_0=x)\le(1-p)^j,
 \qquad
 \mathbb E[\tau_{\mathcal M}\mid X_0=x]\le B/p.
\end{equation}
For every $\zeta\in(0,1)$,
\begin{equation}\label{eq:selected-path-confidence}
 \Pr\!\left(\tau_{\mathcal M}\le
 B\left\lceil p^{-1}\log(1/\zeta)\right\rceil\,\middle|\,X_0=x\right)\ge1-\zeta.
\end{equation}
The set $\mathcal M$ need not be absorbing.
\end{lemma}

\begin{proof}
For $\mathcal F_t=\sigma(X_0,\ldots,X_t)$, the Markov property gives
\[
 \Pr(\tau_{\mathcal M}>(j+1)B\mid\mathcal F_{jB})
 \le(1-p)\indc\{\tau_{\mathcal M}>jB\}.
\]
Iteration proves the probability bound, and
\[
 \mathbb E[\tau_{\mathcal M}\mid X_0=x]
 =\sum_{t\ge0}\Pr(\tau_{\mathcal M}>t\mid X_0=x)
 \le B\sum_{j\ge0}(1-p)^j=B/p,
\]
where $(1-p)^0=1$, also for $p=1$.
Finally, $(1-p)^j\le e^{-pj}$ proves
\cref{eq:selected-path-confidence}.
\end{proof}

\subsection{Finite expected hitting times}\label{app:finite-hitting-tools}

\subsubsection{Selection of a rounding outcome}
\begin{lemma}\label{lem:rounding-selection}
Let $f:\mathbb R^d\to\mathbb R$ be differentiable, let $\eta>0$, and let
$\bfw,\bfv\in\mathcal W$. Set $\bfu=\bfw-\eta\nabla f(\bfw)$.
If $\Pi(u_i)\in\mathcal G$, set $r_i=\Pi(u_i)$.
Otherwise, let $a_i<\Pi(u_i)<a_i+\Delta$ be consecutive grid points and set
\begin{equation}\label{eq:finite-hitting-selected-coordinate}
r_i\defeq
\begin{cases}
a_i,&v_i\le a_i,\\
a_i+\Delta,&v_i\ge a_i+\Delta.
\end{cases}
\end{equation}
Then $\Pr(\sr(\bfu)=\mathbf r)>0$, and $\mathbf r=(r_1,\ldots,r_d)$ minimizes
\begin{equation}\label{eq:finite-hitting-discrete-minimization}
Q_{\bfw}(\bfx)\defeq
\|\bfx-\bfu\|_2^2+\Delta\|\bfx-\bfv\|_1
\qquad(\bfx\in\mathcal W).
\end{equation}
In particular,
\begin{equation}\label{eq:finite-hitting-variational-descent}
\nabla f(\bfw)^\top(\mathbf r-\bfw)
+\frac{\|\mathbf r-\bfw\|_2^2}{2\eta}
+\frac{\Delta}{2\eta}
\bigl(\|\mathbf r-\bfv\|_1-\|\bfw-\bfv\|_1\bigr)
\le0.
\end{equation}
\end{lemma}
\begin{proof}
For $q_i(x)=(x-u_i)^2+\Delta|x-v_i|$ and adjacent $a,a+\Delta\in\mathcal G$,
\begin{equation}\label{eq:finite-hitting-adjacent-difference}
q_i(a+\Delta)-q_i(a)=
\begin{cases}
2\Delta(a-u_i),&a+\Delta\le v_i,\\
2\Delta(a+\Delta-u_i),&a\ge v_i.
\end{cases}
\end{equation}
If $a_i<u_i<a_i+\Delta$, these differences change sign at $a_i$
if $v_i\le a_i$, and at $a_i+\Delta$ if $v_i\ge a_i+\Delta$.
If $u_i\in\mathcal G$, they are nonpositive to its left and nonnegative
to its right. If $u_i>M\Delta$, all differences are negative;
if $u_i<-M\Delta$, all are positive.
Thus $q_i(r_i)\le q_i(x)$ for every $x\in\mathcal G$.
The selected endpoint has positive rounding probability, and independent
rounding gives $\Pr(\sr(\bfu)=\mathbf r)>0$.
Summing over coordinates proves the minimization statement;
expanding $Q_{\bfw}(\mathbf r)\le Q_{\bfw}(\bfw)$ gives
\cref{eq:finite-hitting-variational-descent}.
\end{proof}

\subsubsection{Finite expected hitting time for a fixed convex smooth objective}
\label{app:eventual-hitting}

\begin{proposition}\label{lem:eventual-hitting}
Let $f:\mathbb R^d\to\mathbb R$ be a fixed convex differentiable function.
Suppose that $L>0$ satisfies
\[
\|\nabla f(\bfx)-\nabla f(\bfu)\|_2
\le L\|\bfx-\bfu\|_2
\qquad(\bfx,\bfu\in\mathbb R^d).
\]
Fix $0<\eta<1/L$ and consider the SR-GD update
\begin{equation}\label{eq:general-convex-srgd}
\wt{t+1}=\sr\bigl(\wt t-\eta\nabla f(\wt t)\bigr),
\qquad \wt0\in\mathcal W.
\end{equation}
With $\mathcal M$ and $\tau_{\mathcal M}$ defined as in \cref{sec:prelim-srgd},
for every initializer,
\begin{equation}\label{eq:eventual-hitting-finite}
\Pr(\tau_{\mathcal M}<\infty\mid\wt0)=1,
\qquad
\mathbb E[\tau_{\mathcal M}\mid\wt0]<\infty.
\end{equation}
Probabilities and expectations concern rounding for the fixed objective;
$\mathcal M$ may contain multiple or boundary grid points.
For a quadratic with random Hessian and the normalized step size,
\cref{eq:eventual-hitting-finite} holds conditionally on the Hessian;
its expectation over Hessians need not be finite.
\end{proposition}

\begin{proof}
It suffices to find, from every nonoptimal grid point, a finite sequence
of SR-GD transitions that reaches $\mathcal M$ and has positive
probability. Since the grid is finite, the lengths of these sequences
have a common upper bound and their probabilities have a positive
lower bound. \Cref{lem:selected-path-hitting} then gives finite expected
hitting time. To construct the sequences, we use
\cref{lem:rounding-selection} and smoothness to obtain strict decrease
of the function defined below at each selected transition before
reaching $\mathcal M$.
If $\mathcal M=\mathcal W$, then $\tau_{\mathcal M}=0$.
Otherwise fix $\bfv\in\mathcal M$ and, for each $\bfw\in\mathcal W$,
let $\bfu=\bfw-\eta\nabla f(\bfw)$ and let $\mathbf r(\bfw)$ be the
rounding outcome in \cref{lem:rounding-selection}. Write $\mathbf r=\mathbf r(\bfw)$.
By $L$-smoothness,
\begin{equation}\label{eq:finite-hitting-smoothness}
f(\mathbf r)\le f(\bfw)+\nabla f(\bfw)^\top(\mathbf r-\bfw)
+\frac L2\|\mathbf r-\bfw\|_2^2.
\end{equation}
Define
\[
\psi(\bfw)\defeq f(\bfw)-f(\bfv)
+\frac{\Delta}{2\eta}\|\bfw-\bfv\|_1\ge0.
\]
The selected outcome satisfies
\[
 \nabla f(\bfw)^\top(\mathbf r-\bfw)
 +\frac{\|\mathbf r-\bfw\|_2^2}{2\eta}
 +\frac{\Delta}{2\eta}
  (\|\mathbf r-\bfv\|_1-\|\bfw-\bfv\|_1)\le0
\]
by \cref{lem:rounding-selection}. Combining this with
\cref{eq:finite-hitting-smoothness} yields
\begin{equation}\label{eq:finite-hitting-strict-descent}
\psi(\mathbf r)\le\psi(\bfw)
-\frac{1-\eta L}{2\eta}\|\mathbf r-\bfw\|_2^2.
\end{equation}

If $\bfw\notin\mathcal M$, convexity gives
\[
\nabla f(\bfw)^\top(\bfw-\bfv)
\ge f(\bfw)-f(\bfv)>0.
\]
Thus $\nabla_i f(\bfw)(w_i-v_i)>0$ for some $i$.
If $w_i>v_i$, then $u_i<w_i$ and $v_i\le w_i-\Delta$, so the rule
selects $r_i\le w_i-\Delta$, also after clipping. The opposite case
gives $r_i\ge w_i+\Delta$. Therefore $\mathbf r\ne\bfw$, and
\cref{eq:finite-hitting-strict-descent} is strict because $\eta L<1$.

As long as the current state is outside $\mathcal M$, the selected
transition changes the state and strictly decreases $\psi$. Thus the
sequence cannot revisit any state. If it failed to reach $\mathcal M$,
we could continue selecting transitions and obtain infinitely many
distinct states in the finite set $\mathcal W$, a contradiction. It
therefore reaches $\mathcal M$ within
$b\defeq|\mathcal W|-1=(2M+1)^d-1$ transitions.
Set
\[
q_\ast\defeq\min_{\bfw\in\mathcal W\setminus\mathcal M}
\Pr\bigl(\wt1=\mathbf r(\bfw)\mid\wt0=\bfw\bigr)>0,
\qquad p\defeq q_\ast^{\,b}>0.
\]
Finiteness gives $q_\ast>0$, and following the selected transitions gives
$\Pr(\tau_{\mathcal M}\le b\mid\wt0=\bfw)\ge q_\ast^b$
for every $\bfw\notin\mathcal M$.
Apply \cref{lem:selected-path-hitting} with $B=b$ and $p=q_\ast^b$ to obtain
\begin{equation}\label{eq:finite-hitting-block-tail}
\Pr(\tau_{\mathcal M}>jb\mid\wt0)\le(1-p)^j
\qquad(j\ge0),
\end{equation}
and
\[
\mathbb E[\tau_{\mathcal M}\mid\wt0]
\le\frac bp=\frac{b}{q_\ast^b}<\infty.
\]
The tail bound implies $\Pr(\tau_{\mathcal M}<\infty\mid\wt0)=1$.
\end{proof}

\subsection{Gaussian distributions and finite-grid minimizers}
\label{app:gaussian-distributions}\label{app:gaussian-preliminaries}

\subsubsection{Gaussian norm and spectral bounds}
\begin{lemma}\label{lem:gaussian-l1-lower-tail}
Let $p\ge1$ be an integer and let $\bfg\sim\mathcal N(\bfzero,\bfI_p)$.
Then
\begin{equation}\label{eq:gaussian-l1-half-mean}
 \Pr(\|\bfg\|_1<p/8)\le e^{-p/16}.
\end{equation}
\end{lemma}
\begin{proof}
We have $\mathbb E[\|\bfg\|_1]=p\sqrt{2/\pi}$.
The function $\bfx\mapsto\|\bfx\|_1$ is $\sqrt p$-Lipschitz, so
Gaussian concentration \citep{vershynin2012introduction} gives, for every $t>0$,
\begin{equation}\label{eq:gaussian-l1-lower-tail}
 \Pr\!\left(\|\bfg\|_1<p\sqrt{2/\pi}-\sqrt{2pt}\right)\le e^{-t}.
\end{equation}
Taking $t=p/16$ and using $\sqrt{2/\pi}-1/\sqrt8>1/8$ proves the claim.
\end{proof}

\begin{lemma}
\label{lem:gaussian-spectrum}\label{lem:lowrank-gaussian-representation}\label{app:lowrank-independent-spectrum-proof}
Let $n,d\in\mathbb N$ and let $\bfX\in\mathbb R^{n\times d}$ have independent standard Gaussian
entries, and let $\bfA=\bfX^\top\bfX/n$.
Write $s_{\max}(\bfX)$ and $s_{\min}(\bfX)$ for the largest and smallest singular values.
For every $u\ge0$,
\begin{align}
\Pr\bigl(s_{\max}(\bfX)>\sqrt n+\sqrt d+u\bigr)
&\le e^{-u^2/2},\label{eq:gaussian-largest-singular}\\
\Pr\left(\lambda_{\max}(\bfA)>
\left(1+\sqrt{d/n}+u/\sqrt n\right)^2\right)
&\le e^{-u^2/2}.
\label{eq:gaussian-largest-eigenvalue}
\end{align}
If $n\ge d$, then for every $u\ge0$,
\begin{equation}\label{eq:gaussian-smallest-singular}
\Pr\bigl(s_{\min}(\bfX)<\sqrt n-\sqrt d-u\bigr)
\le e^{-u^2/2}.
\end{equation}
Consequently,
\begin{equation}\label{eq:gaussian-smallest-eigenvalue}
\Pr\left(\lambda_{\min}(\bfA)<
\bigl(\max\{1-\sqrt{d/n}-u/\sqrt n,0\}\bigr)^2\right)
\le e^{-u^2/2}.
\end{equation}
If $n<d$, the matrix $\bfA$ has rank $n$ almost surely. Its smallest
positive eigenvalue, denoted by $\lambda_{\min}(\bfA;\operatorname{range}(\bfA))$, satisfies, for every $u\ge0$,
\begin{equation}\label{eq:gaussian-smallest-positive-eigenvalue}
\Pr\left(\lambda_{\min}(\bfA;\operatorname{range}(\bfA))<
\bigl(\max\{\sqrt{d/n}-1-u/\sqrt n,0\}\bigr)^2\right)
\le e^{-u^2/2}.
\end{equation}
If $n\le d/16$, all $n$ positive eigenvalues belong to
$[d/(4n),9d/(4n)]$ with probability at least $1-2e^{-d/32}$.
\end{lemma}

\begin{proof}
The Gaussian expectation bounds and concentration in
\citet{vershynin2012introduction}
for the $1$-Lipschitz functions $s_{\max}$ and $-s_{\min}$ give
\cref{eq:gaussian-largest-singular,eq:gaussian-smallest-singular}.
Squaring and dividing by $n$ gives the eigenvalue bounds;
nonpositive lower thresholds give empty events.
If $n<d$, the first $n$-column minor is nonsingular almost surely.
Apply the lower bound to $\bfX^\top$, using
$\lambda_{\min}(\bfA;\operatorname{range}(\bfA))=s_{\min}(\bfX^\top)^2/n$.
For $n\le d/16$, applying the singular-value bounds to $\bfX^\top$
with deviation $\sqrt d/4$ gives, with probability at least $1-2e^{-d/32}$,
\[
 \sqrt d/2\le s_{\min}(\bfX^\top)
 \le s_{\max}(\bfX)\le3\sqrt d/2.
\]
Squaring and dividing by $n$ proves the final assertion.
\end{proof}

\begin{lemma}\label{lem:gaussian-restricted}
Let $n,d\in\mathbb N$ and let $\bfX\in\mathbb R^{n\times d}$ have independent standard Gaussian
entries and let $\bfA=\bfX^\top\bfX/n$.
Fix $\bfws\in\mathbb R^d$ before drawing $\bfX$.
With probability at least $1-e^{-d}$ over $\bfX$,
\begin{equation}\label{eq:gaussian-grid-curvature}
\lambda_{\min}(\bfA;\mathcal W-\bfws)
\ge\max\left\{\lambda_{\min}(\bfA),
e^{-1}\bigl(e(2M+1)\bigr)^{-2d/n}\right\}.
\end{equation}
For every fixed $R>0$, if $n\ge d/R$, this implies
\begin{equation}\label{eq:gaussian-mu-R}
\lambda_{\min}(\bfA;\mathcal W-\bfws)\ge\mu_R,
\qquad
\mu_R\defeq e^{-1}\bigl(e(2M+1)\bigr)^{-2R}>0,
\end{equation}
on the same event of probability at least $1-e^{-d}$.
\end{lemma}

\begin{proof}
We first obtain a lower bound on a deterministic finite set
$\mathcal Z\subset\mathbb R^d$, then take $\mathcal Z=\mathcal W-\bfws$.
Let $N\in\mathbb N$ satisfy $|\mathcal Z|\le N$ and fix $\zeta\in(0,1)$.
For fixed $\bfz\ne\bfzero$, put
$V=\|\bfX\bfz\|_2^2/\|\bfz\|_2^2\sim\chi_n^2$,
where $\chi_n^2$ denotes the chi-square distribution with $n$ degrees of freedom.
Since $\mathbb E[e^{-\theta V}]=(1+2\theta)^{-n/2}$,
Markov's inequality with $\theta=(u^{-1}-1)/2$ gives, for $0<u<1$,
\begin{equation}\label{eq:gaussian-chi-square-lower}
\Pr(V\le nu)
\le e^{\theta nu}(1+2\theta)^{-n/2}
=\exp\{-n(u-1-\log u)/2\}.
\end{equation}
For $u_0=e^{-1}(\zeta/N)^{2/n}$,
\[
u_0-1-\log u_0=u_0+\frac2n\log(N/\zeta)
\ge\frac2n\log(N/\zeta).
\]
For each $\bfz\ne\bfzero$,
$\Pr(\bfz^\top\bfA\bfz<u_0\|\bfz\|_2^2)\le\zeta/N$;
for $\bfz=\bfzero$, the inequality holds deterministically. A union bound
therefore gives, with probability at least $1-\zeta$,
\begin{equation}\label{eq:gaussian-finite-curvature}
\bfz^\top\bfA\bfz\ge
e^{-1}(\zeta/N)^{2/n}\|\bfz\|_2^2
\qquad\text{for every }\bfz\in\mathcal Z.
\end{equation}
Take $\mathcal Z=\mathcal W-\bfws$, $N=(2M+1)^d$, and $\zeta=e^{-d}$.
Combining with the deterministic Rayleigh lower bound
$\lambda_{\min}(\bfA)$ proves \cref{eq:gaussian-grid-curvature};
$d/n\le R$ then gives \cref{eq:gaussian-mu-R}.
\end{proof}

\subsubsection{Gaussian action on a fixed displacement}
\begin{lemma}\label{lem:gaussian-shell-wishart}
Let $\bfX\in\mathbb R^{n\times d}$ have independent standard Gaussian
entries, where $n,d\in\mathbb N$, and set $\bfA=\bfX^\top\bfX/n$.
Fix a deterministic nonzero $\bfz\in\mathbb R^d$ and set
\[
 \bfu=\bfz/\|\bfz\|_2,\qquad
 Z=\frac{\|\bfX\bfz\|_2^2}{n\|\bfz\|_2^2}.
\]
Then $nZ\sim\chi_n^2$, and there is a random vector $\bfg$, independent of
$Z$, such that
\[
 \bfA\bfz=Z\bfz+\|\bfz\|_2\sqrt{Z/n}\,\bfg,
 \qquad \bfg\sim\mathcal N(\bfzero,\bfI_d-\bfu\bfu^\top).
\]
\end{lemma}

\begin{proof}
Complete $\bfu$ to $[\bfu,\mathbf V]\in\mathcal O(d)$ and write
$\bfX[\bfu,\mathbf V]=[\mathbf a,\bfH]$; these entries are independent
standard Gaussians. Then
\[
 \bfA\bfz=\frac{\|\bfz\|_2}{n}
    \left(\bfu\|\mathbf a\|_2^2+\mathbf V\bfH^\top\mathbf a\right).
\]
Almost surely $\mathbf a\ne\bfzero$, and
$\bfH^\top\mathbf a/\|\mathbf a\|_2\mid\mathbf a\sim\mathcal N(\bfzero,\bfI_{d-1})$.
Thus
$Z=\|\mathbf a\|_2^2/n$ and
$\bfg=\mathbf V\bfH^\top\mathbf a/\|\mathbf a\|_2$ give the representation.
The conditional distribution of $\bfg$ does not depend on
$\mathbf a$, so $\bfg$ is independent of $\mathbf a$ and hence of $Z$.
Also, $\mathbf V\mathbf V^\top=\bfI_d-\bfu\bfu^\top$, which gives the
stated covariance.

\end{proof}

\subsubsection{Kernel avoidance and multiplicity of grid minimizers}
\begin{lemma}\label{lem:gaussian-unique}
Fix $\bfws\in\mathbb R^d$ and the grid $\mathcal W$ before sampling
either of the following Hessians:
\begin{enumerate}[label=(\roman*),leftmargin=*,nosep]
\item $\bfA=\bfX^\top\bfX/n$, where $n\in\mathbb N$ and $\bfX\in\mathbb R^{n\times d}$ has independent standard Gaussian entries;
\item $\bfA=\bfU\bfLambda\bfU^\top$, where $\bfU$ is Haar and
$\bfLambda\succeq\bfzero$ is deterministic and nonzero.
\end{enumerate}
Almost surely,
\begin{equation}\label{eq:random-grid-kernel}
 \ker(\bfA)\cap(\mathcal W-\mathcal W)=\{\bfzero\}.
\end{equation}
If $\bfws\in\mathcal W$, then $\mathcal M=\{\bfws\}$.
If $\mathbf V$ consists of the first $r$ columns of a single
$\bfU\sim\operatorname{Unif}(\mathcal O(d))$, where $1\le r\le d$,
then the kernel identity holds almost surely simultaneously for every
$\bfA=\mathbf V\mathbf D\mathbf V^\top$ with $\mathbf D\succ\bfzero$.
\end{lemma}
\begin{proof}
For each fixed nonzero $\bfz$, $\bfX\bfz$ is a nondegenerate Gaussian
vector, so $\Pr(\bfX\bfz=\bfzero)=0$. For Haar $\bfU$, $\bfU^\top\bfz$
is uniform on the sphere of radius $\|\bfz\|_2$; its projection onto
any fixed nonzero eigenspace vanishes with probability zero.
A finite union over $(\mathcal W-\mathcal W)\setminus\{\bfzero\}$ proves
\cref{eq:random-grid-kernel}. The same event works for every
$\mathbf D\succ\bfzero$, since
$\ker(\mathbf V\mathbf D\mathbf V^\top)=\ker(\mathbf V^\top)$.
For on-grid $\bfws$, $f(\bfw)=0$ if and only if
$\bfw-\bfws\in\ker(\bfA)$, proving uniqueness.
\end{proof}

\begin{lemma}\label{lem:offgrid-minimizers}
Under the Haar model in \cref{lem:gaussian-unique}, suppose that
$\bfLambda$ is not a multiple of $\bfI_d$. Almost surely,
$|\mathcal M|\le2$, and distinct grid points with
$f(\bfw)=f(\bfv)$ satisfy $\bfw+\bfv=2\bfws$.
Consequently, $2\bfws\notin\Delta\mathbb Z^d$ implies almost-sure uniqueness.
\end{lemma}
\begin{proof}
We show that two fixed grid points can have the same objective value
with positive probability only if their midpoint is $\bfws$.
For distinct fixed grid points $\bfw,\bfv$, put
$\bfu=\bfw-\bfws$, $\bfz=\bfv-\bfws$, and
$\bfB=\bfu\bfu^\top-\bfz\bfz^\top$.
The equality $f(\bfw)=f(\bfv)$ is equivalent to $\operatorname{tr}(\bfA\bfB)=0$.

Suppose $\bfB\ne\bfzero$. The function
$\bfU\mapsto\operatorname{tr}(\bfU\bfLambda\bfU^\top\bfB)$ is real analytic
on $\mathcal O(d)$. Write $b_1,\ldots,b_d$ and $\lambda_1,\ldots,\lambda_d$
for the eigenvalues of $\bfB$ and $\bfLambda$, respectively.
If the function vanished identically, they would satisfy
\[
 \sum_{i=1}^d b_i\lambda_{\pi(i)}=0
 \qquad\text{for every permutation }\pi\text{ of }[d].
\]
Indeed, one can choose $\bfU$ to align the eigenvectors of $\bfLambda$
with those of $\bfB$ in any prescribed order.
Choose $p,q$ with $\lambda_p\ne\lambda_q$. For arbitrary distinct $i,j$,
choose a permutation assigning $\lambda_p,\lambda_q$ to these two
positions, and then interchange the assignments. Subtracting the two
identities gives
\[
 (b_i-b_j)(\lambda_p-\lambda_q)=0.
\]
Hence every $b_i$ equals $b_1$. Since
$\operatorname{tr}(\bfLambda)>0$, the identity
$0=b_1\operatorname{tr}(\bfLambda)$ implies $b_1=0$ and then
$\bfB=\bfzero$, a contradiction.

Right multiplication by the reflection across the hyperplane orthogonal
to an eigenvector of $\bfLambda$ exchanges the two connected components
of $\mathcal O(d)$ without changing $\bfU\bfLambda\bfU^\top$.
Thus the function is not identically zero on either component.
On a connected real analytic manifold, the zero set of a real analytic
function that is not identically zero has measure zero with respect
to smooth volume. Haar measure on each component of $\mathcal O(d)$
is proportional to its Riemannian volume. Therefore
$\Pr(f(\bfw)=f(\bfv))=0$ if $\bfB\ne\bfzero$.

If $\bfB=\bfzero$, distinctness gives $\bfz=-\bfu$, hence $\bfw+\bfv=2\bfws$.
A finite union over pairs of grid points therefore shows that, almost surely,
$f(\bfw)=f(\bfv)$ with $\bfw\ne\bfv$ implies
$\bfv=2\bfws-\bfw$, so $|\mathcal M|\le2$.
If $2\bfws\notin\Delta\mathbb Z^d$, this equality is impossible for grid points.
\end{proof}

\subsection{Projection reduction for small-ball events}
\begin{lemma}\label{lem:projected-small-ball-reduction}
Let $1\le p\le N$ be integers, let $\operatorname{vol}_p$ denote
$p$-dimensional Lebesgue volume, and fix deterministic
$\mathbf P\in\mathbb R^{p\times N}$, $\mathbf a\in\mathbb R^N$, and
$\eta_0,D>0$ with
$\mathbf P\mathbf P^\top=\bfI_p$ and
$\mathbf P\mathbf a=\bfzero$.
Let $\mathcal K\subset\mathbb R^N$ be a deterministic nonempty compact convex
set with $\mathcal K=-\mathcal K$. Suppose that $\bfy\in\mathbb R^N$ is a random
vector and that $\mathbf P\bfy$ has a density with respect to
$p$-dimensional Lebesgue measure bounded by $D$ almost everywhere.
Then
\[
 \{\exists\eta\ge\eta_0:\mathbf a-\eta\bfy\in \mathcal K\}
 \subseteq\{\mathbf P\bfy\in\eta_0^{-1}\mathbf P \mathcal K\},
\]
and
\begin{equation}\label{eq:projected-small-ball-reduction}
 \Pr\!\left(\exists\eta\ge\eta_0:
       \mathbf a-\eta\bfy\in \mathcal K\right)
 \le D\eta_0^{-p}\operatorname{vol}_p(\mathbf P \mathcal K).
\end{equation}
\end{lemma}

\begin{proof}
If $\mathbf a-\eta\bfy\in \mathcal K$ for some $\eta\ge\eta_0$, then
$\mathbf P\mathbf a=\bfzero$ gives
$-\eta\mathbf P\bfy\in\mathbf P \mathcal K$.
Since $\mathcal K=-\mathcal K$, also $\eta\mathbf P\bfy\in\mathbf P \mathcal K$.
The set $\mathbf P \mathcal K$ is convex and contains $\bfzero$, so
\[
 \eta_0\mathbf P\bfy
 =\frac{\eta_0}{\eta}(\eta\mathbf P\bfy)
 \in\mathbf P \mathcal K.
\]
This proves the event inclusion simultaneously for every
$\eta\ge\eta_0$. The containing set has volume
$\eta_0^{-p}\operatorname{vol}_p(\mathbf P \mathcal K)$.
Integrating the density of $\mathbf P\bfy$, which is bounded by
$D$, proves
\cref{eq:projected-small-ball-reduction}.
\end{proof}
\section{Exponential hitting times for on-grid targets}\label{app:exponential}\label{app:main-proofs}

\subsection{Haar eigenbases}\label{app:haar-matrix-tools}\label{app:haar-baseline}
\label{app:haar-shared-setup}
Fix $0\le a<b$ and $v>0$.
Let $\bfLambda=\operatorname{diag}(\lambda_1,\ldots,\lambda_d)$ be
deterministic, with $\lambda_i\in[a,b]$ and
$d^{-1}\sum_i(\lambda_i-\bar\lambda)^2\ge v^2$, where
$\bar\lambda=d^{-1}\operatorname{tr}(\bfLambda)$.
Let $\bfU$ be Haar on $\mathcal O(d)$, and set
$\bfA=\bfU\bfLambda\bfU^\top$.
The positive variance ensures $\lambda_{\max}(\bfA)>0$.
For statements involving a grid target, fix
$\bfws\in\mathcal W^\circ$ independently of $\bfU$.
We first bound $\|\bfK\bfz\|_1$ for a fixed vector, then obtain a
uniform bound over vectors with small support, and finally use that
bound to control the conditional Hamming-distance expectation.
The following constants are used throughout this subsection:
\begin{equation}\label{eq:haar-direction-constants}
 q\defeq\frac1{256}\min\left\{1,\left(\frac{v}{b-a}\right)^4\right\},
 \qquad u\defeq\frac{Sv}{128b},
\end{equation}
\begin{equation}\label{eq:haar-matrix-constants}
 \delta\defeq\frac{q^2}{16e(1+4/u)},
 \qquad \theta\defeq\min\{\delta/2,u^2/9\}.
\end{equation}

For a fixed nonzero vector $\bfz$, we first determine the conditional
distribution of the component of $\bfA\bfz$ orthogonal to $\bfz$.
This determines $(\bfK\bfz)_i$ at coordinates with $z_i=0$.
\begin{lemma}\label{lem:haar-transverse-decomposition}
Let $d\ge2$, let $\bfLambda\in\mathbb R^{d\times d}$ be deterministic and
diagonal, and let $\bfA=\bfU\bfLambda\bfU^\top$ with
$\bfU\sim\operatorname{Unif}(\mathcal O(d))$.
For a deterministic unit vector $\bfe$, set
\[
 \bfq=\bfU^\top\bfe,\qquad
 r_\perp=\|(\bfI_d-\bfe\bfe^\top)\bfA\bfe\|_2.
\]
Then
\[
 r_\perp^2=\bfq^\top\bfLambda^2\bfq-(\bfq^\top\bfLambda\bfq)^2.
\]
Conditional on $\bfq$ with $r_\perp>0$,
\begin{equation}\label{eq:haar-transverse-decomposition}
 \begin{gathered}
 \bfA\bfe=(\bfq^\top\bfLambda\bfq)\bfe+r_\perp\boldsymbol\xi,
 \\
 \boldsymbol\xi\sim\operatorname{Unif}
 \{\bfx\in\bfe^\perp:\|\bfx\|_2=1\}.
 \end{gathered}
\end{equation}
\end{lemma}
\begin{proof}
Since $\bfU\bfq=\bfe$ and $\bfe^\top\bfA\bfe=\bfq^\top\bfLambda\bfq$,
\[
 (\bfI_d-\bfe\bfe^\top)\bfA\bfe
 =\bfU\bigl(\bfLambda\bfq-(\bfq^\top\bfLambda\bfq)\bfq\bigr).
\]
Taking squared norms proves the formula for $r_\perp$.
For every fixed $\mathbf R\in\mathcal O(d)$ with $\mathbf R\bfe=\bfe$,
$\mathbf R\bfU$ has the same law as $\bfU$ and
$(\mathbf R\bfU)^\top\bfe=\bfq$.
Replacing $\bfU$ by $\mathbf R\bfU$ therefore preserves the conditioning
on $\bfq$ and rotates the displayed vector by $\mathbf R$.
Its conditional law is invariant under all orthogonal transformations
of $\bfe^\perp$. Since its length is $r_\perp$, its normalized direction
has the asserted uniform distribution whenever $r_\perp>0$.
\end{proof}
On $\{r_\perp>0\}$, for $\bfe=\bfz/\|\bfz\|_2$ and any coordinate with $z_i=0$,
\cref{eq:haar-transverse-decomposition} gives
\[
 (\bfK\bfz)_i=-\eta(\bfA\bfz)_i
 =-\eta\|\bfz\|_2r_\perp\xi_i.
\]
We next bound $r_\perp$ and $\sum_{i:z_i=0}|\xi_i|$ from below.

\subsubsection{An \texorpdfstring{$\ell_1$}{l1} lower bound for a fixed vector}
\label{app:haar-direction-proof}
\begin{lemma}
\label{lem:haar-fixed-direction}
Under the assumptions of \cref{app:haar-shared-setup}, every deterministic
nonzero $\bfz\in\mathbb R^d$ with $\|\bfz\|_0\le d/2$ satisfies
\begin{equation}\label{eq:haar-fixed-direction}
 \Pr\!\left(\|\bfK\bfz\|_1<2u\sqrt d\,\|\bfz\|_2\right)
 \le9e^{-q d}.
\end{equation}
\end{lemma}

\begin{proof}
The eigenvalue variance gives $r_\perp\ge v/2$ with probability at
least $1-6e^{-qd}$. Conditional on $\bfq$, the uniform direction in
\cref{lem:haar-transverse-decomposition} satisfies
$\sum_{i:z_i=0}|\xi_i|\ge\sqrt d/32$ with probability at least
$1-3e^{-d/32}$. We prove these two bounds below.
For independent standard Gaussians $g_i$ and real $t_i$, not all zero,
\citet{bechar2009} gives
\begin{equation}\label{eq:haar-quadratic-tail}
 \Pr\!\left(\left|\sum_i t_i(g_i^2-1)\right|\ge x\right)
 \le2\exp\!\left[-\frac1{16}
 \min\left\{\frac{x^2}{\sum_i t_i^2},\frac{x}{\max_i|t_i|}\right\}\right]
 \quad(x>0),
\end{equation}
since $s=\frac1{16}\min\{x^2/\sum_i t_i^2,x/\max_i|t_i|\}$ satisfies
$2\sqrt{s\sum_i t_i^2}+2s\max_i|t_i|\le5x/8<x$.
If all coefficients vanish, the deviation is zero.

Set $\bfe=\bfz/\|\bfz\|_2$, $\bfq=\bfU^\top\bfe$,
$\bfB=\bfLambda-\bar\lambda\bfI_d$, $\ell=b-a$, and
$\sigma^2=d^{-1}\operatorname{tr}(\bfB^2)\ge v^2$.
Represent $\bfq=\bfg/\|\bfg\|_2$ with
$\bfg\sim\mathcal N(\bfzero,\bfI_d)$, and define
\begin{equation}\label{eq:haar-radius-event}
 \mathcal E\defeq\left\{
 \frac d2\le\|\bfg\|_2^2\le\frac{3d}{2},\quad
 |\bfg^\top\bfB\bfg|\le\frac{dv}{4},\quad
 \bfg^\top\bfB^2\bfg\ge\frac{3d\sigma^2}{4}\right\}.
\end{equation}
Apply \cref{eq:haar-quadratic-tail} to coefficients $1$, $B_{ii}$,
and $B_{ii}^2$. The respective exponents are at least
\[
 \frac d{64},\qquad
 d\min\left\{\frac{v^2}{256\ell^2},\frac v{64\ell}\right\},\qquad
 d\min\left\{\frac{v^4}{256\ell^4},\frac{v^2}{64\ell^2}\right\},
\]
each at least $qd$. Hence $\Pr(\mathcal E^c)\le6e^{-qd}$.
On $\mathcal E$,
\begin{align}
 r_\perp^2&=\bfq^\top\bfLambda^2\bfq-(\bfq^\top\bfLambda\bfq)^2\notag\\
 &=\bfq^\top\bfB^2\bfq-(\bfq^\top\bfB\bfq)^2
 \ge\sigma^2/2-v^2/4\ge v^2/4.
 \label{eq:haar-transverse-radius}
\end{align}
On $\mathcal E$, \cref{lem:haar-transverse-decomposition} applies with $r_\perp\ge v/2$.

Let $s=d-\|\bfz\|_0\ge d/2$.
For an independent standard Gaussian $\mathbf g'$, represent
$\boldsymbol\xi=(\bfI_d-\bfe\bfe^\top)\mathbf g'/
\|(\bfI_d-\bfe\bfe^\top)\mathbf g'\|_2$.
The denominator is positive almost surely since $d\ge2$. Define
\[
 \mathcal E_1\defeq\left\{
 \sum_{i:z_i=0}|g'_i|\ge s/8,\quad
 \|\mathbf g'\|_2\le2\sqrt d\right\}.
\]
Since $\mathbf g'$ is independent of $\bfq$, the coordinates indexed
by $\{i:z_i=0\}$ remain independent standard Gaussians conditional on
$\bfq$. Apply \cref{lem:gaussian-l1-lower-tail} to this conditional law.
Together with \cref{eq:haar-quadratic-tail}, it gives
$\Pr(\mathcal E_1^c\mid\bfq)\le e^{-d/32}+2e^{-3d/16}\le3e^{-d/32}$.
If $z_i=0$, then $e_i=0$, so
$[(\bfI_d-\bfe\bfe^\top)\mathbf g']_i=g'_i$.
Thus projection preserves the numerator at these coordinates and cannot
increase the denominator. On $\mathcal E_1$, this gives
\begin{equation}\label{eq:haar-offsupport-mass}
 \sum_{i:z_i=0}|\xi_i|
 \ge\frac{s/8}{2\sqrt d}\ge\frac{\sqrt d}{32}.
\end{equation}
For $i$ with $z_i=0$, $(\bfK\bfz)_i=-\eta(\bfA\bfz)_i$.
Combining the last three displays and $\eta\ge S/b$ gives
\[
 \|\bfK\bfz\|_1
 \ge\frac Sb\|\bfz\|_2r_\perp\sum_{i:z_i=0}|\xi_i|
 \ge\frac{Sv}{64b}\sqrt d\,\|\bfz\|_2=2u\sqrt d\,\|\bfz\|_2.
\]
The failure probability is at most
$6e^{-qd}+3e^{-d/32}\le9e^{-qd}$.
\end{proof}

\subsubsection{A uniform \texorpdfstring{$\ell_1$}{l1} lower bound under \texorpdfstring{$\|\bfz\|_0\le\delta d$}{a support-size bound}}
\label{app:haar-spreading-proof}
\label{app:haar-sparse-proof}
The preceding lemma treats each fixed vector. The next lemma gives
one event on which the lower bound holds for every vector with at most
$\delta d$ nonzero coordinates, as required by
\cref{prop:spreading-drift}.
\begin{lemma}\label{lem:haar-real-sparse-spreading}\label{lem:haar-uniform-spreading}
Under the assumptions of \cref{app:haar-shared-setup}, if $d\ge\max\{2/\delta,4\log9/q\}$, then, with probability at least
$1-e^{-qd/2}$ over $\bfU$,
\begin{equation}\label{eq:haar-uniform-spreading}
 \|\bfK\bfz\|_1\ge u\sqrt d\,\|\bfz\|_2
 \quad\text{for every }\bfz\in\mathbb R^d
 \text{ with }1\le\|\bfz\|_0\le\delta d.
\end{equation}
\end{lemma}

\begin{proof}
We apply \cref{lem:haar-fixed-direction} to finite nets in all relevant
coordinate subspaces. A union bound gives failure probability at most
$9e^{-3qd/4}\le e^{-qd/2}$, and $\|\bfK\|_2\le S$ extends the estimate
from the nets to every vector with the prescribed support size.
Put $r=\lfloor\delta d\rfloor$, $N=1+4/u$,
and $p=r/d\le\delta<1/2$.
For each $\mathcal I\subseteq[d]$ with $1\le|\mathcal I|\le r$, choose a
maximal deterministic subset $\mathcal N_{\mathcal I}$ of the unit sphere
in that coordinate subspace such that distinct points have Euclidean
distance greater than $u/2$. Maximality means that every unit vector
supported on $\mathcal I$ lies within distance $u/2$ of a point of
$\mathcal N_{\mathcal I}$; this is the defining property of a $u/2$-net.
The open balls of radius $u/4$ centered at its points are disjoint and
lie in the ball of radius $1+u/4$ in the same subspace. Comparing their
$|\mathcal I|$-dimensional volumes gives
\[
 |\mathcal N_{\mathcal I}|(u/4)^{|\mathcal I|}
 \le(1+u/4)^{|\mathcal I|},\qquad
 |\mathcal N_{\mathcal I}|\le(1+4/u)^{|\mathcal I|}=N^{|\mathcal I|}.
\]
Define
\[
 \mathcal E\defeq
 \bigcap_{1\le|\mathcal I|\le r}\ \bigcap_{\bfz_0\in\mathcal N_{\mathcal I}}
 \{\|\bfK\bfz_0\|_1\ge2u\sqrt d\}.
\]
Since $p\le1/2$, each term with $j\le r$ satisfies
$p^j(1-p)^{d-j}\ge p^r(1-p)^{d-r}$. Therefore the binomial identity gives
\[
 1=\sum_{j=0}^d\binom dj p^j(1-p)^{d-j}
 \ge p^r(1-p)^{d-r}\sum_{j=0}^r\binom dj,
\]
and hence
\begin{equation}\label{eq:sparse-support-count}
 \sum_{j=0}^r\binom dj\le e^{d[-p\log p-(1-p)\log(1-p)]}.
\end{equation}
Since $-p\log p-(1-p)\log(1-p)\le p\log(e/p)$ and $\log x\le\sqrt x$,
\[
 -p\log p-(1-p)\log(1-p)+p\log N
 \le\delta\log(eN/\delta)
 \le\sqrt{eN\delta}=q/4.
\]
Thus \cref{lem:haar-fixed-direction} and a union bound give
$\Pr(\mathcal E^c)\le9e^{-3qd/4}
\le e^{-qd/2}$ by the dimension hypothesis.
To extend this estimate beyond the nets, note that both $\bfA$ and
$\operatorname{diag}(\bfA)$ lie between $\bfzero$ and
$\lambda_{\max}(\bfA)\bfI_d$ in the positive semidefinite order.
Their difference therefore has spectral norm at most
$\lambda_{\max}(\bfA)$, which gives
$\|\bfK\|_2=\eta\|\operatorname{diag}(\bfA)-\bfA\|_2\le S$.
On $\mathcal E$, choose $\bfz_0\in\mathcal N_{\mathcal I}$ within distance $u/2$
of any unit vector $\bfz$ supported on $\mathcal I$. Then
\[
 \|\bfK\bfz\|_1
 \ge2u\sqrt d-\sqrt d\|\bfK\|_2\|\bfz-\bfz_0\|_2
 \ge u\sqrt d.
\]
Homogeneity gives $\|\bfK\bfz\|_1\ge u\sqrt d\,\|\bfz\|_2$
for $1\le\|\bfz\|_0\le\delta d$.
\end{proof}

\subsubsection{Proof of \texorpdfstring{\cref{thm:rotation-separation}}{Theorem \getrefnumber{thm:rotation-separation}}}
\label{app:haar-proof}
\label{app:haar-constants}
\label{app:haar-theorem-proof}
Recall the constants used in the uniform Haar estimate:
\[
\begin{gathered}
 q=\frac1{256}\min\left\{1,\left(\frac{v}{b-a}\right)^4\right\},
 \qquad u=\frac{Sv}{128b},\\
 \delta=\frac{q^2}{16e(1+4/u)},
 \qquad \theta=\min\{\delta/2,u^2/9\}.
\end{gathered}
\]
The theorem holds with
\begin{equation}\label{eq:haar-basic-constants}
\begin{gathered}
\rho\defeq
\frac{1-S^2}{288M^2}\min\{u^2,\delta/2\},
\qquad
c\defeq
\min\{q/8,\sqrt\rho/32\},\\
d_0\defeq
\left\lceil\max\left\{
e^8,\frac4\theta,\frac1\rho,
\left(\frac{\log2}{c}\right)^2
\right\}\right\rceil.
\end{gathered}
\end{equation}
For fixed $S,a,b,v$, these constants satisfy
$\rho^{-1},c^{-2},d_0=O(M^2)$.

{\bf {Remark}.} Part~(\ref{cond:logM-haar}) of \cref{prop:logM-refinement}
gives alternative admissible choices of the theorem constants
satisfying $\rho^{-1},c^{-2},d_0=O(\log(8M))$.
The proof in \cref{app:haar-refined-constants} combines the
sparse-displacement estimate with a lattice bound for the remaining
displacements to establish the conditional-mean conclusion of
\cref{prop:spreading-drift} at a larger threshold, then applies
\cref{lem:amplification-trajectory}.

\begin{proof}[Proof of \cref{thm:rotation-separation}]
As in the proof sketch, we combine \cref{prop:spreading-drift} with
\cref{lem:amplification-trajectory} to prove the Hamming-distance
recurrence. Specifically,
\cref{lem:haar-real-sparse-spreading} verifies the spreading assumption of
\cref{prop:spreading-drift} with $m=u\sqrt d$ and
$r=\lfloor\delta d\rfloor$. The resulting bound
$\hb(\bfw)\ge4\sqrt{k\min\{h(\bfw),k\}}$ allows us to apply
\cref{lem:amplification-trajectory} over the full time interval.
We now verify the threshold and probability bounds for $k=\rho d$.
Fix $d\ge d_0$, so $k\ge1$.
Put $r=\lfloor\delta d\rfloor\ge\delta d/2\ge1$.
Define
\[
\mathcal E_0\defeq
\left\{\|\bfK\bfz\|_1\ge u\sqrt d\|\bfz\|_2
\text{ for all }\bfz\in\mathbb R^d,
\ 1\le\|\bfz\|_0\le r\right\}.
\]
The dimension choice satisfies
\[
\frac4\theta\ge\frac2{\delta},\qquad
\frac4\theta\ge\frac{128e}{q^2}
\ge\frac{4\log9}{q}.
\]
Thus \cref{lem:haar-real-sparse-spreading} gives
$\Pr(\mathcal E_0^c)\le e^{-qd/2}$.
On $\mathcal E_0$, the bound holds in particular for the grid differences
in \cref{prop:spreading-drift}, with $m=u\sqrt d$ and the displayed $r$.
The threshold supplied by that proposition is at least $k$, because
\[
\frac{1-S^2}{144M^2}\min\{u^2d,r\}
\ge\frac{1-S^2}{144M^2}
\min\{u^2,\delta/2\}d
=2k.
\]
For each fixed $h\ge0$, the function $x\mapsto x\min\{h,x\}$ is
nondecreasing. We may therefore reduce the threshold in
\cref{prop:spreading-drift} to $k$, obtaining
\[
\hb(\bfw)\ge4\sqrt{k\min\{h(\bfw),k\}}
\qquad(\bfw\in\mathcal W\setminus\{\bfws\}).
\]
Define
\[
\mathcal E_k\defeq
\bigcap_{\substack{t\in\mathbb Z_{\ge0}\\t<e^k}}
\left\{\hh{t+1}\ge\min\{k,2\sqrt{k\hh t}\}\right\}.
\]
Since $a>0$, the target is the unique minimizer and
$h(\bfw)=\|\bfw-\bfws\|_0$. Conditional on $\bfU$, we may thus apply
\cref{lem:amplification-trajectory} on $\mathcal E_0$. The lemma gives
$\Pr(\mathcal E_k^c\mid\bfU)\le e^{-\sqrt k/16}$ on
$\mathcal E_0$. On $\mathcal E_k$, positivity of the distances gives
$\tau_{\mathcal M}>e^k$.
Finally, $\bfA\succeq a\bfI_d$ gives, for every $\bfw\in\mathcal W$,
\[
f(\bfw)=\tfrac12(\bfw-\bfws)^\top\bfA(\bfw-\bfws)
\ge\tfrac a2\|\bfw-\bfws\|_2^2
\ge\tfrac a2\Delta^2h(\bfw).
\]
Consequently,
\[
\Pr(\mathcal E_k^c)\le e^{-qd/2}+e^{-\sqrt k/16}
\le2e^{-2c\sqrt d}
\le e^{-c\sqrt d},
\]
where $\sqrt d\ge\log2/c$.
\end{proof}

\subsection{Universal exponential upper bound}\label{app:rounded-path-tools}
\subsubsection{Hitting-time bounds for rounded contractions}
\label{app:exponential-upper-scalar-proof}
\label{app:exponential-upper-tail-proof}
\begin{proposition}\label{lem:rounded-path-hitting}
\label{lem:ongrid-universal-exp-upper}\label{thm:ongrid-universal-exp-upper}
Let $\bfws\in\mathcal W$ and consider SR-GD with any fixed step size
$\eta>0$. Suppose that, for some $\gamma\in(0,1)$,
\begin{equation}\label{eq:rounded-path-contraction}
 \|\bfJ\|_2\le\gamma.
\end{equation}
Then $\mathcal M=\{\bfws\}$ and, for every initializer,
integer $j\ge0$, and $\zeta\in(0,1)$,
\[
\begin{gathered}
 \Pr(\tau_{\mathcal M}>jB_2\mid\bfA,\wt0)\le(1-p_d)^j,
 \qquad \mathbb E[\tau_{\mathcal M}\mid\bfA,\wt0]\le B_2/p_d,\\
 \Pr\!\left(\tau_{\mathcal M}\le
 B_2\left\lceil p_d^{-1}\log(1/\zeta)\right\rceil
 \,\middle|\,\bfA,\wt0\right)\ge1-\zeta,
\end{gathered}
\]
where
\begin{equation}\label{eq:rounded-path-constants}
\begin{gathered}
 \varepsilon\defeq(1-\gamma)/2,\qquad
 q\defeq(1+\varepsilon)\gamma,\qquad
 C_\varepsilon\defeq\max\{2,2\log(2/\varepsilon)\},\\
 B_2\defeq\left\lceil
 \frac{\log(2M\sqrt d)}{\log(1/q)}\right\rceil+1,
 \qquad p_d\defeq\exp\!\left(-\frac{2MC_\varepsilon\gamma}{1-q}d\right).
\end{gathered}
\end{equation}
\end{proposition}

\begin{proof}
The norm bound excludes a zero eigenvalue of $\bfA$, so $\bfA\succ\bfzero$
and $\mathcal M=\{\bfws\}$. We construct a sequence of possible SR-GD
transitions that reaches $\bfws$ within $B_2$ steps with probability at
least $p_d$, uniformly over the starting grid point. The construction
requires a scalar rounding outcome whose distance and probability
can both be bounded.

For $u\in\mathbb R$, $g\in\mathcal G$, and
$x=|\Pi(u)-g|/\Delta$, there is a rounding outcome $r$ satisfying
\begin{equation}\label{eq:favorable-scalar-rounding}
 \frac{|r-g|}{\Delta}\le(1+\varepsilon)x,
 \qquad \Pr(\sr(u)=r)\ge e^{-C_\varepsilon x}.
\end{equation}
If $x$ is an integer, $\Pi(u)$ is a grid point, so take $r=\Pi(u)$.
Otherwise the two rounding outcomes have distances
$\lfloor x\rfloor\Delta$ and $\lceil x\rceil\Delta$ from $g$, with
probabilities $\lceil x\rceil-x$ and $x-\lfloor x\rfloor$.
For $0<x<1/2$, choose the nearer outcome. Its probability satisfies
$1-x\ge e^{-2x}\ge e^{-C_\varepsilon x}$.
For $x\ge1/2$ and $\lceil x\rceil\le(1+\varepsilon)x$, both outcomes
satisfy the distance bound, so choose the one with probability at least
$1/2\ge e^{-C_\varepsilon x}$.
In the remaining case, the nearer outcome satisfies
\[
 \Pr(\sr(u)=r)=\lceil x\rceil-x
 >\varepsilon x\ge\varepsilon/2
 \ge e^{-C_\varepsilon/2}\ge e^{-C_\varepsilon x}.
\]
This proves \cref{eq:favorable-scalar-rounding} in every case.

Apply this scalar choice to each coordinate of the update from
$\bfw\ne\bfws$, with $g=w_i^\star$, and denote the resulting grid
point by $\mathbf r(\bfw)$.
Projection fixes $\bfws$, so
\[
 \|\Pi(\bfws+\bfJ(\bfw-\bfws))-\bfws\|_2
 \le\|\bfJ(\bfw-\bfws)\|_2\le\gamma\|\bfw-\bfws\|_2.
\]
Consequently, the selected outcome satisfies
$\|\mathbf r(\bfw)-\bfws\|_2\le q\|\bfw-\bfws\|_2$.
Independent coordinatewise rounding and
$\|\bfx\|_1\le\sqrt d\|\bfx\|_2$ also give
\begin{equation}\label{eq:upper-selected-transition}
 \begin{aligned}
 &\Pr(\wt1=\mathbf r(\bfw)\mid\bfA,\wt0=\bfw)\\
 &\quad\ge\exp\!\left(-\frac{C_\varepsilon}{\Delta}
 \|\Pi(\bfws+\bfJ(\bfw-\bfws))-\bfws\|_1\right)\\
 &\quad\ge\exp\!\left(-C_\varepsilon\gamma\sqrt d
                   \frac{\|\bfw-\bfws\|_2}{\Delta}\right).
 \end{aligned}
\end{equation}

Starting from any $\bfw\ne\bfws$, repeat this selection until the first
visit to $\bfws$. After $j$ transitions, the distance is at most
$q^j\|\bfw-\bfws\|_2\le2M\Delta\sqrt d\,q^j$.
Since $2M\sqrt d\,q^{B_2}<1$ and distinct grid points have distance
at least $\Delta$, the selected transitions reach $\bfws$ within $B_2$
steps. Their probability is the product of the transition probabilities.
By \cref{eq:upper-selected-transition}, it is at least
\[
 \exp\!\left(-C_\varepsilon\gamma\sqrt d
             \sum_{j=0}^{\infty}2M\sqrt d\,q^j\right)
 =\exp\!\left(-\frac{2MC_\varepsilon\gamma}{1-q}d\right)=p_d.
\]
Thus the probability of reaching $\bfws$ within the next $B_2$ steps
is at least $p_d$ from every grid point outside $\mathcal M$.
Applying \cref{lem:selected-path-hitting} with $B=B_2$ and $p=p_d$
proves the stated bounds by conditioning at successive multiples of $B_2$.
\end{proof}

\subsubsection{Proof of \texorpdfstring{\cref{thm:ongrid-universal-exp-upper-main}}{Theorem \getrefnumber{thm:ongrid-universal-exp-upper-main}}}
\label{app:exponential-upper}
\label{app:exponential-upper-constants}
\label{app:exponential-upper-theorem-proof}
For the condition-number bound $K\ge1$, define
\begin{equation}\label{eq:universal-upper-contraction-constants}
\gamma\defeq1-\frac SK,
\qquad
\varepsilon\defeq\frac{1-\gamma}{2},
\qquad
q\defeq(1+\varepsilon)\gamma,
\qquad
C_\varepsilon\defeq\max\{2,2\log(2/\varepsilon)\}.
\end{equation}
Then $0<q<1$.  Set
\begin{equation}\label{eq:universal-upper-block-constants}
C\defeq
\frac{2M C_\varepsilon\gamma}{1-q},
\qquad
B\defeq\frac{\log(2M)+1/2}{\log(1/q)}+2.
\end{equation}
An explicit choice in \cref{thm:ongrid-universal-exp-upper-main} is
\begin{equation}\label{eq:universal-upper-theorem-constant}
\beta\defeq C+2+\log(2B).
\end{equation}
\begin{proof}[Proof of \cref{thm:ongrid-universal-exp-upper-main}]
We apply \cref{lem:rounded-path-hitting} with $\gamma=1-S/K$ and
show that its hitting-time bound is at most $e^{\beta d}$ when the
failure probability is $e^{-d}$.
The spectral theorem and $\kappa(\bfA)\le K$ give
\begin{equation}\label{eq:upper-clipped-contraction}
 \|\bfJ\|_2
 =1-\eta\lambda_{\min}(\bfA)
 =1-\frac{S}{\kappa(\bfA)}\le1-\frac SK=\gamma.
\end{equation}
Since $\bfws\in\mathcal W$, \cref{lem:rounded-path-hitting} applies
to the stated SR-GD iteration with this $\gamma$.
The resulting block length and lower bound on the probability of
reaching $\bfws$ within that block are
\[
 b_d=B_2=\left\lceil\frac{\log(2M\sqrt d)}{\log(1/q)}\right\rceil+1,
 \qquad p_d=e^{-Cd}.
\]
Since $(1-p_d)^j\le e^{-jp_d}$, the block bound gives
$\Pr(\tau_{\mathcal M}>H_d\mid\bfA,\wt0)\le e^{-d}$ for
\[
H_d\defeq b_d\lceil d\,p_d^{-1}\rceil.
\]
For $d\ge1$,
\[
b_d\le\frac{\log(2M)+(\log d)/2}{\log(1/q)}+2
\le Bd.
\]
Since $d\,p_d^{-1}\ge1$, $\lceil d\,p_d^{-1}\rceil\le2d\,p_d^{-1}$.
Therefore,
\begin{equation}\label{eq:universal-upper-exponential-horizon}
H_d
\le2Bd^2e^{Cd}
\le\exp\!\left[\bigl(C+2+\log(2B)\bigr)d\right]
=e^{\beta d},
\end{equation}
since $\log d\le d$ and $2B>1$.
Thus
$\Pr(\tau_{\mathcal M}>e^{\beta d}\mid\bfA,\wt0)\le e^{-d}$.
\end{proof}

\subsection{Proof of \texorpdfstring{\cref{prop:spreading-drift}}{Proposition \getrefnumber{prop:spreading-drift}}}
\label{app:spreading-proposition-proof}
Take
\begin{equation}\label{eq:spreading-explicit-constant}
 \rho\defeq\frac{1-S^2}{144M^2}.
\end{equation}
\begin{proof}
By hypothesis, $\bfws\in\mathcal W^\circ$ and
\[
 \|\bfK\bfz\|_1\ge m\|\bfz\|_2
 \quad\text{for every }\bfz\in\mathcal W-\bfws
 \text{ with }1\le\|\bfz\|_0\le r.
\]
This is the assumption of \cref{lem:rounded-map-spreading}.
Its constant $\beta=(1-S^2)/(4M^2)$ satisfies
\[
 k=\rho\min\{m^2,r\}
 =\frac{\beta}{36}\min\{m^2,r\}\ge1.
\]
Consequently, part~(ii) of that lemma applies with exactly this $k$ and gives
\[
 \hb(\bfw)\ge4\sqrt{k\min\{\|\bfw-\bfws\|_0,k\}}
 \qquad(\bfw\in\mathcal W\setminus\{\bfws\}),
\]
which is the desired conclusion.
\end{proof}

\subsection{Gaussian least squares}\label{app:gaussian-matrix-tools}\label{app:gaussian-baseline}
\subsubsection{A uniform \texorpdfstring{$\ell_1$}{l1} lower bound under \texorpdfstring{$\|\bfz\|_0\le r$}{a support-size bound}}
The estimate below is uniform over $\bfz\in\mathcal W-\bfws$ satisfying $1\le\|\bfz\|_0\le r$.
Throughout this subsection, let $\bfX\in\mathbb R^{n\times d}$ have independent
standard Gaussian entries and set $\bfA=\bfX^\top\bfX/n$.
Then $\lambda_{\max}(\bfA)>0$ almost surely.
For an interior target fixed independently of $\bfX$, \cref{lem:gaussian-unique}
gives $\mathcal M=\{\bfws\}$ almost surely, and
$\hb(\bfw)=\mathbb E[h(\wt1)\mid\wt0=\bfw,\bfX]$.

For $R>1$, define
\begin{equation}\label{eq:gaussian-slow-entropy}
\begin{gathered}
 B_R\defeq(2+\sqrt R)^2,\qquad
 q_R\defeq\min\{1/(16R),1/32\},\qquad
 \delta_R\defeq\frac{q_R^2}{16(2+\log(2M))^2}.
\end{gathered}
\end{equation}

\begin{lemma}\label{lem:gaussian-uniform-spreading}
Let $R>1$, with $B_R,q_R,\delta_R$ as above.
Fix $\bfws\in\mathcal W$ independently of $\bfX$.
Suppose $n\ge d/R$ and $d\ge2/\delta_R$, and put
$r=\lfloor\delta_Rd\rfloor$ and
$m=Sd/(16\sqrt2B_R\sqrt n)$.
With probability at least
$1-2e^{-3q_Rd/4}-e^{-n/2}$ over $\bfX$,
\[
 \lambda_{\max}(\bfA)\le B_R,
 \qquad
 \|\bfK\bfz\|_1\ge m\|\bfz\|_2
 \quad\text{for all }\bfz\in\mathcal W-\bfws
 \text{ with }1\le\|\bfz\|_0\le r.
\]
\end{lemma}

\begin{proof}
We first lower-bound $\sum_{i:z_i=0}|(\bfA\bfz)_i|$ for one fixed
grid difference $\bfz$. By \cref{lem:gaussian-shell-wishart}, this sum
is a product of the square root of a chi-square variable and a sum of
independent absolute Gaussian variables, with a deterministic scale factor.
We then count the grid differences and take a union bound. Finally,
a bound on $\lambda_{\max}(\bfA)$ converts the estimate for $\bfA$
into the required estimate for $\bfK$.
Fix $\bfz\ne\bfzero$ with $h=\|\bfz\|_0\le r$, and write
$\mathcal T=\{i\in[d]:z_i\ne0\}$ and $s=d-h\ge d/2$.
Apply \cref{lem:gaussian-shell-wishart} to this $\bfz$, with
$Z=\|\bfX\bfz\|_2^2/(n\|\bfz\|_2^2)$.
Since $z_i=0$ for $i\in\mathcal T^c$, the term $Z\bfz$ vanishes on
these coordinates, and the covariance
$\bfI_d-\bfz\bfz^\top/\|\bfz\|_2^2$ restricts to $\bfI_s$.
The lemma therefore gives
\[
 (\bfA\bfz)_{\mathcal T^c}
 =\|\bfz\|_2\sqrt{Z/n}\,\bfg_{\mathcal T^c},\qquad
 Y=nZ\sim\chi_n^2,
\]
where $\bfg_{\mathcal T^c}$ is standard Gaussian and independent of $Z$.
Since $\mathbb E[e^{-Y/2}]=2^{-n/2}$, exponential Markov's inequality gives
\begin{equation}\label{eq:gaussian-fixed-spreading-norm}
 \Pr(Y<n/2)\le e^{-(n/2)(\log2-1/2)}\le e^{-n/16}.
\end{equation}
For $\mathcal E_{\bfz}=\{Y\ge n/2,\ \|\bfg_{\mathcal T^c}\|_1\ge s/8\}$,
\cref{lem:gaussian-l1-lower-tail} gives
$\Pr(\mathcal E_{\bfz}^c)\le e^{-n/16}+e^{-s/16}\le2e^{-q_Rd}$.
On $\mathcal E_{\bfz}$,
\begin{equation}\label{eq:gaussian-fixed-offsupport-spreading}
 \sum_{i\notin\mathcal T}|(\bfA\bfz)_i|
 \ge\frac{s}{8\sqrt{2n}}\|\bfz\|_2
 \ge\frac{d}{16\sqrt{2n}}\|\bfz\|_2.
\end{equation}
Let $\mathcal D_r=\{\bfz\in\mathcal W-\bfws:1\le\|\bfz\|_0\le r\}$.
For a support of size $h$, each coordinate has at most $2M$ nonzero
values, so there are at most $\binom dh(2M)^h$ such differences.
Since $r/d\le\delta_R<1/2$, the binomial identity gives
\[
 \sum_{h=0}^r\binom dh
 \le(d/r)^r\bigl(d/(d-r)\bigr)^{d-r}\le(ed/r)^r,
\]
where the last inequality uses $\log(1+x)\le x$.
The function $x\mapsto x\log(2eM/x)$ is increasing for $0<x\le1$.
Using this fact, $r/d\le\delta_R$, and
$u\log(e/u)\le2\sqrt u$ for $0<u<1$, we obtain
\[
 |\mathcal D_r|\le\sum_{h=1}^r\binom dh(2M)^h
 \le e^{d\delta_R\log(2eM/\delta_R)}
 \le e^{d(2+\log(2M))\sqrt{\delta_R}}=e^{q_Rd/4}.
\]
Define $\mathcal E=\bigcap_{\bfz\in\mathcal D_r}\mathcal E_{\bfz}$ and
$\mathcal E_0=\{\|\bfX\|_2\le2\sqrt n+\sqrt d\}$.
A union bound and \cref{lem:gaussian-spectrum} yield
$\Pr(\mathcal E^c)\le2e^{-3q_Rd/4}$ and
$\Pr(\mathcal E_0^c)\le e^{-n/2}$.
On $\mathcal E_0$, $\lambda_{\max}(\bfA)\le B_R$ and $\eta\ge S/B_R$.
Since $(\bfK\bfz)_i=-\eta(\bfA\bfz)_i$ off the support,
\cref{eq:gaussian-fixed-offsupport-spreading} proves
$\|\bfK\bfz\|_1\ge m\|\bfz\|_2$ simultaneously on
$\mathcal E\cap\mathcal E_0$.
\end{proof}

\subsubsection{Proof of \texorpdfstring{\cref{thm:gaussian-slow-main}}{Theorem \getrefnumber{thm:gaussian-slow-main}}}
\label{app:gaussian-slow-proof}\label{app:gaussian-slow-constants}
\label{app:gaussian-slow-theorem-proof}
Put $\widehat R=\max\{2,R\}$. Recall the spectral bound, deviation exponent,
and support-size coefficient from the uniform Gaussian estimate:
\[
\begin{gathered}
 B_{\widehat R}=(2+\sqrt{\widehat R})^2,\qquad
 q_{\widehat R}=\min\{1/(16\widehat R),1/32\},\\
 \delta_{\widehat R}=\frac{q_{\widehat R}^2}{16(2+\log(2M))^2}.
\end{gathered}
\]
For this proof, take
\begin{equation}\label{eq:gaussian-spreading-theorem-constants}
\begin{gathered}
 a=e^{-1}[e(2M+1)]^{-2\widehat R},\qquad
 \rho=\min\left\{\frac1{256},\frac{1-S^2}{144M^2}
       \min\left\{\frac{S^2}{512B_{\widehat R}^2},
                   \frac{\delta_{\widehat R}}2\right\}\right\},\\
 c=3q_{\widehat R}/8,\qquad
 d_0=\left\lceil\max\left\{\frac2{\delta_{\widehat R}},
                       \frac1\rho,\frac{\log4}{c}\right\}\right\rceil.
\end{gathered}
\end{equation}
For fixed $S,R$, these constants give
$\rho^{-1},d_0=O(M^2(1+\log M)^2)$.

{\bf {Remark}.} Part~(\ref{cond:logM-gaussian}) of \cref{prop:logM-refinement}
gives alternative admissible choices of the theorem constants
satisfying $\rho^{-1},d_0=O(\log(8M))$, while $c$ remains bounded away from zero uniformly in $M$.
The refined curvature coefficient $a$ is specified separately in \cref{eq:gaussian-curvature-candidates}.
The proof in \Cref{app:gaussian-slow-refinement} strengthens the conditional-mean conclusion of \cref{prop:spreading-drift} using Gaussian probability bounds summed over displacements grouped by Euclidean norm if $n\ge d$, and the refined Haar estimate if $n<d$.
Applying \cref{lem:amplification-trajectory} again yields alternative admissible choices of the theorem constants.

\begin{proof}[Proof of \cref{thm:gaussian-slow-main}]
We use the same argument as in the proof sketch: verify the assumption
of \cref{prop:spreading-drift}, obtain the conditional-mean bound, and
apply \cref{lem:amplification-trajectory}. Here
\cref{lem:gaussian-uniform-spreading} supplies the required uniform
estimate with $m$ proportional to $d/\sqrt n$ and $r$ proportional to
$d$, leading to the threshold $k=\rho\min\{d,d^2/n\}$.
We also apply \cref{lem:gaussian-restricted} to bound the restricted
quadratic form from below. This verifies the theorem's restricted
eigenvalue conclusion and converts the Hamming-distance bound into
an objective lower bound.
Fix $d\ge d_0$ and $d/R\le n\le\rho d^2$, so
$k=\rho\min\{d,d^2/n\}\ge1$, and define
\[
 \mathcal E_A(a,k)\defeq\left\{
 \lambda_{\min}(\bfA;\mathcal W-\bfws)\ge a,\quad
 \hb(\bfw)\ge4\sqrt{k\min\{h(\bfw),k\}}
 \quad(\bfw\in\mathcal W\setminus\{\bfws\})\right\}.
\]
Since $n\ge d/R\ge d/\widehat R$ and
$d\ge2/\delta_{\widehat R}$, \cref{lem:gaussian-uniform-spreading} gives
\[
\begin{gathered}
 m=\frac{Sd}{16\sqrt2B_{\widehat R}\sqrt n},\qquad
 r=\lfloor\delta_{\widehat R}d\rfloor\ge\delta_{\widehat R}d/2,\\
 \|\bfK\bfz\|_1\ge m\|\bfz\|_2
 \quad(\bfz\in\mathcal W-\bfws,\ 1\le\|\bfz\|_0\le r).
\end{gathered}
\]
On this event, \cref{prop:spreading-drift}
yields $\hb(\bfw)\ge4\sqrt{k\min\{h(\bfw),k\}}$ for $1\le h(\bfw)\le d$, because
\[
 \begin{aligned}
 \frac{1-S^2}{144M^2}\min\{m^2,r\}
 &\ge\frac{1-S^2}{144M^2}
 \min\left\{\frac{S^2}{512B_{\widehat R}^2}\frac{d^2}{n},
             \frac{\delta_{\widehat R}}2d\right\}\\
 &\ge\rho\min\{d,d^2/n\}=k.
 \end{aligned}
\]
\Cref{lem:gaussian-restricted} gives
$\Pr(\lambda_{\min}(\bfA;\mathcal W-\bfws)<a)\le e^{-d}$. Hence, since $q_{\widehat R}\le1/(16\widehat R)$,
\[
 \Pr(\mathcal E_A(a,k)^c)
 \le2e^{-3q_{\widehat R}d/4}+e^{-n/2}+e^{-d}
 \le4e^{-2cd}\le e^{-cd}.
\]

We next combine the matrix probability with the conditional trajectory
probability. Keeping the factor $99/100$ in
\cref{lem:amplification-trajectory} gives the stated bound
$1-e^{-c\sqrt k}$ also when $k$ is small.
The remaining argument applies whenever
$\Pr(\mathcal E_A(a,k)^c)\le e^{-cd}$,
$0<c\le1/16$, $\rho<1/128$, and $d_0\ge1/\rho$.
Define
\[
 \mathcal E_1\defeq
 \bigcap_{\substack{t\in\mathbb Z_{\ge0}\\t<e^k}}
 \left\{\hh{t+1}\ge\min\{k,2\sqrt{k\hh t}\}\right\}.
\]
Put $b_0=1/16$, $x=\sqrt k$, and $\zeta=99/100$.
On $\mathcal E_A(a,k)$, $\mathcal M=\{\bfws\}$.
Conditional on $\bfA$, \cref{lem:amplification-trajectory} gives
$\Pr(\mathcal E_1^c\mid\bfA)\le\zeta e^{-b_0x}$
on $\mathcal E_A(a,k)$.
Since $x^2=k\le\rho d$ and $d\ge1/\rho$,
$x\le\rho d$, $d-x\ge\rho^{-1}-1>127$, and
$e^{-b_0(d-x)}<1-\zeta$. Therefore
\[
 (1-e^{-b_0d})(1-\zeta e^{-b_0x})\ge1-e^{-b_0x}.
\]
For $s>0$, $F(s)=(1-e^{-sx})/(1-e^{-sd})$ is increasing, since
$0<x<d$ and
\[
 \frac{d}{ds}\log F(s)
 =\frac{x}{e^{sx}-1}-\frac{d}{e^{sd}-1}\ge0.
\]
Thus
\[
 \frac{1-e^{-cx}}{1-e^{-cd}}\le F(b_0)
 \le1-\zeta e^{-b_0x},
\]
and
\[
 \Pr(\mathcal E_A(a,k)\cap\mathcal E_1)
 \ge(1-e^{-cd})(1-\zeta e^{-b_0x})
 \ge1-e^{-cx}=1-e^{-c\sqrt k}.
\]
Every nonzero coordinate of a grid difference has absolute value at
least $\Delta$. Thus, on $\mathcal E_A(a,k)$,
\[
 \begin{aligned}
 f(\wt t)
 &\ge\frac12\lambda_{\min}(\bfA;\mathcal W-\bfws)
       \|\wt t-\bfws\|_2^2\\
 &\ge\frac{\Delta^2}{2}
       \lambda_{\min}(\bfA;\mathcal W-\bfws)\hh t
 \ge\frac a2\Delta^2\hh t
 \qquad(t\in\mathbb Z_{\ge0}).
 \end{aligned}
\]
On $\mathcal E_1$, \cref{eq:trajectory-entry-consequence} gives
$\hh t\ge k$ for every integer $t$ satisfying
\[
 \log_2\!\left(1+\tfrac12\log_2 k\right)\le t\le e^k.
\]
Thus $f(\wt t)\ge(a/2)\Delta^2k$ throughout this interval.
All distances through time $e^k$ are positive, so $\tau_{\mathcal M}>e^k$.
\end{proof}
\section{Logarithmic hitting times}\label{app:main-logarithmic}\label{app:contracting-tools}
\subsection{Proof of \texorpdfstring{\cref{prop:contraction-hitting}}{Proposition \getrefnumber{prop:contraction-hitting}}}
\label{app:contraction-proof}
\begin{proof}
Fix the Hessian and initializer. The assumed one-step inequality and
conditional expectation give
\[
 \mathbb E[\psi(\wt{t+1})\mid\mathcal F_t]\le q\psi(\wt t).
\]
Taking expectations and iterating yields
$\mathbb E[\psi(\wt t)\mid\wt0]\le q^t\psi(\wt0)$.
If $\tau_{\mathcal M}>t$, then $\wt t\ne\bfws$ and
$\psi(\wt t)\ge1$. Thus Markov's inequality gives
\[
 \Pr(\tau_{\mathcal M}>t\mid\wt0)
 \le\Pr(\psi(\wt t)\ge1\mid\wt0)
 \le\mathbb E[\psi(\wt t)\mid\wt0]
 \le q^t\psi(\wt0).
\]
\end{proof}

\subsection{Contracting potentials from local drift and hitting probabilities}
\label{app:log-common}
We construct a potential that contracts at every grid point from
estimates on the absolute distance to the target. The first lemma
establishes contraction when this distance exceeds a threshold and a
positive probability of hitting the target when it does not. The second
lemma uses these estimates to bound the exponential moment of the
hitting time.

Fix $\bfws\in\mathcal W$ and assume
$\ker(\bfA)\cap(\mathcal W-\bfws)=\{\bfzero\}$, so
$\mathcal M=\{\bfws\}$. Define
\[
 V(\bfw)\defeq\|\bfw-\bfws\|_1/\Delta\in\{0,\ldots,2Md\}.
\]
Absorption gives $\{\tau_{\mathcal M}>t\}=\{\wt t\ne\bfws\}$.

\paragraph{Local drift and hitting probabilities.}
\label{app:log-local-input-proof}
\begin{lemma}\label{lem:log-local-input}
Under the assumptions of \cref{app:log-common}, suppose $b\ge0$, $g\in(0,1)$,
$J_{ii}\in[0,1-g]$, and
$\sqrt d\|\bfJ-\operatorname{diag}(\bfJ)\|_2\le b$.
Let
\[
\begin{gathered}
 r\defeq\left\lceil\max\{1,8Mb^2/g^2\}\right\rceil,\qquad
 q\defeq1-g/2,\\
 j\defeq\left\lceil\frac{\log(2M+1)}{-\log q}\right\rceil,\qquad
 p\defeq(g/2)^{r} e^{-4b\sqrt{2M r}/g}.
\end{gathered}
\]
Set $\mathcal C\defeq\{\bfw\in\mathcal W:V(\bfw)\le r\}$.
If $d\ge r^2$, the following hold:
\begin{equation}\label{eq:log-local-inputs}
\begin{aligned}
 \mathbb E[V(\wt1)\mid\wt0=\bfw]&\le qV(\bfw)
       &&(\bfw\notin\mathcal C),\\
 \Pr(\tau_{\mathcal M}\le j\mid\wt0=\bfw)&\ge p
       &&(\bfw\in\mathcal C),\\
 \mathbb E[V(\wt j)\mid\wt0=\bfw]&\le r
       &&(\bfw\in\mathcal C).
\end{aligned}
\end{equation}
The last bound holds at every deterministic integer time $t\ge0$.
\end{lemma}

\begin{proof}
We first bound the expected absolute distance. The same bound gives
contraction when $V(\bfw)>r$ and controls the expected distance at later
times when $V(\bfw)\le r$. To prove the hitting-probability bound from
$\mathcal C$, we then require every nonzero coordinate to decrease
in absolute value while coordinates already equal to their targets remain fixed.
Fix $\wt0=\bfw$ and write
$\widetilde{\bfz}\defeq(\bfw-\bfws)/\Delta$. Then $\|\widetilde{\bfz}\|_1=V(\bfw)$ and
$\|\widetilde{\bfz}\|_2^2\le2MV(\bfw)$. The scalar rounding bound gives
\begin{equation}\label{eq:log-distance-drift}
\begin{aligned}
 \mathbb E[V(\wt1)]
 &\le\|\bfJ\widetilde{\bfz}\|_1
 \le(1-g)V(\bfw)+\|\bfK\widetilde{\bfz}\|_1\\
 &\le(1-g)V(\bfw)+b\sqrt{2MV(\bfw)}.
\end{aligned}
\end{equation}
Here $\|\bfK\widetilde{\bfz}\|_1\le\sqrt d\|\bfK\|_2\|\widetilde{\bfz}\|_2$.
For $v\ge r$, the inequality $r\ge8Mb^2/g^2$ gives
$b\sqrt{2Mv}\le gv/2$. Substituting this into
\cref{eq:log-distance-drift} proves the drift bound outside $\mathcal C$.
Since $F(v)=(1-g)v+b\sqrt{2Mv}$ is increasing and concave with
$F(r)\le r$, Jensen's inequality gives, whenever
$\mathbb E[V(\wt t)]\le r$,
\[
 \mathbb E[V(\wt{t+1})]
 \le\mathbb E[F(V(\wt t))]
 \le F(\mathbb E[V(\wt t)])\le F(r)\le r.
\]
Starting with $V(\wt0)\le r$, induction proves the last bound in
\cref{eq:log-local-inputs} at every deterministic time.
The argument requires only the expectation bound at the preceding time.

We next prove the probability of reaching $\bfws$ from $\mathcal C$.
For $V(\bfw)\le r$, we also have
\begin{equation}\label{eq:log-local-coordinate-offset}
 \|\bfK\widetilde{\bfz}\|_\infty
 \le\frac b{\sqrt d}\sqrt{2M r}
 \le\frac{g r}{2\sqrt d}\le g/2.
\end{equation}
If $\widetilde z_i=\ell\ge1$, then
\[
 J_{ii}\ell+(\bfK\widetilde{\bfz})_i\in[-g/2,(1-g)\ell+g/2].
\]
Set $a_*=g/2$, so $q=1-a_*$, and let
$\widetilde{\bfz}'\defeq(\wt1-\bfws)/\Delta$. Rounding gives, with probability
at least $a_*$,
\begin{equation}\label{eq:log-successful-coordinate}
 |\widetilde z_i'|\le q\ell.
\end{equation}
For $\ell=1$, the input belongs to $[-a_*,1-a_*]$.
Its distance to zero is at most $1-a_*$, so rounding gives zero with
probability at least $a_*$.
For $\ell\ge2$, put $L_i=\lfloor q\ell\rfloor\ge1$. The negative endpoint
rounds to $0$ or $-1$, while
\[
 (1-g)\ell+g/2=q\ell-a_*(\ell-1)\le L_i+1-a_*.
\]
Rounding to a value greater than $L_i$ therefore has probability at most
$1-a_*$, and a value below $-L_i$ is impossible.
Thus \cref{eq:log-successful-coordinate} holds with probability at least
$a_*$. Clipping cannot decrease this probability; sign reversal handles
$\widetilde z_i<0$.

If $\widetilde z_i=0$, then
$\Pr(\widetilde z_i'\ne0)\le|(\bfK\widetilde{\bfz})_i|\le g/2<1/2$.
Independence and $\log(1-u)\ge-2u$ for $u\in[0,1/2]$ give
\[
 \Pr(\widetilde z_i'=0\text{ for all }i\text{ with }\widetilde z_i=0\mid\wt0=\bfw)
 \ge e^{-2\|\bfK\widetilde{\bfz}\|_1}\ge e^{-2b\|\widetilde{\bfz}\|_2}.
\]
For $\widetilde{\bfz}_t\defeq(\wt t-\bfws)/\Delta$, define
\[
 \mathcal E_t\defeq\bigcap_{s=0}^{t-1}\bigcap_{i=1}^d
 \{|\widetilde z_{s+1,i}|\le q|\widetilde z_{s,i}|\},
 \qquad \mathcal E_0\defeq\Omega.
\]
On $\mathcal E_t$,
\[
 \|\widetilde{\bfz}_t\|_2\le q^t\|\widetilde{\bfz}_0\|_2\le q^t\sqrt{2M r},\qquad
 \|\widetilde{\bfz}_t\|_\infty\le 2Mq^t.
\]
Also $V(\wt t)\le q^tV(\wt0)\le r$, so the bounds remain
applicable. Since $2Mq^j\le2M/(2M+1)<1$, $V(\wt j)=0$ on $\mathcal E_j$.
Set $V_t\defeq V(\wt t)$, $m_t\defeq\|\widetilde{\bfz}_t\|_0$, and
$s_t\defeq\exp\{-2bq^t\sqrt{2M r}\}$.
On $\mathcal E_t$, conditional independence gives
$\Pr(\mathcal E_{t+1}\mid\mathcal F_{t})\ge a_*^{m_t}s_t$.
On $\mathcal E_{t+1}$, $V_{t+1}\le V_t-m_t$, because each nonzero
integer coordinate decreases in absolute value by at least one when
its new absolute value is at most $q\ell<\ell$.
Since $0<a_*<1$, weighting by $a_*^{V_{t+1}}$ eliminates the factor
$a_*^{m_t}$ from the conditional lower bound:
\[
 \mathbb E[\indc\{\mathcal E_{t+1}\}a_*^{V_{t+1}}\mid\mathcal F_{t}]
 \ge\indc\{\mathcal E_t\}\,a_*^{m_t}s_t a_*^{V_t-m_t}
 =s_t\indc\{\mathcal E_t\}\,a_*^{V_t}.
\]
Iteration and $V_j=0$ on $\mathcal E_j$ yield
\[
 \Pr(\mathcal E_j)\ge a_*^{V_0}\prod_{t=0}^{j-1}s_t
 \ge(g/2)^{r}\exp\left\{-2b\sqrt{2M r}\sum_{t=0}^{\infty}q^t\right\}
 =(g/2)^{r} e^{-4b\sqrt{2M r}/g}=p.
\]
Absorption includes paths hitting before $j$.
\end{proof}

\paragraph{Exponential moments and a contracting potential.}
\label{app:log-local-moment-proof}
\begin{lemma}\label{lem:log-local-moment}
Under the assumptions of \cref{app:log-common}, let $r,j\ge1$ be integers,
$q\in(0,1)$, and $p\in(0,1]$. Set
$\mathcal C\defeq\{\bfw\in\mathcal W:V(\bfw)\le r\}$ and suppose that
\[
\begin{aligned}
 \mathbb E[V(\wt1)\mid\wt0=\bfw]&\le qV(\bfw)
       &&(\bfw\notin\mathcal C),\\
 \Pr(\tau_{\mathcal M}\le j\mid\wt0=\bfw)&\ge p
       &&(\bfw\in\mathcal C),\\
 \mathbb E[V(\wt j)\mid\wt0=\bfw]&\le r
       &&(\bfw\in\mathcal C).
\end{aligned}
\]
Define
\begin{equation}\label{eq:log-moment-constants}
 \theta\defeq\frac{p}{12(j+1/(1-q))},
 \qquad c_\theta\defeq\frac{e^\theta-1}{1-qe^\theta}.
\end{equation}
Then $qe^\theta<1$, $c_\theta\le p/5$, and
\begin{equation}\label{eq:log-global-moment}
 \mathbb E[e^{\theta\tau_{\mathcal M}}\mid\wt0=\bfw]
 \le\frac{2e^{j\theta}}{p}
       \left(1+c_\theta\frac{V(\bfw)}{r+1}\right)<\infty.
\end{equation}
Define also
\begin{equation}\label{eq:log-entry-L}
 t_0(\bfw)\defeq\left\lceil
 \frac{\log\max\{1,V(\bfw)/(r+1)\}}{-\log q}
 \right\rceil.
\end{equation}
The sharper bound
\begin{equation}\label{eq:log-refined-moment}
 \mathbb E[e^{\theta\tau_{\mathcal M}}\mid\wt0=\bfw]
 \le\frac3{p}e^{\theta t_0(\bfw)}
\end{equation}
also holds. Define
\begin{equation}\label{eq:log-moment-potential}
 \psi(\bfws)\defeq0,\qquad
 \psi(\bfw)\defeq\mathbb E[e^{\theta\tau_{\mathcal M}}\mid\wt0=\bfw]
       \quad(\bfw\ne\bfws).
\end{equation}
Then $\psi(\bfw)\ge1$ for $\bfw\ne\bfws$ and
$\mathbb E[\psi(\wt1)\mid\wt0=\bfw]\le e^{-\theta}\psi(\bfw)$.
\end{lemma}

\begin{proof}
The main task is to prove that the exponential moment of
$\tau_{\mathcal M}$ is finite with the stated bounds. First-step
conditioning will then give contraction of the potential.
We first bound the time to enter $\mathcal C$.
For an initial state in $\mathcal C$, we combine the probability of
hitting $\bfws$ within $j$ steps with the time to return to $\mathcal C$
when $\tau_{\mathcal M}>j$.
Fix $\wt0=\bfw$ and set
$V_t\defeq V(\wt t)$ and
$\tau_{\mathcal C}\defeq\inf\{t\ge0:\wt t\in\mathcal C\}$.
Since $V_t$ is integer-valued,
$V_t\ge r+1$ before $\tau_{\mathcal C}$.
Apply \cref{lem:stopped-contraction} with
$Z_t=V_t$, $\tau=\tau_{\mathcal C}$, and $a=r+1$ to obtain
\begin{equation}\label{eq:log-entry-tail}
 \Pr(\tau_{\mathcal C}>t)
 \le q^tV(\bfw)/(r+1).
\end{equation}
In particular, $\tau_{\mathcal C}<\infty$ almost surely.

The choice of $\theta$ controls both the first $j$ steps and the return
time. Since $j\theta\le p/12$, $\theta\le p(1-q)/12\le1/12$, and
$e^u\le1+2u$ for $u\in[0,1/2]$,
\begin{equation}\label{eq:log-moment-numerics}
 1-qe^\theta\ge\tfrac56(1-q)>0,\qquad
 c_\theta\le\frac{2\theta}{(5/6)(1-q)}\le p/5,\qquad
 e^{j\theta}\le1+p/6.
\end{equation}
For this integer-valued entry time, Tonelli's theorem gives
\[
 \mathbb E[e^{\theta\tau_{\mathcal C}}]
 =1+(e^\theta-1)\sum_{t=0}^{\infty}
        e^{\theta t}\Pr(\tau_{\mathcal C}>t).
\]
The identity holds before finiteness of the expectation has been established.
Using \cref{eq:log-entry-tail} and $qe^\theta<1$ in the series yields
\begin{equation}\label{eq:log-entry-moment-linear}
 \mathbb E[e^{\theta\tau_{\mathcal C}}]
 \le1+c_\theta\frac{V(\bfw)}{r+1}<\infty.
\end{equation}
For the second bound, write $t_0=t_0(\bfw)$ and split the same series
at $t_0$. Use $\Pr(\tau_{\mathcal C}>t)\le1$ before $t_0$ and
\cref{eq:log-entry-tail} afterwards. Since
$q^{t_0}V(\bfw)/(r+1)\le1$, this gives
\begin{equation}\label{eq:log-entry-moment-refined}
 \begin{aligned}
 \mathbb E[e^{\theta\tau_{\mathcal C}}]
 &\le e^{\theta t_0}
 +(e^\theta-1)\frac{V(\bfw)}{r+1}
       \frac{(qe^\theta)^{t_0}}{1-qe^\theta}\\
 &\le e^{\theta t_0}(1+c_\theta).
 \end{aligned}
\end{equation}

For $\bfw\in\mathcal C$, define
$\mathcal E\defeq\{\tau_{\mathcal M}>j\}$ and
$\nu\defeq\inf\{t\ge j:\wt t\in\mathcal C\}$.
By $\Pr(\tau_{\mathcal C}>t)\le q^tV(\bfw)/(r+1)$ and the Markov property at $j$, $\nu<\infty$ almost surely. Since $\nu\ge j$,
$\mathcal E\in\mathcal F_{\nu}$; since $\bfws\in\mathcal C$, $\nu\le\tau_{\mathcal M}$ on $\mathcal E$.
We now show that the exponential factor accumulated up to $\nu$,
restricted to $\mathcal E$, has expectation strictly less than one.
This will bound the contribution from paths that have not reached
$\bfws$ during their first $j$ steps.
Using $\Pr(\mathcal E)\le1-p$ and \cref{eq:log-entry-moment-linear}
conditionally on $\mathcal F_{j}$, we obtain
\begin{align*}
 \mathbb E[e^{\theta\nu}\indc\{\mathcal E\}]
 &\le e^{j\theta}\mathbb E
       \left[\indc\{\mathcal E\}\left(1+c_\theta\frac{V_j}{r+1}\right)\right]\\
 &\le e^{j\theta}\left(1-p+c_\theta\frac{r}{r+1}\right)
 \le(1+p/6)(1-p+p/5)\le1-p/2.
\end{align*}
The second line uses $\mathbb E[V_j]\le r$.
We apply this estimate first to truncated hitting times, so that taking
a supremum does not assume the finiteness we are proving.
For each integer $N\ge1$, set
\[
 F_N(\bfv)\defeq
 \mathbb E[e^{\theta(\tau_{\mathcal M}\wedge N)}\mid\wt0=\bfv],\qquad
 H_N\defeq\sup_{\bfv\in\mathcal C}F_N(\bfv)\le e^{\theta N}<\infty.
\]
On $\mathcal E$,
$\tau_{\mathcal M}\wedge N\le\nu+((\tau_{\mathcal M}-\nu)\wedge N)$.
On $\mathcal E^c$, the exponential factor is at most $e^{j\theta}$.
On $\mathcal E$, the strong Markov property at $\nu$ bounds the
remaining truncated moment by $H_N$, because $\wt\nu\in\mathcal C$.
Consequently,
\[
 F_N(\bfw)
 \le e^{j\theta}
   +\mathbb E[e^{\theta\nu}\indc\{\mathcal E\}F_N(\wt\nu)]
 \le e^{j\theta}+(1-p/2)H_N.
\]
Taking the supremum over $\bfw\in\mathcal C$ gives
\[
 H_N\le e^{j\theta}+(1-p/2)H_N,
 \qquad \frac p2 H_N\le e^{j\theta}.
\]
Thus $H_N\le2e^{j\theta}/p$ uniformly in $N$.
Monotone convergence as $N\to\infty$ yields
\begin{equation}\label{eq:log-local-moment-bound}
 \sup_{\bfw\in\mathcal C}
 \mathbb E[e^{\theta\tau_{\mathcal M}}\mid\wt0=\bfw]
 \le\frac{2e^{j\theta}}p<\infty.
\end{equation}

For an arbitrary initial state $\bfw$, the strong Markov property at
$\tau_{\mathcal C}$ and \cref{eq:log-local-moment-bound} give
\[
 \mathbb E[e^{\theta\tau_{\mathcal M}}]
 \le\frac{2e^{j\theta}}p\mathbb E[e^{\theta\tau_{\mathcal C}}].
\]
Substituting \cref{eq:log-entry-moment-linear} proves
\cref{eq:log-global-moment}. Substituting
\cref{eq:log-entry-moment-refined} gives
\[
 \mathbb E[e^{\theta\tau_{\mathcal M}}]
 \le\frac{2e^{j\theta}}p e^{\theta t_0}(1+c_\theta)
 \le\frac3p e^{\theta t_0},
\]
since $j\theta\le1/12$, $c_\theta\le1/5$, and $2e^{1/12}(6/5)<3$.
Both moments are therefore finite.

Finiteness now justifies using $\psi$ as a potential.
For $\bfw\ne\bfws$, a transition directly to $\bfws$ has
$\tau_{\mathcal M}=1$ and contributes $e^\theta$ to the exponential
moment. Every other transition contributes $e^\theta$ times the
remaining moment. Since $\psi(\bfws)=0$, first-step conditioning gives
\begin{equation}\label{eq:log-first-step-moment}
 \psi(\bfw)=e^\theta\left(
 \mathbb E[\psi(\wt1)]+\Pr(\wt1=\bfws)\right).
\end{equation}
Dropping the probability term proves contraction; at $\bfws$, both sides
vanish. Elsewhere, $\tau_{\mathcal M}\ge1$ gives $\psi\ge e^\theta>1$.
\end{proof}

\subsection{Matrix families with logarithmic hitting times}
\label{app:matrix-contraction}
We verify the contraction condition of \cref{prop:contraction-hitting}
for three matrix families. Weighted absolute distances suffice if
$\bigl\||\bfJ|\bigr\|_2$ is bounded by a constant less than one; the preceding construction
handles near-diagonal Hessians, and a separate construction handles bounded blocks.

\subsubsection{Weighted absolute-distance contraction}
\label{app:matrix-contraction-examples}
\label{app:matrix-contraction-constants}
\label{app:log-weighted-proof}
\begin{proposition}\label{lem:log-weighted}
Assume $\bfws\in\mathcal W$ and $\bigl\||\bfJ|\bigr\|_2\le\gamma<1$.
Set $q=(1+\gamma)/2$ and define
\[
 \bfy\defeq\sum_{k=0}^\infty(|\bfJ|/q)^k\bfone,
 \qquad
 \psi_{\bfy}(\bfw)\defeq\langle\bfy,|\bfw-\bfws|\rangle/\Delta.
\]
The series converges, $y_i\ge1$, and
$\sum_i y_i\le d(1+\gamma)/(1-\gamma)$. Moreover,
$\psi_{\bfy}(\bfws)=0$, $\psi_{\bfy}(\bfw)\ge1$ for $\bfw\ne\bfws$,
$\psi_{\bfy}\le2Md(1+\gamma)/(1-\gamma)$, and
$\mathbb E[\psi_{\bfy}(\wt1)\mid\wt0=\bfw]\le q\psi_{\bfy}(\bfw)$.
\end{proposition}

\begin{proof}
The weights satisfy $|\bfJ|\bfy\le q\bfy$. This inequality will turn the
coordinatewise rounding bound into contraction of $\psi_{\bfy}$.
Since $\bigl\||\bfJ|/q\bigr\|_2\le\gamma/q<1$, the series converges in operator norm
and has nonnegative entries, so $\bfone\le\bfy$. Cauchy--Schwarz gives
\[
 \bfone^\top\bfy
 =\sum_{k\ge0}\bfone^\top(|\bfJ|/q)^k\bfone
 \le d\sum_{k\ge0}(\gamma/q)^k
 =d\frac{1+\gamma}{1-\gamma}.
\]
The series gives $|\bfJ|\bfy=q(\bfy-\bfone)\le q\bfy$.
For $\bfz=\bfw-\bfws$, \cref{lem:scalar-rounding} gives
$\mathbb E[|w_i^{(1)}-w_i^\star|\mid\wt0=\bfw]
\le|(\bfJ\bfz)_i|\le\sum_k|J_{ik}|\,|z_k|$.
Summing with weights $y_i$ and using symmetry yields
\[
 \mathbb E[\psi_{\bfy}(\wt1)\mid\wt0=\bfw]
 \le\Delta^{-1}\bfy^\top|\bfJ|\,|\bfz|
 =\Delta^{-1}(|\bfJ|\bfy)^\top|\bfz|\le q\psi_{\bfy}(\bfw).
\]
Grid spacing gives $\psi_{\bfy}(\bfw)\ge1$ for $\bfw\ne\bfws$;
$|z_i|\le2M\Delta$ gives its upper bound.

\end{proof}

\paragraph{Matrix families satisfying the contraction condition.}
\label{app:weighted-matrix-families}
If $\bfA\succ\bfzero$ and $A_{ij}\le0$ for $i\ne j$, then
$J_{ii}\ge0$ and $J_{ij}=-\eta A_{ij}\ge0$, so
\[
 |\bfJ|=\bfJ,\qquad
 \bigl\||\bfJ|\bigr\|_2=1-S/\kappa(\bfA).
\]
Thus bounded condition number suffices. For fixed $a,b>0$ and $d\ge2$,
$\bfA=(a+b)\bfI_d-(b/d)\bfone\bfone^\top$ has eigenvalues $a,a+b$ and
\[
 \bigl\||\bfJ|\bigr\|_2=1-\frac{Sa}{a+b}.
\]

If $A_{ii}-\sum_{j\ne i}|A_{ij}|\ge\delta\lambda_{\max}(\bfA)$
for all $i$ and fixed $\delta>0$, then $J_{ii}=1-\eta A_{ii}\ge0$ and
symmetry give
\[
 \bigl\||\bfJ|\bigr\|_2
 \le\max_i\sum_j|J_{ij}|
 =1-\eta\min_i\left(A_{ii}-\sum_{j\ne i}|A_{ij}|\right)
 \le1-S\delta.
\]
\paragraph{Spectral norm of the entrywise absolute update matrix.}
\label{app:haar-absolute-norm-proof}
Under the assumptions of \cref{thm:rotation-separation}, for all
sufficiently large $d$, with probability at least $1-e^{-c_Hd/2}$ over $\bfU$,
\[
\begin{gathered}
 \|\bfJ\|_2\le1-Sa/b<1,\qquad
 u\sqrt d\le\bigl\||\bfJ|\bigr\|_2\le\sqrt d,\\
 u=\frac{Sv}{128b},\qquad
 c_H=\frac1{256}\min\{1,(v/(b-a))^4\}.
\end{gathered}
\]
Indeed, \cref{lem:haar-real-sparse-spreading} gives, with probability at least $1-e^{-c_Hd/2}$,
$\sum_{i\ne j}|J_{ij}|\ge u\sqrt d$ for every $j\in[d]$, so
\[
 \bigl\||\bfJ|\bigr\|_2
 \ge d^{-1}\bfone^\top|\bfJ|\bfone\ge u\sqrt d.
\]
Deterministically,
$\bigl\||\bfJ|\bigr\|_2\le(\sum_{i,j}J_{ij}^2)^{1/2}
=\sqrt{\operatorname{tr}(\bfJ^2)}\le\sqrt d$ and
$\|\bfJ\|_2=1-S\lambda_{\min}(\bfA)/\lambda_{\max}(\bfA)\le1-Sa/b$.

\subsubsection{Contraction under an off-diagonal norm bound}
\label{app:log-near-diagonal-proof}
\begin{proposition}\label{lem:log-near-diagonal}
Under the assumptions of \cref{app:log-common}, suppose $\|\bfJ\|_2\le\gamma$ for
$\gamma\in(0,1)$ and
$\sqrt d\|\bfJ-\operatorname{diag}(\bfJ)\|_2\le\delta$.
Set
\begin{equation}\label{eq:log-local-constants}
\begin{gathered}
 g\defeq1-\gamma,\qquad
 r\defeq\left\lceil\max\{1,8M\delta^2/g^2\}\right\rceil,\qquad
 q\defeq1-g/2,\\
 j\defeq\left\lceil\frac{\log(2M+1)}{-\log q}\right\rceil,\qquad
 p\defeq(g/2)^{r} e^{-4\delta\sqrt{2M r}/g},\\
 \theta\defeq\frac{p}{12(j+1/(1-q))},\qquad
 c_\theta\defeq\frac{e^\theta-1}{1-qe^\theta}.
\end{gathered}
\end{equation}
If $d\ge r^2$, there is a potential satisfying
\[
 \mathbb E[\psi(\wt1)\mid\wt0=\bfw]\le e^{-\theta}\psi(\bfw),\qquad
 \psi(\bfw)\le\xi d,\qquad
 \xi\defeq\frac{2e^{j\theta}}{p}
          \left(1+\frac{2Mc_\theta}{r+1}\right).
\]
\end{proposition}
\begin{proof}
Since $J_{ii}\in[1-S,\gamma]$, \cref{lem:log-local-input} applies with
$b=\delta$, $g=1-\gamma$.
By \cref{lem:log-local-moment}, $\psi(\bfws)=0$ and
$\psi(\bfw)=\mathbb E[e^{\theta\tau_{\mathcal M}}\mid\wt0=\bfw]$ for $\bfw\ne\bfws$
define a contracting potential satisfying
\[
 \psi(\bfw)\le\frac{2e^{j\theta}}p
 \left(1+\frac{c_\theta V(\bfw)}{r+1}\right)\le\xi d,
\]
since $V(\bfw)\le2Md$.
\end{proof}

\paragraph{A near-diagonal example with $\bigl\||\bfJ|\bigr\|_2>1$.}
For $d=2^k$, define the symmetric Sylvester matrix by
$\bfH_1=(1)$ and
$\bfH_{2d}=\left(\begin{smallmatrix}\bfH_d&\bfH_d\\
\bfH_d&-\bfH_d\end{smallmatrix}\right)$.
Then $\bfH_d^2=d\bfI_d$, and for $d\ge16$,
$\bfA=\bfI_d-2\bfH_d/d$ has spectrum in $[1/2,3/2]$.
Consequently, $\eta\le2S$ and
$\|\bfJ\|_2=1-S\lambda_{\min}(\bfA)/\lambda_{\max}(\bfA)\le1-S/3$.
Since every entry of $\bfH_d$ is $1$ or $-1$,
$\|\bfH_d-\operatorname{diag}(\bfH_d)\|_2\le\sqrt d+1$, so
\[
 \sqrt d\|\bfJ-\operatorname{diag}(\bfJ)\|_2
 =\frac{2\eta}{\sqrt d}\|\bfH_d-\operatorname{diag}(\bfH_d)\|_2
 \le2\eta(1+d^{-1/2})\le6S.
\]
However, $J_{ii}\ge0$ and $|H_{ij}|=1$ give
\[
 \sum_j|J_{ij}|=1+\eta+\frac{2\eta}{d}(H_{ii}-1)
 \ge1+\eta(1-4/d)>1.
\]
Thus $\bigl\||\bfJ|\bigr\|_2\ge d^{-1}\bfone^\top|\bfJ|\bfone>1$.
\subsubsection{Block-diagonal matrices with block size at most \texorpdfstring{$B$}{B}}
\label{app:log-bounded-blocks-proof}
\begin{proposition}\label{lem:log-bounded-blocks}
Under the assumptions of \cref{app:log-common}, suppose $\bfA$ is block diagonal with blocks
of size at most $B\in\mathbb N$ and $\|\bfJ\|_2\le\gamma$ for
$\gamma\in(0,1)$.
There is a potential satisfying \cref{prop:contraction-hitting}
with $\psi\le\xi d$, where $\xi$ and $q<1$ depend only on $M,B,\gamma$.
\end{proposition}
\begin{proof}
Apply \cref{lem:rounded-path-hitting} to each block and convert the resulting contraction over finitely many steps into one-step contraction.
Set
\[
\begin{gathered}
 \varepsilon=(1-\gamma)/2,\qquad \zeta=(1+\varepsilon)\gamma<1,\qquad
 C_\varepsilon=\max\{2,2\log(2/\varepsilon)\},\\
 j=\left\lceil\frac{\log(2M\sqrt B)}{\log(1/\zeta)}\right\rceil+1,
 \qquad p=\exp\left\{-\frac{2MB\gamma C_\varepsilon}{1-\zeta}\right\}>0.
\end{gathered}
\]
For each block $\mathcal{I}$, the SR-GD coordinates evolve according to
\[
 \begin{gathered}
 \wt{t+1}_{\mathcal{I}}
 =\sr\bigl(\bfws_{\mathcal{I}}+\bfJ_{\mathcal{I}\mathcal{I}}(\wt t_{\mathcal{I}}-\bfws_{\mathcal{I}})\bigr),\\
 \bfJ_{\mathcal{I}\mathcal{I}}=\bfI_{|\mathcal{I}|}-\eta\bfA_{\mathcal{I}\mathcal{I}}.
 \end{gathered}
\]
This is the same update with the original step size $\eta$ restricted
to the block, and $\|\bfJ_{\mathcal{I}\mathcal{I}}\|_2\le\|\bfJ\|_2\le\gamma$.
Apply \cref{lem:rounded-path-hitting} in dimension $|\mathcal{I}|\le B$.
Its step bound is at most $j$ and its probability bound is at least $p$,
so the block reaches $\bfws_{\mathcal{I}}$ within $j$ steps with probability at least $p$.
If $\bfw_{\mathcal{I}}=\bfws_{\mathcal{I}}$ for a block $\mathcal{I}$, subsequent updates leave that block unchanged. For the block partition $\mathcal B$, put
$V_B(\bfw)\defeq\sum_{\mathcal{I}\in\mathcal B}\indc\{\bfw_{\mathcal{I}}\ne\bfws_{\mathcal{I}}\}$ and
$P\varphi(\bfw)\defeq\mathbb E[\varphi(\wt1)\mid\wt0=\bfw]$.
Then $P^jV_B\le(1-p)V_B$ and $P^sV_B\le V_B\le d$ for $s\ge0$.
To obtain contraction after one step, combine the expectations over the
first $j$ steps with weights that shift by the same factor $q$:
\[
 q\defeq(1-p)^{1/j},\qquad
 \psi\defeq\sum_{s=0}^{j-1}q^{-s}P^sV_B,\qquad
 \xi\defeq j q^{-(j-1)}.
\]
Then $\psi(\bfws)=0$, $1\le\psi(\bfw)\le\xi d$ for $\bfw\ne\bfws$, and
\[
 \begin{aligned}
 P\psi
 &=\sum_{s=0}^{j-1}q^{-s}P^{s+1}V_B
 =q\sum_{s=1}^{j}q^{-s}P^sV_B\\
 &=q\bigl(\psi-V_B+q^{-j}P^jV_B\bigr)\le q\psi,
 \end{aligned}
\]
where $q^{-j}P^jV_B\le V_B$ follows from $q^j=1-p$.
\end{proof}

\subsection{Proof of \texorpdfstring{\cref{thm:universal-lower}}{Theorem \getrefnumber{thm:universal-lower}}}
\label{app:universal-lower-proof}\label{app:logarithmic}

The constants in \cref{thm:universal-lower} may be chosen as
\begin{equation}\label{eq:log-universal-constants}
\begin{gathered}
 \beta\defeq\frac{1-S^2}{8M^2},\qquad \lambda\defeq\log(1/\beta),\qquad
 \alpha\defeq\frac1{4\lambda},\qquad
 c\defeq\frac{\beta\sqrt\omega}{8},\\
 d_0\defeq\left\lceil
       \max\{2,\omega^{-2},c^{-4}\}\right\rceil.
\end{gathered}
\end{equation}

\begin{proof}
Condition on the Hessian and initializer. Since $\mathcal M=\{\bfws\}$,
$\hh{t+1}$ is a sum of independent Bernoulli variables conditional on
$\mathcal F_t$, by independent coordinatewise rounding.
By \cref{lem:universal-mean},
\[
 \mathbb E[\hh{t+1}\mid\mathcal F_t]
 \ge\frac{1-S^2}{4M^2}\hh t=2\beta\hh t.
\]
The multiplicative Chernoff bound with relative deviation $1/2$
therefore gives, on $\{\hh t>0\}$,
\[
 \Pr(\hh{t+1}<\beta\hh t\mid\mathcal F_t)
 \le\exp\!\left\{-\frac{\mathbb E[\hh{t+1}\mid\mathcal F_t]}8\right\}
 \le e^{-\beta\hh t/4}.
\]
Set $T_*\defeq\lfloor\log\hh0/(2\lambda)\rfloor$.
If $\hh{s+1}\ge\beta\hh s$ for $0\le s<t$, then
$\hh t\ge\beta^t\hh0\ge\sqrt{\hh0}$ for $t\le T_*$.
Before the first violation, the current distance is at least
$\sqrt{\hh0}$. Thus each conditional probability of a first violation
is at most $e^{-\beta\sqrt{\hh0}/4}$.
There are $T_*$ transitions to consider, so summing these probabilities gives
\begin{equation}\label{eq:log-universal-finite}
 \Pr\bigl(\hh t\ge\sqrt{\hh0}\text{ for every }0\le t\le T_*\bigr)
 \ge1-T_*e^{-\beta\sqrt{\hh0}/4}.
\end{equation}
Since $\hh0\ge\omega d$ and $d\ge\omega^{-2}$,
$\log\hh0\ge\log(\omega d)\ge\tfrac12\log d$.
On the event in \cref{eq:log-universal-finite},
\[
 \tau_{\mathcal M}\ge T_*+1>\frac{\log\hh0}{2\lambda}
 \ge\alpha\log d.
\]
Since $\beta<1/8$ and $\log d\le\sqrt d$,
$T_*\le\log d/(2\lambda)\le\sqrt d$.
For $T_*>0$, the inequality
$\sup_{x\ge1}\log x/x^{1/4}=4/e$ gives
$\log T_*\le\tfrac12\log d\le d^{1/4}$.
Using $d\ge c^{-4}$ and $c=\beta\sqrt\omega/8$, the failure probability
in \cref{eq:log-universal-finite} is at most
\[
 T_*e^{-\beta\sqrt{\hh0}/4}
 \le\exp\{c\sqrt d-2c\sqrt d\}
 =e^{-c\sqrt d}.
\]
For $T_*=0$, the failure probability in \cref{eq:log-universal-finite} is zero.
\end{proof}

\subsection{Gaussian upper bounds}
Throughout this subsection, consider Gaussian least squares with an
on-grid target $\bfws\in\mathcal W$ fixed independently of $\bfX$.

\subsubsection{Gaussian matrix estimates and the near-diagonal condition}
\label{app:gaussian-near-diagonal}
We first verify the near-diagonal condition from the main text and
record the matrix estimates used in the quantitative hitting-time bound.
Suppose $n\ge16d$ and set
\[
 u\defeq\sqrt{d/n},\qquad
 a\defeq(1-2u)^2,\qquad B\defeq(1+2u)^2,\qquad
 b\defeq8d/\sqrt n.
\]
By \cref{lem:gaussian-spectrum} with deviation $\sqrt d$, the singular
values of $\bfX/\sqrt n$ lie in $[1-2u,1+2u]$ with probability at least
$1-2e^{-d/2}$. Thus the event
$\mathcal E_X\defeq\{a\bfI_d\preceq\bfA\preceq B\bfI_d\}$ has at least
this probability. Since $u\le1/4$, we have $a\ge1/4$ and $B\le9/4$.
Work on $\mathcal E_X$. The target is unique and absorbing, and
$\|\bfA-\bfI_d\|_2\le4u+4u^2\le5u$.
Moreover, $A_{ii}\in[a,B]$ gives
\[
 -(B-a)\bfI_d\preceq\bfA-\operatorname{diag}(\bfA)
 \preceq(B-a)\bfI_d.
\]
Since $B-a=8u$, we obtain
\begin{equation}\label{eq:log-gaussian-geometry}
 a\bfI_d\preceq\bfA\preceq B\bfI_d,\qquad
 \sqrt d\|\bfA-\operatorname{diag}(\bfA)\|_2\le b.
\end{equation}

The step size satisfies $S/B\le\eta\le S/a\le4S$, so
\[
 \begin{gathered}
 \|\bfJ\|_2
 =1-S\lambda_{\min}(\bfA)/\lambda_{\max}(\bfA)
 \le1-Sa/B\le1-S/9,\\
 \sqrt d\|\bfJ-\operatorname{diag}(\bfJ)\|_2
 \le\eta b\le32S d/\sqrt n.
 \end{gathered}
\]
For fixed $R>0$, if $n\ge Rd^2$, the last bound is at most
$32S/\sqrt R$. Therefore, for sufficiently large $d$,
\cref{lem:log-near-diagonal} applies with
$\gamma=1-S/9$ and $\delta=32S/\sqrt R$.
It gives a potential bounded by a constant times $d$ and a contraction
factor strictly below one, with both constants independent of $d$.
Together with \cref{prop:contraction-hitting}, this gives logarithmic
hitting times. For smaller $n$, the same matrix estimates depend on
$d^2/n$; the next lemma tracks this dependence through the local
drift and hitting-probability estimates.

\subsubsection{A finite Gaussian hitting-time bound}
\label{app:gaussian-fast-lemma-proofs}
For the Gaussian upper bounds, $C_1,C_2,C_3$ depend only on $M,S$ and are defined by
\begin{equation}\label{eq:log-gaussian-moment-constants}
\begin{gathered}
 C_1\defeq2+8192M,\qquad
 C_2\defeq C_1\log(18/S)+128\sqrt{2MC_1},\\
 C_3\defeq12\left(\left\lceil\frac{18}{S}\log(2M+1)\right\rceil+\frac{18}{S}\right).
\end{gathered}
\end{equation}
\begin{lemma}\label{lem:log-gaussian-finite}\label{lem:log-gaussian-geometry}
Consider Gaussian least squares with an on-grid target fixed
independently of $\bfX$. Put $x=d^2/n$ and suppose
$n\ge16d$ and $d\ge C_1^2(1+x)^2$.
Define
\begin{equation}\label{eq:log-gaussian-finite-horizon}
\begin{split}
 H_x(\varepsilon)
 &\defeq2+\frac{18}{S}\log(2Md)\\
 &\quad+C_3 e^{C_2(1+x)}
       [\log3+C_2(1+x)+\log(1/\varepsilon)].
\end{split}
\end{equation}
With probability at least $1-2e^{-d/2}$ over $\bfX$, for every
initializer $\wt0\in\mathcal W$ and every $\varepsilon\in(0,1)$,
\[
 \Pr(\tau_{\mathcal M}>H_x(\varepsilon)\mid\bfX,\wt0)
 \le\varepsilon.
\]
\end{lemma}
\begin{proof}
We construct a finite contracting potential and track its constants in
terms of $x=d^2/n$. The matrix estimates from the preceding subsection
will give the three hypotheses of \cref{lem:log-local-moment} through
\cref{lem:log-local-input}. The resulting exponential moment gives the
potential, and \cref{prop:contraction-hitting} gives the tail bound.
Use $u,a,B,b$ and the event $\mathcal E_X$ from the preceding matrix
estimates. This event has probability at least $1-2e^{-d/2}$; on it,
the target is unique and absorbing. Work on $\mathcal E_X$.

The following parameters give bounds that are uniform over every fixed
realization of $\bfX$ for which $\mathcal E_X$ occurs:
\begin{equation}\label{eq:log-gaussian-finite-parameters}
\begin{gathered}
 r\defeq\left\lceil\max\{1,8Mb^2/a^2\}\right\rceil,\qquad
 q\defeq1-\frac{Sa}{2B},\\
 j\defeq\left\lceil\frac{\log(2M+1)}{-\log q}\right\rceil,\qquad
 p\defeq(1-q)^{r}
       \exp\left\{-\frac{4b\sqrt{2M r}}a\right\},\\
 \theta\defeq\frac{p}{12(j+1/(1-q))},\qquad
 t_0\defeq\left\lceil
 \frac{\log\max\{1,2Md/(r+1)\}}{-\log q}\right\rceil.
\end{gathered}
\end{equation}
They depend only on $M,S,n,d$. In particular, the exponential parameter
$\theta$ is chosen independently of the initializer and of $\varepsilon$.
Since $u\le1/4$, we have $a\ge1/4$, $B\le9/4$, and $b=8\sqrt x$.
Consequently,
\begin{equation}\label{eq:log-gaussian-parameter-bounds}
 r\le2+8192Mx\le C_1(1+x),\qquad
 1-q=Sa/(2B)\ge S/18,\qquad
 j\le\left\lceil\frac{18}{S}\log(2M+1)\right\rceil.
\end{equation}
Here $\lceil\max\{1,y\}\rceil\le2+y$.
The dimension assumption therefore gives $d\ge r^2$.

The update matrix satisfies $J_{ii}\in[1-S,1-\eta a]$
and $\sqrt d\|\bfJ-\operatorname{diag}(\bfJ)\|_2\le\eta b$.
Apply \cref{lem:log-local-input} with $g'=\eta a$, $b'=\eta b$.
Since $b'/g'=b/a$, the threshold in that lemma equals $r$,
and $1-\eta a/2\le1-Sa/(2B)=q$. For
$V(\bfw)=\|\bfw-\bfws\|_1/\Delta\le r$, its lower bound on
$\Pr(\tau_{\mathcal M}\le j\mid\bfX,\wt0=\bfw)$ is
\[
 (\eta a/2)^{r} e^{-4b\sqrt{2M r}/a}
 \ge(Sa/(2B))^{r}
       \exp\{-4b\sqrt{2M r}/a\}=p,
\]
because $\eta\ge S/B$. The number of updates in the lemma is at most
$\lceil\log(2M+1)/[-\log(1-\eta a/2)]\rceil\le j$.
The larger time $j$ preserves the hitting-probability bound because
$\bfws$ is absorbing. The expectation bound in
\cref{lem:log-local-input} holds at every deterministic time.
We therefore obtain all three hypotheses required by
\cref{lem:log-local-moment}:
\[
 \begin{aligned}
 \mathbb E[V(\wt1)\mid\bfX,\wt0=\bfw]&\le qV(\bfw)
 &&(V(\bfw)>r),\\
 \Pr(\tau_{\mathcal M}\le j\mid\bfX,\wt0=\bfw)&\ge p
 &&(V(\bfw)\le r),\\
 \mathbb E[V(\wt j)\mid\bfX,\wt0=\bfw]&\le r
 &&(V(\bfw)\le r).
 \end{aligned}
\]
Condition on a realization of $\bfX$ in $\mathcal E_X$.
\Cref{lem:log-local-moment} first establishes finiteness of the
exponential moment and then proves that
\[
 \psi(\bfws)=0,\qquad
 \psi(\bfw)=\mathbb E[e^{\theta\tau_{\mathcal M}}\mid\bfX,\wt0=\bfw]
 \quad(\bfw\ne\bfws)
\]
defines a finite potential satisfying
$\mathbb E[\psi(\wt1)\mid\bfX,\wt0=\bfw]\le e^{-\theta}\psi(\bfw)$.
The potential depends on $\bfX$ through the hitting-time distribution.
Since $V(\bfw)\le2Md$, replacing $V(\bfw)$ by $2Md$ in the
entry-time bound of \cref{lem:log-local-moment} gives
$t_0(\bfw)\le t_0$ for every initial state, with $t_0$ as displayed above.
Its refined moment estimate and \cref{prop:contraction-hitting} therefore give
\begin{equation}\label{eq:log-gaussian-refined-tail}
 \psi(\bfw)\le\frac3p e^{\theta t_0},\qquad
 \Pr(\tau_{\mathcal M}>t\mid\bfX,\wt0)
 \le\frac3p e^{-\theta(t-t_0)}
 \quad(t\in\mathbb Z_{\ge0}).
\end{equation}
Thus the integer
$T(\varepsilon)\defeq\lceil t_0+
\theta^{-1}\log(3/(p\varepsilon))\rceil$
satisfies $\Pr(\tau_{\mathcal M}>T(\varepsilon)\mid\bfX,\wt0)\le\varepsilon$.

To bound $T(\varepsilon)$, use \cref{eq:log-gaussian-parameter-bounds} to obtain
\begin{align*}
 \log(1/p)
 &=r\log(1/(1-q))+\frac{4b\sqrt{2M r}}a\\
 &\le C_1(1+x)\log(18/S)
       +128\sqrt{2MC_1}\sqrt{x(1+x)}\\
 &\le C_2(1+x).
\end{align*}
Hence
\[
 p\ge e^{-C_2(1+x)},\qquad
 \theta^{-1}\le C_3 e^{C_2(1+x)},\qquad
 t_0\le1+(18/S)\log(2Md).
\]
Here $-\log q\ge1-q$ and
$\max\{1,2Md/(r+1)\}\le2Md$.
Substituting these bounds and
$\log(3/(p\varepsilon))\le\log3+C_2(1+x)+\log(1/\varepsilon)$
into $T(\varepsilon)$, with at most two from the ceilings, proves
$T(\varepsilon)\le H_x(\varepsilon)$, with $H_x$ defined in
\cref{eq:log-gaussian-finite-horizon}. This proves the asserted tail bound.
All estimates hold on the same event $\mathcal E_X$, uniformly over
the initializer and $\varepsilon\in(0,1)$.
\end{proof}

\subsubsection{Proof of \texorpdfstring{\cref{thm:gaussian-log-main}}{Theorem \getrefnumber{thm:gaussian-log-main}}}
\label{app:gaussian-fast-proof}
\label{app:gaussian-fast-constants}
\label{app:gaussian-fast-main-proof}
For fixed $M,S,R$, use $C_1,C_2,C_3$ from
\cref{eq:log-gaussian-moment-constants}.
The theorem holds with
\begin{equation}\label{eq:log-gaussian-constants}
\begin{gathered}
 R_0\defeq2C_2,\qquad p\defeq C_2/R,\\
 \alpha\defeq2+\frac{18}{S}(1+\log(2M))
 +C_3 e^{C_2(1+1/R)}[1+\log3+C_2(1+1/R)],
\end{gathered}
\end{equation}
and the dimension threshold
\begin{equation}\label{eq:log-gaussian-cutoff}
 Q\defeq\max\{1/R_0,1/R\},\qquad
 C\defeq C_1(1+Q),\qquad
 d_0\defeq\left\lceil16C^2\log^2(4C)\right\rceil.
\end{equation}
Here $p$ is the exponent in Case~(\ref{cond:gaussian-polynomial}) of
\cref{thm:gaussian-log-main}; $R_0$ depends only on $M,S$, and
$\alpha,p,d_0$ only on $M,S,R$.
For fixed $S,R$, $R_0,p=O(M)$, $\log\alpha=O(M)$, and
$d_0=O(M^2\log^2(2M))$.

\begin{proof}
We prove the three conclusions by evaluating the horizon from
\cref{lem:log-gaussian-finite} under the three assumptions on $n$.
With $x=d^2/n$, recall that this horizon is
\[
 \begin{split}
 H_x(\varepsilon)
 &=2+\frac{18}{S}\log(2Md)\\
 &\quad+C_3e^{C_2(1+x)}
 [\log3+C_2(1+x)+\log(1/\varepsilon)].
 \end{split}
\]
The dependence on $n$ enters through $x$ and the factor $e^{C_2x}$.
We first verify that the stated $d_0$ ensures $n\ge16d$ and
$d\ge C_1^2(1+x)^2$, as required by that lemma.
Set $L_0=\log(4C)\ge1$ and $y_0=4CL_0$. Then
\[
 y_0-C(1+2\log y_0)=C(2L_0-1-2\log L_0)\ge0.
\]
Since $d\ge d_0$, we have $\sqrt d\ge y_0$.
Apply monotonicity of $y-C(1+2\log y)$ for $y\ge y_0$ at
$y=\sqrt d$ to obtain
\begin{equation}\label{eq:log-gaussian-cutoff-check}
 \sqrt d\ge C(1+\log d),\qquad \log d\ge1.
\end{equation}
In each applicable case, $x\le Q\log d$ and $C\ge2\sqrt Q$.
Using $(1+z)^2\ge4z$ with $z=\log d$ gives
\[
 d\ge C^2(1+\log d)^2\ge16Q\log d\ge16x,
\]
Thus $n\ge16d$, and
\[
 C_1(1+x)\le C_1(1+Q\log d)
 \le C(1+\log d)\le\sqrt d.
\]
This verifies $d\ge C_1^2(1+x)^2$ in \cref{lem:log-gaussian-finite}.
Its hitting-time bound therefore holds with probability at least
$1-2e^{-d/2}$ over $\bfX$, with the horizon recalled above, for every
initializer and every $\varepsilon\in(0,1)$.

In Case~(\ref{cond:gaussian-log-quadratic}), $x\le1/R$.
Using $\log(d/\varepsilon)\ge\max\{1,\log d,\log(1/\varepsilon)\}$ gives
\[
 \begin{aligned}
 2+\frac{18}{S}\log(2Md)
 &\le\left[2+\frac{18}{S}(1+\log(2M))\right]\log(d/\varepsilon),\\
 \log3+C_2(1+x)+\log(1/\varepsilon)
 &\le[1+\log3+C_2(1+1/R)]\log(d/\varepsilon).
 \end{aligned}
\]
Together with $e^{C_2(1+x)}\le e^{C_2(1+1/R)}$ and the stated
definition of $\alpha$, these inequalities yield
\[
 H_x(\varepsilon)\le\alpha\log(d/\varepsilon).
\]

In Case~(\ref{cond:gaussian-log-refined}), $x\le\log\log d/R_0$.
Take $\varepsilon=1/\log d$ and $y=\log d\ge1$. Since
$C_2x\le\frac12\log y$,
\[
 H_x(1/\log d)\le
 2+\frac{18}{S}(y+\log(2M))
 +C_3 e^{C_2}\sqrt y\,[\log3+C_2+\tfrac32\log y].
\]
For $A=\log3+C_2\ge3$, $\log y\le2(\sqrt y-1)$ gives
\[
 \sqrt y\,[A+\tfrac32\log y]
 \le\sqrt y\,[A+3(\sqrt y-1)]\le Ay.
\]
Therefore
\[
 H_x(1/\log d)
 \le\left[2+\frac{18}{S}(1+\log(2M))
       +C_3e^{C_2}(\log3+C_2)\right]\log d
 \le\alpha\log d.
\]

In Case~(\ref{cond:gaussian-polynomial}), $x\le\log d/R$ gives
$e^{C_2x}\le d^p$ and $C_2x\le p\log d$. Thus
\begin{align*}
 H_x(\varepsilon)
 &\le2+\frac{18}{S}\log(2Md)
 +C_3 e^{C_2}d^p[\log3+C_2+p\log d+\log(1/\varepsilon)]\\
 &\le\left[2+\frac{18}{S}(1+\log(2M))
       +C_3 e^{C_2}(1+\log3+C_2+p)\right]
       d^p\log(d/\varepsilon)\\
 &\le\alpha d^p\log(d/\varepsilon).
\end{align*}
Here $p=C_2/R$.
\end{proof}

\subsubsection{Comparison with the Gaussian lower bounds}
\label{app:gaussian-fast-tightness}
For fixed $\omega>0$ and $\hh0\ge\omega d$, averaging
\cref{thm:universal-lower} over $\bfX$ gives failure at most
$\exp\{-(1-S^2)\sqrt{\omega d}/(64M^2)\}$.
Together with Case~(\ref{cond:gaussian-log-refined}), this yields
$\tau_{\mathcal M}=\Theta(\log d)$ with joint failure at most
\[
 2e^{-d/2}+1/\log d+e^{-(1-S^2)\sqrt{\omega d}/(64M^2)}=O(1/\log d).
\]
For fixed $C>0$, Case~(\ref{cond:gaussian-log-quadratic}) with
$\varepsilon=d^{-C}$ gives a horizon $O(\log d)$ and joint failure
\[
 2e^{-d/2}+d^{-C}+e^{-(1-S^2)\sqrt{\omega d}/(64M^2)}=O(d^{-C}),
\]
where the constant in the horizon may depend on $C$.

For the polynomial comparison, fix an interior on-grid target
$\bfws\in\mathcal W^\circ$, as required by \cref{thm:gaussian-slow-main}.
For fixed $0<R_-\le R_+<\infty$, suppose
\[
 R_-\frac{d^2}{\log d}\le n\le R_+\frac{d^2}{\log d}.
\]
For the Gaussian lower bound in \cref{thm:gaussian-slow-main} with $R=1$, recall
\[
\begin{gathered}
 \rho=\min\left\{\frac1{256},\frac{1-S^2}{144M^2}
 \min\left\{\frac{S^2}{512(2+\sqrt2)^4},
             \frac1{32768(2+\log(2M))^2}\right\}\right\},\\
 c=\frac3{256}.
\end{gathered}
\]
For the upper bound in Case~(\ref{cond:gaussian-polynomial}) of
\cref{thm:gaussian-log-main} with $R=R_-$, the exponent is
$p=C_2/R_-$, with $C_2$ from \cref{eq:log-gaussian-moment-constants}.
For sufficiently large $d$, $\log d\ge R_+/\rho$ and
$d\le n\le\rho d^2$. Thus \cref{thm:gaussian-slow-main} applies with
$R=1$ and
\[
 \frac{\rho}{R_+}\log d\le k=\frac{\rho d^2}{n}
 \le\frac{\rho}{R_-}\log d.
\]
For every fixed nonoptimal initializer, it gives
$\tau_{\mathcal M}>d^{\rho/R_+}$ with failure at most $e^{-cd}+e^{-c\sqrt k}$.
Case~(\ref{cond:gaussian-polynomial}) with $R=R_-$ and $\varepsilon=d^{-1}$
gives a horizon $2\alpha d^p\log d\le d^{p+1}$ for sufficiently large $d$,
with failure at most $2e^{-d/2}+d^{-1}$. A union bound gives
\[
 \Pr\!\left(d^{\rho/R_+}<\tau_{\mathcal M}\le d^{p+1}\right)
 \ge1-e^{-cd}-e^{-c\sqrt k}-2e^{-d/2}-d^{-1}
 \ge1-e^{-c'\sqrt{\log d}}
\]
with $c'=\frac c2\sqrt{\rho/R_+}>0$ for sufficiently large $d$, over $\bfX$ and rounding.

\section{Rank-deficient Hessians}\label{app:main-lowrank}
\label{app:lowrank}
\label{app:offgrid-lowrank-results}

\subsection{Matrix estimates for a Haar random subspace}
\label{app:lowrank-matrix-tools}
\label{app:lowrank-geometry-proof}
The following two estimates are used in \cref{lem:lowrank-range-drift}.
The bound on $\sum_i A_{ii}^2$ controls the expected increase in the
objective caused by rounding. The lower bound on the sum of absolute
coordinates over any set of at least $d/4$ indices provides a lower
bound on the decrease in the objective after clipping.

\begin{lemma}\label{lem:lowrank-haar-geometry}
Fix $0<a\le b$ and integers $1\le r\le2^{-13}d$.
Let $\mathbf V$ consist of the first $r$ columns of
$\bfU\sim\operatorname{Unif}(\mathcal O(d))$.
With probability at least $1-52\sqrt{r/d}$ over $\mathbf V$,
every matrix
\begin{equation}\label{eq:lowrank-deformed-frame}
 \bfA=\frac dr\mathbf V\mathbf D\mathbf V^\top,
 \qquad a\bfI_r\preceq\mathbf D\preceq b\bfI_r,
\end{equation}
satisfies
\[
 \sum_{i=1}^d A_{ii}^2\le24b^2d,\qquad
 \sum_{i\in \mathcal{I}}|v_i|\ge2^{-8}\sqrt d\,\|\bfv\|_2
\]
for every $\bfv\in\operatorname{range}(\bfA)$ and $\mathcal{I}\subseteq[d]$ with $|\mathcal{I}|\ge d/4$.
\end{lemma}

\begin{proof}
We construct one event determined by the random subspace on which both
asserted inequalities hold for every allowed $\mathbf D$.
For the coordinate-sum inequality, we first obtain a bound on a finite
net of the unit sphere and then extend it to every unit vector.
The diagonal-square bound follows from a fourth-moment bound for a
Gaussian representation of the same subspace.

Let $\mathbf G\in\mathbb R^{r\times d}$ have independent standard Gaussian
entries and set $\mathbf H=\mathbf G\mathbf G^\top$.
Almost surely, $\mathbf H$ is positive definite and
$(\mathbf G^\top\mathbf H^{-1/2})^\top
(\mathbf G^\top\mathbf H^{-1/2})=\bfI_r$.
For every $\mathbf R\in\mathcal O(d)$, $\mathbf G\mathbf R$ has the same
distribution as $\mathbf G$, and its normalized transpose is
$\mathbf R^\top\mathbf G^\top\mathbf H^{-1/2}$.
Orthogonal invariance therefore implies that
$\mathbf G^\top\mathbf H^{-1/2}$ has the distribution of the first $r$
columns of a Haar orthogonal matrix \citep{meckes2019}.
We may consequently take $\mathbf V=\mathbf G^\top\mathbf H^{-1/2}$.
Set $\beta\defeq2^{-8}$ and $\rho\defeq2^{-13}$, suppose
$r\le\rho d$, and define
\[
 a_0\defeq\frac{\sqrt{\pi/2}}{32},\qquad
 \varepsilon_0\defeq\frac{\sqrt\pi}{128\sqrt6},\qquad
 u_+\defeq\sqrt{3/2}-1,\qquad u_-\defeq1-1/\sqrt2.
\]
The choice $\rho=2^{-13}$ satisfies
\[
 \rho\le\min\{u_+^2/4,u_-^2/4\},\qquad
 \rho\log(1+2/\varepsilon_0)\le1/1024.
\]
Apply \cref{lem:gaussian-spectrum} to
$\mathbf G^\top\in\mathbb R^{d\times r}$: the row and column
dimensions denoted by $n,d$ in that lemma are $d,r$ here.
Since $d\ge r$, both singular-value bounds apply, and
\[
 \|\mathbf G\|_2=s_{\max}(\mathbf G^\top),\qquad
 \lambda_{\min}(\mathbf H)=s_{\min}(\mathbf G^\top)^2.
\]
The bound $r/d\le\rho\le\min\{u_+^2/4,u_-^2/4\}$ gives
$u_+\sqrt d-\sqrt r\ge u_+\sqrt d/2>0$ and
$u_-\sqrt d-\sqrt r\ge u_-\sqrt d/2>0$.
The corresponding thresholds are
\[
 \begin{aligned}
  \sqrt d+\sqrt r+(u_+\sqrt d-\sqrt r)&=\sqrt{3d/2},\\
  \sqrt d-\sqrt r-(u_-\sqrt d-\sqrt r)&=\sqrt{d/2}.
 \end{aligned}
\]
Thus the upper and lower singular-value bounds give, respectively,
\begin{align*}
 \Pr\!\left(\|\mathbf G\|_2^2>3d/2\right)
 &\le\exp\!\left(-\frac{(u_+\sqrt d-\sqrt r)^2}{2}\right)
 \le e^{-du_+^2/8},\\
 \Pr\!\left(\lambda_{\min}(\mathbf H)<d/2\right)
 &\le\exp\!\left(-\frac{(u_-\sqrt d-\sqrt r)^2}{2}\right)
 \le e^{-du_-^2/8}.
\end{align*}
A union bound therefore gives
\begin{equation}\label{eq:lowrank-gaussian-spectrum}
 \|\mathbf G\|_2^2\le3d/2,\qquad
 \lambda_{\min}(\mathbf H)\ge d/2
\end{equation}
with failure at most $e^{-du_+^2/8}+e^{-du_-^2/8}$.
Let $\mathbf g_i\in\mathbb R^r$ denote the $i$-th column of $\mathbf G$.
The independent $Y_i\defeq\|\mathbf g_i\|_2^2\sim\chi_r^2$ satisfy
\[
 \mathbb E[Y_i^2]=r(r+2)\le3r^2,\qquad
 \operatorname{Var}(Y_i^2)=8r(r+2)(r+3)\le96r^3.
\]
Chebyshev's inequality therefore gives
\begin{equation}\label{eq:lowrank-fourth-moments}
 \Pr\!\left(\sum_i\|\mathbf g_i\|_2^4>6dr^2\right)
 \le\frac{32}{3dr}.
\end{equation}

Take an $\varepsilon_0$-net $\mathcal N$ of the unit sphere in
$\mathbb R^r$, with $|\mathcal N|\le(1+2/\varepsilon_0)^r$.
For each $\bfu_0\in\mathcal N$, the $\mathbf g_i^\top\bfu_0$ are
independent standard normals, so
\[
 \Pr(|\mathbf g_i^\top\bfu_0|<2a_0)
 \le\frac{4a_0}{\sqrt{2\pi}}=\frac1{16}.
\]
Hoeffding's inequality and a union bound give
\[
 \Pr\!\left(\exists\bfu_0\in\mathcal N:
 \bigl|\{i:|\mathbf g_i^\top\bfu_0|<2a_0\}\bigr|>3d/32\right)
 \le|\mathcal N|e^{-d/512}\le e^{-d/1024}.
\]
On the complementary event and $\|\mathbf G\|_2^2\le3d/2$, for each unit
$\bfu\in\mathbb R^r$ choose $\bfu_0\in\mathcal N$ with
$\|\bfu-\bfu_0\|_2\le\varepsilon_0$. Then

\[
 \bigl|\{i:|\mathbf g_i^\top(\bfu-\bfu_0)|\ge a_0\}\bigr|
 \le\frac{\|\mathbf G^\top(\bfu-\bfu_0)\|_2^2}{a_0^2}
 \le\frac{3d\varepsilon_0^2}{2a_0^2}
 =\frac d{32}.
\]
The triangle inequality consequently gives
\begin{equation}\label{eq:lowrank-small-coordinate-count}
 \sup_{\|\bfu\|_2=1}\bigl|\{i:|\mathbf g_i^\top\bfu|<a_0\}\bigr|
 \le d/8.
\end{equation}
Since $\mathbf D$ is positive definite and $\mathbf H^{-1/2}$ is
invertible,
\[
 \operatorname{range}(\bfA)=\operatorname{range}(\mathbf V)
 =\operatorname{range}(\mathbf G^\top).
\]
Every nonzero $\bfv\in\operatorname{range}(\bfA)$ can therefore be written
as $\bfv=\mathbf G^\top\bfu$ for some nonzero $\bfu\in\mathbb R^r$.
Apply \cref{eq:lowrank-small-coordinate-count} to
$\bfu/\|\bfu\|_2$. For every $\mathcal I\subseteq[d]$ with
$|\mathcal I|\ge d/4$, this gives
\[
 \bigl|\{i\in\mathcal I:|\mathbf g_i^\top\bfu|
             \ge a_0\|\bfu\|_2\}\bigr|
 \ge|\mathcal I|-d/8\ge d/8.
\]
Thus
\[
 \sum_{i\in \mathcal{I}}|v_i|
 \ge\frac{a_0 d}{8}\|\bfu\|_2
 \ge\frac{a_0}{8\sqrt{3/2}}\sqrt d\,\|\bfv\|_2
 =\frac{\sqrt{\pi/3}}{256}\sqrt d\,\|\bfv\|_2
 \ge\beta\sqrt d\,\|\bfv\|_2.
\]
For $\bfv=\bfzero$ the inequality is immediate. On
$\{\lambda_{\min}(\mathbf H)\ge d/2,\ \sum_i\|\mathbf g_i\|_2^4\le6dr^2\}$,
the projector $\mathbf P\defeq\mathbf V\mathbf V^\top$ satisfies
\[
 P_{ii}=\mathbf g_i^\top\mathbf H^{-1}\mathbf g_i
 \le\frac2d\|\mathbf g_i\|_2^2,\qquad
 \sum_iP_{ii}^2\le\frac{24r^2}{d}.
\]
For every $\mathbf D$ in \cref{eq:lowrank-deformed-frame},
$A_{ii}\le(bd/r)P_{ii}$, proving $\sum_iA_{ii}^2\le24b^2d$.

Set
\[
 \begin{aligned}
 \mathcal E\defeq\bigl\{&\textstyle\sum_iP_{ii}^2\le24r^2/d,\quad
 \textstyle\sum_{i\in \mathcal{I}}|v_i|\ge\beta\sqrt d\|\bfv\|_2\\
 &\text{for all }\bfv\in\operatorname{range}(\mathbf V)
 \text{ and }\mathcal{I}\subseteq[d]\text{ with }|\mathcal{I}|\ge d/4\bigr\}.
 \end{aligned}
\]
The event $\mathcal E$ depends only on $\mathbf V$.
By a union bound and $u_+^2/8,u_-^2/8\ge1/1024$,
\begin{equation}\label{eq:lowrank-frame-failure}
 \Pr(\mathcal E^c)
 \le3e^{-d/1024}+\frac{32}{3dr}
 \le\left(3\sqrt{512/e}+\frac{32}{3}\right)\sqrt{\frac rd}
 \le52\sqrt{\frac rd}.
\end{equation}
Here $\sqrt d\,e^{-d/1024}\le\sqrt{512/e}$ and
$1/(dr)\le\sqrt{r/d}$ for $d,r\ge1$.

\end{proof}

\subsection{Objective drift and stopped trajectories}

The next two lemmas control objective decrease and changes in Hamming
distance for a fixed Hessian. They are used in
\cref{app:lowrank-proof}.

\subsubsection{Objective drift on the matrix range}
\label{app:lowrank-drift-proof}

\begin{lemma}\label{lem:lowrank-range-drift}
Set $\beta\defeq2^{-8}$ and
$\chi\defeq\beta^2/(1+\sqrt2\,S\beta)$. Suppose that
\begin{equation}\label{eq:lowrank-matrix-inputs}
 \sum_{i\in \mathcal{I}}|v_i|\ge\beta\sqrt d\,\|\bfv\|_2
 \quad\text{for every }\bfv\in\operatorname{range}(\bfA)
 \text{ and }\mathcal{I}\subseteq[d]\text{ with }|\mathcal{I}|\ge d/4.
\end{equation}
Assume that at least $d/2$ coordinates of $\wt0$ belong to
$\mathcal G^\circ$. Define the cumulative number of coordinate changes by
\begin{equation}\label{eq:lowrank-count}
 C_t\defeq\sum_{j=0}^{t-1}\|\wt{j+1}-\wt j\|_0
\end{equation}
and the stopping time by
\begin{equation}\label{eq:lowrank-objective-stop}
 \sigma\defeq\inf\left\{t\ge0:C_t\ge d/4
 \text{ or }f(\wt t)>\Delta^2\lambda_{\max}(\bfA)d\right\}.
\end{equation}
On $\{t<\sigma\}$,
\[
 \mathbb E[f(\wt{t+1})\mid\mathcal F_t]\le q_1f(\wt t)+A_1,
 \qquad
 \mathbb E[\|\wt{t+1}-\wt t\|_0\mid\mathcal F_t]
 \le B_1\sqrt{f(\wt t)},
\]
where
\begin{equation}\label{eq:lowrank-uniform-drift}
 q_1=1-\frac{\chi\eta(2-S)\lambda_{\min}(\bfA;\operatorname{range}(\bfA))}{2},\qquad
 A_1=\frac{\eta\Delta^2\sum_i A_{ii}^2}{4(2-S)},\qquad
 B_1=\frac S\Delta\sqrt{\frac{2d}{\lambda_{\max}(\bfA)}}.
\end{equation}
These coefficients satisfy $q_1\in(0,1)$ and $A_1,B_1\ge0$.
\end{lemma}

\begin{proof}
We first show that the clipped gradient step decreases the objective by
at least a fixed multiple of $\eta\|\nabla f(\wt t)\|_2^2$.
We then bound the increase caused by rounding and the expected number of
coordinates changed by this step. The condition $t<\sigma$ ensures that
enough initially interior coordinates remain unchanged and that the
objective is below the threshold used to control clipping.

Condition on a history with $t<\sigma$ and write
$\bfw\defeq\wt t$, $\bfg\defeq\bfA(\bfw-\bfws)$, and $F\defeq f(\bfw)$.
If $\bfg=\bfzero$, then $F=0$ and the claim is immediate. Assume $\bfg\ne\bfzero$.
At most $C_t<d/4$ coordinates have changed by time $t$.
At least $d/2$ coordinates were initially interior, so more than $d/4$
of them are still unchanged and interior.
Let $\mathcal{I}$ be this set and put $s\defeq|\mathcal{I}|$; then $d/4<s\le d$.
Since $\bfg\in\operatorname{range}(\bfA)$,
\cref{eq:lowrank-matrix-inputs} gives
$\sum_{i\in \mathcal{I}}|g_i|\ge\beta\sqrt d\,\|\bfg\|_2$.

Write the clipped point as
$\bar{\bfw}\defeq\Pi(\bfw-\eta\bfg)=\bfw-\eta\mathbf D_t\bfg$,
where $\mathbf D_t\defeq\operatorname{diag}(d_1,\ldots,d_d)$,
$0\le d_i\le1$, and $d_i=1$ when $g_i=0$.
Set $R_t\defeq\bfg^\top\mathbf D_t\bfg$.
The quadratic expansion, $\bfA\preceq\lambda_{\max}(\bfA)\bfI_d$,
and $\mathbf D_t^2\preceq\mathbf D_t$ give
\begin{align*}
 f(\bar{\bfw})
 &=F-\eta R_t+\frac{\eta^2}{2}
       (\mathbf D_t\bfg)^\top\bfA(\mathbf D_t\bfg)\\
 &\le F-\eta R_t+
       \frac{\eta^2\lambda_{\max}(\bfA)}{2}\|\mathbf D_t\bfg\|_2^2\\
 &\le F-\frac{\eta(2-S)}2R_t.
\end{align*}
Thus it suffices to bound $R_t$ below in terms of $\|\bfg\|_2^2$.
Each coordinate in $\mathcal{I}$ is at least $\Delta$ from either endpoint of the
box. Hence, for $i\in \mathcal{I}$ and $g_i\ne0$,
\[
 d_i\ge\min\left\{1,\frac{\Delta}{\eta|g_i|}\right\},
 \qquad d_i^{-1}\le1+\frac{\eta|g_i|}{\Delta}.
\]
With $u\defeq\sum_{i\in \mathcal{I}}|g_i|$, Cauchy--Schwarz gives
\[
 u^2\le\left(\sum_{i\in \mathcal{I}}d_ig_i^2\right)
 \left(\sum_{\substack{i\in \mathcal{I}\\g_i\ne0}}d_i^{-1}\right)
 \le R_t(s+\eta u/\Delta).
\]
The function $u^2/(s+\eta u/\Delta)$ is increasing for $u\ge0$.
Also, $F\le\Delta^2\lambda_{\max}(\bfA)d$ before $\sigma$, and thus
$\|\bfg\|_2\le\sqrt{2\lambda_{\max}(\bfA)F}\le\sqrt2\,\Delta \lambda_{\max}(\bfA)\sqrt d$.
Using \cref{eq:lowrank-matrix-inputs} yields
\begin{equation}\label{eq:lowrank-retained-descent}
 R_t\ge\frac{\beta^2d\|\bfg\|_2^2}
 {s+(\eta/\Delta)\beta\sqrt d\|\bfg\|_2}
 \ge\frac{\beta^2}{1+\sqrt2\,S\beta}\|\bfg\|_2^2
 =\chi\|\bfg\|_2^2.
\end{equation}
Here the second inequality uses $s\le d$ and
$\eta\lambda_{\max}(\bfA)=S$.

Let $\boldsymbol\xi\defeq\wt{t+1}-\bar{\bfw}$.
Conditional on the history, its coordinates are independent and centered.
The scalar rounding bounds in \cref{lem:scalar-rounding} imply
\[
 \mathbb E[\xi_i^2\mid\mathcal F_{t}]
 \le\Delta|\bar w_i-w_i|=\Delta\eta d_i|g_i|.
\]
Cauchy--Schwarz gives
\[
 \sum_i A_{ii}d_i|g_i|
 \le\sqrt{\left(\sum_i A_{ii}^2d_i\right)R_t}
 \le\sqrt{\left(\sum_i A_{ii}^2\right)R_t}.
\]
The linear term in the quadratic expansion has conditional expectation
zero, and the mixed second moments vanish by independence. Consequently,
\begin{align*}
 \mathbb E[f(\wt{t+1})\mid\mathcal F_{t}]
 &=f(\bar{\bfw})+\frac12\sum_iA_{ii}\mathbb E[\xi_i^2\mid\mathcal F_{t}]\\
 &\le F-\frac{\eta(2-S)}2R_t
       +\frac{\eta\Delta}{2}\sqrt{\left(\sum_i A_{ii}^2\right)R_t}\\
 &\le F-\frac{\eta(2-S)}4R_t
       +\frac{\eta\Delta^2\sum_i A_{ii}^2}{4(2-S)}\\
 &\le\left(1-\frac{\chi\eta(2-S)\lambda_{\min}(\bfA;\operatorname{range}(\bfA))}{2}\right)F
       +\frac{\eta\Delta^2\sum_i A_{ii}^2}{4(2-S)}.
\end{align*}
The third line follows by completing the square in $\sqrt{R_t}$ and
bounds the rounding term by
$\eta(2-S)R_t/4+
\eta\Delta^2\sum_i A_{ii}^2/(4(2-S))$.
For the last line, \cref{eq:lowrank-retained-descent} and the spectral
decomposition give
\[
 R_t\ge\chi\|\bfg\|_2^2
 \ge2\chi\lambda_{\min}(\bfA;\operatorname{range}(\bfA))F.
\]
The latter inequality remains valid for singular $\bfA$ because both
$F$ and $\|\bfg\|_2^2$ depend only on the component of
$\bfw-\bfws$ in $\operatorname{range}(\bfA)$.
Moreover, $0<\lambda_{\min}(\bfA;\operatorname{range}(\bfA))/\lambda_{\max}(\bfA)\le1$,
$0<S(2-S)<1$, and $0<\chi<1$ imply $q_1\in(0,1)$.
For the coordinate-change bound, the current coordinate $w_i$ is a
grid point. The scalar rounding formula gives
$\Pr(w_i^{(t+1)}\ne w_i\mid\mathcal F_t)
\le|\bar w_i-w_i|/\Delta$.
Summing over the coordinates and using
$\|\bfg\|_2^2\le2\lambda_{\max}(\bfA)F$ yields
\[
 \mathbb E[\|\wt{t+1}-\wt t\|_0\mid\mathcal F_{t}]
 \le\frac1\Delta\sum_i|\bar w_i-w_i|
 \le\frac\eta\Delta\|\bfg\|_1
 \le\frac S\Delta\sqrt{\frac{2d}{\lambda_{\max}(\bfA)}}\sqrt F.
\]
\end{proof}

\subsubsection{Objective decrease and Hamming-distance control}
\label{app:lowrank-stopped-proof}

\begin{lemma}\label{lem:lowrank-stopped-visit}
Fix $\bfA$ and $\wt0$, and let $\sigma$ be the stopping time in
\cref{eq:lowrank-objective-stop}.
All probabilities and expectations in this lemma are over rounding.
Suppose that $q_1\in(0,1)$ and $A_1,B_1\ge0$ satisfy, on $\{t<\sigma\}$,
\begin{equation}\label{eq:lowrank-stopped-hypotheses}
 \mathbb E[f(\wt{t+1})\mid\mathcal F_t]\le q_1f(\wt t)+A_1,
 \qquad
 \mathbb E[\|\wt{t+1}-\wt t\|_0\mid\mathcal F_t]
 \le B_1\sqrt{f(\wt t)}.
\end{equation}
For $0<m<d/4$, $\varepsilon>0$ with
$\varepsilon\ge2A_1/(1-q_1)$, and integers $0\le s\le T$,
\begin{align}\label{eq:lowrank-stopped-bound}
 &\Pr\!\left(
 \max_{0\le t\le T}|\hh t-\hh0|\le m,
 \quad\min_{0\le t\le s}f(\wt t)\le\varepsilon\right)\notag\\
 &\quad\ge1-\frac{B_1}{m}\left(
 \frac{\sqrt{f(\wt0)}}{1-\sqrt{q_1}}
 +T\sqrt{\frac{A_1}{1-q_1}}\right)\notag\\
 &\hspace{25mm}-\frac{f(\wt0)+A_1T}{\Delta^2\lambda_{\max}(\bfA)d}
 -\frac{f(\wt0)}{\varepsilon}\left(\frac{1+q_1}{2}\right)^s.
\end{align}
\end{lemma}

\begin{proof}
The three subtracted terms bound, in order, the probabilities of more
than $m$ coordinate changes by time $T$ before stopping, an objective
value above the stopping threshold by time $T$, and remaining above
objective value $\varepsilon$ through time $s$ without stopping.
Excluding the first two events ensures that the drift assumptions apply
throughout $0,\ldots,T$; excluding the third then gives the required
objective value.

Write $F_t\defeq f(\wt t)$ and
$F_{\max}\defeq\Delta^2\lambda_{\max}(\bfA)d$, and define
\[
 N_t\defeq\|\wt{t+1}-\wt t\|_0,\qquad
 \nu\defeq\inf\{t\ge0:C_t\ge d/4\},\qquad
 \zeta\defeq\inf\{t\ge0:F_t>F_{\max}\}.
\]
Then $C_t=\sum_{j=0}^{t-1}N_j$ and $\sigma=\nu\wedge\zeta$.
If $F_0>F_{\max}$, the right-hand side of
\cref{eq:lowrank-stopped-bound} is negative and the claim is immediate.
We may therefore assume $F_0\le F_{\max}$.
The triangle inequality for Hamming distance gives
$|h(\bfu)-h(\bfw)|\le\|\bfu-\bfw\|_0$, and hence
\begin{equation}\label{eq:lowrank-count-hamming}
 |\hh t-\hh0|\le C_t.
\end{equation}
Define
\[
 \begin{gathered}
 \tau_\varepsilon\defeq\inf\{t\ge0:F_t\le\varepsilon\},
 \qquad Q_1\defeq(1+q_1)/2,\\
 \mathcal E_1\defeq\{C_{T\wedge\sigma}>m\},\qquad
 \mathcal E_2\defeq\{\zeta\le T,\ \zeta\le\nu\},\qquad
 \mathcal E_3\defeq\{\sigma>s,\ \tau_\varepsilon>s\}.
 \end{gathered}
\]
Since $m<d/4$, $\{\nu\le T,\nu<\zeta\}\subseteq \mathcal E_1$, so
$\{\sigma\le T\}\subseteq \mathcal E_1\cup \mathcal E_2$.
Outside $\mathcal E_1\cup\mathcal E_2$, we have $\sigma>T$ and
$C_T=C_{T\wedge\sigma}\le m$. Thus
\cref{eq:lowrank-count-hamming} bounds the Hamming-distance change at
every time up to $T$. Since $s\le T$, the additional exclusion of
$\mathcal E_3$ implies $\tau_\varepsilon\le s$.
It remains to bound the probabilities of these three events.

First, nonnegativity gives
\begin{align*}
 \mathbb E[F_{t+1}\indc\{\sigma>t+1\}\mid\mathcal F_{t}]
 &\le\indc\{\sigma>t\}\mathbb E[F_{t+1}\mid\mathcal F_{t}]\\
 &\le q_1F_t\indc\{\sigma>t\}+A_1\indc\{\sigma>t\}.
\end{align*}
Taking expectations and iterating the resulting scalar recurrence yields
\begin{equation}\label{eq:lowrank-killed-objective}
 \mathbb E[F_t\indc\{\sigma>t\}]
 \le q_1^tF_0+\frac{A_1}{1-q_1}.
\end{equation}
By the definition of $C_t$,
\[
 C_{T\wedge\sigma}
 =\sum_{j=0}^{T-1}\indc\{j<\sigma\}N_j.
\]
Thus Cauchy--Schwarz and \cref{eq:lowrank-stopped-hypotheses} give
\begin{align*}
 \mathbb E[C_{T\wedge\sigma}]
 &\le B_1\sum_{j<T}\mathbb E[\indc\{j<\sigma\}\sqrt{F_j}]\\
 &\le B_1\sum_{j<T}\sqrt{\mathbb E[F_j\indc\{j<\sigma\}]}\\
 &\le B_1\left(\frac{\sqrt{F_0}}{1-\sqrt{q_1}}
                  +T\sqrt{\frac{A_1}{1-q_1}}\right).
\end{align*}
Here we used $\sqrt{a+b}\le\sqrt a+\sqrt b$ and summed
$\sum_{j<T}q_1^{j/2}\le(1-\sqrt{q_1})^{-1}$.
Markov's inequality gives
$\Pr(\mathcal E_1)\le\mathbb E[C_{T\wedge\sigma}]/m$.

Second, the drift inequality and $q_1<1$ imply
$\mathbb E[F_{t+1}-F_t\mid\mathcal F_t]\le A_1$ on $\{t<\sigma\}$.
For the stopped process,
\[
 F_{(t+1)\wedge\sigma}-F_{t\wedge\sigma}
 =\indc\{t<\sigma\}(F_{t+1}-F_t),\qquad
 \mathbb E[F_{T\wedge\sigma}]\le F_0+A_1T.
\]
On $\mathcal E_2$, $F_{T\wedge\sigma}>F_{\max}$, also if $\zeta=0$ or
$\zeta=\nu$. Therefore
\[
 \Pr(\mathcal E_2)\le\frac{F_0+A_1T}{F_{\max}}.
\]
Finally, before $\sigma\wedge\tau_\varepsilon$ we have
$F_t>\varepsilon\ge2A_1/(1-q_1)$, so
\[
 q_1F_t+A_1
 \le q_1F_t+\frac{1-q_1}{2}F_t
 =Q_1F_t.
\]
Thus the additive drift bound becomes a multiplicative contraction
until the objective reaches $\varepsilon$ or the trajectory stops.
Apply \cref{lem:stopped-contraction} with $Z_t=F_t$,
$\tau=\sigma\wedge\tau_\varepsilon$, $a=\varepsilon$, and $q=Q_1$ to obtain
\[
 \mathbb E[F_s\indc\{\sigma>s,\ \tau_\varepsilon>s\}]
 \le Q_1^sF_0,
 \qquad
 \Pr(\mathcal E_3)\le\frac{F_0}{\varepsilon}Q_1^s.
\]
A union bound proves \cref{eq:lowrank-stopped-bound}.
\end{proof}

\subsection{Proof of \texorpdfstring{\cref{thm:lowrank-visit-main}}{Theorem \getrefnumber{thm:lowrank-visit-main}}}
\label{app:lowrank-proof}
\label{app:lowrank-constants}
We will show that, with the probability stated in the theorem, the
objective reaches $\ell\Delta^2r$ by time $t_\star$ while the Hamming
distance changes by at most $\min\{\omega/2,1/8\}d$ through time $T$.
\Cref{lem:lowrank-haar-geometry} supplies the matrix estimates needed by
\cref{lem:lowrank-range-drift} to control the objective and the number
of coordinate changes in one step. We apply
\cref{lem:lowrank-stopped-visit} conditionally on $\bfU$ and average
over $\bfU$ to obtain the joint probability bound. The initial
separation then gives the Hamming-distance conclusion of the theorem.

For $M\ge2$, $0<a\le b$, and $\omega\in(0,1]$, define
\begin{equation}\label{eq:lowrank-drift-constants}
\begin{gathered}
 \rho\defeq2^{-13},\qquad
 \chi\defeq\frac{1}{2^{16}+2^8\sqrt2\,S},\qquad
 \alpha\defeq\frac{8b}{\chi S(2-S)a},\qquad
 \ell\defeq\frac{24b^2}{\chi(2-S)^2a},\\
 c\defeq52+
 \max\left\{\frac2\omega,8\right\}
 \left(\frac{8M(b/a)}{\chi(2-S)}
       +\frac{2\sqrt6\,S(b/a)}{\sqrt\chi(2-S)}\right)
 +M\left(\frac{2b}{a}+\frac{b}{2\ell}\right)
 +\frac{6S(b/a)^2}{2-S}.
\end{gathered}
\end{equation}
Here $\alpha,\ell$ depend only on $S,a,b$, and $c=O(M)$ for fixed $S,a,b,\omega$.

\begin{proof}[Proof of \cref{thm:lowrank-visit-main}]
Fix the on-grid target and initializer as in the theorem before drawing
$\bfU$. By \cref{lem:gaussian-unique},
$\ker(\bfA)\cap(\mathcal W-\mathcal W)=\{\bfzero\}$ almost surely.
Hence $\mathcal M=\{\bfws\}$ and
$\hh0=\|\wt0-\bfws\|_0\ge\omega d$ almost surely; in particular,
the initial Hamming distance equals a fixed value almost surely. Put
\[
 \delta=\min\{\omega/2,1/8\},\qquad
 t_\star=\left\lceil\alpha\log\frac{2d}{r}\right\rceil.
\]
Write $F_t=f(\wt t)$.
Let $\mathbf V$ be the first $r$ columns of $\bfU$ and set
$\mathbf D\defeq\operatorname{diag}(r\lambda_1/d,\ldots,r\lambda_r/d)$.
Then $\bfA=(d/r)\mathbf V\mathbf D\mathbf V^\top$ and
$a\bfI_r\preceq\mathbf D\preceq b\bfI_r$.
Define
\[
 \begin{aligned}
 \mathcal E\defeq\bigl\{&\sum_i A_{ii}^2\le24b^2d,\quad
 \textstyle\sum_{i\in \mathcal{I}}|v_i|\ge2^{-8}\sqrt d\,\|\bfv\|_2\\
 &\text{for all }\bfv\in\operatorname{range}(\bfA),\ \mathcal{I}\subseteq[d]
 \text{ with }|\mathcal{I}|\ge d/4\bigr\}.
 \end{aligned}
\]
By \cref{lem:lowrank-haar-geometry}, $\Pr(\mathcal E^c)\le52\sqrt{r/d}$.
Rotational invariance and Cauchy--Schwarz give
\begin{equation}\label{eq:lowrank-initial-moments}
\begin{gathered}
 \mathbb E[\bfA]=\frac{\operatorname{tr}(\bfLambda)}d\bfI_d\preceq b\bfI_d,
 \qquad
 \mathbb E[F_0]\le\frac b2\|\wt0-\bfws\|_2^2\le2bM^2\Delta^2d,\\
 \mathbb E[\sqrt{F_0}]\le\sqrt{\mathbb E[F_0]}\le\sqrt{2b}\,M\Delta\sqrt d.
\end{gathered}
\end{equation}

On $\mathcal E$, \cref{lem:lowrank-range-drift} gives the conditional
bounds required by \cref{lem:lowrank-stopped-visit}.
Write $F_{\max}=\Delta^2\lambda_{\max}(\bfA)d$ and apply the latter lemma with
\[
 m=\delta d,\qquad \varepsilon=\ell\Delta^2r,\qquad
 s=t_\star=\left\lceil\alpha\log\frac{2d}{r}\right\rceil.
\]
The definition of $\delta$ gives $0<m<d/4$, and the theorem assumes
$s\le T$. The coefficients supplied by \cref{lem:lowrank-range-drift} are
\[
 \begin{gathered}
 q_1=1-\frac{\chi\eta(2-S)\lambda_{\min}(\bfA;\operatorname{range}(\bfA))}{2},\\
 A_1=\frac{\eta\Delta^2\sum_i A_{ii}^2}{4(2-S)},\qquad
 B_1=\frac S\Delta\sqrt{\frac{2d}{\lambda_{\max}(\bfA)}}.
 \end{gathered}
\]
The required inequality $\varepsilon\ge2A_1/(1-q_1)$ follows from
\[
 \frac{2A_1}{1-q_1}
 =\frac{\Delta^2\sum_i A_{ii}^2}{\chi(2-S)^2\lambda_{\min}(\bfA;\operatorname{range}(\bfA))}
 \le\frac{24b^2\Delta^2r}{\chi(2-S)^2a}
 =\ell\Delta^2r.
\]
Moreover, with $Q_1\defeq(1+q_1)/2$,
\begin{equation}\label{eq:lowrank-time-evaluation}
 1-Q_1=\frac{\chi S(2-S)\lambda_{\min}(\bfA;\operatorname{range}(\bfA))}{4\lambda_{\max}(\bfA)}
 \ge\frac{\chi S(2-S)a}{4b},\qquad
 Q_1^{t_\star}\le\left(\frac{r}{2d}\right)^2.
\end{equation}
Indeed, $Q_1^{t_\star}\le e^{-(1-Q_1)t_\star}$, and the choice of
$\alpha$ makes $(1-Q_1)t_\star\ge2\log(2d/r)$.

The coefficients $q_1,B_1$ are deterministic and $A_1$ is uniformly
bounded on $\mathcal E$. For $Z\in\{F_0,\sqrt{F_0}\}$,
$\mathbb E[\indc\{\mathcal E\}Z]\le\mathbb E[Z]$. Write $x\defeq r/d$.
Using $1/(1-\sqrt{q_1})\le2/(1-q_1)$ and
\cref{eq:lowrank-initial-moments}, the terms involving $B_1$ in
\cref{eq:lowrank-stopped-bound} satisfy
\begin{align*}
 \mathbb E\!\left[\indc\{\mathcal E\}
 \frac{B_1\sqrt{F_0}}{\delta d(1-\sqrt{q_1})}\right]
 &\le\frac{8M\sqrt{b\lambda_{\max}(\bfA)}}{\delta\chi(2-S)\lambda_{\min}(\bfA;\operatorname{range}(\bfA))}
 \le\frac{8M(b/a)}{\delta\chi(2-S)}\sqrt x,\\
 \frac{B_1T}{\delta d}\sqrt{\frac{A_1}{1-q_1}}
 &=\frac{ST}{\delta d}
 \sqrt{\frac{d\sum_i A_{ii}^2}
 {\chi(2-S)^2\lambda_{\max}(\bfA)\lambda_{\min}(\bfA;\operatorname{range}(\bfA))}}
 \le\frac{2\sqrt6\,S(b/a)}{\delta\sqrt\chi(2-S)}xT.
\end{align*}
The remaining terms satisfy
\begin{align*}
 \mathbb E\!\left[\indc\{\mathcal E\}
 \frac{F_0+A_1T}{F_{\max}}\right]
 &\le2(b/a)M^2x+\frac{6S(b/a)^2}{2-S}x^2T,\\
 \mathbb E\!\left[\indc\{\mathcal E\}
 \frac{F_0}{\ell\Delta^2r}Q_1^{t_\star}\right]
 &\le\frac{bM^2}{2\ell}x.
\end{align*}
Here $\lambda_{\max}(\bfA),\lambda_{\min}(\bfA;\operatorname{range}(\bfA))\ge ad/r$, $\lambda_{\max}(\bfA)\le bd/r$, and
$\sum_i A_{ii}^2\le24b^2d$ on $\mathcal E$.
Adding $\Pr(\mathcal E^c)$ to \cref{eq:lowrank-stopped-bound} gives
\begin{align}\label{eq:lowrank-general-budget}
 &\Pr\!\left(
 \max_{0\le t\le T}|\hh t-\hh0|\le\delta d,
 \quad\min_{0\le t\le t_\star}F_t\le\ell\Delta^2r\right)\notag\\
 &\quad\ge1-52\sqrt x
 -\frac{8M(b/a)}{\delta\chi(2-S)}\sqrt x
 -\frac{2\sqrt6\,S(b/a)}{\delta\sqrt\chi(2-S)}xT\notag\\
 &\hspace{25mm}
 -\left(2(b/a)+\frac{b}{2\ell}\right)M^2x
 -\frac{6S(b/a)^2}{2-S}x^2T.
\end{align}
If $M\sqrt x<1$, then $M^2x\le M\sqrt x$ and $x^2T\le xT$,
so the failure is at most $c(\sqrt x+xT)$ with
\cref{eq:lowrank-drift-constants}. If $M\sqrt x\ge1$, the claimed
probability lower bound is nonpositive because $c\ge M$, and hence
holds as well.
Thus the event in \cref{eq:lowrank-general-budget} has probability
at least $1-c(\sqrt{r/d}+rT/d)$.
On the event just bounded,
\[
 \min_{0\le t\le t_\star}f(\wt t)\le\ell\Delta^2r,\qquad
 \hh t\ge\hh0-\delta d\ge\hh0/2>0
 \quad(0\le t\le T).
\]
This proves the theorem and also gives $\tau_{\mathcal M}>T$.
\end{proof}

\subsection{Proof of \texorpdfstring{\cref{cor:gaussian-few-main}}{Corollary \getrefnumber{cor:gaussian-few-main}}}
\label{app:gaussian-lowrank-proof}
\label{app:gaussian-lowrank-corollary-proof}

\paragraph{Constants.}
\label{app:gaussian-lowrank-constants}

For this Gaussian specialization, define
\begin{equation}\label{eq:lowrank-gaussian-constants}
\begin{gathered}
 \rho\defeq2^{-13},\qquad
 \chi\defeq\frac1{2^{16}+2^8\sqrt2\,S},\qquad
 \alpha\defeq\frac{72}{\chi S(2-S)},\qquad
 \ell\defeq\frac{486}{\chi(2-S)^2},\\
 c\defeq57+
 \max\left\{\frac2\omega,8\right\}
 \left(\frac{72M}{\chi(2-S)}
       +\frac{18\sqrt6\,S}{\sqrt\chi(2-S)}\right)
 +M\left(18+\frac9{8\ell}\right)
 +\frac{486S}{2-S}.
\end{gathered}
\end{equation}
Here $\alpha,\ell$ depend only on $S$, and
$c=O(M)$ for fixed $S,\omega$.

Set $t_\star=\lceil\alpha\log(2d/n)\rceil$.

\begin{proof}[Proof of \cref{cor:gaussian-few-main}]
By \cref{lem:lowrank-gaussian-representation}, the $n$ nonzero eigenvalues
belong to $[d/(4n),9d/(4n)]$ except on an event of probability at most
$2e^{-d/32}$. For every $\mathbf Q\in\mathcal O(d)$,
$\bfX\mathbf Q\stackrel{\mathrm d}=\bfX$, so the distribution of
$\bfA=\bfX^\top\bfX/n$ is invariant under orthogonal conjugation.
Consequently, $\bfA\stackrel{\mathrm d}=\bfU\bfLambda\bfU^\top$, where
$\bfLambda$ lists the $n$ positive eigenvalues followed by zeros,
and $\bfU$ is Haar distributed independently of $\bfLambda$
\citep{meckes2019}.
Conditional on $\bfLambda$, $\bfU$ therefore remains Haar distributed.
For every spectrum in the stated interval, apply
\cref{thm:lowrank-visit-main} with $r=n$, $a=1/4$, and $b=9/4$.
Substituting these values into \cref{eq:lowrank-drift-constants}
gives the time and objective coefficients in
\cref{eq:lowrank-gaussian-constants}, and the failure coefficient $c-5$.
The bound is uniform over the allowed spectra. Averaging the conditional
probability and adding the spectral failure probability yields
\begin{align}\label{eq:lowrank-gaussian-finite}
 &\Pr\!\left(
 \min_{0\le t\le t_\star}f(\wt t)\le\ell\Delta^2n,
 \quad\min_{0\le t\le T}\hh t\ge\frac{\hh0}{2}\right)\notag\\
 &\quad\ge1-(c-5)
 \left(\sqrt{\frac nd}+\frac{nT}{d}\right)-2e^{-d/32}.
\end{align}
Since $n\ge1$ and
\[
 2e^{-d/32}\le\frac8{\sqrt e}\sqrt{\frac nd}
 \le5\sqrt{\frac nd},
\]
the total failure probability is at most $c(\sqrt{n/d}+nT/d)$.
Since $\hh0\ge\omega d>0$, the same event gives
$\hh t\ge\hh0/2>0$ for every integer $0\le t\le T$, and hence
$\tau_{\mathcal M}>T$.
\end{proof}
\section{Off-grid targets}\label{app:offgrid}\label{app:main-offgrid}
\label{app:offgrid-supporting}
For any $\bfw,\bfv\in\mathcal W$, the displacement from $\bfv$ before rounding is
\begin{equation}\label{eq:offgrid-affine-update}
 \bfw-\eta\bfA(\bfw-\bfws)-\bfv
 =\bfJ(\bfw-\bfv)-\eta\bfA(\bfv-\bfws).
\end{equation}
Applying \cref{eq:scalar-rounding-mismatch} coordinatewise gives
\begin{equation}\label{eq:offgrid-actual-mean}
 \begin{aligned}
 \bar h_{\bfv}(\bfw)&\defeq
 \mathbb E[\|\wt1-\bfv\|_0\mid\bfA,\wt0=\bfw]\\
 &=\sum_{i=1}^d\min\left\{1,
 \frac{|\Pi(w_i-\eta[\bfA(\bfw-\bfws)]_i)-v_i|}{\Delta}\right\}.
 \end{aligned}
\end{equation}
Conditional on $\mathcal F_t$, $\|\wt{t+1}-\bfv\|_0$ is a sum of
independent Bernoulli variables with mean $\bar h_{\bfv}(\wt t)$.
Conditioning on $\wt0=\bfw$ denotes the transition law from $\bfw$.
Moreover, for $u\in\mathbb R$ and $g\in\mathcal G$,
$\sr(u)=g$ almost surely if and only if $\Pi(u)=g$.
Thus $\bfv$ is absorbing if and only if
\begin{equation}\label{eq:offgrid-absorption}
 \Pi\bigl(\bfv-\eta\bfA(\bfv-\bfws)\bigr)=\bfv.
\end{equation}
If $\bfv\in\mathcal W^\circ$, this is equivalent to
$\bfA(\bfv-\bfws)=\bfzero$.

\subsection{\texorpdfstring{Grid minimizers with few boundary coordinates}{Grid minimizers with few boundary coordinates}}\label{app:offgrid-persistence}

\subsubsection{A conditional-mean bound for the set of grid minimizers}
\label{app:finite-reference-amplification}

\begin{lemma}\label{lem:finite-reference-amplification}
\label{prop:offgrid-set-growth}
Fix $\bfA$ and an initializer $\wt0\in\mathcal W\setminus\mathcal M$.
Suppose that, for some real $k\ge1$, the conditional means in
\cref{eq:offgrid-actual-mean} satisfy
\begin{equation}\label{eq:finite-reference-mean-input}
 \bar h_{\bfv}(\bfw)\ge4\sqrt{k\min\{h(\bfw),k\}}
 \qquad(\bfw\in\mathcal W\setminus\mathcal M,\ \bfv\in\mathcal M).
\end{equation}
With probability at least $1-\tfrac{99}{100}|\mathcal M|e^{-\sqrt k/16}$
over rounding,
\begin{equation}\label{eq:finite-reference-growth}
 \hh{t+1}\ge\min\{k,2\sqrt{k\hh t}\}
 \quad(0\le t<e^k),
 \qquad \tau_{\mathcal M}>e^k.
\end{equation}
All time indices are integers.
\end{lemma}

\begin{proof}
We first bound the probability that one transition violates the claimed
recurrence. For each $\bfv\in\mathcal M$, conditional on $\mathcal F_t$,
the distance $\|\wt{t+1}-\bfv\|_0$ is a sum of independent Bernoulli
variables with mean $\bar h_{\bfv}(\wt t)$.
For a Bernoulli sum $X$ of mean $\mu$, the Chernoff inequalities
\[
 \Pr(X<\mu/2)\le e^{-\mu/8},\qquad
 \Pr(X<k)\le\exp\bigl(2(\log2)k-3\mu/4\bigr)
\]
follow from exponential Markov's inequality; the second uses the
exponential parameter $2\log2$. Substituting
$\mu\ge4\sqrt{k\min\{\hh t,k\}}$ and taking a union bound over
$\mathcal M$ gives
\begin{align}
 \Pr(\hh{t+1}<2\sqrt{k\hh t}\mid\mathcal F_t)
 &\le|\mathcal M|e^{-\sqrt{k\hh t}/2}&&(1\le\hh t<k),
 \label{eq:finite-reference-growth-tail}\\
 \Pr(\hh{t+1}<k\mid\mathcal F_t)
 &\le|\mathcal M|e^{-(3-2\log2)k}&&(\hh t\ge k).
 \label{eq:finite-reference-persistence-tail}
\end{align}
This argument requires independence of the coordinate indicators for
each fixed minimizer, but no independence between distances to different
minimizers.
Define the event that the next transition violates its required bound by
\[
 \mathcal B_t\defeq
 \{1\le\hh t<k,\ \hh{t+1}<2\sqrt{k\hh t}\}
 \cup\{\hh t\ge k,\ \hh{t+1}<k\},
 \qquad
 \mathcal E_t\defeq\bigcap_{s=0}^{t-1}\mathcal B_s^c.
\]
Here $\mathcal E_0=\Omega$, and $\mathcal E_t$ is the event that none of
the first $t$ transitions violates its bound. Put $T=\lceil e^k\rceil$.
For $k=1$ or $k\ge2$, the same bound on the number of transitions before
reaching $k$ and the same sum over the first failed transition as in
\cref{lem:amplification-trajectory} apply.
Each conditional failure bound acquires the factor $|\mathcal M|$.
Thus \cref{eq:entry-prefactor-bound} gives
\begin{equation}\label{eq:finite-reference-failure}
 \Pr(\mathcal E_T^c)
 \le\frac{99}{100}|\mathcal M|e^{-\sqrt k/16}.
\end{equation}
For $1<k<2$ and $|\mathcal M|=1$, the two cases according to
$\hh0\ge k$ or $\hh0=1$ in that proof apply without change: they use
only the displayed conditional bounds and exponential Markov's inequality.
For $1<k<2$ and $|\mathcal M|\ge2$, the right-hand side of
\cref{eq:finite-reference-failure} exceeds one, so the inequality also holds.
On $\mathcal E_T$, the recurrence holds and all distances through time
$T$ are positive. Hence $\tau_{\mathcal M}>T\ge e^k$.
\end{proof}

\subsubsection{A small-ball bound for a fixed grid pair}

At every interior coordinate of $\bfv$, the corresponding summand in
$\bar h_{\bfv}(\bfw)$ (\cref{eq:finite-reference-mean-input}) equals the truncated displacement before clipping.
The next lemma ensures that this displacement is large on many coordinates.
We apply it to all relevant deterministic grid pairs before restricting
to the realized minimizers and discarding their boundary coordinates.

\begin{lemma}\label{lem:uniform-pair-small-ball}
Let $\bfA=\bfU\bfLambda\bfU^\top$ and $\bfws\notin\mathcal W$ be as in
\cref{thm:offgrid-haar-main}. Fix distinct $\bfw,\bfv\in\mathcal W$
before drawing $\bfU$, and write
$\bfz=\bfw-\bfv$ and $\bfu=\bfw-\bfws$.
For $\bfu\ne\bfzero$, define
\[
 R(\bfu)\defeq\frac1{\|\bfu\|_2}
 \left\|\bfA\bfu-\frac{\bfu^\top\bfA\bfu}{\|\bfu\|_2^2}\bfu\right\|_2.
\]
Put $Q=2M+1$ and
\[
 r_0=\lceil d/8\rceil,\quad p=d-r_0-2,\quad
 \chi=[2Q^2(8e)^{1/8}]^{-8/7}.
\]

Suppose $d\ge64$, $R_0>0$, $G\ge1$, and $0<b_0<1$ satisfy
\[
 \|\bfu\|_2\ge\frac{\Delta\sqrt{\|\bfw-\bfv\|_0}}G,\qquad
 b_0\le\chi\sqrt{\frac\pi2}\frac{SR_0}{bG}.
\]

The step size $\eta=S/\lambda_{\max}(\bfLambda)$ is deterministic.
Define
\begin{equation}\label{eq:offgrid-pair-small-count}
 \mathcal B_{\bfw,\bfv}\defeq
 \left\{
 \left|\left\{i\in[d]:
 |z_i-\eta(\bfA\bfu)_i|>
 b_0\Delta\sqrt{\|\bfw-\bfv\|_0/d}\right\}\right|
 \le r_0\right\}.
\end{equation}
Then
\begin{equation}\label{eq:offgrid-fixed-pair-bound}
 \Pr\bigl(\{R(\bfu)\ge R_0\}\cap\mathcal B_{\bfw,\bfv}\bigr)
 \le\binom d{r_0}d\chi^p.
\end{equation}
\end{lemma}
\begin{proof}
Since $d\ge64$, we have $p\ge1$.
On $\mathcal B_{\bfw,\bfv}$, at least $d-r_0$ coordinates satisfy
$|z_i-\eta(\bfA\bfu)_i|\le b_0\Delta\sqrt{\|\bfw-\bfv\|_0/d}$.
Choose a set $\mathcal J$ of exactly $d-r_0$ such coordinates.
For each such deterministic set $\mathcal J$, choose
$\bfP\in\mathbb R^{p\times|\mathcal J|}$ with orthonormal rows satisfying
$\bfP\bfz_{\mathcal J}=\bfP\bfu_{\mathcal J}=\bfzero$.
This is possible because the orthogonal complement of
$\operatorname{span}\{\bfz_{\mathcal J},\bfu_{\mathcal J}\}$ has
dimension at least $|\mathcal J|-2=p$.
Applying $\bfP$ removes $\bfz_{\mathcal J}$. The symmetry of the cube
therefore gives
\begin{equation}\label{eq:offgrid-projected-box}
 \mathcal B_{\bfw,\bfv,\mathcal J}\defeq
 \{\bfP(\bfA\bfu)_{\mathcal J}\in\bfP[-a_0,a_0]^{|\mathcal J|}\},
 \qquad a_0=\frac{b_0\Delta}{\eta}\sqrt{\|\bfw-\bfv\|_0/d}.
\end{equation}
Thus $\mathcal B_{\bfw,\bfv}\subseteq
\bigcup_{|\mathcal J|=d-r_0}\mathcal B_{\bfw,\bfv,\mathcal J}$.

We next bound the conditional density in this containing event.
Set $\bfe=\bfu/\|\bfu\|_2$ and $q=\bfe^\top\bfA\bfe$.
By \cref{lem:haar-transverse-decomposition}, conditional on
$\bfU^\top\bfe$, the component of $\bfA\bfe$ orthogonal to $\bfe$
has uniform direction. Both $q$ and $R(\bfu)$ are functions of
$\bfU^\top\bfe$, so the tower property gives
\begin{equation}\label{eq:offgrid-haar-direction-law}
 \bfA\bfu=q\bfu+R(\bfu)\|\bfu\|_2\bfy,\qquad
 \bfy\mid(q,R(\bfu))\sim
 \operatorname{Unif}\{\bfx\in\bfu^\perp:\|\bfx\|_2=1\}
 \quad(R(\bfu)>0).
\end{equation}
Extending the rows of $\bfP$ by zeros outside $\mathcal J$ gives
$p$ orthonormal vectors in $\bfu^\perp$.
Consequently, with $D=d-1$, the conditional distribution of
$\bfP\bfy_{\mathcal J}$ is that of the first $p$
coordinates of a uniform point on the unit sphere in $\mathbb R^D$.

To compute its density, write that point as $\bfg/\|\bfg\|_2$,
where $\bfg\sim\mathcal N(\bfzero,\bfI_D)$.
The variables $X=\sum_{i=1}^p g_i^2$ and
$Y=\sum_{i=p+1}^D g_i^2$ are independent, with distributions
$\chi_p^2$ and $\chi_{D-p}^2$.
Changing variables from $(X,Y)$ to $(X/(X+Y),X+Y)$ in their joint
density gives, with $\Gamma$ denoting the gamma function, the density
\[
 \frac{\Gamma(D/2)}{\Gamma(p/2)\Gamma((D-p)/2)}
 s^{p/2-1}(1-s)^{(D-p)/2-1}\qquad(0<s<1)
\]
for the squared norm of the first $p$ coordinates.
Their direction is independent and uniform. Writing $s=r^2$ and
dividing the radial density by
$[2\pi^{p/2}/\Gamma(p/2)]r^{p-1}$ gives the Lebesgue density
\[
 \frac{\Gamma(D/2)}{\pi^{p/2}\Gamma((D-p)/2)}
 (1-\|\bfx\|_2^2)^{(D-p-2)/2}\indc\{\|\bfx\|_2<1\}.
\]
Here $D-p=r_0+1\ge2$, so the
last power is nonnegative. The density is at most its constant factor.
For a gamma random variable $Z$ with shape $x>0$ and unit scale,
differentiating the defining gamma integral and applying Jensen's
inequality give
\[
 (\log\Gamma)'(x)=\mathbb E[\log Z]
 \le\log\mathbb E[Z]=\log x.
\]
It follows that
\[
 \log\frac{\Gamma(D/2)}{\Gamma((D-p)/2)}
 =\int_{(D-p)/2}^{D/2}(\log\Gamma)'(x)\,dx
 \le\frac p2\log(D/2).
\]
Since $\bfP\bfu_{\mathcal J}=\bfzero$,
\cref{eq:offgrid-haar-direction-law} gives
$\bfP(\bfA\bfu)_{\mathcal J}
=R(\bfu)\|\bfu\|_2\bfP\bfy_{\mathcal J}$.
On $\{R(\bfu)\ge R_0\}$, its conditional density given $(q,R(\bfu))$
is therefore at most
\begin{equation}\label{eq:uniform-pair-density}
 \left(\frac{\sqrt{d/(2\pi)}}{R_0\|\bfu\|_2}\right)^p
 \le\left(\frac\chi{2a_0}\right)^p.
\end{equation}
Indeed, the assumptions on $\|\bfu\|_2$ and $b_0$, together with
$\eta\ge S/b$, give
\[
 2a_0\frac{\sqrt{d/(2\pi)}}{R_0\|\bfu\|_2}
 \le\sqrt{\frac2\pi}\frac{b_0G}{\eta R_0}
 \le\sqrt{\frac2\pi}\frac{b_0Gb}{SR_0}
 \le\chi.
\]

It remains to bound the volume of the projected cube.
The zonotope volume formula \citep{gover2015}, Cauchy--Schwarz,
and Cauchy--Binet give
\begin{align*}
\operatorname{vol}_p(\bfP[-a_0,a_0]^{|\mathcal J|})
&=(2a_0)^p\sum_{\mathcal S\subseteq \mathcal J,\,|\mathcal S|=p}|\det\bfP_{\mathcal S}|\\
&\le(2a_0)^p\binom{|\mathcal J|}{p}^{1/2}
 \left(\sum_{\mathcal S\subseteq \mathcal J,\,|\mathcal S|=p}\det(\bfP_{\mathcal S})^2\right)^{1/2}\\
&=(2a_0)^p\binom{p+2}{2}^{1/2}
 \det(\bfP\bfP^\top)^{1/2}\le d(2a_0)^p,
\end{align*}
where $\bfP_{\mathcal S}$ denotes the columns indexed by $\mathcal S$.
On $\{R(\bfu)\ge R_0\}$, multiplying this volume by
\cref{eq:uniform-pair-density} gives
\[
 \Pr(\mathcal B_{\bfw,\bfv,\mathcal J}\mid q,R(\bfu))
 \le d(2a_0)^p\left(\frac\chi{2a_0}\right)^p=d\chi^p.
\]
Integrating this conditional bound yields
\[
 \Pr\bigl(\{R(\bfu)\ge R_0\}\cap\mathcal B_{\bfw,\bfv,\mathcal J}\bigr)
 =\mathbb E\!\left[
 \indc\{R(\bfu)\ge R_0\}
 \Pr(\mathcal B_{\bfw,\bfv,\mathcal J}\mid q,R(\bfu))\right]
 \le d\chi^p.
\]
A union bound over the $\binom d{r_0}$ possible sets $\mathcal J$ proves the lemma.
\end{proof}

\subsubsection{Proof of \texorpdfstring{\cref{thm:offgrid-haar-main}}{Theorem \getrefnumber{thm:offgrid-haar-main}}}
\label{app:offgrid-haar-growth}

We prove a conditional-mean lower bound for every nonoptimal grid point
and every grid minimizer with at most $\theta d$ boundary coordinates, then apply
\cref{lem:finite-reference-amplification} to obtain the claimed trajectory.
The constants below control the rotation event and the Hamming-distance threshold.

\label{app:offgrid-haar-growth-constants}
Under the assumptions of \cref{thm:offgrid-haar-main}, define
\begin{equation}\label{eq:offgrid-haar-radius-constants}
\begin{gathered}
 Q\defeq2M+1,\quad B\defeq b-a,\quad
 \alpha\defeq\frac{v^2}{4B^2},\quad
 g\defeq\frac{v^2}{2B},\\
 L\defeq4\log Q+10,\qquad
 C\defeq4(L+1),\\
 s_0\defeq\frac{\alpha}{eC}
                 e^{-2L/\alpha},\qquad
 R_0\defeq gs_0.
\end{gathered}
\end{equation}
\begin{equation}\label{eq:offgrid-haar-growth-constants}
\begin{gathered}
 \chi\defeq[2Q^2(8e)^{1/8}]^{-8/7},\qquad
 G\defeq1+\sqrt{b/a},\\
 b_0\defeq\min\left\{\frac12,
        \chi\sqrt{\frac\pi2}\frac{SR_0}{bG}\right\},\qquad
 \rho\defeq(1-8\theta)^2\min\{1/64,b_0^2/1024\}.
\end{gathered}
\end{equation}
Define
\begin{equation}\label{eq:offgrid-haar-design-failure}
 p_d\defeq
 3Q^d e^{-Ld}+8e\chi^{-3}d\,2^{-d}.
\end{equation}
Set
\[
 c\defeq\min\{(\log2)/4,\sqrt\rho/32\}.
\]
Choose $d_0\in\mathbb N$ so that $p_d\le e^{-cd}$ for every $d\ge d_0$ and
\[
 d_0\ge\max\left\{\frac1\rho,
       \left(\frac{\log(99/50)}c\right)^2\right\}.
\]
Such a choice exists because $L-\log Q=3\log Q+10>2c$ and $\log2>2c$.
All these constants depend only on $M,S,a,b,v,\theta$.

\label{app:offgrid-haar-growth-proof}
\begin{proof}[Proof of \cref{thm:offgrid-haar-main}]
Fix $d\ge d_0$ and put $k=\rho d\ge1$.
We first construct a rotation event $\mathcal E$ with
$\Pr(\mathcal E^c)\le p_d$ on which $|\mathcal M|\le2$ and,
if every $\bfv\in\mathcal M$ has at most $\theta d$ boundary coordinates,
\begin{equation}\label{eq:offgrid-haar-mean-goal}
 \bar h_{\bfv}(\bfw)\ge4\sqrt{k\min\{h(\bfw),k\}}
 \qquad(\bfw\in\mathcal W\setminus\mathcal M,\ \bfv\in\mathcal M).
\end{equation}
Once \cref{eq:offgrid-haar-mean-goal} holds, the trajectory conclusion
follows from \cref{lem:finite-reference-amplification}; the bound
$|\mathcal M|\le2$ controls its union over minimizers.
Because the minimizers depend on $\bfU$, we apply
\cref{lem:uniform-pair-small-ball} to deterministic grid pairs and
take a union bound before restricting to the realized minimizers.
To apply that lemma, we first bound
$R(\bfw-\bfws)=\|\bfA\bfe-(\bfe^\top\bfA\bfe)\bfe\|_2$ from below for
$\bfe=(\bfw-\bfws)/\|\bfw-\bfws\|_2$, $\bfw\in\mathcal W$.
This lower bound ensures that the random component orthogonal to
$\bfw-\bfws$ has a sufficiently large radius.
Write $x_i\defeq\lambda_i-\bar\lambda$. Since $|x_i|\le B$,
$\sum_i x_i=0$ and $d^{-1}\sum_i x_i^2\ge v^2$,
\[
 \frac1d\sum_i\max\{x_i,0\}=\frac1d\sum_i\max\{-x_i,0\}\ge\frac{v^2}{2B}.
\]
For $s\defeq v^2/(4B)$, define $\mathcal S_\pm\defeq\{i:\pm x_i\ge s\}$.
The bound $d^{-1}\sum_i\max\{x_i,0\}\le s+B|\mathcal S_+|/d$ and its negative counterpart give
$|\mathcal S_\pm|\ge\alpha d$ and
$\lambda_i-\lambda_j\ge g=2s$ for $i\in \mathcal S_+$, $j\in \mathcal S_-$.

For a fixed unit $\bfe$, the vector $\bfU^\top\bfe$ has the same
distribution as $\bfg/\|\bfg\|_2$ for
$\bfg\sim\mathcal N(\bfzero,\bfI_d)$. In this representation, set
$N\defeq\|\bfg\|_2^2$, $W_\pm\defeq\sum_{i\in \mathcal S_\pm}g_i^2/N$.
The chi-square tails give
\[
 \Pr(N>Cd)
 \le e^{-d(C-1-\log C)/2}\le e^{-Ld},
\]
\[
 \Pr\!\left(\sum_{i\in \mathcal S_\pm}g_i^2<s_0Cd\right)
 \le\left(\frac{e s_0Cd}{|\mathcal S_\pm|}\right)^{|\mathcal S_\pm|/2}
 \le e^{-Ld}.
\]
Here $C\ge4$ and $\log C\le C/2$.
Thus $\Pr(W_+<s_0\text{ or }W_-<s_0)\le3e^{-Ld}$.
The definition of $R$ gives the weighted-variance identity
\[
 \begin{aligned}
 R(\bfe)^2
 &=\sum_i(\bfU^\top\bfe)_i^2\lambda_i^2
   -\left(\sum_i(\bfU^\top\bfe)_i^2\lambda_i\right)^2\\
 &=\sum_{i<j}(\bfU^\top\bfe)_i^2(\bfU^\top\bfe)_j^2(\lambda_i-\lambda_j)^2
 \ge g^2W_+W_-.
 \end{aligned}
\]
Consequently, $R(\bfe)\ge gs_0=R_0$ whenever both $W_+$ and $W_-$
are at least $s_0$. Define
\[
 \mathcal E_1\defeq\bigcap_{\bfw\in\mathcal W}
 \{R(\bfw-\bfws)\ge R_0\}.
\]
The target is off-grid, so all these directions are nonzero, and
$\Pr(\mathcal E_1^c)\le3Q^d e^{-Ld}$.

For $\bfw\ne\bfv$, put $\bfz\defeq\bfw-\bfv$ and
$\bfu\defeq\bfw-\bfws$.
Let $\mathcal I$ be the set of such deterministic grid pairs satisfying
\begin{equation}\label{eq:offgrid-haar-pair-norm}
 \|\bfu\|_2\ge\Delta\sqrt{\|\bfw-\bfv\|_0}/G.
\end{equation}
This collection is determined before drawing $\bfU$ and contains
every pair with $\bfv\in\mathcal M$ and $\bfw\ne\bfv$.
Indeed, minimality and the spectral bounds give
\[
 \sqrt a\|\bfv-\bfws\|_2\le\sqrt{2f(\bfv)}
 \le\sqrt{2f(\bfw)}\le\sqrt b\|\bfw-\bfws\|_2.
\]
The triangle inequality and grid spacing therefore give
\[
 \Delta\sqrt{\|\bfw-\bfv\|_0}
 \le\|\bfw-\bfv\|_2
 \le\|\bfw-\bfws\|_2+\|\bfv-\bfws\|_2
 \le G\|\bfw-\bfws\|_2,
\]
which verifies \cref{eq:offgrid-haar-pair-norm}.

Set $\mathcal B=\bigcup_{(\bfw,\bfv)\in\mathcal I}
\mathcal B_{\bfw,\bfv}$, with the events in
\cref{eq:offgrid-pair-small-count}.
By \cref{eq:offgrid-haar-growth-constants},
$0<b_0\le1/2$, $b_0\le\chi\sqrt{\pi/2}\,SR_0/(bG)$, and
$d\ge d_0\ge1/\rho\ge64$.
Thus \cref{lem:uniform-pair-small-ball} applies to each fixed pair
in $\mathcal I$. With $r_0=\lceil d/8\rceil$ and $p=d-r_0-2$, it gives
\[
 \Pr\bigl(\{R(\bfu)\ge R_0\}\cap\mathcal B_{\bfw,\bfv}\bigr)
 \le\binom d{r_0}d\chi^p.
\]
Since $\mathcal E_1\subseteq\{R(\bfu)\ge R_0\}$ for each pair,
a union bound over at most $Q^{2d}$ pairs gives
\begin{equation}\label{eq:offgrid-pair-union}
 \begin{aligned}
 \Pr(\mathcal E_1\cap\mathcal B)
 &\le Q^{2d}\binom d{r_0}d\chi^p\\
 &\le8e\chi^{-3}d[Q^2(8e)^{1/8}\chi^{7/8}]^d
 =8e\chi^{-3}d\,2^{-d}.
 \end{aligned}
\end{equation}
The second inequality uses $p\ge7d/8-3$, $0<\chi<1$, and
$\binom d{r_0}\le(8e)^{d/8+1}$.

Define $\mathcal E\defeq
(\mathcal E_1\setminus\mathcal B)\cap\{|\mathcal M|\le2\}$.
By \cref{lem:offgrid-minimizers} and the two preceding bounds,
$\Pr(\mathcal E^c)\le p_d$.
Suppose now that
$\max_{\bfv\in\mathcal M}|\{i\in[d]:|v_i|=M\Delta\}|\le\theta d$.
Fix $\bfw\notin\mathcal M$ and $\bfv\in\mathcal M$, and put
$H=\|\bfw-\bfv\|_0\ge h(\bfw)\ge1$.
On $\mathcal E$, more than $r_0\ge d/8$ coordinates satisfy
\[
 |z_i-\eta(\bfA\bfu)_i|>b_0\Delta\sqrt{H/d}.
\]
At most $\theta d$ of these coordinates have $|v_i|=M\Delta$.
For each remaining coordinate, the interior-coordinate identity in
\cref{lem:scalar-rounding} gives mismatch probability
$\min\{1,|z_i-\eta(\bfA\bfu)_i|/\Delta\}$.
Since $b_0\sqrt{H/d}\le b_0\le1/2$, summing over these coordinates yields
\[
 \begin{aligned}
 \bar h_{\bfv}(\bfw)
 &\ge(1/8-\theta)b_0\sqrt{dH}
 =\frac{(1-8\theta)b_0}{8}\sqrt{dH}\\
 &\ge4\sqrt{kH}
 \ge4\sqrt{k\min\{h(\bfw),k\}},
 \end{aligned}
\]
where $k=\rho d$ and
$\rho\le(1-8\theta)^2b_0^2/1024$.
This proves \cref{eq:offgrid-haar-mean-goal}.
The rotation event constructed above satisfies
\[
 \Pr(\mathcal E^c)\le p_d
 =3e^{-(L-\log Q)d}+8e\chi^{-3}d\,e^{-(\log2)d}
 \le e^{-cd}
\]
by the choice of $d_0$.

Fix a realization of $\bfU$ for which $\mathcal E$ and
\cref{eq:offgrid-boundary-count} hold.
For every initializer outside $\mathcal M$,
\cref{lem:finite-reference-amplification} applies with $k=\rho d$.
Since $|\mathcal M|\le2$, its rounding failure probability satisfies
\[
 \frac{99}{100}|\mathcal M|e^{-\sqrt{\rho d}/16}
 \le\frac{99}{50}e^{-2c\sqrt d}
 \le e^{-c\sqrt d}.
\]
Thus the claimed recurrence holds for every integer $0\le t<e^{\rho d}$.
This proves \cref{thm:offgrid-haar-main} with the stated constants.

The probability bound is for the rotation event $\mathcal E$; the boundary-coordinate condition is imposed separately.
The sufficient conditions in \cref{prop:minimizer-localization}
ensure it for every rotation with $\theta=1/16$.
The rounding conclusion holds for each initializer outside the realized
set $\mathcal M$.
\end{proof}

\subsection{Objective gaps and localization}\label{app:offgrid-examples}

\subsubsection{Lower bounds on the objective gap}
\label{app:offgrid-gap-proof}
\begin{lemma}\label{prop:offgrid-gap}
Suppose $\mu\defeq\lambda_{\min}(\bfA;\mathcal W-\mathcal W)>0$ and
$k\ge1$. If $f^\star_{\mathcal W}\le\mu\Delta^2k/32$, then
\[
f(\bfw)-f^\star_{\mathcal W}\ge\mu\Delta^2k/4
\qquad(\bfw\in\mathcal W,\ h(\bfw)\ge k).
\]
\end{lemma}
\begin{proof}
Fix $\bfv\in\mathcal M$ and $\bfw\in\mathcal W$ with $h(\bfw)\ge k$.
Put $\bfz\defeq\bfw-\bfv$ and
$Q\defeq\bfz^\top\bfA\bfz\ge\mu\Delta^2k$.
The quadratic expansion gives
\begin{equation}\label{eq:offgrid-gap-expansion}
f(\bfw)-f(\bfv)
=\tfrac12 Q+\langle\bfA(\bfv-\bfws),\bfz\rangle.
\end{equation}
Cauchy--Schwarz in the quadratic seminorm gives
\[
|\langle\bfA(\bfv-\bfws),\bfz\rangle|
\le\sqrt{2f^\star_{\mathcal W}Q}\le Q/4.
\]
Substitution into \cref{eq:offgrid-gap-expansion} yields
$f(\bfw)-f^\star_{\mathcal W}\ge Q/4\ge\mu\Delta^2k/4$.
\end{proof}

\subsubsection{Proof of \cref{prop:minimizer-localization}}
\label{app:offgrid-localization}

\begin{proof}
To prove the boundary-coordinate bound, fix $\bfv\in\mathcal M$ and set
$m=|\{i\in[d]:|v_i|=M\Delta\}|$.
For every comparison point $\bfu\in\mathcal W$, minimality gives
\begin{equation}\label{eq:offgrid-localization-comparison}
 \|\bfv-\bfws\|_2^2
 \le\frac{2f(\bfv)}{\lambda_{\min}(\bfA)}
 \le\frac{2f(\bfu)}{\lambda_{\min}(\bfA)}
 \le K\|\bfu-\bfws\|_2^2.
\end{equation}
Under (i), the target lies in $[-M\Delta,M\Delta]^d$.
Choose $\bfu$ by rounding each coordinate of $\bfws$ to a nearest grid value.
Then $\|\bfu-\bfws\|_2^2\le d\Delta^2/4$.
Every boundary coordinate of $\bfv$ satisfies
$|v_i-w_i^\star|\ge M\Delta-|w_i^\star|\ge\frac12\sqrt {K /\theta}\Delta$.
Consequently,
\[
 m \frac{K\Delta^2}{4\theta}\le\|\bfv-\bfws\|_2^2\le \frac{Kd\Delta^2}{4},
\]
so $m\le \theta d$.

Under (ii), put $\xi=(1+\sqrt {K /\theta})^{-1}$ and use the specified
$\bfu\in\mathcal W^\circ$ in \cref{eq:offgrid-localization-comparison}.
Then $\|\bfv-\bfws\|_2^2\le K\xi^2\Delta^2d$.
If $|v_i|=M\Delta$, interiority of $u_i$ gives
\[
 |v_i-w_i^\star|
 \ge|v_i-u_i|-|u_i-w_i^\star|
 \ge(1-\xi)\Delta.
\]
It follows that
\[
 m(1-\xi)^2\Delta^2 \le K \xi^2\Delta^2d.
\]
Namely, $m \le dK\xi^2/(1-\xi)^2=\theta d$.
Note that both arguments apply to every $\bfv\in\mathcal M$ and $K=b/a\ge\kappa(\bfA)$ is unchanged by orthogonal conjugation.
\end{proof}

\subsection{Upper bound for general off-grid targets}\label{app:offgrid-upper-results}
\label{app:offgrid-upper}
The probabilities in the proposition are over rounding conditional on
the Hessian and target.

\label{app:offgrid-general-upper-constants}
Fix $K\ge1$.
Let $\bfA\succ\bfzero$ satisfy $\kappa(\bfA)\le K$, let
$\bfws\in[-M\Delta,M\Delta]^d$, and choose a grid minimizer
$\bfv\in\mathcal M$. Set
\begin{equation}\label{eq:offgrid-general-upper-constants}
\varepsilon\defeq\frac{S}{136MK},\quad
c\defeq\frac{S}{4MK},\quad q\defeq1-c,\quad
H\defeq2M^2+\frac MS.
\end{equation}
These assumptions give $0<c<1$, $0<q<1$, and $2SHd>1$.
From every grid state, we will show that SR-GD reaches a grid minimizer
within $b_d$ iterations with probability at least $p_d$, where
\begin{equation}\label{eq:offgrid-general-upper-blocks}
b_d\defeq
\left\lceil\frac{\log(2SHd)}{\log(1/q)}\right\rceil+1,
\qquad
p_d\defeq\varepsilon^{db_d}.
\end{equation}

\begin{proposition}\label{thm:offgrid-general-upper}
\label{thm:offgrid-universal-upper}
Under the preceding assumptions, for every initializer and integer $\ell\ge0$,
\begin{equation}\label{eq:offgrid-general-block-tail}
\Pr(\tau_{\mathcal M}>\ell b_d\mid\bfA,\wt0)
\le(1-p_d)^\ell\le e^{-\ell p_d}.
\end{equation}
In particular, there is $C>0$, depending only on $M,S,K$, such that,
for every initializer, with probability at least $1-e^{-d}$,
\begin{equation}\label{eq:offgrid-general-upper-rate}
\tau_{\mathcal M}\le\exp\!\left(Cd\log(d+1)\right).
\end{equation}
The grid minimizer need not be unique or absorbing.
\end{proposition}

\begin{proof}
It suffices to show that, from every state outside $\mathcal M$,
SR-GD reaches the fixed minimizer $\bfv$ within $b_d$ transitions with
probability at least $p_d$. We construct a possible rounding outcome
at each transition that decreases a nonnegative potential by the factor
$q$ and has probability at least $\varepsilon^d$.
Rescale coordinates by $\Delta$ and divide the Hessian by
$\lambda_{\max}(\bfA)$. This gives unit grid spacing and spectral norm
without changing the rounding probabilities. We may therefore assume
$\Delta=\lambda_{\max}(\bfA)=1$, so $\eta=S$ and
$\mu\defeq\lambda_{\min}(\bfA)\ge1/K$.
For a grid state $\bfw$, put
$\bfz\defeq\bfw-\bfv$, $\bfu\defeq\bfw-S\nabla f(\bfw)$, and
\begin{equation}\label{eq:offgrid-upper-surrogate}
\Psi_{\bfv}(\bfw)\defeq f(\bfw)-f(\bfv)+\frac{\|\bfz\|_1}{2S},
\qquad
Q_{\bfw}(\bfx)\defeq\|\bfx-\bfu\|_2^2+\|\bfx-\bfv\|_1.
\end{equation}
The purpose of $Q_{\bfw}$ is to bound the change of $\Psi_{\bfv}$.
The objective is now $1$-smooth, and $\bfw-\bfu=S\nabla f(\bfw)$.
Thus, for every $\bfx\in\mathcal W$, expanding the square gives
\[
 \begin{aligned}
 \Psi_{\bfv}(\bfx)-\Psi_{\bfv}(\bfw)
 &\le\nabla f(\bfw)^\top(\bfx-\bfw)+\tfrac12\|\bfx-\bfw\|_2^2\\
 &\quad+\frac{\|\bfx-\bfv\|_1-\|\bfw-\bfv\|_1}{2S}\\
 &=\frac{Q_{\bfw}(\bfx)-Q_{\bfw}(\bfw)}{2S}
   -\frac{1-S}{2S}\|\bfx-\bfw\|_2^2.
 \end{aligned}
\]
It therefore suffices to select an outcome for which $Q_{\bfw}$
decreases enough to imply contraction of $\Psi_{\bfv}$.
The objective gap is nonnegative because $\bfv\in\mathcal M$.
The added $\ell_1$ term is positive at every grid point other than
$\bfv$, even if another grid point has the same objective value.
For each coordinate, let $r_i$ be the rounding endpoint nearest $v_i$
(or $\Pi(u_i)$ if it is a grid point).
By \cref{lem:rounding-selection}, the resulting vector
$\mathbf r=(r_i)_{i=1}^d$ satisfies
\[
 Q_{\bfw}(\mathbf r)\le Q_{\bfw}(\bfx)
 \qquad(\bfx\in\mathcal W),
\]
including when the update is clipped.

To compare values of $Q_{\bfw}$, introduce an auxiliary random vector
$\boldsymbol\delta$; it is not an SR-GD update.
Set $\theta\defeq1/(2M)$ and choose its coordinates independently, with
\[
\Pr(\delta_i=-1)=\theta\max\{z_i,0\},\qquad
\Pr(\delta_i=1)=\theta\max\{-z_i,0\},\qquad
\Pr(\delta_i=0)=1-\theta|z_i|.
\]
In the next two displays, expectations are over this auxiliary vector.
Then $\bfw+\boldsymbol\delta\in\mathcal W$ and
\[
\mathbb E[\boldsymbol\delta]=-\theta\bfz,\qquad
\mathbb E[\|\boldsymbol\delta\|_2^2]=\theta\|\bfz\|_1,
\qquad
\mathbb E[\|\bfz+\boldsymbol\delta\|_1-\|\bfz\|_1]
=-\theta\|\bfz\|_1.
\]
The two expected changes involving $\|\bfz\|_1$ cancel. Since
$\bfw-\bfu=S\nabla f(\bfw)$, expanding the square gives
\begin{align*}
 \mathbb E[Q_{\bfw}(\bfw+\boldsymbol\delta)-Q_{\bfw}(\bfw)]
 &=2S\nabla f(\bfw)^\top\mathbb E[\boldsymbol\delta]
   +\mathbb E[\|\boldsymbol\delta\|_2^2]\\
 &\quad+\mathbb E[\|\bfz+\boldsymbol\delta\|_1-\|\bfz\|_1]\\
 &=-2S\theta\nabla f(\bfw)^\top\bfz.
\end{align*}
Since $Q_{\bfw}(\mathbf r)$ is no larger than
$Q_{\bfw}(\bfw+\boldsymbol\delta)$ for every realization of
$\boldsymbol\delta$, and strong convexity gives
$\nabla f(\bfw)^\top\bfz\ge f(\bfw)-f(\bfv)+(\mu/2)\|\bfz\|_2^2$,
we obtain
\begin{align}
Q_{\bfw}(\mathbf r)-Q_{\bfw}(\bfw)
&\le-2S\theta\nabla f(\bfw)^\top\bfz\notag\\
&\le-2S\theta\{f(\bfw)-f(\bfv)\}
-S\theta\mu\|\bfz\|_2^2.
\label{eq:offgrid-upper-selected-descent}
\end{align}

The selected outcome $\mathbf r$ may have arbitrarily small probability.
For each coordinate, let $p_i=\Pr(\sr(u_i)=r_i)$.
To obtain a uniform lower bound, replace each selected endpoint for which
$p_i<\varepsilon$ by the other endpoint, obtaining
$\widetilde{\mathbf r}$. We next bound the increase of $Q_{\bfw}$ caused
by these replacements.
Deterministic coordinates are unchanged. If coordinate $i$ is replaced,
the two endpoints are adjacent and the selected one is nearest $v_i$.
The scalar rounding probabilities therefore give
\[
 (\widetilde r_i-u_i)^2+|\widetilde r_i-v_i|
 -\bigl((r_i-u_i)^2+|r_i-v_i|\bigr)
 =2p_i\le2\varepsilon.
\]
Thus each replacement increases $Q_{\bfw}$ by at most $2\varepsilon$.

Since nonzero coordinates of $\bfz$ are integers, at most
$\|\bfz\|_0\le\|\bfz\|_2^2$ replacements have $z_i\ne0$.
If $z_i=0$ is replaced, put $s=\widetilde r_i-r_i\in\{-1,1\}$.
Both endpoints are feasible, and the alternative endpoint is farther
from $v_i=w_i$ in direction $s$. Hence
$s(u_i-v_i)>1-\varepsilon$ and $\bfv+s\bfe_i\in\mathcal W$.
Here $\bfe_i$ is the $i$-th standard basis vector.
Minimality of $\bfv$ gives
\[
 0\le f(\bfv+s\bfe_i)-f(\bfv)
 =s\nabla_i f(\bfv)+A_{ii}/2.
\]
Since $u_i-v_i=-S\{\nabla_i f(\bfv)+(\bfA\bfz)_i\}$,
\[
 S s(\bfA\bfz)_i
 =-s(u_i-v_i)-S s\nabla_i f(\bfv)
 <-(1-\varepsilon)+SA_{ii}/2
 \le-(1-\varepsilon-S/2).
\]
Taking absolute values and using $\varepsilon\le1/136$ and $S<1$ gives
\[
|S(\bfA\bfz)_i|
>1-\varepsilon-S/2\ge1/4.
\]
The number of these replacements is at most
$16S^2\|\bfA\bfz\|_2^2\le16\|\bfz\|_2^2$, by summing the squares
of the preceding coordinate bound and using $\|\bfA\|_2=1$.
Together with the coordinates where $z_i\ne0$, there are at most
$17\|\bfz\|_2^2$ replacements.
Using $34\varepsilon\le S\theta\mu/2$ gives
\begin{equation}\label{eq:offgrid-upper-replacement-descent}
Q_{\bfw}(\widetilde{\mathbf r})-Q_{\bfw}(\bfw)
\le-2S\theta\{f(\bfw)-f(\bfv)\}
-\frac{S\theta\mu}{2}\|\bfz\|_2^2.
\end{equation}
The comparison between $\Psi_{\bfv}$ and $Q_{\bfw}$ established above,
together with \cref{eq:offgrid-upper-replacement-descent}, now gives
\begin{align*}
\Psi_{\bfv}(\widetilde{\mathbf r})-\Psi_{\bfv}(\bfw)
&\le\frac{Q_{\bfw}(\widetilde{\mathbf r})-Q_{\bfw}(\bfw)}{2S}
\\
&\le-\theta\{f(\bfw)-f(\bfv)\}
-\frac{\theta\mu}{4}\|\bfz\|_2^2
\le-c\Psi_{\bfv}(\bfw).
\end{align*}
For the last inequality, use $f(\bfw)-f(\bfv)\ge0$,
$\|\bfz\|_1\le\|\bfz\|_2^2$, and
\[
 \theta=\frac1{2M}\ge c,\qquad
 \frac{\theta\mu}{4}\ge\frac1{8MK}=\frac c{2S}.
\]

By construction, every selected coordinate outcome has probability at least
$\varepsilon$. Independent coordinatewise rounding therefore gives
\begin{equation}\label{eq:offgrid-upper-selected-probability}
\Pr(\wt1=\widetilde{\mathbf r}\mid\bfA,\wt0=\bfw)
\ge\varepsilon^d.
\end{equation}
Since $\bfw,\bfv,\bfws\in[-M,M]^d$ and $f(\bfv)\ge0$,
\[
 0\le\Psi_{\bfv}(\bfw)
 \le\tfrac12\|\bfw-\bfws\|_2^2+\frac{\|\bfw-\bfv\|_1}{2S}
 \le2M^2d+\frac{Md}S=Hd.
\]
If $\bfw\ne\bfv$, the unit grid spacing gives
$\|\bfw-\bfv\|_1\ge1$ and hence $\Psi_{\bfv}(\bfw)\ge1/(2S)$.
Following the selected outcomes for at most $b_d$ transitions reaches
$\bfv$: otherwise, geometric decrease along the selected path would give
$\Psi_{\bfv}(\wt{b_d})\le q^{b_d}Hd<1/(2S)$ with $\wt{b_d}\ne\bfv$.
By \cref{eq:offgrid-upper-selected-probability}, this path has probability
at least $\varepsilon^{db_d}=p_d$. The same argument applies from every
state reached before the first visit to $\mathcal M$.
Conditioning successively at the block endpoints therefore proves
\cref{eq:offgrid-general-block-tail}; the path only needs to reach
$\bfv$, which need not be absorbing.

Taking $\ell=\lceil d/p_d\rceil$ in
\cref{eq:offgrid-general-block-tail} gives
$\tau_{\mathcal M}\le b_d\lceil d/p_d\rceil$ with probability at least
$1-e^{-d}$. Since $b_d=O(\log(d+1))$ and
$p_d^{-1}=\exp(db_d\log(1/\varepsilon))$, this proves
\cref{eq:offgrid-general-upper-rate}.
\end{proof}

\subsection{Target-location separation}

\subsubsection{Coordinate probabilities for a displaced target}
\begin{lemma}\label{lem:offgrid-location-binary}
Suppose $\|\bfA-\bfI_d\|_\infty\le C<1/3$ and
$\bfws=\Delta\bfone/4$. Set
\[
 p\defeq\frac{S(1-C)}{2(1+C)},\qquad
 q_+\defeq\frac{S(1-3C)}{5(1+C)}.
\]
For every $\bfw\in\{0,\Delta\}^d$,
$\bfw-\eta\bfA(\bfw-\bfws)\in(0,\Delta)^d$.
Consequently, $\{0,\Delta\}^d$ is invariant, and every $i\in[d]$ satisfies
\begin{equation}\label{eq:offgrid-location-coordinate-probabilities}
 \Pr(w_i^{(1)}=0\mid\bfA,\wt0=\bfw)\ge p,\qquad
 \Pr(w_i^{(1)}=\Delta\mid\bfA,\wt0=\bfw)\ge q_+.
\end{equation}
\end{lemma}

\begin{proof}
For $b_i\defeq\sum_{j\ne i}|A_{ij}|$,
\[
 |A_{ii}-1|+b_i\le C,\qquad
 1-C\le \lambda_{\max}(\bfA)\le1+C.
\]
For every $\zeta\ge1$,
\begin{equation}\label{eq:offgrid-location-row-ratio}
 \frac{A_{ii}+\zeta b_i}{\lambda_{\max}(\bfA)}\le1+\zeta C.
\end{equation}
If $\lambda_{\max}(\bfA)\ge1$, this follows from $A_{ii}+\zeta b_i\le1+\zeta C$.
If $\lambda_{\max}(\bfA)<1$, then $A_{ii}\le \lambda_{\max}(\bfA)<1$ and $b_i\le C-1+A_{ii}$, so
\[
 \frac{A_{ii}+\zeta b_i}{\lambda_{\max}(\bfA)}
 \le\zeta+1-\frac{\zeta(1-C)}{\lambda_{\max}(\bfA)}
 \le1+\zeta C.
\]

Normalize $\bfx\defeq\bfw/\Delta\in\{0,1\}^d$ and write
$\bfu\defeq\bfx-\eta\bfA(\bfx-\bfone/4)$.
If $x_i=0$, then
\[
 \frac\eta4(A_{ii}-3b_i)\le u_i\le\frac\eta4(A_{ii}+3b_i).
\]
Since $A_{ii}-3b_i\ge1-3C$, \cref{eq:offgrid-location-row-ratio} with $\zeta=3$ gives
\[
 u_i\ge\frac{S(1-3C)}{4(1+C)}\ge q_+,
 \qquad u_i\le\frac{S(1+3C)}4<\frac12.
\]
If $x_i=1$, then
\[
 1-\frac{3\eta}4(A_{ii}+b_i)\le u_i
 \le1-\frac{3\eta}4(A_{ii}-b_i).
\]
Using $A_{ii}-b_i\ge1-C$ and $\zeta=1$ gives
\[
 u_i\ge1-\frac{3S(1+C)}4
 \ge\frac{1-3C}4\ge q_+,
 \qquad
 1-u_i\ge\frac{3S(1-C)}{4(1+C)}\ge p.
\]
In both cases, $q_+\le u_i\le1-p$; for $x_i=0$, use $1-u_i>1/2\ge p$.
Clipping is inactive, and $\Pr(w_i^{(1)}=\Delta\mid\bfA,\wt0=\bfw)=u_i$.
\end{proof}

\subsubsection{Proof of \texorpdfstring{\cref{thm:location-main}}{Theorem \getrefnumber{thm:location-main}}}\label{app:offgrid-location}
\label{app:offgrid-location-constants}
\label{app:offgrid-location-proof}
The following choices are valid in \cref{thm:location-main}:
\begin{equation}\label{eq:offgrid-location-constants}
\begin{gathered}
 q\defeq1-\frac{S(1-C)}{2(1+C)},\qquad
 \rho\defeq\frac{S(1-3C)}{10(1+C)},\\
 a\defeq\frac{S(1-3C)^2}{40(1+C)},\qquad
 c\defeq\frac{S(1-3C)}{80(1+C)}.
\end{gathered}
\end{equation}
For $C\in(0,1/3)$, these constants satisfy $q,\rho\in(0,1)$,
$a,c>0$, and $a=(1-3C)\rho/4$.

\begin{proof}[Proof of \cref{thm:location-main}]
For (i), we use the potential $\psi(\bfw)\defeq\|\bfw\|_1/\Delta$.
The displacement of the target contributes an additive term to its
one-step expectation. The assumption $\varepsilon d\le1/8$ makes this
term small enough to retain multiplicative contraction away from
$\bfzero$, so \cref{lem:stopped-contraction} gives the hitting-time tail.
For (ii), \cref{lem:offgrid-location-binary} gives a positive lower bound
on the probability of each coordinate being nonzero. A conditional
Chernoff bound then keeps the Hamming distance proportional to $d$;
a deterministic objective-gap bound converts this distance into the
claimed optimization error.
Fix $\bfA$ and $\wt0=\Delta\bfone$; probabilities are over rounding.
The matrix assumption gives
\[
 (1-C)\bfI_d\preceq\bfA\preceq(1+C)\bfI_d,
 \qquad \|\bfA\bfone\|_\infty\le1+C.
\]
For $\bfw\in\mathcal W$ and $0\le\varepsilon\le1/4$,
$\bfws=\varepsilon\Delta\bfone$ and $\Delta\|\bfw\|_1\le\|\bfw\|_2^2$ give
\begin{align}
 f(\bfw)-f(\bfzero)
 &=\tfrac12\bfw^\top\bfA\bfw
   -\varepsilon\Delta\bfw^\top\bfA\bfone\notag\\
 &\ge\left(\frac{1-C}{2}-\varepsilon(1+C)\right)
       \|\bfw\|_2^2
 \ge\frac{1-3C}{4}\|\bfw\|_2^2.
 \label{eq:offgrid-location-gap}
\end{align}
Thus $\mathcal M=\{\bfzero\}$ for both targets.

For (i), the diagonal entries of $\bfJ$ are nonnegative.
The row sums and symmetry therefore give
\[
 \bigl\||\bfJ|\bigr\|_2\le\|\bfJ\|_1=\|\bfJ\|_\infty
 \le1-\eta(1-C)
 \le1-\frac{S(1-C)}{1+C}<1.
\]
The target displacement satisfies
\[
 \frac{\eta\|\bfA\bfws\|_1}{\Delta}
 \le\eta\varepsilon d(1+C)\le\frac{\eta(1+C)}8.
\]
For $\bfw\ne\bfzero$, \cref{lem:scalar-rounding} therefore gives
\begin{align*}
 \mathbb E[\psi(\wt1)\mid\wt0=\bfw]
 &\le\frac{\|\bfJ\bfw+\eta\bfA\bfws\|_1}{\Delta}\\
 &\le[1-\eta(1-C)]\psi(\bfw)+\frac{\eta(1+C)}8\\
 &\le\left[1-\frac{\eta(1-C)}2\right]\psi(\bfw)
 \le q\psi(\bfw).
\end{align*}
Here $\psi(\bfw)\ge1$,
$(1-C)-(1+C)/8\ge(1-C)/2$, and
$\eta\ge S/(1+C)$.
Stopping at the first visit to $\bfzero$ ensures that no contraction
assumption is needed after that visit. Apply \cref{lem:stopped-contraction}
with threshold $1$, $Z_t=\psi(\wt t)$,
$\tau=\tau_{\mathcal M}$, and $Z_0=d$ to obtain
$\Pr(\tau_{\mathcal M}>t)\le dq^t$.

For (ii), set
\[
 q_+\defeq\frac{S(1-3C)}{5(1+C)}=2\rho,\qquad
 \mathcal E\defeq\bigcap_{\substack{t\in\mathbb Z_{\ge0}\\t\le e^{cd}}}
 \{\hh t\ge q_+d/2\}.
\]
By \cref{lem:offgrid-location-binary}, $\hh{t+1}$ conditional on
$\mathcal F_{t}$ is a Bernoulli sum with mean at least $q_+d$.
The Chernoff bound $\Pr(X<\mu/2)\le e^{-\mu/8}$ for a Bernoulli sum
of mean $\mu$, followed by a union bound, gives
\[
 \Pr(\hh{t+1}<q_+d/2\mid\mathcal F_{t})
 \le e^{-q_+d/8}=e^{-2cd},
 \qquad \Pr(\mathcal E^c)\le e^{cd}e^{-2cd}
 \le e^{-cd}.
\]
Here $\hh0=d$. On $\mathcal E$, \cref{eq:offgrid-location-gap} gives
\[
 \hh t\ge\rho d>0,\qquad
 f(\wt t)-f^\star_{\mathcal W}
 \ge\frac{1-3C}{4}\Delta^2\hh t\ge a\Delta^2d
 \quad(0\le t\le e^{cd},\ t\in\mathbb Z).
\]
Since $\tau_{\mathcal M}$ is integer-valued,
$\tau_{\mathcal M}>e^{cd}$ on $\mathcal E$.
\end{proof}

\subsubsection{An upper bound for the displaced target}
\label{app:offgrid-location-upper}
\begin{proposition}\label{prop:offgrid-location-upper}
Suppose $\|\bfA-\bfI_d\|_\infty\le C<1/3$ and
$\bfws=\Delta\bfone/4$. Set $p\defeq S(1-C)/(2(1+C))$.
For every initializer $\wt0\in\{0,\Delta\}^d$ and integer $T\ge0$,
\begin{equation}\label{eq:offgrid-location-upper}
 \Pr(\tau_{\mathcal M}>T\mid\wt0)
 \le(1-p^d)^T\le e^{-Tp^d}.
\end{equation}
In particular, $\tau_{\mathcal M}\le\lceil dp^{-d}\rceil$ with probability
at least $1-e^{-d}$.
\end{proposition}
\begin{proof}
By \cref{lem:offgrid-location-binary,eq:offgrid-location-gap}, the binary
state space is invariant, $\mathcal M=\{\bfzero\}$, and independent rounding gives
$\Pr(\wt{t+1}=\bfzero\mid\mathcal F_{t})\ge p^d$.
On $\{\tau_{\mathcal M}>t\}$, this gives
$\Pr(\tau_{\mathcal M}>t+1\mid\mathcal F_t)\le1-p^d$.
Taking expectations and iterating yields
\[
 \Pr(\tau_{\mathcal M}>T\mid\wt0)
 \le(1-p^d)^T\le e^{-Tp^d},
\]
which proves \cref{eq:offgrid-location-upper}.
This argument does not require $\bfzero$ to be absorbing.
Taking $T=\lceil dp^{-d}\rceil$ gives the stated probability bound.
\end{proof}

\section{Improved dependence on the grid range}\label{app:logM-refinement}
In this section, we show that the constants in \cref{thm:rotation-separation,thm:gaussian-slow-main} can be chosen so that $\rho^{-1}$ and $d_0$ depend at most logarithmically on the grid range $M$.
Specifically, we improve the dependence on $M$ of the thresholds in the
conditional-mean conclusion of \cref{prop:spreading-drift} for the random
Hessians in \cref{app:exponential}. The proofs strengthen the matrix
estimates; once the conditional-mean bound is established, we apply
\cref{lem:amplification-trajectory} as in the baseline proofs.

\begin{proposition}
\label{prop:logM-refinement}
The following statements hold.
\begin{enumerate}[label=(\roman*),ref=\roman*,leftmargin=*,nosep]
\item\label{cond:logM-haar}
Fix $S\in(0,1)$, $0<a<b$, and $v>0$.
There exists $C_{\mathrm H}>0$, depending only on $S,a,b,v$,
such that, for every $M\in\mathbb N$, the constants
$\rho,c,d_0$ in \cref{thm:rotation-separation}
can be chosen to satisfy
\[
 \max\{\rho^{-1},c^{-2},d_0\}
 \le C_{\mathrm H}\log(8M).
\]

\item\label{cond:logM-gaussian}
Fix $S\in(0,1)$ and $R>0$.
There exists $C_{\mathrm G}>0$, depending only on $S,R$,
such that, for every $M\in\mathbb N$, the constants
$\rho,a,c,d_0$ in \cref{thm:gaussian-slow-main}
can be chosen to satisfy
\[
 \max\{\rho^{-1},d_0\}
 \le C_{\mathrm G}\log(8M),
 \qquad c\ge C_{\mathrm G}^{-1}.
\]
\end{enumerate}
\end{proposition}

The curvature constant $a$ in
part~(\ref{cond:logM-gaussian}) is specified separately in
\cref{eq:gaussian-curvature-candidates}.
We first establish the lattice estimates used in the proofs,
then prove parts~(\ref{cond:logM-haar})
and~(\ref{cond:logM-gaussian}) in
\cref{app:haar-refined-constants,app:gaussian-slow-refinement},
respectively.

\subsection{Lattice estimates}
\subsubsection{Spherical approximation by lattice points}
\label{app:haar-spherical-lemma-proof}
\begin{lemma}\label{lem:spherical-lattice-shell}
Let $D\ge2$ and let $1\le r\le D$ be integers.
Let $\bfv$ be uniform on the unit sphere in $\mathbb R^D$.
For every deterministic $R\ge0$ and $0<\varepsilon\le2^{-12}$,
\[
 \Pr\left(\exists\bfz\in\mathbb Z^D:
 \|\bfz\|_2\ge\sqrt r,\quad
 \|R\bfv-\bfz\|_2\le\varepsilon\sqrt r\right)
 \le e^{-D}.
\]
The same conclusion holds for a random radius, provided that, conditional
on the radius, the direction is uniform whenever the radius is positive.
\end{lemma}

\begin{proof}
We bound the probability for each lattice point by the area of a spherical
cap and then sum over the lattice points within distance $\varepsilon\sqrt r$
of the sphere. For large $R$, the lattice count has an upper bound
proportional to $R^{D-1}$, and the cap probability has an upper bound
proportional to $R^{-(D-1)}$. Multiplying these bounds eliminates $R$.
Set $s=\varepsilon\sqrt r$ and
\[
 \mathcal E_R\defeq\{\exists\bfz\in\mathbb Z^D:
       \|\bfz\|_2\ge\sqrt r,\ \|R\bfv-\bfz\|_2\le s\}.
\]
If $R<(1-\varepsilon)\sqrt r$, this event is empty.
Otherwise $R\ge\sqrt r/2$ and $s/R\le2\varepsilon<1/2$.
For each lattice point $\bfz$ with $|\|\bfz\|_2-R|\le s$, the event
$\mathcal E_{\bfz}\defeq\{\|R\bfv-\bfz\|_2\le s\}$ is contained in
a spherical cap of angular sine at most $s/R$. Writing $V_j$ for the
volume of the unit $j$-ball, projection onto the equatorial hyperplane gives
\[
 \Pr(\mathcal E_{\bfz})
 \le\frac{2V_{D-1}}{D V_D}(s/R)^{D-1}
 \le(2s/R)^{D-1}.
\]
The surface Jacobian is at most $2$ because $s/R<1/2$, and
$D V_D\ge2V_{D-1}$ follows by projecting the two hemispheres.
The Gaussian integral gives
$V_D\le(\sqrt{2\pi e}/\sqrt D)^D\le(5/\sqrt D)^D$:
on the ball of radius $\sqrt D$, the integrand
$e^{-\|\bfx\|_2^2/2}$ is at least $e^{-D/2}$.

If $R\le\sqrt D$, the disjoint unit cubes centered at these lattice
points lie in a ball of radius $R+s+\sqrt D/2\le2\sqrt D$.
There are therefore at most $10^D$ such lattice points, and
\[
 \Pr(\mathcal E_R)\le10^D(2s/R)^{D-1}
 \le10(40\varepsilon)^{D-1}\le e^{-D}.
\]
If $R\ge\sqrt D$, put $w=s+\sqrt D/2\le\sqrt D$.
The cubes lie in the annulus with radii $R-w$ and $R+w$, whose volume is
\[
 V_D\big((R+w)^D-(R-w)^D\big)
 \le2DwV_D(R+w)^{D-1}
 \le10D(10R/\sqrt D)^{D-1}.
\]
Thus
\[
 \Pr(\mathcal E_R)
 \le10D(10R/\sqrt D)^{D-1}(2s/R)^{D-1}
 \le10D(20\varepsilon)^{D-1}\le e^{-D}.
\]
Both final inequalities hold at $D=2$; their successive-dimension ratios
are at most $40\varepsilon$ and $30\varepsilon$, respectively, below $e^{-1}$.
The bound is uniform in $R$, so conditioning on a random radius proves
the last assertion; for $R=0$, the event is empty.
\end{proof}

\subsubsection{Lattice points in Euclidean balls}
\label{app:gaussian-shell-counting-proof}
\begin{lemma}\label{lem:gaussian-shell-counting}
For every $R>0$,
\begin{equation}\label{eq:gaussian-shell-ball-count}
 \left|\{\bfz\in\Delta\mathbb Z^d:
       \|\bfz\|_2\le R\Delta\sqrt d\}\right|
 \le[\sqrt{2\pi e}(R+1/2)]^d.
\end{equation}
At radius $R=1/4$, the sharper bound
\begin{equation}\label{eq:gaussian-shell-small-ball-count}
 \left|\{\bfz\in\Delta\mathbb Z^d:
       \|\bfz\|_2\le\Delta\sqrt d/4\}\right|\le e^{d/3}
\end{equation}
holds.
\end{lemma}

\begin{proof}
By rescaling, take $\Delta=1$.
The disjoint cubes $\bfz+[-1/2,1/2)^d$ with $\|\bfz\|_2\le R\sqrt d$
lie in the ball of radius $(R+1/2)\sqrt d$.
For $R'>0$,
\[
 \operatorname{vol}_d\{\|\bfx\|_2\le R'\sqrt d\}
 \le e^{d/2}\int_{\mathbb R^d}
       e^{-\|\bfx\|_2^2/(2R'^2)}\,d\bfx
 =[\sqrt{2\pi e}\,R']^d,
\]
using the integrand's lower bound $e^{-d/2}$ on the ball.
Take $R'=R+1/2$.
For $\|\bfz\|_2^2\le d/16$, $1\le e^{d/4}e^{-4\|\bfz\|_2^2}$, so
\begin{align*}
 \left|\{\bfz\in\mathbb Z^d:\|\bfz\|_2^2\le d/16\}\right|
 &\le e^{d/4}\left(\sum_{a\in\mathbb Z}e^{-4a^2}\right)^d\\
 &\le\left[e^{1/4}
    \left(1+\frac{2e^{-4}}{1-e^{-12}}\right)\right]^d
 \le e^{d/3}.
\end{align*}
Here $a^2\ge1+3(a-1)$ for integers $a\ge1$,
$\log(1+x)\le x$, and $2e^{-4}/(1-e^{-12})<1/12$.
\end{proof}

\subsection{Haar eigenbases}
Use the Haar model of \cref{app:haar-shared-setup}, with deterministic
eigenvalues in $[a,b]$, $0\le a<b$, and empirical variance at least $v^2>0$.
The positive variance ensures that $\lambda_{\max}(\bfA)>0$.
For this subsection, use the constants from
\cref{eq:haar-direction-constants,eq:haar-matrix-constants}:
\begin{equation}\label{eq:haar-refined-shared-constants}
 \begin{gathered}
 q=\frac1{256}\min\left\{1,\left(\frac v{b-a}\right)^4\right\},
 \qquad u=\frac{Sv}{128b},\\
 \delta=\frac{q^2}{16e(1+4/u)},
 \qquad\theta=\min\{\delta/2,u^2/9\}.
 \end{gathered}
\end{equation}
The bound in \cref{lem:haar-real-sparse-spreading} controls displacements
with at most $\theta d$ nonzero coordinates. For the remaining
displacements, the following lattice estimate gives a threshold
proportional to $d/\log(8M)$. Define
\begin{equation}\label{eq:haar-dense-constants}
 \varepsilon\defeq2^{-12},\qquad
 Q\defeq1+\frac{2^{16}}{(1-S)\sqrt\theta},\qquad
 \chi\defeq\frac1{4096Q^2}.
\end{equation}

\subsubsection{A lower bound under \texorpdfstring{$\|\bfz\|_0>\theta d$}{support size greater than theta d}}
\label{app:haar-spherical-shell}
\label{app:haar-dense-proof}
\begin{lemma}\label{lem:haar-dense-mean-logM}
Under the Haar model above, if $d\ge4/\theta$ and
$1\le k\le\chi d/\log(8M)$ is real,
then, with probability at least $1-e^{-d/4}$ over $\bfU$,
\[
 \sum_i\min\{1,|(\bfJ\bfz)_i|\}\ge4k
 \quad\text{for every }\bfz\in\mathbb Z^d
 \text{ with }\|\bfz\|_\infty\le2M,\quad\|\bfz\|_0>\theta d.
\]
\end{lemma}

\begin{proof}
We show that a sum below $4k$ in the statement forces an event in which
a random vector is close to a nonzero lattice point. Such a sum forces
$\bfJ\bfz$ to be close to a vector supported on at most
$\lfloor4k\rfloor$ coordinates. For each deterministic net point
$\mathbf b_0$ supported on $\mathcal I$, the subvector
$(\bfJ^{-1}\mathbf b_0)_{\mathcal I^c}$ has uniform direction conditional on
its norm being fixed and positive.
We first apply \cref{lem:spherical-lattice-shell} and a union bound to
exclude all such lattice approximations. We then show that a sum below
$4k$ would force one of the excluded events.
Put $s=\lfloor4k\rfloor$ and
$r_0=\lfloor\theta d/2\rfloor\ge\theta d/4$.
Since $(1-S)\bfI_d\preceq\bfJ\preceq\bfI_d$, we have $\|\bfJ\|_2\le1$ and
$\|\bfJ^{-1}\|_2\le (1-S)^{-1}$.
For each $\mathcal I\subseteq[d]$ with $|\mathcal I|\le s$, choose a deterministic
$a_0$-net $\mathcal N_{\mathcal I}$ of
$\{\mathbf b:b_i=0\ (i\notin \mathcal I),\ \|\mathbf b\|_2\le2M\sqrt d\}$, where
$a_0=\varepsilon(1-S)\sqrt{r_0}/2$.
The volume bound gives
\[
 |\mathcal N_{\mathcal I}|\le(1+4M\sqrt d/a_0)^{|\mathcal I|}
 \le\left(1+\frac{16M}{\varepsilon(1-S)\sqrt\theta}\right)^{|\mathcal I|}
 \le(QM)^{|\mathcal I|}.
\]
For each $\mathbf b_0\in\mathcal N_{\mathcal I}$, define
\[
 \mathcal B_{\mathcal I,\mathbf b_0}\defeq
 \left\{\exists\bfz'\in\mathbb Z^{d-|\mathcal I|}:
 \|\bfz'\|_2\ge\sqrt{r_0},\quad
 \|(\bfJ^{-1}\mathbf b_0)_{\mathcal I^c}-\bfz'\|_2
 \le\varepsilon\sqrt{r_0}\right\}.
\]
Conjugation by orthogonal matrices acting identically on $\mathcal I$ preserves
the law of $\bfJ$ and fixes $\mathbf b_0$.
Thus, conditional on its norm, $(\bfJ^{-1}\mathbf b_0)_{\mathcal I^c}$ has
uniform direction whenever its norm is positive. Since
$d-|\mathcal I|\ge d/2\ge2$ and $r_0\le d-|\mathcal I|$,
\cref{lem:spherical-lattice-shell} gives
$\Pr(\mathcal B_{\mathcal I,\mathbf b_0})\le e^{-(d-|\mathcal I|)}\le e^{-d/2}$.

Set $p=s/d\le4\chi/\log(8M)<1/2$. Since
\[
 \sum_{j=0}^s\binom dj
 \le\exp\{d[-p\log p-(1-p)\log(1-p)]\},
\]
the number of pairs $(\mathcal I,\mathbf b_0)$ is at most
\[
 \exp\{d[-p\log p-(1-p)\log(1-p)+p\log(QM)]\}.
\]
Monotonicity of $x\log(eQM/x)$ gives
\begin{align*}
 &-p\log p-(1-p)\log(1-p)+p\log(QM)\\
 &\le\frac{4\chi}{\log(8M)}
       \log\frac{eQM\log(8M)}{4\chi}\\
 &=\frac{\log(1024e)+3\log Q+\log M+\log\log(8M)}
        {1024Q^2\log(8M)}\\
 &\le\frac{6+(3/2)Q}{1024Q^2}<\frac14.
\end{align*}
Here $\log(8M)>2$, $\log M,\log\log(8M)\le\log(8M)$,
$\log Q\le Q$, and $\log(1024e)<8$.
For $\mathcal E_2\defeq
\bigcap_{|\mathcal I|\le s}\bigcap_{\mathbf b_0\in\mathcal N_{\mathcal I}}
\mathcal B_{\mathcal I,\mathbf b_0}^c$, the union bound gives
$\Pr(\mathcal E_2^c)\le e^{-d/4}$.

On $\mathcal E_2$, suppose an admissible $\bfz$ satisfies
$\|\bfz\|_0>\theta d$ and
$\mu\defeq\sum_i\min\{1,|(\bfJ\bfz)_i|\}<4k$.
Set $\bfx=\bfJ\bfz$, $\mathcal I=\{i:|x_i|\ge1\}$, and
$\mathbf b=\bfx_{\mathcal I}$ extended by zero outside $\mathcal I$.
Then $|\mathcal I|\le\mu<4k$, so $|\mathcal I|\le s$, and
\[
 \|\bfx-\mathbf b\|_2^2
 =\sum_{i\notin \mathcal I}x_i^2\le\sum_{i\notin \mathcal I}|x_i|\le\mu<4k,
 \qquad \|\mathbf b\|_2\le2M\sqrt d.
\]
Choose $\mathbf b_0\in\mathcal N_{\mathcal I}$ with
$\|\mathbf b-\mathbf b_0\|_2\le a_0$.
The parameter bounds
\[
 \chi\le\frac{\varepsilon^2(1-S)^2\theta}{2^{20}},
 \qquad k\le\chi d/2,\qquad r_0\ge\theta d/4
\]
imply $k\le\varepsilon^2(1-S)^2r_0/16$ and
$4k\le\theta d/2$. Therefore
\[
 \|\bfz-\bfJ^{-1}\mathbf b_0\|_2
 \le\frac{2\sqrt k+a_0}{(1-S)}\le\varepsilon\sqrt{r_0},
 \qquad
 \|\bfz_{\mathcal I^c}\|_2^2\ge\|\bfz\|_0-|\mathcal I|>\theta d-4k\ge r_0.
\]
This is the excluded event $\mathcal B_{\mathcal I,\mathbf b_0}$, a contradiction.
\end{proof}

\subsubsection{Conditional Hamming-distance expectation for a Haar eigenbasis}
\label{app:haar-mean-proof}
\label{app:haar-mean-lemma-proof}
Combining the preceding estimate with \cref{prop:spreading-drift}
gives the larger of the two admissible thresholds. Set
\begin{equation}\label{eq:haar-theorem-constants}
 \rho\defeq\frac12\max\left\{
 \frac{1-S^2}{144M^2}\min\{u^2,\delta/2\},\,
 \frac{1}{2^{12}(1+2^{16}/((1-S)\sqrt\theta))^2\log(8M)}
 \right\}.
\end{equation}

\begin{lemma}\label{lem:haar-direct-amplification-logM}
Under the Haar model and constants above, fix
$\bfws\in\mathcal W^\circ$ independently of $\bfU$.
If $d\ge4/\theta$, then, with probability at least $1-e^{-qd/4}$ over $\bfU$,
\[
 \hb(\bfw)\ge4\sqrt{k\min\{h(\bfw),k\}}
 \quad\text{for every }\bfw\in\mathcal W\setminus\{\bfws\}
 \text{ and every real }1\le k\le2\rho d.
\]
Moreover, $\mathcal M=\{\bfws\}$ almost surely.
\end{lemma}

\begin{proof}
We verify the conditional-mean hypothesis of
\cref{lem:amplification-trajectory} at the largest permitted threshold
$k=2\rho d$. When the first term in \cref{eq:haar-theorem-constants}
is maximal, \cref{prop:spreading-drift} suffices. When the second term is
larger, we use \cref{lem:rounded-map-spreading}(i) for displacements with
at most $\theta d$ nonzero coordinates and
\cref{lem:haar-dense-mean-logM} for the remaining displacements.
The spectrum is positive semidefinite and nonzero, so
\cref{lem:gaussian-unique} gives $\mathcal M=\{\bfws\}$ almost surely,
including when $a=0$. On this probability-one event, since $\bfws$ is
interior, coordinatewise stochastic rounding gives
\[
 h(\bfw)=\|\bfw-\bfws\|_0,\qquad
 \hb(\bfw)=\sum_i\min\{1,|(\bfJ(\bfw-\bfws))_i|/\Delta\}
 \quad(\bfw\in\mathcal W).
\]
Let $\xi_1,\xi_2$ denote, respectively, the two expressions in the maximum
defining $\rho$ above, so $2\rho=\max\{\xi_1,\xi_2\}$.
The threshold range is empty if $2\rho d<1$. Otherwise it suffices by
monotonicity to take $k=2\rho d$.
The dimension hypothesis gives
\[
 d\ge\frac4\theta\ge\frac2{\delta},\qquad
 \frac4\theta\ge\frac{128e}{q^2}
 \ge\frac{4\log9}{q}.
\]
Define
\[
 \mathcal E_1\defeq\left\{
 \|\bfK\bfz\|_1\ge u\sqrt d\,\|\bfz\|_2
 \text{ for every }\bfz\in\mathbb R^d\text{ with }
 1\le\|\bfz\|_0\le\delta d\right\},
\]
and
\[
 \mathcal E_2(k)\defeq
 \left\{\sum_i\min\{1,|(\bfJ\bfz)_i|\}\ge4k
 \text{ for every }\bfz\in\mathbb Z^d\text{ with }
 \|\bfz\|_\infty\le2M,\ \|\bfz\|_0>\theta d\right\}.
\]
On $\mathcal E_1$, use $m=u\sqrt d$ and
$r=\lfloor\delta d\rfloor\ge\delta d/2$.
If $\xi_1\ge\xi_2$, then
\[
 \frac{1-S^2}{144M^2}\min\{m^2,r\}
 \ge\frac{1-S^2}{144M^2}\min\{u^2,\delta/2\}d
 =\xi_1d=k.
\]
Hence \cref{prop:spreading-drift} gives
$\hb(\bfw)\ge4\sqrt{k\min\{h(\bfw),k\}}$ for every
$\bfw\in\mathcal W\setminus\{\bfws\}$, with probability at least
$1-e^{-qd/2}$.

If $\xi_2>\xi_1$, then $k=\chi d/\log(8M)$ by
\cref{eq:haar-dense-constants}.
By \cref{lem:haar-real-sparse-spreading,lem:haar-dense-mean-logM},
\[
 \Pr\big((\mathcal E_1\cap\mathcal E_2(k))^c\big)
 \le e^{-qd/2}+e^{-d/4}
 \le2e^{-qd/2}\le e^{-qd/4}.
\]
For $1\le h\defeq h(\bfw)\le\theta d$, apply
\cref{lem:rounded-map-spreading}(i)
with $m=u\sqrt d$ and $r=\lfloor\delta d\rfloor$.
The event $\mathcal E_1$ verifies its spreading assumption, and
$h\le\theta d\le\min\{r,m^2/9\}$.
Thus
\[
 \hb(\bfw)\ge\frac u3\sqrt{dh}
 \ge4\sqrt{kh}\ge4\sqrt{k\min\{h,k\}}.
\]
Indeed, $\theta\le\min\{\delta/2,u^2/9\}$ and
\[
 \chi\le
 \frac{\varepsilon^2(1-S)^2\theta}{2^{20}},\qquad
 \log(8M)>2\quad\Longrightarrow\quad k\le u^2d/144.
\]
For $h(\bfw)>\theta d$, apply $\mathcal E_2(k)$ to the integer vector
$(\bfw-\bfws)/\Delta$, whose coordinates have magnitude at most $2M$.
This gives
\[
 \hb(\bfw)=\sum_i\min\{1,|(\bfJ(\bfw-\bfws))_i|/\Delta\}
 \ge4k=4\sqrt{k\min\{h(\bfw),k\}},
\]
since $k\le\theta d$.
Which term attains the maximum in \cref{eq:haar-theorem-constants}
depends only on the fixed parameters, so no additional union bound
is needed. Monotonicity gives every smaller real threshold on the same event.
\end{proof}

\subsubsection{Proof of part~(\ref{cond:logM-haar}) of \cref{{prop:logM-refinement}}}
\label{app:haar-refined-constants}
Use \cref{eq:haar-refined-shared-constants,eq:haar-theorem-constants}.
The threshold $k=\rho d$ determines the exponential time horizon $e^k$.
Set
\begin{equation}\label{eq:haar-dimension-threshold}
 c\defeq\min\{q/8,\sqrt\rho/32\},\qquad
 d_0\defeq\left\lceil\max\left\{
 e^8,\frac4\theta,\frac1\rho,
 \left(\frac{\log2}{c}\right)^2
 \right\}\right\rceil.
\end{equation}

For fixed $S,a,b,v$, the second term in
\cref{eq:haar-theorem-constants} yields
\[
\rho^{-1}=O(\log(8M)),\qquad
c^{-2}=O(\log(8M)),\qquad d_0=O(\log(8M)).
\]
These bounds hold uniformly for $M\ge1$; they are $O(\log M)$ as $M\to\infty$.

\begin{proof}
As in the proof sketch of \cref{thm:rotation-separation}, we first
lower-bound the conditional expectation of the next Hamming distance
uniformly over the current iterate. Here
\cref{lem:haar-direct-amplification-logM} supplies this bound at the
improved threshold $k=\rho d$. Conditional on this matrix event,
\cref{lem:amplification-trajectory} gives the recurrence and excludes
hitting up to time $e^k$. Finally, $\bfA\succeq a\bfI_d$ converts the
Hamming-distance lower bound into the claimed objective lower bound.
Fix $d\ge d_0\ge4/\theta$ and set $k=\rho d\ge1$.
Let $\mathcal B_k$ be the event that, for every $\bfw\in\mathcal W\setminus\{\bfws\}$,
\[
\hb(\bfw)\ge4\sqrt{k\min\{h(\bfw),k\}}.
\]
By \cref{lem:haar-direct-amplification-logM},
$\Pr(\mathcal B_k^c)\le e^{-qd/4}$.
Define
\[
\mathcal E_k\defeq
\bigcap_{\substack{t\in\mathbb Z_{\ge0}\\t<e^k}}
\{\hh{t+1}\ge\min\{k,2\sqrt{k\hh t}\}\}.
\]
Apply \cref{lem:amplification-trajectory} conditionally on $\bfU$.
It gives
$\Pr(\mathcal E_k^c\mid\bfU)\le e^{-\sqrt k/16}$ on $\mathcal B_k$.
Hence
\[
\Pr(\mathcal E_k^c)\le e^{-qd/4}+e^{-\sqrt k/16}
\le2e^{-2c\sqrt d}\le e^{-c\sqrt d},
\]
since $\sqrt d\ge\log2/c$. On $\mathcal E_k$,
$\tau_{\mathcal M}>e^k$. Moreover, $\bfA\succeq a\bfI_d$ and
\cref{eq:trajectory-entry-consequence} give
\[
 \begin{aligned}
 f(\wt t)
 &=\frac12(\wt t-\bfws)^\top\bfA(\wt t-\bfws)\\
 &\ge\frac a2\|\wt t-\bfws\|_2^2
 \ge\frac a2\Delta^2\hh t
 \ge\frac a2\Delta^2k,
 \end{aligned}
\]
for every integer $t$ satisfying
$\log_2(1+\tfrac12\log_2 k)\le t\le e^k$.
The middle inequality uses the fact that every nonzero coordinate of
$\wt t-\bfws$ has magnitude at least $\Delta$.
\end{proof}

\subsection{Gaussian designs}
Throughout this subsection, use the Gaussian model of
\cref{thm:gaussian-slow-main}.

\subsubsection{Variance of an underdetermined Gaussian spectrum}
\begin{lemma}\label{lem:gaussian-spectral-variance}
Let $d\ge4$ and $1\le n<d$.
Write $\lambda_1,\ldots,\lambda_d$ for the ordered eigenvalues of $\bfA$ and
$\bar\lambda=d^{-1}\operatorname{tr}(\bfA)$.
Then, with probability at least
$1-3e^{-d/1728}$,
\[
 \frac1d\sum_{i=1}^d(\lambda_i-\bar\lambda)^2
 \ge\frac d{12n}\ge\frac1{12}.
\]
\end{lemma}

\begin{proof}
We lower-bound the spectral variance by the squared entries in two
off-diagonal blocks of $\bfA$. Splitting the columns of $\bfX$ into two
groups makes their total squared magnitude a Gaussian quadratic form
conditional on the first group. A lower-tail bound for this quadratic
form will give the required spectral variance.
Write $\bfX=[\mathbf Y,\bfZ]$, where $\mathbf Y$ has
$d_1=\lfloor d/2\rfloor\ge d/3$ columns and $\bfZ$ has
$d_2=d-d_1\ge d/2$ columns. Put $\bfB=\mathbf Y\mathbf Y^\top$ and
\[
 \mathcal E_0\defeq
 \{\operatorname{tr}(\bfB)\ge nd_1/2,\quad
   \|\mathbf Y\|_2\le\sqrt n+\sqrt{d_1}+\sqrt d\}.
\]
The chi-square Laplace transform and Gaussian norm bound give
\[
 \Pr(\operatorname{tr}(\bfB)<nd_1/2)
 \le e^{-nd_1/16}\le e^{-nd/48},\qquad
 \Pr(\|\mathbf Y\|_2>\sqrt n+\sqrt{d_1}+\sqrt d)\le e^{-d/2}.
\]
On $\mathcal E_0$, $\operatorname{tr}(\bfB)\ge nd/6>0$ and
$\|\bfB\|_2\le9d$ because $n<d$.
Conditional on $\mathbf Y$, write the columns of $\bfZ$ as $\bfz_j$ and set
\[
 Q=\sum_{i=1}^{d_1}\sum_{j=1}^{d_2}(\mathbf Y^\top\bfZ)_{ij}^2
   =\sum_{j=1}^{d_2}\bfz_j^\top\bfB\bfz_j,
 \qquad \mu=d_2\operatorname{tr}(\bfB).
\]
For $s\ge0$, Gaussian integration and $\log(1+x)\ge x-x^2/2$ give
\[
 \mathbb E[e^{-sQ}\mid\mathbf Y]
 =\det(\bfI_n+2s\bfB)^{-d_2/2}
 \le\exp\{-s\mu+s^2d_2\operatorname{tr}(\bfB^2)\}.
\]
On $\mathcal E_0$, Markov's inequality with
$s=\operatorname{tr}(\bfB)/[4\operatorname{tr}(\bfB^2)]$ yields
\[
 \Pr(Q<\mu/2\mid\mathbf Y)
 \le\exp\left\{-\frac{d_2\operatorname{tr}(\bfB)^2}
                         {16\operatorname{tr}(\bfB^2)}\right\}
 \le\exp\left\{-\frac{d_2\operatorname{tr}(\bfB)}{16\|\bfB\|_2}\right\}
 \le e^{-nd/1728}.
\]
Thus $\mathcal E=\mathcal E_0\cap\{Q\ge\mu/2\}$ satisfies
\[
 \Pr(\mathcal E^c)\le e^{-nd/48}+e^{-d/2}+e^{-nd/1728}
 \le3e^{-d/1728}.
\]
On $\mathcal E$, $Q\ge nd^2/24$, and the two off-diagonal Gram blocks give
\[
 \frac1d\sum_i(\lambda_i-\bar\lambda)^2
 =\frac1d\operatorname{tr}\bigl((\bfA-\bar\lambda\bfI_d)^2\bigr)
 \ge\frac{2Q}{dn^2}\ge\frac d{12n}.
\]
\end{proof}

\subsubsection{Uniform conditional-mean bounds for Gaussian designs}
\label{app:gaussian-shell}
\label{app:gaussian-shell-proof}
We prove the conditional-mean lower bound in
\cref{lem:gaussian-shell-mean} uniformly over all grid displacements.
We first bound the probability of failure for a fixed displacement in
\cref{lem:gaussian-shell-collapse}, then sum these bounds over displacements
grouped by their Euclidean norms.

For the following two lemmas, assume $n\ge d$, define $\eta_0,g$,
and choose a real $k$ as follows:
\begin{equation}\label{eq:gaussian-shell-constants}
\begin{gathered}
 \eta_0\defeq S/(1+2\sqrt{d/n})^2,\qquad
 g\defeq\eta_0\sqrt{d/n},\\
 1\le k\le\frac1{2^{16}}\min\left\{g^2d,\frac d{\log(8M)}\right\}.
\end{gathered}
\end{equation}
Here $0<g<1$, $d\ge2^{16}$, and
$g^2d=S^2d^2/[n(1+2\sqrt{d/n})^4]$ is independent of $M$.

The actual step size $\eta=S/\lambda_{\max}(\bfA)$ depends on the
Gaussian design. We therefore bound the probability of failure
simultaneously over all $\eta'\ge\eta_0$. For
$\bfz\in\Delta\mathbb Z^d\setminus\{\bfzero\}$, define
\[
 \mathcal B_{\bfz}\defeq\left\{\exists\eta'\ge\eta_0:
 \sum_i\min\{1,|((\bfI_d-\eta'\bfA)\bfz)_i|/\Delta\}
 <4\sqrt{k\min\{\|\bfz\|_0,k\}}\right\}.
\]

\paragraph{A fixed displacement.}
\label{app:gaussian-shell-collapse-proof}
\begin{lemma}\label{lem:gaussian-shell-collapse}
Under \cref{eq:gaussian-shell-constants}, for a deterministic nonzero
$\bfz\in\Delta\mathbb Z^d$, define
\begin{equation}\label{eq:gaussian-shell-displacement-notation}
 r\defeq\frac{\|\bfz\|_2}{\Delta\sqrt d},\qquad
 u\defeq4\sqrt{k\min\{\|\bfz\|_0,k\}},\qquad
 \ell\defeq\lfloor4k\rfloor,\qquad p\defeq d-\ell-1.
\end{equation}
Then $p\ge99d/100$ and
\begin{equation}\label{eq:gaussian-shell-collapse}
 \Pr(\mathcal B_{\bfz})
 \le\binom d\ell\left(\frac{6u}{grp}\right)^p.
\end{equation}
\end{lemma}

\begin{proof}[Proof of \cref{lem:gaussian-shell-collapse}]
We first show that $\mathcal B_{\bfz}$ forces a small $\ell_1$ norm on
some set of $p+1$ coordinates. On that set, projecting orthogonally to
$\bfz$ removes its deterministic contribution for every $\eta'\ge\eta_0$
simultaneously. We can then apply the Gaussian density bound to a fixed
projected $\ell_1$ ball and sum over the choices of coordinates.
Since $k\ge1$ and $k\le d/2^{16}$,
$p=d-\ell-1\ge d-5k\ge99d/100$.
On $\mathcal B_{\bfz}$, some $\eta'\ge\eta_0$ gives
$\bfu=(\bfI_d-\eta'\bfA)\bfz$ with at most $\ell$ coordinates satisfying
$|u_i|\ge\Delta$, since $\sum_i\min\{1,|u_i|/\Delta\}<u\le4k$.
Deleting these and additional coordinates leaves $|\mathcal I|=p+1$ with
\begin{equation}\label{eq:gaussian-shell-unsaturated}
 \|\bfu_{\mathcal I}\|_1<u\Delta.
\end{equation}
Define
\[
 \mathcal B_{\mathcal I}\defeq\{\exists\eta'\ge\eta_0:
   \|((\bfI_d-\eta'\bfA)\bfz)_{\mathcal I}\|_1<u\Delta\}.
\]
Then $\mathcal B_{\bfz}\subseteq\bigcup_{|\mathcal I|=p+1}\mathcal B_{\mathcal I}$.
For each $\mathcal I$, choose $\mathbf P_{\mathcal I}$ with $p$ orthonormal rows in
$\bfz_{\mathcal I}^\perp$ (any such rows if $\bfz_{\mathcal I}=\bfzero$).
Condition on $Z=\|\bfX\bfz\|_2^2/(n\|\bfz\|_2^2)\sim\chi_n^2/n$
in \cref{lem:gaussian-shell-wishart}. With
$\sigma=\|\bfz\|_2\sqrt{Z/n}>0$ almost surely,
\[
 (\bfA\bfz)_{\mathcal I}=Z\bfz_{\mathcal I}+\sigma\bfg_{\mathcal I},\qquad
 \mathbf P_{\mathcal I}\bfz_{\mathcal I}=\bfzero,\qquad
 \mathbf P_{\mathcal I}\bfg_{\mathcal I}\mid Z\sim\mathcal N(\bfzero,\bfI_p).
\]
Conditional on $Z$, the projection $\mathbf P_{\mathcal I}(\bfA\bfz)_{\mathcal I}$
is Gaussian with covariance $\sigma^2\bfI_p$ and mean zero, so its
density is at most $(2\pi\sigma^2)^{-p/2}$.
Apply \cref{lem:projected-small-ball-reduction} to this conditional law,
with $\bfy=(\bfA\bfz)_{\mathcal I}$, $\mathbf a=\bfz_{\mathcal I}$,
$\mathbf P=\mathbf P_{\mathcal I}$, and
$\mathcal K=\{\bfx\in\mathbb R^{\mathcal I}:\|\bfx\|_1\le u\Delta\}$.
In this application,
\[
 \mathbf P_{\mathcal I}((\bfI_d-\eta'\bfA)\bfz)_{\mathcal I}
 =-\eta'\mathbf P_{\mathcal I}(\bfA\bfz)_{\mathcal I},
 \qquad
 -\frac1{\eta'}\mathbf P_{\mathcal I} \mathcal K
 \subseteq\frac1{\eta_0}\mathbf P_{\mathcal I} \mathcal K
 \quad(\eta'\ge\eta_0).
\]
The equality removes $\bfz_{\mathcal I}$, and the inclusion uses the convexity
and symmetry of $\mathcal K$. Consequently, a single projected set bounds
$\mathcal B_{\mathcal I}$, including the union over all $\eta'\ge\eta_0$.
It remains to bound $\operatorname{vol}_p(\mathbf P_{\mathcal I} \mathcal K)$.
Let $\bfv$ be a unit vector spanning $\ker(\mathbf P_{\mathcal I})$.
For any $\bfx\in\mathcal K$, varying $\bfx+t\bfv$ preserves its projection
$\mathbf P_{\mathcal I}\bfx$.
The function $t\mapsto\|\bfx+t\bfv\|_1$ is continuous and piecewise linear,
and tends to infinity as $|t|\to\infty$.
A minimum occurs at a point where at least one coordinate vanishes:
choose an endpoint of the interval of minimizers, where the slope must change.
The minimizing vector still belongs to $\mathcal K$ and has the same
projection as $\bfx$.
Consequently,
\[
 \mathbf P_{\mathcal I}\mathcal K
 \subseteq\bigcup_{i\in\mathcal I}
 \mathbf P_{\mathcal I}\bigl(\mathcal K\cap\{x_i=0\}\bigr).
\]
Each coordinate section is a $p$-dimensional $\ell_1$ ball of radius
$u\Delta$, with volume $(2u\Delta)^p/p!$.
Let $\mathbf P_{\mathcal I,-i}$ be $\mathbf P_{\mathcal I}$ with the column
indexed by $i$ removed. The Cauchy--Binet identity gives
\[
 \sum_{i\in\mathcal I}\det(\mathbf P_{\mathcal I,-i})^2
 =\det(\mathbf P_{\mathcal I}\mathbf P_{\mathcal I}^{\top})=1.
\]
Summing the projected volumes and applying Cauchy--Schwarz therefore gives
\begin{equation}\label{eq:gaussian-shell-projection-volume}
 \begin{aligned}
 \operatorname{vol}_p(\mathbf P_{\mathcal I} \mathcal K)
 &\le\frac{(2u\Delta)^p}{p!}
     \sum_{i\in\mathcal I}|\det(\mathbf P_{\mathcal I,-i})|\\
 &\le\frac{(2u\Delta)^p\sqrt{p+1}}{p!}.
 \end{aligned}
\end{equation}
Thus
\[
 \Pr(\mathcal B_{\mathcal I}\mid Z)
 \le(2\pi)^{-p/2}
 \frac{(2u\Delta)^p\sqrt{p+1}}{p!(\eta_0\sigma)^p}.
\]
Since $\sigma=\|\bfz\|_2\sqrt{Z/n}$, averaging this conditional bound
requires an upper bound on $\mathbb E[Z^{-p/2}]$.
Since $n-p\ge d-p=\ell+1\ge5$, chi-square integration gives, for
integers $j\ge1$ with $2j+2\le n$,
\[
 \mathbb E[Z^{-j}]
 =\prod_{a=1}^j\frac n{n-2a}
 \le\frac{(j+1)^j}{j!}\le e^{2j}.
\]
Here each factor decreases with $n$, and
$\log(j!)\ge\int_1^j\log x\,dx\ge j\log j-j$.
Together with $\mathbb E[Z^0]=1$, this gives
$\mathbb E[Z^{-p/2}]\le e^p$ for even $p$.
For $p=2j+1$, Cauchy--Schwarz gives
\begin{equation}\label{eq:gaussian-shell-inverse-moment}
 \mathbb E[Z^{-p/2}]
 \le\bigl(\mathbb E[Z^{-j}]\mathbb E[Z^{-(j+1)}]\bigr)^{1/2}
 \le e^p.
\end{equation}
To absorb the factor $\sqrt{p+1}$, concavity of $\log$ on each interval
$[j-1/2,j+1/2]$ gives
\[
 \begin{aligned}
 \log(p!)
 &\ge\int_{1/2}^{p+1/2}\log x\,dx\\
 &=(p+1/2)\log(p+1/2)-p+\tfrac12\log2\\
 &\ge p\log p-p+\tfrac12\log(p+1).
 \end{aligned}
\]
Thus $p!\ge\sqrt{p+1}(p/e)^p$. Using this bound,
$\mathbb E[Z^{-p/2}]\le e^p$, and
$\eta_0\|\bfz\|_2/(\Delta\sqrt n)=gr$ gives
\[
 \Pr(\mathcal B_{\mathcal I})
 \le\left(\frac{2e^2u}{\sqrt{2\pi}\,grp}\right)^p
 \le\left(\frac{6u}{grp}\right)^p.
\]
Sum over the $\binom d\ell$ choices of $\mathcal I$.
\end{proof}

\paragraph{Uniformity over grid displacements.}
\label{app:gaussian-shell-mean-proof}
We now sum the fixed-displacement probability bounds to obtain the
conditional-mean inequality simultaneously at every nonoptimal grid point.
\begin{lemma}\label{lem:gaussian-shell-mean}\label{thm:gaussian-shell}
Under \cref{eq:gaussian-shell-constants}, fix
$\bfws\in\mathcal W^\circ$ independently of $\bfX$.
There is an event depending only on $\bfX$, with probability at least
$1-e^{-d/2}-2e^{-d}$, on which
$\lambda_{\max}(\bfA)\le(1+2\sqrt{d/n})^2$ and
\begin{equation}\label{eq:gaussian-shell-amplification}
 \hb(\bfw)\ge4\sqrt{k\min\{h(\bfw),k\}}
 \qquad(\bfw\in\mathcal W\setminus\{\bfws\}).
\end{equation}
\end{lemma}

\begin{proof}[Proof of \cref{lem:gaussian-shell-mean}]
We first exclude $\mathcal B_{\bfz}$ simultaneously for every grid
displacement, and then substitute the actual step size. For
$\mathcal D=(\mathcal W-\bfws)\setminus\{\bfzero\}$, write $r(\bfz),u(\bfz)$
for the radius and threshold in \cref{eq:gaussian-shell-displacement-notation},
and use $\ell,p$ from the same equation.
For radii $r\ge1/4$, the lattice count has an upper bound proportional
to $r^d$, and using $u(\bfz)\le4k$ in
\cref{lem:gaussian-shell-collapse} gives a probability bound proportional
to $r^{-p}$.
Their product therefore depends on the radius through
$r^{d-p}=r^{\ell+1}$. Since $\ell+1\le5k$ and every displacement has
radius at most $2M$, this contributes at most $(2M)^{5k}$.
The assumption $k\log(8M)\le d/2^{16}$ makes this contribution small
enough for the union bound. The smaller radii are handled separately
using \cref{eq:gaussian-shell-small-ball-count}.
Define
\[
 \mathcal B(r_1,r_2)\defeq
 \bigcup_{\substack{\bfz\in\mathcal D:\ r_1\le r(\bfz)\le r_2}}\mathcal B_{\bfz}.
\]
Since $1\le k\le d/2^{16}$, $4\le\ell\le4k$ and
\begin{equation}\label{eq:gaussian-shell-numerical-bounds}
 p=d-\ell-1\ge d-5k\ge\frac{99d}{100},\qquad
 \binom d\ell\le e^{d/100}.
\end{equation}
The second bound follows from $\binom d\ell\le(ed/\ell)^\ell$ and
$x\log(e/x)<1/100$ for $0<x\le4/2^{16}$.
For each $\bfz\in\mathcal D$, write $r=r(\bfz)$ and $u=u(\bfz)$.
Since $\|\bfz\|_0\le r^2d$,
$u\le\min\{4\sqrt{k\|\bfz\|_0},4k\}$, and $p\ge d/2$,
\begin{equation}\label{eq:gaussian-shell-two-ratio-bounds}
 \frac{6u}{grp}
 \le\frac{48\sqrt{k/d}}g\le\frac3{16},
 \qquad
 \frac{6u}{grp}\le\frac{b}{r},
 \quad b\defeq\frac{48k}{gd}\le\frac3{4096}.
\end{equation}
By \cref{lem:gaussian-shell-collapse,lem:gaussian-shell-counting},
\[
 \Pr(\mathcal B(0,1/4))
 \le e^{d/3}\binom d\ell(3/16)^p
 \le\exp\left\{\frac d3+\frac d{100}-\frac32\frac{99d}{100}\right\}
 \le e^{-d},
\]
using $\log(3/16)<-3/2$.
Set $r_j=2^{j-2}$ and $J_M=\lfloor\log_2(8M)\rfloor$.
Since $r(\bfz)\le2M$, the intervals $[r_j,2r_j]$, $0\le j\le J_M$,
cover the remaining radii. There are at most $8M$ such intervals,
and $1/4\le r_j\le2M$.
The lattice counts are bounded by
\[
 [\sqrt{2\pi e}(2r_j+1/2)]^d\le(17r_j)^d,
\]
so
\[
 \Pr(\mathcal B(r_j,2r_j))
 \le\binom d\ell17^d b^p r_j^{d-p}
 =\binom d\ell17^d b^p r_j^{\ell+1}.
\]
As $\ell+1\le5k$, $r_j^{\ell+1}\le(2M)^{5k}$.
The number of annuli and their radius factors satisfy
\[
 \log(8M)+5k\log(2M)
 \le6k\log(8M)\le\frac{6d}{2^{16}},
\]
where the first inequality uses $k\ge1$.
For $\mathcal B_*\defeq\bigcup_{j=0}^{J_M}\mathcal B(r_j,2r_j)$,
\begin{align*}
 \Pr(\mathcal B_*)
 &\le8M\binom d\ell17^d b^p(2M)^{5k}\\
 &\le\exp\left\{\frac d{100}+3d
          -7\frac{99d}{100}+\frac{6d}{2^{16}}\right\}
 \le e^{-3d}.
\end{align*}
Here $k\log(8M)\le d/2^{16}$, $k\ge1$, $\log17<3$, and
$\log(3/4096)<-7$.
Thus
$\Pr(\mathcal B(0,1/4)\cup\mathcal B_*)\le e^{-d}+e^{-3d}\le2e^{-d}$.
By \cref{lem:gaussian-spectrum},
\[
 \Pr\!\left(\lambda_{\max}(\bfA)>(1+2\sqrt{d/n})^2\right)\le e^{-d/2}.
\]
By \cref{lem:gaussian-unique}, $\mathcal M=\{\bfws\}$ almost surely.
On the spectral event above, $\eta=S/\lambda_{\max}(\bfA)\ge\eta_0$.
On its intersection with
$(\mathcal B(0,1/4)\cup\mathcal B_*)^c$, substituting this $\eta$ into
the inequalities defining $\mathcal B_{\bfz}^c$ gives, since $\bfws$ is
interior and rounding acts coordinatewise,
\[
 \begin{aligned}
 \hb(\bfw)&=\sum_i\min\left\{1,
 \frac{|((\bfI_d-\eta\bfA)(\bfw-\bfws))_i|}{\Delta}\right\}
 \\
 &\ge4\sqrt{k\min\{h(\bfw),k\}}
 \quad(\bfw\in\mathcal W\setminus\{\bfws\}).
 \end{aligned}
\]
The intersection has probability at least $1-e^{-d/2}-2e^{-d}$.
\end{proof}

\subsubsection{Simultaneous conditional-mean and quadratic-form bounds}
\label{app:gaussian-refined-constants}
\label{app:gaussian-selected-matrix-proof}
\label{app:gaussian-negative-matrix-proof}
\label{app:gaussian-matrix-estimates}
We next construct the matrix event needed for the improved version of
\cref{thm:gaussian-slow-main}. On this event, the conditional mean satisfies
the hypothesis of \cref{lem:amplification-trajectory}, and a restricted
quadratic-form bound converts Hamming distance into objective error.
The constants below specify the common probability bound and the largest
admissible threshold in both ranges $n\ge d$ and $n<d$.

\paragraph{Constants.}
Fix $R>0$ and use the Gaussian model above.
For the restricted quadratic-form lower bound, set
\begin{equation}\label{eq:gaussian-curvature-candidates}
 a\defeq\max\left\{
 e^{-1}[e(2M+1)]^{-2R},\ \frac{\max\{1-\sqrt R,0\}^2}{4}
 \right\}.
\end{equation}
For the range $n\ge d$, use
\begin{equation}\label{eq:gaussian-positive-constants}
\begin{gathered}
 \rho_+\defeq2^{-16}\min\left\{\frac{S^2}{81},\frac1{\log(8M)}\right\},\\
 c_+\defeq
 \begin{cases}
  1/16,&a=e^{-1}[e(2M+1)]^{-2R},\\
  \min\{1/16,(1-\sqrt R)^2/(16R)\},&a>e^{-1}[e(2M+1)]^{-2R},
 \end{cases}\\
 d_{0,+}\defeq\left\lceil\max\{4,\log4/c_+,1/\rho_+\}\right\rceil.
\end{gathered}
\end{equation}
The second case requires $R<1$; the first includes $R>1$.

For $R>1$, recall the spectral upper bound, probability exponent, and
support fraction from \cref{eq:gaussian-slow-entropy}:
\[
 B_R=(2+\sqrt R)^2,\qquad q_R=\min\{1/(16R),1/32\},\qquad
 \delta_R=\frac{q_R^2}{16(2+\log(2M))^2}.
\]
Define
\begin{equation}\label{eq:gaussian-refined-entropy}
 \delta_{1,R}\defeq
 \frac{S}{2^{36}eB_R^8(S+2^{11}B_R)},\qquad
 \theta_R\defeq\min\left\{\frac{\delta_{1,R}}2,
                    \frac{S^2}{9\cdot2^{18}B_R^2}\right\}.
\end{equation}
Set
\begin{equation}\label{eq:gaussian-negative-threshold}
 \rho_-\defeq\max\left\{
 \begin{aligned}
 &\frac{1-S^2}{144M^2}
       \min\left\{\frac{S^2}{512B_R^2},\frac{\delta_R}{2}\right\},\\
 &\frac{1-S^2}{144M^2}
       \min\left\{\frac{S^2}{2^{18}B_R^2},\frac{\delta_{1,R}}2\right\},\\
 &\frac{1}{2^{12}\bigl(1+2^{16}/((1-S)\sqrt{\theta_R})\bigr)^2\log(8M)}
 \end{aligned}\right\}.
\end{equation}
The first term follows from Gaussian spreading in
\cref{lem:gaussian-uniform-spreading} and \cref{prop:spreading-drift}.
The second and third terms come from the sparse-displacement and lattice
bounds in \cref{lem:haar-direct-amplification-logM}, respectively, with
spectral interval $[0,B_R]$ and variance parameter $1/4$.
If the first term attains the maximum, including a tie, use the first
case below.
\begin{equation}\label{eq:gaussian-negative-tail-constants}
 (c_-,d_{0,-})\defeq
 \begin{cases}
  \bigl(3q_R/8,\ \lceil\max\{2/\delta_R,1/\rho_+,1/\rho_-\}\rceil\bigr),
       &\text{first term attains the maximum},\\
  \bigl(1/(2^{19}B_R^4),\ \lceil\max\{4/\theta_R,1/\rho_+,1/\rho_-\}\rceil\bigr),
       &\text{otherwise}.
 \end{cases}
\end{equation}
For $n<d$, $a=e^{-1}[e(2M+1)]^{-2R}$.

For $d/R\le n\le\rho d^2$, take
\begin{equation}\label{eq:gaussian-slow-theorem-constants}
 (\rho,c,d_0)\defeq
 \begin{cases}
  (\rho_+,c_+,d_{0,+}),&0<R\le1,\\
  (\min\{\rho_+,\rho_-\},c_-,d_{0,-}),&R>1,
 \end{cases}
\end{equation}
with $a$ from \cref{eq:gaussian-curvature-candidates}. For $R>1$,
$c_-\le c_+=1/16$ and $d_{0,-}\ge d_{0,+}$, so this also covers $n\ge d$.
Here $d_0\ge1/\rho$; hence $d\ge d_0$, $n\le\rho d^2$ imply
$\rho\min\{d,d^2/n\}\ge1$.
The constants depend only on $M,S,R$. For fixed $S,R$, they satisfy
$\rho^{-1},d_0=O(\log(8M))$, and $c$ is bounded away from zero uniformly
in $M$. The curvature coefficient $a$ has the separate dependence given
in \cref{eq:gaussian-curvature-candidates}.

\begin{lemma}\label{lem:gaussian-selected-matrix}
Fix $\bfws\in\mathcal W^\circ$ independently of $\bfX$ and use the constants
specified above.
If $d\ge d_0$ and $d/R\le n\le\rho d^2$, then,
with probability at least $1-e^{-cd}$ over $\bfX$,
\begin{equation}\label{eq:gaussian-selected-matrix-event}
 \hb(\bfw)\ge4\sqrt{k\min\{h(\bfw),k\}},\qquad
 \lambda_{\min}(\bfA;\mathcal W-\bfws)\ge a.
\end{equation}
The bounds hold simultaneously for every $\bfw\in\mathcal W\setminus\{\bfws\}$
and every real $k$ with $1\le k\le\rho\min\{d,d^2/n\}$.
\end{lemma}

\begin{proof}[Proof of \cref{lem:gaussian-selected-matrix}]
We construct a single matrix event on which both bounds hold.
First, we lower-bound the quadratic form either on grid displacements
or on all vectors, according to the value of $a$.
For the conditional mean, the preceding Gaussian estimate applies when
$n\ge d$. When $n<d$, we use Gaussian spreading or condition on the
spectrum and apply the Haar estimate, according to which term defines
$\rho_-$.
Define
\[
 \mathcal E_0=\{\lambda_{\min}(\bfA;\mathcal W-\bfws)\ge a\},\qquad
 \mathcal E(k)=\{\hb(\bfw)\ge4\sqrt{k\min\{h(\bfw),k\}}
       \ \forall\bfw\in\mathcal W\setminus\{\bfws\}\}.
\]
If $a=e^{-1}[e(2M+1)]^{-2R}$, \cref{lem:gaussian-restricted}
gives $\Pr(\mathcal E_0^c)\le e^{-d}\le e^{-2c_+d}$.
Otherwise $R<1$, and \cref{lem:gaussian-spectrum} with
$u=(1-\sqrt R)\sqrt n/2$ gives
\[
 \Pr(\mathcal E_0^c)
 \le e^{-(1-\sqrt R)^2n/8}
 \le e^{-(1-\sqrt R)^2d/(8R)}\le e^{-2c_+d}.
\]
The stronger $e^{-d}$ bound holds when $n<d$.

\emph{For $n\ge d$,} take $k=\rho d^2/n\ge1$.
Set $\eta_0=S/(1+2\sqrt{d/n})^2$ and
$g=\eta_0\sqrt{d/n}$ as in \cref{eq:gaussian-shell-constants}. Then
\[
 g^2d=\frac{S^2d^2}{n(1+2\sqrt{d/n})^4}
 \ge\frac{S^2d^2}{81n},\qquad
 k\le\rho_+d^2/n\le2^{-16}\min\{g^2d,d/\log(8M)\}.
\]
Thus \cref{lem:gaussian-shell-mean}, applied with this $k$, gives
$\Pr(\mathcal E(k)^c)\le e^{-d/2}+2e^{-d}$.
Since $c\le c_+\le1/16$ and $d\ge d_{0,+}\ge\log4/c_+$,
\[
 \Pr((\mathcal E_0\cap\mathcal E(k))^c)
 \le e^{-d/2}+2e^{-d}+e^{-2c_+d}
 \le4e^{-2c_+d}\le e^{-c_+d}\le e^{-cd}.
\]

\emph{For $n<d$,} $R>1$, $k=\rho d$, and $c=c_-$.
If $\rho_-=(1-S^2)\min\{S^2/(512B_R^2),\delta_R/2\}/(144M^2)$,
set $r=\lfloor\delta_Rd\rfloor$ and
$m=Sd/(16\sqrt2B_R\sqrt n)$. Then
\cref{lem:gaussian-uniform-spreading} gives
\[
 r\ge\delta_Rd/2,\qquad m^2=\frac{S^2d^2}{512B_R^2n}
 \ge\frac{S^2d}{512B_R^2},\qquad
 \frac{1-S^2}{144M^2}\min\{m^2,r\}\ge\rho_-d\ge k.
\]
\Cref{prop:spreading-drift} therefore gives $\mathcal E(k)$.
Using $q_R\le1/(16R)$ and $n\ge d/R$,
\[
 \Pr((\mathcal E_0\cap\mathcal E(k))^c)
 \le2e^{-3q_Rd/4}+e^{-n/2}+e^{-d}
 \le4e^{-2c_-d}\le e^{-c_-d},
\]
because
\[
 d\ge\frac2{\delta_R}
 =\frac{32(2+\log(2M))^2}{q_R^2}
 \ge\frac{8\log4}{3q_R}=\frac{\log4}{c_-}.
\]

Otherwise, $\bfX\mathbf Q\stackrel{\mathrm d}=\bfX$ for every deterministic
$\mathbf Q\in\mathcal O(d)$, so the law of $\bfA$ is invariant under
orthogonal conjugation. It therefore admits the representation in
distribution $\bfA=\bfU\bfLambda\bfU^\top$, where $\bfLambda$ has the ordered
eigenvalue distribution of $\bfA$ and $\bfU$ is independent of $\bfLambda$
and Haar distributed \citep{meckes2019}. This representation includes
repeated and zero eigenvalues. Write
$\bfLambda=\operatorname{diag}(\lambda_1,\ldots,\lambda_d)$ and
$\bar\lambda=d^{-1}\sum_{i=1}^d\lambda_i$. Define
\[
 \mathcal E_1=\left\{0\le\lambda_i\le B_R\ (i\in[d]),\quad
 d^{-1}\textstyle\sum_i(\lambda_i-\bar\lambda)^2\ge1/12\right\}.
\]
\Cref{lem:gaussian-spectrum,lem:gaussian-spectral-variance} give
$\Pr(\mathcal E_1^c)\le e^{-n/2}+3e^{-d/1728}$.
For each spectrum in $\mathcal E_1$, apply \cref{lem:haar-direct-amplification-logM}
with spectral interval $[0,B_R]$ and variance parameter $1/4$.
Its constants are
\[
 q=\frac1{2^{16}B_R^4},\qquad u=\frac S{512B_R},\qquad
 \delta=\delta_{1,R},\qquad\theta=\theta_R.
\]
With these constants, the coefficient of $d$ in the lemma's largest
threshold equals the maximum of the last two terms in
\cref{eq:gaussian-negative-threshold}. Since the first term is not maximal
in the present case, this coefficient is $\rho_-$.
For $d\ge4/\theta_R$ and every $1\le k\le\rho_-d$, the lemma gives
$\Pr(\mathcal E(k)^c\mid\bfLambda)\le e^{-qd/4}$ on $\mathcal E_1$.
Conditioning on the spectrum gives
$\Pr(\mathcal E(k)^c\cap\mathcal E_1)\le e^{-qd/4}$.
Since $q/4\le\min\{1/(2R),1/1728\}$ and $c_-=q/8$,
\[
 \Pr((\mathcal E_0\cap\mathcal E(k))^c)
 \le e^{-qd/4}+e^{-n/2}+3e^{-d/1728}+e^{-d}
 \le6e^{-2c_-d}\le e^{-c_-d}.
\]
Indeed, $\theta_R\le q^2/(32e)$ gives
\[
 d\ge4/\theta_R\ge128e/q^2
 \ge8\log6/q=\log6/c_-.
\]
The maximizing term in \cref{eq:gaussian-negative-threshold} is deterministic.
Since $k\mapsto4\sqrt{k\min\{h(\bfw),k\}}$ is nondecreasing,
$\mathcal E(\rho\min\{d,d^2/n\})\subseteq\mathcal E(k)$ for
$1\le k\le\rho\min\{d,d^2/n\}$.
\end{proof}

\subsubsection{Proof of part~(\ref{cond:logM-gaussian}) of \cref{{prop:logM-refinement}}}
\label{app:gaussian-slow-refinement}
We prove the Hamming-distance recurrence and the hitting-time lower bound
by applying \cref{lem:amplification-trajectory} on the matrix event from
\cref{lem:gaussian-selected-matrix}. The same event gives the restricted
quadratic-form bound that converts the recurrence into the claimed
objective lower bound. Thus the argument follows the proof sketch of
\cref{thm:gaussian-slow-main}, with the improved constants recalled below.

\paragraph{Constants.}
Use the constants from \cref{app:gaussian-refined-constants}. In particular,
\[
 \begin{gathered}
 a=\max\left\{
 e^{-1}[e(2M+1)]^{-2R},\ \frac{\max\{1-\sqrt R,0\}^2}{4}
 \right\},\\
 (\rho,c,d_0)=
 \begin{cases}
  (\rho_+,c_+,d_{0,+}),&0<R\le1,\\
  (\min\{\rho_+,\rho_-\},c_-,d_{0,-}),&R>1.
 \end{cases}
 \end{gathered}
\]
Here $(\rho_+,c_+,d_{0,+})$ are given in
\cref{eq:gaussian-positive-constants}, and
$(\rho_-,c_-,d_{0,-})$ are given in
\cref{eq:gaussian-negative-threshold,eq:gaussian-negative-tail-constants}.
For fixed $S,R$, these constants satisfy
$\rho^{-1},d_0=O(\log(8M))$, and $c$ is bounded away from zero uniformly
in $M$. Indeed, $\rho_+^{-1}=O(\log(8M))$ directly, and the last term in
\cref{eq:gaussian-negative-threshold} gives
$\rho_-^{-1}=O(\log(8M))$ if $R>1$.
In the first case of \cref{eq:gaussian-negative-tail-constants},
\[
 \rho_-\le\frac{(1-S^2)\delta_R}{288M^2},
 \qquad \frac2{\delta_R}\le\frac1{\rho_-}.
\]
In the other case, $\theta_R$ is independent of $M$.
Thus the formulas for $d_{0,+}$ and $d_{0,-}$ give the asserted bound on
$d_0$. Every possible value of $c$ is a positive constant depending only
on the fixed parameters. The curvature coefficient $a$ follows the
separate formula recalled above.

\begin{proof}
For $d\ge d_0$ and $d/R\le n\le\rho d^2$, set
$k=\rho\min\{d,d^2/n\}\ge1$ and define
\[
 \mathcal E_A(a,k)\defeq\left\{
 \begin{aligned}
 &\lambda_{\min}(\bfA;\mathcal W-\bfws)\ge a,\\
 &\hb(\bfw)\ge4\sqrt{k\min\{h(\bfw),k\}}
 \quad(\bfw\in\mathcal W,\ 1\le h(\bfw)\le d)
 \end{aligned}\right\}.
\]
\Cref{lem:gaussian-selected-matrix} gives
$\Pr(\mathcal E_A(a,k))\ge1-e^{-cd}$.
Conditional on $\bfA$ in this event,
\cref{lem:amplification-trajectory} gives the recurrence below with
probability at least $1-\tfrac{99}{100}e^{-\sqrt k/16}$.
Since $c\le1/16$, $\rho\le\rho_+<1/128$, and $d_0\ge1/\rho$, the probability
comparison proved in \cref{app:gaussian-slow-proof} gives
\[
 (1-e^{-cd})(1-\tfrac{99}{100}e^{-\sqrt k/16})\ge1-e^{-c\sqrt k}.
\]
Thus, with joint probability at least $1-e^{-c\sqrt k}$,
\[
 \hh{t+1}\ge\min\{k,2\sqrt{k\hh t}\}
 \qquad(0\le t<e^k,\ t\in\mathbb Z),
\]
and $\tau_{\mathcal M}>e^k$.
The restricted quadratic-form bound and
\cref{eq:trajectory-entry-consequence} also give
\[
 \begin{aligned}
 f(\wt t)
 &=\frac12(\wt t-\bfws)^\top\bfA(\wt t-\bfws)\\
 &\ge\frac a2\|\wt t-\bfws\|_2^2
 \ge\frac a2\Delta^2\hh t
 \ge\frac a2\Delta^2k,
 \end{aligned}
\]
for every integer $t$ satisfying
$\log_2(1+\tfrac12\log_2 k)\le t\le e^k$.
The middle inequality uses the fact that every nonzero coordinate of
$\wt t-\bfws$ has magnitude at least $\Delta$.
\end{proof}

%% file: appendix_extension.tex
\section{Extensions to non-quadratic objectives}\label{app:nonquadratic}

In this section, we present extensions of \cref{thm:rotation-separation}
to non-quadratic objectives.
We first generalize \cref{prop:spreading-drift} and then apply this
generalization to objectives that are quadratic near a local minimum
and to quadratic objectives with separable perturbations, establishing
exponential lower bounds on the hitting time and persistent lower
bounds on the optimization error for both classes.

\subsection{A general spreading criterion}\label{app:general-spreading}

To analyze SR-GD, we consider the Hamming distance to a fixed grid
point and the hitting time of that point.
For any fixed $\bfv\in\mathcal W$, define
\[
 \begin{gathered}
 h_{\bfv}(\bfw)\defeq\|\bfw-\bfv\|_0,\qquad
 h_{\bfv}^{(t)}\defeq h_{\bfv}(\wt t),\\
 \bar h_{\bfv}(\bfw)\defeq
 \mathbb E[h_{\bfv}(\wt1)\mid\wt0=\bfw],\qquad
 \tau_{\bfv}\defeq\inf\{t\ge0:\wt t=\bfv\}.
 \end{gathered}
\]
When $\bfv$ is the unique grid minimizer, we have
$h_{\bfv}=h$, $\bar h_{\bfv}=\hb$, and
$\tau_{\bfv}=\tau_{\mathcal M}$.

Let $f$ be a differentiable objective with an on-grid stationary
point $\bfv\in\mathcal W^\circ$, and let
$\mathcal V\subseteq\mathcal W$ contain $\bfv$.
For a step size $\eta>0$, assume that there exists $S\in(0,1)$
such that
\begin{equation}\label{eq:general-radial-step}
 \eta\|\nabla f(\bfw)\|_2\le S\|\bfw-\bfv\|_2
 \qquad\text{for every }\bfw\in\mathcal V.
\end{equation}
This condition bounds the size of the gradient step relative to the
distance from $\bfv$. In particular, if $\nabla f$ is $L$-Lipschitz
on $\mathcal V$ for some $L>0$, then any step size $0<\eta<1/L$
satisfies this condition with $S=\eta L\in(0,1)$, since
\[
 \eta\|\nabla f(\bfw)\|_2
 =\eta\|\nabla f(\bfw)-\nabla f(\bfv)\|_2
 \le\eta L\|\bfw-\bfv\|_2
 =S\|\bfw-\bfv\|_2
 \qquad(\bfw\in\mathcal V).
\]

The following proposition combines this upper bound with a lower
bound on the gradient components at coordinates matching $\bfv$.
This additional spreading condition replaces the matrix condition
(\cref{eq:spreading-main}) in \cref{prop:spreading-drift}; it does
not follow from Lipschitz continuity alone.

\begin{proposition}\label{prop:general-spreading}
Let $f:\mathbb R^d\to\mathbb R$ be differentiable.
Let $\bfv\in\mathcal W^\circ$ be a stationary point of $f$ and
$\mathcal V\subseteq\mathcal W$ contain $\bfv$.
Fix $\eta>0$ and $S\in(0,1)$ satisfying
\cref{eq:general-radial-step}. Let
$\rho\defeq(1-S^2)/(144M^2)$, and suppose that for some
$m>0$ and $r\in[d]$,
\begin{equation}\label{eq:general-spreading}
 \eta\sum_{i:z_i=0}|(\nabla f(\bfv+\bfz))_i|
 \ge m\|\bfz\|_2
 \quad\text{for every }\bfz\in\mathcal V-\bfv
 \text{ with }1\le\|\bfz\|_0\le r.
\end{equation}
If $k\defeq\rho\min\{m^2,r\}\ge1$, then for every
$\bfw\in\mathcal V\setminus\{\bfv\}$,
\begin{equation}\label{eq:general-amplification}
 \bar h_{\bfv}(\bfw)\ge4\sqrt{k\min\{\|\bfw-\bfv\|_0,k\}}.
\end{equation}
\end{proposition}

\Cref{prop:general-spreading} extends \cref{prop:spreading-drift}
from quadratic objectives to differentiable objectives with an on-grid
stationary point $\bfv$, which need not be a grid minimizer.
It also allows both gradient conditions to hold only on
$\mathcal V$, with the conditional-mean bound holding on the same set.
The gradient condition (\cref{eq:general-spreading}) plays the same
role as the matrix spreading condition (\cref{eq:spreading-main}):
it controls the creation of mismatches on coordinates that
already match $\bfv$.
The proof is given in \cref{app:nonquadratic-spreading-proof}.

Since \cref{prop:general-spreading} guarantees the conditional-mean
lower bound only when the current iterate belongs to $\mathcal V$,
applying this bound over multiple iterations requires controlling
the probability that the iterates leave $\mathcal V$.
To this end, for a constant $c_1>0$, consider the condition
\begin{equation}\label{eq:one-step-exit}
 \sup_{\bfw\in\mathcal V}
 \Pr\!\left(\wt1\notin\mathcal V\mid\wt0=\bfw\right)
 \le e^{-c_1d}.
\end{equation}
The following theorem combines these two bounds to show that,
with high probability, the iterates remain in $\mathcal V$ and
the Hamming distance satisfies a lower-bound recurrence for
exponentially many iterations.

\begin{theorem}\label{thm:local-amplification}
Let $c_1>0$ and $c_2\in(0,1/4]$ be constants.
There exist $\rho\in(0,c_2]$, $c>0$, and $d_0\in\mathbb N$,
depending only on $c_1,c_2$, such that the following holds
for every $d\ge d_0$.
Let $f:\mathbb R^d\to\mathbb R$ be differentiable, fix
$\bfv\in\mathcal W$ and a step size $\eta>0$, and let
$\mathcal V\subseteq\mathcal W$ contain $\bfv$.
Suppose that \cref{eq:general-amplification} holds with
$k=c_2d$ for every $\bfw\in\mathcal V\setminus\{\bfv\}$,
and that \cref{eq:one-step-exit} holds.
Then, for every $\wt0\in\mathcal V\setminus\{\bfv\}$,
with probability at least $1-e^{-c\sqrt d}$ over rounding,
$\wt t\in\mathcal V$ for all $0\le t\le e^{\rho d}$ and
\begin{equation}\label{eq:local-amplification-trajectory}
 h_{\bfv}^{(t+1)}
 \ge\min\{\rho d,2\sqrt{\rho d\,h_{\bfv}^{(t)}}\}
 \quad\text{for every }0\le t<e^{\rho d}.
\end{equation}
In particular, $\tau_{\bfv}>e^{\rho d}$ on this event.
All time indices are integers.
\end{theorem}

When $\mathcal V=\mathcal W$, the exit probability is zero.
For objectives that are quadratic near a local minimum, we verify
\cref{eq:one-step-exit} using Hoeffding's inequality.
The proof of \cref{thm:local-amplification} is given in
\cref{app:nonquadratic-trajectory-proof}.

\subsection{Two classes of non-quadratic objectives}
\label{app:nonquadratic-classes}

We now apply \cref{thm:local-amplification} to objectives that are
quadratic near a local minimum and to quadratic objectives with
separable perturbations. In each case, we verify the assumptions
of \cref{prop:general-spreading} and the exit condition
\cref{eq:one-step-exit} on a suitable set $\mathcal V$.

\subsubsection{Objectives that are quadratic near a local minimum}
\label{app:nonquadratic-local}

We first consider objectives that agree with a positive definite
quadratic objective on a ball around $\bfv$. Taking $\mathcal V$
to be the grid points in this ball, the following corollary shows
that SR-GD remains in the ball and avoids its local minimum for
exponentially many iterations, with a persistent lower bound on
the optimization error.

\begin{corollary}\label{cor:local-quadratic}
Let $S\in(0,1)$, let $\bfA,\bfLambda,a,b,v$ be as in
\cref{thm:rotation-separation}, and fix $\bfv\in\mathcal W^\circ$
independently of $\bfU$.
Use $\eta=S/\lambda_{\max}(\bfA)$ and put $q_0\defeq1-Sa/b$.
Fix $C>0$ with $C^2>1/[4(1-q_0^2)]$, and define
\[
 R\defeq C\Delta\sqrt d,\qquad
 \mathcal V\defeq\{\bfw\in\mathcal W:\|\bfw-\bfv\|_2\le R\}.
\]
For each $\bfA$, let $f:\mathbb R^d\to\mathbb R$ be
differentiable and suppose that
\[
 f(\bfw)-f(\bfv)=\tfrac12(\bfw-\bfv)^\top\bfA(\bfw-\bfv)
 \qquad\text{whenever }\|\bfw-\bfv\|_2\le R.
\]
Then there exist $\rho\in(0,1/4]$, $c>0$, and
$d_0\in\mathbb N$, depending only on $M,S,a,b,v,C$,
such that the following holds for every $d\ge d_0$.
For every $\wt0\in\mathcal V\setminus\{\bfv\}$ fixed
independently of $\bfU$, with probability at least
$1-e^{-c\sqrt d}$ over $\bfU$ and rounding,
\[
 \wt t\in\mathcal V
 \quad\text{for every }0\le t\le e^{\rho d},
\]
and
\begin{equation}\label{eq:nonquadratic-conclusions}
 h_{\bfv}^{(t+1)}
 \ge\min\{\rho d,2\sqrt{\rho d\,h_{\bfv}^{(t)}}\}
 \quad\text{for every }0\le t<e^{\rho d}.
\end{equation}
In particular, $\tau_{\bfv}>e^{\rho d}$ and
$\tau_{\mathcal M}>e^{\rho d}$ on this event.
All time indices are integers.
\end{corollary}

The point $\bfv$ is a strict local minimizer but need not be a
global minimizer. The corollary shows that SR-GD neither reaches
$\bfv$ nor leaves $\mathcal V$ for exponentially many iterations
with high probability.

The same event also gives a persistent lower bound on the
optimization error. Indeed, the quadratic identity implies
\[
 f(\bfw)-f^\star_{\mathcal W}
 \ge f(\bfw)-f(\bfv)
 \ge\frac a2\Delta^2h_{\bfv}(\bfw)
 \qquad(\bfw\in\mathcal V).
\]
Iterating \cref{eq:nonquadratic-conclusions} therefore gives
\begin{equation}\label{eq:nonquadratic-error}
 f(\wt t)-f^\star_{\mathcal W}
 \ge f(\wt t)-f(\bfv)
 \ge\frac a2\Delta^2\rho d
\end{equation}
for every integer
$\lceil\log_2(1+\tfrac12\log_2(\rho d))\rceil
\le t\le e^{\rho d}$.
The proof is given in \cref{app:nonquadratic-local-proof}.

\subsubsection{Separable perturbations}\label{app:nonquadratic-separable}

We next consider quadratic objectives with nonnegative separable
perturbations. Taking $\mathcal V=\mathcal W$, the exit probability
in \cref{eq:one-step-exit} is zero. The following corollary shows
that the Hamming recurrence also holds for these objectives under
the stated assumptions on the perturbations.

\begin{corollary}\label{cor:separable-perturbation}
Let $\bfA,\bfLambda,a,b,v$ be as in
\cref{thm:rotation-separation}.
Fix constants $S\in(0,1)$ and $P\ge0$, and a point
$\bfv\in\mathcal W^\circ$ independently of $\bfU$.
For each $i\in[d]$, suppose that $p_i:\mathbb R\to\mathbb R$
is differentiable and satisfies
\[
 p_i(0)=p_i'(0)=0,\qquad
 p_i(t)\ge0,\qquad |p_i'(t)|\le P|t|
 \quad\text{for every }t\in\mathbb R.
\]
Define
\[
 f(\bfw)
 =\tfrac12(\bfw-\bfv)^\top\bfA(\bfw-\bfv)
  +\sum_{i=1}^d p_i(w_i-v_i),
 \qquad
 \eta=\frac{S}{\lambda_{\max}(\bfA)+P}.
\]
Then $\bfv$ is the unique global and grid minimizer of $f$.
There exist $\rho\in(0,1/4]$, $c>0$, and
$d_0\in\mathbb N$, depending only on $M,S,a,b,v,P$,
such that the following holds for every $d\ge d_0$.
For every $\wt0\in\mathcal W\setminus\{\bfv\}$ fixed
independently of $\bfU$, with probability at least
$1-e^{-c\sqrt d}$ over $\bfU$ and rounding,
\cref{eq:nonquadratic-conclusions} holds.
In particular, $\tau_{\bfv}=\tau_{\mathcal M}>e^{\rho d}$
on this event.
\end{corollary}

The same event also gives a persistent lower bound on the
optimization error. Since the perturbations are nonnegative,
\[
 f(\bfw)-f^\star_{\mathcal W}
 =f(\bfw)-f(\bfv)
 \ge\frac a2\Delta^2h_{\bfv}(\bfw)
 \qquad(\bfw\in\mathcal W).
\]
Thus \cref{eq:nonquadratic-error} holds for every integer
$\lceil\log_2(1+\tfrac12\log_2(\rho d))\rceil
\le t\le e^{\rho d}$, as in \cref{cor:local-quadratic}.
The proof is given in \cref{app:nonquadratic-separable-proof}.

For example, the Cauchy penalty
\[
 p_i(t)=\frac{\lambda\sigma^2}{2}
        \log\left(1+\frac{t^2}{\sigma^2}\right),
 \qquad \lambda,\sigma>0,
\]
with $\lambda,\sigma$ fixed independently of $d$, satisfies
the assumptions of \cref{cor:separable-perturbation} with $P=\lambda$.
The resulting objective has a
$(\lambda_{\max}(\bfA)+\lambda)$-Lipschitz gradient and is
non-quadratic in every neighborhood of $\bfv$.
It is strongly convex when $\lambda<8\lambda_{\min}(\bfA)$,
convex but not strongly convex at equality, and nonconvex
above this threshold.
Therefore, \cref{cor:separable-perturbation} applies in all three cases with
$\eta=S/(\lambda_{\max}(\bfA)+\lambda)$.

\subsection{Proofs}\label{app:nonquadratic-general-proofs}

\subsubsection{Proof of \cref{prop:general-spreading}}
\label{app:nonquadratic-spreading-proof}
\begin{proof}
Fix $\bfw\in\mathcal V\setminus\{\bfv\}$ and set
$\bfz=\bfw-\bfv$, $h=\|\bfz\|_0$,
$u=\|\bfz\|_2/\Delta\ge\sqrt h$, and
$\beta=(1-S^2)/(4M^2)$.
Write $\bfu=\Pi(\bfw-\eta\nabla f(\bfw))-\bfv$ and
$q_i=\min\{1,|u_i|/\Delta\}$.
The rounding rule gives $\bar h_{\bfv}(\bfw)=\sum_iq_i$.
Since $\Pi(\bfw)=\bfw$, nonexpansiveness of clipping and
\cref{eq:general-radial-step} give $\|\bfz-\bfu\|_2\le S\|\bfz\|_2$.
Consequently,
\[
 (1-S^2)\|\bfz\|_2^2
 \le\sum_i(2z_i u_i-u_i^2)
 \le4M^2\Delta^2\sum_iq_i.
\]
For the last inequality, if $q_i<1$, the summand is at most
$2|z_i||u_i|\le4M\Delta^2q_i\le4M^2\Delta^2q_i$;
if $q_i=1$, it is at most $z_i^2\le4M^2\Delta^2$.
Since $\|\bfz\|_2^2\ge\Delta^2h$, we obtain
$\bar h_{\bfv}(\bfw)\ge\beta h$.

Now suppose $1\le h\le\min\{r,m^2/9\}$.
Set $x_i=\eta(\nabla f(\bfw))_i$ when $z_i=0$, and $x_i=0$
otherwise. The two gradient conditions imply
$\|\bfx\|_1\ge mu\Delta$ and $\|\bfx\|_2\le Su\Delta$.
For each coordinate with $z_i=0$, the mismatch probability is
$\min\{1,|x_i|/\Delta\}$, since $v_i$ is an interior grid point.
For $a_i=|x_i|/\Delta$, Cauchy--Schwarz and
$a_i^2/\min\{1,a_i\}\le a_i+a_i^2$ for $a_i>0$ give
\[
 \begin{aligned}
 \bar h_{\bfv}(\bfw)
 &\ge\sum_i\min\{1,a_i\}
 \ge\frac{\|\bfx\|_1^2}
 {\Delta\|\bfx\|_1+\|\bfx\|_2^2}\\
 &\ge\frac{m^2u}{m+S^2u}
 \ge\frac{m^2\sqrt h}{m+S^2\sqrt h}
 \ge\frac m2\sqrt h.
 \end{aligned}
\]
The last two inequalities use monotonicity in $u$, $S<1$, and
$\sqrt h\le m/3$.

Finally, $k=(\beta/36)\min\{m^2,r\}$ and $\beta\le1/4$ imply
\[
 4\sqrt k\le m/3,\qquad
 \beta\min\{r,m^2/9\}\ge4k.
\]
If $h\le\min\{r,m^2/9\}$, the preceding bound gives
$\bar h_{\bfv}(\bfw)\ge4\sqrt{kh}$.
Otherwise $\bar h_{\bfv}(\bfw)\ge\beta h\ge4k$.
Both cases imply \cref{eq:general-amplification}.
\end{proof}

\subsubsection{Proof of \cref{thm:local-amplification}}
\label{app:nonquadratic-trajectory-proof}
\begin{proof}
Choose $\rho=\min\{c_2,c_1/2\}$, set $k=\rho d$, and take $d$
large enough that $k\ge16$.
Since $k\le c_2d$, monotonicity gives
\cref{eq:general-amplification} with this $k$.
Let $N=\lceil e^k\rceil$ and
$\sigma=\inf\{t\ge0:\wt t\notin\mathcal V\}$.
A union bound over the first exit gives
\[
 \Pr(\sigma\le N)\le Ne^{-c_1d}
 \le2e^{-(c_1-\rho)d}\le2e^{-c_1d/2}.
\]

Write $H_t=h_{\bfv}^{(t)}$, and let $\mathcal F_t$ denote the
history through time $t$. Conditional on $\mathcal F_t$, $H_{t+1}$
is a sum of independent Bernoulli variables with mean
$\mu_t=\bar h_{\bfv}(\wt t)$.
Define the recurrence failure event
\[
 \mathcal B_t=\{H_{t+1}<\min\{k,2\sqrt{kH_t}\}\}.
\]
On $\{\sigma>t,\ H_t\ge1\}$, the mean bound and the
multiplicative Chernoff inequality give
\[
 \Pr(\mathcal B_t\mid\mathcal F_t)
 \le
 \begin{cases}
 e^{-\mu_t/8}\le e^{-\sqrt{kH_t}/2},&1\le H_t<k,\\
 e^{-9\mu_t/32}\le e^{-9k/8},&H_t\ge k.
 \end{cases}
\]
Indeed, the failure threshold is at most $\mu_t/2$ in the first
case and at most $\mu_t/4$ in the second.
Before the first failure or exit, each transition that remains
below $k$ at least doubles $H_t$, and once $H_t\ge k$, it stays
at least $k$. Thus at most $1+\log_2 k$ transitions start below
$k$ before the first failure or exit.
Summing the conditional bounds over the first failure, and adding
the exit probability, yields
\[
 \begin{aligned}
 \Pr\!\left(\{\sigma\le N\}\cup\bigcup_{t=0}^{N-1}\mathcal B_t\right)
 &\le2e^{-c_1d/2}+(1+\log_2 k)e^{-\sqrt k/2}+Ne^{-9k/8}\\
 &\le2e^{-c_1d/2}+(1+\log_2 k)e^{-\sqrt k/2}+2e^{-k/8}
 \le e^{-c\sqrt d}
 \end{aligned}
\]
for some $c>0$ and all $d\ge d_0$, with $c,d_0$ depending only
on $c_1,c_2$.
On the complementary event, the iterates remain in $\mathcal V$
through time $N$ and satisfy \cref{eq:local-amplification-trajectory}.
Since $H_0\ge1$, the recurrence keeps $H_t$ positive through time
$N$, giving $\tau_{\bfv}>N\ge e^{\rho d}$.
\end{proof}

\subsubsection{A matrix estimate for the corollaries}
\label{app:nonquadratic-matrix-estimate}

Under the spectral assumptions of \cref{thm:rotation-separation},
apply \cref{lem:haar-real-sparse-spreading} with step size
$1/(2\lambda_{\max}(\bfA))$ and rescale the resulting inequality.
There exist constants $c_0,c_H,\delta>0$, depending only on $a,b,v$,
such that, for sufficiently large $d$, with probability at least
$1-e^{-c_Hd}$ over $\bfU$,
\[
 \|(\bfA-\operatorname{diag}(\bfA))\bfz\|_1
 \ge c_0\sqrt d\,\|\bfz\|_2
 \qquad(1\le\|\bfz\|_0\le\delta d).
\]
Both $\bfA$ and $\operatorname{diag}(\bfA)$ lie between $a\bfI_d$
and $b\bfI_d$, so $\|\bfA-\operatorname{diag}(\bfA)\|_2\le b-a\le b$.
The sum over the support of $\bfz$ is therefore at most
$b\sqrt{\|\bfz\|_0}\|\bfz\|_2$.
Decreasing $\delta$ so that $\delta\le c_0^2/(4b^2)$ gives
\begin{equation}\label{eq:haar-offsupport-spreading}
 \sum_{i:z_i=0}|(\bfA\bfz)_i|
 \ge c_A\sqrt d\,\|\bfz\|_2
 \quad(1\le\|\bfz\|_0\le\delta d),\qquad c_A=c_0/2,
\end{equation}
on the same event. This is the common matrix estimate used below.

\subsubsection{Proof of \cref{cor:local-quadratic}}
\label{app:nonquadratic-local-proof}
\begin{proof}
Fix a realization of $\bfU$ on the event in
\cref{eq:haar-offsupport-spreading}.
The quadratic identity gives $\nabla f(\bfw)=\bfA(\bfw-\bfv)$
on the ball, including its boundary by differentiability.
Thus \cref{eq:general-radial-step} holds on $\mathcal V$.
The matrix estimate verifies \cref{eq:general-spreading} with
$m=(S/b)c_A\sqrt d$ and $r=\lfloor\delta d\rfloor$.
For sufficiently large $d$, $r\ge\delta d/2$, so the threshold
in \cref{prop:general-spreading} is at least a positive constant
times $d$. By monotonicity, \cref{eq:general-amplification} holds
with $k=c_2d$ for some $c_2\in(0,1/4]$ depending only on $M,S,a,b,v$.

To bound the exit probability, note that
$\|\bfI_d-\eta\bfA\|_2\le q_0$.
Clipping fixes $\bfv$ and is nonexpansive, while each rounded
coordinate has conditional variance at most $\Delta^2/4$.
Therefore, for every $\bfw\in\mathcal V$,
\[
 \mathbb E[\|\wt1-\bfv\|_2^2\mid\wt0=\bfw,\bfU]
 \le q_0^2R^2+d\Delta^2/4=(1-\gamma)R^2,
 \qquad \gamma=1-q_0^2-1/(4C^2)>0.
\]
The squared coordinate displacements are conditionally independent.
Each has range length at most $4M\Delta^2$, since the two possible
rounded values are adjacent grid points at distance at most
$2M\Delta$ from $v_i$.
Hoeffding's inequality gives
\[
 \sup_{\bfw\in\mathcal V}
 \Pr\!\left(\wt1\notin\mathcal V\mid\wt0=\bfw,\bfU\right)
 \le\exp\left(-\frac{2\gamma^2R^4}{d(4M\Delta^2)^2}\right)
 =e^{-c_1d},\qquad c_1=\frac{\gamma^2C^4}{8M^2}>0.
\]
Thus \cref{thm:local-amplification} gives the recurrence,
$\tau_{\bfv}>e^{\rho d}$, and residence in $\mathcal V$.
Adding the matrix failure probability $e^{-c_Hd}$ and decreasing
$c>0$ if necessary gives the asserted joint probability.
The quadratic identity implies $f(\bfw)>f(\bfv)$ on
$\mathcal V\setminus\{\bfv\}$. Since $f^\star_{\mathcal W}\le f(\bfv)$,
we have $\mathcal M\cap\mathcal V\subseteq\{\bfv\}$, which also
gives $\tau_{\mathcal M}>e^{\rho d}$ on the same event.

For the optimization-error bound stated after the corollary, put
$k=\rho d$. Until $h_{\bfv}^{(t)}$ reaches $k$, the recurrence gives
\[
 \log_2\!\left(k/h_{\bfv}^{(t)}\right)
 \le2^{-t}(\log_2 k+2)-2,
\]
using $h_{\bfv}^{(0)}\ge1$.
Thus $h_{\bfv}^{(t)}\ge k$ by
$t=\lceil\log_2(1+\tfrac12\log_2 k)\rceil$ and remains at least
$k$ through time $e^k$.
Combining this with the quadratic lower bound on the objective
value proves \cref{eq:nonquadratic-error}.
\end{proof}

\subsubsection{Proof of \cref{cor:separable-perturbation}}
\label{app:nonquadratic-separable-proof}
\begin{proof}
Nonnegativity gives
$f(\bfw)-f(\bfv)\ge(a/2)\|\bfw-\bfv\|_2^2$, so $\bfv$
is the unique global and grid minimizer.
For $\bfz=\bfw-\bfv$, the derivative assumptions give
\[
 (\nabla f(\bfw))_i=(\bfA\bfz)_i\quad(z_i=0),\qquad
 \eta\|\nabla f(\bfw)\|_2
 \le\eta(\lambda_{\max}(\bfA)+P)\|\bfz\|_2=S\|\bfz\|_2.
\]
On the event in \cref{eq:haar-offsupport-spreading},
\cref{prop:general-spreading} therefore applies with
$\mathcal V=\mathcal W$, $m=Sc_A\sqrt d/(b+P)$,
and $r=\lfloor\delta d\rfloor$.
Since $r\ge\delta d/2$ for sufficiently large $d$, its threshold
is at least a positive constant times $d$.
By monotonicity, \cref{eq:general-amplification} holds with $k=c_2d$
for some $c_2\in(0,1/4]$ depending only on $M,S,a,b,v,P$.
There is no exit from $\mathcal W$, so \cref{eq:one-step-exit}
holds with $c_1=1$.
Apply \cref{thm:local-amplification} and add the matrix failure
probability $e^{-c_Hd}$ to obtain the stated recurrence and
probability bound. Since $\mathcal M=\{\bfv\}$, the hitting times
satisfy $\tau_{\bfv}=\tau_{\mathcal M}>e^{\rho d}$ on this event.
The optimization-error bound follows from
$f(\bfw)-f(\bfv)\ge(a/2)\Delta^2h_{\bfv}(\bfw)$ and the same
iteration of the recurrence as in \cref{app:nonquadratic-local-proof}.
\end{proof}

%% file: experiments.tex
\section{Numerical experiments}
\label{sec:exp-outline}
\captionsetup[subfigure]{justification=centering}

In this section, we present numerical experiments with two goals.
We first verify our main theoretical observations at moderate dimensions: the hitting time of SR-GD depends on the eigenbasis of the Hessian, not only on its spectrum (\cref{thm:rotation-separation,thm:gaussian-slow-main,thm:gaussian-log-main,thm:offgrid-haar-main,prop:contraction-hitting}); the optimization error can be small even if the Hamming distance is large (\cref{thm:lowrank-visit-main}); and the location of the minimizer relative to the grid can change the hitting time from logarithmic to exponential (\cref{thm:location-main}).
We then examine whether the dependence on the eigenbasis and on the location of the minimizer persists beyond the assumptions of our theory, e.g., on floating-point grids and for non-quadratic objectives.
We first describe the common setup and the reported quantities, and then summarize the results in \cref{sec:exp-summary}.

\subsection{Experimental setup.}\label{sec:exp-setup}
Unless stated otherwise, we run SR-GD (\cref{eq:srgd}) on the fixed-point grid with $M=127$ and $\Delta=4/127$, i.e., an $8$-bit grid on $[-4,4]$, with the step size $\eta=S/\lambda_{\max}(\bfA)$ and $S=0.8$, for $T=2^{16}$ iterations, i.e., we observe $\wt t$ for $0\le t\le T$.
Here, objectives and gradients are computed in FP64, except in \cref{sec:exp-outline-classification}, where they are computed in FP32.
The randomness of a trajectory comes from stochastic rounding, which is independent across coordinates and iterations (\cref{sec:prelim-grid}), and from the Hessian if it is random.
For a random Hessian, we sample $30$ Hessians independently and run $32$ trajectories for each of them, and for a fixed objective, we run $960$ trajectories.
Here, a random Hessian is either $\bfA=\bfU\bfLambda\bfU^\top$ for a fixed diagonal matrix $\bfLambda$ and $\bfU\sim\operatorname{Unif}(\mathcal O(d))$ as in \cref{thm:rotation-separation}, which we call a Hessian with a Haar-random eigenbasis, or $\bfA=\bfX^\top\bfX/n$ for $\bfX\in\mathbb R^{n\times d}$ with independent $\mathcal N(0,1)$ entries as in \cref{eq:gaussian-ls}.
For comparison, we call $\bfLambda$ the diagonal Hessian with the same spectrum.
We compare SR-GD with GD over $\mathbb R^d$ using the same objective, initializer, and step size.
The settings specific to each experiment are given in the corresponding subsection.

{\bf Initializers.}
For quadratic objectives on fixed-point grids, the grid minimizer is $\bfzero$, and we mainly use the sparse initializer $\Delta\bfe_1$, which differs from the grid minimizer in a single coordinate, and the dense initializer $\Delta\bfone$, which differs from it in every coordinate.
The sparse initializer shows whether SR-GD creates new incorrect coordinates (\cref{thm:rotation-separation,prop:spreading-drift}), and the dense initializer satisfies the assumption $\hh0=\Omega(d)$ in \cref{thm:universal-lower,thm:lowrank-visit-main} and is the initializer in \cref{thm:location-main}.
The other experiments use their own initializers, which are given in the corresponding subsections.

{\bf Reported quantities.}
We index the $960$ trajectories of each experiment by $i$, and let $\bfw^{(i,t)}$, $h^{(i,t)}\defeq h(\bfw^{(i,t)})$, and $\tau^{(i)}\defeq\min\{t\ge0:\bfw^{(i,t)}\in\mathcal M\}$ be the iterate, the Hamming distance, and the hitting time of the $i$-th trajectory.
We call $e^{(i,t)}\defeq f(\bfw^{(i,t)})-f^\star_{\mathcal W}$ the optimization error and divide it by $\Delta^2d$ unless stated otherwise.
In the figures, we report the following quantities.
\begin{itemize}[leftmargin=15pt]
\item \textbf{Mean Hamming distance and optimization error.}
These are the means of $h^{(i,t)}/d$ and the normalized optimization error over $i$ at each iteration $t$, including the trajectories that have hit the grid minimizer before $t$.
Hence, a decrease in the means can be due to an increase in the number of trajectories that have hit, not to a decrease along each trajectory.
\item \textbf{Median hitting time.}
This is the median of $\{\tau^{(i)}\}_{i=1}^{960}$ as a function of $d$.
We use the median since the mean is undefined if some trajectories do not hit by $T$; if fewer than half of the trajectories hit by $T$, we mark the median as larger than $T$.
\item \textbf{Cumulative hitting fraction.}
This is $|\{i:\tau^{(i)}\le t\}|/960$, i.e., the empirical distribution function of the hitting time.
For off-grid solutions, where the grid minimizer need not be absorbing, we also report the fraction of trajectories at the grid minimizer at iteration $t$.
\item \textbf{Pathwise statistics.}
For each trajectory, we take the minimum of the Hamming distance or the optimization error over a window $t_0\le s\le t$, e.g., $\min_{t_0\le s\le t}h^{(i,s)}/d$, and report its percentiles and its minimum or maximum over $i$, which we call the observed minimum or maximum.
Here, about $p\%$ of the trajectories lie below the $p$-th percentile, e.g., if the 1st percentile of $\min_{t_0\le s\le t}h^{(i,s)}/d$ is at least $x$, then at least $950$ of the $960$ trajectories satisfy $h^{(i,s)}\ge xd$ for every $t_0\le s\le t$ (\cref{sec:exp-statistical-details}).
Hence, the lower percentiles (5th and 1st) and the observed minimum show the events in our lower bounds, e.g., $\hh t\ge\rho d$ in \cref{thm:rotation-separation}.
Since $\min_{0\le s\le t}h^{(i,s)}=0$ if and only if $\tau^{(i)}\le t$, the upper percentiles (95th and 99th) and the observed maximum show the events in our upper bounds, e.g., $\tau_{\mathcal M}\le t$ in \cref{prop:contraction-hitting} and $\min_{0\le t\le t_\star}f(\wt t)\le\ell\Delta^2r$ in \cref{thm:lowrank-visit-main}.
We use $t_0=32$ for the lower bounds from a sparse initializer, since the Hamming distance first grows from $\hh0=1$ within $O(\log\log d)$ iterations, and $t_0=0$ otherwise, except for the network in \cref{sec:exp-outline-classification}, whose initializers can lie off the grid and for which $t_0=1$.
We note that $960$ trajectories cannot resolve the failure probabilities in our theorems: even if no trajectory fails, the $95\%$ upper confidence bound on the failure probability is about $0.3\%$.
\end{itemize}
Shaded regions and error bars show pointwise $95\%$ bootstrap confidence intervals (\cref{sec:exp-statistical-details}), and time axes use a symmetric logarithmic scale that is linear near $t=0$, unless they show only the first few iterations.

\subsection{Summary of results}
\label{sec:exp-summary}
We summarize the results below, where detailed discussions are given in the subsequent subsections.

{\bf Results within our theory.}
We first observe our theoretical results on quadratic objectives over fixed-point grids, using the settings of the corresponding theorems.
To this end, we compare Hessians with the same spectrum and a Haar-random or diagonal eigenbasis (\cref{sec:exp-outline-eigenbasis}), Gaussian least squares with sample sizes from $4d$ to $d^2$ (\cref{sec:exp-outline-gaussian}), rank-deficient Hessians (\cref{sec:exp-outline-lowrank}), and minimizers at different locations relative to the grid (\cref{sec:exp-outline-location}).
These experiments correspond to the separation between \cref{thm:rotation-separation} and \cref{prop:contraction-hitting}, the sample size regimes in \cref{thm:gaussian-slow-main,thm:gaussian-log-main}, the gap between the optimization error and the Hamming distance in \cref{thm:lowrank-visit-main}, and the effect of the location of the minimizer in \cref{thm:offgrid-haar-main,thm:location-main}, respectively.
We also vary the precision from $4$ to $32$ bits to examine the dependence on the grid spacing (\cref{sec:exp-outline-precision}).
In all these experiments, SR-GD behaves as our theory predicts, already for $d\le1024$. Recall that $T=2^{16}$.
\begin{itemize}[leftmargin=15pt]
\item \textbf{Quadratic objectives with a fixed spectrum.}
Let $\bfLambda$ have eigenvalues $1$ and $4$ in equal numbers, which satisfies the assumptions of \cref{thm:rotation-separation} with $a=1$, $b=4$, and $v=3/2$.
From the sparse initializer, the Haar-random eigenbasis increases the mean Hamming distance to about $0.2d$ within a few tens of iterations for $d\ge128$, and at $d=1024$, at least $950$ of the $960$ trajectories keep $\hh t\ge0.13d$ and an optimization error at least $0.1\Delta^2d$ for every $32\le t\le T$.
Its median hitting time increases by a factor of about $2$ to $4$ whenever $d$ increases by $8$, from about $9$ at $d=16$ to about $6{,}300$ at $d=64$, and exceeds $T$ for $d>64$.
This coincides with \cref{thm:rotation-separation,thm:ongrid-universal-exp-upper-main,prop:spreading-drift}.
In contrast, the median hitting time of the diagonal Hessian is $1$, which is consistent with \cref{prop:contraction-hitting}.
\item \textbf{Gaussian least squares.}
Let $n$ be the number of samples in \cref{eq:gaussian-ls}.
From the dense initializer, the median hitting time exceeds $T$ for $d\ge128$ if $n=4d$ and at $d=1024$ if $n=\lceil d^{3/2}\rceil$, increases from about $13$ at $d=16$ to about $33$ at $d=1024$ if $n=\lceil d^2/\log d\rceil$, and stays between $7$ and $10$ iterations if $n\ge\lceil d^2/\log\log d\rceil$.
For $n=4d$, this coincides with the regime $e^{\Omega(d)}$ in \cref{thm:gaussian-slow-main}, and for the larger $n$, this is consistent with the regimes $e^{\Omega(\sqrt d)}$ (\cref{thm:gaussian-slow-main}), $d^{\Theta(1)}$ (\cref{thm:gaussian-slow-main,thm:gaussian-log-main}), and $\Theta(\log d)$ (\cref{thm:universal-lower,thm:gaussian-log-main}).
From the sparse initializer, SR-GD with $n=4d$ behaves similarly to the Haar-random eigenbasis above.
\item \textbf{Rank-deficient quadratic objectives.}
Let $r$ be the rank of $\bfA$.
For a Haar-random eigenbasis with $r$ nonzero eigenvalues $d/r$ and $4d/r$ in equal numbers, and for Gaussian least squares with $n=r$, at $d=1024$ and $r=32$, every trajectory from the dense initializer reaches an optimization error below $0.332\Delta^2r$ (Haar) or $0.124\Delta^2r$ (Gaussian) within $64$ iterations, while its Hamming distance stays above $0.728d$ through $T$.
This coincides with \cref{thm:lowrank-visit-main,cor:gaussian-few-main}, which give an optimization error $O(\Delta^2r)$ within $O(\log(d/r))$ iterations and a Hamming distance at least $\hh0/2=d/2$ for $o(d/r)$ iterations.
By \cref{eq:hamming-objective-ongrid}, these values also give $\lambda_{\min}(\bfA;\mathcal W-\bfws)<r/d$.
We note that the Hamming distance stays large even after $d/r=32$ iterations.
\item \textbf{Off-grid solutions.}
With $\bfA=\bfI_d$, the dense initializer, and $\bfws=\varepsilon\Delta\bfone$ as in \cref{thm:location-main}, for which $\bfzero$ is the unique grid minimizer, every trajectory reaches $\bfzero$ within $16$ iterations for all $d\le1024$ if $\varepsilon\in\{0,1/(8d)\}$, whereas no trajectory reaches it by $T$ for $d\ge64$ if $\varepsilon=1/4$.
This coincides with the $O(\log d)$ and $e^{\Theta(d)}$ hitting times in Cases~(i) and (ii) of \cref{thm:location-main} (see also \cref{prop:offgrid-location-upper}).
In addition, with $\bfws=\Delta\bfe_1/16$ and the spectrum above, the Haar-random eigenbasis remains slow, which coincides with \cref{thm:offgrid-haar-main}.
\item \textbf{Fixed-point precision.}
For $b\in\{4,8,16,32\}$, we consider the $b$-bit grid with $M=2^{b-1}-1$ and $\Delta=4/M$.
In units of $\Delta$, i.e., for $\wt t/\Delta$, the dynamics do not depend on $b$ except through clipping (\cref{eq:exp-normalized-precision}).
Hence, the above observations hold at every tested precision, as our results hold for every $\Delta>0$.
In original units, from $\wt0=\bfe_1$ with a Haar-random eigenbasis, SR-GD on a $4$-bit grid with spacing $1/2$ (\cref{sec:exp-common-physical-init}) ends with a mean optimization error more than an order of magnitude larger than at initialization, which is consistent with the increase of the optimization error from $O(\Delta^2)$ to $\Omega(\Delta^2d)$ discussed after \cref{thm:rotation-separation}.
\end{itemize}

{\bf Results beyond our assumptions.}
We then examine whether our main observations persist beyond the assumptions of our theory.
We consider floating-point grids, whose spacing varies with the magnitude (\cref{sec:exp-outline-floating}), and smooth non-quadratic objectives, including nonconvex ones, for which the Haar-random and identity eigenbases give the same Hessian spectrum at the minimizer (\cref{sec:exp-outline-nonquadratic}).
Finally, we consider logistic regression, softmax regression, and a two-layer network on real data, where the Hessian is not controlled (\cref{sec:exp-outline-classification}).
Here, for a numerically computed stationary point $\mathbf u$ of each objective, we compare the original grid $\{\mathbf u+\mathbf z:\mathbf z\in\mathcal W\}$ with the aligned grid $\{\mathbf u+\mathbf Q\mathbf z:\mathbf z\in\mathcal W\}$, where the columns of $\mathbf Q$ are the eigenvectors of the Hessian at $\mathbf u$, i.e., this Hessian is diagonal in the coordinates $\mathbf z$ of the aligned grid.
In all these settings, we observe the same dependence on the eigenbasis and on the location of the minimizer as in our theory, i.e., our main observations extend beyond our assumptions.
\begin{itemize}[leftmargin=15pt]
\item \textbf{Floating-point grids.}
We use the FP8 (E4M3FN), FP16, and FP32 formats as parameter grids, and let $u_f$ be the spacing between adjacent representable values near $1.5$ in format $f$.
With $\bfws=1.5\bfone$ and the spectrum above, the median hitting time of the Haar-random eigenbasis grows rapidly with $d$, whereas that of the diagonal Hessian does not grow with $d$.
With $\bfA=\bfI_d$, moving $\bfws$ from $1.5\bfone$ to $(1.5+u_f/4)\bfone$ prevents hitting at $d=64$, as in Case~(ii) of \cref{thm:location-main}.
After an initial phase that follows GD, all formats reach the same Hamming distance and the same optimization error divided by $u_f^2d$, since the grid near $\bfws$ is a fixed-point grid with spacing $u_f$.
\item \textbf{Smooth non-quadratic objectives.}
We consider $f(\bfw)=\sum_{j=1}^dc_j\rho(\mathbf q_j^\top\bfw)+\frac\lambda2\|\bfw\|_2^2$, where $c_j\in\{1,4\}$ in equal numbers, $\rho$ is a logistic or Cauchy loss with $\rho(0)=\rho'(0)=0$ and $\rho''(0)=1$, and $[\mathbf q_1,\ldots,\mathbf q_d]$ is a Haar-random orthogonal matrix or $\bfI_d$, which we call the identity eigenbasis (\cref{sec:exp-nonquadratic-details}).
The logistic loss with $\lambda\in\{0,1/4\}$ gives convex and strongly convex objectives, and the Cauchy loss with $\lambda=1/4$ gives a nonconvex objective; these objectives are outside the classes in \cref{cor:local-quadratic,cor:separable-perturbation}.
For all three objectives, the Haar-random eigenbasis keeps the optimization error of order $\Delta^2d$ and makes the median hitting time grow rapidly with $d$, whereas that of the identity eigenbasis remains much smaller.
Moreover, translating $f$ with the identity eigenbasis by $\Delta\bfone/4$, as in Case~(ii) of \cref{thm:location-main}, increases the median hitting time at $d=32$ from $40$--$58$ to $9{,}798$--$13{,}198$ iterations, and no trajectory hits at $d=64$.
\item \textbf{Non-quadratic objectives on real data.}
We use logistic regression on Gisette, softmax regression on MNIST, and a two-layer network on MNIST, each with the $\ell_2$-regularization coefficient $0.1$ (\cref{sec:exp-classification-details}).
On the original grid, SR-GD from the dense and uniform initializers in \cref{sec:exp-classification-details} does not reach $\mathbf u$ by $T$, and even a single perturbed coordinate spreads to hundreds of coordinates, as in \cref{prop:spreading-drift}.
On the aligned grid, every trajectory reaches $\mathbf u$, and its median hitting time is close to that of a diagonal Hessian whose eigenvalues all equal the regularization coefficient, as in \cref{prop:contraction-hitting}.
In addition, translating the grid by $\Delta/1024$ per coordinate reduces the fraction of trajectories that hit.
We note that $\mathbf u$ is the grid minimizer for the regression objectives, which we verify numerically, but its grid optimality is not established for the network.
\end{itemize}

\subsection{Quadratic objectives with a fixed spectrum}
\label{sec:exp-outline-eigenbasis}
In this subsection, we observe the separation between \cref{thm:rotation-separation} and \cref{prop:contraction-hitting}, i.e., for the same spectrum, SR-GD is slow for a Haar-random eigenbasis and fast for the diagonal Hessian.
\cref{fig:qexp-eigenbasis} shows the means of the Hamming distance and the optimization error, which describe the typical behavior, and the median hitting time.
\cref{fig:exp-pathwise-quadratic,fig:quantiles-quadratic-reference} show the pathwise statistics.
Since \cref{thm:rotation-separation} lower bounds the Hamming distance, \cref{fig:exp-pathwise-quadratic} shows the lower percentiles and the observed minimum of $\min_{32\le s\le t}h^{(i,s)}/d$ for the Haar-random eigenbasis, where the window starts at $s=32$ since the Hamming distance first grows from $\hh0=1$.
Since \cref{prop:contraction-hitting} upper bounds the hitting time, \cref{fig:quantiles-quadratic-reference} shows the upper percentiles and the observed maximum of $\min_{0\le s\le t}h^{(i,s)}/d$ for the diagonal Hessian, which is zero if and only if the trajectory has hit the grid minimizer by $t$.
In summary, for the Haar-random eigenbasis, the median hitting time grows rapidly with $d$, and at $d=1024$, at least $950$ of the $960$ trajectories keep a Hamming distance of order $d$ and an optimization error of order $\Delta^2d$ over $32\le t\le T$.
In contrast, every trajectory of the diagonal Hessian hits the grid minimizer within a few iterations.

We compare the diagonal Hessian $\bfLambda$ with the Hessian $\bfU\bfLambda\bfU^\top$ with a Haar-random eigenbasis, where $\bfLambda$ has eigenvalues $1$ and $4$ in equal numbers and $\Lambda_{11}=4$, and both start from the sparse initializer $\Delta\bfe_1$ with $\eta=0.2$ and $\bfws=\bfzero$.
For the Haar-random eigenbasis, the mean Hamming distance grows rapidly from $\hh0=1$ (\cref{fig:qexp-eigenbasis:c}).
For $d\ge128$, the mean of $\hh t/d$ reaches about $0.2$ within about $16$ iterations and stays near this level through $T$ (\cref{fig:qexp-eigenbasis:a}).
The mean optimization error also increases to the order of $\Delta^2d$ and stays there, whereas GD over $\mathbb R^d$ decreases it rapidly (\cref{fig:qexp-eigenbasis:b}).
In particular, for $d\ge128$, the curves of $\hh t/d$ nearly coincide during the initial growth, i.e., the number of iterations to reach $\Theta(d)$ incorrect coordinates barely depends on $d$.
This is consistent with \cref{thm:rotation-separation,prop:spreading-drift}: the off-diagonal part of $\bfJ$ creates new incorrect coordinates, and the Hamming distance reaches $\Theta(d)$ within $O(\log\log d)$ iterations and stays there.
The pathwise statistics below show that this holds along almost every trajectory.

The median hitting time of the Haar-random eigenbasis increases by a factor of about $2$ to $4$ whenever $d$ increases by $8$, from about $9$ at $d=16$ to about $6{,}300$ at $d=64$, and exceeds $T$ for $d>64$ (\cref{fig:qexp-eigenbasis:d}).
This coincides with the $e^{\Theta(d)}$ hitting time given by \cref{thm:rotation-separation,thm:ongrid-universal-exp-upper-main}.
In contrast, the median hitting time of the diagonal Hessian is $1$ for every $d$, which is consistent with \cref{prop:contraction-hitting}, but this experiment does not test the dependence on $d$.
Here, the coordinates other than the first one stay at $\bfws$, i.e., SR-GD from the sparse initializer reduces to a one-dimensional problem, where the first coordinate moves to $0$ with probability $\eta\Lambda_{11}=0.8$ at each iteration, which gives $\Pr(\tau_{\mathcal M}>t)=0.2^t$.
We observe the logarithmic dependence on $d$ from the dense initializer in \cref{sec:exp-outline-gaussian,sec:exp-outline-location}.

{\bf Pathwise statistics.}
\label{sec:exp-additional-eigenbasis}
For the Haar-random eigenbasis at $d=1024$, the 1st percentiles of the minimum Hamming distance and the minimum optimization error over $32\le s\le T$ are at least $0.13d$ and $0.1\Delta^2d$, respectively (\cref{fig:exp-pathwise-quadratic}).
That is, at least $950$ of the $960$ trajectories satisfy $\hh t\ge0.13d$ and have an optimization error at least $0.1\Delta^2d$ for every $32\le t\le T$.
This coincides with \cref{thm:rotation-separation}, which gives $\hh t\ge\rho d$ for every $t$ between $O(\log\log d)$ and $e^{\rho d}$ with high probability, and hence an optimization error $\Omega(\Delta^2d)$.
The observed minima are zero, since some trajectories hit the grid minimizer by $t=32$ and stay there.
For the diagonal Hessian, the observed maximum of the minimum Hamming distance becomes zero within the first few iterations, i.e., every trajectory hits the grid minimizer (\cref{fig:quantiles-quadratic-reference}).
\input{tex/quadratic_eigenbasis.tex}

\input{tex/additional_quadratic_eigenbasis.tex}

\clearpage

\subsection{Gaussian least squares}
\label{sec:exp-outline-gaussian}
In this subsection, we observe the sample size regimes in \cref{thm:gaussian-slow-main,thm:universal-lower,thm:gaussian-log-main}, i.e., as $n$ grows from $\Theta(d)$ to $\Theta(d^2)$, the hitting time decreases from $e^{\Omega(d)}$ through $d^{\Theta(1)}$ to $\Theta(\log d)$.
\cref{fig:qexp-gaussian-sparse} shows the means and the median hitting time from the sparse initializer with $n=4d$, and \cref{fig:qexp-samples} shows the median hitting time from the dense initializer for five sample sizes.
\cref{fig:quantiles-gaussian-main,fig:quantiles-gaussian-reference} show the pathwise statistics for $n=4d$.
As in \cref{sec:exp-outline-eigenbasis}, since \cref{thm:gaussian-slow-main} lower bounds the Hamming distance, \cref{fig:quantiles-gaussian-main} shows the lower percentiles and the observed minimum over $32\le s\le t$, and \cref{fig:quantiles-gaussian-reference} shows the upper percentiles and the observed maximum for the diagonal Hessian with the same eigenvalues.
In summary, Gaussian least squares with $n=4d$ behaves as the Haar-random eigenbasis in \cref{sec:exp-outline-eigenbasis}, and the median hitting time decreases with $n$ as our theory predicts.

{\bf Sparse initializer.}
We consider Gaussian least squares in \cref{eq:gaussian-ls} with $\bfws=\bfzero$, where we sample $\bfX$ independently for each Hessian, and first use the sparse initializer with $n=4d$ (\cref{fig:qexp-gaussian-sparse}).
As for the Haar-random eigenbasis in \cref{sec:exp-outline-eigenbasis}, the mean Hamming distance grows rapidly, and for $d\ge256$, the means of $\hh t/d$ and the optimization error stay at about $0.15$ and of order $\Delta^2d$ through $T$, respectively.
The median hitting time increases by a factor of about $4$ whenever $d$ increases by $16$, from about $5$ at $d=16$ to about $5{,}200$ at $d=96$, and exceeds $T$ for $d\ge128$.
This coincides with \cref{thm:gaussian-slow-main}, which gives $k=\Theta(d)$ for $n=4d$.

{\bf Dense initializer.}
We then use the dense initializer with $n=4d$, $\lceil d^{3/2}\rceil$, $\lceil d^2/\log d\rceil$, $\lceil d^2/\log\log d\rceil$, and $d^2$ for $d=2^j$ with $j=4,\ldots,10$ (\cref{fig:qexp-samples}).
The median hitting time exceeds $T$ for $d\ge128$ if $n=4d$ and at $d=1024$ if $n=\lceil d^{3/2}\rceil$ (\cref{fig:qexp-samples:a}).
It increases from about $13$ at $d=16$ to about $33$ at $d=1024$ if $n=\lceil d^2/\log d\rceil$ (\cref{fig:qexp-samples:b}), and stays between $7$ and $10$ iterations if $n\ge\lceil d^2/\log\log d\rceil$ (\cref{fig:qexp-samples:c}).
For $n=4d$, this coincides with the $e^{\Omega(d)}$ hitting time in \cref{thm:gaussian-slow-main}.
For the larger $n$, this is consistent with \cref{thm:gaussian-slow-main,thm:universal-lower,thm:gaussian-log-main}: as $n$ grows, the hitting time changes from $e^{\Omega(\sqrt d)}$ for $n=\lceil d^{3/2}\rceil$, through a polynomial in $d$ for $n=\Theta(d^2/\log d)$, to $\Theta(\log d)$ for $n=\Omega(d^2/\log\log d)$ from the dense initializer.
We note that the medians in \cref{fig:qexp-samples:c} are integers, and the two largest sample sizes differ by a factor less than $2$ for $d\le1024$; hence, these two cases are hard to distinguish.

{\bf Pathwise statistics.}
\label{sec:exp-additional-gaussian}
For $n=4d$ from the sparse initializer at $d=1024$, the 1st percentiles of the minimum Hamming distance and the minimum optimization error over $32\le s\le T$ are at least $0.07d$ and $0.03\Delta^2d$, respectively (\cref{fig:quantiles-gaussian-main}).
That is, at least $950$ of the $960$ trajectories satisfy $\hh t\ge0.07d$ and have an optimization error at least $0.03\Delta^2d$ for every $32\le t\le T$, which coincides with the event in \cref{thm:gaussian-slow-main} with $k=\Theta(d)$.
The observed minima are zero, since some trajectories hit the grid minimizer by $t=32$.
At $d=256$, the 1st percentiles are also zero, i.e., more than $1\%$ of the trajectories hit the grid minimizer by $T$.
For the diagonal Hessian with the same eigenvalues, every trajectory hits the grid minimizer within the first few iterations (\cref{fig:quantiles-gaussian-reference}).
\input{tex/additional_quadratic_fig04.tex}

\input{tex/gaussian_regimes.tex}

\input{tex/additional_quadratic_gaussian.tex}

\clearpage

\subsection{Rank-deficient quadratic objectives}
\label{sec:exp-outline-lowrank}
In this subsection, we observe \cref{thm:lowrank-visit-main,cor:gaussian-few-main}, i.e., for a rank-deficient Hessian, the optimization error becomes $O(\Delta^2r)$ within $O(\log(d/r))$ iterations, while the Hamming distance stays at least $\hh0/2$.
\cref{fig:qexp-lowrank-dynamics} shows the means for $r=\lfloor\sqrt d\rfloor$, and \cref{fig:exp-additional-lowrank-prescribed,fig:exp-additional-lowrank-gaussian} show those for $r=4$ and $r=\lfloor d/4\rfloor$.
\cref{fig:quantiles-lowrank-prescribed-fixed4,fig:quantiles-lowrank-prescribed-sqrt,fig:quantiles-lowrank-prescribed-quarter,fig:quantiles-lowrank-gaussian-fixed4,fig:quantiles-lowrank-gaussian-sqrt,fig:quantiles-lowrank-gaussian-quarter} show the pathwise statistics.
Since \cref{thm:lowrank-visit-main} upper bounds the minimum optimization error and lower bounds the minimum Hamming distance, these figures show the upper percentiles and the observed maximum of $\min_{0\le s\le t}e^{(i,s)}/(\Delta^2r)$ and the lower percentiles and the observed minimum of $\min_{0\le s\le t}h^{(i,s)}/d$.
In summary, every trajectory reaches an optimization error $O(\Delta^2r)$ within $64$ iterations, while its Hamming distance stays of order $d$ through $T$ for $d\ge256$, i.e., the optimization error can be small even if the Hamming distance is large.

For $r\in\{4,\lfloor\sqrt d\rfloor,\lfloor d/4\rfloor\}$, we consider a Haar-random eigenbasis with $r$ nonzero eigenvalues $d/r$ and $4d/r$ in equal numbers, which keeps $\operatorname{tr}(\bfA)/d=2.5$ as in \cref{sec:exp-outline-eigenbasis}, and Gaussian least squares with $n=r$, both from the dense initializer with $\bfws=\bfzero$.
Here, the only odd rank is $r=\lfloor\sqrt{32}\rfloor=5$, for which three eigenvalues are $4d/r$ and two are $d/r$.
For $r=\lfloor\sqrt d\rfloor$ and both Hessians, the mean optimization error decreases rapidly to the order of $\Delta^2r$, i.e., about $0.45\Delta^2r$ for the Haar-random eigenbasis and $0.16\Delta^2r$ for Gaussian least squares (\cref{fig:qexp-lowrank:c,fig:qexp-lowrank-gaussian:c}).
Meanwhile, the mean Hamming distance stays above $0.7d$ through $T$ (\cref{fig:qexp-lowrank:d,fig:qexp-lowrank-gaussian:d}).
The same holds for $r=4$ and $r=\lfloor d/4\rfloor$ (\cref{fig:exp-additional-lowrank-prescribed,fig:exp-additional-lowrank-gaussian}).

We note that the Hamming distance stays large even after the $o(d/r)$ iterations in \cref{thm:lowrank-visit-main}.
The mean Hamming distance first decreases to about $0.75d$ at $t\approx5d/r$ and then increases toward $d$ (\cref{fig:qexp-lowrank:d,fig:qexp-lowrank-gaussian:d}), and at $d=1024$ and $r=32$, no trajectory hits the grid minimizer by $T$.
For $r=4$ and $r=\lfloor d/4\rfloor$, the minimum of the mean Hamming distance is also attained at $t\approx5d/r$, i.e., it moves with $d$ for $r=4$ and stays at about $20$ for $r=\lfloor d/4\rfloor$ (\cref{fig:qexp-lowrank:b,fig:qexp-lowrank:f,fig:qexp-lowrank-gaussian:b,fig:qexp-lowrank-gaussian:f}).

{\bf Pathwise statistics.}
\label{sec:exp-additional-lowrank}
At $d=1024$ and $r=32$, every trajectory reaches an optimization error below $0.332\Delta^2r$ (Haar) or $0.124\Delta^2r$ (Gaussian) within $64$ iterations, while its Hamming distance stays above $0.728d$ through $T$ (\cref{fig:quantiles-lowrank-prescribed-sqrt,fig:quantiles-lowrank-gaussian-sqrt}).
This coincides with \cref{thm:lowrank-visit-main,cor:gaussian-few-main}, i.e., the optimization error can be small even if the Hamming distance is large.
By \cref{eq:hamming-objective-ongrid}, these values also give $\lambda_{\min}(\bfA;\mathcal W-\bfws)<r/d$ (see \cref{sec:main-rankdef}).
The same holds in the other settings: for every tested $r$ and $d$, every trajectory reaches an optimization error below $0.5\Delta^2r$ within $64$ iterations, and for $d\ge256$, every trajectory keeps $\hh t\ge0.6d$ through $T$ (\cref{fig:quantiles-lowrank-prescribed-fixed4,fig:quantiles-lowrank-prescribed-sqrt,fig:quantiles-lowrank-prescribed-quarter,fig:quantiles-lowrank-gaussian-fixed4,fig:quantiles-lowrank-gaussian-sqrt,fig:quantiles-lowrank-gaussian-quarter}).
For $d\le32$, and for $d\le64$ if $r=\lfloor d/4\rfloor$, the minimum Hamming distance of some trajectories falls below $\hh0/2=d/2$, which is allowed by the failure probability $c(\sqrt{r/d}+rT/d)$ in \cref{thm:lowrank-visit-main}.
\input{tex/lowrank_dynamics.tex}

\input{tex/additional_quadratic_lowrank.tex}

\clearpage

\subsection{Off-grid solutions}
\label{sec:exp-outline-location}
In this subsection, we observe the effect of the location of the minimizer in \cref{thm:location-main,thm:offgrid-haar-main}.
\cref{fig:qexp-offgrid-location} shows the means and the cumulative hitting fractions for $\bfA=\bfI_d$ and $\bfws=\varepsilon\Delta\bfone$, and \cref{fig:exp-original-location-occupancy} shows the fraction of trajectories at the grid minimizer, which need not be absorbing for $\varepsilon>0$.
\cref{fig:exp-additional-offgrid-dynamics} shows the means, the cumulative hitting fraction, and the median hitting time for the spectrum of \cref{sec:exp-outline-eigenbasis} with an off-grid solution.
\cref{fig:quantiles-offgrid-main,fig:quantiles-offgrid-reference,fig:quantiles-identity-zero,fig:quantiles-identity-tiny,fig:quantiles-identity-quarter} show the pathwise statistics.
Since Case~(i) of \cref{thm:location-main} upper bounds the hitting time, \cref{fig:quantiles-identity-zero,fig:quantiles-identity-tiny} show the upper percentiles and the observed maximum of the minimum Hamming distance over $0\le s\le t$, as \cref{fig:quantiles-offgrid-reference} does for the diagonal Hessian.
Since Case~(ii) of \cref{thm:location-main} and \cref{thm:offgrid-haar-main} lower bound the Hamming distance, \cref{fig:quantiles-identity-quarter,fig:quantiles-offgrid-main} show the lower percentiles and the observed minimum.
In summary, moving $\bfws$ by $\Delta/4$ in every coordinate changes the hitting time from logarithmic to exponential in $d$, as in Cases~(i) and (ii) of \cref{thm:location-main}, and the Haar-random eigenbasis remains slow for an off-grid solution, as in \cref{thm:offgrid-haar-main}.

{\bf Location of the minimizer.}
We use $\bfA=\bfI_d$, the dense initializer, $\eta=0.8$, and $\bfws=\varepsilon\Delta\bfone$ for $\varepsilon\in\{0,1/(8d),1/4\}$, which are the settings of \cref{thm:location-main}, and for every $\varepsilon$, $\bfzero$ is the unique grid minimizer, i.e., only the location of $\bfws$ changes.
For $\varepsilon\in\{0,1/(8d)\}$, every trajectory reaches $\bfzero$ within $16$ iterations for all $d\le1024$ (\cref{fig:qexp-offgrid-location:hitcdf:zero,fig:qexp-offgrid-location:hitcdf:tiny}).
In contrast, for $\varepsilon=1/4$, the hitting time increases rapidly with $d$: almost every trajectory hits $\bfzero$ by $T$ for $d\le32$, only a few percent of the trajectories hit for $d=48$, and no trajectory hits for $d\ge64$ (\cref{fig:qexp-offgrid-location:e}).
This coincides with the $O(\log d)$ and $e^{\Theta(d)}$ hitting times in Cases~(i) and (ii) of \cref{thm:location-main}.
Meanwhile, for $\varepsilon=1/4$, the means of $\hh t/d$ and the optimization error stay at about $1/4$ and $\Delta^2d/16$ for all $d$ (\cref{fig:qexp-offgrid-location:c,fig:qexp-offgrid-location:h:quarter}).

These values follow from a simple calculation.
For $\bfA=\bfI_d$, each coordinate of SR-GD from the dense initializer is a Markov chain on $\{0,\Delta\}$, which moves from $0$ to $\Delta$ with probability $\eta\varepsilon$ and from $\Delta$ to $0$ with probability $\eta(1-\varepsilon)$.
Hence, in the stationary distribution, each coordinate is at $\Delta$ with probability $\varepsilon$, and the mean Hamming distance and the mean optimization error are $\varepsilon d$ and $\varepsilon(1-2\varepsilon)\Delta^2d/2$, respectively.
In particular, for $\varepsilon=1/4$, these quantities are $d/4$ and $\Delta^2d/16$.
Furthermore, all coordinates are at $0$ with probability $(1-\varepsilon)^d$, and hence, the hitting time is of order $(1-\varepsilon)^{-d}$, e.g., about $10^4$, $10^6$, and $10^8$ for $\varepsilon=1/4$ and $d=32$, $48$, and $64$, which coincides with the hitting fractions above.
We note that for $\varepsilon>0$, $\bfzero$ is not absorbing, i.e., trajectories leave $\bfzero$ after hitting it, which coincides with \cref{sec:offgrid-main}: a grid minimizer $\bfv \in \mathcal W^\circ$ is absorbing only if $\bfA(\bfv-\bfws)=\bfzero$.
For example, for $\varepsilon=1/(8d)$, every trajectory hits $\bfzero$, but only about $(1-1/(8d))^d\approx e^{-1/8}\approx0.88$ of the trajectories are at $\bfzero$ at each late iteration (\cref{fig:exp-original-location-occupancy}), and hence, the mean optimization error stays positive (\cref{fig:qexp-offgrid-location:b}).

{\bf Eigenbasis with an off-grid solution.}
We use the spectrum, the sparse initializer, and the step size of \cref{sec:exp-outline-eigenbasis} and $\bfws=\Delta\bfe_1/16$, for which $\bfzero$ is the unique grid minimizer for both Hessians (\cref{fig:exp-additional-offgrid-dynamics}).
The median hitting time of the diagonal Hessian is $1$, whereas that of the Haar-random eigenbasis increases rapidly with $d$ (\cref{fig:qexp-offgrid-rotation:f}), which coincides with \cref{thm:offgrid-haar-main}.
Moreover, for the Haar-random eigenbasis at $d\in\{256,1024\}$, the observed minima of the minimum Hamming distance over $32\le s\le T$ are at least $0.05d$ (\cref{fig:quantiles-offgrid-main}), which coincides with the event in \cref{thm:offgrid-haar-main}.
In contrast, every trajectory of the diagonal Hessian visits $\bfzero$ within a few iterations (\cref{fig:quantiles-offgrid-reference}).

{\bf Pathwise statistics.}
\label{sec:exp-additional-location}
For $\bfA=\bfI_d$ and $\varepsilon\in\{0,1/(8d)\}$, every trajectory hits $\bfzero$ within about $10$ iterations, and the latest first hit increases only from about $7$ to $10$ iterations as $d$ increases from $16$ to $1024$ (\cref{fig:quantiles-identity-zero,fig:quantiles-identity-tiny}).
This coincides with the $O(\log d)$ hitting time in Case~(i) of \cref{thm:location-main}.
For $\varepsilon=1/4$, the observed minima of the minimum Hamming distance and optimization error over $0\le s\le T$ stay positive for $d\ge64$, i.e., no trajectory hits $\bfzero$ by $T$ (\cref{fig:quantiles-identity-quarter}).
In particular, at $d=1024$, every trajectory satisfies $\hh t\ge0.18d$ and has an optimization error at least $0.04\Delta^2d$ for every $0\le t\le T$, which coincides with the event in Case~(ii) of \cref{thm:location-main}.
\input{tex/minimizer_location.tex}
\input{tex/additional_quadratic_fig16.tex}

\input{tex/additional_quadratic_location.tex}

\clearpage

\subsection{Fixed-point precision}
\label{sec:exp-outline-precision}
In this subsection, we examine whether the above observations depend on the precision by repeating the experiments in \cref{sec:exp-outline-eigenbasis,sec:exp-outline-gaussian,sec:exp-outline-lowrank,sec:exp-outline-location} at $4$, $8$, $16$, and $32$ bits.
\cref{fig:qexp-precision-quadratic,fig:qexp-precision-gaussian} show the means for the rank-deficient Hessians of \cref{sec:exp-outline-lowrank} at these precisions.
\cref{fig:followup-fixed-hitting,fig:followup-fixed-error,fig:followup-fixed-error-original-units} show the median hitting time and the means for the spectrum of \cref{sec:exp-outline-eigenbasis} with an initializer fixed in original units.
In summary, the above observations hold at every tested precision, and the dependence on the eigenbasis persists even for an initializer fixed in original units.

For $b\in\{4,8,16,32\}$, we use the $b$-bit grid with $M_b=2^{b-1}-1$ and $\Delta_b=4/M_b$.
Here, we fix the initializer and the minimizer in units of $\Delta_b$, i.e., $\wt0/\Delta_b$ and $\mathbf a\defeq\bfws/\Delta_b$ do not depend on $b$, and use the same Hessians, step sizes, and rounding randomness for all $b$.
Then, $\mathbf x^{(t)}\defeq\wt t/\Delta_b$ satisfies, before clipping,
\begin{equation}
\mathbf x^{(t+1)}
=\operatorname{SR}_{\mathbb Z^d}\!\left(
\mathbf x^{(t)}-\eta\bfA(\mathbf x^{(t)}-\mathbf a)\right),
\label{eq:exp-normalized-precision}
\end{equation}
where $\operatorname{SR}_{\mathbb Z^d}$ denotes stochastic rounding to adjacent integers in each coordinate.
That is, the trajectories in units of $\Delta_b$ do not depend on $b$ before clipping, and hence, the Hamming distance, the hitting time, and the optimization error divided by $\Delta_b^2$ do not depend on $b$.
\label{sec:exp-additional-precision}
Since clipping does not occur in the experiments of \cref{sec:exp-outline-eigenbasis,sec:exp-outline-gaussian,sec:exp-outline-location}, their results hold at every tested precision, as our results hold for every $\Delta>0$.
For the rank-deficient Hessians of \cref{sec:exp-outline-lowrank}, the normalized mean optimization error remains similar across precisions (\cref{fig:qexp-precision-quadratic,fig:qexp-precision-gaussian}).
Here, clipping occurs only at $4$ bits and in some of the tested conditions at $8$ bits (\cref{fig:exp-clipping-diagnostics}), and its most visible effect is that the mean Hamming distance at $4$ bits stays at about $0.93d$ for large $t$, whereas it increases toward $d$ at the other precisions.

{\bf Initializer in original units.}
\label{sec:exp-common-physical-init}
We also fix $\wt0=\bfe_1$ in original units.
Here, we use the $b$-bit grids with spacing $\Delta_b=2^{3-b}$ and indices from $-2^{b-1}$ to $2^{b-1}-1$ for $b\in\{4,8,16\}$, so that $0$ and $1$ lie on every grid and the initial index $\wt0/\Delta_b=2^{b-3}$ grows with $b$.
We use the spectrum, $\Lambda_{11}=4$, and $\eta=0.2$ of \cref{sec:exp-outline-eigenbasis}, and the same Hessians and rounding randomness for all $b$.
The eigenbasis dependence persists at every precision: the median hitting time of the diagonal Hessian is $1$, $3$, and $7$ for $b=4$, $8$, and $16$ at every tested $d\in\{16,24,32,40,48,64\}$, whereas that of the Haar-random eigenbasis increases rapidly with $d$ and is about $9{,}800$ at $d=64$ (\cref{fig:followup-fixed-hitting}).
For the diagonal Hessian, only the first coordinate moves, and the potential $\psi(\bfw)=\|\bfw-\bfws\|_1/\Delta_b$ in \cref{sec:main-contraction} decreases by the factor $1-\eta\Lambda_{11}=0.2$ in expectation.
Hence, \cref{prop:contraction-hitting} gives $\Pr(\tau_{\mathcal M}>t)\le\psi(\wt0)0.2^t=2^{b-3}0.2^t$, which is at most $1/2$ for $t\ge1$, $3$, and $7$ for $b=4$, $8$, and $16$, respectively.
That is, the diagonal medians equal the smallest $t$ for which this bound is at most $1/2$, although, as in \cref{sec:exp-outline-eigenbasis}, they do not test the dependence on $d$.
At $d=1024$, the means of $\hh t/d$ and the optimization error divided by $\Delta_b^2d$ reach similar levels for all $b$, and no trajectory hits the grid minimizer or is clipped by $T$ (\cref{fig:followup-fixed-error}).
In original units, the mean optimization error at $T$ decreases with $b$, but at $4$ bits, it is more than an order of magnitude larger than at initialization (\cref{fig:followup-fixed-error-original-units}).
This is consistent with the increase of the optimization error from $O(\Delta^2)$ to $\Omega(\Delta^2d)$ discussed after \cref{thm:rotation-separation}.
\input{tex/additional_quadratic_precision.tex}

\input{tex/clipping_diagnostics_clipping.tex}
\input{tex/followup_precision.tex}

\clearpage

\subsection{Floating-point grids}
\label{sec:exp-outline-floating}
\label{sec:exp-outline-extensions}
In this subsection, we examine whether the dependence on the eigenbasis and on the location of the minimizer persists on floating-point grids, whose spacing grows with the magnitude and which are not covered by our theory.
\cref{fig:qexp-floating,fig:qexp-floating-scales} show the means and the median hitting time for the spectrum of \cref{sec:exp-outline-eigenbasis}, and \cref{fig:followup-floating-fp32,fig:followup-floating-e4m3fn,fig:followup-floating-fp16} show the means and the cumulative hitting fractions for different locations of the minimizer.
\crefrange{fig:quantiles-floating-e4m3fn-main}{fig:quantiles-floating-fp32-reference} and \cref{fig:quantiles-fptranslation-e4m3fn-zero,fig:quantiles-fptranslation-e4m3fn-tiny,fig:quantiles-fptranslation-e4m3fn-quarter,fig:quantiles-fptranslation-fp16-zero,fig:quantiles-fptranslation-fp16-tiny,fig:quantiles-fptranslation-fp16-quarter,fig:quantiles-fptranslation-fp32-zero,fig:quantiles-fptranslation-fp32-tiny,fig:quantiles-fptranslation-fp32-quarter} show the pathwise statistics.
As in \cref{sec:exp-outline-eigenbasis,sec:exp-outline-location}, they show the lower percentiles and the observed minimum for the Haar-random eigenbasis and for $\varepsilon=1/4$, whose theoretical counterparts are lower bounds, and the upper percentiles and the observed maximum for the diagonal Hessian and for $\varepsilon\in\{0,1/(8d)\}$, whose theoretical counterparts are upper bounds on the hitting time.
In summary, both dependences persist in every format, as the grid near the minimizer is a fixed-point grid with spacing $u_f$.

{\bf Eigenbasis.}
We use the FP8 (E4M3FN), FP16, and FP32 formats as parameter grids, where objectives, gradients, and GD steps are computed in FP64 before stochastic rounding to each format, and let $u_f$ be the spacing between adjacent representable values near $1.5$ in format $f$, i.e., $u_f=2^{-3}$, $2^{-10}$, and $2^{-23}$ for FP8, FP16, and FP32, respectively.
We use the spectrum and the step size of \cref{sec:exp-outline-eigenbasis}, $\bfws=1.5\bfone$, and $\wt0=(0,1.5,\ldots,1.5)$, which differs from $\bfws$ only in the first coordinate (\cref{fig:qexp-floating}).
For all formats, the median hitting time of the Haar-random eigenbasis increases rapidly with $d$ up to about $2^{13}$ at $d=64$, whereas that of the diagonal Hessian does not depend on $d$ (\cref{fig:qexp-floating:a,fig:qexp-floating:b,fig:qexp-floating:c}).
This coincides with \cref{thm:rotation-separation}, i.e., the eigenbasis dependence persists on floating-point grids.
After an initial phase, the means of $\hh t/d$ and the optimization error divided by $u_f^2d$ reach about $0.21$ and $0.19$ for $d\ge256$ in all formats, which are close to those for the fixed-point grid in \cref{sec:exp-outline-eigenbasis}.
This is because the coordinates near $1.5$ lie in $[1,2)$, where the floating-point grid is a fixed-point grid with spacing $u_f$.
Hence, as in \cref{eq:exp-normalized-precision}, the format changes only the initial phase, in which the distance to $\bfws$ is much larger than $u_f$ and SR-GD follows GD (\cref{fig:qexp-floating-scales}).
In original units, the mean optimization error at $d=1024$ decreases from about $2.8$ at initialization to $2.81\times10^{-12}$ at $T$ for FP32, but it stays at about $0.19u_f^2d\approx3$ for FP8, i.e., SR-GD does not decrease the optimization error on the FP8 grid (\cref{fig:qexp-floating-scales:unnormalized}).
For the diagonal Hessian, only the first coordinate moves, and its median hitting time is about $2$, $5$, and $11$ for FP8, FP16, and FP32.
These values equal the smallest $t$ satisfying $(1.5/u_f)0.2^t\le1/2$, as for the fixed-point grids in \cref{sec:exp-outline-precision}, where $1.5/u_f$ is $12$, $1{,}536$, and about $1.3\times10^7$.

{\bf Location of the minimizer.}
We use $\bfA=\bfI_d$, $\eta=3/4$, $\wt0=1.75\bfone$, and $\bfws=(1.5+\varepsilon u_f)\bfone$ for $\varepsilon\in\{0,1/(8d),1/4\}$, for which the grid minimizer is $1.5\bfone$ (\cref{fig:followup-floating-fp32}).
For $\varepsilon\in\{0,1/(8d)\}$, every trajectory hits $1.5\bfone$ for $d\in\{16,32,64\}$, whereas for $\varepsilon=1/4$, the hitting time increases rapidly and no trajectory hits by $T$ at $d=64$ (\cref{fig:followup-floating-fp32:g,fig:followup-floating-fp32:h,fig:followup-floating-fp32:i}).
FP8 and FP16 behave in the same way (\cref{fig:followup-floating-e4m3fn,fig:followup-floating-fp16}).
This coincides with Case~(ii) of \cref{thm:location-main}, and the calculation in \cref{sec:exp-outline-location} applies with $\Delta$ replaced by $u_f$.

{\bf Pathwise statistics and additional figures.}
\label{sec:exp-additional-floating}
For the Haar-random eigenbasis at $d\in\{256,1024\}$, the observed minima of the minimum Hamming distance over $32\le s\le T$ are at least $0.05d$ in every format, i.e., no trajectory hits the grid minimizer by $T$ (\cref{fig:quantiles-floating-e4m3fn-main,fig:quantiles-floating-fp16-main,fig:quantiles-floating-fp32-main}).
In contrast, every trajectory of the diagonal Hessian hits the grid minimizer within about $16$ iterations in every format (\cref{fig:quantiles-floating-e4m3fn-reference,fig:quantiles-floating-fp16-reference,fig:quantiles-floating-fp32-reference}).
For the location of the minimizer, every trajectory hits $1.5\bfone$ within about $10$, $15$, and $20$ iterations for FP8, FP16, and FP32 if $\varepsilon\in\{0,1/(8d)\}$, whereas no trajectory hits it by $T$ at $d=64$ in any format if $\varepsilon=1/4$ (\cref{fig:quantiles-fptranslation-e4m3fn-zero,fig:quantiles-fptranslation-e4m3fn-tiny,fig:quantiles-fptranslation-e4m3fn-quarter,fig:quantiles-fptranslation-fp16-zero,fig:quantiles-fptranslation-fp16-tiny,fig:quantiles-fptranslation-fp16-quarter,fig:quantiles-fptranslation-fp32-zero,fig:quantiles-fptranslation-fp32-tiny,fig:quantiles-fptranslation-fp32-quarter}).
These numbers of iterations increase with the precision, since the initial distance $0.25$ is $2$, $2^8$, and $2^{21}$ grid spacings for FP8, FP16, and FP32, respectively.
\input{tex/floating_hitting.tex}
\begingroup

\input{tex/floating_error_scales.tex}
\endgroup
\input{tex/floating_location.tex}

\input{tex/additional_extensions_floating.tex}

\clearpage

\subsection{Smooth non-quadratic objectives}
\label{sec:exp-outline-nonquadratic}
\label{sec:exp-nonquadratic-details}
In this subsection, we examine whether the dependence on the eigenbasis and on the location of the minimizer persists for smooth non-quadratic objectives that are not covered by our results, including a nonconvex one.
\cref{fig:qexp-controlled-smooth,fig:exp-original-nonquadratic-summaries} show the means and the median hitting time for the Haar-random and identity eigenbases, and \crefrange{fig:quantiles-controlled-logistic-lam0-main}{fig:quantiles-controlled-cauchy-lam025-reference} show the pathwise statistics.
As in \cref{sec:exp-outline-eigenbasis}, the pathwise statistics show the lower percentiles and the observed minimum for the Haar-random eigenbasis and the upper percentiles and the observed maximum for the identity eigenbasis.
\cref{fig:controlled-identity-logistic-lam0,fig:controlled-identity-logistic-lam025,fig:controlled-identity-cauchy-lam025,fig:exp-nonquadratic-translation,fig:controlled-identity-current-occupancy} show the means, the cumulative hitting fractions, the median hitting time, and the fraction of trajectories at the grid minimizer for the translated objectives.
In summary, both dependences persist for all three objectives, and the behavior of SR-GD depends on the Hessian at the minimizer rather than on the convexity.

We consider
\[
f_{\rho,\mathbf Q}(\bfw)
=\sum_{j=1}^d c_j\rho(\mathbf q_j^\top\bfw)
+\frac{\lambda}{2}\|\bfw\|_2^2,
\]
where $\mathbf Q=[\mathbf q_1,\ldots,\mathbf q_d]$ is a Haar-random orthogonal matrix or $\bfI_d$, which we call the identity eigenbasis, with the first half of the coefficients $c_j$ set to $4$ and the others to $1$.
We use the logistic loss $\rho_L$ and the Cauchy loss $\rho_C$ defined by
\[
\begin{aligned}
\rho_L(t)&=\frac{\ell^2}{p(1-p)}
\left[\log\!\left(1-p+pe^{t/\ell}\right)-\frac{pt}{\ell}\right],\\
\rho_C(t)&=\frac{\ell^2}{2}\log\!\left(1+\frac{t^2}{\ell^2}\right),
\end{aligned}
\qquad p=\frac34,\quad\ell=\frac18,
\]
which satisfy $\rho(0)=\rho'(0)=0$ and $\rho''(0)=1$.
Hence, for both eigenbases, the Hessian at the minimizer $\bfzero$ has eigenvalues $c_j+\lambda$.
We use $\rho_L$ with $\lambda\in\{0,1/4\}$ and $\rho_C$ with $\lambda=1/4$, which give convex, strongly convex, and nonconvex objectives, respectively, and $\bfzero$ is the unique grid minimizer for all of them.
These objectives are not covered by \cref{cor:local-quadratic,cor:separable-perturbation}.
We use the initializer $w_j^{(0)}=16\Delta(-1)^{j+1}$ and $\eta=12/95$ for all objectives, and the other settings follow the common setup in \cref{sec:exp-setup}.

{\bf Eigenbasis.}
For all three objectives, the mean optimization error of the Haar-random eigenbasis stays of order $\Delta^2d$ for $d\ge256$, whereas GD decreases it rapidly (\cref{fig:qexp-controlled-smooth}).
Its median hitting time increases rapidly with $d$, whereas that of the identity eigenbasis stays between $2^5$ and $2^6$.
This coincides with \cref{thm:rotation-separation}, although these objectives are not quadratic.
Moreover, the two objectives with $\lambda=1/4$, one strongly convex and one nonconvex, behave similarly, e.g., the mean of $\hh t/d$ is about $0.18$ for $d\ge256$ and the median hitting time is about $2^{11}$ at $d=64$.
In contrast, the convex objective with $\lambda=0$, whose Hessian at $\bfzero$ has smaller eigenvalues, gives about $0.22$ and $2^{13}$.
That is, the behavior of SR-GD depends on the Hessian at the minimizer rather than on the convexity, which is consistent with our extension in \cref{app:nonquadratic}, whose conditions need to hold only near the stationary point.

{\bf Location of the minimizer.}
To examine the location of the minimizer, we translate the objectives with the identity eigenbasis as $F_\varepsilon(\bfw)\defeq f_{\rho,\bfI_d}(\bfw-\varepsilon\Delta\bfone)$ for $\varepsilon\in\{0,1/(8d),1/4\}$ and $d\in\{16,32,64\}$, and keep the other settings.
Here, $\bfzero$ is the unique grid minimizer of $F_\varepsilon$: for the Cauchy loss, each coordinate of the objective increases with its distance from $\varepsilon\Delta$, and for the logistic loss, we verify it by comparing all grid values of each coordinate in FP64.
For each $d$, all objectives and displacements use the same rounding randomness.
For $\varepsilon\in\{0,1/(8d)\}$, every trajectory hits $\bfzero$ by $T$ for $d\in\{16,32,64\}$.
For $\varepsilon=1/4$, every trajectory hits $\bfzero$ at $d=16$, and $923$, $938$, and $952$ of the $960$ trajectories hit at $d=32$ for the logistic loss with $\lambda=0$, the logistic loss with $\lambda=1/4$, and the Cauchy loss, respectively, whereas no trajectory hits at $d=64$ (\cref{fig:controlled-identity-logistic-lam0,fig:controlled-identity-logistic-lam025,fig:controlled-identity-cauchy-lam025}).
At $d=32$, the median hitting time increases from $40$--$58$ for $\varepsilon=0$ to $9{,}798$--$13{,}198$ for $\varepsilon=1/4$ (\cref{fig:exp-nonquadratic-translation}).
This coincides with Case~(ii) of \cref{thm:location-main}.
In addition, as in \cref{sec:exp-outline-location}, about $88\%$ of the trajectories are at $\bfzero$ at each late iteration for $\varepsilon=1/(8d)$, which coincides with $e^{-1/8}$ (\cref{fig:controlled-identity-current-occupancy}).

{\bf Pathwise statistics and additional figures.}
\label{sec:exp-additional-nonquadratic}
At $d=1024$, every trajectory of the Haar-random eigenbasis satisfies $\hh t\ge0.08d$ and has an optimization error at least $0.08\Delta^2d$ for every $0\le t\le T$, for all three objectives (\cref{fig:quantiles-controlled-logistic-lam0-main,fig:quantiles-controlled-logistic-lam025-main,fig:quantiles-controlled-cauchy-lam025-main}).
That is, every trajectory satisfies an event of the same form as in \cref{thm:rotation-separation}, although these objectives are not quadratic.
In contrast, every trajectory of the identity eigenbasis hits the grid minimizer within $128$ iterations (\cref{fig:quantiles-controlled-logistic-lam0-reference,fig:quantiles-controlled-logistic-lam025-reference,fig:quantiles-controlled-cauchy-lam025-reference}).
\cref{fig:exp-original-nonquadratic-summaries} shows that the means over the last $T/2$ iterations are zero or small for $d\le64$ and reach the levels above for $d\ge128$, and that at $d=1024$, the mean optimization error in original units stays positive, whereas GD decreases it to zero.
\cref{fig:controlled-identity-current-occupancy} shows the fraction of trajectories at $\bfzero$ for the translated objectives, which equals the cumulative hitting fraction for $\varepsilon=0$ since $\bfzero$ is absorbing and is close to zero for $\varepsilon=1/4$; we do not show confidence intervals for these fractions.
\input{tex/smooth_nonquadratic.tex}
\input{tex/followup_nonquadratic_controlled_identity_logistic_lam0.tex}
\input{tex/followup_nonquadratic_controlled_identity_logistic_lam025.tex}
\input{tex/followup_nonquadratic_controlled_identity_cauchy_lam025.tex}
\input{tex/additional_original_nonquadratic.tex}

\input{tex/additional_extensions_nonquadratic.tex}

\input{tex/smooth_nonquadratic_nonquadratic_translation_figure.tex}
\input{tex/followup_nonquadratic.tex}

\clearpage

\subsection{Non-quadratic objectives on real data}
\label{sec:exp-outline-classification}
\label{sec:exp-classification-details}
In this subsection, we examine whether the dependence on the eigenbasis and on the location of the minimizer persists for logistic regression, softmax regression, and a two-layer network on real data, where the Hessian is not controlled.
\cref{fig:exp-additional-gisette-on-grid,fig:exp-additional-gisette-off-grid,fig:exp-additional-mnist-on-grid,fig:exp-additional-mnist-off-grid,fig:exp-additional-mnist_nn-on-grid,fig:exp-additional-mnist_nn-off-grid} show the means and the median hitting time on the centered and translated grids for each model, and \cref{fig:qexp-classification-overview} compares the dense initializers for the three models.
\crefrange{fig:practical-fp32-quantiles-gisette-on-grid-native}{fig:practical-nn-fp32-mnist_nn-late-hamming} show the pathwise statistics and the Hamming distances in late iterations.
On the original grids, the pathwise statistics show the lower percentiles and the observed minimum, as for the Haar-random eigenbasis, and on the aligned grids, they show the upper percentiles and the observed maximum, as for the diagonal Hessian.
Their windows start at $t_0=32$ for the sparse initializers on the original grids and at $t_0=0$ otherwise, or at $t_0=1$ for the network, whose initializers can lie off the grid.
In summary, on the centered grids, SR-GD from the dense and uniform initializers does not reach $\mathbf u$ by $T$ on the original grid, whereas every trajectory reaches it on the aligned grid, and translating the aligned grid reduces the hits, as in our theory.

{\bf Models.}
We use logistic regression on Gisette with all $6{,}000$ training examples and $5{,}000$ features, softmax regression on MNIST with all $60{,}000$ training images, and a two-layer network on a balanced subset of $2{,}000$ MNIST training images with $200$ images per class.
For Gisette, we divide each feature by its root mean square over the training data without centering, and we do not fit an intercept.
For MNIST, we divide the pixels by $255$, and for softmax regression, we append a constant feature, which gives $d=7{,}850$.
The network has $784$ inputs, $8$ hidden units with $\tanh$ activations, and a $10$-class softmax output, which gives $d=6{,}370$.
Each objective $F$ is the mean logistic or cross-entropy loss plus $\lambda\|\bfw\|_2^2/2$ with $\lambda=0.1$.
The step sizes are about $4.848\times10^{-3}$ for Gisette and $4.0803\times10^{-2}$ for softmax regression, and $\eta=0.5/\|\nabla^2F(\mathbf u)\|_2\approx0.09451$ for the network, where $\mathbf u$ is defined below.
Objectives and gradients are computed in FP32, while the grid coordinates are stored as integers and the rounding probabilities are computed in FP64.

{\bf Numerical stationary point $\bfu$.}
For each model, we obtain a numerical stationary point $\bfu$ of the regularized objective $F$ using full-batch numerical optimization in FP64.
We first apply L-BFGS-B and then refine the resulting point with Newton corrections to reduce the gradient residual before constructing the grids and their Hessian-aligned bases.
The final FP64 gradient norms $\|\nabla F(\bfu)\|_2$ are approximately $3.3\times10^{-15}$, $4.0\times10^{-16}$, and $2.8\times10^{-14}$ for Gisette logistic regression, MNIST softmax regression, and the MNIST network, respectively.
All parameters are initialized to $\bfzero$ for the regression experiments, whereas Xavier initialization is used for the neural networks.

{\bf Grids.}
For a numerically computed stationary point $\mathbf u$ of $F$, we use the grid $\{\mathbf c+\mathbf Q\mathbf z:\mathbf z\in\mathcal W\}$ with $M=127$ and $\Delta=4/127$, where $\mathbf Q=\bfI_d$ for the original grid and the columns of $\mathbf Q$ are the eigenvectors of $\nabla^2F(\mathbf u)$ for the aligned grid.
The centered grids use $\mathbf c=\mathbf u$, and the translated grids use $\mathbf c=\mathbf u+\mathbf Q\varepsilon\Delta\bfone$ for the regression models and $\mathbf c=\mathbf u-\mathbf Q\varepsilon\Delta\bfone$ for the network, with $\varepsilon=1/1024$.
For the regression models, $\mathbf c$ is the unique grid minimizer, which we verify numerically: for $G(\mathbf z)\defeq F(\mathbf c+\mathbf Q\mathbf z)$, a lower bound $\mu$ on the curvature of $G$, an estimate $\widehat{\mathbf g}$ of $\nabla G(\bfzero)$, and a bound $\varepsilon_g$ on its error, computed in FP64, satisfy $\mu\Delta/2-\|\widehat{\mathbf g}\|_\infty-\varepsilon_g>0$.
In addition, at ten iterations, recomputing the regression objectives in FP64 changes the normalized optimization errors by less than $4.8\times10^{-8}$.
For the network, the grid optimality of $\mathbf c$ is not established.
Hence, for the network, we report the objective difference $e^{(i,t)}\defeq F(\bfw^{(i,t)})-F(\mathbf c)$ divided by $\Delta^2d$ instead of the optimization error, and visits to $\mathbf c$ instead of hits of the grid minimizer.

{\bf Initializers.}
Each model uses two sparse, two dense, and two uniform initializers, each of which is drawn once and used for all $960$ trajectories.
For the regression models, $\mathbf z^{(0)}=\Delta\mathbf k$ is the same for both grids, where $\mathbf k$ is a signed coordinate vector for the sparse initializers, has independent random signs for the dense initializers, and has independent entries uniform on $\{-4,\ldots,4\}$ for the uniform initializers.
For the network, $\wt0=\mathbf u+\mathbf v$ is the same for both grids, where $\mathbf v$ increases a single coordinate by $\Delta$ for the sparse initializers, has entries $\pm\Delta$ in the first $6{,}280$ coordinates and zero in the $90$ coordinates of the output layer for the dense initializers, and has entries in $\{-4,\ldots,4\}\Delta$ for the uniform initializers.
Since $\wt0$ is fixed in the parameter space, the initial coordinates $\mathbf z^{(0)}$ of the network can lie off the grid; the iterates are on the grid from $t=1$, and we omit the initial Hamming distance in this case.

{\bf Logistic and softmax regression.}
\label{sec:exp-outline-regression}
On the original grid, SR-GD from the dense and uniform initializers does not hit the grid minimizer by $T$ for both models, and the mean Hamming distance and the mean optimization error converge to the same levels for all initializers, e.g., $\hh t/d\approx0.075$ for Gisette (\cref{fig:exp-additional-gisette-on-grid,fig:exp-additional-mnist-on-grid}).
Even from the sparse initializers, which perturb a single coordinate, the Hamming distance increases to hundreds of coordinates, e.g., about $375$ for Gisette, and the optimization error increases by more than two orders of magnitude, as in \cref{prop:spreading-drift}.
We also observe sensitivity to the sparse initializer: $7$ and $44$ of the $960$ trajectories for Gisette and $215$ and $934$ for softmax regression hit the grid minimizer.
In particular, the two sparse initializers for softmax regression give substantially different hitting fractions, mean Hamming distances, and mean optimization errors.
In contrast, on the aligned grid, every trajectory hits the grid minimizer from every initializer.

This is consistent with \cref{prop:contraction-hitting}, although its assumptions do not hold exactly here.
On the aligned grid, the Hessian at $\mathbf u$ is diagonal with eigenvalues at least $\lambda$.
For comparison, consider a quadratic objective with Hessian $\lambda\bfI_d$, as in \cref{prop:contraction-hitting}.
For this quadratic objective, the median hitting time is about $\ln2/(\eta\lambda)$ from the sparse initializers and $\ln(d/\ln2)/(\eta\lambda)$ from the dense initializers, e.g., $1.4\times10^3$ and $1.8\times10^4$ for Gisette.
These values are close to the observed medians, about $1.3\times10^3$ and $1.8\times10^4$ (\cref{fig:exp-additional-gisette-on-grid}), i.e., the hitting time on the aligned grid is close to that of this quadratic objective.

Translating the grids by $\varepsilon=1/1024$ reduces the hits on the aligned grid and leaves a positive optimization error (\cref{fig:exp-additional-gisette-off-grid,fig:exp-additional-mnist-off-grid}).
For example, from the dense initializers, $444$ and $453$ of the $960$ trajectories hit for Gisette and $546$ and $518$ for softmax regression.
This is consistent with \cref{thm:location-main}: as in \cref{sec:exp-outline-location}, each coordinate on the aligned grid is nonzero with probability about $\varepsilon$, and $d\varepsilon\approx4.9$ and $7.7$ are much larger than $1/8$ in Case~(i).
\input{tex/additional_classification_regression_gisette_on_grid_complement.tex}
\input{tex/additional_classification_regression_gisette_off_grid_complement.tex}
\input{tex/additional_classification_regression_mnist_on_grid_complement.tex}
\input{tex/additional_classification_regression_mnist_off_grid_complement.tex}
\clearpage

{\bf Two-layer network.}
\label{sec:exp-outline-nn}
On the centered aligned grid, every trajectory visits $\mathbf c$ from every initializer, whereas on the original grid, no trajectory visits $\mathbf c$ from the dense and uniform initializers, and only $46$ and $21$ trajectories visit it from the sparse initializers (\cref{fig:exp-additional-mnist_nn-on-grid}).
After translation, visits on the aligned grid are delayed, but $954$--$959$ of the $960$ trajectories still visit $\mathbf c$ for each initializer (\cref{fig:exp-additional-mnist_nn-off-grid}).
Here, every visiting trajectory from the dense initializers leaves $\mathbf c$ before $T$, which gives a positive mean objective difference.
Hence, the network shows the same dependence on the grid as the regression models, although the grid optimality of $\mathbf c$ is not established.
\input{tex/additional_classification_nn_mnist_nn_on_grid_complement.tex}
\input{tex/additional_classification_nn_mnist_nn_off_grid_complement.tex}
\clearpage

{\bf Pathwise statistics and additional figures.}
\label{sec:exp-additional-classification}
For all three models, the mean optimization error on the original grid stays at a positive level, whereas that on the aligned grid decreases to zero without translation and to a level more than an order of magnitude smaller with translation (\cref{fig:qexp-classification-overview}); for the network, we use the objective difference instead.
On the original grids, the observed minima of the minimum Hamming distance from the dense and uniform initializers stay positive through $T$ with and without translation, i.e., no such trajectory reaches $\mathbf c$ (\cref{fig:practical-fp32-quantiles-gisette-on-grid-native,fig:practical-fp32-quantiles-gisette-off-grid-native,fig:practical-fp32-quantiles-mnist-on-grid-native,fig:practical-fp32-quantiles-mnist-off-grid-native,fig:practical-nn-fp32-quantiles-mnist_nn-on-grid-native,fig:practical-nn-fp32-quantiles-mnist_nn-off-grid-native}).
On the centered aligned grids, the observed maxima of the minimum Hamming distance become zero for every initializer, i.e., every trajectory reaches $\mathbf c$ (\cref{fig:practical-fp32-quantiles-gisette-on-grid-aligned,fig:practical-fp32-quantiles-mnist-on-grid-aligned,fig:practical-nn-fp32-quantiles-mnist_nn-on-grid-aligned}).
After translation, the observed maxima on the aligned grids from the dense initializers are three coordinates for Gisette, two for softmax regression, and one for the network, i.e., every trajectory comes within a few coordinates of $\mathbf c$, although not every trajectory reaches it.
These values are from our data and are too small to be visible in \cref{fig:practical-fp32-quantiles-gisette-off-grid-aligned,fig:practical-fp32-quantiles-mnist-off-grid-aligned,fig:practical-nn-fp32-quantiles-mnist_nn-off-grid-aligned}.
For the network, the 99th percentile is zero, i.e., at least $99\%$ of the trajectories visit $\mathbf c$.
In late iterations, the mean Hamming distance on the original grid stays constant with and without translation, whereas that on the translated aligned grid stays at about $\varepsilon d$, as in the calculation in \cref{sec:exp-outline-location} (\cref{fig:practical-fp32-gisette-late-hamming,fig:practical-fp32-mnist-late-hamming,fig:practical-nn-fp32-mnist_nn-late-hamming}).
\input{tex/classification_overview.tex}

\input{tex/additional_classification_regression.tex}

\input{tex/additional_classification_nn.tex}

\clearpage

\subsection{Statistical details}
\label{sec:exp-statistical-details}
\label{sec:exp-additional}
\label{sec:exp-outline-robustness}
For a quantity $X_p(s)$ of trajectory $p$ at iteration $s$, e.g., the normalized Hamming distance or optimization error, the pathwise statistics use
\[
    m_p(t;t_0)\defeq\min_{s\in\{t_0,\ldots,t\}}X_p(s),
\]
where each figure specifies $t_0$.
For the synthetic experiments, the pathwise statistics use $d\in\{16,32,48,64,256,1024\}$, except for the floating-point location experiments with $d\in\{16,32,64\}$.
The pathwise statistics use every iteration in the given window, including iterations after hitting.
Trajectories that hit the grid minimizer before $t_0$ are included, and for an on-grid solution, they contribute zero.
For the classification models, the sparse initializers on the original grids use $t_0=32$, the other regression experiments use $t_0=0$, and the other network experiments use $t_0=1$, since the initial iterates of the network need not be on the grid.
Percentiles use linear interpolation between ordered values, and the observed minima and maxima have no confidence intervals.

The $95\%$ bootstrap confidence intervals use $2{,}000$ resamples and the $2.5$th and $97.5$th percentiles of the resampled estimates.
For the synthetic experiments, we resample Hessians, each with its $32$ trajectories, or batches of $32$ trajectories with independent rounding for a fixed objective.
For the classification models, we resample trajectories for a fixed dataset, $\mathbf u$, and initializer.
The confidence intervals are pointwise in $t$ and do not contain individual trajectories.
The confidence intervals in \cref{fig:exp-original-nonquadratic-summaries} are computed in the original runs.

%% file: tex/quadratic_eigenbasis.tex
\begin{figure}[!htbp]
\centering
\begin{minipage}{5.5in}
\centering
\begin{subfigure}[t]{2.67in}\centering\vspace{0pt}
\includegraphics[width=\linewidth]{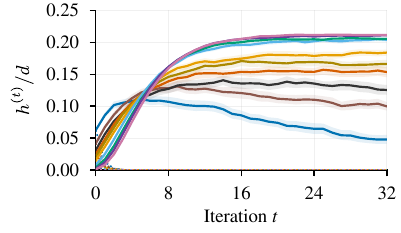}
\caption{Mean of $h^{(i,t)}/d$, $0\le t\le32$}\label{fig:qexp-eigenbasis:c}
\end{subfigure}\hfill
\begin{subfigure}[t]{2.67in}\centering\vspace{0pt}
\includegraphics[width=\linewidth]{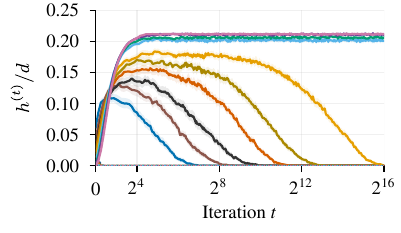}
\caption{Mean of $h^{(i,t)}/d$}\label{fig:qexp-eigenbasis:a}
\end{subfigure}
\par\vspace{4pt}
\begin{subfigure}[t]{2.67in}\centering\vspace{0pt}
\includegraphics[width=\linewidth]{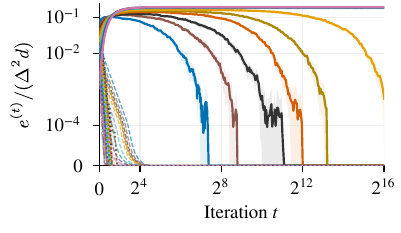}
\caption{Mean of $e^{(i,t)}/(\Delta^2d)$}\label{fig:qexp-eigenbasis:b}
\end{subfigure}\hfill
\begin{subfigure}[t]{2.67in}\centering\vspace{0pt}
\includegraphics[width=\linewidth]{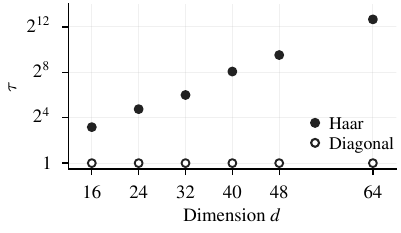}
\caption{Median of $\{\tau^{(i)}\}_{i=1}^{960}$}\label{fig:qexp-eigenbasis:d}
\end{subfigure}
\par\vspace{4pt}
\includegraphics[width=5.5in]{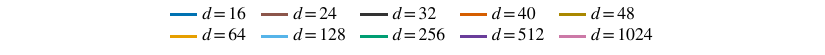}\par
\includegraphics[width=5.5in]{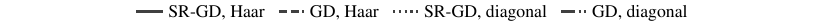}\par
\caption[Eigenbasis dependence at a fixed spectrum]{\input{tex/quadratic_eigenbasis_caption_caption.tex}}
\label{fig:qexp-eigenbasis}
\end{minipage}
\end{figure}

%% file: tex/additional_quadratic_eigenbasis.tex
\input{tex/pathwise_evidence_pathwise_quadratic.tex}

\input{tex/additional_quadratic_fig03.tex}

%% file: tex/pathwise_evidence_pathwise_quadratic.tex
\begin{figure}[p]
\centering
\begin{minipage}{5.5in}
\centering
\begin{subfigure}[t]{2.67in}\centering\vspace{0pt}
\includegraphics{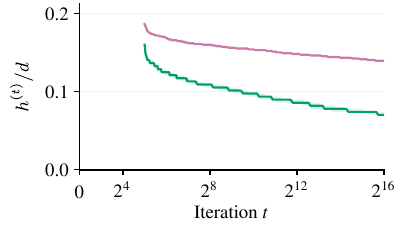}
\caption{5th percentile of $\{\min_{32\le s\le t}h^{(i,s)}/d\}_{i=1}^{960}$}\label{fig:exp-pathwise-quadratic:a}
\end{subfigure}\hfill
\begin{subfigure}[t]{2.67in}\centering\vspace{0pt}
\includegraphics{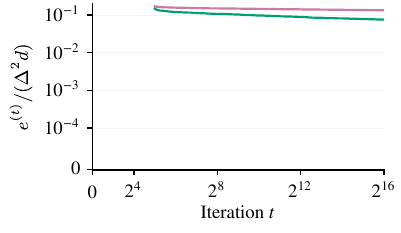}
\caption{5th percentile of $\{\min_{32\le s\le t}e^{(i,s)}/(\Delta^2d)\}_{i=1}^{960}$}\label{fig:exp-pathwise-quadratic:b}
\end{subfigure}
\par\vspace{3pt}
\begin{subfigure}[t]{2.67in}\centering\vspace{0pt}
\includegraphics{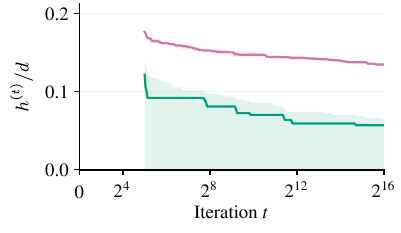}
\caption{1st percentile of $\{\min_{32\le s\le t}h^{(i,s)}/d\}_{i=1}^{960}$}\label{fig:exp-pathwise-quadratic:c}
\end{subfigure}\hfill
\begin{subfigure}[t]{2.67in}\centering\vspace{0pt}
\includegraphics{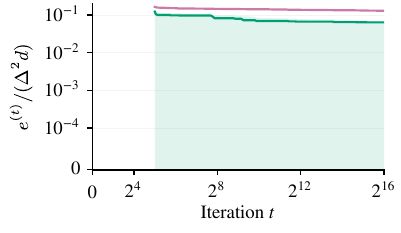}
\caption{1st percentile of $\{\min_{32\le s\le t}e^{(i,s)}/(\Delta^2d)\}_{i=1}^{960}$}\label{fig:exp-pathwise-quadratic:d}
\end{subfigure}
\par\vspace{3pt}
\begin{subfigure}[t]{2.67in}\centering\vspace{0pt}
\includegraphics{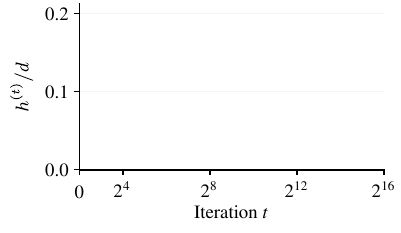}
\caption{$\min_{1\le i\le960}\min_{32\le s\le t}h^{(i,s)}/d$}\label{fig:exp-pathwise-quadratic:e}
\end{subfigure}\hfill
\begin{subfigure}[t]{2.67in}\centering\vspace{0pt}
\includegraphics{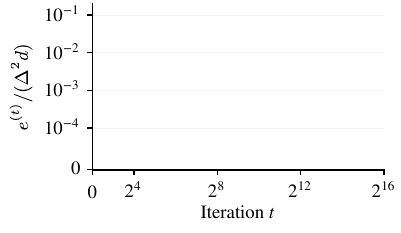}
\caption{$\min_{1\le i\le960}\min_{32\le s\le t}e^{(i,s)}/(\Delta^2d)$}\label{fig:exp-pathwise-quadratic:f}
\end{subfigure}
\par\vspace{3pt}
\includegraphics{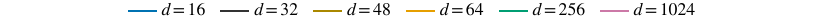}\par
\caption[Trajectory minima for fixed-spectrum Haar quadratics]{\input{tex/pathwise_evidence_pathwise_quadratic_caption.tex}}
\label{fig:exp-pathwise-quadratic}
\end{minipage}
\end{figure}

%% file: tex/additional_quadratic_fig03.tex
\begin{figure}[p]
\centering
\begin{minipage}{5.5in}
\centering
\begin{subfigure}[t]{2.67in}\centering\vspace{0pt}
\includegraphics{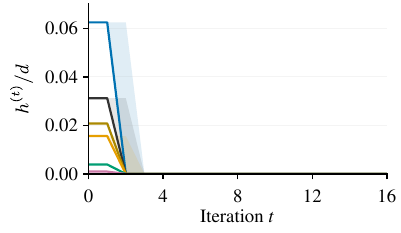}
\caption{95th percentile of $\{\min_{0\le s\le t}h^{(i,s)}/d\}_{i=1}^{960}$}\label{fig:quantiles-quadratic-reference:a}
\end{subfigure}\hfill
\begin{subfigure}[t]{2.67in}\centering\vspace{0pt}
\includegraphics{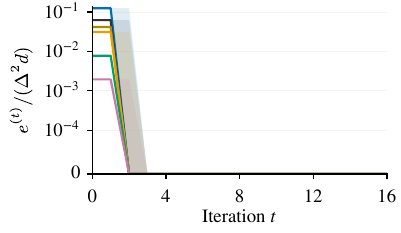}
\caption{95th percentile of $\{\min_{0\le s\le t}e^{(i,s)}/(\Delta^2d)\}_{i=1}^{960}$}\label{fig:quantiles-quadratic-reference:b}
\end{subfigure}
\par\vspace{3pt}
\begin{subfigure}[t]{2.67in}\centering\vspace{0pt}
\includegraphics{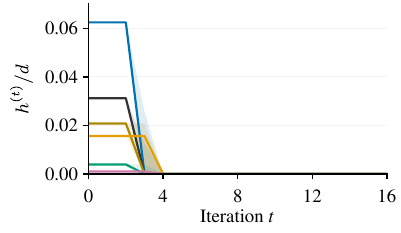}
\caption{99th percentile of $\{\min_{0\le s\le t}h^{(i,s)}/d\}_{i=1}^{960}$}\label{fig:quantiles-quadratic-reference:c}
\end{subfigure}\hfill
\begin{subfigure}[t]{2.67in}\centering\vspace{0pt}
\includegraphics{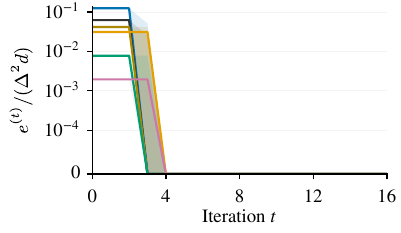}
\caption{99th percentile of $\{\min_{0\le s\le t}e^{(i,s)}/(\Delta^2d)\}_{i=1}^{960}$}\label{fig:quantiles-quadratic-reference:d}
\end{subfigure}
\par\vspace{3pt}
\begin{subfigure}[t]{2.67in}\centering\vspace{0pt}
\includegraphics{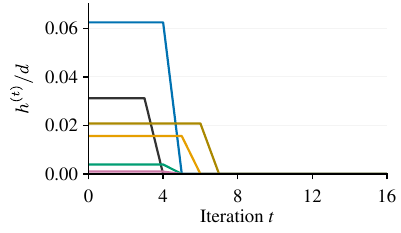}
\caption{$\max_{1\le i\le960}\min_{0\le s\le t}h^{(i,s)}/d$}\label{fig:quantiles-quadratic-reference:e}
\end{subfigure}\hfill
\begin{subfigure}[t]{2.67in}\centering\vspace{0pt}
\includegraphics{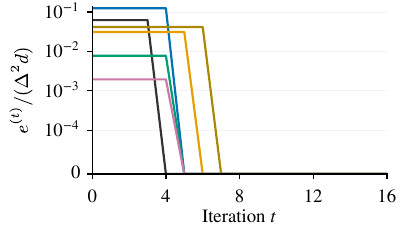}
\caption{$\max_{1\le i\le960}\min_{0\le s\le t}e^{(i,s)}/(\Delta^2d)$}\label{fig:quantiles-quadratic-reference:f}
\end{subfigure}
\par\vspace{3pt}
\includegraphics{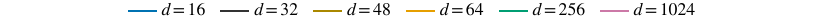}\par
\caption[Axis-aligned fixed-spectrum quadratic]{\input{tex/additional_quadratic_fig03_caption.tex}}
\label{fig:quantiles-quadratic-reference}
\end{minipage}
\end{figure}

%% file: tex/additional_quadratic_fig04.tex
\begin{figure}[p]
\centering
\begin{minipage}{5.5in}
\centering
\begin{subfigure}[t]{2.67in}\centering\vspace{0pt}
\includegraphics{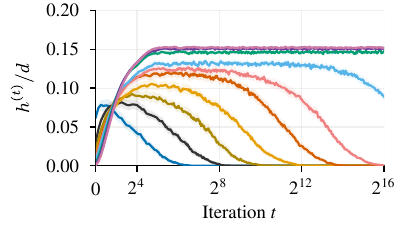}
\caption{Mean of $h^{(i,t)}/d$}\label{fig:qexp-gaussian-sparse:a}
\end{subfigure}\hfill
\begin{subfigure}[t]{2.67in}\centering\vspace{0pt}
\includegraphics{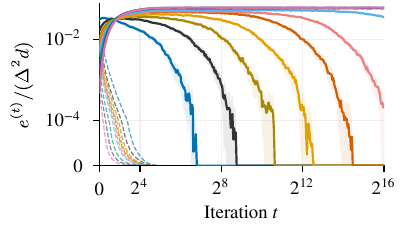}
\caption{Mean of $e^{(i,t)}/(\Delta^2d)$}\label{fig:qexp-gaussian-sparse:b}
\end{subfigure}
\par\vspace{3pt}
\begin{subfigure}[t]{2.67in}\centering\vspace{0pt}
\includegraphics{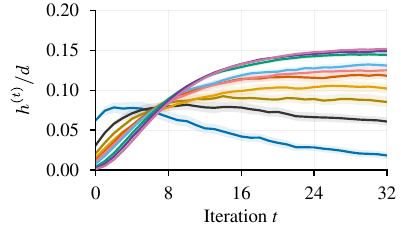}
\caption{Mean of $h^{(i,t)}/d$, $0\le t\le32$}\label{fig:qexp-gaussian-sparse:c}
\end{subfigure}\hfill
\begin{subfigure}[t]{2.67in}\centering\vspace{0pt}
\includegraphics{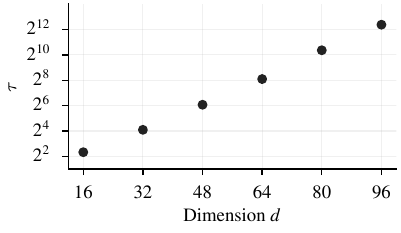}
\caption{Median of $\{\tau^{(i)}\}_{i=1}^{960}$}\label{fig:qexp-gaussian-sparse:d}
\end{subfigure}
\par\vspace{3pt}
\includegraphics{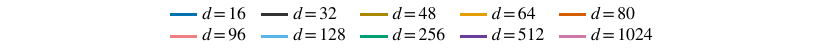}\par
\includegraphics{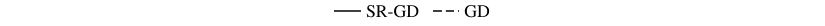}\par
\caption[Gaussian least squares with $n=4d$]{\input{tex/additional_quadratic_fig04_caption.tex}}
\label{fig:qexp-gaussian-sparse}
\end{minipage}
\end{figure}

%% file: tex/gaussian_regimes.tex
\begin{figure}[p]
\centering
\begin{minipage}{5.5in}
\centering
\begin{subfigure}[t]{5.5in}\centering\vspace{0pt}
\includegraphics{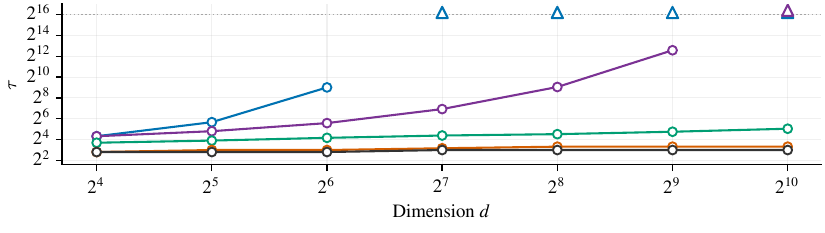}
\caption{Sample size comparison}\label{fig:qexp-samples:a}
\end{subfigure}
\par\vspace{3pt}
\begin{subfigure}[t]{2.67in}\centering\vspace{0pt}
\includegraphics{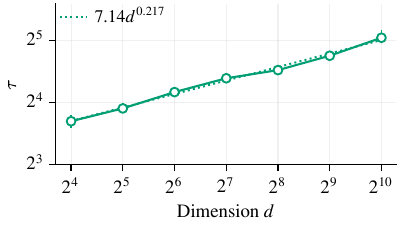}
\caption{$n=\lceil d^2/\log d\rceil$}\label{fig:qexp-samples:b}
\end{subfigure}\hfill
\begin{subfigure}[t]{2.67in}\centering\vspace{0pt}
\includegraphics{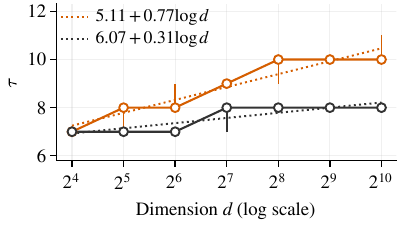}
\caption{$n=\lceil d^2/\log\log d\rceil$ and $n=d^2$}\label{fig:qexp-samples:c}
\end{subfigure}
\par\vspace{3pt}
\includegraphics{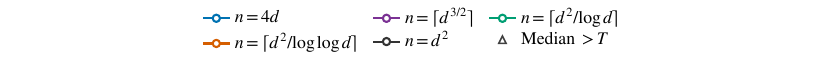}\par
\caption[Sample size and hitting time regimes]{\input{tex/gaussian_regimes_caption_caption.tex}}
\label{fig:qexp-samples}
\end{minipage}
\end{figure}

%% file: tex/additional_quadratic_gaussian.tex
\input{tex/additional_quadratic_fig05.tex}

\input{tex/additional_quadratic_fig06.tex}

%% file: tex/additional_quadratic_fig05.tex
\begin{figure}[p]
\centering
\begin{minipage}{5.5in}
\centering
\begin{subfigure}[t]{2.67in}\centering\vspace{0pt}
\includegraphics{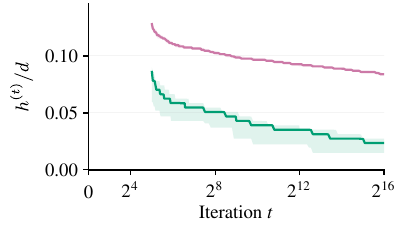}
\caption{5th percentile of $\{\min_{32\le s\le t}h^{(i,s)}/d\}_{i=1}^{960}$}\label{fig:quantiles-gaussian-main:a}
\end{subfigure}\hfill
\begin{subfigure}[t]{2.67in}\centering\vspace{0pt}
\includegraphics{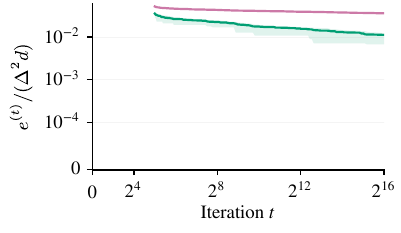}
\caption{5th percentile of $\{\min_{32\le s\le t}e^{(i,s)}/(\Delta^2d)\}_{i=1}^{960}$}\label{fig:quantiles-gaussian-main:b}
\end{subfigure}
\par\vspace{3pt}
\begin{subfigure}[t]{2.67in}\centering\vspace{0pt}
\includegraphics{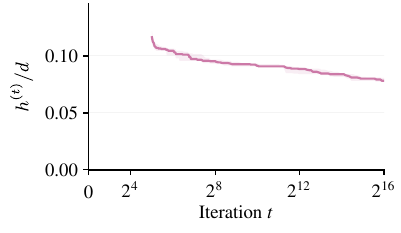}
\caption{1st percentile of $\{\min_{32\le s\le t}h^{(i,s)}/d\}_{i=1}^{960}$}\label{fig:quantiles-gaussian-main:c}
\end{subfigure}\hfill
\begin{subfigure}[t]{2.67in}\centering\vspace{0pt}
\includegraphics{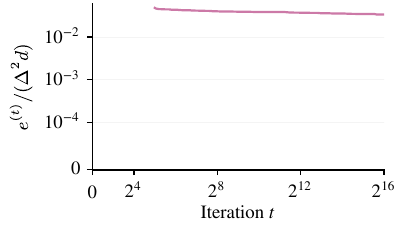}
\caption{1st percentile of $\{\min_{32\le s\le t}e^{(i,s)}/(\Delta^2d)\}_{i=1}^{960}$}\label{fig:quantiles-gaussian-main:d}
\end{subfigure}
\par\vspace{3pt}
\begin{subfigure}[t]{2.67in}\centering\vspace{0pt}
\includegraphics{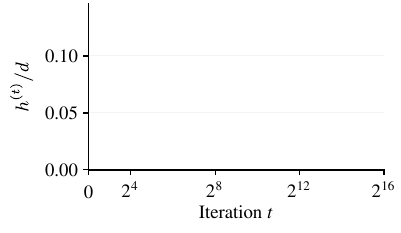}
\caption{$\min_{1\le i\le960}\min_{32\le s\le t}h^{(i,s)}/d$}\label{fig:quantiles-gaussian-main:e}
\end{subfigure}\hfill
\begin{subfigure}[t]{2.67in}\centering\vspace{0pt}
\includegraphics{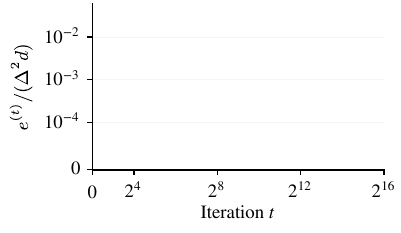}
\caption{$\min_{1\le i\le960}\min_{32\le s\le t}e^{(i,s)}/(\Delta^2d)$}\label{fig:quantiles-gaussian-main:f}
\end{subfigure}
\par\vspace{3pt}
\includegraphics{assets/additional_quadratic_fullrank_dimensions_legend.pdf}\par
\caption[Gaussian least squares with its sampled eigenbasis]{\input{tex/additional_quadratic_fig05_caption.tex}}
\label{fig:quantiles-gaussian-main}
\end{minipage}
\end{figure}

%% file: tex/additional_quadratic_fig06.tex
\begin{figure}[p]
\centering
\begin{minipage}{5.5in}
\centering
\begin{subfigure}[t]{2.67in}\centering\vspace{0pt}
\includegraphics{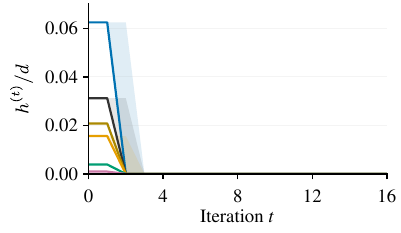}
\caption{95th percentile of $\{\min_{0\le s\le t}h^{(i,s)}/d\}_{i=1}^{960}$}\label{fig:quantiles-gaussian-reference:a}
\end{subfigure}\hfill
\begin{subfigure}[t]{2.67in}\centering\vspace{0pt}
\includegraphics{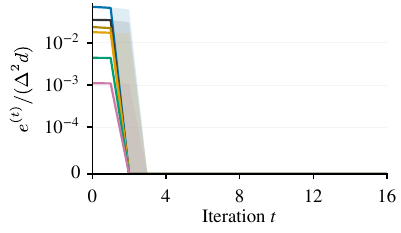}
\caption{95th percentile of $\{\min_{0\le s\le t}e^{(i,s)}/(\Delta^2d)\}_{i=1}^{960}$}\label{fig:quantiles-gaussian-reference:b}
\end{subfigure}
\par\vspace{3pt}
\begin{subfigure}[t]{2.67in}\centering\vspace{0pt}
\includegraphics{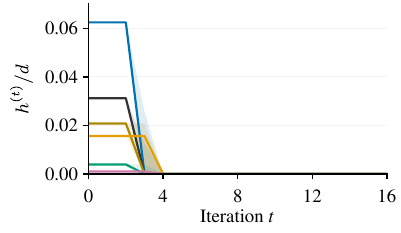}
\caption{99th percentile of $\{\min_{0\le s\le t}h^{(i,s)}/d\}_{i=1}^{960}$}\label{fig:quantiles-gaussian-reference:c}
\end{subfigure}\hfill
\begin{subfigure}[t]{2.67in}\centering\vspace{0pt}
\includegraphics{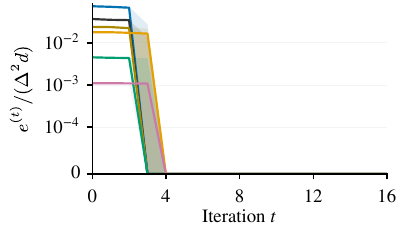}
\caption{99th percentile of $\{\min_{0\le s\le t}e^{(i,s)}/(\Delta^2d)\}_{i=1}^{960}$}\label{fig:quantiles-gaussian-reference:d}
\end{subfigure}
\par\vspace{3pt}
\begin{subfigure}[t]{2.67in}\centering\vspace{0pt}
\includegraphics{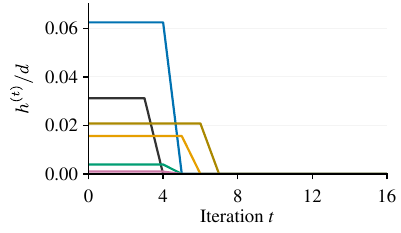}
\caption{$\max_{1\le i\le960}\min_{0\le s\le t}h^{(i,s)}/d$}\label{fig:quantiles-gaussian-reference:e}
\end{subfigure}\hfill
\begin{subfigure}[t]{2.67in}\centering\vspace{0pt}
\includegraphics{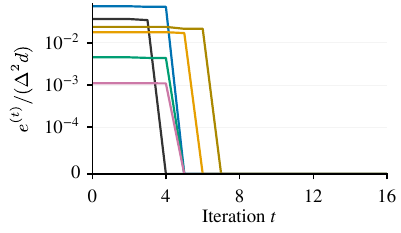}
\caption{$\max_{1\le i\le960}\min_{0\le s\le t}e^{(i,s)}/(\Delta^2d)$}\label{fig:quantiles-gaussian-reference:f}
\end{subfigure}
\par\vspace{3pt}
\includegraphics{assets/additional_quadratic_fullrank_dimensions_legend.pdf}\par
\caption[Gaussian least squares with the matched diagonal spectrum]{\input{tex/additional_quadratic_fig06_caption.tex}}
\label{fig:quantiles-gaussian-reference}
\end{minipage}
\end{figure}

%% file: tex/lowrank_dynamics.tex
\begin{figure}[p]
\centering
\begin{minipage}{5.5in}
\centering
\begin{subfigure}[t]{2.67in}\centering\vspace{0pt}
\includegraphics{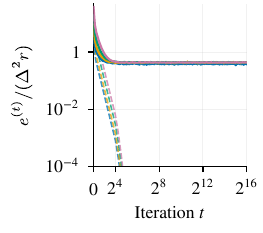}
\caption{Haar: mean of $e^{(i,t)}/(\Delta^2r)$}\label{fig:qexp-lowrank:c}
\end{subfigure}\hfill
\begin{subfigure}[t]{2.67in}\centering\vspace{0pt}
\includegraphics{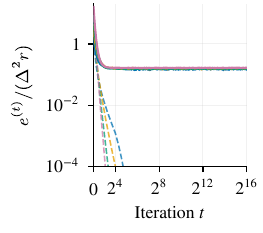}
\caption{Gaussian: mean of $e^{(i,t)}/(\Delta^2r)$}\label{fig:qexp-lowrank-gaussian:c}
\end{subfigure}
\par\vspace{3pt}
\begin{subfigure}[t]{2.67in}\centering\vspace{0pt}
\includegraphics{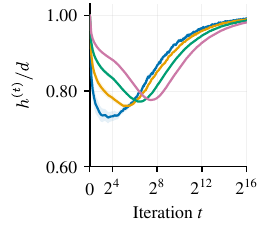}
\caption{Haar: mean of $h^{(i,t)}/d$}\label{fig:qexp-lowrank:d}
\end{subfigure}\hfill
\begin{subfigure}[t]{2.67in}\centering\vspace{0pt}
\includegraphics{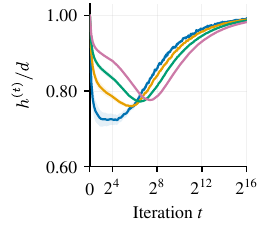}
\caption{Gaussian: mean of $h^{(i,t)}/d$}\label{fig:qexp-lowrank-gaussian:d}
\end{subfigure}
\par\vspace{3pt}
\includegraphics{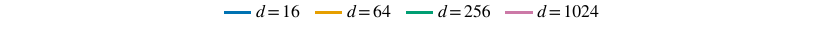}\par
\includegraphics{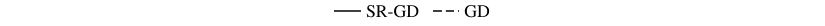}\par
\caption[Optimization dynamics for rank-deficient Hessians]{\input{tex/lowrank_dynamics_caption_caption.tex}}
\label{fig:qexp-lowrank-dynamics}
\end{minipage}
\end{figure}

%% file: tex/additional_quadratic_lowrank.tex
\input{tex/additional_quadratic_fig07.tex}

\input{tex/additional_quadratic_fig08.tex}

\input{tex/additional_quadratic_fig09.tex}

\input{tex/additional_quadratic_fig10.tex}

\input{tex/additional_quadratic_fig11.tex}

\input{tex/additional_quadratic_fig12.tex}

\input{tex/additional_quadratic_fig13.tex}

\input{tex/additional_quadratic_fig14.tex}

%% file: tex/additional_quadratic_fig07.tex
\begin{figure}[p]
\centering
\begin{minipage}{5.5in}
\centering
\begin{subfigure}[t]{2.67in}\centering\vspace{0pt}
\includegraphics{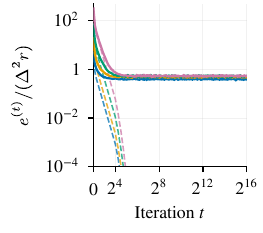}
\caption{$r=4$: mean of $e^{(i,t)}/(\Delta^2r)$}\label{fig:qexp-lowrank:a}
\end{subfigure}\hfill
\begin{subfigure}[t]{2.67in}\centering\vspace{0pt}
\includegraphics{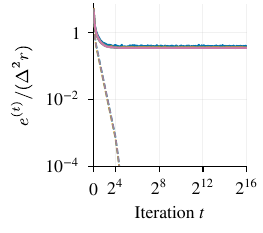}
\caption{$r=\lfloor d/4\rfloor$: mean of $e^{(i,t)}/(\Delta^2r)$}\label{fig:qexp-lowrank:e}
\end{subfigure}
\par\vspace{3pt}
\begin{subfigure}[t]{2.67in}\centering\vspace{0pt}
\includegraphics{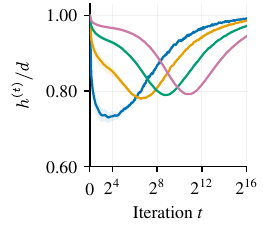}
\caption{$r=4$: mean of $h^{(i,t)}/d$}\label{fig:qexp-lowrank:b}
\end{subfigure}\hfill
\begin{subfigure}[t]{2.67in}\centering\vspace{0pt}
\includegraphics{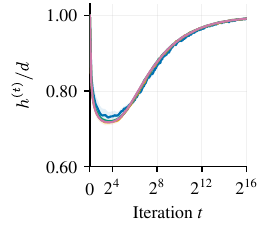}
\caption{$r=\lfloor d/4\rfloor$: mean of $h^{(i,t)}/d$}\label{fig:qexp-lowrank:f}
\end{subfigure}
\par\vspace{3pt}
\includegraphics{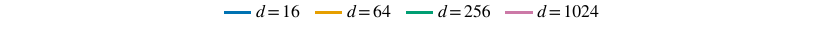}\par
\includegraphics{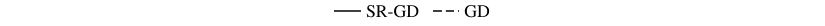}\par
\caption[Rank-deficient Hessians with Haar-random eigenbases: fixed and proportional rank]{\input{tex/additional_quadratic_fig07_caption.tex}}
\label{fig:exp-additional-lowrank-prescribed}
\end{minipage}
\end{figure}

%% file: tex/additional_quadratic_fig08.tex
\begin{figure}[p]
\centering
\begin{minipage}{5.5in}
\centering
\makebox[\linewidth][c]{\begin{minipage}{1.75in}\centering Hamming distance\end{minipage}\hfill\begin{minipage}{1.75in}\centering Optimization error\end{minipage}\hfill\begin{minipage}{1.75in}\centering Optimization error\end{minipage}}\par\vspace{2pt}
\begin{subfigure}[t]{1.75in}\centering\vspace{0pt}
\includegraphics{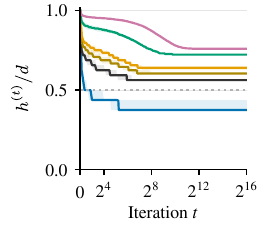}
\caption{5th percentile of $\{\min_{0\le s\le t}h^{(i,s)}/d\}_{i=1}^{960}$}\label{fig:quantiles-lowrank-prescribed-fixed4:a}
\end{subfigure}\hfill
\begin{subfigure}[t]{1.75in}\centering\vspace{0pt}
\includegraphics{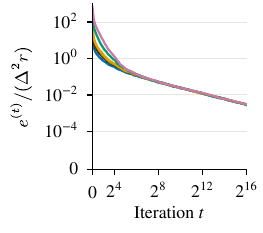}
\caption{95th percentile of $\{\min_{0\le s\le t}e^{(i,s)}/(\Delta^2r)\}_{i=1}^{960}$}\label{fig:quantiles-lowrank-prescribed-fixed4:error-full:q95}
\end{subfigure}\hfill
\begin{subfigure}[t]{1.75in}\centering\vspace{0pt}
\includegraphics{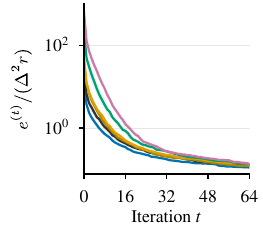}
\caption{95th percentile of $\{\min_{0\le s\le t}e^{(i,s)}/(\Delta^2r)\}_{i=1}^{960}$, $0\le t\le64$}\label{fig:quantiles-lowrank-prescribed-fixed4:b}
\end{subfigure}
\par\vspace{3pt}
\begin{subfigure}[t]{1.75in}\centering\vspace{0pt}
\includegraphics{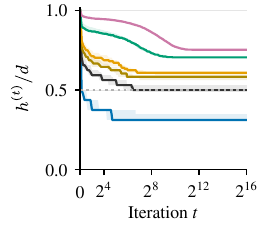}
\caption{1st percentile of $\{\min_{0\le s\le t}h^{(i,s)}/d\}_{i=1}^{960}$}\label{fig:quantiles-lowrank-prescribed-fixed4:c}
\end{subfigure}\hfill
\begin{subfigure}[t]{1.75in}\centering\vspace{0pt}
\includegraphics{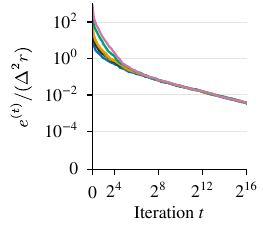}
\caption{99th percentile of $\{\min_{0\le s\le t}e^{(i,s)}/(\Delta^2r)\}_{i=1}^{960}$}\label{fig:quantiles-lowrank-prescribed-fixed4:error-full:q99}
\end{subfigure}\hfill
\begin{subfigure}[t]{1.75in}\centering\vspace{0pt}
\includegraphics{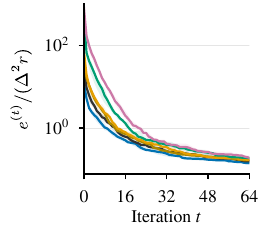}
\caption{99th percentile of $\{\min_{0\le s\le t}e^{(i,s)}/(\Delta^2r)\}_{i=1}^{960}$, $0\le t\le64$}\label{fig:quantiles-lowrank-prescribed-fixed4:d}
\end{subfigure}
\par\vspace{3pt}
\begin{subfigure}[t]{1.75in}\centering\vspace{0pt}
\includegraphics{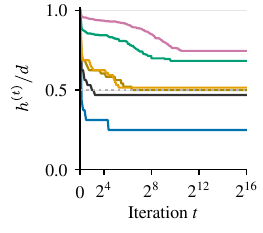}
\caption{$\min_{1\le i\le960}\min_{0\le s\le t}h^{(i,s)}/d$}\label{fig:quantiles-lowrank-prescribed-fixed4:e}
\end{subfigure}\hfill
\begin{subfigure}[t]{1.75in}\centering\vspace{0pt}
\includegraphics{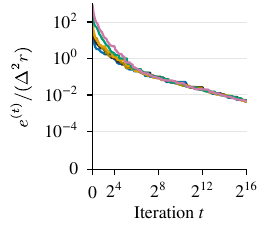}
\caption{$\max_{1\le i\le960}\min_{0\le s\le t}\allowbreak e^{(i,s)}/(\Delta^2r)$}\label{fig:quantiles-lowrank-prescribed-fixed4:error-full:maximum}
\end{subfigure}\hfill
\begin{subfigure}[t]{1.75in}\centering\vspace{0pt}
\includegraphics{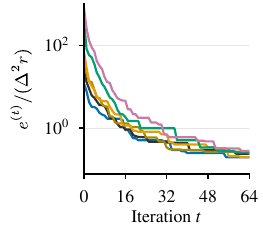}
\caption{$\max_{1\le i\le960}\min_{0\le s\le t}\allowbreak e^{(i,s)}/(\Delta^2r)$, $0\le t\le64$}\label{fig:quantiles-lowrank-prescribed-fixed4:f}
\end{subfigure}
\par\vspace{3pt}
\includegraphics{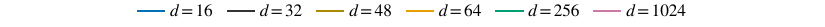}\par
\caption[Haar rotation, $r=4$]{\input{tex/additional_quadratic_fig08_caption.tex}}
\label{fig:quantiles-lowrank-prescribed-fixed4}
\end{minipage}
\end{figure}

%% file: tex/additional_quadratic_fig09.tex
\begin{figure}[p]
\centering
\begin{minipage}{5.5in}
\centering
\makebox[\linewidth][c]{\begin{minipage}{1.75in}\centering Hamming distance\end{minipage}\hfill\begin{minipage}{1.75in}\centering Optimization error\end{minipage}\hfill\begin{minipage}{1.75in}\centering Optimization error\end{minipage}}\par\vspace{2pt}
\begin{subfigure}[t]{1.75in}\centering\vspace{0pt}
\includegraphics{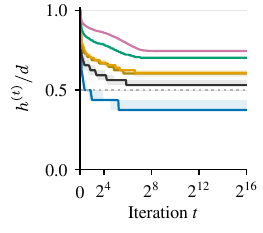}
\caption{5th percentile of $\{\min_{0\le s\le t}h^{(i,s)}/d\}_{i=1}^{960}$}\label{fig:quantiles-lowrank-prescribed-sqrt:a}
\end{subfigure}\hfill
\begin{subfigure}[t]{1.75in}\centering\vspace{0pt}
\includegraphics{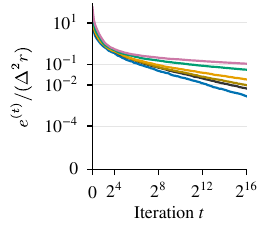}
\caption{95th percentile of $\{\min_{0\le s\le t}e^{(i,s)}/(\Delta^2r)\}_{i=1}^{960}$}\label{fig:quantiles-lowrank-prescribed-sqrt:error-full:q95}
\end{subfigure}\hfill
\begin{subfigure}[t]{1.75in}\centering\vspace{0pt}
\includegraphics{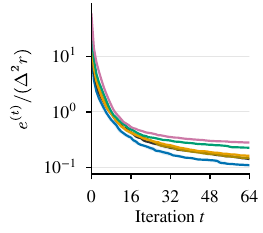}
\caption{95th percentile of $\{\min_{0\le s\le t}e^{(i,s)}/(\Delta^2r)\}_{i=1}^{960}$, $0\le t\le64$}\label{fig:quantiles-lowrank-prescribed-sqrt:b}
\end{subfigure}
\par\vspace{3pt}
\begin{subfigure}[t]{1.75in}\centering\vspace{0pt}
\includegraphics{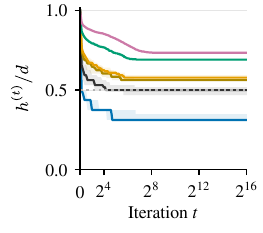}
\caption{1st percentile of $\{\min_{0\le s\le t}h^{(i,s)}/d\}_{i=1}^{960}$}\label{fig:quantiles-lowrank-prescribed-sqrt:c}
\end{subfigure}\hfill
\begin{subfigure}[t]{1.75in}\centering\vspace{0pt}
\includegraphics{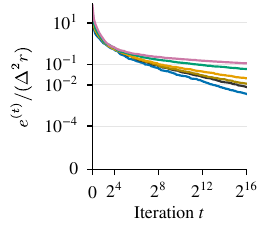}
\caption{99th percentile of $\{\min_{0\le s\le t}e^{(i,s)}/(\Delta^2r)\}_{i=1}^{960}$}\label{fig:quantiles-lowrank-prescribed-sqrt:error-full:q99}
\end{subfigure}\hfill
\begin{subfigure}[t]{1.75in}\centering\vspace{0pt}
\includegraphics{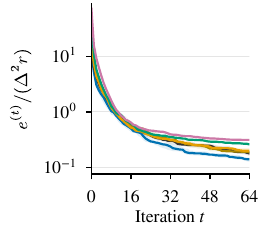}
\caption{99th percentile of $\{\min_{0\le s\le t}e^{(i,s)}/(\Delta^2r)\}_{i=1}^{960}$, $0\le t\le64$}\label{fig:quantiles-lowrank-prescribed-sqrt:d}
\end{subfigure}
\par\vspace{3pt}
\begin{subfigure}[t]{1.75in}\centering\vspace{0pt}
\includegraphics{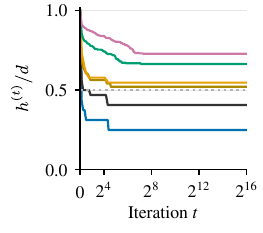}
\caption{$\min_{1\le i\le960}\min_{0\le s\le t}h^{(i,s)}/d$}\label{fig:quantiles-lowrank-prescribed-sqrt:e}
\end{subfigure}\hfill
\begin{subfigure}[t]{1.75in}\centering\vspace{0pt}
\includegraphics{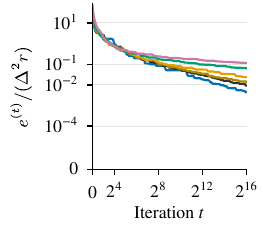}
\caption{$\max_{1\le i\le960}\min_{0\le s\le t}\allowbreak e^{(i,s)}/(\Delta^2r)$}\label{fig:quantiles-lowrank-prescribed-sqrt:error-full:maximum}
\end{subfigure}\hfill
\begin{subfigure}[t]{1.75in}\centering\vspace{0pt}
\includegraphics{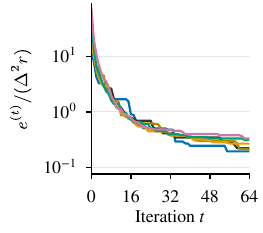}
\caption{$\max_{1\le i\le960}\min_{0\le s\le t}\allowbreak e^{(i,s)}/(\Delta^2r)$, $0\le t\le64$}\label{fig:quantiles-lowrank-prescribed-sqrt:f}
\end{subfigure}
\par\vspace{3pt}
\includegraphics{assets/additional_quadratic_revision_assets_dimensions.pdf}\par
\caption[Haar rotation, $r=\lfloor\sqrt d\rfloor$]{\input{tex/additional_quadratic_fig09_caption.tex}}
\label{fig:quantiles-lowrank-prescribed-sqrt}
\end{minipage}
\end{figure}

%% file: tex/additional_quadratic_fig10.tex
\begin{figure}[p]
\centering
\begin{minipage}{5.5in}
\centering
\makebox[\linewidth][c]{\begin{minipage}{1.75in}\centering Hamming distance\end{minipage}\hfill\begin{minipage}{1.75in}\centering Optimization error\end{minipage}\hfill\begin{minipage}{1.75in}\centering Optimization error\end{minipage}}\par\vspace{2pt}
\begin{subfigure}[t]{1.75in}\centering\vspace{0pt}
\includegraphics{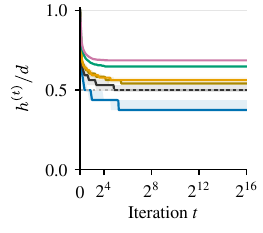}
\caption{5th percentile of $\{\min_{0\le s\le t}h^{(i,s)}/d\}_{i=1}^{960}$}\label{fig:quantiles-lowrank-prescribed-quarter:a}
\end{subfigure}\hfill
\begin{subfigure}[t]{1.75in}\centering\vspace{0pt}
\includegraphics{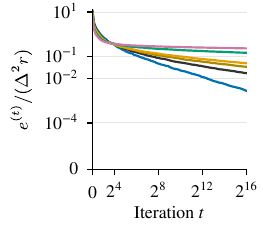}
\caption{95th percentile of $\{\min_{0\le s\le t}e^{(i,s)}/(\Delta^2r)\}_{i=1}^{960}$}\label{fig:quantiles-lowrank-prescribed-quarter:error-full:q95}
\end{subfigure}\hfill
\begin{subfigure}[t]{1.75in}\centering\vspace{0pt}
\includegraphics{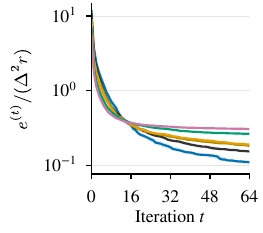}
\caption{95th percentile of $\{\min_{0\le s\le t}e^{(i,s)}/(\Delta^2r)\}_{i=1}^{960}$, $0\le t\le64$}\label{fig:quantiles-lowrank-prescribed-quarter:b}
\end{subfigure}
\par\vspace{3pt}
\begin{subfigure}[t]{1.75in}\centering\vspace{0pt}
\includegraphics{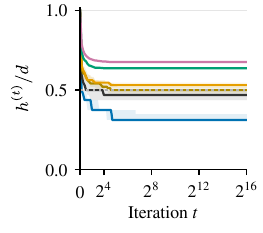}
\caption{1st percentile of $\{\min_{0\le s\le t}h^{(i,s)}/d\}_{i=1}^{960}$}\label{fig:quantiles-lowrank-prescribed-quarter:c}
\end{subfigure}\hfill
\begin{subfigure}[t]{1.75in}\centering\vspace{0pt}
\includegraphics{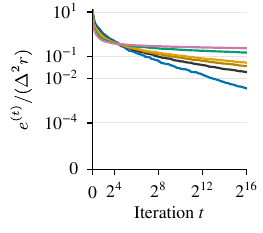}
\caption{99th percentile of $\{\min_{0\le s\le t}e^{(i,s)}/(\Delta^2r)\}_{i=1}^{960}$}\label{fig:quantiles-lowrank-prescribed-quarter:error-full:q99}
\end{subfigure}\hfill
\begin{subfigure}[t]{1.75in}\centering\vspace{0pt}
\includegraphics{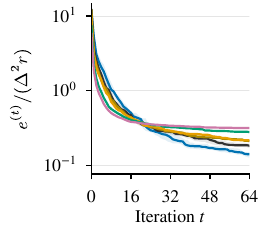}
\caption{99th percentile of $\{\min_{0\le s\le t}e^{(i,s)}/(\Delta^2r)\}_{i=1}^{960}$, $0\le t\le64$}\label{fig:quantiles-lowrank-prescribed-quarter:d}
\end{subfigure}
\par\vspace{3pt}
\begin{subfigure}[t]{1.75in}\centering\vspace{0pt}
\includegraphics{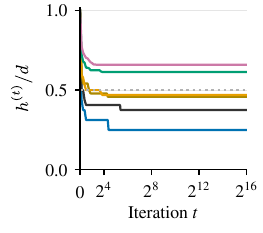}
\caption{$\min_{1\le i\le960}\min_{0\le s\le t}h^{(i,s)}/d$}\label{fig:quantiles-lowrank-prescribed-quarter:e}
\end{subfigure}\hfill
\begin{subfigure}[t]{1.75in}\centering\vspace{0pt}
\includegraphics{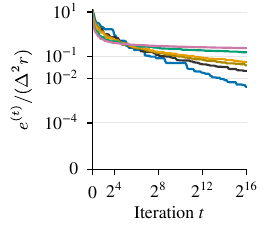}
\caption{$\max_{1\le i\le960}\min_{0\le s\le t}\allowbreak e^{(i,s)}/(\Delta^2r)$}\label{fig:quantiles-lowrank-prescribed-quarter:error-full:maximum}
\end{subfigure}\hfill
\begin{subfigure}[t]{1.75in}\centering\vspace{0pt}
\includegraphics{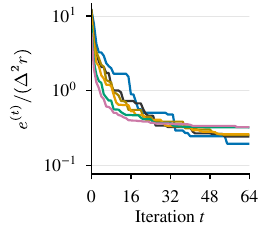}
\caption{$\max_{1\le i\le960}\min_{0\le s\le t}\allowbreak e^{(i,s)}/(\Delta^2r)$, $0\le t\le64$}\label{fig:quantiles-lowrank-prescribed-quarter:f}
\end{subfigure}
\par\vspace{3pt}
\includegraphics{assets/additional_quadratic_revision_assets_dimensions.pdf}\par
\caption[Haar rotation, $r=\lfloor d/4\rfloor$]{\input{tex/additional_quadratic_fig10_caption.tex}}
\label{fig:quantiles-lowrank-prescribed-quarter}
\end{minipage}
\end{figure}

%% file: tex/additional_quadratic_fig11.tex
\begin{figure}[p]
\centering
\begin{minipage}{5.5in}
\centering
\begin{subfigure}[t]{2.67in}\centering\vspace{0pt}
\includegraphics{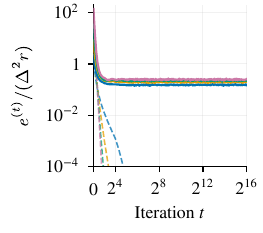}
\caption{$r=4$: mean of $e^{(i,t)}/(\Delta^2r)$}\label{fig:qexp-lowrank-gaussian:a}
\end{subfigure}\hfill
\begin{subfigure}[t]{2.67in}\centering\vspace{0pt}
\includegraphics{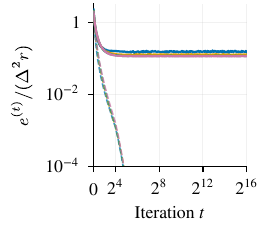}
\caption{$r=\lfloor d/4\rfloor$: mean of $e^{(i,t)}/(\Delta^2r)$}\label{fig:qexp-lowrank-gaussian:e}
\end{subfigure}
\par\vspace{3pt}
\begin{subfigure}[t]{2.67in}\centering\vspace{0pt}
\includegraphics{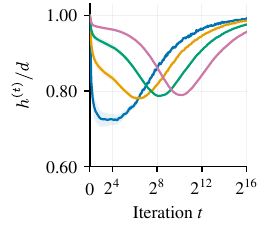}
\caption{$r=4$: mean of $h^{(i,t)}/d$}\label{fig:qexp-lowrank-gaussian:b}
\end{subfigure}\hfill
\begin{subfigure}[t]{2.67in}\centering\vspace{0pt}
\includegraphics{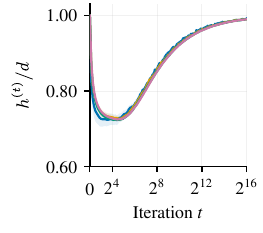}
\caption{$r=\lfloor d/4\rfloor$: mean of $h^{(i,t)}/d$}\label{fig:qexp-lowrank-gaussian:f}
\end{subfigure}
\par\vspace{3pt}
\includegraphics{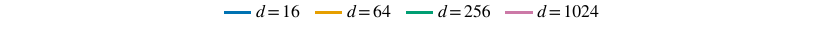}\par
\includegraphics{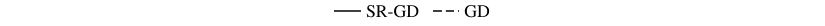}\par
\caption[Rank-deficient Gaussian least squares: fixed and proportional rank]{\input{tex/additional_quadratic_fig11_caption.tex}}
\label{fig:exp-additional-lowrank-gaussian}
\end{minipage}
\end{figure}

%% file: tex/additional_quadratic_fig12.tex
\begin{figure}[p]
\centering
\begin{minipage}{5.5in}
\centering
\makebox[\linewidth][c]{\begin{minipage}{1.75in}\centering Hamming distance\end{minipage}\hfill\begin{minipage}{1.75in}\centering Optimization error\end{minipage}\hfill\begin{minipage}{1.75in}\centering Optimization error\end{minipage}}\par\vspace{2pt}
\begin{subfigure}[t]{1.75in}\centering\vspace{0pt}
\includegraphics{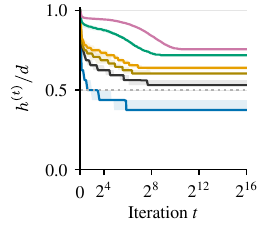}
\caption{5th percentile of $\{\min_{0\le s\le t}h^{(i,s)}/d\}_{i=1}^{960}$}\label{fig:quantiles-lowrank-gaussian-fixed4:a}
\end{subfigure}\hfill
\begin{subfigure}[t]{1.75in}\centering\vspace{0pt}
\includegraphics{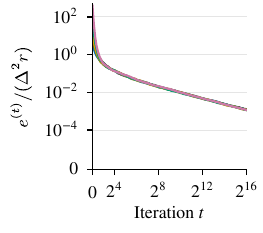}
\caption{95th percentile of $\{\min_{0\le s\le t}e^{(i,s)}/(\Delta^2r)\}_{i=1}^{960}$}\label{fig:quantiles-lowrank-gaussian-fixed4:error-full:q95}
\end{subfigure}\hfill
\begin{subfigure}[t]{1.75in}\centering\vspace{0pt}
\includegraphics{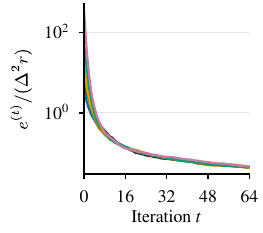}
\caption{95th percentile of $\{\min_{0\le s\le t}e^{(i,s)}/(\Delta^2r)\}_{i=1}^{960}$, $0\le t\le64$}\label{fig:quantiles-lowrank-gaussian-fixed4:b}
\end{subfigure}
\par\vspace{3pt}
\begin{subfigure}[t]{1.75in}\centering\vspace{0pt}
\includegraphics{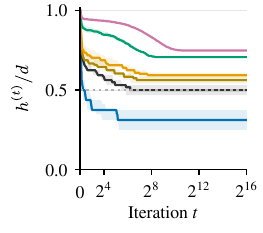}
\caption{1st percentile of $\{\min_{0\le s\le t}h^{(i,s)}/d\}_{i=1}^{960}$}\label{fig:quantiles-lowrank-gaussian-fixed4:c}
\end{subfigure}\hfill
\begin{subfigure}[t]{1.75in}\centering\vspace{0pt}
\includegraphics{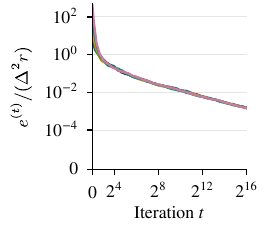}
\caption{99th percentile of $\{\min_{0\le s\le t}e^{(i,s)}/(\Delta^2r)\}_{i=1}^{960}$}\label{fig:quantiles-lowrank-gaussian-fixed4:error-full:q99}
\end{subfigure}\hfill
\begin{subfigure}[t]{1.75in}\centering\vspace{0pt}
\includegraphics{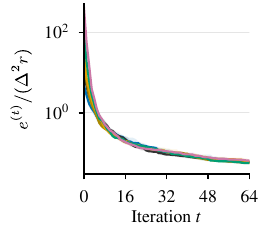}
\caption{99th percentile of $\{\min_{0\le s\le t}e^{(i,s)}/(\Delta^2r)\}_{i=1}^{960}$, $0\le t\le64$}\label{fig:quantiles-lowrank-gaussian-fixed4:d}
\end{subfigure}
\par\vspace{3pt}
\begin{subfigure}[t]{1.75in}\centering\vspace{0pt}
\includegraphics{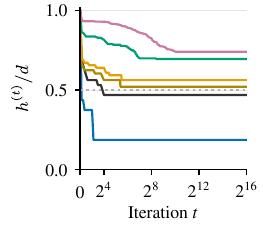}
\caption{$\min_{1\le i\le960}\min_{0\le s\le t}h^{(i,s)}/d$}\label{fig:quantiles-lowrank-gaussian-fixed4:e}
\end{subfigure}\hfill
\begin{subfigure}[t]{1.75in}\centering\vspace{0pt}
\includegraphics{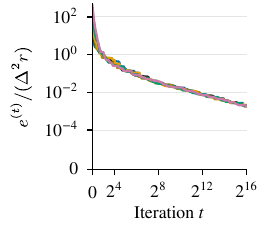}
\caption{$\max_{1\le i\le960}\min_{0\le s\le t}\allowbreak e^{(i,s)}/(\Delta^2r)$}\label{fig:quantiles-lowrank-gaussian-fixed4:error-full:maximum}
\end{subfigure}\hfill
\begin{subfigure}[t]{1.75in}\centering\vspace{0pt}
\includegraphics{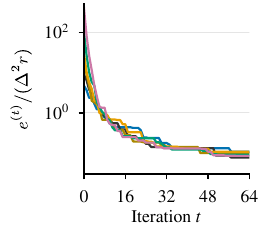}
\caption{$\max_{1\le i\le960}\min_{0\le s\le t}\allowbreak e^{(i,s)}/(\Delta^2r)$, $0\le t\le64$}\label{fig:quantiles-lowrank-gaussian-fixed4:f}
\end{subfigure}
\par\vspace{3pt}
\includegraphics{assets/additional_quadratic_revision_assets_dimensions.pdf}\par
\caption[Rank-deficient Gaussian least squares, $r=4$]{\input{tex/additional_quadratic_fig12_caption.tex}}
\label{fig:quantiles-lowrank-gaussian-fixed4}
\end{minipage}
\end{figure}

%% file: tex/additional_quadratic_fig13.tex
\begin{figure}[p]
\centering
\begin{minipage}{5.5in}
\centering
\makebox[\linewidth][c]{\begin{minipage}{1.75in}\centering Hamming distance\end{minipage}\hfill\begin{minipage}{1.75in}\centering Optimization error\end{minipage}\hfill\begin{minipage}{1.75in}\centering Optimization error\end{minipage}}\par\vspace{2pt}
\begin{subfigure}[t]{1.75in}\centering\vspace{0pt}
\includegraphics{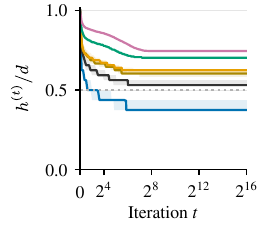}
\caption{5th percentile of $\{\min_{0\le s\le t}h^{(i,s)}/d\}_{i=1}^{960}$}\label{fig:quantiles-lowrank-gaussian-sqrt:a}
\end{subfigure}\hfill
\begin{subfigure}[t]{1.75in}\centering\vspace{0pt}
\includegraphics{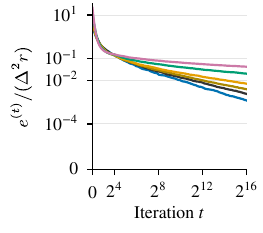}
\caption{95th percentile of $\{\min_{0\le s\le t}e^{(i,s)}/(\Delta^2r)\}_{i=1}^{960}$}\label{fig:quantiles-lowrank-gaussian-sqrt:error-full:q95}
\end{subfigure}\hfill
\begin{subfigure}[t]{1.75in}\centering\vspace{0pt}
\includegraphics{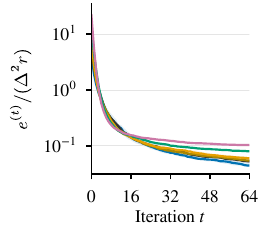}
\caption{95th percentile of $\{\min_{0\le s\le t}e^{(i,s)}/(\Delta^2r)\}_{i=1}^{960}$, $0\le t\le64$}\label{fig:quantiles-lowrank-gaussian-sqrt:b}
\end{subfigure}
\par\vspace{3pt}
\begin{subfigure}[t]{1.75in}\centering\vspace{0pt}
\includegraphics{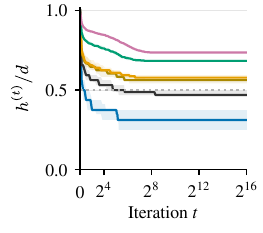}
\caption{1st percentile of $\{\min_{0\le s\le t}h^{(i,s)}/d\}_{i=1}^{960}$}\label{fig:quantiles-lowrank-gaussian-sqrt:c}
\end{subfigure}\hfill
\begin{subfigure}[t]{1.75in}\centering\vspace{0pt}
\includegraphics{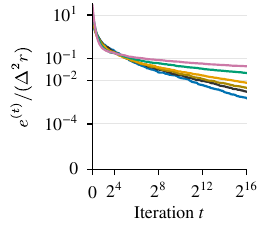}
\caption{99th percentile of $\{\min_{0\le s\le t}e^{(i,s)}/(\Delta^2r)\}_{i=1}^{960}$}\label{fig:quantiles-lowrank-gaussian-sqrt:error-full:q99}
\end{subfigure}\hfill
\begin{subfigure}[t]{1.75in}\centering\vspace{0pt}
\includegraphics{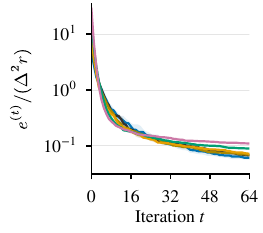}
\caption{99th percentile of $\{\min_{0\le s\le t}e^{(i,s)}/(\Delta^2r)\}_{i=1}^{960}$, $0\le t\le64$}\label{fig:quantiles-lowrank-gaussian-sqrt:d}
\end{subfigure}
\par\vspace{3pt}
\begin{subfigure}[t]{1.75in}\centering\vspace{0pt}
\includegraphics{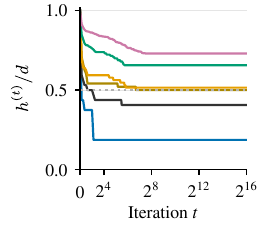}
\caption{$\min_{1\le i\le960}\min_{0\le s\le t}h^{(i,s)}/d$}\label{fig:quantiles-lowrank-gaussian-sqrt:e}
\end{subfigure}\hfill
\begin{subfigure}[t]{1.75in}\centering\vspace{0pt}
\includegraphics{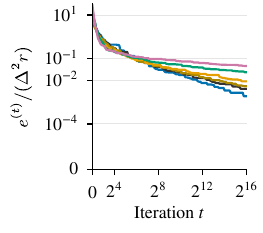}
\caption{$\max_{1\le i\le960}\min_{0\le s\le t}\allowbreak e^{(i,s)}/(\Delta^2r)$}\label{fig:quantiles-lowrank-gaussian-sqrt:error-full:maximum}
\end{subfigure}\hfill
\begin{subfigure}[t]{1.75in}\centering\vspace{0pt}
\includegraphics{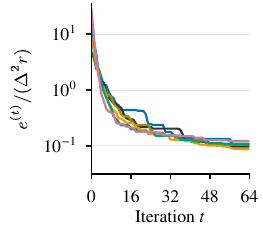}
\caption{$\max_{1\le i\le960}\min_{0\le s\le t}\allowbreak e^{(i,s)}/(\Delta^2r)$, $0\le t\le64$}\label{fig:quantiles-lowrank-gaussian-sqrt:f}
\end{subfigure}
\par\vspace{3pt}
\includegraphics{assets/additional_quadratic_revision_assets_dimensions.pdf}\par
\caption[Rank-deficient Gaussian least squares, $r=\lfloor\sqrt d\rfloor$]{\input{tex/additional_quadratic_fig13_caption.tex}}
\label{fig:quantiles-lowrank-gaussian-sqrt}
\end{minipage}
\end{figure}

%% file: tex/additional_quadratic_fig14.tex
\begin{figure}[p]
\centering
\begin{minipage}{5.5in}
\centering
\makebox[\linewidth][c]{\begin{minipage}{1.75in}\centering Hamming distance\end{minipage}\hfill\begin{minipage}{1.75in}\centering Optimization error\end{minipage}\hfill\begin{minipage}{1.75in}\centering Optimization error\end{minipage}}\par\vspace{2pt}
\begin{subfigure}[t]{1.75in}\centering\vspace{0pt}
\includegraphics{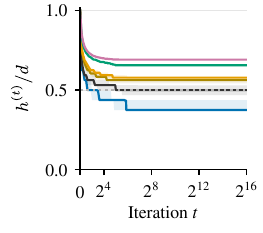}
\caption{5th percentile of $\{\min_{0\le s\le t}h^{(i,s)}/d\}_{i=1}^{960}$}\label{fig:quantiles-lowrank-gaussian-quarter:a}
\end{subfigure}\hfill
\begin{subfigure}[t]{1.75in}\centering\vspace{0pt}
\includegraphics{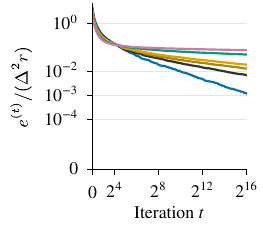}
\caption{95th percentile of $\{\min_{0\le s\le t}e^{(i,s)}/(\Delta^2r)\}_{i=1}^{960}$}\label{fig:quantiles-lowrank-gaussian-quarter:error-full:q95}
\end{subfigure}\hfill
\begin{subfigure}[t]{1.75in}\centering\vspace{0pt}
\includegraphics{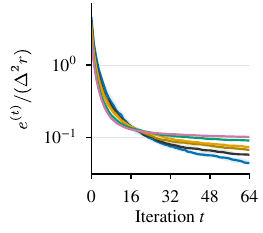}
\caption{95th percentile of $\{\min_{0\le s\le t}e^{(i,s)}/(\Delta^2r)\}_{i=1}^{960}$, $0\le t\le64$}\label{fig:quantiles-lowrank-gaussian-quarter:b}
\end{subfigure}
\par\vspace{3pt}
\begin{subfigure}[t]{1.75in}\centering\vspace{0pt}
\includegraphics{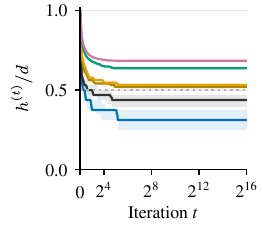}
\caption{1st percentile of $\{\min_{0\le s\le t}h^{(i,s)}/d\}_{i=1}^{960}$}\label{fig:quantiles-lowrank-gaussian-quarter:c}
\end{subfigure}\hfill
\begin{subfigure}[t]{1.75in}\centering\vspace{0pt}
\includegraphics{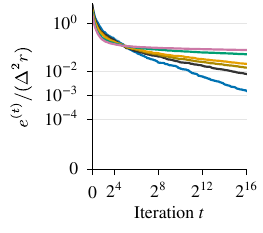}
\caption{99th percentile of $\{\min_{0\le s\le t}e^{(i,s)}/(\Delta^2r)\}_{i=1}^{960}$}\label{fig:quantiles-lowrank-gaussian-quarter:error-full:q99}
\end{subfigure}\hfill
\begin{subfigure}[t]{1.75in}\centering\vspace{0pt}
\includegraphics{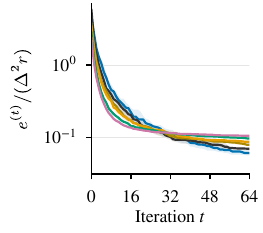}
\caption{99th percentile of $\{\min_{0\le s\le t}e^{(i,s)}/(\Delta^2r)\}_{i=1}^{960}$, $0\le t\le64$}\label{fig:quantiles-lowrank-gaussian-quarter:d}
\end{subfigure}
\par\vspace{3pt}
\begin{subfigure}[t]{1.75in}\centering\vspace{0pt}
\includegraphics{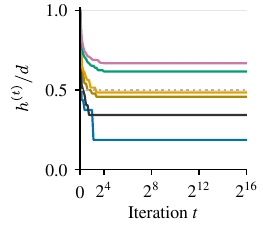}
\caption{$\min_{1\le i\le960}\min_{0\le s\le t}h^{(i,s)}/d$}\label{fig:quantiles-lowrank-gaussian-quarter:e}
\end{subfigure}\hfill
\begin{subfigure}[t]{1.75in}\centering\vspace{0pt}
\includegraphics{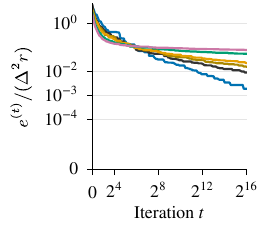}
\caption{$\max_{1\le i\le960}\min_{0\le s\le t}\allowbreak e^{(i,s)}/(\Delta^2r)$}\label{fig:quantiles-lowrank-gaussian-quarter:error-full:maximum}
\end{subfigure}\hfill
\begin{subfigure}[t]{1.75in}\centering\vspace{0pt}
\includegraphics{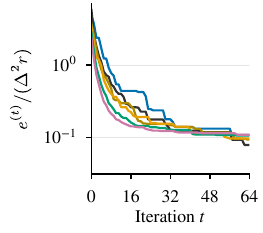}
\caption{$\max_{1\le i\le960}\min_{0\le s\le t}\allowbreak e^{(i,s)}/(\Delta^2r)$, $0\le t\le64$}\label{fig:quantiles-lowrank-gaussian-quarter:f}
\end{subfigure}
\par\vspace{3pt}
\includegraphics{assets/additional_quadratic_revision_assets_dimensions.pdf}\par
\caption[Rank-deficient Gaussian least squares, $r=\lfloor d/4\rfloor$]{\input{tex/additional_quadratic_fig14_caption.tex}}
\label{fig:quantiles-lowrank-gaussian-quarter}
\end{minipage}
\end{figure}

%% file: tex/minimizer_location.tex
\begin{figure}[p]
\centering
\begin{minipage}{5.5in}
\centering
\makebox[\linewidth][c]{%
\begin{minipage}{1.75in}\centering $\varepsilon=0$\end{minipage}\hfill\begin{minipage}{1.75in}\centering $\varepsilon=1/(8d)$\end{minipage}\hfill\begin{minipage}{1.75in}\centering $\varepsilon=1/4$\end{minipage}}\par\vspace{3pt}
\begin{subfigure}[t]{1.75in}\centering\vspace{0pt}
\includegraphics[width=\linewidth]{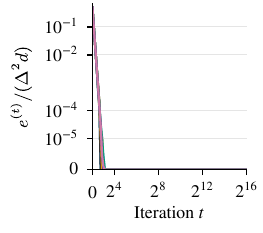}
\caption{$\varepsilon=0$: mean of $e^{(i,t)}/(\Delta^2d)$}\label{fig:qexp-offgrid-location:a}
\end{subfigure}
\hfill
\begin{subfigure}[t]{1.75in}\centering\vspace{0pt}
\includegraphics[width=\linewidth]{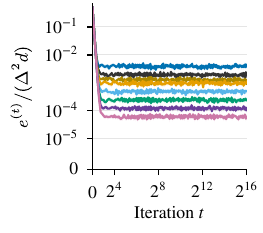}
\caption{$\varepsilon=1/(8d)$: mean of $e^{(i,t)}/(\Delta^2d)$}\label{fig:qexp-offgrid-location:b}
\end{subfigure}
\hfill
\begin{subfigure}[t]{1.75in}\centering\vspace{0pt}
\includegraphics[width=\linewidth]{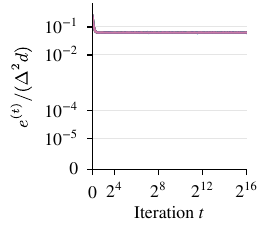}
\caption{$\varepsilon=1/4$: mean of $e^{(i,t)}/(\Delta^2d)$}\label{fig:qexp-offgrid-location:c}
\end{subfigure}
\par\vspace{3pt}
\begin{subfigure}[t]{1.75in}\centering\vspace{0pt}
\includegraphics[width=\linewidth]{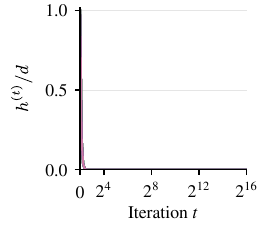}
\caption{$\varepsilon=0$: mean of $h^{(i,t)}/d$}\label{fig:qexp-offgrid-location:h:zero}
\end{subfigure}
\hfill
\begin{subfigure}[t]{1.75in}\centering\vspace{0pt}
\includegraphics[width=\linewidth]{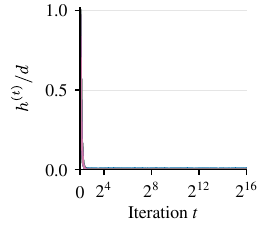}
\caption{$\varepsilon=1/(8d)$: mean of $h^{(i,t)}/d$}\label{fig:qexp-offgrid-location:h:tiny}
\end{subfigure}
\hfill
\begin{subfigure}[t]{1.75in}\centering\vspace{0pt}
\includegraphics[width=\linewidth]{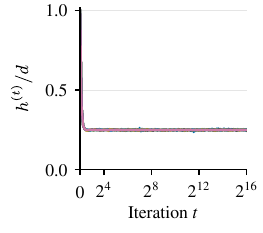}
\caption{$\varepsilon=1/4$: mean of $h^{(i,t)}/d$}\label{fig:qexp-offgrid-location:h:quarter}
\end{subfigure}
\par\vspace{3pt}
\begin{subfigure}[t]{1.75in}\centering\vspace{0pt}
\includegraphics[width=\linewidth]{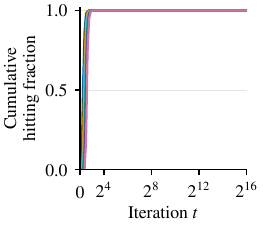}
\caption{$\varepsilon=0$: $|\{i:\tau^{(i)}\le t\}|/960$}\label{fig:qexp-offgrid-location:hitcdf:zero}
\end{subfigure}
\hfill
\begin{subfigure}[t]{1.75in}\centering\vspace{0pt}
\includegraphics[width=\linewidth]{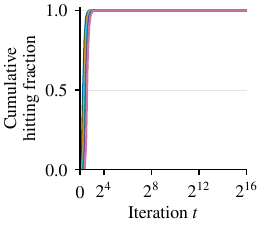}
\caption{$\varepsilon=1/(8d)$: $|\{i:\tau^{(i)}\le t\}|/960$}\label{fig:qexp-offgrid-location:hitcdf:tiny}
\end{subfigure}
\hfill
\begin{subfigure}[t]{1.75in}\centering\vspace{0pt}
\includegraphics[width=\linewidth]{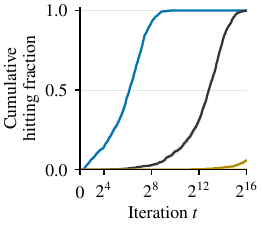}
\caption{$\varepsilon=1/4$: $|\{i:\tau^{(i)}\le t\}|/960$}\label{fig:qexp-offgrid-location:e}
\end{subfigure}
\par\vspace{3pt}
\includegraphics[width=\linewidth]{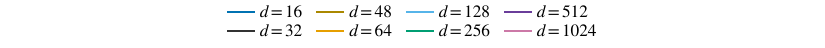}\par
\caption[Sensitivity to minimizer location]{\input{tex/minimizer_location_caption_caption.tex}}
\label{fig:qexp-offgrid-location}
\label{fig:exp-identity-translation-hamming}
\end{minipage}
\end{figure}

%% file: tex/additional_quadratic_fig16.tex
\begin{figure}[p]
\centering
\begin{minipage}{5.5in}
\centering
\begin{subfigure}[t]{2.67in}\centering\vspace{0pt}
\includegraphics[width=\linewidth]{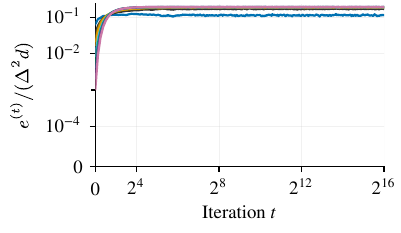}
\caption{Haar: mean of $e^{(i,t)}/(\Delta^2d)$}\label{fig:qexp-offgrid-rotation:a}
\end{subfigure}
\hfill
\begin{subfigure}[t]{2.67in}\centering\vspace{0pt}
\includegraphics[width=\linewidth]{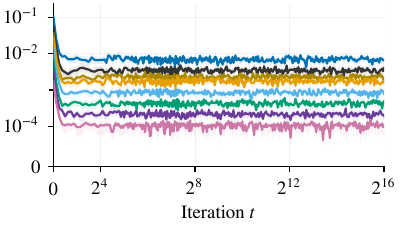}
\caption{Diagonal: mean of $e^{(i,t)}/(\Delta^2d)$}\label{fig:qexp-offgrid-rotation:b}
\end{subfigure}
\par\vspace{3pt}
\begin{subfigure}[t]{2.67in}\centering\vspace{0pt}
\includegraphics[width=\linewidth]{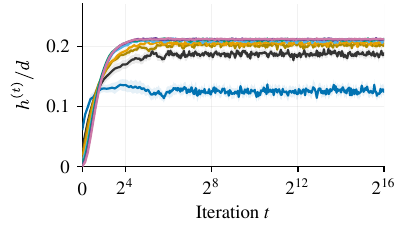}
\caption{Haar: mean of $h^{(i,t)}/d$}\label{fig:qexp-offgrid-rotation:c}
\end{subfigure}
\hfill
\begin{subfigure}[t]{2.67in}\centering\vspace{0pt}
\includegraphics[width=\linewidth]{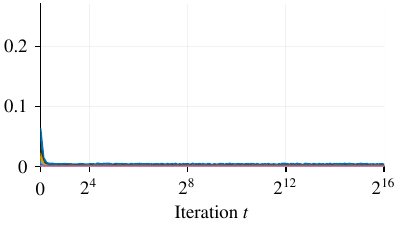}
\caption{Diagonal: mean of $h^{(i,t)}/d$}\label{fig:qexp-offgrid-rotation:d}
\end{subfigure}
\par\vspace{3pt}
\begin{subfigure}[t]{2.67in}\centering\vspace{0pt}
\includegraphics[width=\linewidth]{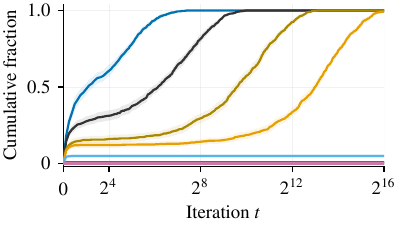}
\caption{Haar: $|\{i:\tau^{(i)}\le t\}|/960$}\label{fig:qexp-offgrid-rotation:e}
\end{subfigure}
\hfill
\begin{subfigure}[t]{2.67in}\centering\vspace{0pt}
\includegraphics[width=\linewidth]{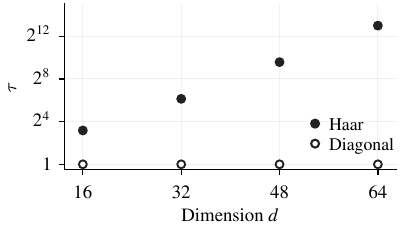}
\caption{Haar and diagonal: median of $\{\tau^{(i)}\}_{i=1}^{960}$}\label{fig:qexp-offgrid-rotation:f}
\end{subfigure}
\par\vspace{3pt}
\includegraphics[width=\linewidth]{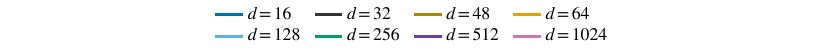}\par
\caption[Off-grid eigenbasis dependence]{\input{tex/additional_quadratic_fig16_caption.tex}}
\label{fig:exp-additional-offgrid-dynamics}
\end{minipage}
\end{figure}

%% file: tex/additional_quadratic_location.tex
\input{tex/additional_quadratic_fig17.tex}

\input{tex/additional_quadratic_fig18.tex}
\input{tex/additional_original_location.tex}

\input{tex/additional_quadratic_fig20.tex}

\input{tex/additional_quadratic_fig21.tex}

\input{tex/additional_quadratic_fig22.tex}

%% file: tex/additional_quadratic_fig17.tex
\begin{figure}[p]
\centering
\begin{minipage}{5.5in}
\centering
\begin{subfigure}[t]{2.67in}\centering\vspace{0pt}
\includegraphics{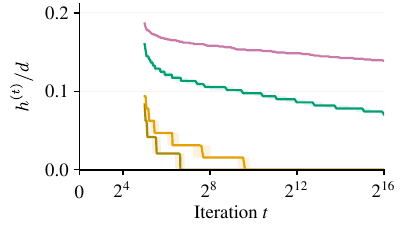}
\caption{5th percentile of $\{\min_{32\le s\le t}h^{(i,s)}/d\}_{i=1}^{960}$}\label{fig:quantiles-offgrid-main:a}
\end{subfigure}\hfill
\begin{subfigure}[t]{2.67in}\centering\vspace{0pt}
\includegraphics{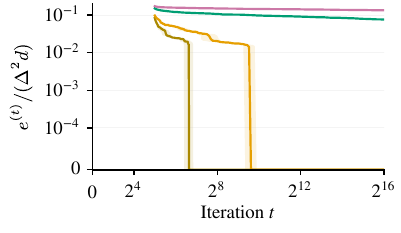}
\caption{5th percentile of $\{\min_{32\le s\le t}e^{(i,s)}/(\Delta^2d)\}_{i=1}^{960}$}\label{fig:quantiles-offgrid-main:b}
\end{subfigure}
\par\vspace{3pt}
\begin{subfigure}[t]{2.67in}\centering\vspace{0pt}
\includegraphics{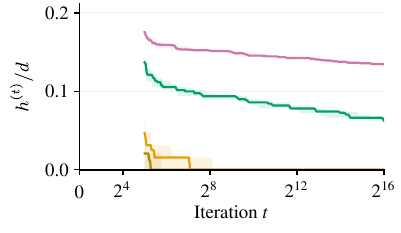}
\caption{1st percentile of $\{\min_{32\le s\le t}h^{(i,s)}/d\}_{i=1}^{960}$}\label{fig:quantiles-offgrid-main:c}
\end{subfigure}\hfill
\begin{subfigure}[t]{2.67in}\centering\vspace{0pt}
\includegraphics{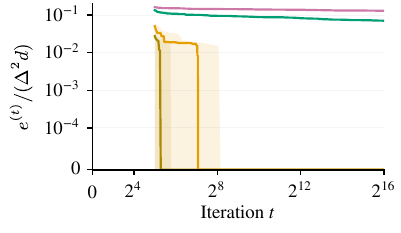}
\caption{1st percentile of $\{\min_{32\le s\le t}e^{(i,s)}/(\Delta^2d)\}_{i=1}^{960}$}\label{fig:quantiles-offgrid-main:d}
\end{subfigure}
\par\vspace{3pt}
\begin{subfigure}[t]{2.67in}\centering\vspace{0pt}
\includegraphics{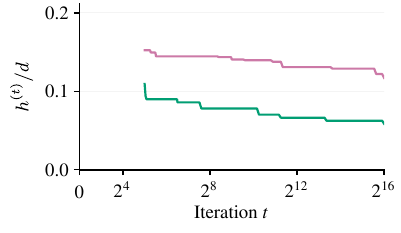}
\caption{$\min_{1\le i\le960}\min_{32\le s\le t}h^{(i,s)}/d$}\label{fig:quantiles-offgrid-main:e}
\end{subfigure}\hfill
\begin{subfigure}[t]{2.67in}\centering\vspace{0pt}
\includegraphics{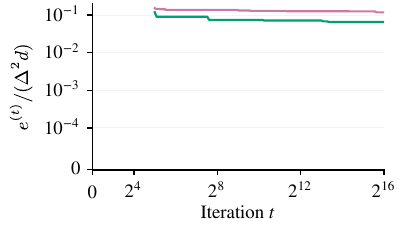}
\caption{$\min_{1\le i\le960}\min_{32\le s\le t}e^{(i,s)}/(\Delta^2d)$}\label{fig:quantiles-offgrid-main:f}
\end{subfigure}
\par\vspace{3pt}
\includegraphics{assets/additional_quadratic_fullrank_dimensions_legend.pdf}\par
\caption[Off-grid quadratic with a Haar eigenbasis]{\input{tex/additional_quadratic_fig17_caption.tex}}
\label{fig:quantiles-offgrid-main}
\end{minipage}
\end{figure}

%% file: tex/additional_quadratic_fig18.tex
\begin{figure}[p]
\centering
\begin{minipage}{5.5in}
\centering
\begin{subfigure}[t]{2.67in}\centering\vspace{0pt}
\includegraphics{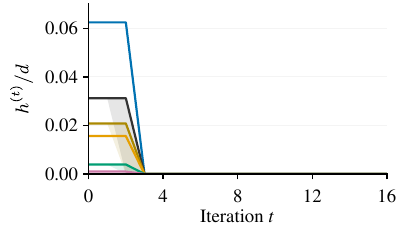}
\caption{95th percentile of $\{\min_{0\le s\le t}h^{(i,s)}/d\}_{i=1}^{960}$}\label{fig:quantiles-offgrid-reference:a}
\end{subfigure}\hfill
\begin{subfigure}[t]{2.67in}\centering\vspace{0pt}
\includegraphics{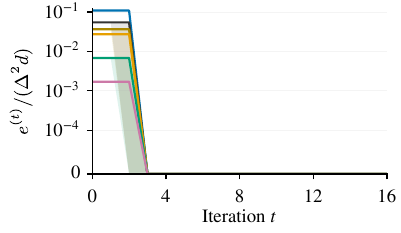}
\caption{95th percentile of $\{\min_{0\le s\le t}e^{(i,s)}/(\Delta^2d)\}_{i=1}^{960}$}\label{fig:quantiles-offgrid-reference:b}
\end{subfigure}
\par\vspace{3pt}
\begin{subfigure}[t]{2.67in}\centering\vspace{0pt}
\includegraphics{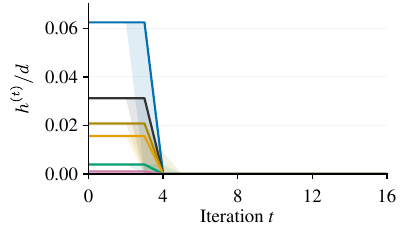}
\caption{99th percentile of $\{\min_{0\le s\le t}h^{(i,s)}/d\}_{i=1}^{960}$}\label{fig:quantiles-offgrid-reference:c}
\end{subfigure}\hfill
\begin{subfigure}[t]{2.67in}\centering\vspace{0pt}
\includegraphics{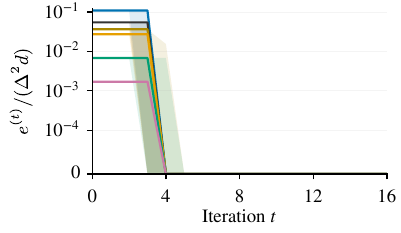}
\caption{99th percentile of $\{\min_{0\le s\le t}e^{(i,s)}/(\Delta^2d)\}_{i=1}^{960}$}\label{fig:quantiles-offgrid-reference:d}
\end{subfigure}
\par\vspace{3pt}
\begin{subfigure}[t]{2.67in}\centering\vspace{0pt}
\includegraphics{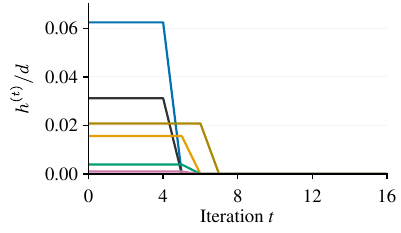}
\caption{$\max_{1\le i\le960}\min_{0\le s\le t}h^{(i,s)}/d$}\label{fig:quantiles-offgrid-reference:e}
\end{subfigure}\hfill
\begin{subfigure}[t]{2.67in}\centering\vspace{0pt}
\includegraphics{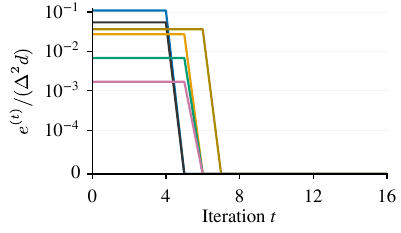}
\caption{$\max_{1\le i\le960}\min_{0\le s\le t}e^{(i,s)}/(\Delta^2d)$}\label{fig:quantiles-offgrid-reference:f}
\end{subfigure}
\par\vspace{3pt}
\includegraphics{assets/additional_quadratic_fullrank_dimensions_legend.pdf}\par
\caption[Off-grid quadratic with an axis-aligned eigenbasis]{\input{tex/additional_quadratic_fig18_caption.tex}}
\label{fig:quantiles-offgrid-reference}
\end{minipage}
\end{figure}

%% file: tex/additional_original_location.tex
\begin{figure}[p]
\centering
\begin{subfigure}[t]{1.75in}
\centering
\includegraphics{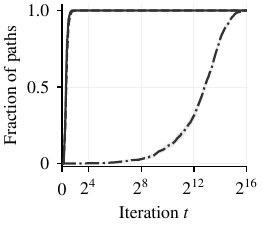}
\caption{$|\{i:\tau^{(i)}\le t\}|/960$}\label{fig:exp-original-location-occupancy:cumulative}
\end{subfigure}
\hspace{0.25in}
\begin{subfigure}[t]{1.75in}
\centering
\includegraphics{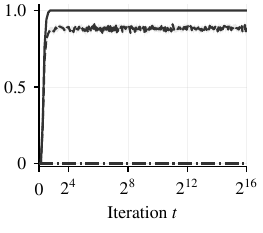}
\caption{$|\{i:\bfw^{(i,t)}=\bfzero\}|/960$}\label{fig:exp-original-location-occupancy:current}
\end{subfigure}
\par\vspace{4pt}
\includegraphics{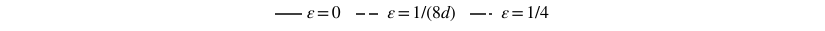}\par
\caption[Cumulative hitting and current occupancy]{$\bfA=\bfI_d$ with $d=32$, $\bfws=\varepsilon\Delta\bfone$ for $\varepsilon=0$, $1/(8d)$, and $1/4$, $\wt0=\Delta\bfone$, and $\eta=0.8$. (a) shows the fraction of the trajectories that have visited $\bfzero$ by $t$, and (b) shows the fraction of the trajectories at $\bfzero$ at $t$, which differ since $\bfzero$ is not absorbing for $\varepsilon>0$. In (b), the curve for $\varepsilon=1/4$ lies on the horizontal axis. Shading shows pointwise $95\%$ confidence intervals.}
\label{fig:exp-original-location-occupancy}
\end{figure}

%% file: tex/additional_quadratic_fig20.tex
\begin{figure}[p]
\centering
\begin{minipage}{5.5in}
\centering
\begin{subfigure}[t]{2.67in}\centering\vspace{0pt}
\includegraphics{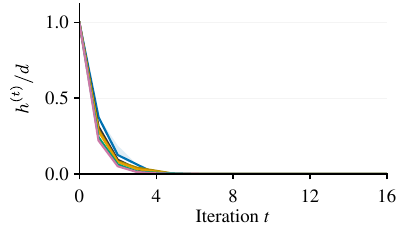}
\caption{95th percentile of $\{\min_{0\le s\le t}h^{(i,s)}/d\}_{i=1}^{960}$}\label{fig:quantiles-identity-zero:a}
\end{subfigure}\hfill
\begin{subfigure}[t]{2.67in}\centering\vspace{0pt}
\includegraphics{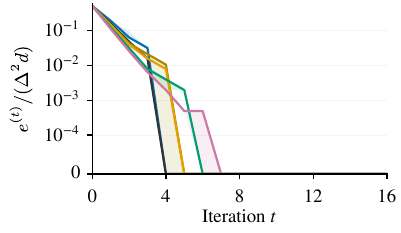}
\caption{95th percentile of $\{\min_{0\le s\le t}e^{(i,s)}/(\Delta^2d)\}_{i=1}^{960}$}\label{fig:quantiles-identity-zero:b}
\end{subfigure}
\par\vspace{3pt}
\begin{subfigure}[t]{2.67in}\centering\vspace{0pt}
\includegraphics{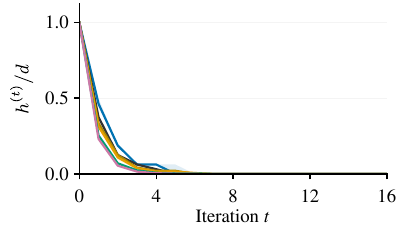}
\caption{99th percentile of $\{\min_{0\le s\le t}h^{(i,s)}/d\}_{i=1}^{960}$}\label{fig:quantiles-identity-zero:c}
\end{subfigure}\hfill
\begin{subfigure}[t]{2.67in}\centering\vspace{0pt}
\includegraphics{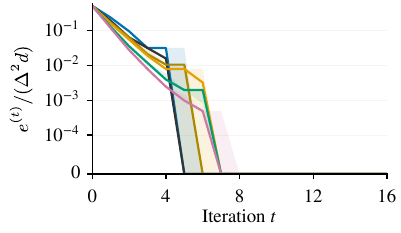}
\caption{99th percentile of $\{\min_{0\le s\le t}e^{(i,s)}/(\Delta^2d)\}_{i=1}^{960}$}\label{fig:quantiles-identity-zero:d}
\end{subfigure}
\par\vspace{3pt}
\begin{subfigure}[t]{2.67in}\centering\vspace{0pt}
\includegraphics{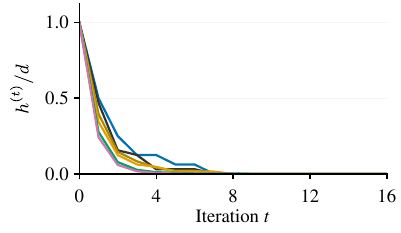}
\caption{$\max_{1\le i\le960}\min_{0\le s\le t}h^{(i,s)}/d$}\label{fig:quantiles-identity-zero:e}
\end{subfigure}\hfill
\begin{subfigure}[t]{2.67in}\centering\vspace{0pt}
\includegraphics{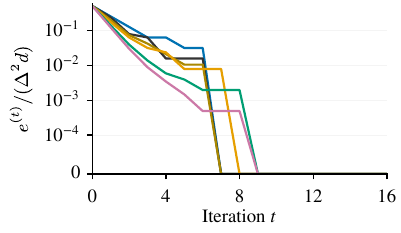}
\caption{$\max_{1\le i\le960}\min_{0\le s\le t}e^{(i,s)}/(\Delta^2d)$}\label{fig:quantiles-identity-zero:f}
\end{subfigure}
\par\vspace{3pt}
\includegraphics{assets/additional_quadratic_fullrank_dimensions_legend.pdf}\par
\caption[Identity quadratic with $\varepsilon=0$]{\input{tex/additional_quadratic_fig20_caption.tex}}
\label{fig:quantiles-identity-zero}
\end{minipage}
\end{figure}

%% file: tex/additional_quadratic_fig21.tex
\begin{figure}[p]
\centering
\begin{minipage}{5.5in}
\centering
\begin{subfigure}[t]{2.67in}\centering\vspace{0pt}
\includegraphics{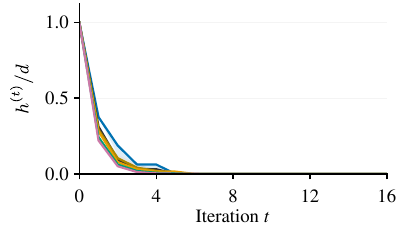}
\caption{95th percentile of $\{\min_{0\le s\le t}h^{(i,s)}/d\}_{i=1}^{960}$}\label{fig:quantiles-identity-tiny:a}
\end{subfigure}\hfill
\begin{subfigure}[t]{2.67in}\centering\vspace{0pt}
\includegraphics{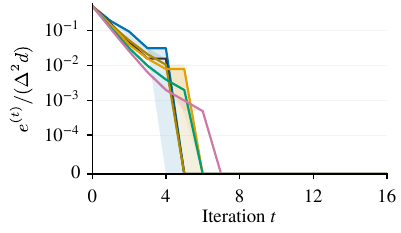}
\caption{95th percentile of $\{\min_{0\le s\le t}e^{(i,s)}/(\Delta^2d)\}_{i=1}^{960}$}\label{fig:quantiles-identity-tiny:b}
\end{subfigure}
\par\vspace{3pt}
\begin{subfigure}[t]{2.67in}\centering\vspace{0pt}
\includegraphics{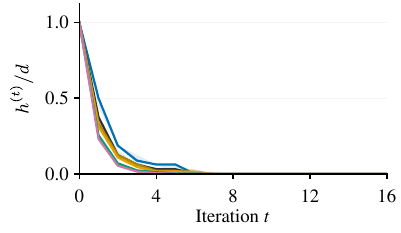}
\caption{99th percentile of $\{\min_{0\le s\le t}h^{(i,s)}/d\}_{i=1}^{960}$}\label{fig:quantiles-identity-tiny:c}
\end{subfigure}\hfill
\begin{subfigure}[t]{2.67in}\centering\vspace{0pt}
\includegraphics{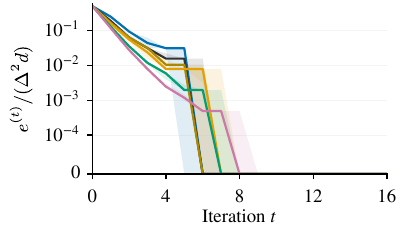}
\caption{99th percentile of $\{\min_{0\le s\le t}e^{(i,s)}/(\Delta^2d)\}_{i=1}^{960}$}\label{fig:quantiles-identity-tiny:d}
\end{subfigure}
\par\vspace{3pt}
\begin{subfigure}[t]{2.67in}\centering\vspace{0pt}
\includegraphics{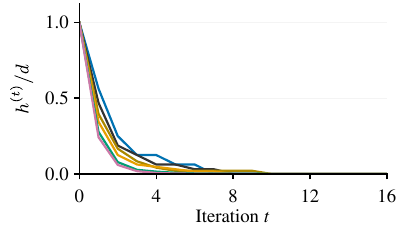}
\caption{$\max_{1\le i\le960}\min_{0\le s\le t}h^{(i,s)}/d$}\label{fig:quantiles-identity-tiny:e}
\end{subfigure}\hfill
\begin{subfigure}[t]{2.67in}\centering\vspace{0pt}
\includegraphics{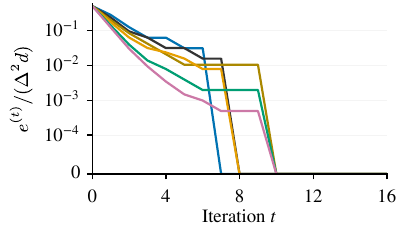}
\caption{$\max_{1\le i\le960}\min_{0\le s\le t}e^{(i,s)}/(\Delta^2d)$}\label{fig:quantiles-identity-tiny:f}
\end{subfigure}
\par\vspace{3pt}
\includegraphics{assets/additional_quadratic_fullrank_dimensions_legend.pdf}\par
\caption[Identity quadratic with $\varepsilon=1/(8d)$]{\input{tex/additional_quadratic_fig21_caption.tex}}
\label{fig:quantiles-identity-tiny}
\end{minipage}
\end{figure}

%% file: tex/additional_quadratic_fig22.tex
\begin{figure}[p]
\centering
\begin{minipage}{5.5in}
\centering
\begin{subfigure}[t]{2.67in}\centering\vspace{0pt}
\includegraphics{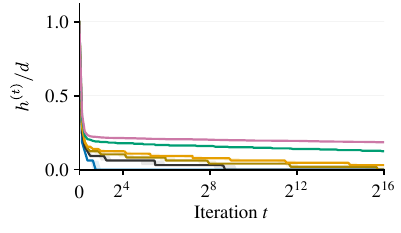}
\caption{5th percentile of $\{\min_{0\le s\le t}h^{(i,s)}/d\}_{i=1}^{960}$}\label{fig:quantiles-identity-quarter:a}
\end{subfigure}\hfill
\begin{subfigure}[t]{2.67in}\centering\vspace{0pt}
\includegraphics{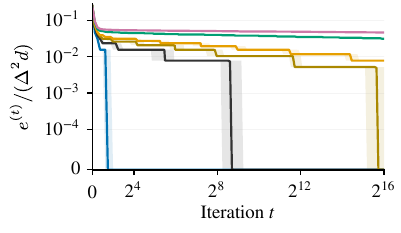}
\caption{5th percentile of $\{\min_{0\le s\le t}e^{(i,s)}/(\Delta^2d)\}_{i=1}^{960}$}\label{fig:quantiles-identity-quarter:b}
\end{subfigure}
\par\vspace{3pt}
\begin{subfigure}[t]{2.67in}\centering\vspace{0pt}
\includegraphics{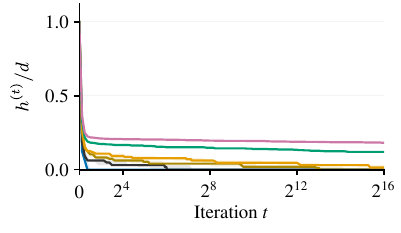}
\caption{1st percentile of $\{\min_{0\le s\le t}h^{(i,s)}/d\}_{i=1}^{960}$}\label{fig:quantiles-identity-quarter:c}
\end{subfigure}\hfill
\begin{subfigure}[t]{2.67in}\centering\vspace{0pt}
\includegraphics{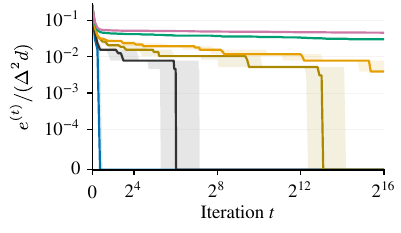}
\caption{1st percentile of $\{\min_{0\le s\le t}e^{(i,s)}/(\Delta^2d)\}_{i=1}^{960}$}\label{fig:quantiles-identity-quarter:d}
\end{subfigure}
\par\vspace{3pt}
\begin{subfigure}[t]{2.67in}\centering\vspace{0pt}
\includegraphics{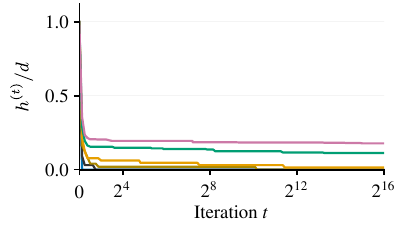}
\caption{$\min_{1\le i\le960}\min_{0\le s\le t}h^{(i,s)}/d$}\label{fig:quantiles-identity-quarter:e}
\end{subfigure}\hfill
\begin{subfigure}[t]{2.67in}\centering\vspace{0pt}
\includegraphics{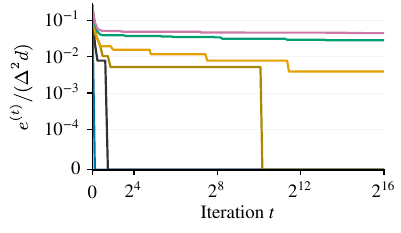}
\caption{$\min_{1\le i\le960}\min_{0\le s\le t}e^{(i,s)}/(\Delta^2d)$}\label{fig:quantiles-identity-quarter:f}
\end{subfigure}
\par\vspace{3pt}
\includegraphics{assets/additional_quadratic_fullrank_dimensions_legend.pdf}\par
\caption[Identity quadratic with $\varepsilon=1/4$]{\input{tex/additional_quadratic_fig22_caption.tex}}
\label{fig:quantiles-identity-quarter}
\end{minipage}
\end{figure}

%% file: tex/additional_quadratic_precision.tex
\input{tex/additional_quadratic_fig23.tex}

\input{tex/additional_quadratic_fig24.tex}

%% file: tex/additional_quadratic_fig23.tex
\begin{figure}[p]
\centering
\begin{minipage}{5.5in}
\centering
\begin{subfigure}[t]{1.75in}\centering\vspace{0pt}
\includegraphics{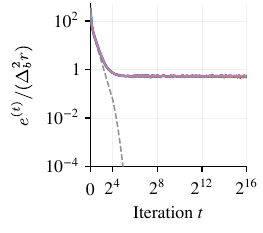}
\caption{$r=4$: mean of $e^{(i,t)}/(\Delta_b^2r)$}\label{fig:qexp-precision-quadratic:a}
\end{subfigure}\hfill
\begin{subfigure}[t]{1.75in}\centering\vspace{0pt}
\includegraphics{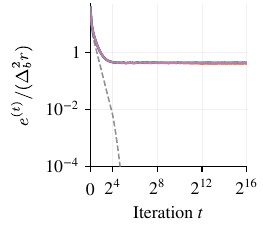}
\caption{$r=32$: mean of $e^{(i,t)}/(\Delta_b^2r)$}\label{fig:qexp-precision-quadratic:c}
\end{subfigure}\hfill
\begin{subfigure}[t]{1.75in}\centering\vspace{0pt}
\includegraphics{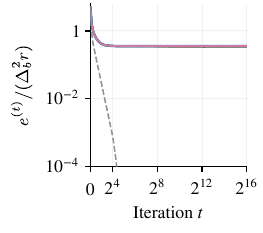}
\caption{$r=256$: mean of $e^{(i,t)}/(\Delta_b^2r)$}\label{fig:qexp-precision-quadratic:e}
\end{subfigure}
\par\vspace{3pt}
\begin{subfigure}[t]{1.75in}\centering\vspace{0pt}
\includegraphics{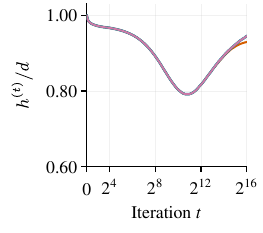}
\caption{$r=4$: mean of $h^{(i,t)}/d$}\label{fig:qexp-precision-quadratic:b}
\end{subfigure}\hfill
\begin{subfigure}[t]{1.75in}\centering\vspace{0pt}
\includegraphics{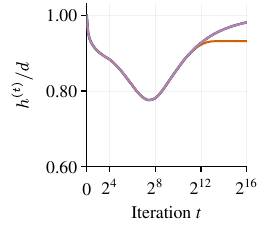}
\caption{$r=32$: mean of $h^{(i,t)}/d$}\label{fig:qexp-precision-quadratic:d}
\end{subfigure}\hfill
\begin{subfigure}[t]{1.75in}\centering\vspace{0pt}
\includegraphics{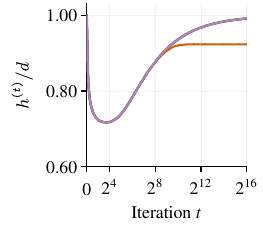}
\caption{$r=256$: mean of $h^{(i,t)}/d$}\label{fig:qexp-precision-quadratic:f}
\end{subfigure}
\par\vspace{3pt}
\includegraphics{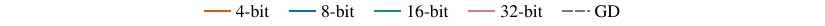}\par
\caption[Precision effects for rank-deficient Hessians with Haar-random eigenbases]{\input{tex/additional_quadratic_fig23_caption.tex}}
\label{fig:qexp-precision-quadratic}
\end{minipage}
\end{figure}

%% file: tex/additional_quadratic_fig24.tex
\begin{figure}[p]
\centering
\begin{minipage}{5.5in}
\centering
\begin{subfigure}[t]{1.75in}\centering\vspace{0pt}
\includegraphics{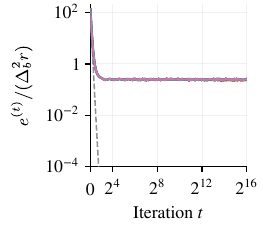}
\caption{$n=4$: mean of $e^{(i,t)}/(\Delta_b^2r)$}\label{fig:qexp-precision-gaussian:a}
\end{subfigure}\hfill
\begin{subfigure}[t]{1.75in}\centering\vspace{0pt}
\includegraphics{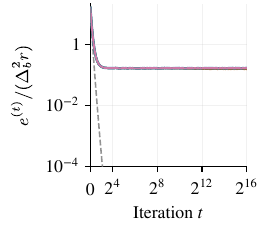}
\caption{$n=32$: mean of $e^{(i,t)}/(\Delta_b^2r)$}\label{fig:qexp-precision-gaussian:c}
\end{subfigure}\hfill
\begin{subfigure}[t]{1.75in}\centering\vspace{0pt}
\includegraphics{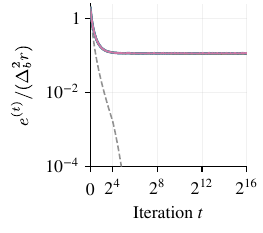}
\caption{$n=256$: mean of $e^{(i,t)}/(\Delta_b^2r)$}\label{fig:qexp-precision-gaussian:e}
\end{subfigure}
\par\vspace{3pt}
\begin{subfigure}[t]{1.75in}\centering\vspace{0pt}
\includegraphics{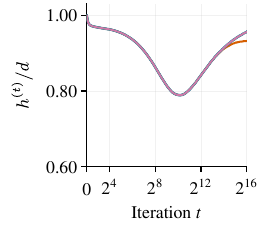}
\caption{$n=4$: mean of $h^{(i,t)}/d$}\label{fig:qexp-precision-gaussian:b}
\end{subfigure}\hfill
\begin{subfigure}[t]{1.75in}\centering\vspace{0pt}
\includegraphics{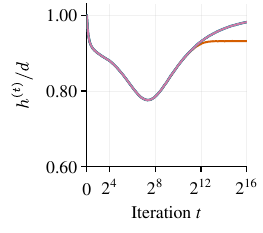}
\caption{$n=32$: mean of $h^{(i,t)}/d$}\label{fig:qexp-precision-gaussian:d}
\end{subfigure}\hfill
\begin{subfigure}[t]{1.75in}\centering\vspace{0pt}
\includegraphics{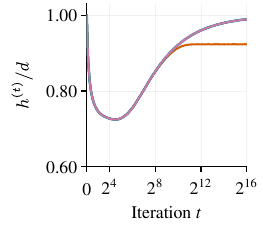}
\caption{$n=256$: mean of $h^{(i,t)}/d$}\label{fig:qexp-precision-gaussian:f}
\end{subfigure}
\par\vspace{3pt}
\includegraphics{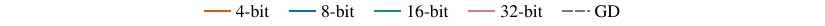}\par
\caption[Precision effects for rank-deficient Gaussian least squares]{\input{tex/additional_quadratic_fig24_caption.tex}}
\label{fig:qexp-precision-gaussian}
\end{minipage}
\end{figure}

%% file: tex/clipping_diagnostics_clipping.tex
\begin{figure}[p]
\centering
\begin{minipage}{5.5in}
\centering
\definecolor{SRGDClipPrescribed}{HTML}{0072B2}
\definecolor{SRGDClipGaussian}{HTML}{D55E00}
\pgfplotsset{
  SRGDclipaxis/.style={
    width=5.4in,height=1.85in,
    font=\fontsize{10}{12}\selectfont,
    label style={font=\fontsize{10}{12}\selectfont},
    tick label style={font=\fontsize{10}{12}\selectfont},
    xmin=0.6,xmax=10.4,xtick={1,2,3,4,5,6,7,8,9,10},
    axis lines=left,axis line style={black!65},
    tick align=outside,major tick length=2.5pt,
    ymajorgrids=true,grid style={black!12},
    scaled y ticks=false,
    ylabel={Clipped (\%)},
    clip=false,
    legend style={draw=none,fill=none,font=\fontsize{10}{12}\selectfont,
      at={(0.5,1.08)},anchor=south,legend columns=2,
      /tikz/every even column/.append style={column sep=12pt}},
  },
  SRGDclipprescribed/.style={color=SRGDClipPrescribed,line width=0.9pt,
    mark=*,mark size=2.2pt,mark options={solid}},
  SRGDclipgaussian/.style={color=SRGDClipGaussian,line width=0.9pt,dashed,
    mark=triangle,mark size=3.1pt,mark options={solid,fill=none}},
}
\begin{subfigure}[t]{5.5in}\centering
\begin{tikzpicture}
\begin{axis}[SRGDclipaxis,ymin=0,ymax=7,ytick={0,2,4,6},xticklabels=\empty]
\addplot[SRGDclipprescribed] coordinates {(1,4.90) (2,6.07) (3,5.69) (4,4.86) (5,5.95) (6,6.08) (7,4.85) (8,4.38) (9,6.20) (10,4.85)};
\addlegendentry{Haar rotation}
\addplot[SRGDclipgaussian] coordinates {(1,4.95) (2,6.07) (3,5.70) (4,4.92) (5,6.13) (6,6.08) (7,4.92) (8,5.17) (9,6.21) (10,4.92)};
\addlegendentry{Gaussian ($n=r$)}
\end{axis}
\end{tikzpicture}
\caption{4-bit: coordinate proposals}\label{fig:exp-clipping-diagnostics:a}
\end{subfigure}\par\vspace{3pt}
\begin{subfigure}[t]{5.5in}\centering
\begin{tikzpicture}
\begin{axis}[SRGDclipaxis,ymin=-3,ymax=104,ytick={0,25,50,75,100},xticklabels=\empty]
\addplot[SRGDclipprescribed] coordinates {(1,24.58) (2,1.15) (3,21.15) (4,70.83) (5,0) (6,2.60) (7,99.58) (8,0) (9,0) (10,100)};
\addplot[SRGDclipgaussian] coordinates {(1,15.10) (2,2.50) (3,9.58) (4,28.12) (5,0) (6,2.08) (7,61.15) (8,0) (9,0) (10,96.46)};
\end{axis}
\end{tikzpicture}
\caption{8-bit: paths with any clipping}\label{fig:exp-clipping-diagnostics:b}
\end{subfigure}\par\vspace{3pt}
\begin{subfigure}[t]{5.5in}\centering
\begin{tikzpicture}
\begin{axis}[SRGDclipaxis,ymin=-0.0005,ymax=0.014,ytick={0,0.004,0.008,0.012},yticklabels={$0$,$0.004$,$0.008$,$0.012$},xticklabels={{\shortstack{$16$\\$4$}},{\shortstack{$64$\\$4$}},{\shortstack{$64$\\$8$}},{\shortstack{$64$\\$16$}},{\shortstack{$256$\\$4$}},{\shortstack{$256$\\$16$}},{\shortstack{$256$\\$64$}},{\shortstack{$1024$\\$4$}},{\shortstack{$1024$\\$32$}},{\shortstack{$1024$\\$256$}}},xlabel={Dimension $d$ (top) and rank $r$ (bottom)},xlabel style={font=\fontsize{10}{12}\selectfont,yshift=-2pt},xticklabel style={font=\fontsize{10}{12}\selectfont,align=center}]
\addplot[SRGDclipprescribed] coordinates {(1,0.01050) (2,0.00008) (3,0.00257) (4,0.01197) (5,0) (6,0.00006) (7,0.01280) (8,0) (9,0) (10,0.01294)};
\addplot[SRGDclipgaussian] coordinates {(1,0.00621) (2,0.00023) (3,0.00103) (4,0.00323) (5,0) (6,0.00005) (7,0.00249) (8,0) (9,0) (10,0.00211)};
\end{axis}
\end{tikzpicture}
\caption{8-bit: coordinate proposals}\label{fig:exp-clipping-diagnostics:c}
\end{subfigure}\par\vspace{3pt}
\caption{$b$-bit grids with $\Delta_b=4/(2^{b-1}-1)$, the Haar-random eigenbasis and Gaussian least squares of \cref{sec:exp-outline-lowrank} for all $20$ pairs of $d$ and $r$, $\bfws=\bfzero$, and $\wt0=\Delta_b\bfone$. (a) and (c) show the percentage of clipped coordinate updates among all $960Td$ updates at $4$ and $8$ bits, and (b) shows the percentage of the trajectories with at least one clipped update at $8$ bits. Every trajectory at $4$ bits has a clipped update, and no update is clipped at $16$ and $32$ bits. Lines only connect the points.}
\label{fig:exp-clipping-diagnostics}
\end{minipage}
\end{figure}

%% file: tex/followup_precision.tex
\input{tex/followup_precision_fig01.tex}
\input{tex/followup_precision_fig02.tex}
\input{tex/followup_precision_original_units.tex}

%% file: tex/followup_precision_fig01.tex
\begin{figure}[p]
\centering\begin{minipage}{5.5in}
\centering
\begin{subfigure}[t]{1.75in}
\centering
\includegraphics[width=\linewidth]{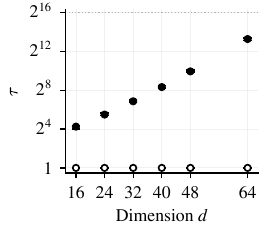}
\caption{4-bit}\label{fig:followup-fixed-hitting:a}
\end{subfigure}%
\hfill%
\begin{subfigure}[t]{1.75in}
\centering
\includegraphics[width=\linewidth]{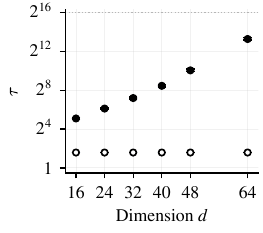}
\caption{8-bit}\label{fig:followup-fixed-hitting:b}
\end{subfigure}%
\hfill%
\begin{subfigure}[t]{1.75in}
\centering
\includegraphics[width=\linewidth]{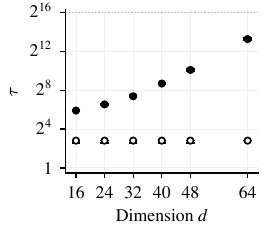}
\caption{16-bit}\label{fig:followup-fixed-hitting:c}
\end{subfigure}%
\par\vspace{4pt}
\includegraphics{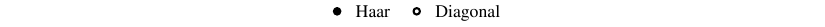}\par
\caption[Fixed-point hitting times]{$b$-bit grids with spacing $\Delta_b=2^{3-b}$ and indices from $-2^{b-1}$ to $2^{b-1}-1$ for $b=4$, $8$, and $16$ (panels), and Haar-random and diagonal eigenbases with eigenvalues $1$ and $4$ in equal numbers, $\Lambda_{11}=4$, $\bfws=\bfzero$, $\wt0=\bfe_1$, and $\eta=0.2$. Each panel shows the median of $\{\tau^{(i)}\}_{i=1}^{960}$ as a function of $d$, where the Hessians and rounding randomness are shared across $b$. Open triangles, if present, mark medians larger than $T$. Error bars show pointwise $95\%$ confidence intervals.}
\label{fig:followup-fixed-hitting}
\end{minipage}
\end{figure}

%% file: tex/followup_precision_fig02.tex
\begin{figure}[p]
\centering\begin{minipage}{5.5in}
\centering
\begin{subfigure}[t]{2.67in}
\centering
\includegraphics[width=\linewidth]{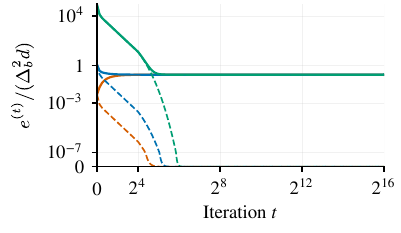}
\caption{Mean of $e^{(i,t)}/(\Delta_b^2d)$}\label{fig:followup-fixed-error:a}
\end{subfigure}%
\hfill%
\begin{subfigure}[t]{2.67in}
\centering
\includegraphics[width=\linewidth]{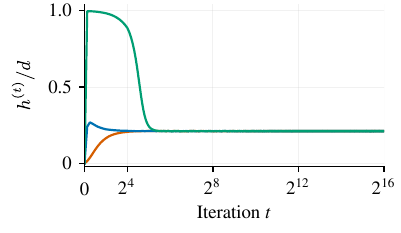}
\caption{Mean of $h^{(i,t)}/d$}\label{fig:followup-fixed-error:b}
\end{subfigure}%
\par\vspace{4pt}
\includegraphics{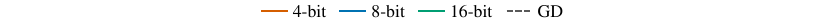}\par
\caption[Fixed-point precision at a common physical start]{Haar-random eigenbasis at $d=1024$ with eigenvalues $1$ and $4$ in equal numbers, $\bfws=\bfzero$, $\wt0=\bfe_1$, and $\eta=0.2$ on the $b$-bit grids of \cref{fig:followup-fixed-hitting}. Here, $e^{(i,t)}=f(\bfw^{(i,t)})-f^\star_{\mathcal W}$ is the optimization error. Colors show $b$, and solid and dashed curves in (a) show SR-GD and GD. Since $\wt0/\Delta_b=2^{b-3}$ depends on $b$, the curves need not coincide. Curves that reach zero continue along the horizontal axis. Shading shows pointwise $95\%$ confidence intervals.}
\label{fig:followup-fixed-error}
\end{minipage}
\end{figure}

%% file: tex/followup_precision_original_units.tex
\begin{figure}[p]
\centering\begin{minipage}{5.5in}\centering
\begin{subfigure}[t]{2.67in}\centering
\includegraphics[width=\linewidth]{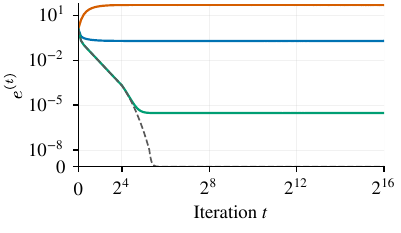}
\caption{Mean of $e^{(i,t)}$}\label{fig:followup-fixed-error-original-units:a}
\end{subfigure}\par\vspace{3pt}
\includegraphics[width=5.5in]{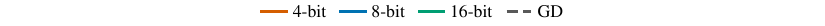}
\caption{Haar-random eigenbasis at $d=1024$ with eigenvalues $1$ and $4$ in equal numbers, $\bfws=\bfzero$, $\wt0=\bfe_1$, and $\eta=0.2$ on $b$-bit grids with $\Delta_b=2^{3-b}$. Here, $e^{(i,t)}=f(\bfw^{(i,t)})-f^\star_{\mathcal W}$ is the optimization error. This is \cref{fig:followup-fixed-error:a} in original units, i.e., without dividing by $\Delta_b^2d$. The dashed curve shows GD, which does not depend on $b$, and it continues along the horizontal axis after it reaches zero. Shading shows pointwise $95\%$ confidence intervals.}\label{fig:followup-fixed-error-original-units}
\end{minipage}
\end{figure}

%% file: tex/floating_hitting.tex
\begin{figure}[p]
\centering
\begin{minipage}{5.5in}
\centering
\makebox[\linewidth][c]{%
\begin{minipage}{1.75in}\centering FP8 (E4M3FN)\end{minipage}\hfill\begin{minipage}{1.75in}\centering FP16\end{minipage}\hfill\begin{minipage}{1.75in}\centering FP32\end{minipage}}\par\vspace{3pt}
\begin{subfigure}[t]{1.75in}\centering\vspace{0pt}
\includegraphics[width=\linewidth]{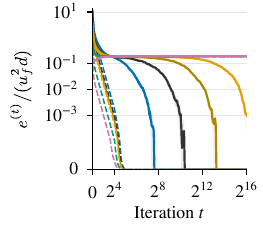}
\caption{Mean of $e^{(i,t)}/(u_f^2d)$}\label{fig:qexp-floating:mean-e:e4m3fn}
\end{subfigure}
\hfill
\begin{subfigure}[t]{1.75in}\centering\vspace{0pt}
\includegraphics[width=\linewidth]{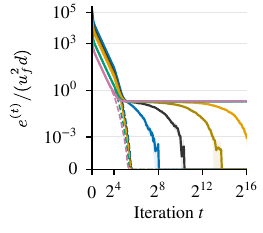}
\caption{Mean of $e^{(i,t)}/(u_f^2d)$}\label{fig:qexp-floating:mean-e:fp16}
\end{subfigure}
\hfill
\begin{subfigure}[t]{1.75in}\centering\vspace{0pt}
\includegraphics[width=\linewidth]{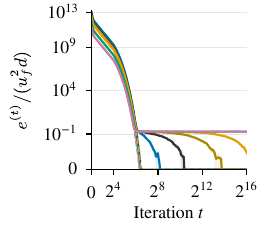}
\caption{Mean of $e^{(i,t)}/(u_f^2d)$}\label{fig:qexp-floating:mean-e:fp32}
\end{subfigure}
\par\vspace{3pt}
\begin{subfigure}[t]{1.75in}\centering\vspace{0pt}
\includegraphics[width=\linewidth]{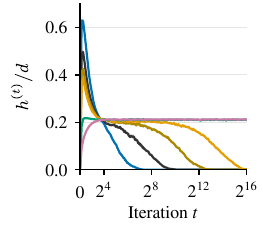}
\caption{Mean of $h^{(i,t)}/d$}\label{fig:qexp-floating:mean-h:e4m3fn}
\end{subfigure}
\hfill
\begin{subfigure}[t]{1.75in}\centering\vspace{0pt}
\includegraphics[width=\linewidth]{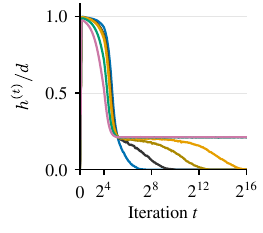}
\caption{Mean of $h^{(i,t)}/d$}\label{fig:qexp-floating:mean-h:fp16}
\end{subfigure}
\hfill
\begin{subfigure}[t]{1.75in}\centering\vspace{0pt}
\includegraphics[width=\linewidth]{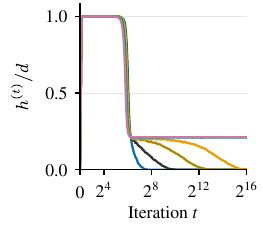}
\caption{Mean of $h^{(i,t)}/d$}\label{fig:qexp-floating:mean-h:fp32}
\end{subfigure}
\par\vspace{3pt}
\begin{subfigure}[t]{1.75in}\centering\vspace{0pt}
\includegraphics[width=\linewidth]{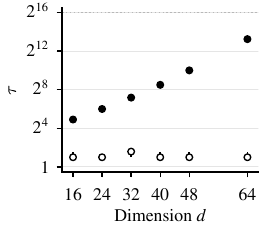}
\caption{Median of $\{\tau^{(i)}\}_{i=1}^{960}$}\label{fig:qexp-floating:a}
\end{subfigure}
\hfill
\begin{subfigure}[t]{1.75in}\centering\vspace{0pt}
\includegraphics[width=\linewidth]{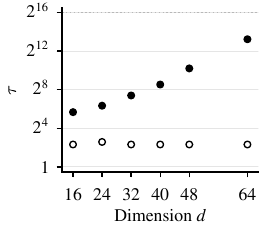}
\caption{Median of $\{\tau^{(i)}\}_{i=1}^{960}$}\label{fig:qexp-floating:b}
\end{subfigure}
\hfill
\begin{subfigure}[t]{1.75in}\centering\vspace{0pt}
\includegraphics[width=\linewidth]{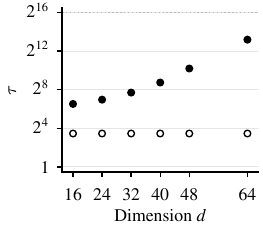}
\caption{Median of $\{\tau^{(i)}\}_{i=1}^{960}$}\label{fig:qexp-floating:c}
\end{subfigure}
\par\vspace{3pt}
\includegraphics[width=\linewidth]{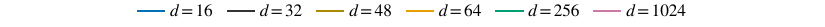}\par
\includegraphics[width=\linewidth]{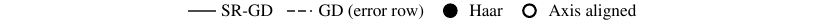}\par
\caption[Eigenbasis dependence on floating-point grids]{\input{tex/floating_hitting_caption_caption.tex}}
\label{fig:qexp-floating}
\label{fig:exp-additional-floating-dynamics}
\end{minipage}
\end{figure}

%% file: tex/floating_error_scales.tex
\begin{figure}[!ht]
\centering
\begin{minipage}{5.5in}
\centering
\begin{subfigure}[t]{2.67in}\centering\vspace{0pt}
\includegraphics[width=\linewidth]{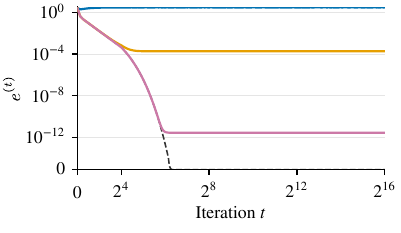}
\caption{Mean of $e^{(i,t)}$}\label{fig:qexp-floating-scales:unnormalized}
\end{subfigure}\hfill
\begin{subfigure}[t]{2.67in}\centering\vspace{0pt}
\includegraphics[width=\linewidth]{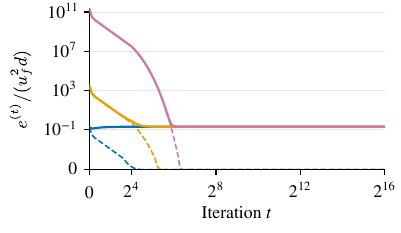}
\caption{Mean of $e^{(i,t)}/(u_f^2d)$}\label{fig:qexp-floating-scales:normalized}
\end{subfigure}
\par\vspace{2pt}
\includegraphics[width=5.5in]{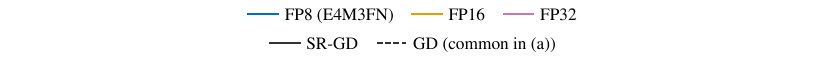}
\caption[Optimization error across floating-point formats]{\input{tex/floating_error_scales_caption.tex}}
\label{fig:qexp-floating-scales}
\end{minipage}
\end{figure}

%% file: tex/floating_location.tex
\begin{figure}[p]
\centering
\begin{minipage}{5.5in}
\centering
\makebox[\linewidth][c]{%
\begin{minipage}{1.75in}\centering $\varepsilon=0$\end{minipage}\hfill\begin{minipage}{1.75in}\centering $\varepsilon=1/(8d)$\end{minipage}\hfill\begin{minipage}{1.75in}\centering $\varepsilon=1/4$\end{minipage}}\par\vspace{3pt}
\begin{subfigure}[t]{1.75in}\centering\vspace{0pt}
\includegraphics[width=\linewidth]{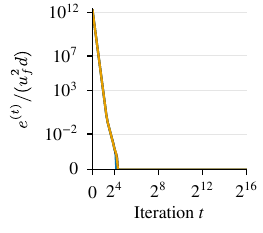}
\caption{$\varepsilon=0$: mean of $e^{(i,t)}/(u_f^2d)$}\label{fig:followup-floating-fp32:a}
\end{subfigure}
\hfill
\begin{subfigure}[t]{1.75in}\centering\vspace{0pt}
\includegraphics[width=\linewidth]{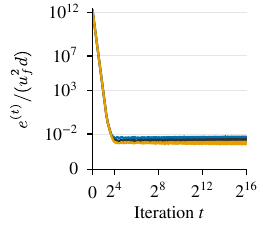}
\caption{$\varepsilon=1/(8d)$: mean of $e^{(i,t)}/(u_f^2d)$}\label{fig:followup-floating-fp32:b}
\end{subfigure}
\hfill
\begin{subfigure}[t]{1.75in}\centering\vspace{0pt}
\includegraphics[width=\linewidth]{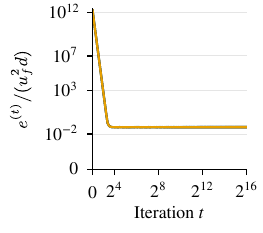}
\caption{$\varepsilon=1/4$: mean of $e^{(i,t)}/(u_f^2d)$}\label{fig:followup-floating-fp32:c}
\end{subfigure}
\par\vspace{3pt}
\begin{subfigure}[t]{1.75in}\centering\vspace{0pt}
\includegraphics[width=\linewidth]{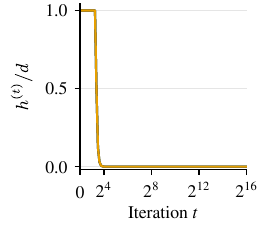}
\caption{$\varepsilon=0$: mean of $h^{(i,t)}/d$}\label{fig:followup-floating-fp32:d}
\end{subfigure}
\hfill
\begin{subfigure}[t]{1.75in}\centering\vspace{0pt}
\includegraphics[width=\linewidth]{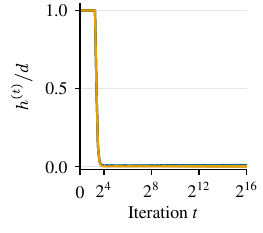}
\caption{$\varepsilon=1/(8d)$: mean of $h^{(i,t)}/d$}\label{fig:followup-floating-fp32:e}
\end{subfigure}
\hfill
\begin{subfigure}[t]{1.75in}\centering\vspace{0pt}
\includegraphics[width=\linewidth]{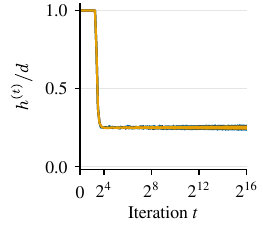}
\caption{$\varepsilon=1/4$: mean of $h^{(i,t)}/d$}\label{fig:followup-floating-fp32:f}
\end{subfigure}
\par\vspace{3pt}
\begin{subfigure}[t]{1.75in}\centering\vspace{0pt}
\includegraphics[width=\linewidth]{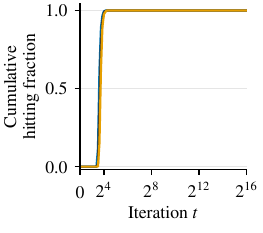}
\caption{$\varepsilon=0$: $|\{i:\tau^{(i)}\le t\}|/960$}\label{fig:followup-floating-fp32:g}
\end{subfigure}
\hfill
\begin{subfigure}[t]{1.75in}\centering\vspace{0pt}
\includegraphics[width=\linewidth]{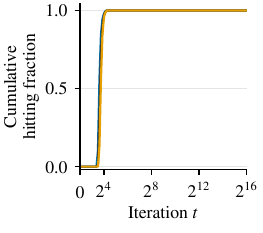}
\caption{$\varepsilon=1/(8d)$: $|\{i:\tau^{(i)}\le t\}|/960$}\label{fig:followup-floating-fp32:h}
\end{subfigure}
\hfill
\begin{subfigure}[t]{1.75in}\centering\vspace{0pt}
\includegraphics[width=\linewidth]{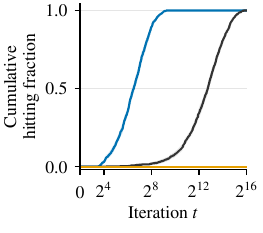}
\caption{$\varepsilon=1/4$: $|\{i:\tau^{(i)}\le t\}|/960$}\label{fig:followup-floating-fp32:i}
\end{subfigure}
\par\vspace{3pt}
\includegraphics[width=\linewidth]{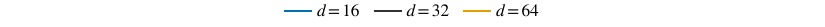}\par
\caption[Minimizer location on an FP32 grid]{\input{tex/floating_location_caption_caption.tex}}
\label{fig:followup-floating-fp32}
\label{fig:exp-additional-floating-location-hamming}
\end{minipage}
\end{figure}

%% file: tex/additional_extensions_floating.tex
\input{tex/additional_extensions_base26.tex}

\input{tex/additional_extensions_base27.tex}

\input{tex/additional_extensions_base28.tex}

\input{tex/additional_extensions_base29.tex}

\input{tex/additional_extensions_base30.tex}

\input{tex/additional_extensions_base31.tex}
\input{tex/additional_extensions_base32.tex}

\input{tex/additional_extensions_base33.tex}

\input{tex/additional_extensions_base34.tex}

\input{tex/additional_extensions_base35.tex}
\input{tex/additional_extensions_base36.tex}

\input{tex/additional_extensions_base37.tex}

\input{tex/additional_extensions_base38.tex}

\input{tex/additional_extensions_base39.tex}

\input{tex/additional_extensions_base41.tex}

\input{tex/additional_extensions_base42.tex}

\input{tex/additional_extensions_base43.tex}

%% file: tex/additional_extensions_base26.tex
\begin{figure}[p]
\centering
\begin{minipage}{5.5in}
\centering
\begin{subfigure}[t]{2.67in}\centering\vspace{0pt}
\includegraphics{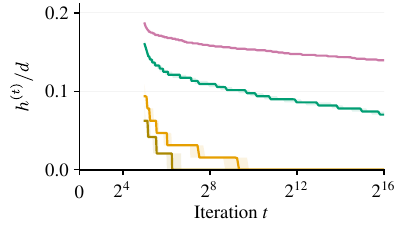}
\caption{5th percentile of $\{\min_{32\le s\le t}h^{(i,s)}/d\}_{i=1}^{960}$}\label{fig:quantiles-floating-e4m3fn-main:a}
\end{subfigure}\hfill
\begin{subfigure}[t]{2.67in}\centering\vspace{0pt}
\includegraphics{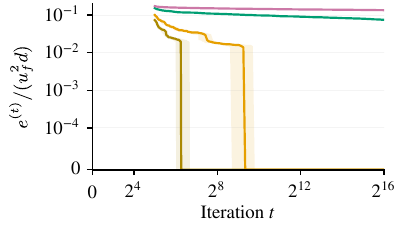}
\caption{5th percentile of $\{\min_{32\le s\le t}e^{(i,s)}/(u_f^2d)\}_{i=1}^{960}$}\label{fig:quantiles-floating-e4m3fn-main:b}
\end{subfigure}\par\vspace{3pt}
\begin{subfigure}[t]{2.67in}\centering\vspace{0pt}
\includegraphics{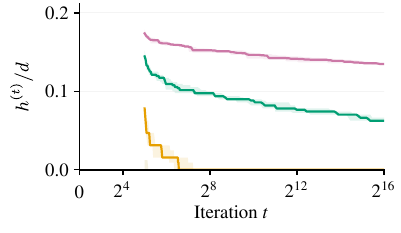}
\caption{1st percentile of $\{\min_{32\le s\le t}h^{(i,s)}/d\}_{i=1}^{960}$}\label{fig:quantiles-floating-e4m3fn-main:c}
\end{subfigure}\hfill
\begin{subfigure}[t]{2.67in}\centering\vspace{0pt}
\includegraphics{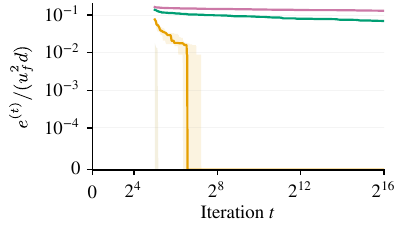}
\caption{1st percentile of $\{\min_{32\le s\le t}e^{(i,s)}/(u_f^2d)\}_{i=1}^{960}$}\label{fig:quantiles-floating-e4m3fn-main:d}
\end{subfigure}\par\vspace{3pt}
\begin{subfigure}[t]{2.67in}\centering\vspace{0pt}
\includegraphics{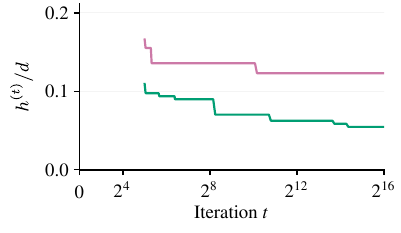}
\caption{$\min_{1\le i\le960}\min_{32\le s\le t}h^{(i,s)}/d$}\label{fig:quantiles-floating-e4m3fn-main:e}
\end{subfigure}\hfill
\begin{subfigure}[t]{2.67in}\centering\vspace{0pt}
\includegraphics{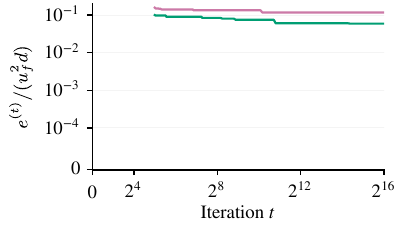}
\caption{$\min_{1\le i\le960}\min_{32\le s\le t}e^{(i,s)}/(u_f^2d)$}\label{fig:quantiles-floating-e4m3fn-main:f}
\end{subfigure}\par\vspace{3pt}
\includegraphics{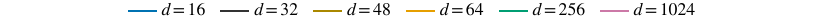}\par
\caption[Additional pathwise statistics]{\input{tex/additional_extensions_base26_caption.tex}}
\label{fig:quantiles-floating-e4m3fn-main}
\end{minipage}
\end{figure}

%% file: tex/additional_extensions_base27.tex
\begin{figure}[p]
\centering
\begin{minipage}{5.5in}
\centering
\begin{subfigure}[t]{2.67in}\centering\vspace{0pt}
\includegraphics{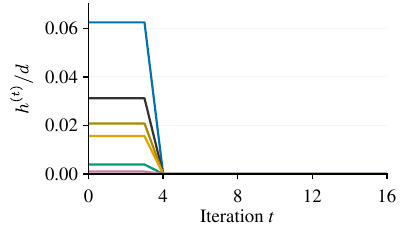}
\caption{95th percentile of $\{\min_{0\le s\le t}h^{(i,s)}/d\}_{i=1}^{960}$}\label{fig:quantiles-floating-e4m3fn-reference:a}
\end{subfigure}\hfill
\begin{subfigure}[t]{2.67in}\centering\vspace{0pt}
\includegraphics{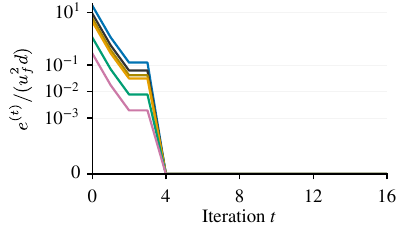}
\caption{95th percentile of $\{\min_{0\le s\le t}e^{(i,s)}/(u_f^2d)\}_{i=1}^{960}$}\label{fig:quantiles-floating-e4m3fn-reference:b}
\end{subfigure}\par\vspace{3pt}
\begin{subfigure}[t]{2.67in}\centering\vspace{0pt}
\includegraphics{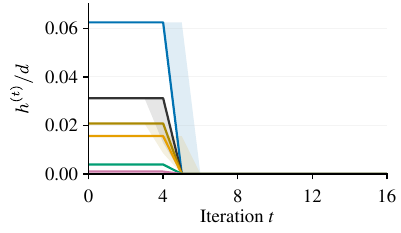}
\caption{99th percentile of $\{\min_{0\le s\le t}h^{(i,s)}/d\}_{i=1}^{960}$}\label{fig:quantiles-floating-e4m3fn-reference:c}
\end{subfigure}\hfill
\begin{subfigure}[t]{2.67in}\centering\vspace{0pt}
\includegraphics{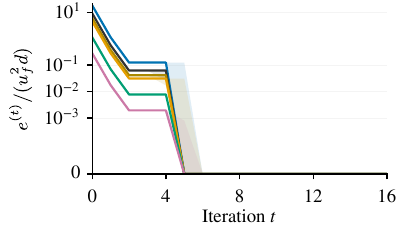}
\caption{99th percentile of $\{\min_{0\le s\le t}e^{(i,s)}/(u_f^2d)\}_{i=1}^{960}$}\label{fig:quantiles-floating-e4m3fn-reference:d}
\end{subfigure}\par\vspace{3pt}
\begin{subfigure}[t]{2.67in}\centering\vspace{0pt}
\includegraphics{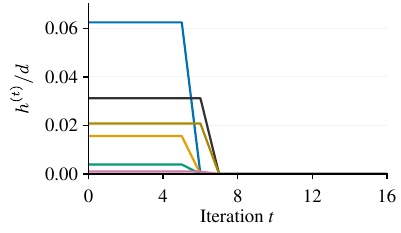}
\caption{$\max_{1\le i\le960}\min_{0\le s\le t}h^{(i,s)}/d$}\label{fig:quantiles-floating-e4m3fn-reference:e}
\end{subfigure}\hfill
\begin{subfigure}[t]{2.67in}\centering\vspace{0pt}
\includegraphics{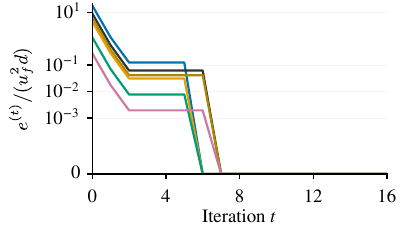}
\caption{$\max_{1\le i\le960}\min_{0\le s\le t}e^{(i,s)}/(u_f^2d)$}\label{fig:quantiles-floating-e4m3fn-reference:f}
\end{subfigure}\par\vspace{3pt}
\includegraphics{assets/additional_extensions_fullrank_dimensions_legend.pdf}\par
\caption[Additional pathwise statistics]{\input{tex/additional_extensions_base27_caption.tex}}
\label{fig:quantiles-floating-e4m3fn-reference}
\end{minipage}
\end{figure}

%% file: tex/additional_extensions_base28.tex
\begin{figure}[p]
\centering
\begin{minipage}{5.5in}
\centering
\begin{subfigure}[t]{2.67in}\centering\vspace{0pt}
\includegraphics{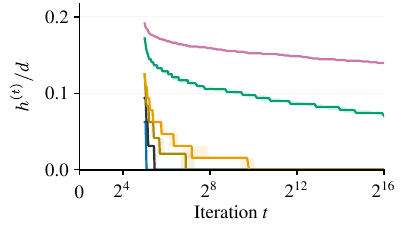}
\caption{5th percentile of $\{\min_{32\le s\le t}h^{(i,s)}/d\}_{i=1}^{960}$}\label{fig:quantiles-floating-fp16-main:a}
\end{subfigure}\hfill
\begin{subfigure}[t]{2.67in}\centering\vspace{0pt}
\includegraphics{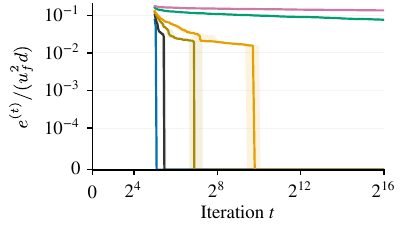}
\caption{5th percentile of $\{\min_{32\le s\le t}e^{(i,s)}/(u_f^2d)\}_{i=1}^{960}$}\label{fig:quantiles-floating-fp16-main:b}
\end{subfigure}\par\vspace{3pt}
\begin{subfigure}[t]{2.67in}\centering\vspace{0pt}
\includegraphics{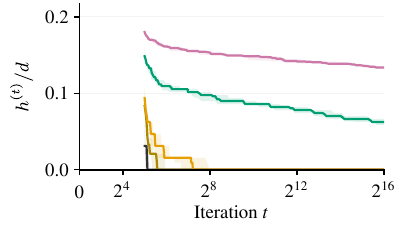}
\caption{1st percentile of $\{\min_{32\le s\le t}h^{(i,s)}/d\}_{i=1}^{960}$}\label{fig:quantiles-floating-fp16-main:c}
\end{subfigure}\hfill
\begin{subfigure}[t]{2.67in}\centering\vspace{0pt}
\includegraphics{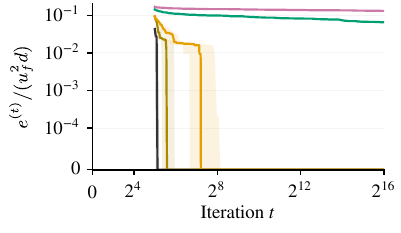}
\caption{1st percentile of $\{\min_{32\le s\le t}e^{(i,s)}/(u_f^2d)\}_{i=1}^{960}$}\label{fig:quantiles-floating-fp16-main:d}
\end{subfigure}\par\vspace{3pt}
\begin{subfigure}[t]{2.67in}\centering\vspace{0pt}
\includegraphics{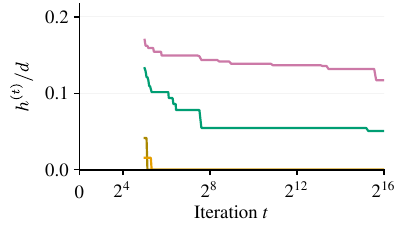}
\caption{$\min_{1\le i\le960}\min_{32\le s\le t}h^{(i,s)}/d$}\label{fig:quantiles-floating-fp16-main:e}
\end{subfigure}\hfill
\begin{subfigure}[t]{2.67in}\centering\vspace{0pt}
\includegraphics{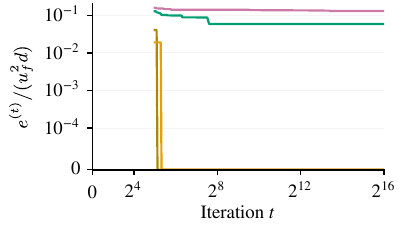}
\caption{$\min_{1\le i\le960}\min_{32\le s\le t}e^{(i,s)}/(u_f^2d)$}\label{fig:quantiles-floating-fp16-main:f}
\end{subfigure}\par\vspace{3pt}
\includegraphics{assets/additional_extensions_fullrank_dimensions_legend.pdf}\par
\caption[Additional pathwise statistics]{\input{tex/additional_extensions_base28_caption.tex}}
\label{fig:quantiles-floating-fp16-main}
\end{minipage}
\end{figure}

%% file: tex/additional_extensions_base29.tex
\begin{figure}[p]
\centering
\begin{minipage}{5.5in}
\centering
\begin{subfigure}[t]{2.67in}\centering\vspace{0pt}
\includegraphics{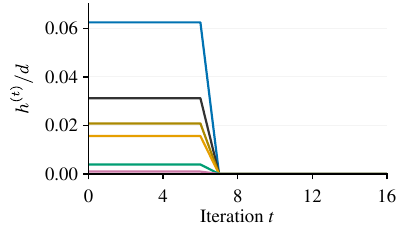}
\caption{95th percentile of $\{\min_{0\le s\le t}h^{(i,s)}/d\}_{i=1}^{960}$}\label{fig:quantiles-floating-fp16-reference:a}
\end{subfigure}\hfill
\begin{subfigure}[t]{2.67in}\centering\vspace{0pt}
\includegraphics{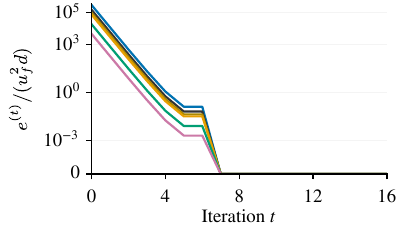}
\caption{95th percentile of $\{\min_{0\le s\le t}e^{(i,s)}/(u_f^2d)\}_{i=1}^{960}$}\label{fig:quantiles-floating-fp16-reference:b}
\end{subfigure}\par\vspace{3pt}
\begin{subfigure}[t]{2.67in}\centering\vspace{0pt}
\includegraphics{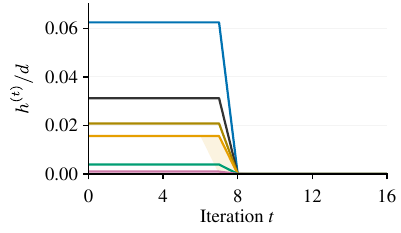}
\caption{99th percentile of $\{\min_{0\le s\le t}h^{(i,s)}/d\}_{i=1}^{960}$}\label{fig:quantiles-floating-fp16-reference:c}
\end{subfigure}\hfill
\begin{subfigure}[t]{2.67in}\centering\vspace{0pt}
\includegraphics{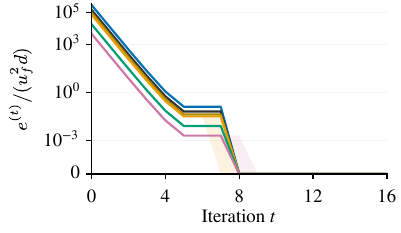}
\caption{99th percentile of $\{\min_{0\le s\le t}e^{(i,s)}/(u_f^2d)\}_{i=1}^{960}$}\label{fig:quantiles-floating-fp16-reference:d}
\end{subfigure}\par\vspace{3pt}
\begin{subfigure}[t]{2.67in}\centering\vspace{0pt}
\includegraphics{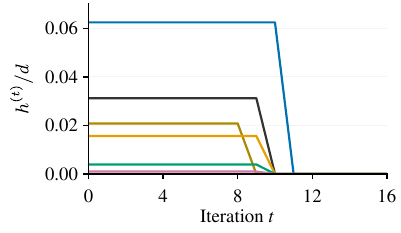}
\caption{$\max_{1\le i\le960}\min_{0\le s\le t}h^{(i,s)}/d$}\label{fig:quantiles-floating-fp16-reference:e}
\end{subfigure}\hfill
\begin{subfigure}[t]{2.67in}\centering\vspace{0pt}
\includegraphics{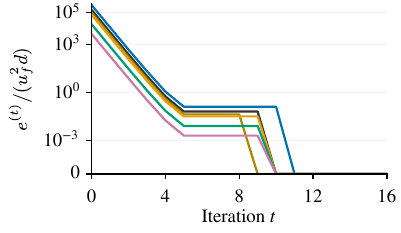}
\caption{$\max_{1\le i\le960}\min_{0\le s\le t}e^{(i,s)}/(u_f^2d)$}\label{fig:quantiles-floating-fp16-reference:f}
\end{subfigure}\par\vspace{3pt}
\includegraphics{assets/additional_extensions_fullrank_dimensions_legend.pdf}\par
\caption[Additional pathwise statistics]{\input{tex/additional_extensions_base29_caption.tex}}
\label{fig:quantiles-floating-fp16-reference}
\end{minipage}
\end{figure}

%% file: tex/additional_extensions_base30.tex
\begin{figure}[p]
\centering
\begin{minipage}{5.5in}
\centering
\begin{subfigure}[t]{2.67in}\centering\vspace{0pt}
\includegraphics{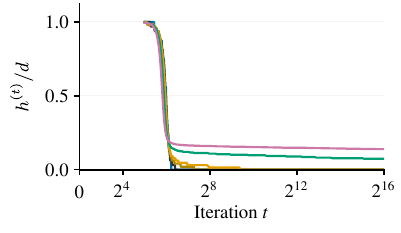}
\caption{5th percentile of $\{\min_{32\le s\le t}h^{(i,s)}/d\}_{i=1}^{960}$}\label{fig:quantiles-floating-fp32-main:a}
\end{subfigure}\hfill
\begin{subfigure}[t]{2.67in}\centering\vspace{0pt}
\includegraphics{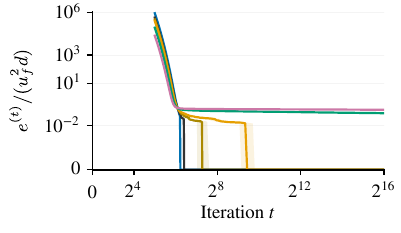}
\caption{5th percentile of $\{\min_{32\le s\le t}e^{(i,s)}/(u_f^2d)\}_{i=1}^{960}$}\label{fig:quantiles-floating-fp32-main:b}
\end{subfigure}\par\vspace{3pt}
\begin{subfigure}[t]{2.67in}\centering\vspace{0pt}
\includegraphics{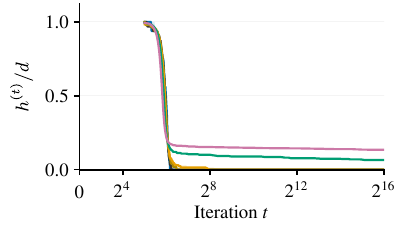}
\caption{1st percentile of $\{\min_{32\le s\le t}h^{(i,s)}/d\}_{i=1}^{960}$}\label{fig:quantiles-floating-fp32-main:c}
\end{subfigure}\hfill
\begin{subfigure}[t]{2.67in}\centering\vspace{0pt}
\includegraphics{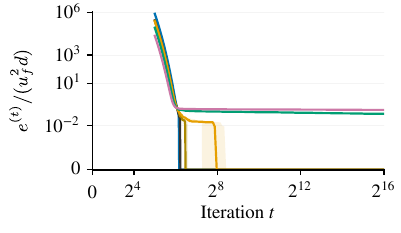}
\caption{1st percentile of $\{\min_{32\le s\le t}e^{(i,s)}/(u_f^2d)\}_{i=1}^{960}$}\label{fig:quantiles-floating-fp32-main:d}
\end{subfigure}\par\vspace{3pt}
\begin{subfigure}[t]{2.67in}\centering\vspace{0pt}
\includegraphics{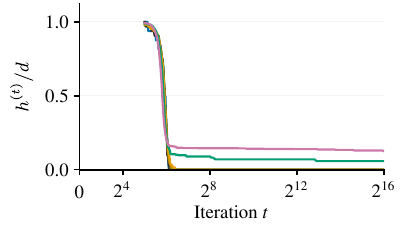}
\caption{$\min_{1\le i\le960}\min_{32\le s\le t}h^{(i,s)}/d$}\label{fig:quantiles-floating-fp32-main:e}
\end{subfigure}\hfill
\begin{subfigure}[t]{2.67in}\centering\vspace{0pt}
\includegraphics{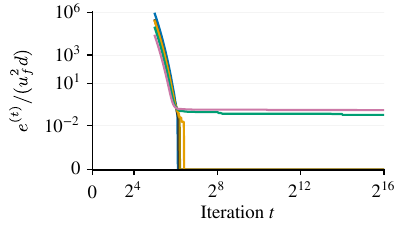}
\caption{$\min_{1\le i\le960}\min_{32\le s\le t}e^{(i,s)}/(u_f^2d)$}\label{fig:quantiles-floating-fp32-main:f}
\end{subfigure}\par\vspace{3pt}
\includegraphics{assets/additional_extensions_fullrank_dimensions_legend.pdf}\par
\caption[Additional pathwise statistics]{\input{tex/additional_extensions_base30_caption.tex}}
\label{fig:quantiles-floating-fp32-main}
\end{minipage}
\end{figure}

%% file: tex/additional_extensions_base31.tex
\begin{figure}[p]
\centering
\begin{minipage}{5.5in}
\centering
\begin{subfigure}[t]{2.67in}\centering\vspace{0pt}
\includegraphics{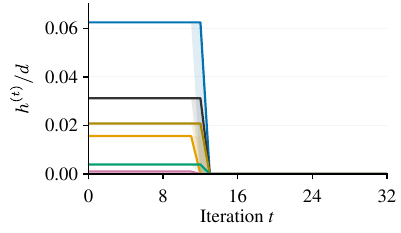}
\caption{95th percentile of $\{\min_{0\le s\le t}h^{(i,s)}/d\}_{i=1}^{960}$}\label{fig:quantiles-floating-fp32-reference:a}
\end{subfigure}\hfill
\begin{subfigure}[t]{2.67in}\centering\vspace{0pt}
\includegraphics{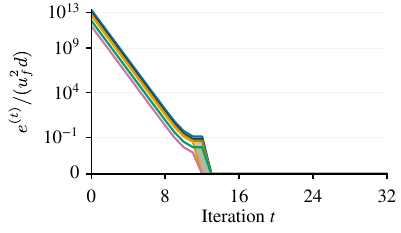}
\caption{95th percentile of $\{\min_{0\le s\le t}e^{(i,s)}/(u_f^2d)\}_{i=1}^{960}$}\label{fig:quantiles-floating-fp32-reference:b}
\end{subfigure}\par\vspace{3pt}
\begin{subfigure}[t]{2.67in}\centering\vspace{0pt}
\includegraphics{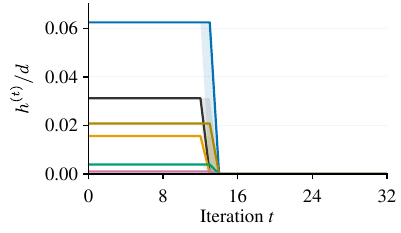}
\caption{99th percentile of $\{\min_{0\le s\le t}h^{(i,s)}/d\}_{i=1}^{960}$}\label{fig:quantiles-floating-fp32-reference:c}
\end{subfigure}\hfill
\begin{subfigure}[t]{2.67in}\centering\vspace{0pt}
\includegraphics{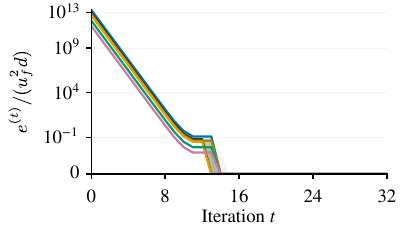}
\caption{99th percentile of $\{\min_{0\le s\le t}e^{(i,s)}/(u_f^2d)\}_{i=1}^{960}$}\label{fig:quantiles-floating-fp32-reference:d}
\end{subfigure}\par\vspace{3pt}
\begin{subfigure}[t]{2.67in}\centering\vspace{0pt}
\includegraphics{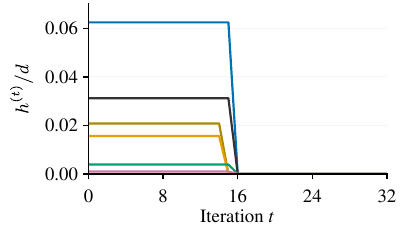}
\caption{$\max_{1\le i\le960}\min_{0\le s\le t}h^{(i,s)}/d$}\label{fig:quantiles-floating-fp32-reference:e}
\end{subfigure}\hfill
\begin{subfigure}[t]{2.67in}\centering\vspace{0pt}
\includegraphics{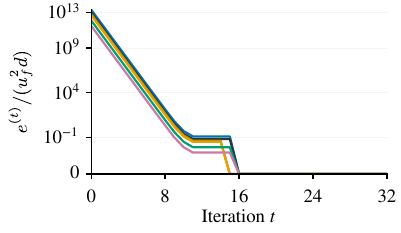}
\caption{$\max_{1\le i\le960}\min_{0\le s\le t}e^{(i,s)}/(u_f^2d)$}\label{fig:quantiles-floating-fp32-reference:f}
\end{subfigure}\par\vspace{3pt}
\includegraphics{assets/additional_extensions_fullrank_dimensions_legend.pdf}\par
\caption[Additional pathwise statistics]{\input{tex/additional_extensions_base31_caption.tex}}
\label{fig:quantiles-floating-fp32-reference}
\end{minipage}
\end{figure}

%% file: tex/additional_extensions_base32.tex
\begin{figure}[p]
\centering
\begin{minipage}{5.5in}
\centering
\begin{minipage}{1.75in}\centering $\varepsilon=0$\end{minipage}\hfill\begin{minipage}{1.75in}\centering $\varepsilon=1/(8d)$\end{minipage}\hfill\begin{minipage}{1.75in}\centering $\varepsilon=1/4$\end{minipage}\par\vspace{2pt}
\begin{subfigure}[t]{1.75in}\centering\vspace{0pt}
\includegraphics[width=1.75000000in]{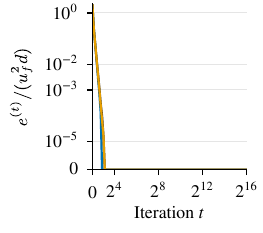}
\caption{$\varepsilon=0$: mean of $e^{(i,t)}/(u_f^2d)$}\label{fig:followup-floating-e4m3fn:a}
\end{subfigure}\hfill
\begin{subfigure}[t]{1.75in}\centering\vspace{0pt}
\includegraphics[width=1.75000000in]{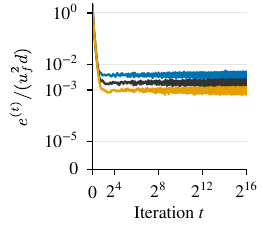}
\caption{$\varepsilon=1/(8d)$: mean of $e^{(i,t)}/(u_f^2d)$}\label{fig:followup-floating-e4m3fn:b}
\end{subfigure}\hfill
\begin{subfigure}[t]{1.75in}\centering\vspace{0pt}
\includegraphics[width=1.75000000in]{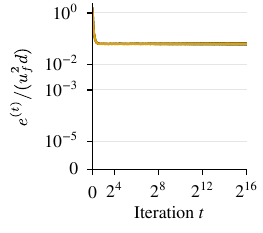}
\caption{$\varepsilon=1/4$: mean of $e^{(i,t)}/(u_f^2d)$}\label{fig:followup-floating-e4m3fn:c}
\end{subfigure}\par\vspace{3pt}
\begin{subfigure}[t]{1.75in}\centering\vspace{0pt}
\includegraphics[width=1.75000000in]{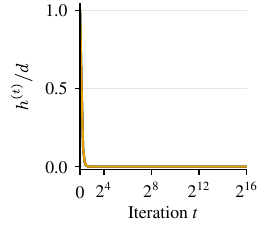}
\caption{$\varepsilon=0$: mean of $h^{(i,t)}/d$}\label{fig:followup-floating-e4m3fn:d}
\end{subfigure}\hfill
\begin{subfigure}[t]{1.75in}\centering\vspace{0pt}
\includegraphics[width=1.75000000in]{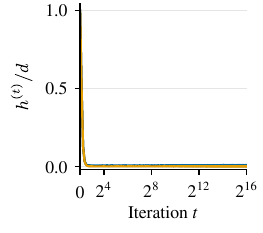}
\caption{$\varepsilon=1/(8d)$: mean of $h^{(i,t)}/d$}\label{fig:followup-floating-e4m3fn:e}
\end{subfigure}\hfill
\begin{subfigure}[t]{1.75in}\centering\vspace{0pt}
\includegraphics[width=1.75000000in]{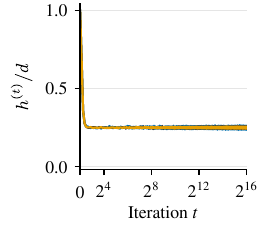}
\caption{$\varepsilon=1/4$: mean of $h^{(i,t)}/d$}\label{fig:followup-floating-e4m3fn:f}
\end{subfigure}\par\vspace{3pt}
\begin{subfigure}[t]{1.75in}\centering\vspace{0pt}
\includegraphics[width=1.75000000in]{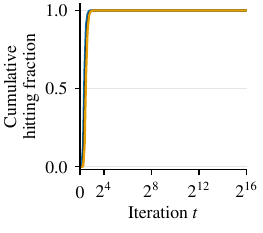}
\caption{$\varepsilon=0$: $|\{i:\tau^{(i)}\le t\}|/960$}\label{fig:followup-floating-e4m3fn:g}
\end{subfigure}\hfill
\begin{subfigure}[t]{1.75in}\centering\vspace{0pt}
\includegraphics[width=1.75000000in]{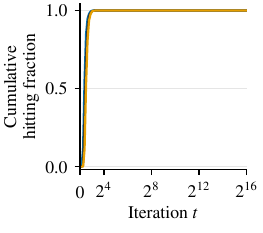}
\caption{$\varepsilon=1/(8d)$: $|\{i:\tau^{(i)}\le t\}|/960$}\label{fig:followup-floating-e4m3fn:h}
\end{subfigure}\hfill
\begin{subfigure}[t]{1.75in}\centering\vspace{0pt}
\includegraphics[width=1.75000000in]{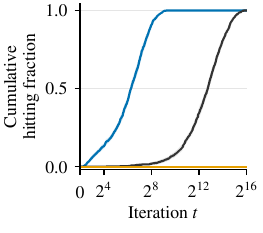}
\caption{$\varepsilon=1/4$: $|\{i:\tau^{(i)}\le t\}|/960$}\label{fig:followup-floating-e4m3fn:i}
\end{subfigure}\par\vspace{3pt}
\includegraphics{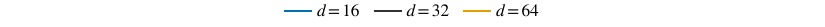}\par
\caption[Additional extension results]{\input{tex/additional_extensions_base32_caption.tex}}
\label{fig:followup-floating-e4m3fn}
\end{minipage}
\end{figure}

%% file: tex/additional_extensions_base33.tex
\begin{figure}[p]
\centering
\begin{minipage}{5.5in}
\centering
\begin{subfigure}[t]{2.67in}\centering\vspace{0pt}
\includegraphics{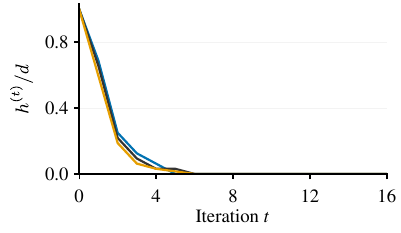}
\caption{95th percentile of $\{\min_{0\le s\le t}h^{(i,s)}/d\}_{i=1}^{960}$}\label{fig:quantiles-fptranslation-e4m3fn-zero:a}
\end{subfigure}\hfill
\begin{subfigure}[t]{2.67in}\centering\vspace{0pt}
\includegraphics{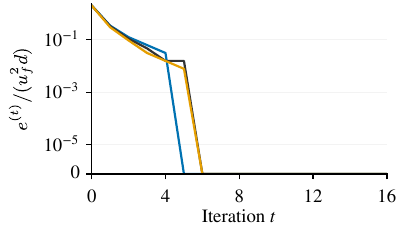}
\caption{95th percentile of $\{\min_{0\le s\le t}e^{(i,s)}/(u_f^2d)\}_{i=1}^{960}$}\label{fig:quantiles-fptranslation-e4m3fn-zero:b}
\end{subfigure}\par\vspace{3pt}
\begin{subfigure}[t]{2.67in}\centering\vspace{0pt}
\includegraphics{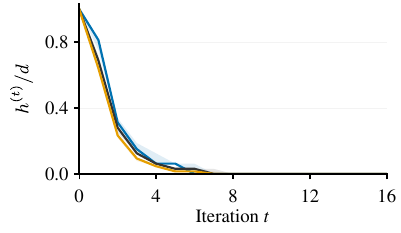}
\caption{99th percentile of $\{\min_{0\le s\le t}h^{(i,s)}/d\}_{i=1}^{960}$}\label{fig:quantiles-fptranslation-e4m3fn-zero:c}
\end{subfigure}\hfill
\begin{subfigure}[t]{2.67in}\centering\vspace{0pt}
\includegraphics{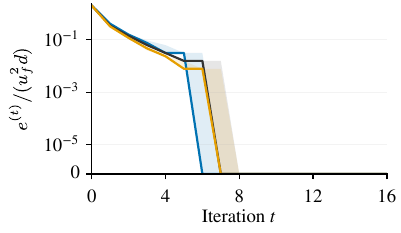}
\caption{99th percentile of $\{\min_{0\le s\le t}e^{(i,s)}/(u_f^2d)\}_{i=1}^{960}$}\label{fig:quantiles-fptranslation-e4m3fn-zero:d}
\end{subfigure}\par\vspace{3pt}
\begin{subfigure}[t]{2.67in}\centering\vspace{0pt}
\includegraphics{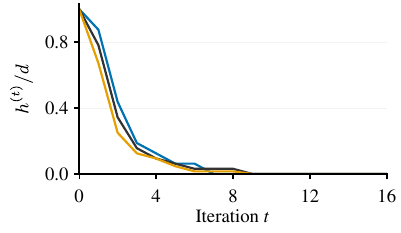}
\caption{$\max_{1\le i\le960}\min_{0\le s\le t}h^{(i,s)}/d$}\label{fig:quantiles-fptranslation-e4m3fn-zero:e}
\end{subfigure}\hfill
\begin{subfigure}[t]{2.67in}\centering\vspace{0pt}
\includegraphics{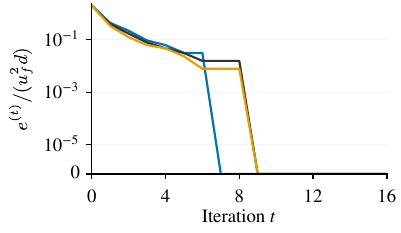}
\caption{$\max_{1\le i\le960}\min_{0\le s\le t}e^{(i,s)}/(u_f^2d)$}\label{fig:quantiles-fptranslation-e4m3fn-zero:f}
\end{subfigure}\par\vspace{3pt}
\includegraphics{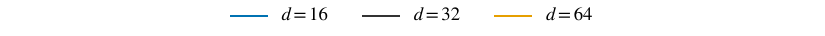}\par
\caption[Additional pathwise statistics]{\input{tex/additional_extensions_base33_caption.tex}}
\label{fig:quantiles-fptranslation-e4m3fn-zero}
\end{minipage}
\end{figure}

%% file: tex/additional_extensions_base34.tex
\begin{figure}[p]
\centering
\begin{minipage}{5.5in}
\centering
\begin{subfigure}[t]{2.67in}\centering\vspace{0pt}
\includegraphics{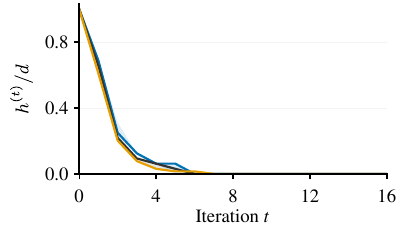}
\caption{95th percentile of $\{\min_{0\le s\le t}h^{(i,s)}/d\}_{i=1}^{960}$}\label{fig:quantiles-fptranslation-e4m3fn-tiny:a}
\end{subfigure}\hfill
\begin{subfigure}[t]{2.67in}\centering\vspace{0pt}
\includegraphics{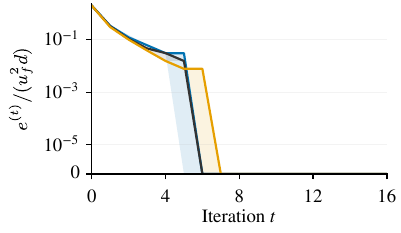}
\caption{95th percentile of $\{\min_{0\le s\le t}e^{(i,s)}/(u_f^2d)\}_{i=1}^{960}$}\label{fig:quantiles-fptranslation-e4m3fn-tiny:b}
\end{subfigure}\par\vspace{3pt}
\begin{subfigure}[t]{2.67in}\centering\vspace{0pt}
\includegraphics{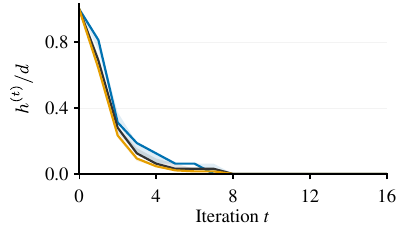}
\caption{99th percentile of $\{\min_{0\le s\le t}h^{(i,s)}/d\}_{i=1}^{960}$}\label{fig:quantiles-fptranslation-e4m3fn-tiny:c}
\end{subfigure}\hfill
\begin{subfigure}[t]{2.67in}\centering\vspace{0pt}
\includegraphics{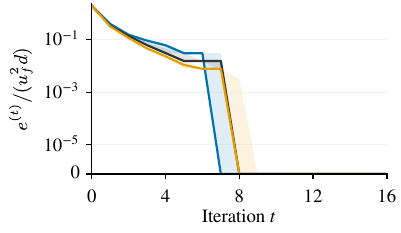}
\caption{99th percentile of $\{\min_{0\le s\le t}e^{(i,s)}/(u_f^2d)\}_{i=1}^{960}$}\label{fig:quantiles-fptranslation-e4m3fn-tiny:d}
\end{subfigure}\par\vspace{3pt}
\begin{subfigure}[t]{2.67in}\centering\vspace{0pt}
\includegraphics{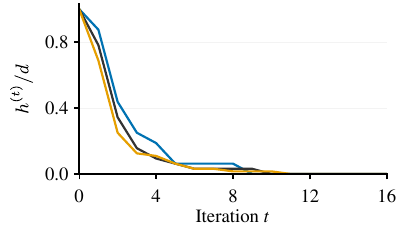}
\caption{$\max_{1\le i\le960}\min_{0\le s\le t}h^{(i,s)}/d$}\label{fig:quantiles-fptranslation-e4m3fn-tiny:e}
\end{subfigure}\hfill
\begin{subfigure}[t]{2.67in}\centering\vspace{0pt}
\includegraphics{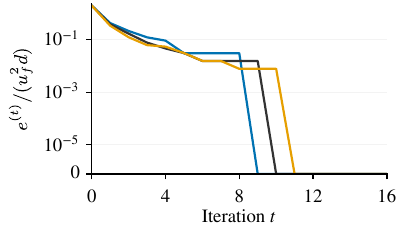}
\caption{$\max_{1\le i\le960}\min_{0\le s\le t}e^{(i,s)}/(u_f^2d)$}\label{fig:quantiles-fptranslation-e4m3fn-tiny:f}
\end{subfigure}\par\vspace{3pt}
\includegraphics{assets/additional_extensions_floating_translation_fp_quantiles_dimensions.pdf}\par
\caption[Additional pathwise statistics]{\input{tex/additional_extensions_base34_caption.tex}}
\label{fig:quantiles-fptranslation-e4m3fn-tiny}
\end{minipage}
\end{figure}

%% file: tex/additional_extensions_base35.tex
\begin{figure}[p]
\centering
\begin{minipage}{5.5in}
\centering
\begin{subfigure}[t]{2.67in}\centering\vspace{0pt}
\includegraphics{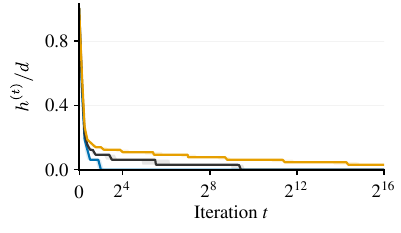}
\caption{5th percentile of $\{\min_{0\le s\le t}h^{(i,s)}/d\}_{i=1}^{960}$}\label{fig:quantiles-fptranslation-e4m3fn-quarter:a}
\end{subfigure}\hfill
\begin{subfigure}[t]{2.67in}\centering\vspace{0pt}
\includegraphics{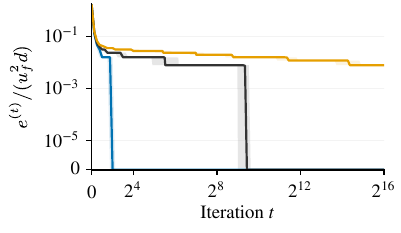}
\caption{5th percentile of $\{\min_{0\le s\le t}e^{(i,s)}/(u_f^2d)\}_{i=1}^{960}$}\label{fig:quantiles-fptranslation-e4m3fn-quarter:b}
\end{subfigure}\par\vspace{3pt}
\begin{subfigure}[t]{2.67in}\centering\vspace{0pt}
\includegraphics{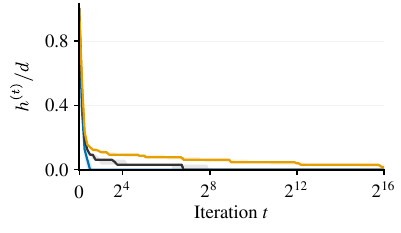}
\caption{1st percentile of $\{\min_{0\le s\le t}h^{(i,s)}/d\}_{i=1}^{960}$}\label{fig:quantiles-fptranslation-e4m3fn-quarter:c}
\end{subfigure}\hfill
\begin{subfigure}[t]{2.67in}\centering\vspace{0pt}
\includegraphics{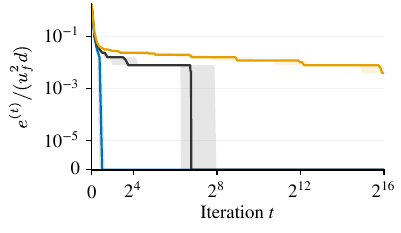}
\caption{1st percentile of $\{\min_{0\le s\le t}e^{(i,s)}/(u_f^2d)\}_{i=1}^{960}$}\label{fig:quantiles-fptranslation-e4m3fn-quarter:d}
\end{subfigure}\par\vspace{3pt}
\begin{subfigure}[t]{2.67in}\centering\vspace{0pt}
\includegraphics{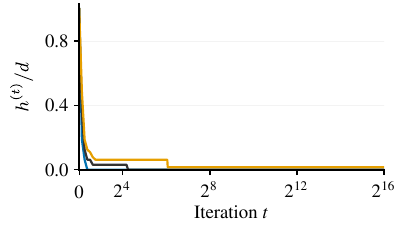}
\caption{$\min_{1\le i\le960}\min_{0\le s\le t}h^{(i,s)}/d$}\label{fig:quantiles-fptranslation-e4m3fn-quarter:e}
\end{subfigure}\hfill
\begin{subfigure}[t]{2.67in}\centering\vspace{0pt}
\includegraphics{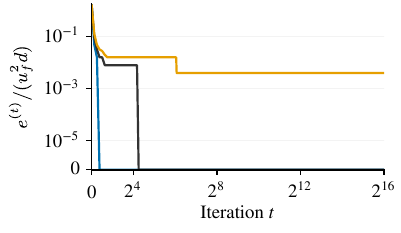}
\caption{$\min_{1\le i\le960}\min_{0\le s\le t}e^{(i,s)}/(u_f^2d)$}\label{fig:quantiles-fptranslation-e4m3fn-quarter:f}
\end{subfigure}\par\vspace{3pt}
\includegraphics{assets/additional_extensions_floating_translation_fp_quantiles_dimensions.pdf}\par
\caption[Additional pathwise statistics]{\input{tex/additional_extensions_base35_caption.tex}}
\label{fig:quantiles-fptranslation-e4m3fn-quarter}
\end{minipage}
\end{figure}

%% file: tex/additional_extensions_base36.tex
\begin{figure}[p]
\centering
\begin{minipage}{5.5in}
\centering
\begin{minipage}{1.75in}\centering $\varepsilon=0$\end{minipage}\hfill\begin{minipage}{1.75in}\centering $\varepsilon=1/(8d)$\end{minipage}\hfill\begin{minipage}{1.75in}\centering $\varepsilon=1/4$\end{minipage}\par\vspace{2pt}
\begin{subfigure}[t]{1.75in}\centering\vspace{0pt}
\includegraphics[width=1.75000000in]{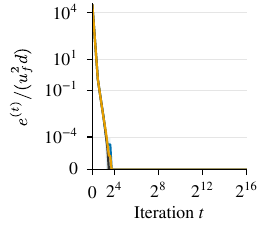}
\caption{$\varepsilon=0$: mean of $e^{(i,t)}/(u_f^2d)$}\label{fig:followup-floating-fp16:a}
\end{subfigure}\hfill
\begin{subfigure}[t]{1.75in}\centering\vspace{0pt}
\includegraphics[width=1.75000000in]{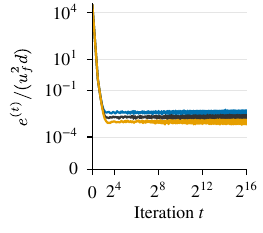}
\caption{$\varepsilon=1/(8d)$: mean of $e^{(i,t)}/(u_f^2d)$}\label{fig:followup-floating-fp16:b}
\end{subfigure}\hfill
\begin{subfigure}[t]{1.75in}\centering\vspace{0pt}
\includegraphics[width=1.75000000in]{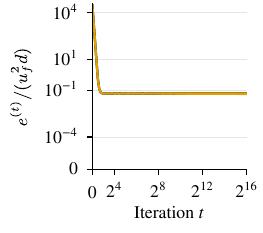}
\caption{$\varepsilon=1/4$: mean of $e^{(i,t)}/(u_f^2d)$}\label{fig:followup-floating-fp16:c}
\end{subfigure}\par\vspace{3pt}
\begin{subfigure}[t]{1.75in}\centering\vspace{0pt}
\includegraphics[width=1.75000000in]{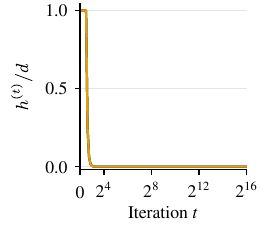}
\caption{$\varepsilon=0$: mean of $h^{(i,t)}/d$}\label{fig:followup-floating-fp16:d}
\end{subfigure}\hfill
\begin{subfigure}[t]{1.75in}\centering\vspace{0pt}
\includegraphics[width=1.75000000in]{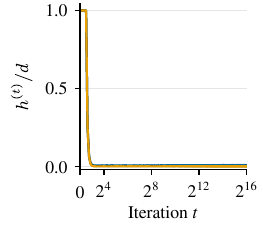}
\caption{$\varepsilon=1/(8d)$: mean of $h^{(i,t)}/d$}\label{fig:followup-floating-fp16:e}
\end{subfigure}\hfill
\begin{subfigure}[t]{1.75in}\centering\vspace{0pt}
\includegraphics[width=1.75000000in]{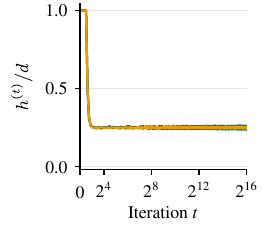}
\caption{$\varepsilon=1/4$: mean of $h^{(i,t)}/d$}\label{fig:followup-floating-fp16:f}
\end{subfigure}\par\vspace{3pt}
\begin{subfigure}[t]{1.75in}\centering\vspace{0pt}
\includegraphics[width=1.75000000in]{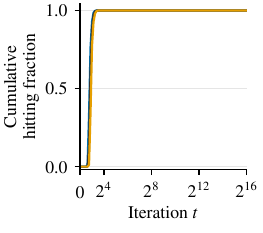}
\caption{$\varepsilon=0$: $|\{i:\tau^{(i)}\le t\}|/960$}\label{fig:followup-floating-fp16:g}
\end{subfigure}\hfill
\begin{subfigure}[t]{1.75in}\centering\vspace{0pt}
\includegraphics[width=1.75000000in]{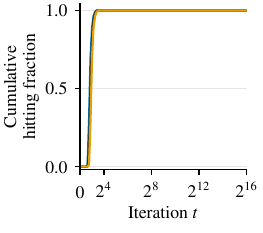}
\caption{$\varepsilon=1/(8d)$: $|\{i:\tau^{(i)}\le t\}|/960$}\label{fig:followup-floating-fp16:h}
\end{subfigure}\hfill
\begin{subfigure}[t]{1.75in}\centering\vspace{0pt}
\includegraphics[width=1.75000000in]{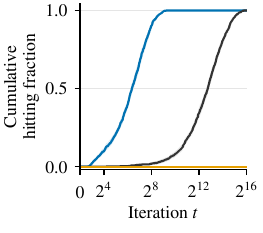}
\caption{$\varepsilon=1/4$: $|\{i:\tau^{(i)}\le t\}|/960$}\label{fig:followup-floating-fp16:i}
\end{subfigure}\par\vspace{3pt}
\includegraphics{assets/additional_extensions_revision_assets_fp_translation_dims.pdf}\par
\caption[Additional extension results]{\input{tex/additional_extensions_base36_caption.tex}}
\label{fig:followup-floating-fp16}
\end{minipage}
\end{figure}

%% file: tex/additional_extensions_base37.tex
\begin{figure}[p]
\centering
\begin{minipage}{5.5in}
\centering
\begin{subfigure}[t]{2.67in}\centering\vspace{0pt}
\includegraphics{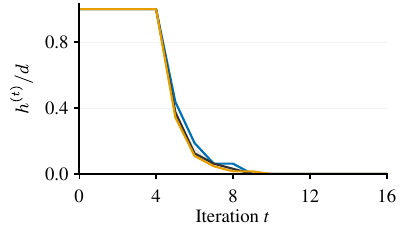}
\caption{95th percentile of $\{\min_{0\le s\le t}h^{(i,s)}/d\}_{i=1}^{960}$}\label{fig:quantiles-fptranslation-fp16-zero:a}
\end{subfigure}\hfill
\begin{subfigure}[t]{2.67in}\centering\vspace{0pt}
\includegraphics{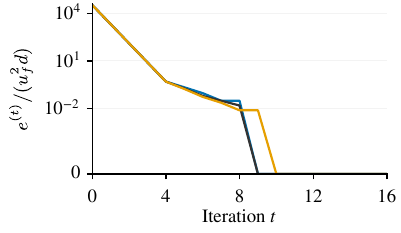}
\caption{95th percentile of $\{\min_{0\le s\le t}e^{(i,s)}/(u_f^2d)\}_{i=1}^{960}$}\label{fig:quantiles-fptranslation-fp16-zero:b}
\end{subfigure}\par\vspace{3pt}
\begin{subfigure}[t]{2.67in}\centering\vspace{0pt}
\includegraphics{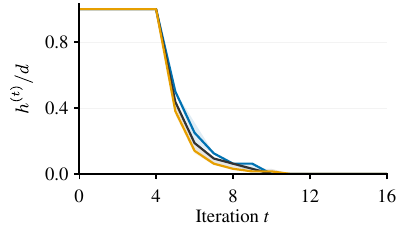}
\caption{99th percentile of $\{\min_{0\le s\le t}h^{(i,s)}/d\}_{i=1}^{960}$}\label{fig:quantiles-fptranslation-fp16-zero:c}
\end{subfigure}\hfill
\begin{subfigure}[t]{2.67in}\centering\vspace{0pt}
\includegraphics{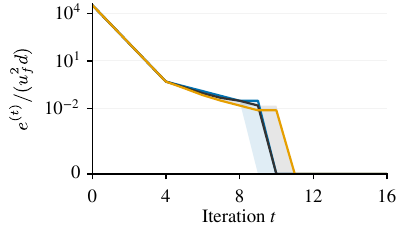}
\caption{99th percentile of $\{\min_{0\le s\le t}e^{(i,s)}/(u_f^2d)\}_{i=1}^{960}$}\label{fig:quantiles-fptranslation-fp16-zero:d}
\end{subfigure}\par\vspace{3pt}
\begin{subfigure}[t]{2.67in}\centering\vspace{0pt}
\includegraphics{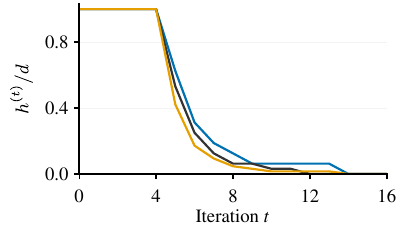}
\caption{$\max_{1\le i\le960}\min_{0\le s\le t}h^{(i,s)}/d$}\label{fig:quantiles-fptranslation-fp16-zero:e}
\end{subfigure}\hfill
\begin{subfigure}[t]{2.67in}\centering\vspace{0pt}
\includegraphics{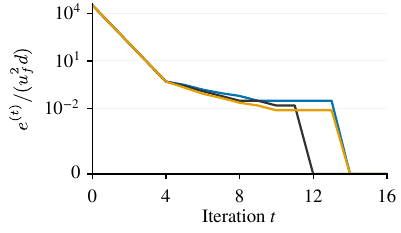}
\caption{$\max_{1\le i\le960}\min_{0\le s\le t}e^{(i,s)}/(u_f^2d)$}\label{fig:quantiles-fptranslation-fp16-zero:f}
\end{subfigure}\par\vspace{3pt}
\includegraphics{assets/additional_extensions_floating_translation_fp_quantiles_dimensions.pdf}\par
\caption[Additional pathwise statistics]{\input{tex/additional_extensions_base37_caption.tex}}
\label{fig:quantiles-fptranslation-fp16-zero}
\end{minipage}
\end{figure}

%% file: tex/additional_extensions_base38.tex
\begin{figure}[p]
\centering
\begin{minipage}{5.5in}
\centering
\begin{subfigure}[t]{2.67in}\centering\vspace{0pt}
\includegraphics{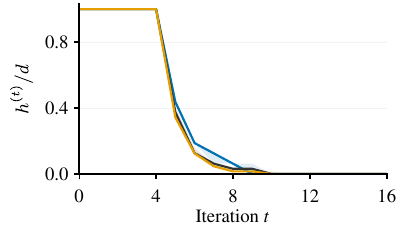}
\caption{95th percentile of $\{\min_{0\le s\le t}h^{(i,s)}/d\}_{i=1}^{960}$}\label{fig:quantiles-fptranslation-fp16-tiny:a}
\end{subfigure}\hfill
\begin{subfigure}[t]{2.67in}\centering\vspace{0pt}
\includegraphics{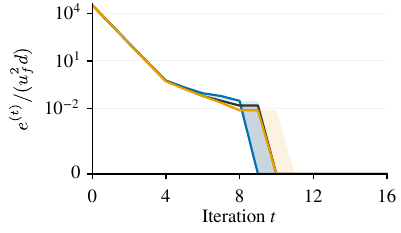}
\caption{95th percentile of $\{\min_{0\le s\le t}e^{(i,s)}/(u_f^2d)\}_{i=1}^{960}$}\label{fig:quantiles-fptranslation-fp16-tiny:b}
\end{subfigure}\par\vspace{3pt}
\begin{subfigure}[t]{2.67in}\centering\vspace{0pt}
\includegraphics{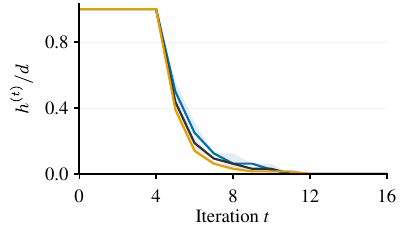}
\caption{99th percentile of $\{\min_{0\le s\le t}h^{(i,s)}/d\}_{i=1}^{960}$}\label{fig:quantiles-fptranslation-fp16-tiny:c}
\end{subfigure}\hfill
\begin{subfigure}[t]{2.67in}\centering\vspace{0pt}
\includegraphics{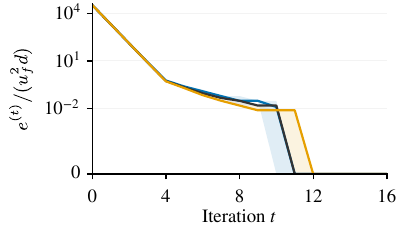}
\caption{99th percentile of $\{\min_{0\le s\le t}e^{(i,s)}/(u_f^2d)\}_{i=1}^{960}$}\label{fig:quantiles-fptranslation-fp16-tiny:d}
\end{subfigure}\par\vspace{3pt}
\begin{subfigure}[t]{2.67in}\centering\vspace{0pt}
\includegraphics{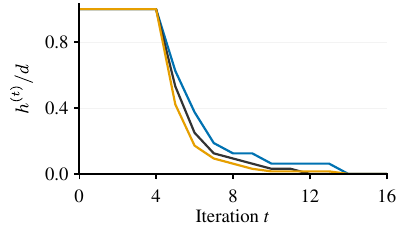}
\caption{$\max_{1\le i\le960}\min_{0\le s\le t}h^{(i,s)}/d$}\label{fig:quantiles-fptranslation-fp16-tiny:e}
\end{subfigure}\hfill
\begin{subfigure}[t]{2.67in}\centering\vspace{0pt}
\includegraphics{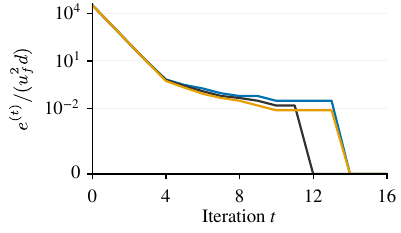}
\caption{$\max_{1\le i\le960}\min_{0\le s\le t}e^{(i,s)}/(u_f^2d)$}\label{fig:quantiles-fptranslation-fp16-tiny:f}
\end{subfigure}\par\vspace{3pt}
\includegraphics{assets/additional_extensions_floating_translation_fp_quantiles_dimensions.pdf}\par
\caption[Additional pathwise statistics]{\input{tex/additional_extensions_base38_caption.tex}}
\label{fig:quantiles-fptranslation-fp16-tiny}
\end{minipage}
\end{figure}

%% file: tex/additional_extensions_base39.tex
\begin{figure}[p]
\centering
\begin{minipage}{5.5in}
\centering
\begin{subfigure}[t]{2.67in}\centering\vspace{0pt}
\includegraphics{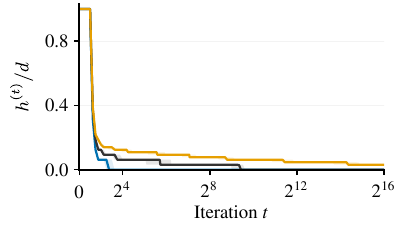}
\caption{5th percentile of $\{\min_{0\le s\le t}h^{(i,s)}/d\}_{i=1}^{960}$}\label{fig:quantiles-fptranslation-fp16-quarter:a}
\end{subfigure}\hfill
\begin{subfigure}[t]{2.67in}\centering\vspace{0pt}
\includegraphics{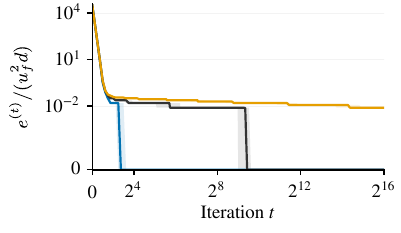}
\caption{5th percentile of $\{\min_{0\le s\le t}e^{(i,s)}/(u_f^2d)\}_{i=1}^{960}$}\label{fig:quantiles-fptranslation-fp16-quarter:b}
\end{subfigure}\par\vspace{3pt}
\begin{subfigure}[t]{2.67in}\centering\vspace{0pt}
\includegraphics{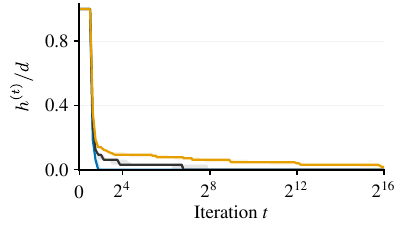}
\caption{1st percentile of $\{\min_{0\le s\le t}h^{(i,s)}/d\}_{i=1}^{960}$}\label{fig:quantiles-fptranslation-fp16-quarter:c}
\end{subfigure}\hfill
\begin{subfigure}[t]{2.67in}\centering\vspace{0pt}
\includegraphics{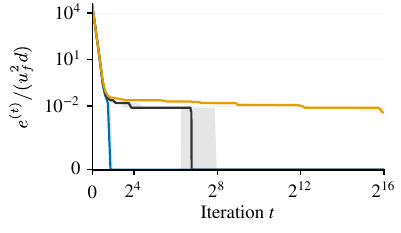}
\caption{1st percentile of $\{\min_{0\le s\le t}e^{(i,s)}/(u_f^2d)\}_{i=1}^{960}$}\label{fig:quantiles-fptranslation-fp16-quarter:d}
\end{subfigure}\par\vspace{3pt}
\begin{subfigure}[t]{2.67in}\centering\vspace{0pt}
\includegraphics{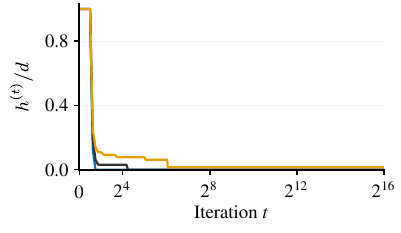}
\caption{$\min_{1\le i\le960}\min_{0\le s\le t}h^{(i,s)}/d$}\label{fig:quantiles-fptranslation-fp16-quarter:e}
\end{subfigure}\hfill
\begin{subfigure}[t]{2.67in}\centering\vspace{0pt}
\includegraphics{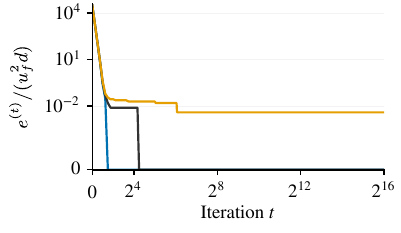}
\caption{$\min_{1\le i\le960}\min_{0\le s\le t}e^{(i,s)}/(u_f^2d)$}\label{fig:quantiles-fptranslation-fp16-quarter:f}
\end{subfigure}\par\vspace{3pt}
\includegraphics{assets/additional_extensions_floating_translation_fp_quantiles_dimensions.pdf}\par
\caption[Additional pathwise statistics]{\input{tex/additional_extensions_base39_caption.tex}}
\label{fig:quantiles-fptranslation-fp16-quarter}
\end{minipage}
\end{figure}

%% file: tex/additional_extensions_base41.tex
\begin{figure}[p]
\centering
\begin{minipage}{5.5in}
\centering
\begin{subfigure}[t]{2.67in}\centering\vspace{0pt}
\includegraphics{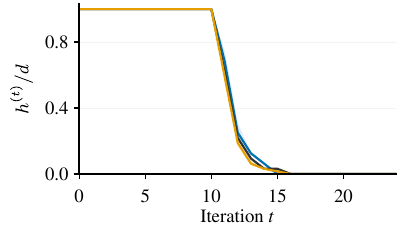}
\caption{95th percentile of $\{\min_{0\le s\le t}h^{(i,s)}/d\}_{i=1}^{960}$}\label{fig:quantiles-fptranslation-fp32-zero:a}
\end{subfigure}\hfill
\begin{subfigure}[t]{2.67in}\centering\vspace{0pt}
\includegraphics{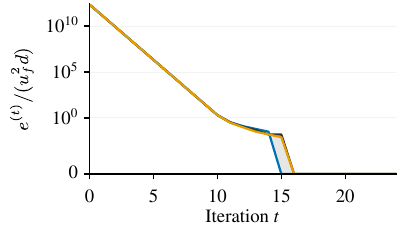}
\caption{95th percentile of $\{\min_{0\le s\le t}e^{(i,s)}/(u_f^2d)\}_{i=1}^{960}$}\label{fig:quantiles-fptranslation-fp32-zero:b}
\end{subfigure}\par\vspace{3pt}
\begin{subfigure}[t]{2.67in}\centering\vspace{0pt}
\includegraphics{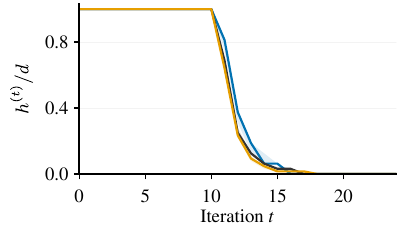}
\caption{99th percentile of $\{\min_{0\le s\le t}h^{(i,s)}/d\}_{i=1}^{960}$}\label{fig:quantiles-fptranslation-fp32-zero:c}
\end{subfigure}\hfill
\begin{subfigure}[t]{2.67in}\centering\vspace{0pt}
\includegraphics{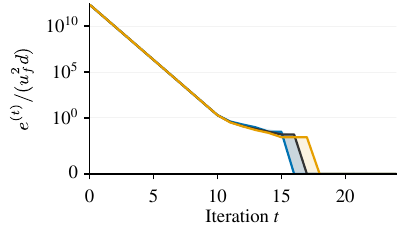}
\caption{99th percentile of $\{\min_{0\le s\le t}e^{(i,s)}/(u_f^2d)\}_{i=1}^{960}$}\label{fig:quantiles-fptranslation-fp32-zero:d}
\end{subfigure}\par\vspace{3pt}
\begin{subfigure}[t]{2.67in}\centering\vspace{0pt}
\includegraphics{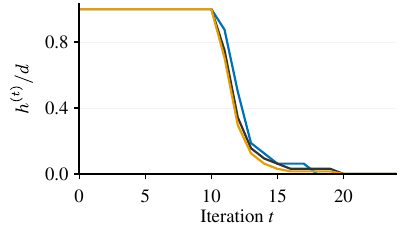}
\caption{$\max_{1\le i\le960}\min_{0\le s\le t}h^{(i,s)}/d$}\label{fig:quantiles-fptranslation-fp32-zero:e}
\end{subfigure}\hfill
\begin{subfigure}[t]{2.67in}\centering\vspace{0pt}
\includegraphics{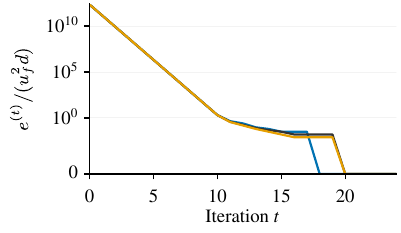}
\caption{$\max_{1\le i\le960}\min_{0\le s\le t}e^{(i,s)}/(u_f^2d)$}\label{fig:quantiles-fptranslation-fp32-zero:f}
\end{subfigure}\par\vspace{3pt}
\includegraphics{assets/additional_extensions_floating_translation_fp_quantiles_dimensions.pdf}\par
\caption[Additional pathwise statistics]{\input{tex/additional_extensions_base41_caption.tex}}
\label{fig:quantiles-fptranslation-fp32-zero}
\end{minipage}
\end{figure}

%% file: tex/additional_extensions_base42.tex
\begin{figure}[p]
\centering
\begin{minipage}{5.5in}
\centering
\begin{subfigure}[t]{2.67in}\centering\vspace{0pt}
\includegraphics{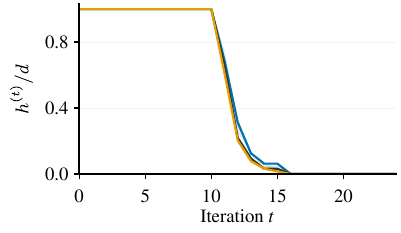}
\caption{95th percentile of $\{\min_{0\le s\le t}h^{(i,s)}/d\}_{i=1}^{960}$}\label{fig:quantiles-fptranslation-fp32-tiny:a}
\end{subfigure}\hfill
\begin{subfigure}[t]{2.67in}\centering\vspace{0pt}
\includegraphics{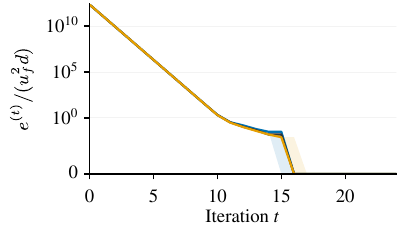}
\caption{95th percentile of $\{\min_{0\le s\le t}e^{(i,s)}/(u_f^2d)\}_{i=1}^{960}$}\label{fig:quantiles-fptranslation-fp32-tiny:b}
\end{subfigure}\par\vspace{3pt}
\begin{subfigure}[t]{2.67in}\centering\vspace{0pt}
\includegraphics{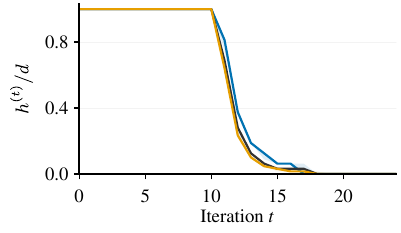}
\caption{99th percentile of $\{\min_{0\le s\le t}h^{(i,s)}/d\}_{i=1}^{960}$}\label{fig:quantiles-fptranslation-fp32-tiny:c}
\end{subfigure}\hfill
\begin{subfigure}[t]{2.67in}\centering\vspace{0pt}
\includegraphics{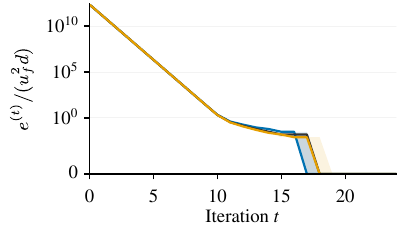}
\caption{99th percentile of $\{\min_{0\le s\le t}e^{(i,s)}/(u_f^2d)\}_{i=1}^{960}$}\label{fig:quantiles-fptranslation-fp32-tiny:d}
\end{subfigure}\par\vspace{3pt}
\begin{subfigure}[t]{2.67in}\centering\vspace{0pt}
\includegraphics{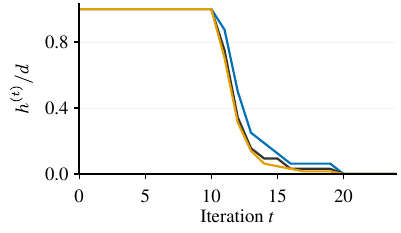}
\caption{$\max_{1\le i\le960}\min_{0\le s\le t}h^{(i,s)}/d$}\label{fig:quantiles-fptranslation-fp32-tiny:e}
\end{subfigure}\hfill
\begin{subfigure}[t]{2.67in}\centering\vspace{0pt}
\includegraphics{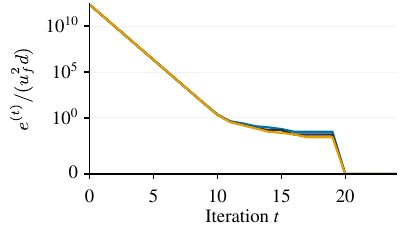}
\caption{$\max_{1\le i\le960}\min_{0\le s\le t}e^{(i,s)}/(u_f^2d)$}\label{fig:quantiles-fptranslation-fp32-tiny:f}
\end{subfigure}\par\vspace{3pt}
\includegraphics{assets/additional_extensions_floating_translation_fp_quantiles_dimensions.pdf}\par
\caption[Additional pathwise statistics]{\input{tex/additional_extensions_base42_caption.tex}}
\label{fig:quantiles-fptranslation-fp32-tiny}
\end{minipage}
\end{figure}

%% file: tex/additional_extensions_base43.tex
\begin{figure}[p]
\centering
\begin{minipage}{5.5in}
\centering
\begin{subfigure}[t]{2.67in}\centering\vspace{0pt}
\includegraphics{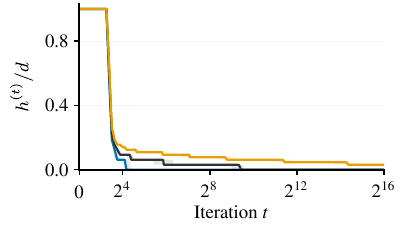}
\caption{5th percentile of $\{\min_{0\le s\le t}h^{(i,s)}/d\}_{i=1}^{960}$}\label{fig:quantiles-fptranslation-fp32-quarter:a}
\end{subfigure}\hfill
\begin{subfigure}[t]{2.67in}\centering\vspace{0pt}
\includegraphics{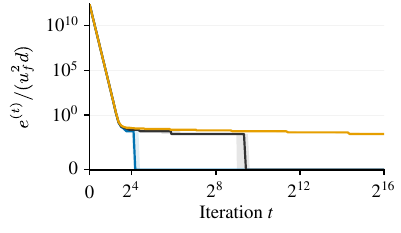}
\caption{5th percentile of $\{\min_{0\le s\le t}e^{(i,s)}/(u_f^2d)\}_{i=1}^{960}$}\label{fig:quantiles-fptranslation-fp32-quarter:b}
\end{subfigure}\par\vspace{3pt}
\begin{subfigure}[t]{2.67in}\centering\vspace{0pt}
\includegraphics{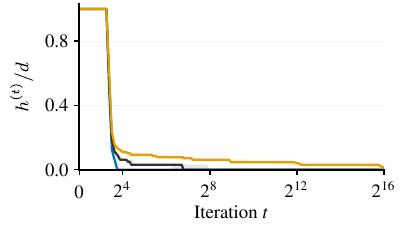}
\caption{1st percentile of $\{\min_{0\le s\le t}h^{(i,s)}/d\}_{i=1}^{960}$}\label{fig:quantiles-fptranslation-fp32-quarter:c}
\end{subfigure}\hfill
\begin{subfigure}[t]{2.67in}\centering\vspace{0pt}
\includegraphics{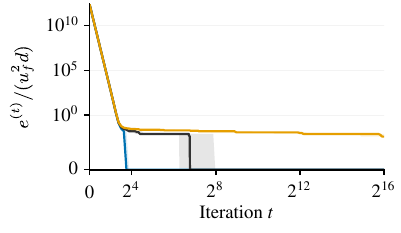}
\caption{1st percentile of $\{\min_{0\le s\le t}e^{(i,s)}/(u_f^2d)\}_{i=1}^{960}$}\label{fig:quantiles-fptranslation-fp32-quarter:d}
\end{subfigure}\par\vspace{3pt}
\begin{subfigure}[t]{2.67in}\centering\vspace{0pt}
\includegraphics{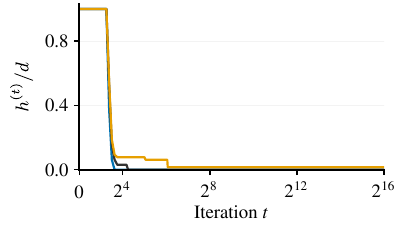}
\caption{$\min_{1\le i\le960}\min_{0\le s\le t}h^{(i,s)}/d$}\label{fig:quantiles-fptranslation-fp32-quarter:e}
\end{subfigure}\hfill
\begin{subfigure}[t]{2.67in}\centering\vspace{0pt}
\includegraphics{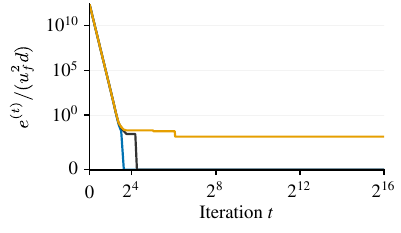}
\caption{$\min_{1\le i\le960}\min_{0\le s\le t}e^{(i,s)}/(u_f^2d)$}\label{fig:quantiles-fptranslation-fp32-quarter:f}
\end{subfigure}\par\vspace{3pt}
\includegraphics{assets/additional_extensions_floating_translation_fp_quantiles_dimensions.pdf}\par
\caption[Additional pathwise statistics]{\input{tex/additional_extensions_base43_caption.tex}}
\label{fig:quantiles-fptranslation-fp32-quarter}
\end{minipage}
\end{figure}

%% file: tex/smooth_nonquadratic.tex
\begin{figure}[p]
\centering
\begin{minipage}{5.5in}
\centering
\makebox[\linewidth][c]{%
\begin{minipage}{1.75in}\centering Logistic, $\lambda=0$\end{minipage}\hfill\begin{minipage}{1.75in}\centering Logistic, $\lambda=1/4$\end{minipage}\hfill\begin{minipage}{1.75in}\centering Cauchy, $\lambda=1/4$\end{minipage}}\par\vspace{3pt}
\begin{subfigure}[t]{1.75in}\centering\vspace{0pt}
\includegraphics[width=\linewidth]{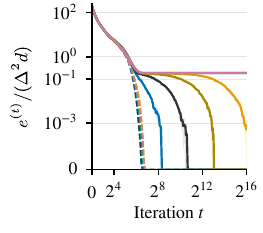}
\caption{Mean of $e^{(i,t)}/(\Delta^2d)$}\label{fig:qexp-controlled-smooth:mean-e:logistic_lambda0}
\end{subfigure}
\hfill
\begin{subfigure}[t]{1.75in}\centering\vspace{0pt}
\includegraphics[width=\linewidth]{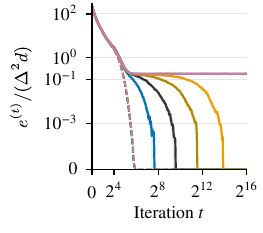}
\caption{Mean of $e^{(i,t)}/(\Delta^2d)$}\label{fig:qexp-controlled-smooth:mean-e:logistic_lambda025}
\end{subfigure}
\hfill
\begin{subfigure}[t]{1.75in}\centering\vspace{0pt}
\includegraphics[width=\linewidth]{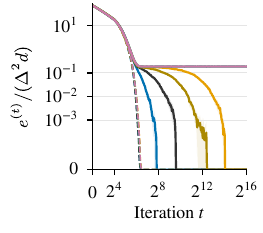}
\caption{Mean of $e^{(i,t)}/(\Delta^2d)$}\label{fig:qexp-controlled-smooth:mean-e:cauchy_lambda025}
\end{subfigure}
\par\vspace{3pt}
\begin{subfigure}[t]{1.75in}\centering\vspace{0pt}
\includegraphics[width=\linewidth]{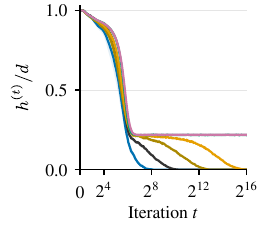}
\caption{Mean of $h^{(i,t)}/d$}\label{fig:qexp-controlled-smooth:mean-h:logistic_lambda0}
\end{subfigure}
\hfill
\begin{subfigure}[t]{1.75in}\centering\vspace{0pt}
\includegraphics[width=\linewidth]{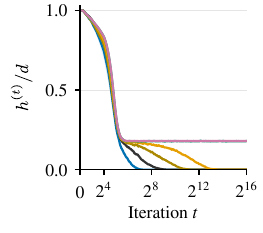}
\caption{Mean of $h^{(i,t)}/d$}\label{fig:qexp-controlled-smooth:mean-h:logistic_lambda025}
\end{subfigure}
\hfill
\begin{subfigure}[t]{1.75in}\centering\vspace{0pt}
\includegraphics[width=\linewidth]{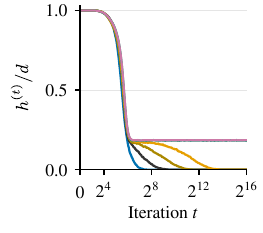}
\caption{Mean of $h^{(i,t)}/d$}\label{fig:qexp-controlled-smooth:mean-h:cauchy_lambda025}
\end{subfigure}
\par\vspace{3pt}
\begin{subfigure}[t]{1.75in}\centering\vspace{0pt}
\includegraphics[width=\linewidth]{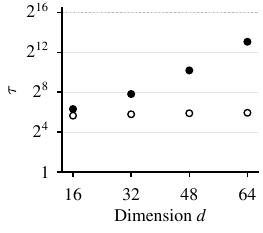}
\caption{Median of $\{\tau^{(i)}\}_{i=1}^{960}$}\label{fig:qexp-controlled-smooth:a}
\end{subfigure}
\hfill
\begin{subfigure}[t]{1.75in}\centering\vspace{0pt}
\includegraphics[width=\linewidth]{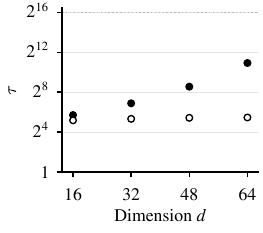}
\caption{Median of $\{\tau^{(i)}\}_{i=1}^{960}$}\label{fig:qexp-controlled-smooth:b}
\end{subfigure}
\hfill
\begin{subfigure}[t]{1.75in}\centering\vspace{0pt}
\includegraphics[width=\linewidth]{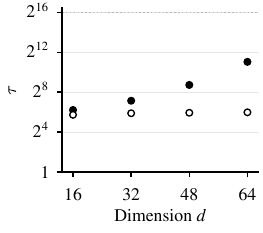}
\caption{Median of $\{\tau^{(i)}\}_{i=1}^{960}$}\label{fig:qexp-controlled-smooth:c}
\end{subfigure}
\par\vspace{3pt}
\includegraphics[width=\linewidth]{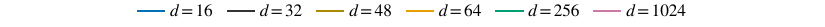}\par
\includegraphics[width=\linewidth]{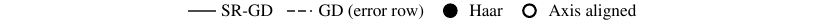}\par
\caption[Eigenbasis dependence for smooth non-quadratic objectives]{\input{tex/smooth_nonquadratic_caption_caption.tex}}
\label{fig:qexp-controlled-smooth}
\label{fig:exp-additional-nonquadratic-hamming}
\end{minipage}
\end{figure}

%% file: tex/followup_nonquadratic_controlled_identity_logistic_lam0.tex
\begin{figure}[p]
\centering\begin{minipage}{5.5in}
\centering
\makebox[\linewidth][c]{\begin{minipage}{1.75in}\centering $\varepsilon=0$\end{minipage}\hfill\begin{minipage}{1.75in}\centering $\varepsilon=1/(8d)$\end{minipage}\hfill\begin{minipage}{1.75in}\centering $\varepsilon=1/4$\end{minipage}}\par\vspace{2pt}
\begin{subfigure}[t]{1.75in}\centering\vspace{0pt}
\includegraphics[width=\linewidth]{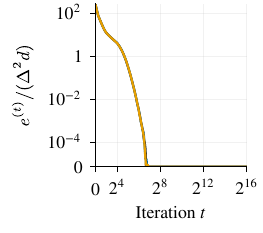}
\caption{$\varepsilon=0$: mean of $e^{(i,t)}/(\Delta^2d)$}\label{fig:controlled-identity-logistic-lam0:a}
\end{subfigure}\hfill
\begin{subfigure}[t]{1.75in}\centering\vspace{0pt}
\includegraphics[width=\linewidth]{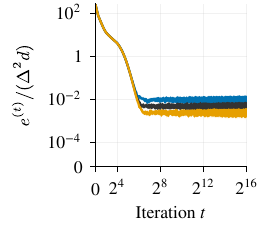}
\caption{$\varepsilon=1/(8d)$: mean of $e^{(i,t)}/(\Delta^2d)$}\label{fig:controlled-identity-logistic-lam0:b}
\end{subfigure}\hfill
\begin{subfigure}[t]{1.75in}\centering\vspace{0pt}
\includegraphics[width=\linewidth]{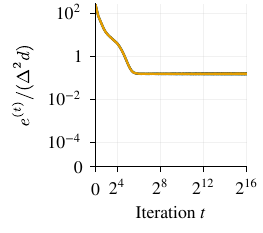}
\caption{$\varepsilon=1/4$: mean of $e^{(i,t)}/(\Delta^2d)$}\label{fig:controlled-identity-logistic-lam0:c}
\end{subfigure}
\par\vspace{3pt}
\begin{subfigure}[t]{1.75in}\centering\vspace{0pt}
\includegraphics[width=\linewidth]{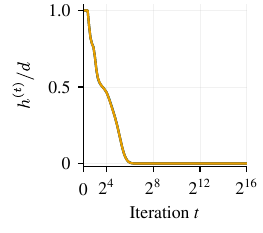}
\caption{$\varepsilon=0$: mean of $h^{(i,t)}/d$}\label{fig:controlled-identity-logistic-lam0:d}
\end{subfigure}\hfill
\begin{subfigure}[t]{1.75in}\centering\vspace{0pt}
\includegraphics[width=\linewidth]{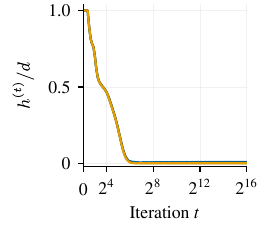}
\caption{$\varepsilon=1/(8d)$: mean of $h^{(i,t)}/d$}\label{fig:controlled-identity-logistic-lam0:e}
\end{subfigure}\hfill
\begin{subfigure}[t]{1.75in}\centering\vspace{0pt}
\includegraphics[width=\linewidth]{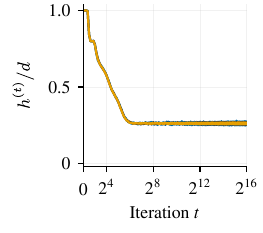}
\caption{$\varepsilon=1/4$: mean of $h^{(i,t)}/d$}\label{fig:controlled-identity-logistic-lam0:f}
\end{subfigure}
\par\vspace{3pt}
\begin{subfigure}[t]{1.75in}\centering\vspace{0pt}
\includegraphics[width=\linewidth]{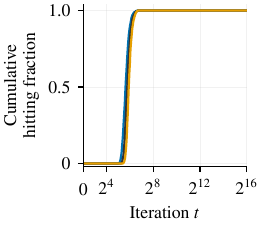}
\caption{$\varepsilon=0$: $|\{i:\tau^{(i)}\le t\}|/960$}\label{fig:controlled-identity-logistic-lam0:g}
\end{subfigure}\hfill
\begin{subfigure}[t]{1.75in}\centering\vspace{0pt}
\includegraphics[width=\linewidth]{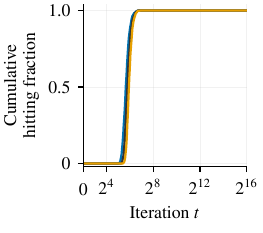}
\caption{$\varepsilon=1/(8d)$: $|\{i:\tau^{(i)}\le t\}|/960$}\label{fig:controlled-identity-logistic-lam0:h}
\end{subfigure}\hfill
\begin{subfigure}[t]{1.75in}\centering\vspace{0pt}
\includegraphics[width=\linewidth]{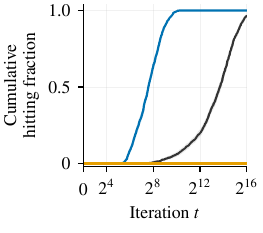}
\caption{$\varepsilon=1/4$: $|\{i:\tau^{(i)}\le t\}|/960$}\label{fig:controlled-identity-logistic-lam0:i}
\end{subfigure}
\par\vspace{3pt}
\includegraphics[width=5.5in]{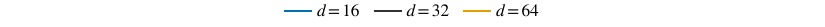}
\caption[Identity-coordinate nonquadratic translations]{$f=F_\varepsilon$ with $F_\varepsilon(\bfw)=f_{\rho,\bfI_d}(\bfw-\varepsilon\Delta\bfone)$ for the logistic loss and $\lambda=0$ and $\varepsilon=0$, $1/(8d)$, and $1/4$ (columns), $w_j^{(0)}=16\Delta(-1)^{j+1}$, and $\eta=12/95$, for which $\bfzero$ is the unique grid minimizer. Here, $e^{(i,t)}=f(\bfw^{(i,t)})-f^\star_{\mathcal W}$ is the optimization error. In (i), the curve for $d=64$ is zero and lies on the horizontal axis, since no trajectory hits $\bfzero$. Curves that reach zero continue along the horizontal axis. Shading shows pointwise $95\%$ confidence intervals.}\label{fig:controlled-identity-logistic-lam0}
\end{minipage}
\end{figure}

%% file: tex/followup_nonquadratic_controlled_identity_logistic_lam025.tex
\begin{figure}[p]
\centering\begin{minipage}{5.5in}
\centering
\makebox[\linewidth][c]{\begin{minipage}{1.75in}\centering $\varepsilon=0$\end{minipage}\hfill\begin{minipage}{1.75in}\centering $\varepsilon=1/(8d)$\end{minipage}\hfill\begin{minipage}{1.75in}\centering $\varepsilon=1/4$\end{minipage}}\par\vspace{2pt}
\begin{subfigure}[t]{1.75in}\centering\vspace{0pt}
\includegraphics[width=\linewidth]{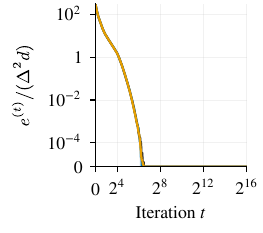}
\caption{$\varepsilon=0$: mean of $e^{(i,t)}/(\Delta^2d)$}\label{fig:controlled-identity-logistic-lam025:a}
\end{subfigure}\hfill
\begin{subfigure}[t]{1.75in}\centering\vspace{0pt}
\includegraphics[width=\linewidth]{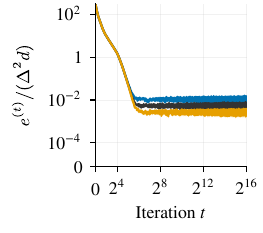}
\caption{$\varepsilon=1/(8d)$: mean of $e^{(i,t)}/(\Delta^2d)$}\label{fig:controlled-identity-logistic-lam025:b}
\end{subfigure}\hfill
\begin{subfigure}[t]{1.75in}\centering\vspace{0pt}
\includegraphics[width=\linewidth]{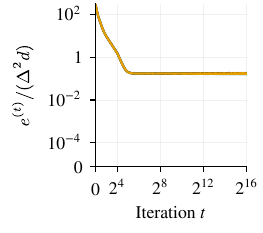}
\caption{$\varepsilon=1/4$: mean of $e^{(i,t)}/(\Delta^2d)$}\label{fig:controlled-identity-logistic-lam025:c}
\end{subfigure}
\par\vspace{3pt}
\begin{subfigure}[t]{1.75in}\centering\vspace{0pt}
\includegraphics[width=\linewidth]{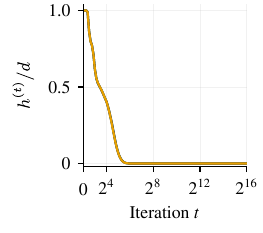}
\caption{$\varepsilon=0$: mean of $h^{(i,t)}/d$}\label{fig:controlled-identity-logistic-lam025:d}
\end{subfigure}\hfill
\begin{subfigure}[t]{1.75in}\centering\vspace{0pt}
\includegraphics[width=\linewidth]{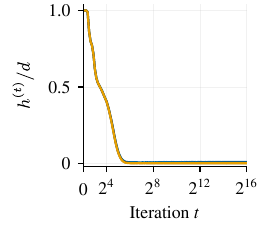}
\caption{$\varepsilon=1/(8d)$: mean of $h^{(i,t)}/d$}\label{fig:controlled-identity-logistic-lam025:e}
\end{subfigure}\hfill
\begin{subfigure}[t]{1.75in}\centering\vspace{0pt}
\includegraphics[width=\linewidth]{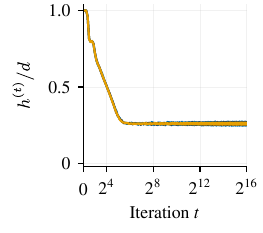}
\caption{$\varepsilon=1/4$: mean of $h^{(i,t)}/d$}\label{fig:controlled-identity-logistic-lam025:f}
\end{subfigure}
\par\vspace{3pt}
\begin{subfigure}[t]{1.75in}\centering\vspace{0pt}
\includegraphics[width=\linewidth]{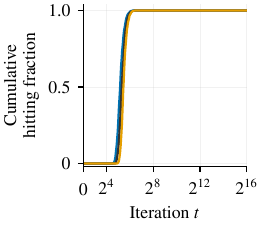}
\caption{$\varepsilon=0$: $|\{i:\tau^{(i)}\le t\}|/960$}\label{fig:controlled-identity-logistic-lam025:g}
\end{subfigure}\hfill
\begin{subfigure}[t]{1.75in}\centering\vspace{0pt}
\includegraphics[width=\linewidth]{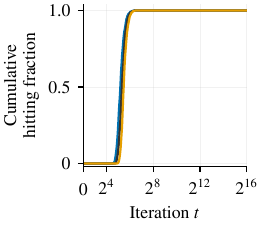}
\caption{$\varepsilon=1/(8d)$: $|\{i:\tau^{(i)}\le t\}|/960$}\label{fig:controlled-identity-logistic-lam025:h}
\end{subfigure}\hfill
\begin{subfigure}[t]{1.75in}\centering\vspace{0pt}
\includegraphics[width=\linewidth]{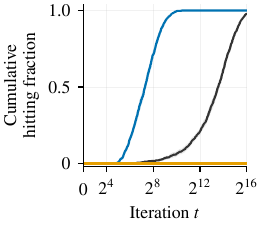}
\caption{$\varepsilon=1/4$: $|\{i:\tau^{(i)}\le t\}|/960$}\label{fig:controlled-identity-logistic-lam025:i}
\end{subfigure}
\par\vspace{3pt}
\includegraphics[width=5.5in]{assets/followup_nonquadratic_controlled_identity_dimension_legend.pdf}
\caption[Identity-coordinate nonquadratic translations]{$f=F_\varepsilon$ with $F_\varepsilon(\bfw)=f_{\rho,\bfI_d}(\bfw-\varepsilon\Delta\bfone)$ for the logistic loss and $\lambda=1/4$ and $\varepsilon=0$, $1/(8d)$, and $1/4$ (columns), $w_j^{(0)}=16\Delta(-1)^{j+1}$, and $\eta=12/95$, for which $\bfzero$ is the unique grid minimizer. Here, $e^{(i,t)}=f(\bfw^{(i,t)})-f^\star_{\mathcal W}$ is the optimization error. In (i), the curve for $d=64$ is zero and lies on the horizontal axis, since no trajectory hits $\bfzero$. Curves that reach zero continue along the horizontal axis. Shading shows pointwise $95\%$ confidence intervals.}\label{fig:controlled-identity-logistic-lam025}
\end{minipage}
\end{figure}

%% file: tex/followup_nonquadratic_controlled_identity_cauchy_lam025.tex
\begin{figure}[p]
\centering\begin{minipage}{5.5in}
\centering
\makebox[\linewidth][c]{\begin{minipage}{1.75in}\centering $\varepsilon=0$\end{minipage}\hfill\begin{minipage}{1.75in}\centering $\varepsilon=1/(8d)$\end{minipage}\hfill\begin{minipage}{1.75in}\centering $\varepsilon=1/4$\end{minipage}}\par\vspace{2pt}
\begin{subfigure}[t]{1.75in}\centering\vspace{0pt}
\includegraphics[width=\linewidth]{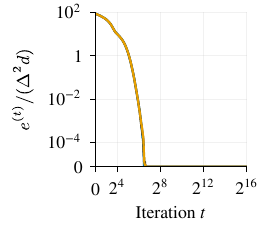}
\caption{$\varepsilon=0$: mean of $e^{(i,t)}/(\Delta^2d)$}\label{fig:controlled-identity-cauchy-lam025:a}
\end{subfigure}\hfill
\begin{subfigure}[t]{1.75in}\centering\vspace{0pt}
\includegraphics[width=\linewidth]{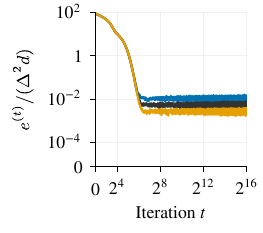}
\caption{$\varepsilon=1/(8d)$: mean of $e^{(i,t)}/(\Delta^2d)$}\label{fig:controlled-identity-cauchy-lam025:b}
\end{subfigure}\hfill
\begin{subfigure}[t]{1.75in}\centering\vspace{0pt}
\includegraphics[width=\linewidth]{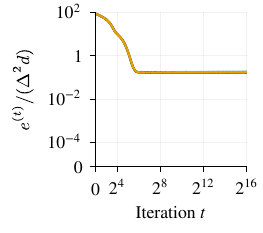}
\caption{$\varepsilon=1/4$: mean of $e^{(i,t)}/(\Delta^2d)$}\label{fig:controlled-identity-cauchy-lam025:c}
\end{subfigure}
\par\vspace{3pt}
\begin{subfigure}[t]{1.75in}\centering\vspace{0pt}
\includegraphics[width=\linewidth]{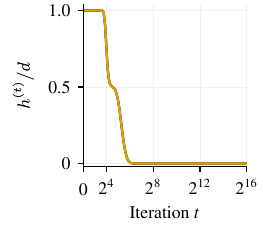}
\caption{$\varepsilon=0$: mean of $h^{(i,t)}/d$}\label{fig:controlled-identity-cauchy-lam025:d}
\end{subfigure}\hfill
\begin{subfigure}[t]{1.75in}\centering\vspace{0pt}
\includegraphics[width=\linewidth]{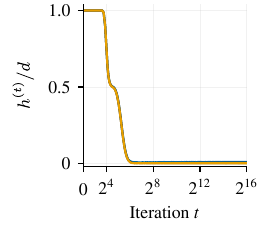}
\caption{$\varepsilon=1/(8d)$: mean of $h^{(i,t)}/d$}\label{fig:controlled-identity-cauchy-lam025:e}
\end{subfigure}\hfill
\begin{subfigure}[t]{1.75in}\centering\vspace{0pt}
\includegraphics[width=\linewidth]{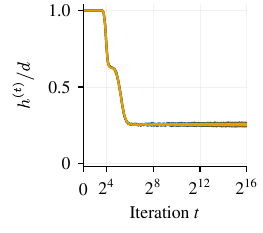}
\caption{$\varepsilon=1/4$: mean of $h^{(i,t)}/d$}\label{fig:controlled-identity-cauchy-lam025:f}
\end{subfigure}
\par\vspace{3pt}
\begin{subfigure}[t]{1.75in}\centering\vspace{0pt}
\includegraphics[width=\linewidth]{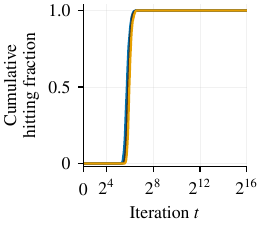}
\caption{$\varepsilon=0$: $|\{i:\tau^{(i)}\le t\}|/960$}\label{fig:controlled-identity-cauchy-lam025:g}
\end{subfigure}\hfill
\begin{subfigure}[t]{1.75in}\centering\vspace{0pt}
\includegraphics[width=\linewidth]{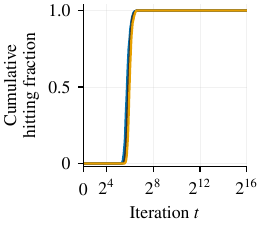}
\caption{$\varepsilon=1/(8d)$: $|\{i:\tau^{(i)}\le t\}|/960$}\label{fig:controlled-identity-cauchy-lam025:h}
\end{subfigure}\hfill
\begin{subfigure}[t]{1.75in}\centering\vspace{0pt}
\includegraphics[width=\linewidth]{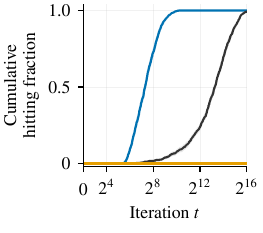}
\caption{$\varepsilon=1/4$: $|\{i:\tau^{(i)}\le t\}|/960$}\label{fig:controlled-identity-cauchy-lam025:i}
\end{subfigure}
\par\vspace{3pt}
\includegraphics[width=5.5in]{assets/followup_nonquadratic_controlled_identity_dimension_legend.pdf}
\caption[Identity-coordinate nonquadratic translations]{$f=F_\varepsilon$ with $F_\varepsilon(\bfw)=f_{\rho,\bfI_d}(\bfw-\varepsilon\Delta\bfone)$ for the Cauchy loss and $\lambda=1/4$ and $\varepsilon=0$, $1/(8d)$, and $1/4$ (columns), $w_j^{(0)}=16\Delta(-1)^{j+1}$, and $\eta=12/95$, for which $\bfzero$ is the unique grid minimizer. Here, $e^{(i,t)}=f(\bfw^{(i,t)})-f^\star_{\mathcal W}$ is the optimization error. In (i), the curve for $d=64$ is zero and lies on the horizontal axis, since no trajectory hits $\bfzero$. Curves that reach zero continue along the horizontal axis. Shading shows pointwise $95\%$ confidence intervals.}\label{fig:controlled-identity-cauchy-lam025}
\end{minipage}
\end{figure}

%% file: tex/additional_original_nonquadratic.tex
\begin{figure}[p]
\centering
\begin{subfigure}[t]{1.75in}
\centering
\includegraphics{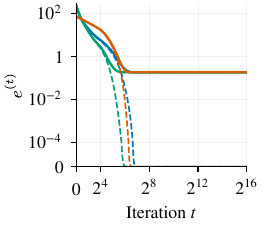}
\caption{Mean of $e^{(i,t)}$, $d=1024$}\label{fig:exp-original-nonquadratic-summaries:raw-error}
\end{subfigure}
\hfill
\begin{subfigure}[t]{1.75in}
\centering
\includegraphics{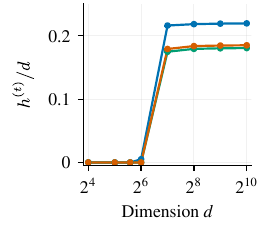}
\caption{Mean of $\frac2T\sum_{T/2<t\le T}h^{(i,t)}/d$}\label{fig:exp-original-nonquadratic-summaries:hamming}
\end{subfigure}
\hfill
\begin{subfigure}[t]{1.75in}
\centering
\includegraphics{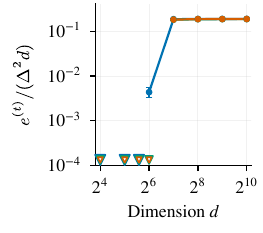}
\caption{Mean of $\frac2T\sum_{T/2<t\le T}e^{(i,t)}/(\Delta^2d)$}\label{fig:exp-original-nonquadratic-summaries:error}
\end{subfigure}
\par\vspace{4pt}
\includegraphics{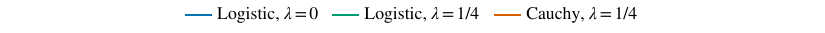}\par
\caption[Nonquadratic errors and averages across dimensions]{$f_{\rho,\mathbf Q}$ with a Haar-random $\mathbf Q$ for the three objectives of \cref{fig:qexp-controlled-smooth}, $w_j^{(0)}=16\Delta(-1)^{j+1}$, and $\eta=12/95$. Here, $e^{(i,t)}=f(\bfw^{(i,t)})-f^\star_{\mathcal W}$ is the optimization error. (a) shows the mean optimization error in original units at $d=1024$, where dashed curves show GD, and (b) and (c) show the means over the last $T/2$ iterations as functions of $d$. Downward triangles mark means that are exactly zero. The dashed curves continue along the horizontal axis after they reach zero. Shading and error bars show $95\%$ confidence intervals.}
\label{fig:exp-original-nonquadratic-summaries}
\end{figure}

%% file: tex/additional_extensions_nonquadratic.tex
\input{tex/additional_extensions_base45.tex}

\input{tex/additional_extensions_base46.tex}

\input{tex/additional_extensions_base47.tex}

\input{tex/additional_extensions_base48.tex}

\input{tex/additional_extensions_base49.tex}

\input{tex/additional_extensions_base50.tex}

%% file: tex/additional_extensions_base45.tex
\begin{figure}[p]
\centering
\begin{minipage}{5.5in}
\centering
\begin{subfigure}[t]{2.67in}\centering\vspace{0pt}
\includegraphics{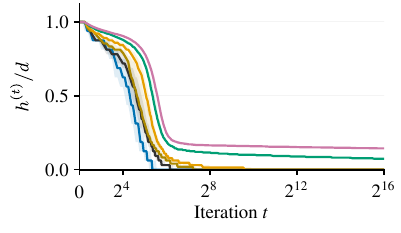}
\caption{5th percentile of $\{\min_{0\le s\le t}h^{(i,s)}/d\}_{i=1}^{960}$}\label{fig:quantiles-controlled-logistic-lam0-main:a}
\end{subfigure}\hfill
\begin{subfigure}[t]{2.67in}\centering\vspace{0pt}
\includegraphics{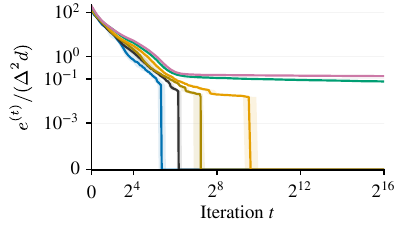}
\caption{5th percentile of $\{\min_{0\le s\le t}e^{(i,s)}/(\Delta^2d)\}_{i=1}^{960}$}\label{fig:quantiles-controlled-logistic-lam0-main:b}
\end{subfigure}\par\vspace{3pt}
\begin{subfigure}[t]{2.67in}\centering\vspace{0pt}
\includegraphics{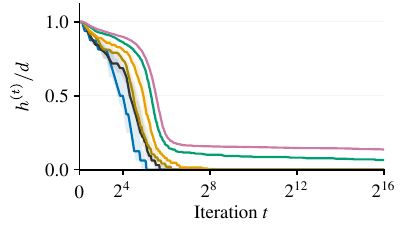}
\caption{1st percentile of $\{\min_{0\le s\le t}h^{(i,s)}/d\}_{i=1}^{960}$}\label{fig:quantiles-controlled-logistic-lam0-main:c}
\end{subfigure}\hfill
\begin{subfigure}[t]{2.67in}\centering\vspace{0pt}
\includegraphics{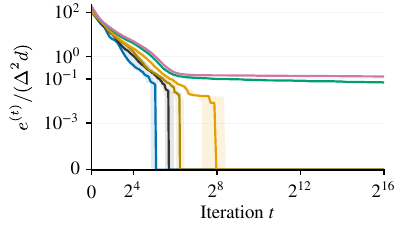}
\caption{1st percentile of $\{\min_{0\le s\le t}e^{(i,s)}/(\Delta^2d)\}_{i=1}^{960}$}\label{fig:quantiles-controlled-logistic-lam0-main:d}
\end{subfigure}\par\vspace{3pt}
\begin{subfigure}[t]{2.67in}\centering\vspace{0pt}
\includegraphics{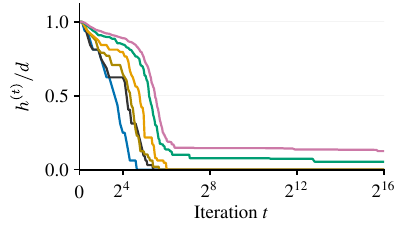}
\caption{$\min_{1\le i\le960}\min_{0\le s\le t}h^{(i,s)}/d$}\label{fig:quantiles-controlled-logistic-lam0-main:e}
\end{subfigure}\hfill
\begin{subfigure}[t]{2.67in}\centering\vspace{0pt}
\includegraphics{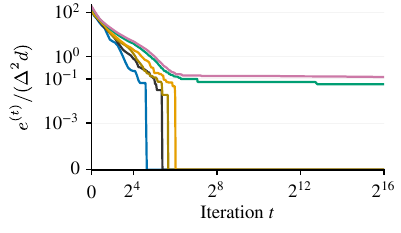}
\caption{$\min_{1\le i\le960}\min_{0\le s\le t}e^{(i,s)}/(\Delta^2d)$}\label{fig:quantiles-controlled-logistic-lam0-main:f}
\end{subfigure}\par\vspace{3pt}
\includegraphics{assets/additional_extensions_fullrank_dimensions_legend.pdf}\par
\caption[Additional pathwise statistics]{\input{tex/additional_extensions_base45_caption.tex}}
\label{fig:quantiles-controlled-logistic-lam0-main}
\end{minipage}
\end{figure}

%% file: tex/additional_extensions_base46.tex
\begin{figure}[p]
\centering
\begin{minipage}{5.5in}
\centering
\begin{subfigure}[t]{2.67in}\centering\vspace{0pt}
\includegraphics{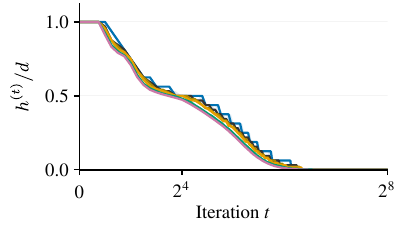}
\caption{95th percentile of $\{\min_{0\le s\le t}h^{(i,s)}/d\}_{i=1}^{960}$}\label{fig:quantiles-controlled-logistic-lam0-reference:a}
\end{subfigure}\hfill
\begin{subfigure}[t]{2.67in}\centering\vspace{0pt}
\includegraphics{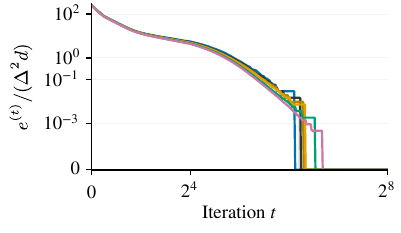}
\caption{95th percentile of $\{\min_{0\le s\le t}e^{(i,s)}/(\Delta^2d)\}_{i=1}^{960}$}\label{fig:quantiles-controlled-logistic-lam0-reference:b}
\end{subfigure}\par\vspace{3pt}
\begin{subfigure}[t]{2.67in}\centering\vspace{0pt}
\includegraphics{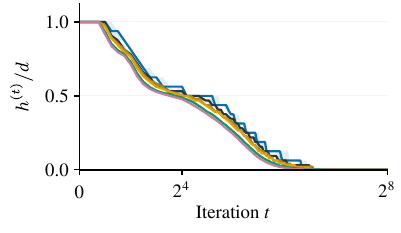}
\caption{99th percentile of $\{\min_{0\le s\le t}h^{(i,s)}/d\}_{i=1}^{960}$}\label{fig:quantiles-controlled-logistic-lam0-reference:c}
\end{subfigure}\hfill
\begin{subfigure}[t]{2.67in}\centering\vspace{0pt}
\includegraphics{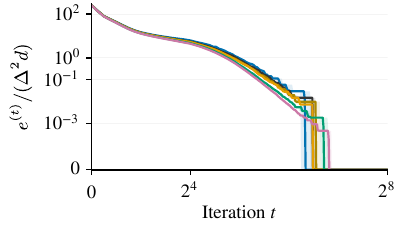}
\caption{99th percentile of $\{\min_{0\le s\le t}e^{(i,s)}/(\Delta^2d)\}_{i=1}^{960}$}\label{fig:quantiles-controlled-logistic-lam0-reference:d}
\end{subfigure}\par\vspace{3pt}
\begin{subfigure}[t]{2.67in}\centering\vspace{0pt}
\includegraphics{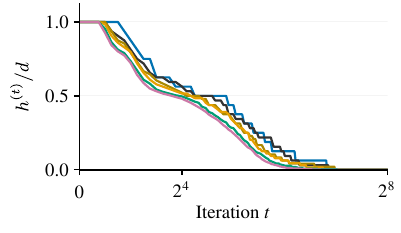}
\caption{$\max_{1\le i\le960}\min_{0\le s\le t}h^{(i,s)}/d$}\label{fig:quantiles-controlled-logistic-lam0-reference:e}
\end{subfigure}\hfill
\begin{subfigure}[t]{2.67in}\centering\vspace{0pt}
\includegraphics{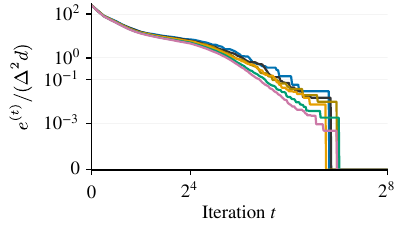}
\caption{$\max_{1\le i\le960}\min_{0\le s\le t}e^{(i,s)}/(\Delta^2d)$}\label{fig:quantiles-controlled-logistic-lam0-reference:f}
\end{subfigure}\par\vspace{3pt}
\includegraphics{assets/additional_extensions_fullrank_dimensions_legend.pdf}\par
\caption[Additional pathwise statistics]{\input{tex/additional_extensions_base46_caption.tex}}
\label{fig:quantiles-controlled-logistic-lam0-reference}
\end{minipage}
\end{figure}

%% file: tex/additional_extensions_base47.tex
\begin{figure}[p]
\centering
\begin{minipage}{5.5in}
\centering
\begin{subfigure}[t]{2.67in}\centering\vspace{0pt}
\includegraphics{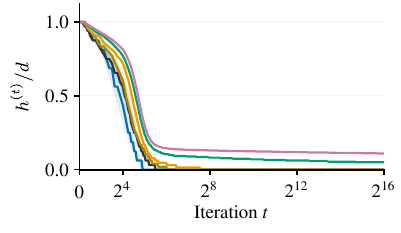}
\caption{5th percentile of $\{\min_{0\le s\le t}h^{(i,s)}/d\}_{i=1}^{960}$}\label{fig:quantiles-controlled-logistic-lam025-main:a}
\end{subfigure}\hfill
\begin{subfigure}[t]{2.67in}\centering\vspace{0pt}
\includegraphics{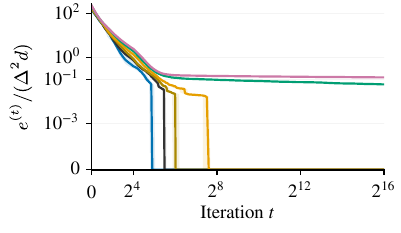}
\caption{5th percentile of $\{\min_{0\le s\le t}e^{(i,s)}/(\Delta^2d)\}_{i=1}^{960}$}\label{fig:quantiles-controlled-logistic-lam025-main:b}
\end{subfigure}\par\vspace{3pt}
\begin{subfigure}[t]{2.67in}\centering\vspace{0pt}
\includegraphics{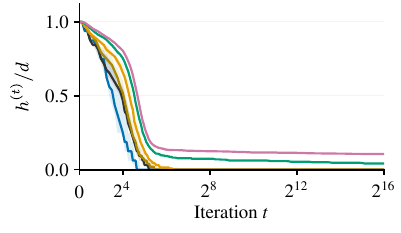}
\caption{1st percentile of $\{\min_{0\le s\le t}h^{(i,s)}/d\}_{i=1}^{960}$}\label{fig:quantiles-controlled-logistic-lam025-main:c}
\end{subfigure}\hfill
\begin{subfigure}[t]{2.67in}\centering\vspace{0pt}
\includegraphics{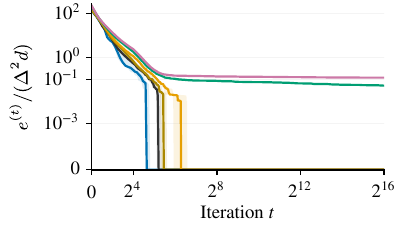}
\caption{1st percentile of $\{\min_{0\le s\le t}e^{(i,s)}/(\Delta^2d)\}_{i=1}^{960}$}\label{fig:quantiles-controlled-logistic-lam025-main:d}
\end{subfigure}\par\vspace{3pt}
\begin{subfigure}[t]{2.67in}\centering\vspace{0pt}
\includegraphics{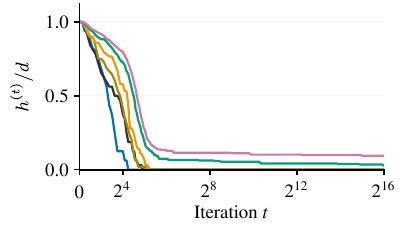}
\caption{$\min_{1\le i\le960}\min_{0\le s\le t}h^{(i,s)}/d$}\label{fig:quantiles-controlled-logistic-lam025-main:e}
\end{subfigure}\hfill
\begin{subfigure}[t]{2.67in}\centering\vspace{0pt}
\includegraphics{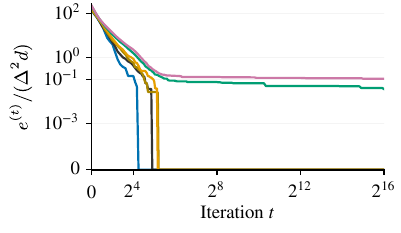}
\caption{$\min_{1\le i\le960}\min_{0\le s\le t}e^{(i,s)}/(\Delta^2d)$}\label{fig:quantiles-controlled-logistic-lam025-main:f}
\end{subfigure}\par\vspace{3pt}
\includegraphics{assets/additional_extensions_fullrank_dimensions_legend.pdf}\par
\caption[Additional pathwise statistics]{\input{tex/additional_extensions_base47_caption.tex}}
\label{fig:quantiles-controlled-logistic-lam025-main}
\end{minipage}
\end{figure}

%% file: tex/additional_extensions_base48.tex
\begin{figure}[p]
\centering
\begin{minipage}{5.5in}
\centering
\begin{subfigure}[t]{2.67in}\centering\vspace{0pt}
\includegraphics{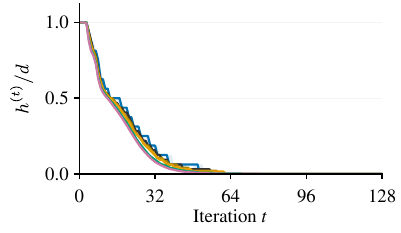}
\caption{95th percentile of $\{\min_{0\le s\le t}h^{(i,s)}/d\}_{i=1}^{960}$}\label{fig:quantiles-controlled-logistic-lam025-reference:a}
\end{subfigure}\hfill
\begin{subfigure}[t]{2.67in}\centering\vspace{0pt}
\includegraphics{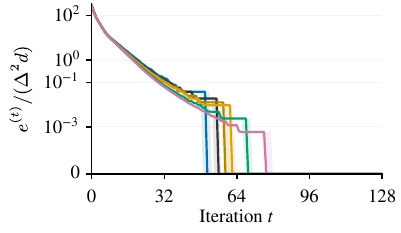}
\caption{95th percentile of $\{\min_{0\le s\le t}e^{(i,s)}/(\Delta^2d)\}_{i=1}^{960}$}\label{fig:quantiles-controlled-logistic-lam025-reference:b}
\end{subfigure}\par\vspace{3pt}
\begin{subfigure}[t]{2.67in}\centering\vspace{0pt}
\includegraphics{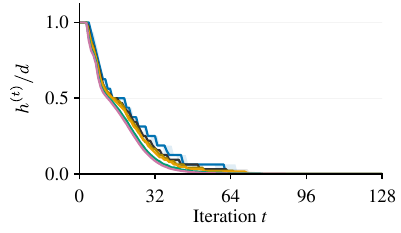}
\caption{99th percentile of $\{\min_{0\le s\le t}h^{(i,s)}/d\}_{i=1}^{960}$}\label{fig:quantiles-controlled-logistic-lam025-reference:c}
\end{subfigure}\hfill
\begin{subfigure}[t]{2.67in}\centering\vspace{0pt}
\includegraphics{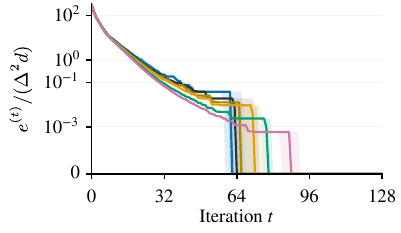}
\caption{99th percentile of $\{\min_{0\le s\le t}e^{(i,s)}/(\Delta^2d)\}_{i=1}^{960}$}\label{fig:quantiles-controlled-logistic-lam025-reference:d}
\end{subfigure}\par\vspace{3pt}
\begin{subfigure}[t]{2.67in}\centering\vspace{0pt}
\includegraphics{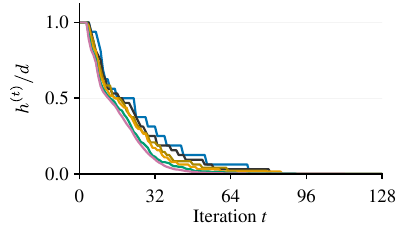}
\caption{$\max_{1\le i\le960}\min_{0\le s\le t}h^{(i,s)}/d$}\label{fig:quantiles-controlled-logistic-lam025-reference:e}
\end{subfigure}\hfill
\begin{subfigure}[t]{2.67in}\centering\vspace{0pt}
\includegraphics{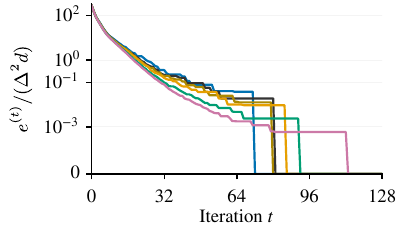}
\caption{$\max_{1\le i\le960}\min_{0\le s\le t}e^{(i,s)}/(\Delta^2d)$}\label{fig:quantiles-controlled-logistic-lam025-reference:f}
\end{subfigure}\par\vspace{3pt}
\includegraphics{assets/additional_extensions_fullrank_dimensions_legend.pdf}\par
\caption[Additional pathwise statistics]{\input{tex/additional_extensions_base48_caption.tex}}
\label{fig:quantiles-controlled-logistic-lam025-reference}
\end{minipage}
\end{figure}

%% file: tex/additional_extensions_base49.tex
\begin{figure}[p]
\centering
\begin{minipage}{5.5in}
\centering
\begin{subfigure}[t]{2.67in}\centering\vspace{0pt}
\includegraphics{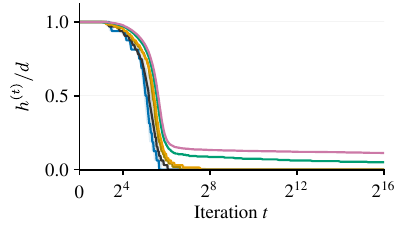}
\caption{5th percentile of $\{\min_{0\le s\le t}h^{(i,s)}/d\}_{i=1}^{960}$}\label{fig:quantiles-controlled-cauchy-lam025-main:a}
\end{subfigure}\hfill
\begin{subfigure}[t]{2.67in}\centering\vspace{0pt}
\includegraphics{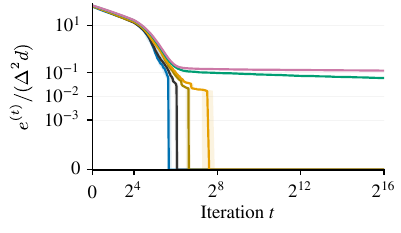}
\caption{5th percentile of $\{\min_{0\le s\le t}e^{(i,s)}/(\Delta^2d)\}_{i=1}^{960}$}\label{fig:quantiles-controlled-cauchy-lam025-main:b}
\end{subfigure}\par\vspace{3pt}
\begin{subfigure}[t]{2.67in}\centering\vspace{0pt}
\includegraphics{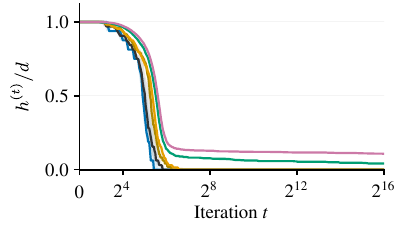}
\caption{1st percentile of $\{\min_{0\le s\le t}h^{(i,s)}/d\}_{i=1}^{960}$}\label{fig:quantiles-controlled-cauchy-lam025-main:c}
\end{subfigure}\hfill
\begin{subfigure}[t]{2.67in}\centering\vspace{0pt}
\includegraphics{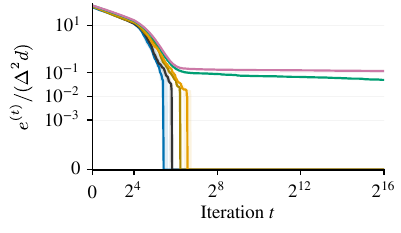}
\caption{1st percentile of $\{\min_{0\le s\le t}e^{(i,s)}/(\Delta^2d)\}_{i=1}^{960}$}\label{fig:quantiles-controlled-cauchy-lam025-main:d}
\end{subfigure}\par\vspace{3pt}
\begin{subfigure}[t]{2.67in}\centering\vspace{0pt}
\includegraphics{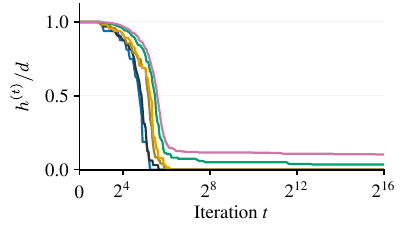}
\caption{$\min_{1\le i\le960}\min_{0\le s\le t}h^{(i,s)}/d$}\label{fig:quantiles-controlled-cauchy-lam025-main:e}
\end{subfigure}\hfill
\begin{subfigure}[t]{2.67in}\centering\vspace{0pt}
\includegraphics{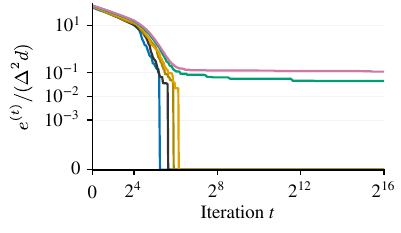}
\caption{$\min_{1\le i\le960}\min_{0\le s\le t}e^{(i,s)}/(\Delta^2d)$}\label{fig:quantiles-controlled-cauchy-lam025-main:f}
\end{subfigure}\par\vspace{3pt}
\includegraphics{assets/additional_extensions_fullrank_dimensions_legend.pdf}\par
\caption[Additional pathwise statistics]{\input{tex/additional_extensions_base49_caption.tex}}
\label{fig:quantiles-controlled-cauchy-lam025-main}
\end{minipage}
\end{figure}

%% file: tex/additional_extensions_base50.tex
\begin{figure}[p]
\centering
\begin{minipage}{5.5in}
\centering
\begin{subfigure}[t]{2.67in}\centering\vspace{0pt}
\includegraphics{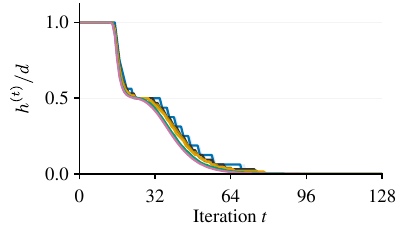}
\caption{95th percentile of $\{\min_{0\le s\le t}h^{(i,s)}/d\}_{i=1}^{960}$}\label{fig:quantiles-controlled-cauchy-lam025-reference:a}
\end{subfigure}\hfill
\begin{subfigure}[t]{2.67in}\centering\vspace{0pt}
\includegraphics{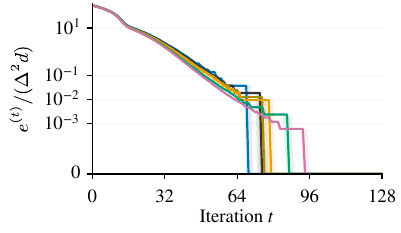}
\caption{95th percentile of $\{\min_{0\le s\le t}e^{(i,s)}/(\Delta^2d)\}_{i=1}^{960}$}\label{fig:quantiles-controlled-cauchy-lam025-reference:b}
\end{subfigure}\par\vspace{3pt}
\begin{subfigure}[t]{2.67in}\centering\vspace{0pt}
\includegraphics{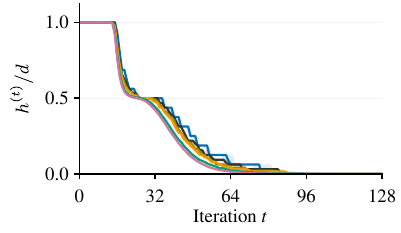}
\caption{99th percentile of $\{\min_{0\le s\le t}h^{(i,s)}/d\}_{i=1}^{960}$}\label{fig:quantiles-controlled-cauchy-lam025-reference:c}
\end{subfigure}\hfill
\begin{subfigure}[t]{2.67in}\centering\vspace{0pt}
\includegraphics{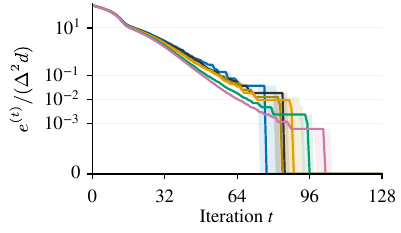}
\caption{99th percentile of $\{\min_{0\le s\le t}e^{(i,s)}/(\Delta^2d)\}_{i=1}^{960}$}\label{fig:quantiles-controlled-cauchy-lam025-reference:d}
\end{subfigure}\par\vspace{3pt}
\begin{subfigure}[t]{2.67in}\centering\vspace{0pt}
\includegraphics{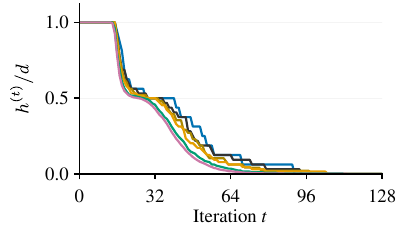}
\caption{$\max_{1\le i\le960}\min_{0\le s\le t}h^{(i,s)}/d$}\label{fig:quantiles-controlled-cauchy-lam025-reference:e}
\end{subfigure}\hfill
\begin{subfigure}[t]{2.67in}\centering\vspace{0pt}
\includegraphics{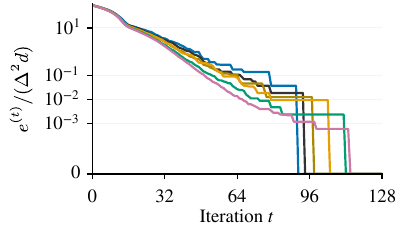}
\caption{$\max_{1\le i\le960}\min_{0\le s\le t}e^{(i,s)}/(\Delta^2d)$}\label{fig:quantiles-controlled-cauchy-lam025-reference:f}
\end{subfigure}\par\vspace{3pt}
\includegraphics{assets/additional_extensions_fullrank_dimensions_legend.pdf}\par
\caption[Additional pathwise statistics]{\input{tex/additional_extensions_base50_caption.tex}}
\label{fig:quantiles-controlled-cauchy-lam025-reference}
\end{minipage}
\end{figure}

%% file: tex/smooth_nonquadratic_nonquadratic_translation_figure.tex
\begin{figure}[!htbp]
\centering
\begingroup
\definecolor{translationblue}{HTML}{0072B2}
\definecolor{translationorange}{HTML}{D55E00}
\definecolor{translationgreen}{HTML}{009E73}
\begin{tikzpicture}
\begin{axis}[
    width=5.5in,height=2.8in,
    font=\small,
    axis lines=left,
    xmin=-0.15,xmax=2.15,
    xtick={0,1,2},
    xticklabels={$0$,$1/(8d)$,$1/4$},
    xlabel={Displacement $\varepsilon$},
    ylabel={Median hitting time},
    ymode=log,log basis y=2,
    ymin=32,ymax=20000,
    ytick={32,128,512,2048,8192},
    yticklabels={$2^5$,$2^7$,$2^9$,$2^{11}$,$2^{13}$},
    ymajorgrids=true,grid style={gray!15},
    tick align=outside,
    legend style={at={(0.5,1.05)},anchor=south,draw=none,font=\footnotesize},
    legend columns=3,
]
\addplot[color=translationblue,solid,line width=1.1pt,mark=*,mark size=2pt,error bars/.cd,y dir=both,y explicit]
    coordinates {(0,55) += (0,1) -= (0,1) (1,56) += (0,0) -= (0,1) (2,13198) += (0,1578) -= (0,1110)};
\addlegendentry{Logistic, $\lambda=0$}
\addplot[color=translationorange,dashed,line width=1.1pt,mark=square*,mark size=2pt,error bars/.cd,y dir=both,y explicit]
    coordinates {(0,40) += (0,0) -= (0,1) (1,40) += (0,1) -= (0,0) (2,11905) += (0,1396) -= (0,998)};
\addlegendentry{Logistic, $\lambda=1/4$}
\addplot[color=translationgreen,densely dotted,line width=1.1pt,mark=triangle*,mark size=2.5pt,error bars/.cd,y dir=both,y explicit]
    coordinates {(0,58) += (0,1) -= (0,1) (1,58) += (0,1) -= (0,0) (2,9798) += (0,819) -= (0,667)};
\addlegendentry{Cauchy, $\lambda=1/4$}
\end{axis}
\end{tikzpicture}
\endgroup
\caption[Hitting times for translated non-quadratic objectives]{$F_\varepsilon(\bfw)=f_{\rho,\bfI_d}(\bfw-\varepsilon\Delta\bfone)$ at $d=32$ for the three objectives, $w_j^{(0)}=16\Delta(-1)^{j+1}$, and $\eta=12/95$. Each point shows the median of $\{\tau^{(i)}\}_{i=1}^{960}$, and the three values of $\varepsilon$ are equally spaced on the horizontal axis. Lines only connect the points. Error bars show $95\%$ confidence intervals.}
\label{fig:exp-nonquadratic-translation}
\end{figure}
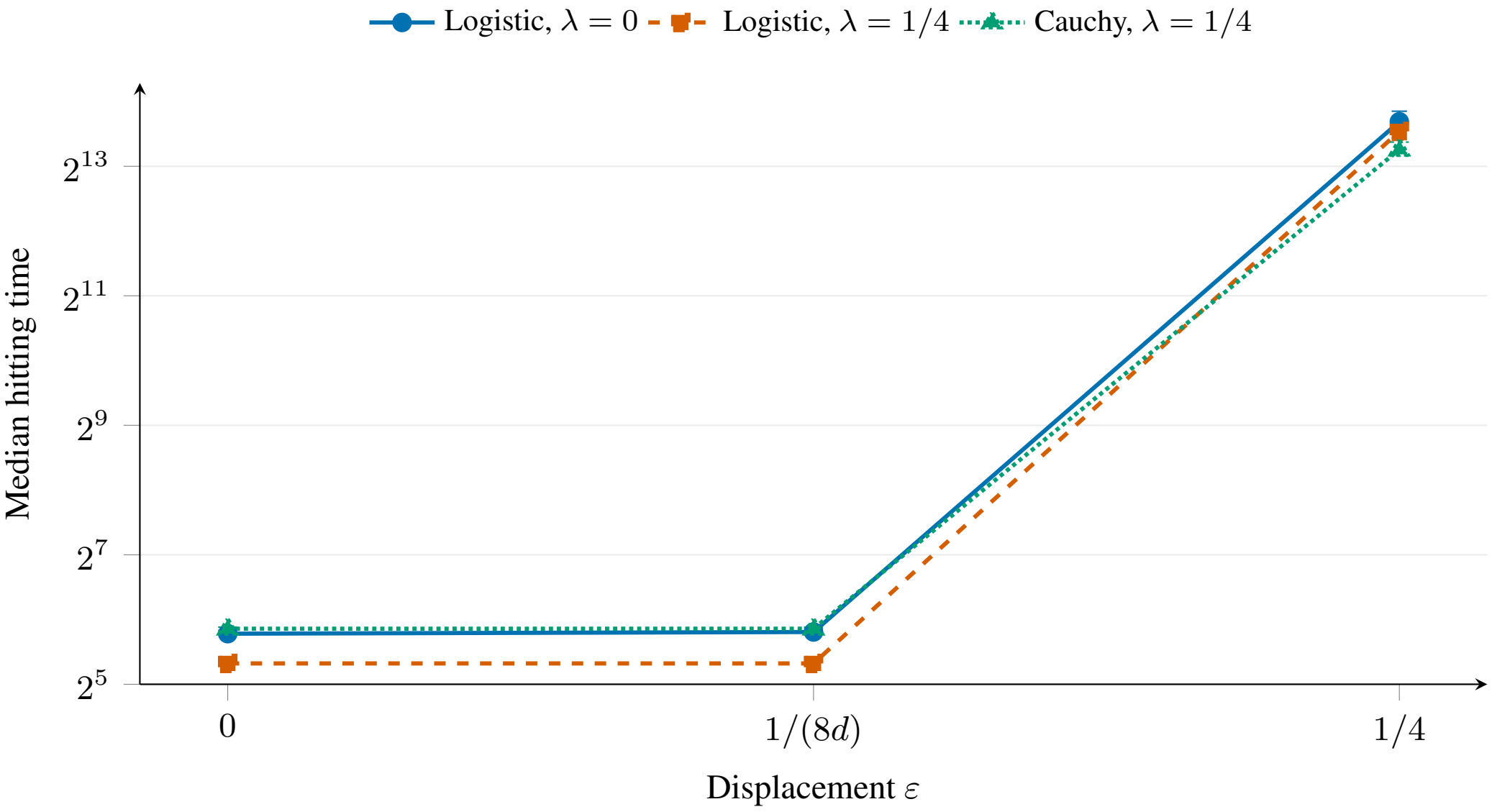

%% file: tex/followup_nonquadratic.tex
\input{tex/followup_nonquadratic_occupancy.tex}

%% file: tex/followup_nonquadratic_occupancy.tex
\begin{figure}[p]
\centering\begin{minipage}{5.5in}
\centering
\makebox[\linewidth][c]{\begin{minipage}{1.75in}\centering $\varepsilon=0$\end{minipage}\hfill\begin{minipage}{1.75in}\centering $\varepsilon=1/(8d)$\end{minipage}\hfill\begin{minipage}{1.75in}\centering $\varepsilon=1/4$\end{minipage}}\par\vspace{2pt}
\begin{subfigure}[t]{1.75in}\centering\vspace{0pt}
\includegraphics[width=\linewidth]{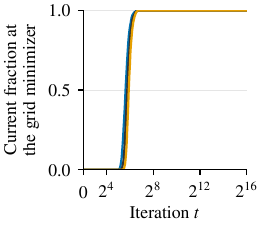}
\caption{Logistic, $\lambda=0$, $\varepsilon=0$}\label{fig:controlled-identity-current-occupancy:a}
\end{subfigure}\hfill
\begin{subfigure}[t]{1.75in}\centering\vspace{0pt}
\includegraphics[width=\linewidth]{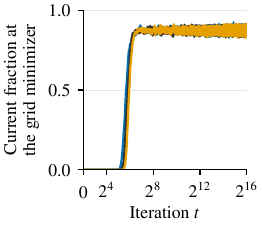}
\caption{Logistic, $\lambda=0$, $\varepsilon=1/(8d)$}\label{fig:controlled-identity-current-occupancy:b}
\end{subfigure}\hfill
\begin{subfigure}[t]{1.75in}\centering\vspace{0pt}
\includegraphics[width=\linewidth]{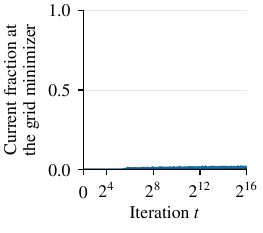}
\caption{Logistic, $\lambda=0$, $\varepsilon=1/4$}\label{fig:controlled-identity-current-occupancy:c}
\end{subfigure}
\par\vspace{3pt}
\begin{subfigure}[t]{1.75in}\centering\vspace{0pt}
\includegraphics[width=\linewidth]{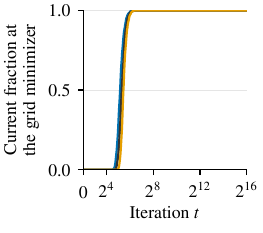}
\caption{Logistic, $\lambda=1/4$, $\varepsilon=0$}\label{fig:controlled-identity-current-occupancy:d}
\end{subfigure}\hfill
\begin{subfigure}[t]{1.75in}\centering\vspace{0pt}
\includegraphics[width=\linewidth]{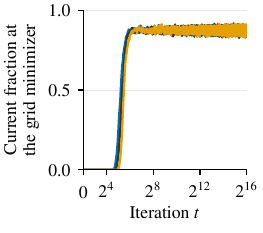}
\caption{Logistic, $\lambda=1/4$, $\varepsilon=1/(8d)$}\label{fig:controlled-identity-current-occupancy:e}
\end{subfigure}\hfill
\begin{subfigure}[t]{1.75in}\centering\vspace{0pt}
\includegraphics[width=\linewidth]{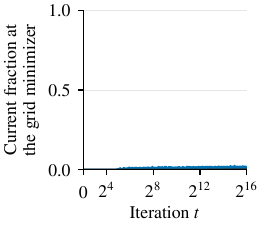}
\caption{Logistic, $\lambda=1/4$, $\varepsilon=1/4$}\label{fig:controlled-identity-current-occupancy:f}
\end{subfigure}
\par\vspace{3pt}
\begin{subfigure}[t]{1.75in}\centering\vspace{0pt}
\includegraphics[width=\linewidth]{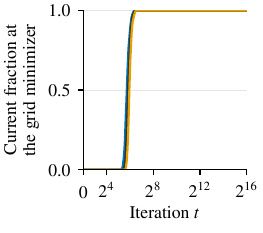}
\caption{Cauchy, $\lambda=1/4$, $\varepsilon=0$}\label{fig:controlled-identity-current-occupancy:g}
\end{subfigure}\hfill
\begin{subfigure}[t]{1.75in}\centering\vspace{0pt}
\includegraphics[width=\linewidth]{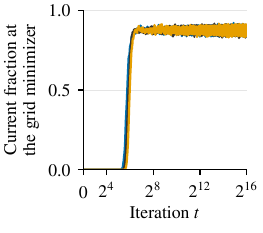}
\caption{Cauchy, $\lambda=1/4$, $\varepsilon=1/(8d)$}\label{fig:controlled-identity-current-occupancy:h}
\end{subfigure}\hfill
\begin{subfigure}[t]{1.75in}\centering\vspace{0pt}
\includegraphics[width=\linewidth]{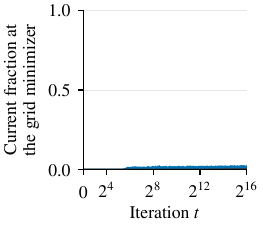}
\caption{Cauchy, $\lambda=1/4$, $\varepsilon=1/4$}\label{fig:controlled-identity-current-occupancy:i}
\end{subfigure}
\par\vspace{3pt}
\includegraphics[width=5.5in]{assets/followup_nonquadratic_controlled_identity_dimension_legend.pdf}
\caption[Current occupancy of the grid minimizer]{$F_\varepsilon(\bfw)=f_{\rho,\bfI_d}(\bfw-\varepsilon\Delta\bfone)$ for the three objectives (rows) and $\varepsilon=0$, $1/(8d)$, and $1/4$ (columns), $w_j^{(0)}=16\Delta(-1)^{j+1}$, and $\eta=12/95$. Each curve shows $|\{i:\bfw^{(i,t)}=\bfzero\}|/960$, i.e., the fraction of the trajectories at $\bfzero$ at $t$, which equals the cumulative hitting fraction for $\varepsilon=0$ since $\bfzero$ is absorbing. For $\varepsilon=1/4$, the curves lie on the horizontal axis. We do not show confidence intervals.}\label{fig:controlled-identity-current-occupancy}
\end{minipage}
\end{figure}

%% file: tex/additional_classification_regression_gisette_on_grid_complement.tex
\begin{figure}[p]
\centering
\begin{minipage}{5.5in}
\centering
\begin{subfigure}[t]{1.75in}\centering\vspace{0pt}
\includegraphics[width=\linewidth]{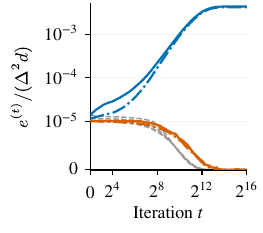}
\caption{Sparse: mean of $e^{(i,t)}/(\Delta^2d)$}\label{fig:practical-fp32-gisette-on-grid-basic:d}
\end{subfigure}\hfill
\begin{subfigure}[t]{1.75in}
\centering\vspace{0pt}
\includegraphics[width=\linewidth]{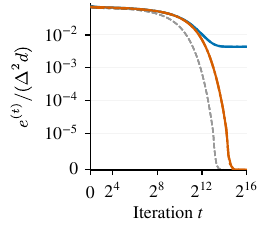}
\caption{Dense: mean of $e^{(i,t)}/(\Delta^2d)$}
\label{fig:practical-fp32-gisette-on-grid-basic:e}
\end{subfigure}\hfill
\begin{subfigure}[t]{1.75in}\centering\vspace{0pt}
\includegraphics[width=\linewidth]{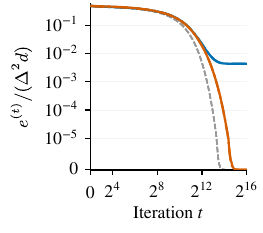}
\caption{Uniform: mean of $e^{(i,t)}/(\Delta^2d)$}\label{fig:practical-fp32-gisette-on-grid-basic:f}
\end{subfigure}
\par\vspace{3pt}
\begin{subfigure}[t]{1.75in}\centering\vspace{0pt}
\includegraphics[width=\linewidth]{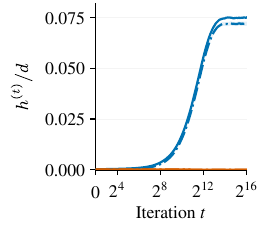}
\caption{Sparse: mean of $h^{(i,t)}/d$}\label{fig:practical-fp32-gisette-on-grid-basic:a}
\end{subfigure}\hfill
\begin{subfigure}[t]{1.75in}\centering\vspace{0pt}
\includegraphics[width=\linewidth]{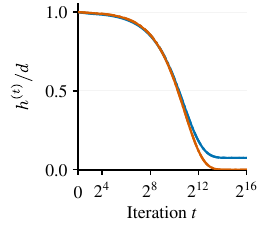}
\caption{Dense: mean of $h^{(i,t)}/d$}\label{fig:practical-fp32-gisette-on-grid-basic:b}
\end{subfigure}\hfill
\begin{subfigure}[t]{1.75in}\centering\vspace{0pt}
\includegraphics[width=\linewidth]{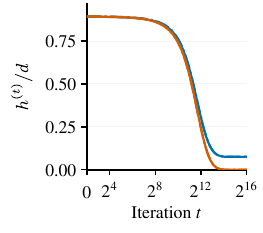}
\caption{Uniform: mean of $h^{(i,t)}/d$}\label{fig:practical-fp32-gisette-on-grid-basic:c}
\end{subfigure}
\par\vspace{3pt}
\includegraphics[width=5.5in]{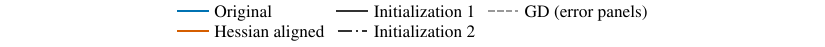}\par
\vspace{2pt}
\begin{subfigure}[t]{5.5in}\centering\vspace{0pt}
\includegraphics[width=\linewidth]{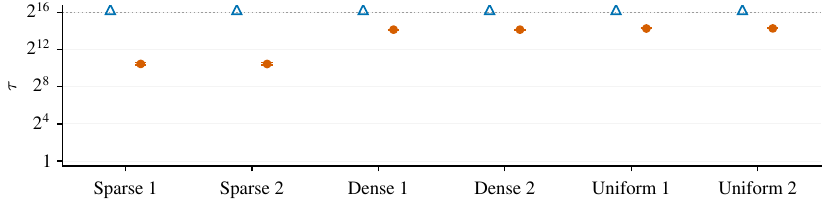}
\caption{Median of $\{\tau^{(i)}\}_{i=1}^{960}$ for each initializer}\label{fig:practical-fp32-gisette-on-grid-basic:g}
\end{subfigure}
\par\vspace{2pt}
\includegraphics[width=5.5in]{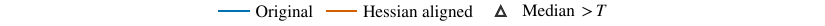}\par
\caption[Gisette logistic regression: centered grids]{\input{tex/additional_classification_regression_gisette_on_grid_complement_caption.tex}}
\label{fig:exp-additional-gisette-on-grid}
\end{minipage}
\end{figure}

%% file: tex/additional_classification_regression_gisette_off_grid_complement.tex
\begin{figure}[p]
\centering
\begin{minipage}{5.5in}
\centering
\begin{subfigure}[t]{1.75in}\centering\vspace{0pt}
\includegraphics[width=\linewidth]{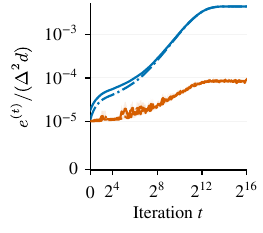}
\caption{Sparse: mean of $e^{(i,t)}/(\Delta^2d)$}\label{fig:practical-fp32-gisette-off-grid-basic:d}
\end{subfigure}\hfill
\begin{subfigure}[t]{1.75in}
\centering\vspace{0pt}
\includegraphics[width=\linewidth]{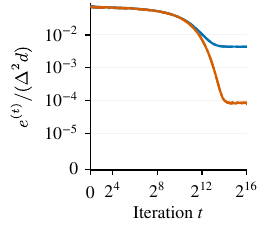}
\caption{Dense: mean of $e^{(i,t)}/(\Delta^2d)$}
\label{fig:practical-fp32-gisette-off-grid-basic:e}
\end{subfigure}\hfill
\begin{subfigure}[t]{1.75in}\centering\vspace{0pt}
\includegraphics[width=\linewidth]{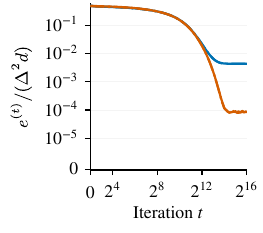}
\caption{Uniform: mean of $e^{(i,t)}/(\Delta^2d)$}\label{fig:practical-fp32-gisette-off-grid-basic:f}
\end{subfigure}
\par\vspace{3pt}
\begin{subfigure}[t]{1.75in}\centering\vspace{0pt}
\includegraphics[width=\linewidth]{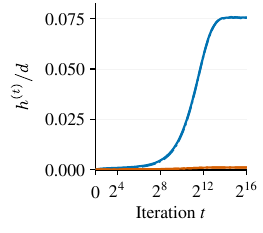}
\caption{Sparse: mean of $h^{(i,t)}/d$}\label{fig:practical-fp32-gisette-off-grid-basic:a}
\end{subfigure}\hfill
\begin{subfigure}[t]{1.75in}\centering\vspace{0pt}
\includegraphics[width=\linewidth]{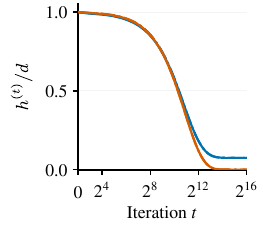}
\caption{Dense: mean of $h^{(i,t)}/d$}\label{fig:practical-fp32-gisette-off-grid-basic:b}
\end{subfigure}\hfill
\begin{subfigure}[t]{1.75in}\centering\vspace{0pt}
\includegraphics[width=\linewidth]{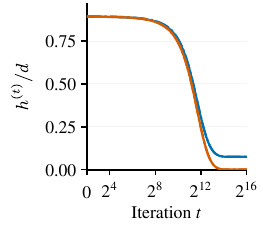}
\caption{Uniform: mean of $h^{(i,t)}/d$}\label{fig:practical-fp32-gisette-off-grid-basic:c}
\end{subfigure}
\par\vspace{3pt}
\includegraphics[width=5.5in]{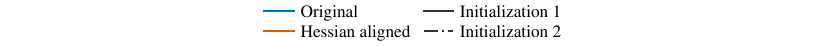}\par
\vspace{2pt}
\begin{subfigure}[t]{5.5in}\centering\vspace{0pt}
\includegraphics[width=\linewidth]{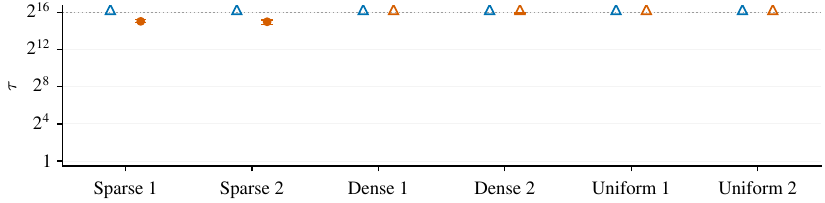}
\caption{Median of $\{\tau^{(i)}\}_{i=1}^{960}$ for each initializer}\label{fig:practical-fp32-gisette-off-grid-basic:g}
\end{subfigure}
\par\vspace{2pt}
\includegraphics[width=5.5in]{assets/additional_classification_regression_basic_basic_median_legend.pdf}\par
\caption[Gisette logistic regression: translated grids]{\input{tex/additional_classification_regression_gisette_off_grid_complement_caption.tex}}
\label{fig:exp-additional-gisette-off-grid}
\end{minipage}
\end{figure}

%% file: tex/additional_classification_regression_mnist_on_grid_complement.tex
\begin{figure}[p]
\centering
\begin{minipage}{5.5in}
\centering
\begin{subfigure}[t]{1.75in}\centering\vspace{0pt}
\includegraphics[width=\linewidth]{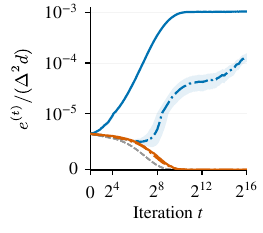}
\caption{Sparse: mean of $e^{(i,t)}/(\Delta^2d)$}\label{fig:practical-fp32-mnist-on-grid-basic:d}
\end{subfigure}\hfill
\begin{subfigure}[t]{1.75in}
\centering\vspace{0pt}
\includegraphics[width=\linewidth]{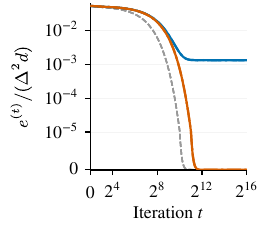}
\caption{Dense: mean of $e^{(i,t)}/(\Delta^2d)$}
\label{fig:practical-fp32-mnist-on-grid-basic:e}
\end{subfigure}\hfill
\begin{subfigure}[t]{1.75in}\centering\vspace{0pt}
\includegraphics[width=\linewidth]{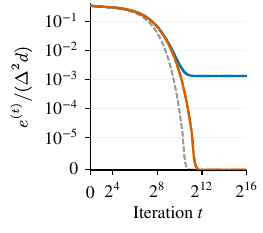}
\caption{Uniform: mean of $e^{(i,t)}/(\Delta^2d)$}\label{fig:practical-fp32-mnist-on-grid-basic:f}
\end{subfigure}
\par\vspace{3pt}
\begin{subfigure}[t]{1.75in}\centering\vspace{0pt}
\includegraphics[width=\linewidth]{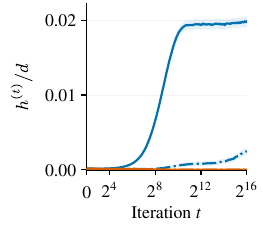}
\caption{Sparse: mean of $h^{(i,t)}/d$}\label{fig:practical-fp32-mnist-on-grid-basic:a}
\end{subfigure}\hfill
\begin{subfigure}[t]{1.75in}\centering\vspace{0pt}
\includegraphics[width=\linewidth]{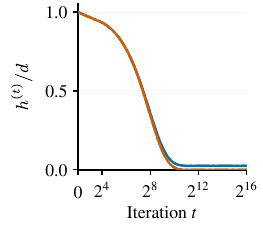}
\caption{Dense: mean of $h^{(i,t)}/d$}\label{fig:practical-fp32-mnist-on-grid-basic:b}
\end{subfigure}\hfill
\begin{subfigure}[t]{1.75in}\centering\vspace{0pt}
\includegraphics[width=\linewidth]{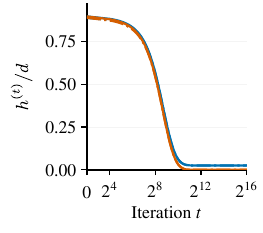}
\caption{Uniform: mean of $h^{(i,t)}/d$}\label{fig:practical-fp32-mnist-on-grid-basic:c}
\end{subfigure}
\par\vspace{3pt}
\includegraphics[width=5.5in]{assets/additional_classification_regression_basic_basic_mean_legend_on_grid.pdf}\par
\vspace{2pt}
\begin{subfigure}[t]{5.5in}\centering\vspace{0pt}
\includegraphics[width=\linewidth]{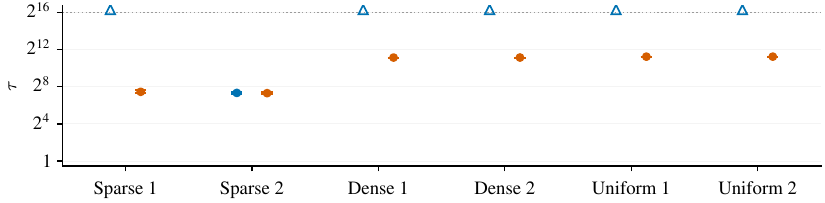}
\caption{Median of $\{\tau^{(i)}\}_{i=1}^{960}$ for each initializer}\label{fig:practical-fp32-mnist-on-grid-basic:g}
\end{subfigure}
\par\vspace{2pt}
\includegraphics[width=5.5in]{assets/additional_classification_regression_basic_basic_median_legend.pdf}\par
\caption[MNIST softmax regression: centered grids]{\input{tex/additional_classification_regression_mnist_on_grid_complement_caption.tex}}
\label{fig:exp-additional-mnist-on-grid}
\end{minipage}
\end{figure}

%% file: tex/additional_classification_regression_mnist_off_grid_complement.tex
\begin{figure}[p]
\centering
\begin{minipage}{5.5in}
\centering
\begin{subfigure}[t]{1.75in}\centering\vspace{0pt}
\includegraphics[width=\linewidth]{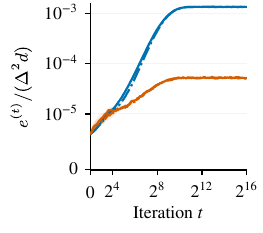}
\caption{Sparse: mean of $e^{(i,t)}/(\Delta^2d)$}\label{fig:practical-fp32-mnist-off-grid-basic:d}
\end{subfigure}\hfill
\begin{subfigure}[t]{1.75in}
\centering\vspace{0pt}
\includegraphics[width=\linewidth]{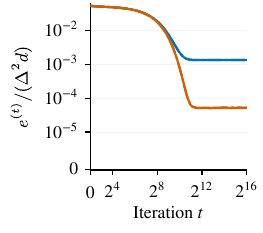}
\caption{Dense: mean of $e^{(i,t)}/(\Delta^2d)$}
\label{fig:practical-fp32-mnist-off-grid-basic:e}
\end{subfigure}\hfill
\begin{subfigure}[t]{1.75in}\centering\vspace{0pt}
\includegraphics[width=\linewidth]{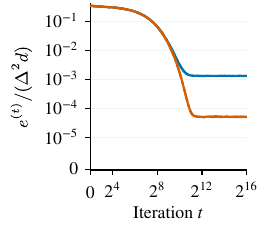}
\caption{Uniform: mean of $e^{(i,t)}/(\Delta^2d)$}\label{fig:practical-fp32-mnist-off-grid-basic:f}
\end{subfigure}
\par\vspace{3pt}
\begin{subfigure}[t]{1.75in}\centering\vspace{0pt}
\includegraphics[width=\linewidth]{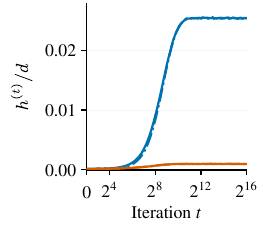}
\caption{Sparse: mean of $h^{(i,t)}/d$}\label{fig:practical-fp32-mnist-off-grid-basic:a}
\end{subfigure}\hfill
\begin{subfigure}[t]{1.75in}\centering\vspace{0pt}
\includegraphics[width=\linewidth]{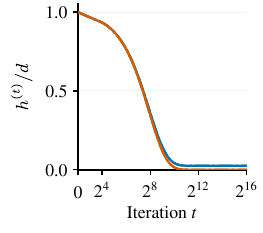}
\caption{Dense: mean of $h^{(i,t)}/d$}\label{fig:practical-fp32-mnist-off-grid-basic:b}
\end{subfigure}\hfill
\begin{subfigure}[t]{1.75in}\centering\vspace{0pt}
\includegraphics[width=\linewidth]{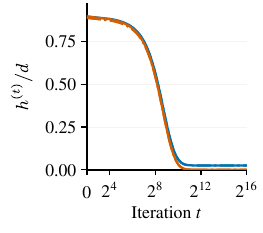}
\caption{Uniform: mean of $h^{(i,t)}/d$}\label{fig:practical-fp32-mnist-off-grid-basic:c}
\end{subfigure}
\par\vspace{3pt}
\includegraphics[width=5.5in]{assets/additional_classification_regression_basic_basic_mean_legend_off_grid.pdf}\par
\vspace{2pt}
\begin{subfigure}[t]{5.5in}\centering\vspace{0pt}
\includegraphics[width=\linewidth]{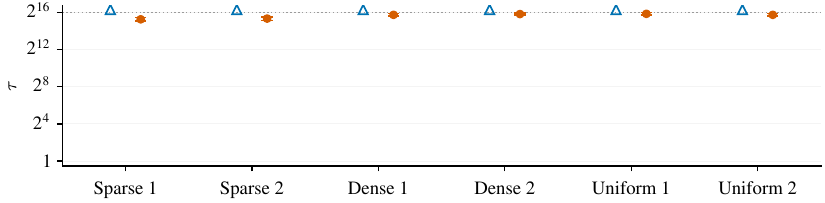}
\caption{Median of $\{\tau^{(i)}\}_{i=1}^{960}$ for each initializer}\label{fig:practical-fp32-mnist-off-grid-basic:g}
\end{subfigure}
\par\vspace{2pt}
\includegraphics[width=5.5in]{assets/additional_classification_regression_basic_basic_median_legend.pdf}\par
\caption[MNIST softmax regression: translated grids]{\input{tex/additional_classification_regression_mnist_off_grid_complement_caption.tex}}
\label{fig:exp-additional-mnist-off-grid}
\end{minipage}
\end{figure}

%% file: tex/additional_classification_nn_mnist_nn_on_grid_complement.tex
\begin{figure}[p]
\centering
\begin{minipage}{5.5in}
\centering
\begin{subfigure}[t]{1.75in}\centering\vspace{0pt}
\includegraphics[width=\linewidth]{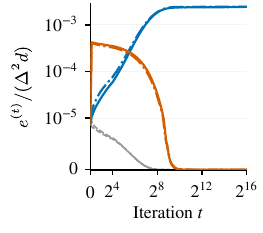}
\caption{Sparse: mean of $e^{(i,t)}/(\Delta^2d)$}\label{fig:practical-nn-fp32-on-grid-basic:d}
\end{subfigure}\hfill
\begin{subfigure}[t]{1.75in}
\centering\vspace{0pt}
\includegraphics[width=\linewidth]{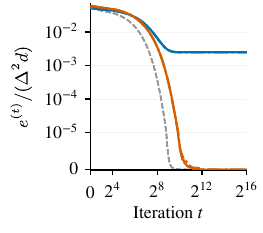}
\caption{Dense: mean of $e^{(i,t)}/(\Delta^2d)$}
\label{fig:practical-nn-fp32-on-grid-basic:e}
\end{subfigure}\hfill
\begin{subfigure}[t]{1.75in}\centering\vspace{0pt}
\includegraphics[width=\linewidth]{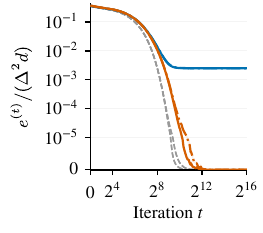}
\caption{Uniform: mean of $e^{(i,t)}/(\Delta^2d)$}\label{fig:practical-nn-fp32-on-grid-basic:f}
\end{subfigure}
\par\vspace{3pt}
\begin{subfigure}[t]{1.75in}\centering\vspace{0pt}
\includegraphics[width=\linewidth]{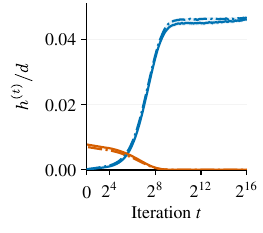}
\caption{Sparse: mean of $h^{(i,t)}/d$}\label{fig:practical-nn-fp32-on-grid-basic:a}
\end{subfigure}\hfill
\begin{subfigure}[t]{1.75in}\centering\vspace{0pt}
\includegraphics[width=\linewidth]{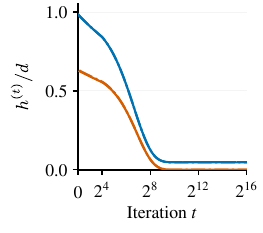}
\caption{Dense: mean of $h^{(i,t)}/d$}\label{fig:practical-nn-fp32-on-grid-basic:b}
\end{subfigure}\hfill
\begin{subfigure}[t]{1.75in}\centering\vspace{0pt}
\includegraphics[width=\linewidth]{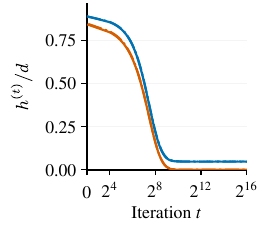}
\caption{Uniform: mean of $h^{(i,t)}/d$}\label{fig:practical-nn-fp32-on-grid-basic:c}
\end{subfigure}
\par\vspace{3pt}
\includegraphics[width=5.5in]{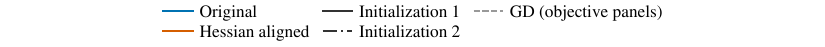}\par
\vspace{2pt}
\begin{subfigure}[t]{5.5in}\centering\vspace{0pt}
\includegraphics[width=\linewidth]{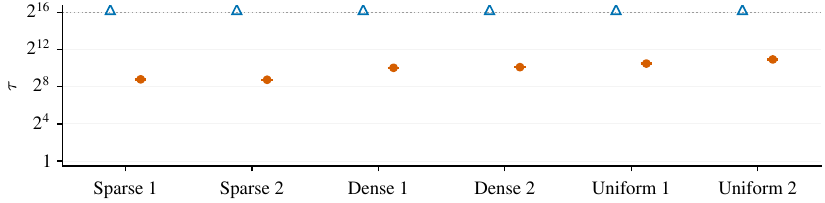}
\caption{Median of $\{\tau^{(i)}\}_{i=1}^{960}$ for each initializer}\label{fig:practical-nn-fp32-on-grid-basic:g}
\end{subfigure}
\par\vspace{2pt}
\includegraphics[width=5.5in]{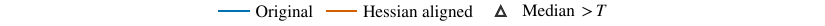}\par
\caption[MNIST network: centered grids]{\input{tex/additional_classification_nn_mnist_nn_on_grid_complement_caption.tex}}
\label{fig:exp-additional-mnist_nn-on-grid}
\end{minipage}
\end{figure}

%% file: tex/additional_classification_nn_mnist_nn_off_grid_complement.tex
\begin{figure}[p]
\centering
\begin{minipage}{5.5in}
\centering
\begin{subfigure}[t]{1.75in}\centering\vspace{0pt}
\includegraphics[width=\linewidth]{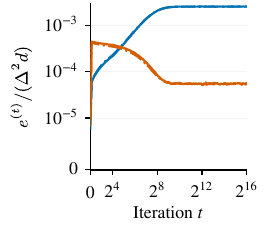}
\caption{Sparse: mean of $e^{(i,t)}/(\Delta^2d)$}\label{fig:practical-nn-fp32-off-grid-basic:d}
\end{subfigure}\hfill
\begin{subfigure}[t]{1.75in}
\centering\vspace{0pt}
\includegraphics[width=\linewidth]{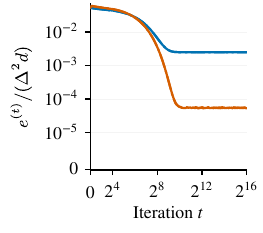}
\caption{Dense: mean of $e^{(i,t)}/(\Delta^2d)$}
\label{fig:practical-nn-fp32-off-grid-basic:e}
\end{subfigure}\hfill
\begin{subfigure}[t]{1.75in}\centering\vspace{0pt}
\includegraphics[width=\linewidth]{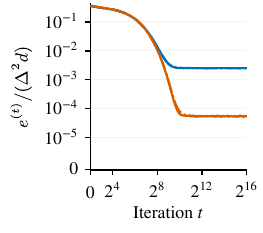}
\caption{Uniform: mean of $e^{(i,t)}/(\Delta^2d)$}\label{fig:practical-nn-fp32-off-grid-basic:f}
\end{subfigure}
\par\vspace{3pt}
\begin{subfigure}[t]{1.75in}\centering\vspace{0pt}
\includegraphics[width=\linewidth]{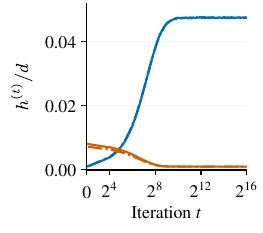}
\caption{Sparse: mean of $h^{(i,t)}/d$}\label{fig:practical-nn-fp32-off-grid-basic:a}
\end{subfigure}\hfill
\begin{subfigure}[t]{1.75in}\centering\vspace{0pt}
\includegraphics[width=\linewidth]{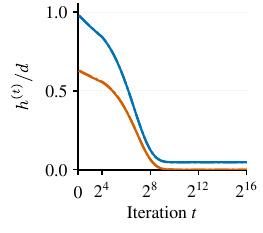}
\caption{Dense: mean of $h^{(i,t)}/d$}\label{fig:practical-nn-fp32-off-grid-basic:b}
\end{subfigure}\hfill
\begin{subfigure}[t]{1.75in}\centering\vspace{0pt}
\includegraphics[width=\linewidth]{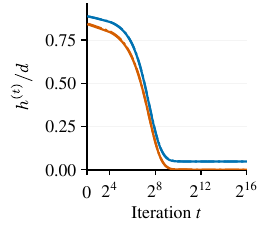}
\caption{Uniform: mean of $h^{(i,t)}/d$}\label{fig:practical-nn-fp32-off-grid-basic:c}
\end{subfigure}
\par\vspace{3pt}
\includegraphics[width=5.5in]{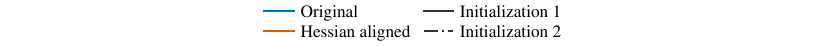}\par
\vspace{2pt}
\begin{subfigure}[t]{5.5in}\centering\vspace{0pt}
\includegraphics[width=\linewidth]{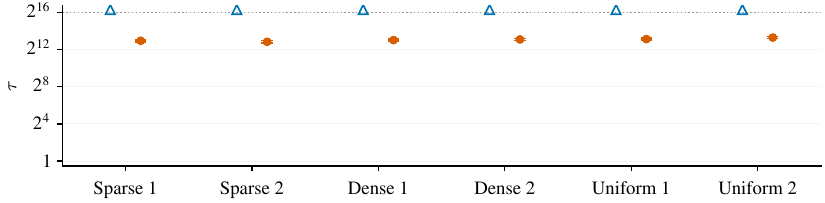}
\caption{Median of $\{\tau^{(i)}\}_{i=1}^{960}$ for each initializer}\label{fig:practical-nn-fp32-off-grid-basic:g}
\end{subfigure}
\par\vspace{2pt}
\includegraphics[width=5.5in]{assets/additional_classification_nn_basic_basic_median_legend.pdf}\par
\caption[MNIST network: translated grids]{\input{tex/additional_classification_nn_mnist_nn_off_grid_complement_caption.tex}}
\label{fig:exp-additional-mnist_nn-off-grid}
\end{minipage}
\end{figure}

%% file: tex/classification_overview.tex
\begin{figure}[!htbp]
\centering
\begin{minipage}{5.5in}
\centering
\makebox[\linewidth][c]{%
  \begin{minipage}{1.75in}\centering Gisette logistic\end{minipage}\hfill
  \begin{minipage}{1.75in}\centering MNIST softmax\end{minipage}\hfill
  \begin{minipage}{1.75in}\centering MNIST network\end{minipage}}
\par\vspace{3pt}
\begin{subfigure}[t]{1.75in}
\centering
\includegraphics[width=\linewidth]{assets/classification_overview_gisette_centered_dense.pdf}
\caption{Centered grid}
\label{fig:classification-summary:gisette-centered}
\end{subfigure}\hfill
\begin{subfigure}[t]{1.75in}
\centering
\includegraphics[width=\linewidth]{assets/classification_overview_softmax_centered_dense.pdf}
\caption{Centered grid}
\label{fig:classification-summary:softmax-centered}
\end{subfigure}\hfill
\begin{subfigure}[t]{1.75in}
\centering
\includegraphics[width=\linewidth]{assets/classification_overview_network_centered_dense.pdf}
\caption{Centered grid}
\label{fig:classification-summary:network-centered}
\end{subfigure}
\par\vspace{4pt}
\begin{subfigure}[t]{1.75in}
\centering
\includegraphics[width=\linewidth]{assets/classification_overview_gisette_translated_dense.pdf}
\caption{Translated grid}
\label{fig:classification-summary:gisette-translated}
\end{subfigure}\hfill
\begin{subfigure}[t]{1.75in}
\centering
\includegraphics[width=\linewidth]{assets/classification_overview_softmax_translated_dense.pdf}
\caption{Translated grid}
\label{fig:classification-summary:softmax-translated}
\end{subfigure}\hfill
\begin{subfigure}[t]{1.75in}
\centering
\includegraphics[width=\linewidth]{assets/classification_overview_network_translated_dense.pdf}
\caption{Translated grid}
\label{fig:classification-summary:network-translated}
\end{subfigure}
\par\vspace{3pt}
\includegraphics[width=5.5in]{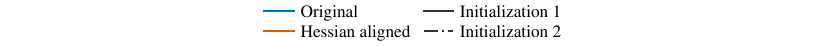}
\par\vspace{1pt}
{\footnotesize Gray dashed curves: GD over $\mathbb R^d$, computed in FP32, where shown.}
\end{minipage}
\caption[Grid geometry in classification models]{\input{tex/classification_overview_caption.tex}}
\label{fig:qexp-classification-overview}
\end{figure}

%% file: tex/additional_classification_regression.tex
\input{tex/additional_classification_regression_quantiles_gisette_on_grid_native.tex}

\input{tex/additional_classification_regression_quantiles_gisette_on_grid_aligned.tex}

\input{tex/additional_classification_regression_quantiles_gisette_off_grid_native.tex}

\input{tex/additional_classification_regression_quantiles_gisette_off_grid_aligned.tex}

\input{tex/additional_classification_regression_gisette_late_hamming.tex}

\input{tex/additional_classification_regression_quantiles_mnist_on_grid_native.tex}

\input{tex/additional_classification_regression_quantiles_mnist_on_grid_aligned.tex}

\input{tex/additional_classification_regression_quantiles_mnist_off_grid_native.tex}

\input{tex/additional_classification_regression_quantiles_mnist_off_grid_aligned.tex}

\input{tex/additional_classification_regression_mnist_late_hamming.tex}

%% file: tex/additional_classification_regression_quantiles_gisette_on_grid_native.tex
\begin{figure}[p]
\centering
\begin{minipage}{5.5in}
\centering
\begin{subfigure}[t]{2.67in}\centering\vspace{0pt}
\includegraphics[width=\linewidth]{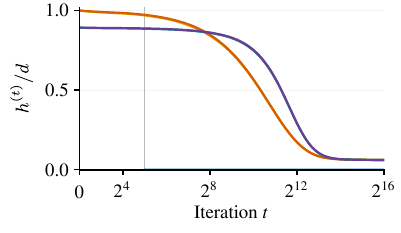}
\caption{5th percentile of $\{\min_{t_0\le s\le t}h^{(i,s)}/d\}_{i=1}^{960}$}\label{fig:practical-fp32-quantiles-gisette-on-grid-native:a}
\end{subfigure}\hfill
\begin{subfigure}[t]{2.67in}\centering\vspace{0pt}
\includegraphics[width=\linewidth]{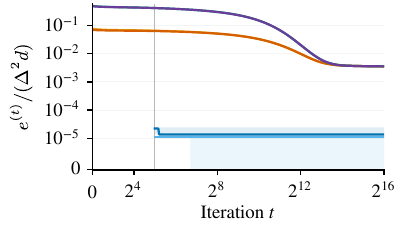}
\caption{5th percentile of $\{\min_{t_0\le s\le t}e^{(i,s)}/(\Delta^2d)\}_{i=1}^{960}$}\label{fig:practical-fp32-quantiles-gisette-on-grid-native:b}
\end{subfigure}
\par\vspace{3pt}
\begin{subfigure}[t]{2.67in}\centering\vspace{0pt}
\includegraphics[width=\linewidth]{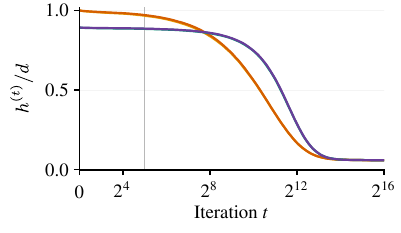}
\caption{1st percentile of $\{\min_{t_0\le s\le t}h^{(i,s)}/d\}_{i=1}^{960}$}\label{fig:practical-fp32-quantiles-gisette-on-grid-native:c}
\end{subfigure}\hfill
\begin{subfigure}[t]{2.67in}\centering\vspace{0pt}
\includegraphics[width=\linewidth]{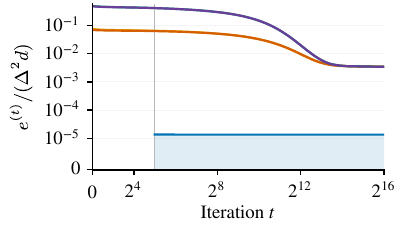}
\caption{1st percentile of $\{\min_{t_0\le s\le t}e^{(i,s)}/(\Delta^2d)\}_{i=1}^{960}$}\label{fig:practical-fp32-quantiles-gisette-on-grid-native:d}
\end{subfigure}
\par\vspace{3pt}
\begin{subfigure}[t]{2.67in}\centering\vspace{0pt}
\includegraphics[width=\linewidth]{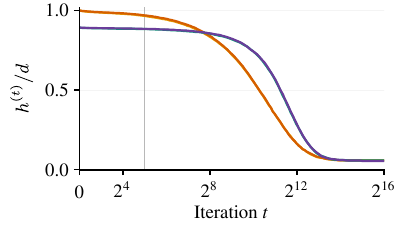}
\caption{$\min_{1\le i\le960}\min_{t_0\le s\le t}h^{(i,s)}/d$}\label{fig:practical-fp32-quantiles-gisette-on-grid-native:e}
\end{subfigure}\hfill
\begin{subfigure}[t]{2.67in}\centering\vspace{0pt}
\includegraphics[width=\linewidth]{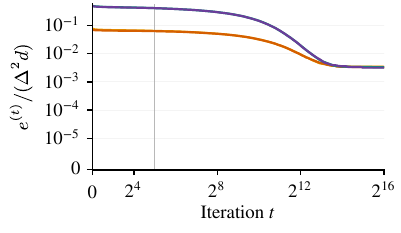}
\caption{$\min_{1\le i\le960}\min_{t_0\le s\le t}e^{(i,s)}/(\Delta^2d)$}\label{fig:practical-fp32-quantiles-gisette-on-grid-native:f}
\end{subfigure}
\par\vspace{3pt}
\includegraphics[width=5.5in]{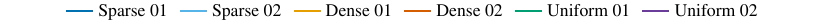}
\caption[Classification trajectories and pathwise statistics]{\input{tex/additional_classification_regression_quantiles_gisette_on_grid_native_caption.tex}}
\label{fig:practical-fp32-quantiles-gisette-on-grid-native}
\end{minipage}
\end{figure}

%% file: tex/additional_classification_regression_quantiles_gisette_on_grid_aligned.tex
\begin{figure}[p]
\centering
\begin{minipage}{5.5in}
\centering
\begin{subfigure}[t]{2.67in}\centering\vspace{0pt}
\includegraphics[width=\linewidth]{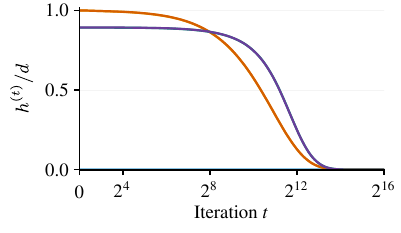}
\caption{95th percentile of $\{\min_{0\le s\le t}h^{(i,s)}/d\}_{i=1}^{960}$}\label{fig:practical-fp32-quantiles-gisette-on-grid-aligned:a}
\end{subfigure}\hfill
\begin{subfigure}[t]{2.67in}\centering\vspace{0pt}
\includegraphics[width=\linewidth]{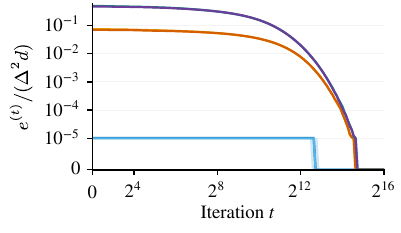}
\caption{95th percentile of $\{\min_{0\le s\le t}e^{(i,s)}/(\Delta^2d)\}_{i=1}^{960}$}\label{fig:practical-fp32-quantiles-gisette-on-grid-aligned:b}
\end{subfigure}
\par\vspace{3pt}
\begin{subfigure}[t]{2.67in}\centering\vspace{0pt}
\includegraphics[width=\linewidth]{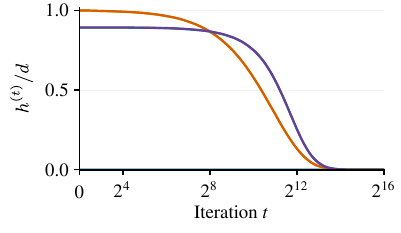}
\caption{99th percentile of $\{\min_{0\le s\le t}h^{(i,s)}/d\}_{i=1}^{960}$}\label{fig:practical-fp32-quantiles-gisette-on-grid-aligned:c}
\end{subfigure}\hfill
\begin{subfigure}[t]{2.67in}\centering\vspace{0pt}
\includegraphics[width=\linewidth]{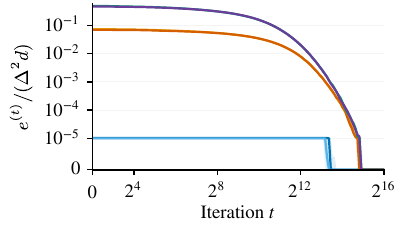}
\caption{99th percentile of $\{\min_{0\le s\le t}e^{(i,s)}/(\Delta^2d)\}_{i=1}^{960}$}\label{fig:practical-fp32-quantiles-gisette-on-grid-aligned:d}
\end{subfigure}
\par\vspace{3pt}
\begin{subfigure}[t]{2.67in}\centering\vspace{0pt}
\includegraphics[width=\linewidth]{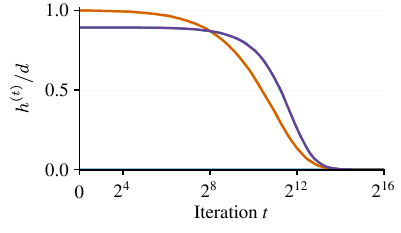}
\caption{$\max_{1\le i\le960}\min_{0\le s\le t}h^{(i,s)}/d$}\label{fig:practical-fp32-quantiles-gisette-on-grid-aligned:e}
\end{subfigure}\hfill
\begin{subfigure}[t]{2.67in}\centering\vspace{0pt}
\includegraphics[width=\linewidth]{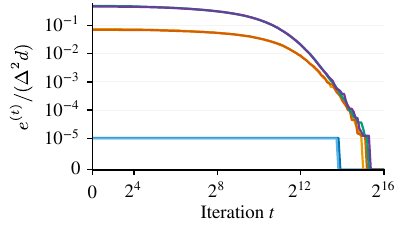}
\caption{$\max_{1\le i\le960}\min_{0\le s\le t}e^{(i,s)}/(\Delta^2d)$}\label{fig:practical-fp32-quantiles-gisette-on-grid-aligned:f}
\end{subfigure}
\par\vspace{3pt}
\includegraphics[width=5.5in]{assets/additional_classification_regression_quantiles_initialization_legend.pdf}
\caption[Classification trajectories and pathwise statistics]{\input{tex/additional_classification_regression_quantiles_gisette_on_grid_aligned_caption.tex}}
\label{fig:practical-fp32-quantiles-gisette-on-grid-aligned}
\end{minipage}
\end{figure}

%% file: tex/additional_classification_regression_quantiles_gisette_off_grid_native.tex
\begin{figure}[p]
\centering
\begin{minipage}{5.5in}
\centering
\begin{subfigure}[t]{2.67in}\centering\vspace{0pt}
\includegraphics[width=\linewidth]{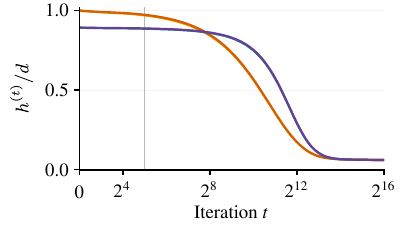}
\caption{5th percentile of $\{\min_{t_0\le s\le t}h^{(i,s)}/d\}_{i=1}^{960}$}\label{fig:practical-fp32-quantiles-gisette-off-grid-native:a}
\end{subfigure}\hfill
\begin{subfigure}[t]{2.67in}\centering\vspace{0pt}
\includegraphics[width=\linewidth]{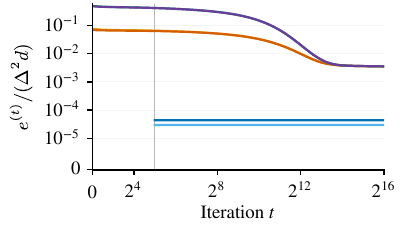}
\caption{5th percentile of $\{\min_{t_0\le s\le t}e^{(i,s)}/(\Delta^2d)\}_{i=1}^{960}$}\label{fig:practical-fp32-quantiles-gisette-off-grid-native:b}
\end{subfigure}
\par\vspace{3pt}
\begin{subfigure}[t]{2.67in}\centering\vspace{0pt}
\includegraphics[width=\linewidth]{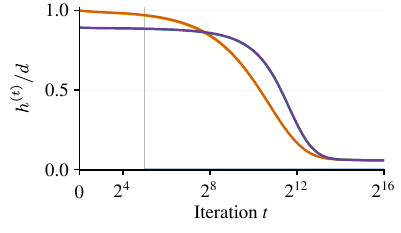}
\caption{1st percentile of $\{\min_{t_0\le s\le t}h^{(i,s)}/d\}_{i=1}^{960}$}\label{fig:practical-fp32-quantiles-gisette-off-grid-native:c}
\end{subfigure}\hfill
\begin{subfigure}[t]{2.67in}\centering\vspace{0pt}
\includegraphics[width=\linewidth]{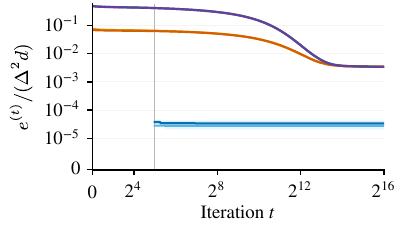}
\caption{1st percentile of $\{\min_{t_0\le s\le t}e^{(i,s)}/(\Delta^2d)\}_{i=1}^{960}$}\label{fig:practical-fp32-quantiles-gisette-off-grid-native:d}
\end{subfigure}
\par\vspace{3pt}
\begin{subfigure}[t]{2.67in}\centering\vspace{0pt}
\includegraphics[width=\linewidth]{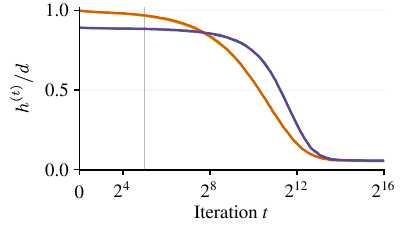}
\caption{$\min_{1\le i\le960}\min_{t_0\le s\le t}h^{(i,s)}/d$}\label{fig:practical-fp32-quantiles-gisette-off-grid-native:e}
\end{subfigure}\hfill
\begin{subfigure}[t]{2.67in}\centering\vspace{0pt}
\includegraphics[width=\linewidth]{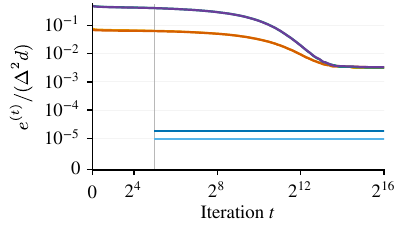}
\caption{$\min_{1\le i\le960}\min_{t_0\le s\le t}e^{(i,s)}/(\Delta^2d)$}\label{fig:practical-fp32-quantiles-gisette-off-grid-native:f}
\end{subfigure}
\par\vspace{3pt}
\includegraphics[width=5.5in]{assets/additional_classification_regression_quantiles_initialization_legend.pdf}
\caption[Classification trajectories and pathwise statistics]{\input{tex/additional_classification_regression_quantiles_gisette_off_grid_native_caption.tex}}
\label{fig:practical-fp32-quantiles-gisette-off-grid-native}
\end{minipage}
\end{figure}

%% file: tex/additional_classification_regression_quantiles_gisette_off_grid_aligned.tex
\begin{figure}[p]
\centering
\begin{minipage}{5.5in}
\centering
\begin{subfigure}[t]{2.67in}\centering\vspace{0pt}
\includegraphics[width=\linewidth]{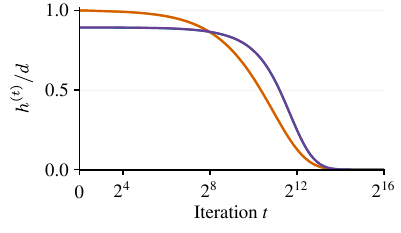}
\caption{95th percentile of $\{\min_{0\le s\le t}h^{(i,s)}/d\}_{i=1}^{960}$}\label{fig:practical-fp32-quantiles-gisette-off-grid-aligned:a}
\end{subfigure}\hfill
\begin{subfigure}[t]{2.67in}\centering\vspace{0pt}
\includegraphics[width=\linewidth]{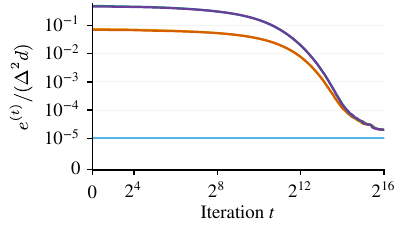}
\caption{95th percentile of $\{\min_{0\le s\le t}e^{(i,s)}/(\Delta^2d)\}_{i=1}^{960}$}\label{fig:practical-fp32-quantiles-gisette-off-grid-aligned:b}
\end{subfigure}
\par\vspace{3pt}
\begin{subfigure}[t]{2.67in}\centering\vspace{0pt}
\includegraphics[width=\linewidth]{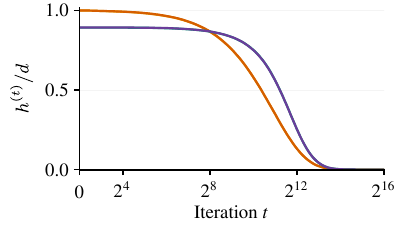}
\caption{99th percentile of $\{\min_{0\le s\le t}h^{(i,s)}/d\}_{i=1}^{960}$}\label{fig:practical-fp32-quantiles-gisette-off-grid-aligned:c}
\end{subfigure}\hfill
\begin{subfigure}[t]{2.67in}\centering\vspace{0pt}
\includegraphics[width=\linewidth]{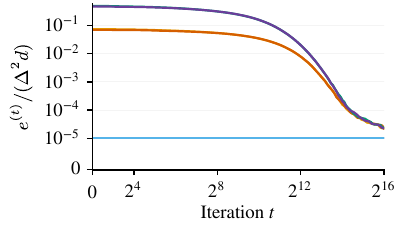}
\caption{99th percentile of $\{\min_{0\le s\le t}e^{(i,s)}/(\Delta^2d)\}_{i=1}^{960}$}\label{fig:practical-fp32-quantiles-gisette-off-grid-aligned:d}
\end{subfigure}
\par\vspace{3pt}
\begin{subfigure}[t]{2.67in}\centering\vspace{0pt}
\includegraphics[width=\linewidth]{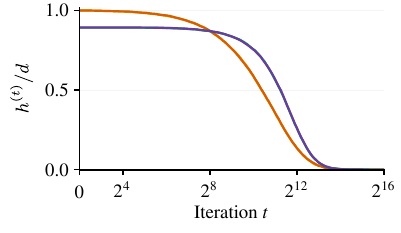}
\caption{$\max_{1\le i\le960}\min_{0\le s\le t}h^{(i,s)}/d$}\label{fig:practical-fp32-quantiles-gisette-off-grid-aligned:e}
\end{subfigure}\hfill
\begin{subfigure}[t]{2.67in}\centering\vspace{0pt}
\includegraphics[width=\linewidth]{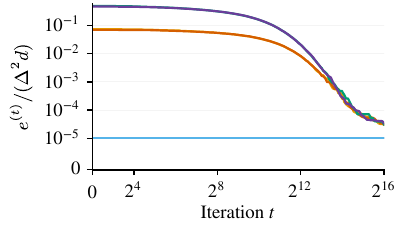}
\caption{$\max_{1\le i\le960}\min_{0\le s\le t}e^{(i,s)}/(\Delta^2d)$}\label{fig:practical-fp32-quantiles-gisette-off-grid-aligned:f}
\end{subfigure}
\par\vspace{3pt}
\includegraphics[width=5.5in]{assets/additional_classification_regression_quantiles_initialization_legend.pdf}
\caption[Classification trajectories and pathwise statistics]{\input{tex/additional_classification_regression_quantiles_gisette_off_grid_aligned_caption.tex}}
\label{fig:practical-fp32-quantiles-gisette-off-grid-aligned}
\end{minipage}
\end{figure}

%% file: tex/additional_classification_regression_gisette_late_hamming.tex
\begin{figure}[p]
\centering
\begin{minipage}{5.5in}
\centering
\begin{subfigure}[t]{2.67in}\centering\vspace{0pt}
\includegraphics[width=\linewidth]{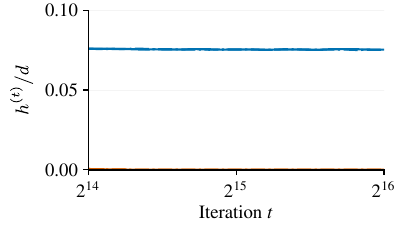}
\caption{$\varepsilon=0$: dense starts}\label{fig:practical-fp32-gisette-late-hamming:a}
\end{subfigure}\hfill
\begin{subfigure}[t]{2.67in}\centering\vspace{0pt}
\includegraphics[width=\linewidth]{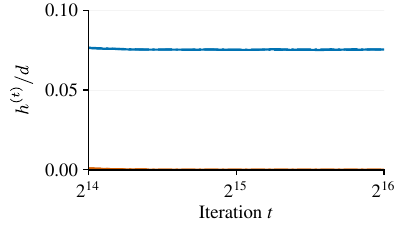}
\caption{$\varepsilon=0$: uniform starts}\label{fig:practical-fp32-gisette-late-hamming:b}
\end{subfigure}
\par\vspace{3pt}
\begin{subfigure}[t]{2.67in}\centering\vspace{0pt}
\includegraphics[width=\linewidth]{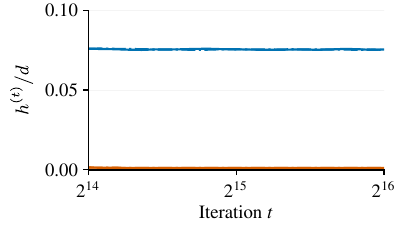}
\caption{$\varepsilon=1/1024$: dense starts}\label{fig:practical-fp32-gisette-late-hamming:c}
\end{subfigure}\hfill
\begin{subfigure}[t]{2.67in}\centering\vspace{0pt}
\includegraphics[width=\linewidth]{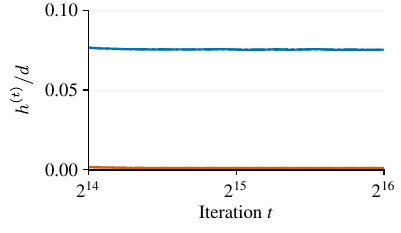}
\caption{$\varepsilon=1/1024$: uniform starts}\label{fig:practical-fp32-gisette-late-hamming:d}
\end{subfigure}
\par\vspace{3pt}
\includegraphics[width=5.5in]{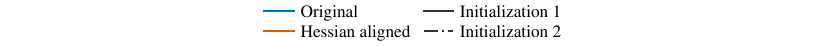}
\caption[Classification trajectories and pathwise statistics]{\input{tex/additional_classification_regression_gisette_late_hamming_caption.tex}}
\label{fig:practical-fp32-gisette-late-hamming}
\end{minipage}
\end{figure}

%% file: tex/additional_classification_regression_quantiles_mnist_on_grid_native.tex
\begin{figure}[p]
\centering
\begin{minipage}{5.5in}
\centering
\begin{subfigure}[t]{2.67in}\centering\vspace{0pt}
\includegraphics[width=\linewidth]{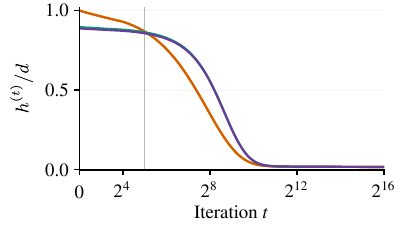}
\caption{5th percentile of $\{\min_{t_0\le s\le t}h^{(i,s)}/d\}_{i=1}^{960}$}\label{fig:practical-fp32-quantiles-mnist-on-grid-native:a}
\end{subfigure}\hfill
\begin{subfigure}[t]{2.67in}\centering\vspace{0pt}
\includegraphics[width=\linewidth]{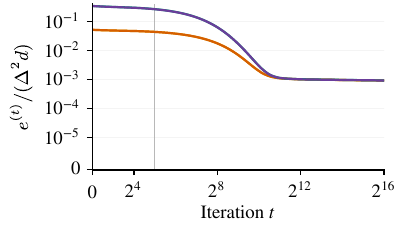}
\caption{5th percentile of $\{\min_{t_0\le s\le t}e^{(i,s)}/(\Delta^2d)\}_{i=1}^{960}$}\label{fig:practical-fp32-quantiles-mnist-on-grid-native:b}
\end{subfigure}
\par\vspace{3pt}
\begin{subfigure}[t]{2.67in}\centering\vspace{0pt}
\includegraphics[width=\linewidth]{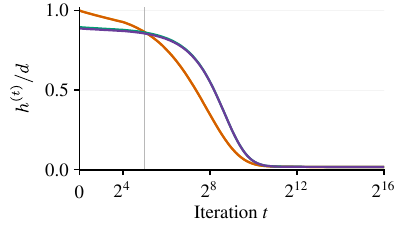}
\caption{1st percentile of $\{\min_{t_0\le s\le t}h^{(i,s)}/d\}_{i=1}^{960}$}\label{fig:practical-fp32-quantiles-mnist-on-grid-native:c}
\end{subfigure}\hfill
\begin{subfigure}[t]{2.67in}\centering\vspace{0pt}
\includegraphics[width=\linewidth]{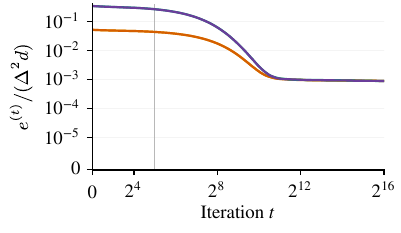}
\caption{1st percentile of $\{\min_{t_0\le s\le t}e^{(i,s)}/(\Delta^2d)\}_{i=1}^{960}$}\label{fig:practical-fp32-quantiles-mnist-on-grid-native:d}
\end{subfigure}
\par\vspace{3pt}
\begin{subfigure}[t]{2.67in}\centering\vspace{0pt}
\includegraphics[width=\linewidth]{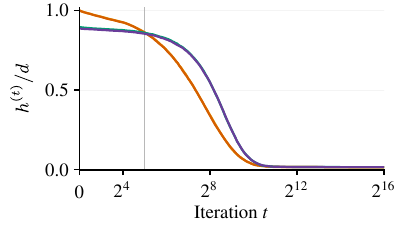}
\caption{$\min_{1\le i\le960}\min_{t_0\le s\le t}h^{(i,s)}/d$}\label{fig:practical-fp32-quantiles-mnist-on-grid-native:e}
\end{subfigure}\hfill
\begin{subfigure}[t]{2.67in}\centering\vspace{0pt}
\includegraphics[width=\linewidth]{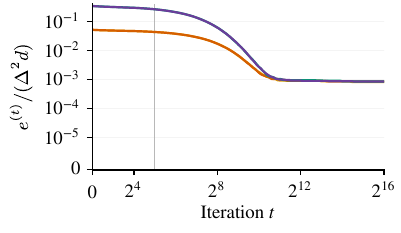}
\caption{$\min_{1\le i\le960}\min_{t_0\le s\le t}e^{(i,s)}/(\Delta^2d)$}\label{fig:practical-fp32-quantiles-mnist-on-grid-native:f}
\end{subfigure}
\par\vspace{3pt}
\includegraphics[width=5.5in]{assets/additional_classification_regression_quantiles_initialization_legend.pdf}
\caption[Classification trajectories and pathwise statistics]{\input{tex/additional_classification_regression_quantiles_mnist_on_grid_native_caption.tex}}
\label{fig:practical-fp32-quantiles-mnist-on-grid-native}
\end{minipage}
\end{figure}

%% file: tex/additional_classification_regression_quantiles_mnist_on_grid_aligned.tex
\begin{figure}[p]
\centering
\begin{minipage}{5.5in}
\centering
\begin{subfigure}[t]{2.67in}\centering\vspace{0pt}
\includegraphics[width=\linewidth]{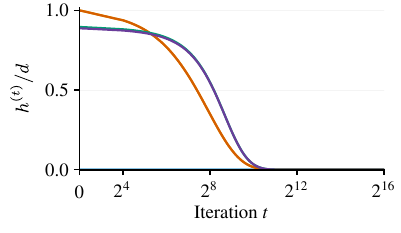}
\caption{95th percentile of $\{\min_{0\le s\le t}h^{(i,s)}/d\}_{i=1}^{960}$}\label{fig:practical-fp32-quantiles-mnist-on-grid-aligned:a}
\end{subfigure}\hfill
\begin{subfigure}[t]{2.67in}\centering\vspace{0pt}
\includegraphics[width=\linewidth]{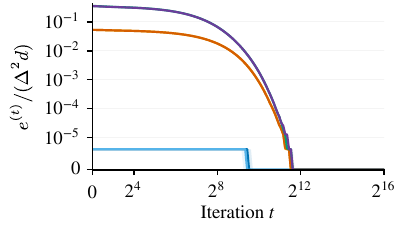}
\caption{95th percentile of $\{\min_{0\le s\le t}e^{(i,s)}/(\Delta^2d)\}_{i=1}^{960}$}\label{fig:practical-fp32-quantiles-mnist-on-grid-aligned:b}
\end{subfigure}
\par\vspace{3pt}
\begin{subfigure}[t]{2.67in}\centering\vspace{0pt}
\includegraphics[width=\linewidth]{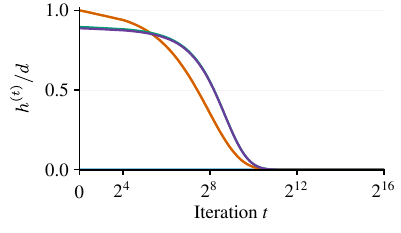}
\caption{99th percentile of $\{\min_{0\le s\le t}h^{(i,s)}/d\}_{i=1}^{960}$}\label{fig:practical-fp32-quantiles-mnist-on-grid-aligned:c}
\end{subfigure}\hfill
\begin{subfigure}[t]{2.67in}\centering\vspace{0pt}
\includegraphics[width=\linewidth]{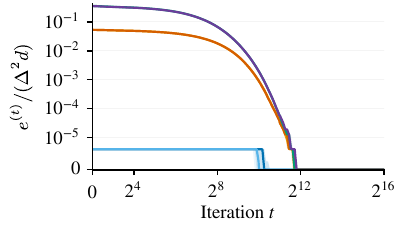}
\caption{99th percentile of $\{\min_{0\le s\le t}e^{(i,s)}/(\Delta^2d)\}_{i=1}^{960}$}\label{fig:practical-fp32-quantiles-mnist-on-grid-aligned:d}
\end{subfigure}
\par\vspace{3pt}
\begin{subfigure}[t]{2.67in}\centering\vspace{0pt}
\includegraphics[width=\linewidth]{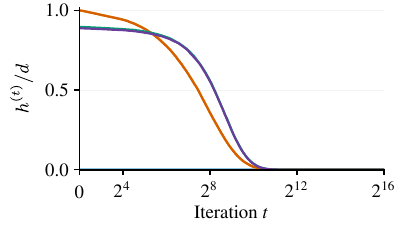}
\caption{$\max_{1\le i\le960}\min_{0\le s\le t}h^{(i,s)}/d$}\label{fig:practical-fp32-quantiles-mnist-on-grid-aligned:e}
\end{subfigure}\hfill
\begin{subfigure}[t]{2.67in}\centering\vspace{0pt}
\includegraphics[width=\linewidth]{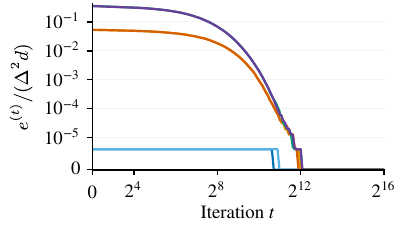}
\caption{$\max_{1\le i\le960}\min_{0\le s\le t}e^{(i,s)}/(\Delta^2d)$}\label{fig:practical-fp32-quantiles-mnist-on-grid-aligned:f}
\end{subfigure}
\par\vspace{3pt}
\includegraphics[width=5.5in]{assets/additional_classification_regression_quantiles_initialization_legend.pdf}
\caption[Classification trajectories and pathwise statistics]{\input{tex/additional_classification_regression_quantiles_mnist_on_grid_aligned_caption.tex}}
\label{fig:practical-fp32-quantiles-mnist-on-grid-aligned}
\end{minipage}
\end{figure}

%% file: tex/additional_classification_regression_quantiles_mnist_off_grid_native.tex
\begin{figure}[p]
\centering
\begin{minipage}{5.5in}
\centering
\begin{subfigure}[t]{2.67in}\centering\vspace{0pt}
\includegraphics[width=\linewidth]{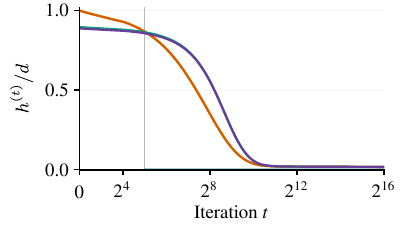}
\caption{5th percentile of $\{\min_{t_0\le s\le t}h^{(i,s)}/d\}_{i=1}^{960}$}\label{fig:practical-fp32-quantiles-mnist-off-grid-native:a}
\end{subfigure}\hfill
\begin{subfigure}[t]{2.67in}\centering\vspace{0pt}
\includegraphics[width=\linewidth]{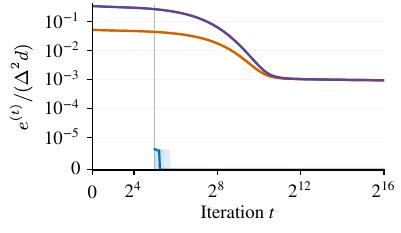}
\caption{5th percentile of $\{\min_{t_0\le s\le t}e^{(i,s)}/(\Delta^2d)\}_{i=1}^{960}$}\label{fig:practical-fp32-quantiles-mnist-off-grid-native:b}
\end{subfigure}
\par\vspace{3pt}
\begin{subfigure}[t]{2.67in}\centering\vspace{0pt}
\includegraphics[width=\linewidth]{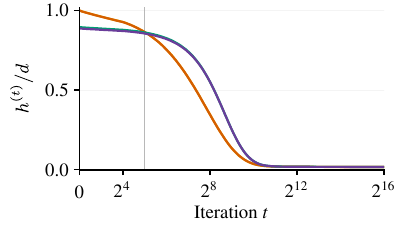}
\caption{1st percentile of $\{\min_{t_0\le s\le t}h^{(i,s)}/d\}_{i=1}^{960}$}\label{fig:practical-fp32-quantiles-mnist-off-grid-native:c}
\end{subfigure}\hfill
\begin{subfigure}[t]{2.67in}\centering\vspace{0pt}
\includegraphics[width=\linewidth]{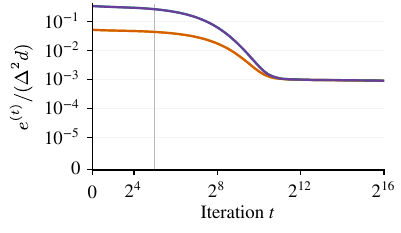}
\caption{1st percentile of $\{\min_{t_0\le s\le t}e^{(i,s)}/(\Delta^2d)\}_{i=1}^{960}$}\label{fig:practical-fp32-quantiles-mnist-off-grid-native:d}
\end{subfigure}
\par\vspace{3pt}
\begin{subfigure}[t]{2.67in}\centering\vspace{0pt}
\includegraphics[width=\linewidth]{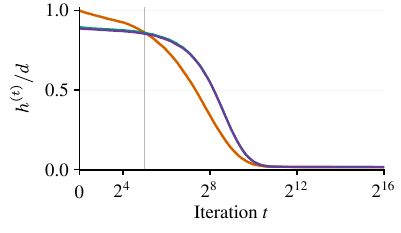}
\caption{$\min_{1\le i\le960}\min_{t_0\le s\le t}h^{(i,s)}/d$}\label{fig:practical-fp32-quantiles-mnist-off-grid-native:e}
\end{subfigure}\hfill
\begin{subfigure}[t]{2.67in}\centering\vspace{0pt}
\includegraphics[width=\linewidth]{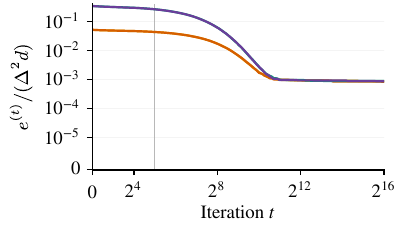}
\caption{$\min_{1\le i\le960}\min_{t_0\le s\le t}e^{(i,s)}/(\Delta^2d)$}\label{fig:practical-fp32-quantiles-mnist-off-grid-native:f}
\end{subfigure}
\par\vspace{3pt}
\includegraphics[width=5.5in]{assets/additional_classification_regression_quantiles_initialization_legend.pdf}
\caption[Classification trajectories and pathwise statistics]{\input{tex/additional_classification_regression_quantiles_mnist_off_grid_native_caption.tex}}
\label{fig:practical-fp32-quantiles-mnist-off-grid-native}
\end{minipage}
\end{figure}

%% file: tex/additional_classification_regression_quantiles_mnist_off_grid_aligned.tex
\begin{figure}[p]
\centering
\begin{minipage}{5.5in}
\centering
\begin{subfigure}[t]{2.67in}\centering\vspace{0pt}
\includegraphics[width=\linewidth]{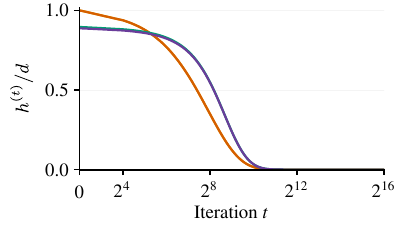}
\caption{95th percentile of $\{\min_{0\le s\le t}h^{(i,s)}/d\}_{i=1}^{960}$}\label{fig:practical-fp32-quantiles-mnist-off-grid-aligned:a}
\end{subfigure}\hfill
\begin{subfigure}[t]{2.67in}\centering\vspace{0pt}
\includegraphics[width=\linewidth]{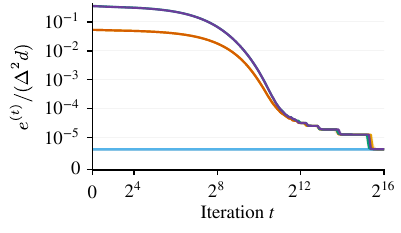}
\caption{95th percentile of $\{\min_{0\le s\le t}e^{(i,s)}/(\Delta^2d)\}_{i=1}^{960}$}\label{fig:practical-fp32-quantiles-mnist-off-grid-aligned:b}
\end{subfigure}
\par\vspace{3pt}
\begin{subfigure}[t]{2.67in}\centering\vspace{0pt}
\includegraphics[width=\linewidth]{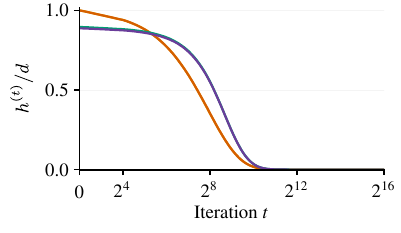}
\caption{99th percentile of $\{\min_{0\le s\le t}h^{(i,s)}/d\}_{i=1}^{960}$}\label{fig:practical-fp32-quantiles-mnist-off-grid-aligned:c}
\end{subfigure}\hfill
\begin{subfigure}[t]{2.67in}\centering\vspace{0pt}
\includegraphics[width=\linewidth]{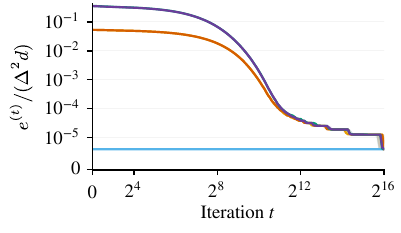}
\caption{99th percentile of $\{\min_{0\le s\le t}e^{(i,s)}/(\Delta^2d)\}_{i=1}^{960}$}\label{fig:practical-fp32-quantiles-mnist-off-grid-aligned:d}
\end{subfigure}
\par\vspace{3pt}
\begin{subfigure}[t]{2.67in}\centering\vspace{0pt}
\includegraphics[width=\linewidth]{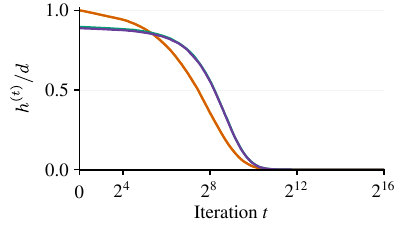}
\caption{$\max_{1\le i\le960}\min_{0\le s\le t}h^{(i,s)}/d$}\label{fig:practical-fp32-quantiles-mnist-off-grid-aligned:e}
\end{subfigure}\hfill
\begin{subfigure}[t]{2.67in}\centering\vspace{0pt}
\includegraphics[width=\linewidth]{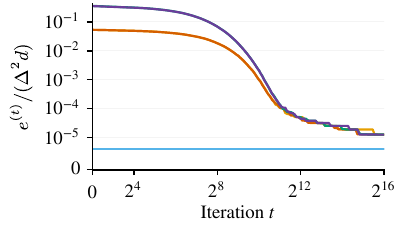}
\caption{$\max_{1\le i\le960}\min_{0\le s\le t}e^{(i,s)}/(\Delta^2d)$}\label{fig:practical-fp32-quantiles-mnist-off-grid-aligned:f}
\end{subfigure}
\par\vspace{3pt}
\includegraphics[width=5.5in]{assets/additional_classification_regression_quantiles_initialization_legend.pdf}
\caption[Classification trajectories and pathwise statistics]{\input{tex/additional_classification_regression_quantiles_mnist_off_grid_aligned_caption.tex}}
\label{fig:practical-fp32-quantiles-mnist-off-grid-aligned}
\end{minipage}
\end{figure}

%% file: tex/additional_classification_regression_mnist_late_hamming.tex
\begin{figure}[p]
\centering
\begin{minipage}{5.5in}
\centering
\begin{subfigure}[t]{2.67in}\centering\vspace{0pt}
\includegraphics[width=\linewidth]{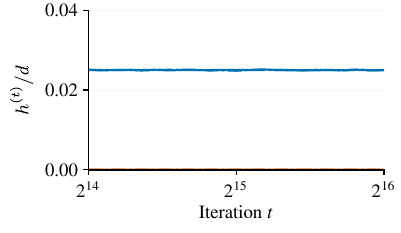}
\caption{$\varepsilon=0$: dense starts}\label{fig:practical-fp32-mnist-late-hamming:a}
\end{subfigure}\hfill
\begin{subfigure}[t]{2.67in}\centering\vspace{0pt}
\includegraphics[width=\linewidth]{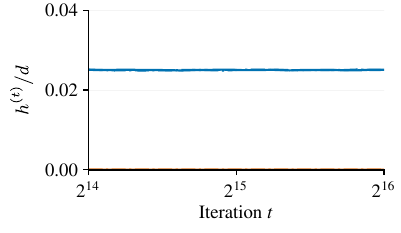}
\caption{$\varepsilon=0$: uniform starts}\label{fig:practical-fp32-mnist-late-hamming:b}
\end{subfigure}
\par\vspace{3pt}
\begin{subfigure}[t]{2.67in}\centering\vspace{0pt}
\includegraphics[width=\linewidth]{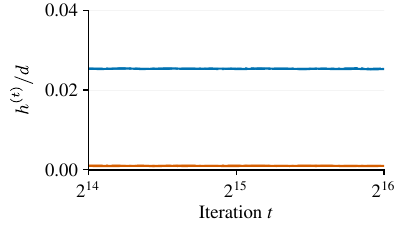}
\caption{$\varepsilon=1/1024$: dense starts}\label{fig:practical-fp32-mnist-late-hamming:c}
\end{subfigure}\hfill
\begin{subfigure}[t]{2.67in}\centering\vspace{0pt}
\includegraphics[width=\linewidth]{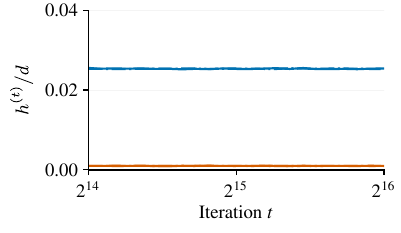}
\caption{$\varepsilon=1/1024$: uniform starts}\label{fig:practical-fp32-mnist-late-hamming:d}
\end{subfigure}
\par\vspace{3pt}
\includegraphics[width=5.5in]{assets/additional_classification_regression_basic_basic_zoom_legend.pdf}
\caption[Classification trajectories and pathwise statistics]{\input{tex/additional_classification_regression_mnist_late_hamming_caption.tex}}
\label{fig:practical-fp32-mnist-late-hamming}
\end{minipage}
\end{figure}

%% file: tex/additional_classification_nn.tex
\input{tex/additional_classification_nn_quantiles_mnist_nn_on_grid_native.tex}

\input{tex/additional_classification_nn_quantiles_mnist_nn_on_grid_aligned.tex}

\input{tex/additional_classification_nn_quantiles_mnist_nn_off_grid_native.tex}

\input{tex/additional_classification_nn_quantiles_mnist_nn_off_grid_aligned.tex}

\input{tex/additional_classification_nn_mnist_nn_late_hamming.tex}

%% file: tex/additional_classification_nn_quantiles_mnist_nn_on_grid_native.tex
\begin{figure}[p]
\centering
\begin{minipage}{5.5in}
\centering
\begin{subfigure}[t]{2.67in}\centering\vspace{0pt}
\includegraphics[width=\linewidth]{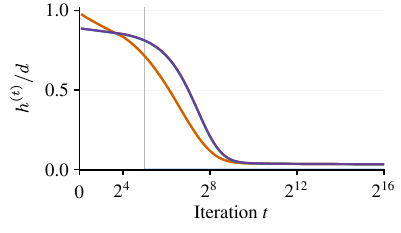}
\caption{5th percentile of $\{\min_{t_0\le s\le t}h^{(i,s)}/d\}_{i=1}^{960}$}\label{fig:practical-nn-fp32-quantiles-mnist_nn-on-grid-native:a}
\end{subfigure}\hfill
\begin{subfigure}[t]{2.67in}\centering\vspace{0pt}
\includegraphics[width=\linewidth]{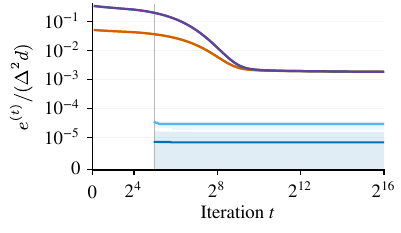}
\caption{5th percentile of $\{\min_{t_0\le s\le t}e^{(i,s)}/(\Delta^2d)\}_{i=1}^{960}$}\label{fig:practical-nn-fp32-quantiles-mnist_nn-on-grid-native:b}
\end{subfigure}
\par\vspace{3pt}
\begin{subfigure}[t]{2.67in}\centering\vspace{0pt}
\includegraphics[width=\linewidth]{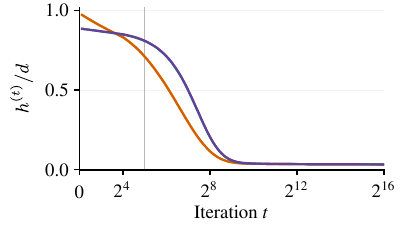}
\caption{1st percentile of $\{\min_{t_0\le s\le t}h^{(i,s)}/d\}_{i=1}^{960}$}\label{fig:practical-nn-fp32-quantiles-mnist_nn-on-grid-native:c}
\end{subfigure}\hfill
\begin{subfigure}[t]{2.67in}\centering\vspace{0pt}
\includegraphics[width=\linewidth]{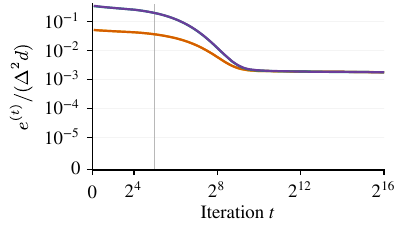}
\caption{1st percentile of $\{\min_{t_0\le s\le t}e^{(i,s)}/(\Delta^2d)\}_{i=1}^{960}$}\label{fig:practical-nn-fp32-quantiles-mnist_nn-on-grid-native:d}
\end{subfigure}
\par\vspace{3pt}
\begin{subfigure}[t]{2.67in}\centering\vspace{0pt}
\includegraphics[width=\linewidth]{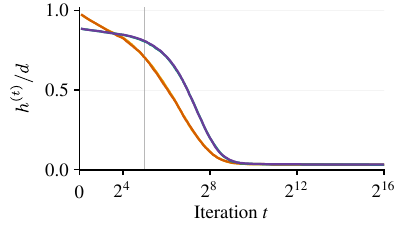}
\caption{$\min_{1\le i\le960}\min_{t_0\le s\le t}h^{(i,s)}/d$}\label{fig:practical-nn-fp32-quantiles-mnist_nn-on-grid-native:e}
\end{subfigure}\hfill
\begin{subfigure}[t]{2.67in}\centering\vspace{0pt}
\includegraphics[width=\linewidth]{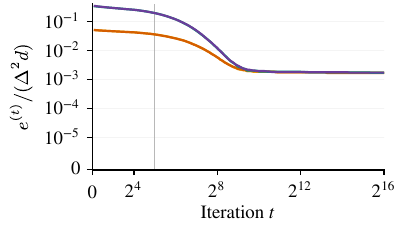}
\caption{$\min_{1\le i\le960}\min_{t_0\le s\le t}e^{(i,s)}/(\Delta^2d)$}\label{fig:practical-nn-fp32-quantiles-mnist_nn-on-grid-native:f}
\end{subfigure}
\par\vspace{3pt}
\includegraphics[width=5.5in]{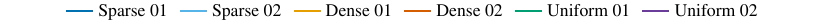}
\caption[Classification trajectories and pathwise statistics]{\input{tex/additional_classification_nn_quantiles_mnist_nn_on_grid_native_caption.tex}}
\label{fig:practical-nn-fp32-quantiles-mnist_nn-on-grid-native}
\end{minipage}
\end{figure}

%% file: tex/additional_classification_nn_quantiles_mnist_nn_on_grid_aligned.tex
\begin{figure}[p]
\centering
\begin{minipage}{5.5in}
\centering
\begin{subfigure}[t]{2.67in}\centering\vspace{0pt}
\includegraphics[width=\linewidth]{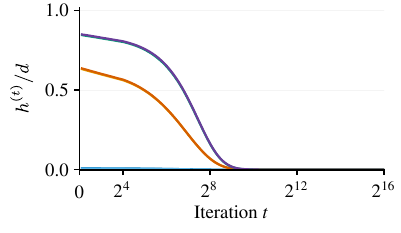}
\caption{95th percentile of $\{\min_{1\le s\le t}h^{(i,s)}/d\}_{i=1}^{960}$}\label{fig:practical-nn-fp32-quantiles-mnist_nn-on-grid-aligned:a}
\end{subfigure}\hfill
\begin{subfigure}[t]{2.67in}\centering\vspace{0pt}
\includegraphics[width=\linewidth]{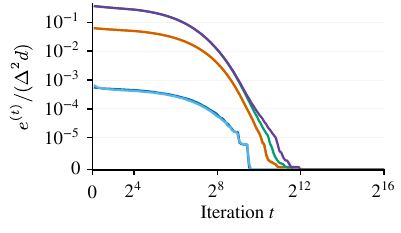}
\caption{95th percentile of $\{\min_{1\le s\le t}e^{(i,s)}/(\Delta^2d)\}_{i=1}^{960}$}\label{fig:practical-nn-fp32-quantiles-mnist_nn-on-grid-aligned:b}
\end{subfigure}
\par\vspace{3pt}
\begin{subfigure}[t]{2.67in}\centering\vspace{0pt}
\includegraphics[width=\linewidth]{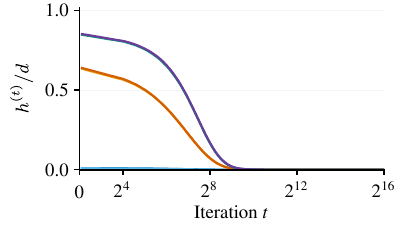}
\caption{99th percentile of $\{\min_{1\le s\le t}h^{(i,s)}/d\}_{i=1}^{960}$}\label{fig:practical-nn-fp32-quantiles-mnist_nn-on-grid-aligned:c}
\end{subfigure}\hfill
\begin{subfigure}[t]{2.67in}\centering\vspace{0pt}
\includegraphics[width=\linewidth]{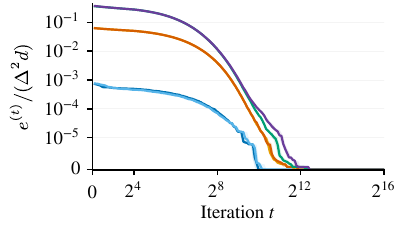}
\caption{99th percentile of $\{\min_{1\le s\le t}e^{(i,s)}/(\Delta^2d)\}_{i=1}^{960}$}\label{fig:practical-nn-fp32-quantiles-mnist_nn-on-grid-aligned:d}
\end{subfigure}
\par\vspace{3pt}
\begin{subfigure}[t]{2.67in}\centering\vspace{0pt}
\includegraphics[width=\linewidth]{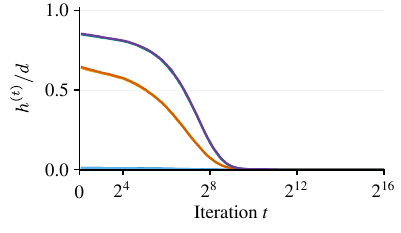}
\caption{$\max_{1\le i\le960}\min_{1\le s\le t}h^{(i,s)}/d$}\label{fig:practical-nn-fp32-quantiles-mnist_nn-on-grid-aligned:e}
\end{subfigure}\hfill
\begin{subfigure}[t]{2.67in}\centering\vspace{0pt}
\includegraphics[width=\linewidth]{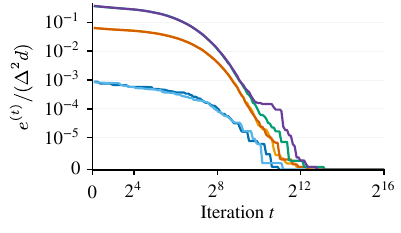}
\caption{$\max_{1\le i\le960}\min_{1\le s\le t}e^{(i,s)}/(\Delta^2d)$}\label{fig:practical-nn-fp32-quantiles-mnist_nn-on-grid-aligned:f}
\end{subfigure}
\par\vspace{3pt}
\includegraphics[width=5.5in]{assets/additional_classification_nn_quantiles_initialization_legend.pdf}
\caption[Classification trajectories and pathwise statistics]{\input{tex/additional_classification_nn_quantiles_mnist_nn_on_grid_aligned_caption.tex}}
\label{fig:practical-nn-fp32-quantiles-mnist_nn-on-grid-aligned}
\end{minipage}
\end{figure}

%% file: tex/additional_classification_nn_quantiles_mnist_nn_off_grid_native.tex
\begin{figure}[p]
\centering
\begin{minipage}{5.5in}
\centering
\begin{subfigure}[t]{2.67in}\centering\vspace{0pt}
\includegraphics[width=\linewidth]{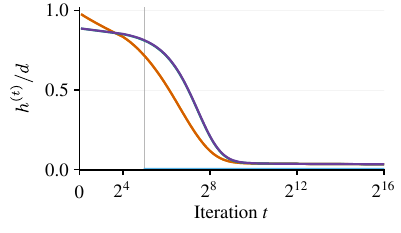}
\caption{5th percentile of $\{\min_{t_0\le s\le t}h^{(i,s)}/d\}_{i=1}^{960}$}\label{fig:practical-nn-fp32-quantiles-mnist_nn-off-grid-native:a}
\end{subfigure}\hfill
\begin{subfigure}[t]{2.67in}\centering\vspace{0pt}
\includegraphics[width=\linewidth]{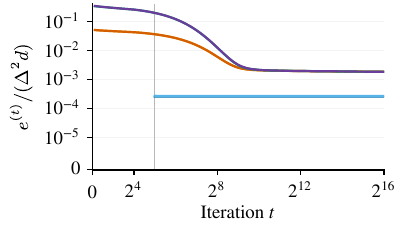}
\caption{5th percentile of $\{\min_{t_0\le s\le t}e^{(i,s)}/(\Delta^2d)\}_{i=1}^{960}$}\label{fig:practical-nn-fp32-quantiles-mnist_nn-off-grid-native:b}
\end{subfigure}
\par\vspace{3pt}
\begin{subfigure}[t]{2.67in}\centering\vspace{0pt}
\includegraphics[width=\linewidth]{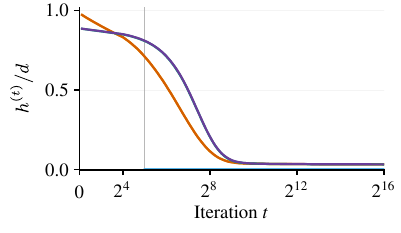}
\caption{1st percentile of $\{\min_{t_0\le s\le t}h^{(i,s)}/d\}_{i=1}^{960}$}\label{fig:practical-nn-fp32-quantiles-mnist_nn-off-grid-native:c}
\end{subfigure}\hfill
\begin{subfigure}[t]{2.67in}\centering\vspace{0pt}
\includegraphics[width=\linewidth]{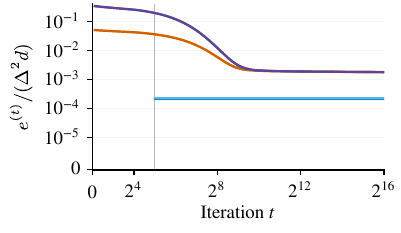}
\caption{1st percentile of $\{\min_{t_0\le s\le t}e^{(i,s)}/(\Delta^2d)\}_{i=1}^{960}$}\label{fig:practical-nn-fp32-quantiles-mnist_nn-off-grid-native:d}
\end{subfigure}
\par\vspace{3pt}
\begin{subfigure}[t]{2.67in}\centering\vspace{0pt}
\includegraphics[width=\linewidth]{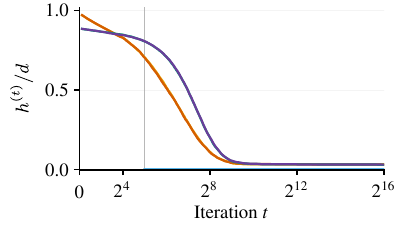}
\caption{$\min_{1\le i\le960}\min_{t_0\le s\le t}h^{(i,s)}/d$}\label{fig:practical-nn-fp32-quantiles-mnist_nn-off-grid-native:e}
\end{subfigure}\hfill
\begin{subfigure}[t]{2.67in}\centering\vspace{0pt}
\includegraphics[width=\linewidth]{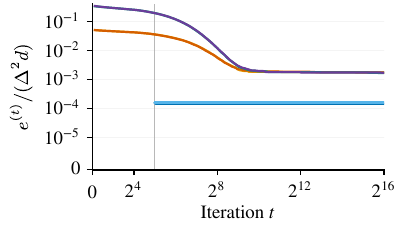}
\caption{$\min_{1\le i\le960}\min_{t_0\le s\le t}e^{(i,s)}/(\Delta^2d)$}\label{fig:practical-nn-fp32-quantiles-mnist_nn-off-grid-native:f}
\end{subfigure}
\par\vspace{3pt}
\includegraphics[width=5.5in]{assets/additional_classification_nn_quantiles_initialization_legend.pdf}
\caption[Classification trajectories and pathwise statistics]{\input{tex/additional_classification_nn_quantiles_mnist_nn_off_grid_native_caption.tex}}
\label{fig:practical-nn-fp32-quantiles-mnist_nn-off-grid-native}
\end{minipage}
\end{figure}

%% file: tex/additional_classification_nn_quantiles_mnist_nn_off_grid_aligned.tex
\begin{figure}[p]
\centering
\begin{minipage}{5.5in}
\centering
\begin{subfigure}[t]{2.67in}\centering\vspace{0pt}
\includegraphics[width=\linewidth]{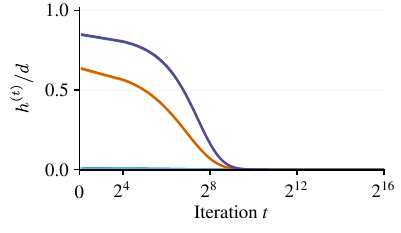}
\caption{95th percentile of $\{\min_{1\le s\le t}h^{(i,s)}/d\}_{i=1}^{960}$}\label{fig:practical-nn-fp32-quantiles-mnist_nn-off-grid-aligned:a}
\end{subfigure}\hfill
\begin{subfigure}[t]{2.67in}\centering\vspace{0pt}
\includegraphics[width=\linewidth]{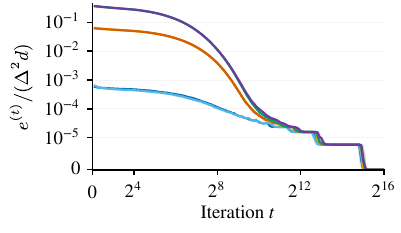}
\caption{95th percentile of $\{\min_{1\le s\le t}e^{(i,s)}/(\Delta^2d)\}_{i=1}^{960}$}\label{fig:practical-nn-fp32-quantiles-mnist_nn-off-grid-aligned:b}
\end{subfigure}
\par\vspace{3pt}
\begin{subfigure}[t]{2.67in}\centering\vspace{0pt}
\includegraphics[width=\linewidth]{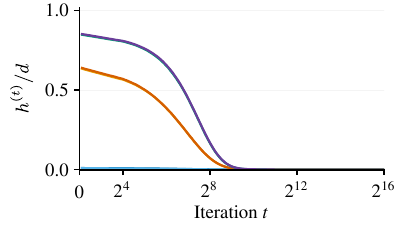}
\caption{99th percentile of $\{\min_{1\le s\le t}h^{(i,s)}/d\}_{i=1}^{960}$}\label{fig:practical-nn-fp32-quantiles-mnist_nn-off-grid-aligned:c}
\end{subfigure}\hfill
\begin{subfigure}[t]{2.67in}\centering\vspace{0pt}
\includegraphics[width=\linewidth]{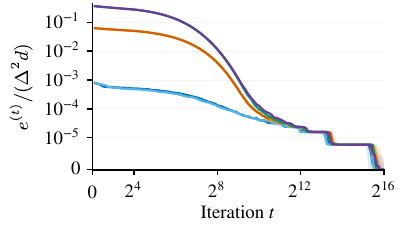}
\caption{99th percentile of $\{\min_{1\le s\le t}e^{(i,s)}/(\Delta^2d)\}_{i=1}^{960}$}\label{fig:practical-nn-fp32-quantiles-mnist_nn-off-grid-aligned:d}
\end{subfigure}
\par\vspace{3pt}
\begin{subfigure}[t]{2.67in}\centering\vspace{0pt}
\includegraphics[width=\linewidth]{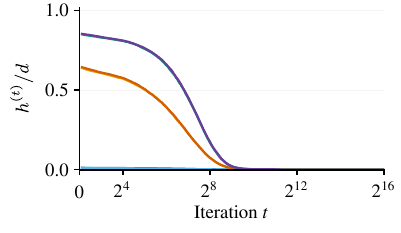}
\caption{$\max_{1\le i\le960}\min_{1\le s\le t}h^{(i,s)}/d$}\label{fig:practical-nn-fp32-quantiles-mnist_nn-off-grid-aligned:e}
\end{subfigure}\hfill
\begin{subfigure}[t]{2.67in}\centering\vspace{0pt}
\includegraphics[width=\linewidth]{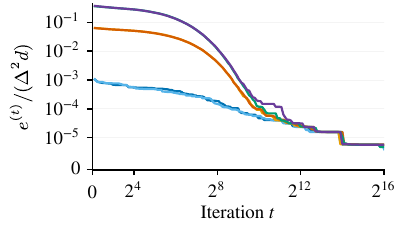}
\caption{$\max_{1\le i\le960}\min_{1\le s\le t}e^{(i,s)}/(\Delta^2d)$}\label{fig:practical-nn-fp32-quantiles-mnist_nn-off-grid-aligned:f}
\end{subfigure}
\par\vspace{3pt}
\includegraphics[width=5.5in]{assets/additional_classification_nn_quantiles_initialization_legend.pdf}
\caption[Classification trajectories and pathwise statistics]{\input{tex/additional_classification_nn_quantiles_mnist_nn_off_grid_aligned_caption.tex}}
\label{fig:practical-nn-fp32-quantiles-mnist_nn-off-grid-aligned}
\end{minipage}
\end{figure}

%% file: tex/additional_classification_nn_mnist_nn_late_hamming.tex
\begin{figure}[p]
\centering
\begin{minipage}{5.5in}
\centering
\begin{subfigure}[t]{2.67in}\centering\vspace{0pt}
\includegraphics[width=\linewidth]{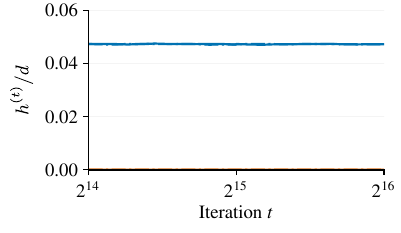}
\caption{$\varepsilon=0$: dense starts}\label{fig:practical-nn-fp32-mnist_nn-late-hamming:a}
\end{subfigure}\hfill
\begin{subfigure}[t]{2.67in}\centering\vspace{0pt}
\includegraphics[width=\linewidth]{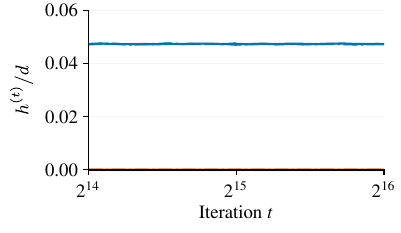}
\caption{$\varepsilon=0$: uniform starts}\label{fig:practical-nn-fp32-mnist_nn-late-hamming:b}
\end{subfigure}
\par\vspace{3pt}
\begin{subfigure}[t]{2.67in}\centering\vspace{0pt}
\includegraphics[width=\linewidth]{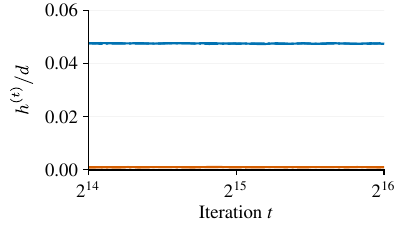}
\caption{$\varepsilon=1/1024$: dense starts}\label{fig:practical-nn-fp32-mnist_nn-late-hamming:c}
\end{subfigure}\hfill
\begin{subfigure}[t]{2.67in}\centering\vspace{0pt}
\includegraphics[width=\linewidth]{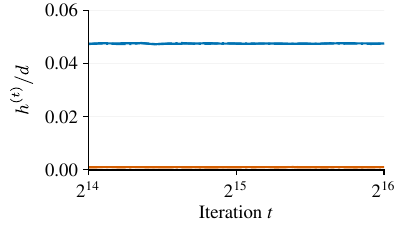}
\caption{$\varepsilon=1/1024$: uniform starts}\label{fig:practical-nn-fp32-mnist_nn-late-hamming:d}
\end{subfigure}
\par\vspace{3pt}
\includegraphics[width=5.5in]{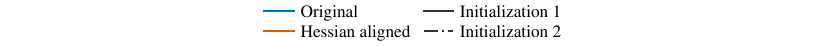}
\caption[Classification trajectories and pathwise statistics]{\input{tex/additional_classification_nn_mnist_nn_late_hamming_caption.tex}}
\label{fig:practical-nn-fp32-mnist_nn-late-hamming}
\end{minipage}
\end{figure}

%% file: reference.bib
@STRING{NeurIPS = "Annual Conference on Neural Information Processing Systems (NeurIPS)"}

@STRING{ICLR = "International Conference on Learning Representations (ICLR)"}

@STRING{ICML = "International Conference on Machine Learning (ICML)"}

@STRING{AISTATS = "International Conference on Artificial Intelligence and Statistics (AISTATS)"}

@InProceedings{gupta15,
  title = 	 {Deep Learning with Limited Numerical Precision},
  author = 	 {Gupta, Suyog and Agrawal, Ankur and Gopalakrishnan, Kailash and Narayanan, Pritish},
  booktitle = ICML,
  year = 	 {2015},
}

@InProceedings{
micikevicius2018mixed,
title={Mixed Precision Training},
author={Paulius Micikevicius and Sharan Narang and Jonah Alben and Gregory Diamos and Erich Elsen and David Garcia and Boris Ginsburg and Michael Houston and Oleksii Kuchaiev and Ganesh Venkatesh and Hao Wu},
booktitle=ICLR,
year={2018},
}

@InProceedings{li2017training,
  title={Training quantized nets: A deeper understanding},
  author={Li, Hao and De, Soham and Xu, Zheng and Studer, Christoph and Samet, Hanan and Goldstein, Tom},
  booktitle=NeurIPS,
  year={2017}
}

@InProceedings{li2019dimension,
  title={Dimension-free bounds for low-precision training},
  author={Li, Zheng and De Sa, Christopher M},
  booktitle=NeurIPS,
  year={2019}
}

@article{xia2024stochastic,
  title={On stochastic roundoff errors in gradient descent with low-precision computation},
  author={Xia, Lu and Massei, Stefano and Hochstenbach, Michiel E and Koren, Barry},
  journal={Journal of Optimization Theory and Applications},
  volume={200},
  number={2},
  pages={634--668},
  year={2024},
  publisher={Springer}
}

@article{xia2025convergence,
  title={On the convergence of the gradient descent method with stochastic fixed-point rounding errors under the Polyak--{\L}ojasiewicz inequality},
  author={Xia, Lu and Massei, Stefano and Hochstenbach, Michiel E},
  journal={Computational Optimization and Applications},
  volume={90},
  number={3},
  pages={753--799},
  year={2025},
  publisher={Springer}
}

@InProceedings{tseng25a,
  title = 	 {Training LLMs with MXFP4},
  author =       {Tseng, Albert and Yu, Tao and Park, Youngsuk},
  booktitle = AISTATS,
  year = 	 {2025},
}

@InProceedings{
ozkara2025stochastic,
title={Stochastic Rounding for {LLM} Training: Theory and Practice},
author={Kaan Ozkara and Tao Yu and Youngsuk Park},
booktitle=AISTATS,
year={2025},
}

@book{nesterov2013introductory,
  title={Introductory lectures on convex optimization: A basic course},
  author={Nesterov, Yurii},
  year={2013},
  publisher={Springer Science \& Business Media}
}

@article{bubeck2015convex,
  title={Convex optimization: Algorithms and complexity},
  author={Bubeck, S{\'e}bastien},
  journal={Foundations and trends in Machine Learning},
  volume={8},
  number={3-4},
  pages={231--357},
  year={2015},
  publisher={Emerald Publishing limited}
}

@article{croci2022stochastic,
  title={Stochastic rounding: implementation, error analysis and applications},
  author={Croci, Matteo and Fasi, Massimiliano and Higham, Nicholas J and Mary, Theo and Mikaitis, Mantas},
  journal={Royal Society Open Science},
  volume={9},
  number={3},
  pages={211631},
  year={2022}
}

@article{abecassis2025pretraining,
      title={Pretraining Large Language Models with {NVFP4}}, 
      author={{NVIDIA} and Felix Abecassis and Anjulie Agrusa and Dong Ahn and Jonah Alben and Stefania Alborghetti and Michael Andersch and Sivakumar Arayandi and Alexis Bjorlin and Aaron Blakeman and Evan Briones and Ian Buck and Bryan Catanzaro and Muya Chang and Jinhang Choi and Mike Chrzanowski and Eric Chung and Victor Cui and Steve Dai and Bita Darvish Rouhani and Carlo del Mundo and Deena Donia and Burc Eryilmaz and Henry Estela and Abhinav Goel and Oleg Goncharov and Yugi Guvvala and Robert Hesse and Russell Hewett and Herbert Hum and Ujval Kapasi and Brucek Khailany and Mikail Khona and Nick Knight and Alex Kondratenko and Ronny Krashinsky and Ben Lanir and Simon Layton and Michael Lightstone and Daniel Lo and Paulius Micikevicius and Asit Mishra and Tim Moon and Deepak Narayanan and Chao Ni and Abhijit Paithankar and Satish Pasumarthi and Ankit Patel and Mostofa Patwary and Ashwin Poojary and Gargi Prasad and Sweta Priyadarshi and Yigong Qin and Xiaowei Ren and Oleg Rybakov and Charbel Sakr and Sanjeev Satheesh and Stas Sergienko and Pasha Shamis and Kirthi Shankar and Nishant Sharma and Mohammad Shoeybi and Michael Siu and Misha Smelyanskiy and Darko Stosic and Dusan Stosic and Bor-Yiing Su and Frank Sun and Nima Tajbakhsh and Shelby Thomas and Przemek Tredak and Evgeny Tsykunov and Gandhi Vaithilingam and Aditya Vavre and Rangharajan Venkatesan and Roger Waleffe and Qiyu Wan and Hexin Wang and Mengdi Wang and Lizzie Wei and Hao Wu and Evan Wu and Keith Wyss and Ning Xu and Jinze Xue and Charlene Yang and Yujia Zhai and Ruoxi Zhang and Jingyang Zhu and Zhongbo Zhu},
  journal={arXiv preprint arXiv:2509.25149},
  year={2026}
}

@article{hajek1982hitting,
  title={Hitting-time and occupation-time bounds implied by drift analysis with applications},
  author={Hajek, Bruce},
  journal={Advances in Applied probability},
  volume={14},
  number={3},
  pages={502--525},
  year={1982},
  publisher={Cambridge University Press}
}

@incollection{vershynin2012introduction,
  author = {Vershynin, Roman},
  title = {Introduction to the Non-Asymptotic Analysis of Random Matrices},
  booktitle = {Compressed Sensing: Theory and Applications},
  editor = {Eldar, Yonina C. and Kutyniok, Gitta},
  publisher = {Cambridge University Press},
  year = {2012},
  pages = {210--268},
  eprint = {1011.3027},
  archivePrefix = {arXiv}
}

@article{zamirai2020revisiting,
  title={Revisiting bfloat16 training},
  author={Zamirai, Pedram and Zhang, Jian and Aberger, Christopher R and De Sa, Christopher},
  journal={arXiv preprint arXiv:2010.06192},
  year={2020}
}

@inproceedings{wang2018training,
  title={Training deep neural networks with 8-bit floating point numbers},
  author={Wang, Naigang and Choi, Jungwook and Brand, Daniel and Chen, Chia-Yu and Gopalakrishnan, Kailash},
  booktitle=NeurIPS,
  year={2018}
}

@inproceedings{sun2019hybrid,
  title={Hybrid 8-bit floating point (HFP8) training and inference for deep neural networks},
  author={Sun, Xiao and Choi, Jungwook and Chen, Chia-Yu and Wang, Naigang and Venkataramani, Swagath and Srinivasan, Vijayalakshmi Viji and Cui, Xiaodong and Zhang, Wei and Gopalakrishnan, Kailash},
  booktitle=NeurIPS,
  year={2019}
}

@inproceedings{zhao2025direct,
  title={Direct quantized training of language models with stochastic rounding},
  author={Kaiyan Zhao and Tsuguchika Tabaru and Kenichi Kobayashi and Takumi Honda and Masafumi Yamazaki and Yoshimasa Tsuruoka},
  booktitle={Asian Conference on Machine Learning (ACML)},
  year={2025},
  note={arXiv:2412.04787}
}

@inproceedings{liu2025training,
    title = "Training with Fewer Bits: Unlocking Edge {LLM}s Training with Stochastic Rounding",
    author = "Liu, Taowen  and
      Andronic, Marta  and
      Gunduz, Deniz  and
      Constantinides, George Anthony",
    booktitle = "Findings of the Association for Computational Linguistics: EMNLP 2025",
    year = "2025",
}

@article{connolly2021stochastic,
  title={Stochastic rounding and its probabilistic backward error analysis},
  author={Connolly, Michael P and Higham, Nicholas J and Mary, Theo},
  journal={SIAM Journal on Scientific Computing},
  volume={43},
  number={1},
  pages={A566--A585},
  year={2021},
  publisher={SIAM}
}

@article{bechar2009,
  title={A Bernstein-type inequality for stochastic processes of quadratic forms of Gaussian variables},
  author={Bechar, Ikhlef},
  journal={arXiv preprint arXiv:0909.3595},
  year={2009}
}

@book{meckes2019,
  title={The random matrix theory of the classical compact groups},
  author={Meckes, Elizabeth S},
  volume={218},
  year={2019},
  publisher={Cambridge University Press}
}

@article{gover2015,
  author = {Gover, Eugene},
  title = {Congruence and Metrical Invariants of Zonotopes},
  journal={arXiv preprint arXiv:1401.4749},
  year={2014}
}

@inproceedings{doerr2012multiplicative,
  title={Multiplicative drift analysis},
  author={Doerr, Benjamin and Johannsen, Daniel and Winzen, Carola},
  booktitle={Proceedings of the 12th annual conference on Genetic and evolutionary computation},
  pages={1449--1456},
  year={2010}
}
